\RequirePackage{fix-cm} %
\documentclass[oneside,phd]{snuthesis}

\input{snutocstyle} %

\ifpdf
	\input glyphtounicode\pdfgentounicode=1 %
	\usepackage[pdftex]{graphicx}
\else
	\usepackage[dvipdfmx]{graphicx}
\fi

\usepackage{epsfig}
\usepackage{wrapfig}
\usepackage{graphicx}
\usepackage{url}
\usepackage{footnote}
\usepackage{mathtools}
\usepackage{caption}
\usepackage{booktabs}
\usepackage{makecell}
\usepackage{soul}
\usepackage{diagbox}
\usepackage{tabularx}
\usepackage[hidelinks]{hyperref}
\usepackage{natbib}

\usepackage{microtype}
\usepackage{graphicx}
\usepackage{booktabs} %
\usepackage[table,xcdraw]{xcolor}  %
\usepackage{tikz}
\usetikzlibrary{trees, positioning, arrows.meta, calc}
\usepackage[edges]{forest}
\usepackage{tikz-3dplot}
\usepackage{float}
\usepackage{listings}
\newfloat{listing}{htbp}{lop}
\floatname{listing}{Listing} 
\lstdefinestyle{pythonstyle}{
    language=Python,
    backgroundcolor=\color{white},   %
    basicstyle=\ttfamily\small,      %
    keywordstyle=\color{blue},       %
    stringstyle=\color{red},         %
    commentstyle=\color{green!50!black}, %
    numbers=left,                    %
    numberstyle=\tiny\color{gray},   %
    stepnumber=1,
    numbersep=5pt,
    showspaces=false,
    showstringspaces=false,
    tabsize=4,
    breaklines=true,
    breakatwhitespace=true,
    frame=single                     %
}

\usepackage{lscape}
\usepackage{longtable}
\usepackage{amsmath}
\usepackage{amssymb}
\usepackage{mathtools}
\usepackage{amsthm}
\usepackage{bbm}

\usepackage{amsmath,amsfonts,bm}

\def\eqref#1{equation~\ref{#1}}

\def\floor#1{\lfloor #1 \rfloor}
\def\1{\bm{1}}

\def\ve{{\bm{e}}}

\DeclareMathAlphabet{\mathsfit}{\encodingdefault}{\sfdefault}{m}{sl}
\SetMathAlphabet{\mathsfit}{bold}{\encodingdefault}{\sfdefault}{bx}{n}

\newcommand{\E}{\mathbb{E}}

\usepackage[most]{tcolorbox}

\usepackage{dsfont}
\usepackage{enumitem} %
\usepackage{comment}
\usepackage{mathrsfs}
\usepackage{subcaption}
\usepackage{graphicx}
\usepackage[scr=boondox,  %
            cal=esstix]   %
           {mathalpha}         
\usepackage{booktabs} %
\usepackage{multirow} %
\usepackage{adjustbox} %
\usepackage{nicefrac}
\usepackage{cancel}
\usepackage{stmaryrd}
\usepackage[capitalize,noabbrev]{cleveref}

\theoremstyle{plain}
\newtheorem{theorem}{Theorem}[section]
\newtheorem{proposition}[theorem]{Proposition}
\newtheorem{lemma}[theorem]{Lemma}
\newtheorem{corollary}[theorem]{Corollary}
\theoremstyle{definition}
\newtheorem{definition}[theorem]{Definition}
\newtheorem{assumption}[theorem]{Assumption}
\theoremstyle{remark}
\newtheorem{remark}[theorem]{Remark}
\newtheorem{fact}[theorem]{Fact}
\newtheorem{condition}[theorem]{Condition}
\newtheorem{note}[theorem]{Note}

\newcommand*{\cA}{\mathcal{A}}
\newcommand*{\bA}{\mathbb{A}}
\newcommand*{\bB}{\mathbb{B}}
\newcommand*{\bC}{\mathbb{C}}
\newcommand*{\bP}{\mathbb{P}}
\newcommand*{\bR}{\mathbb{R}}

\newcommand{\ppn}{\mathbf{n}}
\newcommand{\ppd}{\mathbf{d}}
\newcommand{\ppN}{\mathbf{N}}

\newcommand{\stt}{ \textnormal{s.t.} }
\newcommand{\eg}{ \textnormal{e.g.} }

\newcommand{\ie}{ \textnormal{i.e.} }

\newcommand{\diag}{ \text{diag}}

\newcommand{\indi}[1]{ \1_\mathrm{#1}}

\newcommand{\RNum}[1]{\uppercase\expandafter{\romannumeral #1\relax}}

\usepackage{todonotes}
\usepackage{wrapfig} 
\usepackage{rotating}
\usepackage{tablefootnote}
\usepackage{algorithm}
\usepackage{algorithmicx}
\usepackage{algpseudocode}  
\usepackage{amsmath}
\usepackage{amssymb}
\usepackage{mathtools}
\usepackage{amsthm}
\usepackage{subcaption}
\usepackage[table]{xcolor}
\usepackage{colortbl}
\usepackage{multirow}
\usepackage{makecell}
\usepackage{subcaption}    
\usepackage{comment}
\usepackage{booktabs}
\usepackage{tablefootnote}
\usepackage{enumitem}
\usepackage{setspace} 

\DeclareFontFamily{U}{rcjhbltx}{}
\DeclareFontShape{U}{rcjhbltx}{m}{n}{<->rcjhbltx}{}
\DeclareSymbolFont{hebrewletters}{U}{rcjhbltx}{m}{n}

\let\aleph\relax\let\beth\relax
\let\gimel\relax\let\daleth\relax

\DeclareMathSymbol{\aleph}{\mathord}{hebrewletters}{39}
\DeclareMathSymbol{\beth}{\mathord}{hebrewletters}{98}
\DeclareMathSymbol{\gimel}{\mathord}{hebrewletters}{103}
\DeclareMathSymbol{\daleth}{\mathord}{hebrewletters}{100}

\DeclareMathSymbol{\lamed}{\mathord}{hebrewletters}{108}
\DeclareMathSymbol{\mem}{\mathord}{hebrewletters}{109}
\DeclareMathSymbol{\ayin}{\mathord}{hebrewletters}{96}
\DeclareMathSymbol{\tsadi}{\mathord}{hebrewletters}{118}
\DeclareMathSymbol{\qof}{\mathord}{hebrewletters}{113}
\DeclareMathSymbol{\shin}{\mathord}{hebrewletters}{152}

\title{
Emergence and Generalization of \\ Neural Representations: \\
From Learning to Unlearning
}
\title*{신경 표현의 발생과 일반화: 학습부터 역학습까지}

\academicko{공학}
\schoolen{COLLEGE OF ENGINEERING}
\departmenten{INTERDISCIPLINARY PROGRAM \\ IN ARTIFICIAL INTELLIGENCE}
\departmentko{협동과정 인공지능전공}

\author{HEE BIN YOO}
\author*{유희빈} %

\studentnumber{2021-26541}

\advisor{Byoung-Tak Zhang}
\advisor*{장병탁} %

\graddate{August 2026}

\submissiondate{2026~년~03~월}

\approvaldate{2026~년~06~월}

\committeemembers%
{박재식}%
{장병탁}%
{김용대}%
{권준석}%
{이성윤}

\begin{document}
\pagenumbering{Roman}
\makefrontcover
\makefrontcover
\makeapproval

\cleardoublepage
\pagenumbering{roman}

\keyword{Deep Learning, Feature Learning, Open-Set Clustering, Unlearning, Neural Collapse, Local Elasticity}
\begin{abstract}
Deep neural networks have achieved remarkable success, yet their internal mechanisms remain underexplored. 
In particular, how representations emerge, how they generalize, and how information can be modified are largely unknown, because most studies treat these networks as black-box systems. 
This dissertation addresses this gap and developing a theoretical framework that models the emergence of learned features under gradient descent using a Hermite expansion and high-dimensional probability. 
Using this framework, we identify conditions under which unseen data generalize by evaluating whether feature clusters are cohesive and separable. 
We further show that the learned features reside in subspaces determined by training data statistics. 
Finally, we provide the first theoretical analysis of the Local Elasticity phenomenon under neural network assumptions, which governs feature emergence.
Building on these insights, we propose practical methods to improve transfer learning through feature structure-aware initialization and to mitigate catastrophic forgetting by leveraging Local Elasticity. 
Overall, this work demonstrates that neural networks can be understood as analyzable systems, where the geometry of learned features fundamentally determines generalization, transfer, and unlearning. 
These findings provide a principled foundation for more controllable, efficient, and reliable machine learning systems.
\end{abstract}

\tableofcontents
\listoffigures
\listoftables

\cleardoublepage
\pagenumbering{arabic}

\chapter{Introduction}
\label{chp:introduction}
Modern deep neural networks have demonstrated outstanding performance across a wide range of AI applications and have become a de facto standard approach \citep{dosovitskiy2021imageworth16x16words, vaswani2023attentionneed, openai2024gpt4technicalreport}.
However, a fundamental understanding of how features are formed and stored within these networks, and how such representations generalize to previously unseen data, remains largely lacking \citep{zhang2017understandingdeeplearningrequires, brown2020languagemodelsfewshotlearners, ba22, wei2023chainofthoughtpromptingelicitsreasoning, suh2024surveystatisticaltheorydeep}.

These limitations arise from the fact that neural networks possess fundamentally different characteristics from conventional computer systems in terms of information storage and processing. Traditional computer systems manage information structurally through explicit operations such as writing, reading, updating, and deleting \citep{Martin1983ManagingTD}. In contrast, neural networks store information in a distributed manner across their parameters during training, making it difficult to directly interpret how this information is encoded \citep{chen2016infoganinterpretablerepresentationlearning}. Consequently, most studies have sought to leverage the performance advantages of neural networks while treating them either as function approximators \citep{han2025variational, kim2026learningcoordinatebasedconvolutionalkernels, kim2026voronoibasedsecondorderdescriptorwhitened} or as black boxes \citep{lipton2017mythosmodelinterpretability, rudin2019stopexplainingblackbox, doshivelez2017rigorousscienceinterpretablemachine, guidotti2018surveymethodsexplainingblack}, adopting approaches that focus primarily on indirect interpretation rather than direct understanding.

However, these ``sufficient'' function approximators, or black-box approaches, exhibit important limitations. First, it remains unclear how neural networks generalize to new features \citep{chopra2005learning, elnouby2021trainingvisiontransformersimage} or how they may produce hallucinations \citep{kalai2025languagemodelshallucinate, orgad2025llmsknowshowintrinsic}, as the underlying internal mechanisms are not well understood. 
A concrete example is the task of metric learning, in which a network is trained to map inputs into a distance space that captures semantic relationships within a specific domain \citep{zhai2018classification}. In this task, after training on a classification problem in a given domain, new data can be mapped into the feature space without additional training, and performance is evaluated based on how well samples of the same unseen class cluster together. To the best of the our knowledge, however, most studies have focused primarily on improving empirical performance, offering little theoretical insight into how neural networks solve this task.
Most explanations remain largely speculative, such as claims that open-set clustering is possible thanks to generalizable features from invariant CNNs — robust to geometric distortions \citep{chopra2005learning}, Transformers — less constrained and more expressive \citep{elnouby2021trainingvisiontransformersimage}, or the manifold hypothesis — that data lie on low-dimensional manifolds \citep{liu2017sphereface, ermolov2022hyperbolic}. However, these studies provide mostly conjectural accounts based on empirical observations, offering little theoretical insight into how neural networks achieve generalizable feature representations. This underscores the need for a more principled and systematic investigation.

Second, since it is unclear how information is stored within the parameters of neural networks, approaches from this perspective face significant difficulty in intentionally modifying or deleting previously learned information \citep{10.1145/3477314.3507059, kim2023repairingdnnarchitectureyet, Schumi_2023, ma2025provablerepairdeepneural, schoepf2026redirectionerasingmemoryrem, pawelczyk2026machineunlearningfailsremove}. Specifically, in research areas such as continual learning and unlearning, many methods attempt to address these problems under the assumption that neural networks are sufficiently powerful function approximators, typically by modifying the loss function, adjusting training objectives, or adding regularization terms \citep{zenke2017continuallearningsynapticintelligence, schwarz2018progresscompressscalable, cao15towards}. However, these approaches are often designed without a concrete understanding of how neural networks actually store and update information, and as a result, fundamental issues such as catastrophic forgetting remain unresolved \citep{Kirkpatrick_2017, shi2024continuallearninglargelanguage, chen2024machineunlearningnullspace, peng2025adversarialmixupunlearning}. In other words, even if these methods are theoretically well-motivated, discrepancies between their assumptions and the actual operation of neural networks frequently prevent them from achieving the expected performance.

Consequently, current research on understanding and editing information within neural networks tends to rely on the networks’ representational capabilities to circumvent the problem, rather than providing a direct understanding of how information is stored and modified. This highlights the need for a new perspective that treats neural networks not merely as function approximators, but as information storage and processing systems whose internal mechanisms can be interpreted and controlled. Such a perspective would provide a crucial foundation for addressing core challenges in continual learning, generalization, and the selective modification or deletion of information.

Against this background, this dissertation aims to provide a mathematical and theoretical analysis of the representation structures formed during neural network training, and to develop novel methodologies for addressing both generalization and unlearning problems based on this analysis.
In particular, we depart from the conventional black-box perspective and instead view neural networks as information storage systems, with a central focus on explicitly characterizing and interpreting the structure of learned features.

To this end, we pose the following research questions:
\begin{itemize}
    \item Can the features formed during neural network training be analyzed theoretically beyond the black-box perspective?
    \item Based on such analysis, can we explain the generalization properties for unseen data?
    \item Can this framework be applied to the unlearning problem, enabling selective modification of learned information without degrading overall performance?
\end{itemize}

A number of prior works have attempted to analyze learned features from a theoretical standpoint beyond the black-box view. However, most of these approaches are limited in scope. 
For instance, many studies \citep{ba22, dandi2023howtwo} adopt a statistical physics perspective and analyze teacher–student regression settings, focusing on how accurately the teacher function can be recovered and how this relates to generalization performance. 
Others study phenomena such as Neural Collapse using the Unconstrained Layer-Peeled model \citep{ji2022unconstrainedlayerpeeledperspectiveneural}, which does not assume any specific network structure or data distribution.
While insightful, these approaches are often restricted either to regression settings or to overly simplified models, and therefore fail to adequately capture practical scenarios such as clustering tasks.
A more comprehensive review of these research directions is provided in \cref{chp:background}.
Therefore, in this dissertation, we aim to overcome these limitations by developing a theoretical framework that enables analysis of learned features.

Specifically, we consider data drawn from a non-centered sub-Gaussian distribution under the proportional regime, and analyze a two-layer neural network after one step of gradient descent.
By leveraging Hermite expansion, we derive a deterministic representation of the network, which takes the form of a polynomial due to the structure of the expansion.
This enables us to explicitly extract the dominant components of the learned feature extractor.

Then, we introduce probe distribution drawn from a non-centered isotropic Gaussian distribution.
This allows us to evaluate the expected value of desired metrics over specific regions of the feature space, particularly in the vicinity of the probe distribution’s mean.
Together with this probe, we establish three main theoretical results.
First, by using Gaussian probe, we theoretically analyze clustering quality through U-statistics, namely cohesion and separability. This result explains under what conditions a neural network forms meaningful cluster structures when presented with previously unseen data, thereby directly connecting to open-set clustering and metric learning problems. It also reflects practical scenarios in which large-scale pretrained models are applied to new data without additional training.
Second, by analyzing the feature generation for new data, we demonstrate that learned representations can be expressed as polynomial functions of the inner products between the input and summary statistics of the training data. This implies that the representation of new data can be interpreted as an interpolation within the feature space induced by the training data.
Third, we formalize and theoretically analyze the phenomenon of Local Elasticity, which has previously been observed empirically but not rigorously explained under realistic network assumptions.
This phenomenon describes how features corresponding to nearby data points tend to move together during gradient descent updates.

Building upon these theoretical insights, we further propose two practical applications.
First, leveraging classifier trained feature structure, we propose an initialization strategy for fine-tuning that preserves information from pretrained models while enabling efficient adaptation to new tasks.
Second, leveraging Local Elasticity, we introduce an unlearning method that selectively removes specific data while minimizing disruption to neighboring representations.

In summary, this dissertation provides a white-box perspective on the formation and behavior of neural network representations, and establishes a unified theoretical and methodological framework for addressing both generalization and unlearning. Beyond improving performance, this work represents a step toward understanding and controlling neural networks as information storage and processing systems.

\section{Contributions}
\label{sec:contribution}

The main contributions of this thesis are summarized as follows:

\begin{itemize}
    \item \textbf{Theoretical analysis of feature learning in neural networks:} 
    We extend the analysis of feature formation beyond the conventional assumption of centered distributions with regression task to non-centered sub-Gaussian distributions, providing a theoretical framework for feature analysis in classification tasks.

    \item \textbf{Characterization of generalization to unseen data:} 
    We analyze how learned neural representations generalize to unseen data using clustering metrics such as Cohesion and Separability, as well as the spike structure within features. This provides insight into the formation of meaningful data structures in open-set clustering and related real-world tasks.

    \item \textbf{Performance improvement in transfer learning:} 
    Based on the theoretically derived feature structure, we propose a new initialization strategy that preserves geometric structures in pre-trained models, improving the learning performance of deep metric learning and other transfer learning tasks.

    \item \textbf{Analysis of local elasticity in feature space:} 
    We provide the first theoretical formalization of the Local Elasticity phenomenon, previously observed empirically, based on neural network assumptions, explaining how features respond to changes in neighboring feature representations during learning.

    \item \textbf{Unlearning strategy:} 
    Taking Local Elasticity into account, we propose an unlearning strategy that selectively forgets only peripheral samples when removing target data. This approach mitigates performance degradation and produces an effect similar to retraining while reducing catastrophic forgetting.
\end{itemize}

\section{Thesis Organization}
\label{sec:organization}

This thesis is organized as follows:

\begin{itemize}
    \item In \cref{chp:background}, we provide a comprehensive background overview of the models and tasks studied in this thesis.
    
    \item In \cref{chp:featuredecomp}, we present the theoretical core of this work, where we analyze feature learning in shallow networks through polynomial approximation.
    
    \item In \cref{chp:clustertheory}, we establish theoretical conditions under which neural networks generalize effectively to unseen data, based on the polynomial approximation of learned features, and validate these conditions numerically.
       \item In \cref{chp:le}, we provide a theoretical analysis of feature space deformation during training, grounded in the polynomial approximation of learned features, and support our findings with numerical experiments.
    
    \item In \cref{chp:clusteremp}, we empirically demonstrate that the theoretical findings from \cref{chp:clustertheory} extend to practical neural networks.
    
    \item In \cref{chp:ncinit}, we propose a method to improve fine-tuning performance by incorporating the theoretical insights from \cref{chp:clustertheory} into the initialization.

    \item Finally, in \cref{chp:periun}, we propose an improved neural network unlearning method built upon the theory developed in \cref{chp:le}.
\end{itemize}

Parts of \cref{chp:featuredecomp}, \cref{chp:clustertheory}, and \cref{chp:clusteremp} are based on the results of \cite{yoo2025how}.
\cref{chp:ncinit} is based on Park, Yoo, et al.[\citeyear{Park_Yoo_Kim_Zhang_Kwon_2026}], and \cref{chp:periun} is based on \cite{Yoo_Han_Kim_Zhang_2026}.
All other results presented in this thesis are original contributions.

\chapter{Background}
\label{chp:background}
In this section, we provide an overview of the foundational concepts and prior work that underpin the methods used in this thesis. We begin by reviewing the phenomenon of Neural Collapse, which has been a central focus in classifier learning, along with its theoretical analyses.
We then highlight the limitations of the commonly used unconstrained layer-peeled model for Neural Collapse analysis, which assumes free variables, in analyzing feature learning in neural networks.
To address these limitations, we introduce the Conjugate Kernel framework that we employ in this work. We discuss why this framework cannot be directly applied to classifier dynamics and provide a brief explanation of the modifications we made to make it applicable.
Next, we present the key application and target task of this dissertation, open-set clustering, and point out the lack of theoretical explanations regarding its operational principles.
We then review Coresets and Memorization. These three concepts form the core of the unlearning methodology proposed in this work.
Finally, we provide an overview of unlearning and discuss the supporting concepts used in our study, including Spectral Information Analysis and Weight Initialization, concluding this background section.

\section{Neural Collapse}
Recent studies have introduced the concept of Neural Collapse \citep{Papyan_2020} to explain the emergence of intra-class feature compactness and feature-weight alignment \ie Equiangular Tight Frame (ETF) in neural networks trained for classification. More recent studies have further extended the analysis of NC to class-imbalanced learning and investigated its dynamics under cross-entropy loss~\cite{zhang2025all, dang2024neural}.

\subsection{Unconstrained Layer-Peeled Model (ULPM)}
Studies exist exploring Neural Collapse (NC) and features learned by classifiers under the free variable assumption.
Several studies propose the Unconstrained Layer-Peeled Model (ULPM) which treats understand the training dynamics of NC treating features and classifier weights as unconstrained free variables \citep{Fang_2021, ji2022unconstrainedlayerpeeledperspectiveneural, tirer2022extendedunconstrainedfeaturesmodel}. 
In~\cite{zhu2021geometricanalysisneuralcollapse}, a geometric analysis of NC was conducted, and it was studied under normalized conditions in \cite{yaras2022neural}, demonstrating that NC also arises in a normalized softmax setting, like metric learning.

\textit{However, ULPM assumes free variable features, which restricts its ability to analyze the input distribution and thereby precludes studying feature transferability, unlike the two-layer network model we adopt in \cref{chp:clustertheory}, which directly incorporates the input structure.}

\subsection{Neural Collapse on novel data}
There exist studies on transfer learning with neural networks exhibiting Neural Collapse, as well as investigations into their behavior under new data inputs.
\citet{galanti2022roleneuralcollapsetransfer} statistically analyze NC in transfer learning and provide empirical evidence that NC generalizes both to new samples within the training classes and to unseen classes. However, their analysis is limited by its focus on general function spaces rather than specific neural network architectures.
In addition, other works have explored the role of NC in transfer learning to derive generalization bounds and broader insights into transferability~\cite{galanti2022improved, li2022understanding, wang2023far}.
In~\cite{kasarla2022maximum}, performance improvement and OOD stability were confirmed by incorporating NC as a weight-based inductive bias. Importantly, NC was enforced at initialization rather than actively leveraging the properties that arise from NC during training.

\textit{Although such studies exist, there remains a lack of methods that actively leverage this structure. 
Our method, presented in \cref{chp:ncinit}, addresses this gap by introducing a novel weight initialization strategy for transfer learning that exploits the Neural Collapse properties of the pre-trained model.
}

\textit{Moreover, these studies primarily focused on closed-set classification problems, which are limited to making inferences on datasets composed of seen classes. In contrast, our interest in generalizable features extends to the open-set problem, addressing unseen datasets by exploring the embedding space. Therefore, in \cref{chp:clusteremp}, we empirically analyze the structural properties of neural network features when exposed to new data.}

\subsection{Counterexamples to Neural Collapse}
\citet{hui2022limitationsneuralcollapseunderstanding} argue that NC does not manifest on test data.
\citet{NEURIPS2020_e0688d13, yang2023neuronsactuallycollapsedfinegrained} claim that even on training data, NC is not fully realized, with critical fine-grained structures concealed. 
Notably, \citet{yang2023neuronsactuallycollapsedfinegrained} utilized a two-layer network to analyze training data features.

\subsection{Related Phenomena Underlying Neural Collapse}
Also, there are papers addressing the alignment phenomenon between the network and the training data in neural network classification tasks (\citet{min2024earlyneuronalignmenttwolayer}), studies on the increased separability and cohesion of training data features in classification settings (\citet{zarka2021separationconcentrationdeepnetworks}, \citet{das2019separabilityclassescrossentropyloss}), and research showing that classifier networks outperform linear classifiers through feature learning (\citet{shi2022theoreticalanalysisfeaturelearning}, \citet{frei2023randomfeatureamplificationfeature}, \citet{refinetti2021classifyinghighdimensionalgaussianmixtures}).
Furthermore, there are theoretical papers studying optimization properties like implicit margin maximization (\citet{lyu2021gradientdescenttwolayernets}, \citet{wu2023implicitbiasgradientdescent}) and interpolation (\citet{chatterji2021doesgradientdescentlogistic}, \citet{george2023trainingshallowrelunetworks}).

\subsection{Neural Collapse on Mean Square Error}
Utilizing MSE in classification is as well-established as using cross entropy error, especially in theoretical analyses of classification problems~\citep{han2022neuralcollapsemseloss, zhou2022optimizationlandscapeneuralcollapse, tirer2022extended}.

\section{Feature Learning in Shallow Networks}
The Conjugate Kernel (CK) has been widely used to analyze neural networks in two-layer networks~\citep{louart17random, goldt2020the-Gaussian-eq, hl20}. 
Building on this foundation, recent studies have further investigated how feature learning can improve population risk, particularly in teacher-student regression settings~\citep{ba22, nonlin24} under the Gaussian data assumption. This assumption facilitates the formation of datasets that broadly reflect the structure of the teacher function. Meanwhile, there have also been attempts to relax the Gaussian data assumption. \citet{demir2025asymptotic} considered data generated from a Gaussian mixture model; however, their approach relies on Conditional Gaussian Equivalence and stochastic approximation, which limits the ability to analyze the learned features in a deterministic and holistic manner.

\subsection{Transfer Learning Studies Based on CK}
To investigate sample complexity and transfer learning, following the framework of \citet{damian2022neuralnetworkslearnrepresentations}, several studies have examined the sample complexity of neural networks in learning internal representations during regression tasks. These works consider progressively more complex teacher functions, e.g., $g(x^\top A x)$, with data drawn from a centered distribution~\citep{nichani2023provable, wang2023learning, fu2025learning}. Moreover, these studies have explored transfer learning scenarios, where the function head $g$ changes while the internal structure, such as $x^\top x$, remains fixed.

\subsection{Exploring Structures Learned by CK}
Several additional research directions focus on understanding the structures that CK implicitly encodes during learning.
For instance, \citet{dandi2023howtwo} investigated how neural networks progressively acquire feature structures step by step during gradient descent.
Relatedly, the ability of neural networks to learn low-dimensional structures has also been examined.
\citet{ba23spiked} and \citet{mousavi-hosseini2023gradientbased} analyzed the learning dynamics when both the teacher and the data exhibit low-dimensional characteristics, such as spiked structures.
Another line of research explores the spectral properties of the learned features. Building on heuristic results from \citet{cui2024asymptotics}, \citet{dandi2024random} studied the learned feature extractor via an equivalent model, characterizing test error in regression problems and examining the spectral tail behavior of the feature extractor’s covariance matrix. Their analysis revealed spike phenomena in the spectrum, leading to heavy-tailed distributions.

\subsection{Comparison with Our Approach}
\paragraph{Teacher-Student Regression to Classification}
Our work in \cref{chp:featuredecomp} extends the CK-based analyses from teacher-student regression to classification problems, which require handling multiple non-identical distributions. To accommodate this, we generalize the input data from Gaussian to non-centered Sub-Gaussian distributions and consider Hermite-expandable activations, enabling classifier-based training with arbitrary labels and distributions. This generalization encompasses all representative studies summarized in Table~\ref{tab_compare_relwork}.

\paragraph{Deterministically Approximated Feature Extractor}
Notably, our theoretical analysis does not rely on conditional approximations or stochastically equivalent models; instead, it leverages only the Sub-Gaussian property, providing a more straightforward and generalizable framework for understanding the structures that CK implicitly encodes during learning and understanding feature behavior on new data.

\paragraph{Analysis of Feature Transfer}
Therefore, we able to focus on \emph{feature transfer} in classifier-trained networks as in \cref{chp:clustertheory}, which is particularly relevant in settings such as metric learning or open-set clustering, where the learned features are reused without additional training, in contrast to standard transfer learning. Our work examines the behavior of features under new input distributions and analyzes clustering errors for unseen distributions, addressing scenarios that remain theoretically underexplored. 

To this end, Table \ref{tab_compare_relwork} compares our framework with contemporary studies on feature learning in shallow networks.

\begin{sidewaystable}[ht]
\caption{Comparison of Data and Target Settings Between Our Work and Other Feature Learning Studies}
\label{tab_compare_relwork}
\vspace{0.5cm}
\hspace{-1.5cm}
\begin{tabular}{l|c|c|c} \hline
                                                     & Data Distribution                                                        & Key Target Function                                                    & Miscellaneous                                                        \\ \hline
\citet{ba22}                                         & $x \sim \mathcal{N}(0,I)$                                                & $f(w^\top x) + \epsilon$                                                      & $\epsilon \sim \mathcal{N}(0, \sigma^2)$                             \\
\citet{dandi2023howtwo}                              & $x \sim \mathcal{N}(0,I)$                                                & $f(w_1^\top x, \cdots, w_r^\top x)$                                    &                                                                      \\
\citet{cui2024asymptotics}                           & $x \sim \mathcal{N}(0,I)$                                                & $f(\frac{w^\top x}{\sqrt d})$                                          &                                                                      \\
\citet{dandi2024random}                              & $x \sim \mathcal{N}(0,I)$                                                & $f(w^\top x)$                                                          &                                                                      \\
\citet{nonlin24}                                     & $x \sim \mathcal{N}(0,I)$                                                & $f(w^\top x)$                                                          &                                                                      \\
\citet{demir2025asymptotic}                          & $x \sim \sum \rho \mathcal{N}(\mu,\Sigma)$                               & $f(w^\top x | c)$                                                      & c is GMM component assign                                            \\
\citet{ba23spiked}                                   & $x \sim \mathcal{N}(0,I + d^\beta \mu \mu^\top)$                         & $f(\frac{1}{\sqrt{1+d^\beta}} w^\top x)$                                & $\beta \in [0, 1)$                                                   \\
\citet{mousavi-hosseini2023gradientbased}            & $x \sim \mathcal{N}(0,\frac{I + \kappa \theta \theta^\top}{\kappa + 1})$ & $f(\frac{w^\top x}{ \lVert \Sigma^{\frac{1}{2}} w \rVert}) + \epsilon$ & $\lVert \theta \rVert = 1$, $\epsilon \sim \mathcal{N}(0, \sigma^2)$ \\
\citet{damian2022neuralnetworkslearnrepresentations} & $x \sim \mathcal{N}(0,I)$                                                & $f(Ax)$                                                                &                                                                      \\
\citet{nichani2023provable}                          & $x \sim \text{centered } SG$                                                    & $f(x^\top A x)$                                                        & $SG$ denotes Sub-Gaussian                                      \\
\citet{wang2023learning}                             & $x \sim \mathcal{N}(0,I)$                                                & $f(x^\top A x)$                                                        &                                                                      \\
\citet{fu2025learning}                               & $x \sim Unif(\mathbb{S}^{d-1})$                                          & $f(x^\top A_1 x, \cdots, x^\top A_r x)$                                &                                                                     
\\ \hline \hline
ours & $x \sim \text{non-centered } SG$  & $\{1, -1\}$ & The target is an arbitrary label \\ \hline
\end{tabular}
\end{sidewaystable}

\section{Open-set Clustering}
\begin{remark}
\label{rmk_rec}
	\textit{Recall@1} $\triangleq \E_{x_i, y_i} \indi{y_i = \hat{y}_{i,\text{1-NN}}}$. $\hat{y}_{i,\text{1-NN}}$ denotes the class of the nearest feature to $x_i$. 
    This serves as a practical metric for evaluating whether new unseen test classes form coherent clusters.
\end{remark}

Open-set Clustering \ie Metric Learning has been proposed to cluster visually similar unseen classes \citep{movshovitzattias2017fussdistancemetriclearning, zhai2019classificationstrongbaselinedeep, boudiaf2021unifyingmutualinformationview}.

\subsection{Pairwise-based and Classification-based DML.}
Conventional metric learning methods are broadly categorized into two paradigms: pairwise-based and classification-based DML. We provide a comprehensive discussion of these two approaches and present a comparative analysis with our proposed method, which is based on embedding space augmentation.

Pairwise-based DML methods rely on the relative distances between training samples by constructing positive and negative pairs, guided by the loss function. To improve the effectiveness of distance-based supervision, hard negative mining techniques have been employed—for instance, selecting the most challenging sample within each mini-batch \cite{hermans2017defense}. Alternatively, semi-hard mining was introduced to mitigate the risk of convergence to poor local minima caused by overly difficult negatives \cite{wu2017sampling}. Although more adaptive approaches have been proposed, where pairs are automatically selected based on their relative distances \cite{wang2019multi}, these methods often involve additional hyperparameters and incur substantial computational overhead due to pairwise sampling.

To alleviate these issues, classification-based DML approaches such as Proxy-NCA \cite{movshovitz2017no} and Norm-Softmax \cite{zhai2018classification} have been proposed. These methods aim to bring embedded features closer to the prototype (or proxy) of their corresponding class while pushing them away from other class proxies. The embedding space is constructed via a conventional classifier trained with the cross-entropy (CE) loss, leveraging softmax-based predictions. To further refine the embedding geometry, a temperature parameter was introduced into the loss function \cite{hinton2015distilling, zhang2018heated}, allowing the model to emphasize different difficulty levels—such as easy, boundary, and hard samples—thereby improving placement in the embedding space.
The formula of normsoftmax loss is as follows with feature vectors $x$, proxies of the $i$-th class $p_i$ and the scaling factor $\gamma$:
\begin{equation}
L = -\log\frac{e^{\gamma S(x,p_i)}}{\sum_k e^{\gamma S(x, p_k)}}
\end{equation}

\subsection{Approaches for Advancing Metric Learning}
Many researches have pursued various approaches to improve the performance of open-set clustering.  

\subsubsection{Improving alignment}
First, there have been several studies to improve the performance of metric learning based on the normsoftmax function, most of them are focused on either alignment of the intra-clusters to the proxies and uniformity among the classes. ArcFace \cite{deng2019arcface} and CosFace \cite{wang2018cosfacelargemargincosine} set the margin $m$ to align feature vectors with proxies. The margin of ArcFace loss controls angles between feature vectors and proxies The equation of ArcFace loss is as follows:
\begin{equation}
L = -\log \frac{e^{\gamma cos( arccos\;S(x, p_i) + m)}}{e^{\gamma cos( arccos\;S(x, p_i) + m)} + \sum_{q\in P^-} e^{\gamma S(x,q)}}
\end{equation}
Likewise, CosFace loss handles the inner product of proxies and feature vectors instead of the angle.
\begin{equation}
L = -log \frac{e^{\gamma (S(x, p_i)-m)} }{e^{\gamma (S(x, p_i)-m)} + \sum_{q\in P^-} e^{\gamma S(x,q)}}
\end{equation}

\subsubsection{Open-set Clustering with Embedding Space Smoothing.}
Second, they smooth the embedding space so that feature embeddings become continuous and can capture diverse information.
Deep Open-set Clustering methods that smooth the embedding space for clustering include techniques based on GANs~\cite{lin2018deep}, approaches employing multiple proxies with importance scoring~\cite{qian2019softtriple}, ensemble methods~\cite{milbich2020diva}, and probabilistic methods using flow-based models~\cite{roth2022non}. Augmentation has also been applied through transformation in image space~\cite{fu2021deep}. Feature mixup~\cite{gu2021proxy, venkataramanan2021takes, ko2020embedding, kalantidis2020hard} allowed to use the embedding space continuously. 
Specifically, Proxy Synthesis(PS) \cite{gu2021proxy} learns the relationships among classes by interpolating the feature vector into two different proxies with a mixup ratio $\lambda$. The equation of PS loss is as follows:
\begin{equation}
L = -\log\frac{e^{S(x,p_i)}}{e^{S(x,\lambda p_i + (1-\lambda)p_j)}+\sum_k e^{S(x, p_k)}}
\end{equation}

SoftTriple loss \cite{qian2019softtriple} considers the uniformity of the feature distributions by dividing the class into $k$ soft proxies. In this way, the SoftTriple layer with normsoftmax preserves the local information of the embeddings. The equation of SoftTriple loss is as follows:
\begin{equation}
L = -\log \frac{e^{\gamma S'(x,P_i)}-\delta}{e^{\gamma S'(x,P_i)}-\delta + \sum_{Q \in P^-} e^{\epsilon S'(x,Q)}}, \:\: S'(x, P) = \sum_{\ p_k \in P}\frac{e^{\lambda S(x, p_k)}}{\sum_j e^{\lambda S(x, p_j)}}S(x, p_k)
\end{equation}

\subsubsection{Open-set Clustering with Class Augmentation.}
Thrid, they increase the number of classes during training, either by augmenting the class set or  increasing dataset volumes, allowing embeddings to represent a wider variety of patterns.
One line of work introduces virtual classes \citep{chen2018virtualclassenhanceddiscriminative, qian2020softtriplelossdeepmetric, gu2021proxysynthesislearningsynthetic}.
Another approach leverages a large number of classes induced from the dataset of  \citet{schuhmann2021laion400mopendatasetclipfiltered} to achieve state-of-the-art performance \citep{an2023unicomuniversalcompactrepresentation}.

\subsection{Feature Transferability in Deep Metric Learning}
However, to the best of our knowledge, theoretical analyses of feature transfer, particularly toward unseen data without additional training, remain largely unexplored. As noted above, most previous works have focused on promoting properties that are heuristically considered desirable, such as smooth embedding spaces or embeddings that exhibit diverse representations, rather than providing principled explanations. This underscores the necessity and relevance of the analyses presented in \cref{chp:clustertheory}.
Research on the generalization bounds of metric learning related to the U-process is also ongoing \citep{Bellet_2015, ijcai2019p352, zhou2024generalizationanalysisdeeprelu}. However, these studies do not analyze the exact feature learning structure.
\citet{1467314} suggested that CNNs' robustness to geometric distortions enables the creation of generalizable features. This explanation has been replaced in transformer-based research by the idea that, without the inductive biases of CNNs, transformers are less constrained and thus capable of extracting generalizable features \citep{elnouby2021trainingvisiontransformersimage, caron2021emergingpropertiesselfsupervisedvision}.
Following the manifold hypothesis \citep{chang2003manifold, lee2003video, tal2008large, goodfellow2016deep}, \citet{liu2018spherefacedeephypersphereembedding, ermolov2022hyperbolic} explained that normalized softmax for metric learning works well because the hyperspherical/hyperbolic feature space and the data lie on a manifold.
However, these studies do not adequately analyze how features are learned and transferred through classification.
There are empirical studies on classifier transfer learning (not feature transfer like ours, which doesn't require learning) (\citet{li2024understandingimprovingtransferlearning}) and theoretical studies (\citet{lampinen2019analytictheorygeneralizationdynamics}, \citet{tripuraneni2020theorytransferlearningimportance}).

\subsection{Transferability and Discriminability}
Metric learning leverages the efficiency of training by transfer learning~\cite{torrey2010transfer}. \citet{NEURIPS2021_f0bf4a2d} discovered the trade-off between learning invariant features for the original task and transferable features for the downstream task. In this sense, the loss function that degrades the effect of neural collapse is necessary since our goal is to generate an appropriate representation of unseen classes. \citet{feng2021rethinking} argue that it is important not to reduce intra-variance for transferability.

\section{Coreset}
Existing studies demonstrating the existence of coresets in neural network training inspire our selective forgetting approach.
Notably, \citet{toneva2019empiricalstudyexampleforgetting, paul2023deeplearningdatadiet} demonstrated that comparable results can be achieved without utilizing the entire training dataset. analyzed the conditions for coresets that preserve generalization performance and xia2023moderate
Similarly, \citet{guo2022deepcorecomprehensivelibrarycoreset} constructed coresets based on confidence-based selection, aligning with our approach taken in \cref{chp:periun}.
In addition, \citet{jain2022databasedperspectivetransferlearning, zhang2023selectivitydrivesproductivityefficient} confirmed the presence of coresets in transfer learning scenarios.
Collectively, these studies on coresets suggest that, in the context of unlearning, selectively removing a small subset of samples may be sufficient to mimic the behavior of a retrained model, rather than indiscriminately deleting the entire forget set. This observation supports the PeriUn strategy proposed in \cref{chp:periun}.

\section{Memorization}
Memorization is defined as follows according to \citet{feldman2021doeslearningrequirememorization}.
\begin{definition}[Memorization in \citet{feldman2021doeslearningrequirememorization}]
For a dataset $S=(x_i,y_i)_{i\in [n]}$ and $i \in [n]$ and a learning algorithm $\mathcal{A}$ define
$$\text{mem}(\mathcal{A},S,i) \triangleq \mathbb{P}_{h\sim \mathcal{A}(S)}[h(x_i) = y_i] - \mathbb{P}_{h\sim \mathcal{A}(S^{\setminus i})}[h(x_i) = y_i] ,$$
 where $S^{\setminus i}$ denotes the dataset that is $S$ with $(x_i,y_i)$ removed.
\end{definition}

It serves as a metric to distinguish between samples that a neural network can predict correctly without training and those that require learning and memorization to be correctly predicted. 
Identifying which samples are memorized is particularly important in applications such as unlearning \citep{zhao2024makesunlearninghard}.
\citet{carlini2019prototypical, jiang2021char} empirically demonstrated that while some samples are correctly predicted even when excluded from training, others make incorrect predictions when held out.
Notably, \citet{jiang2021char} observed that such vulnerable samples tend to be visually ambiguous and have lower average confidence making them more likely to be misclassified when held out
These findings align with \citet{feldman2020neuralnetworksmemorizewhy, feldman2021doeslearningrequirememorization}, which showed that samples susceptible to incorrect prediction under hold-out are \textit{memorized} samples and memorization contributes to model performance.

On the other hand, there is a lack of research that directly leverages the memorization phenomenon for unlearning. Specifically, unlearning for classifier privacy requires modifying the model so that samples subject to deletion requests are treated as if they were never seen during training. However, there has been little analysis on how the features of these requested-for-deletion samples should be modified to appear as if they were never learned. We provide a detailed analysis of this in \cref{chp:periun}.

\section{Unlearning}
There have been diverse approaches to erase the influence of data to be deleted on the trained model.
To remove data upon deletion requests, various methods have been proposed.
\textit{Fine-Tuning (FT)} tunes the model using only the retain set, thereby inducing catastrophic forgetting of the forget set \citep{golatkar2020eternalsunshinespotlessnet, warnecke2023machineunlearningfeatureslabels}. %
\textit{Gradient Ascent (GA)} updates the model in the direction that maximizes the loss on the forget set, encouraging removal of the corresponding information \citep{thudi2022unrollingsgdunderstandingfactors, graves2020amnesiacmachinelearning}. %
\textit{Random Label (RL)} perturbs the learned representation by assigning random labels to the forget set and fine-tuning the model on the entire dataset \citep{hayase2020selectiveforgettingdeepnetworks, golatkar2020eternalsunshinespotlessnet}. %
\textit{Gradient Ascent–Gradient Descent (GAGD)} applies GA to the forget set and GD to the retain set, aiming to balance removal and preservation \citep{kurmanji2023unboundedmachineunlearning}.
\textit{Fine-Tuning with L1 Regularization (FT$+$L1)} encourages parameter sparsity through L1 regularization, improving unlearning effectiveness via pruning effects \citep{jia2024modelsparsitysimplifymachine}.
\textit{Saliency Unlearning (SU)} performs RL-style unlearning by selectively updating only salient parameters based on gradient analysis \citep{fan2024salunempoweringmachineunlearning}.

\citet{chen2023boundaryunlearning} performed unlearning by encouraging the forget set to be classified as the nearest incorrect class, rather than its original class.
\citet{lin2023erm} proposed an unlearning approach that leverages knowledge transfer techniques to convey only the information from the retain set.
\citet{foster2023fastmachineunlearningretraining} introduced a method based on Fisher Information to identify and remove parameters that contain information about the forget set.
Additionally, \citet{chundawat2023badteachinginduceforgetting} employed a distillation-based approach with a random model to ensure the final model behaves as if it had never learned the forget set.
\citet{cotogni2024duckdistancebasedunlearningcentroid} proposed shifting the features of forget samples toward the centroid of their nearest class as a way to achieve unlearning.
\citet{di2024labelsmoothingimprovesmachine} improved the traditional gradient ascent-based method by incorporating label smoothing for better performance.
Similar to \citet{fan2024salunempoweringmachineunlearning}, methods based on saliency information have also been proposed, applying selective parameter masking \citep{torkzadehmahani2024improvedlocalizedmachineunlearning, malekmohammadi2025sharpnessawareparameterselectionmachine}.

\section{Spectral Information Analysis}
To analyze highly complex neural networks, it is helpful to use spectral information.
There exist studies on spectral analysis of neural network kernels. In \citet{yang2020finegrained}, spectral decomposition was performed on the neural tangent kernel~\cite{jacot2020neural} to analyze the initial distribution as well as the training and generalization properties of the network.
On the other hand, there also exist studies analyzing the feature space of neural networks. Several studies~\cite{ramesh2018spectral, harkonen2020ganspace, shen2021closed, choi2022do} have aimed to predict the manifold structure and identify disentanglement directions using spectral analysis in the embedding (latent) space of GANs. \citet{pmlr-v97-chen19i} use Singular Value Decomposition (SVD) to observe the embedding space and reported that dominance of the first eigenvector is the key to transferability.

Inspired by such spectral analysis methods in feature spaces, in \cref{chp:clusteremp}, we find that a subeigenspace formed by the first eigenvector of each seen class in the metric learning model preserves more than half of the information; that is, the first eigenvector dominates the feature space and the effective dimension is small. While this reduction in effective dimensionality may degrade discriminability, it can enhance transferability across different classes, as the features are more concentrated compared to high-dimensional spaces.

\section{Weight Initialization}
To stabilize and accelerate training, various weight initialization methods~\cite{balduzzi2017shattered, zhang2019fixup, schneider2022correlated} have been proposed, highlighting their importance. Random initialization of neural networks was introduced in~\cite{glorot2010understanding} and further refined in~\cite{he2015delving}, becoming widely used in computer vision research.
As shown in~\cite{10.1007/978-3-030-30484-3_15,das2021datadriven,yam2002independent,duch1997initialization}, if the weights of the neural network represent data clusters, they are well-suited for classification tasks and can accelerate training. In particular, PCA-based initialization of neural networks was proposed in~\cite{8270079, krahenbuhl2015data, gan2015pca}. They attempted to initialize weights more uniformly to mitigate vanishing or exploding issues caused by miscalibrated weights. 
Following cluster informed initialization, in \cref{chp:ncinit}, we propose initializing the transferred classifier using the principal components of features, which can evaluate universal pre-trained networks to enhance transfer effectiveness.
In addition, by applying SVD to the feature space, transferability can be maximized when the first eigenvector dominates the others~\cite{pmlr-v97-chen19i}.
We calim that the domain generalization performance can be further improved by initializing classifiers with the first eigenvector by promoting dominance of the first eigenvector.

\chapter{Feature Learning of Classifiers and Their Low-Rank Approximations}
\label{chp:featuredecomp}

\section{Introduction}
Neural networks have demonstrated remarkable success through their ability to learn hidden representations, which are crucial for generalization \citep{damian2022neuralnetworkslearnrepresentations}.
 These learned features, especially those extracted from the penultimate layers, are semantically meaningful and transferable across tasks \citep{yosinski2014transferablefeaturesdeepneural, kornblith2019betterimagenetmodelstransfer}. 

\vspace{0.11cm}
 \begin{tcolorbox}[colframe=black, colback=white, rounded corners, boxrule=0.3mm, boxsep=0pt, arc=1mm]
Can we \textbf{capture the presence of feature learning in classification}?
\end{tcolorbox}
\vspace{0.11cm}

To address this, we consider a two-layer nonlinear network trained with a single gradient descent step on a mean-squared classification loss in the \textit{proportional regime} (in \cref{sec_ps}).
Then, we show that the dominant part of the trained feature function consists of random initialization and a \textit{spike component} (Def. \ref{def_fl}) associated with the training data (in \cref{sec_featuredecomposition}).

Our contributions are summarized as follows:\begin{itemize}[leftmargin=*, topsep=0pt, parsep=0pt]
    \item We analyze the classifier’s feature representation, providing insights into how feature extractors operate
    \item We generalize the distribution assumption of prior works to non-centered sub-Gaussian distributions and present novel proof techniques for classifier analysis (refer to Assumption \ref{assum_traindata}).
\end{itemize}

\section{Problem Statement}
\label{sec_ps}
\paragraph{Notations}
We denote by $\lVert\cdot\rVert$ either the $L^2$ or operator norm. Let $\odot$ be the Hadamard product and $A^{\circ k}$ be the Hadamard power. Constants $C, c>0$ and $\kappa \in \bR$ may vary from line to line.
Define $\llbracket d\rrbracket \triangleq \{1,2,\cdots,d\}$.
For $o, O, \Theta$ notations  regarding complexity, we follow \citet{nonlin24}.
The operator $\diag(\cdot)$ creates a matrix with the input vector elements placed along the diagonal.
Let $\indi{condition}$ be 1 if the condition is true and 0 otherwise.
Let \( m! \) be factorials of \( m \).
Let $n!!$ be double factorial. We define $(-1)!! = 0!! = 1$.
For $o_{\mathbb{P}}, O_{\mathbb{P}}, \Theta_{\mathbb{P}}$ notations, we follow \citet{nonlin24}
$\lVert\cdot\rVert_F $ is the Frobenius norm.
$\lVert\cdot\rVert_\infty$ is the infinity norm.
$\lVert \cdot \rVert_{\psi_2}$ is orlicz-2 norm
$\ve^{(i)}$ Standard basis vector with 1 at position $i$.
\( \lfloor n/2 \rfloor \) denotes the floor of \( n/2 \).
\( \Gamma(z) \) is the Gamma function.

\paragraph{Preliminaries of Hermite Polynomials}
We employ the probabilist's Hermite polynomials~\citep{szego1975orthogonal, bienstman2023mathematics, nonlin24}. We denote $H_k(x)$ as $k$-th Hermite polynomial. 

The $n$-th Hermite polynomials, $H_n(\cdot)$, are defined by the recurrence relation: $H_{n+1}(x) = x H_n(x) - n H_{n-1}(x), \text{ for } n \geq 1$, with the initial conditions $H_0(x) = 1, H_1(x) = x.$ Using this recurrence, we have $H_2(x)=x^2-1, H_3(x)=x^3 - 3x, \cdots$.  

Hermite polynomials can be represented in the following explicit form:
\[
  H_n(x) = (-1)^n e^{\frac{x^2}{2}} \frac{d^n}{dx^n} e^{-\frac{x^2}{2}}.
\]
for $n \in \mathbb{N}_0$.
Lastly, there is another expression:

\begin{equation} H_n(x) = n! \sum^{\floor{\frac{n}{2}}}_{m=0} \frac{(-1)^m}{m! (n-2m)!} \frac{x^{n-2m}}{2^m} \end{equation}

The probabilist's Hermite polynomials form an orthogonal set with respect to the standard normal weight function $\phi(x) = \frac{1}{\sqrt{2\pi}} e^{-\frac{x^2}{2}}$ on the interval $(-\infty, \infty)$. Their orthogonality condition is given by:
\[
  \int_{-\infty}^{\infty} H_m(x)\,H_n(x) \frac{1}{\sqrt{2\pi}} e^{-\frac{x^2}{2}} \, dx =  n! \indi{m=n}.
\]

\subsection{Hermite Coefficients of shifted ReLU}
\label{sec_hermite_coef_analysis}

One of the activation functions that satisfy our condition \ref{assum_activation} is shifted ReLU,
\begin{equation} \sigma(x) = \max(0, x) - \frac{1}{\sqrt{2\pi}}.\end{equation}

This enables a Hermite decomposition with coefficients given by \begin{equation} c_n = \frac{1}{n!} \E_z [\sigma(z) H_n(z)]. \end{equation}

Then the zeroth coefficient is calculated as 
\begin{equation}
	\begin{aligned}
		c_0 &= \E_z [\sigma(z) \times 1] = \E_z [\max(0, x)] - \frac{1}{\sqrt{2\pi}} \\
		&=  \int^\infty_0 x \phi(x) dx - \frac{1}{\sqrt{2\pi}} = 0
	\end{aligned}
\end{equation}

By the way, if $n \neq 0$, 
$\E [ \frac{1}{\sqrt{2\pi}} \times H_n] = \frac{1}{\sqrt{2\pi}} \E [  1 \times H_n] = \frac{1}{\sqrt{2\pi}} \E [  H_0 \times H_n] = 0 $ by orthogonality. Thus, the shift only affects $n=0$.

The coefficient \( c_n \) of the expansion of Shifted-ReLU is defined as:
\begin{equation} \label{eq_explicit_srelu_coef}
c_n = 
\begin{cases} 
0, & \text{if } n = 0, \\
\sum_{m=0}^{\lfloor n/2 \rfloor} \frac{(-1)^m \cdot 2^{\frac{n - 2m}{2} - m} \cdot \Gamma\left(\frac{n - 2m + 2}{2}\right)}{m! \cdot (n - 2m)! \cdot \sqrt{2 \pi}}, & \text{otherwise} .
\end{cases}
\end{equation}

\begin{figure}[h]
    \centering
\includegraphics[width=0.5\textwidth]{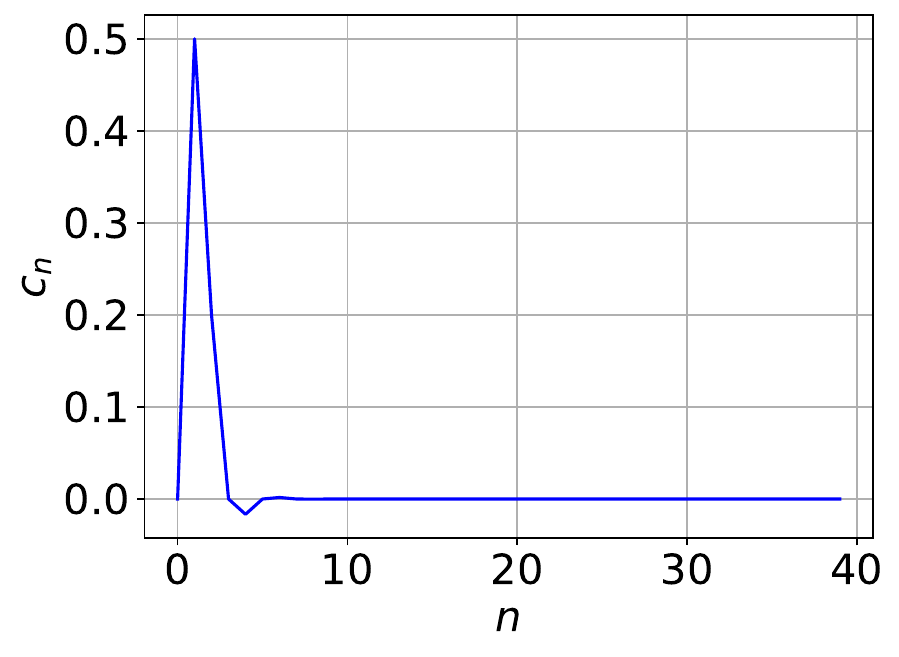}
    \caption{Hermite coefficient of shifted ReLU} 
    \label{fig_explicit_srelu_coef_calc}
\end{figure}

We directly calculate \cref{eq_explicit_srelu_coef} and obtain the following result in \cref{fig_explicit_srelu_coef_calc}.

\paragraph{Training Data} 
We consider a one-vs-one classification problem with $\mathrm{K}$ classes that constructs 
\(
\mathrm{P} \triangleq \binom{\mathrm{K}}{2}
\)
problems. Let $\mathscr{c}_1, \ldots, \mathscr{c}_{\mathrm{K}}$ denote the class-conditional distributions of the training data,
and the training dataset be $\mathcal{D} = (X, Y)$, where 
\(
X \in \mathbb{R}^{\ppn \times \ppd}  \text{ and }  Y \in \llbracket \mathrm{K} \rrbracket^{\ppn}.
\)
Here, 
\(
X = \bigcup_{k=1}^{\mathrm{K}} \big(\{ x \sim \mathscr{c}_k \} \times m \big),
\)
where $m$ is the number of instances per class and $\mathrm{K} m = \ppn$ \footnote{Our theorem also holds in imbalanced settings, but we use balanced settings here for simplicity.}.

\paragraph{Network Structure in the Proportional Regime} We consider two-layer networks in the proportional regime~\citep{ba22}, which represents a scenario where the network width and the size of the dataset are of similar scales. Let $\ppn$, $\ppd$, and $\ppN$ be sample size, data, and feature dimension, respectively. We perform our analysis under $\ppd/\ppn, \ppN/\ppn \rightarrow c$ as $\ppn, \ppd, \ppN \rightarrow \infty$.
Concretely, the initial weights of the first layer and the second layer are $W_0 \in \mathbb{R}^{\ppd\times \ppN}$ and $a_{ij}\in \mathbb{R}^\ppN$ for $i, j \in \llbracket\mathrm{K}\rrbracket \; \stt \; i<j$, respectively. These are initialized as $W_0[i] \sim Unif(\mathbb{S}^{\ppd-1})$ for $i\in \llbracket\ppN\rrbracket$ and $a_{ij}$ follows a Gaussian distribution $\mathcal{N}(0, \frac{1}{\ppN} I)$.

\paragraph{Optimization Problem} Denote the set of all network parameters as $\theta = \{W, a_{12}, \cdots, a_{\mathrm{K}-1, \mathrm{K}} \}$.  
Let $X_{ij}$ be a matrix in $\mathbb{R}^{2m\times \ppd}$, where the first $m$ rows contain samples $x \sim \mathscr{c}_i$ and the last $m$ rows contain samples $x\sim \mathscr{c}_j$. Let \( y \triangleq [1, 1, \dots, 1, -1, \dots, -1]^\top \in \mathbb{R}^{2m} \) be a vector consisting of \( m \) ones followed by \( m \) negative ones.
To classify the given data, we use the Mean Squared Error,
\begin{equation}
L(x,y;\theta)=\frac{1}{2n} \textstyle\sum_{i<j} \lVert y-\sigma(X_{ij}W)a_{ij} \rVert^{2}. 
\end{equation} The weight update for the first layer is given by $W = W_0 + G$, where $G \triangleq -\frac{\partial L}{\partial w}=\sum_{i<j}G_{ij}$, \stt
\begin{equation}
\label{grad}
	G_{ij}=-\frac{1}{n}\Big[X_{ij}^{\top}[(\sigma(X_{ij}W)a_{ij}-y)a_{ij}^{\top} \odot \sigma'(X_{ij}W)]\Big].
\end{equation}
We then introduce the assumptions for the theoretical analysis.
We omit the learning rate for simplicity, but it may be explicitly included as $\eta = \Theta(1)$ without affecting the proof.
\begin{assumption}[Activation Function]
\label{assum_activation}
Let $\sigma(x)$ be an element-wise activation \stt $\sigma^\prime, \sigma^{\prime\prime}, \sigma^{\prime\prime\prime}$ is bounded by $\lambda_\sigma$ almost surely.
It admits a Hermite decomposition\ie $\sigma(z) = \sum_{k=0}^{\infty} c_k H_k(z)$, where $c_k = \frac{1}{k!} \E[\sigma(z)H_k(z)]$ for a standard Gaussian $z$. 
We assume $c_0 = 0, c_1	> 0$  and $c_k^2 k! \leq C k^{-3/2 -w}$, for constants $C, w >0$ e.g., the Shifted ReLU, defined as $\max(x, 0) - \frac{1}{\sqrt{2\pi}}$.
\end{assumption}
\begin{assumption}[Training Data]
\label{assum_traindata}
We assume the class-conditional distributions $\mathscr{c}_i$ are non-centered Sub-Gaussians \citep{ver18, NEURIPS2021_46e0eae7, cole2024scorebased}, a necessary generalization for classification tasks involving non-identical distributions with bounded support. This extends common assumptions such as Gaussians and Gaussian mixtures (see Appendix \cref{tab_compare_relwork} for comparison).
\end{assumption}

To accommodate non-centered Sub-Gaussian distributions, we generalize Hermite expectation techniques from centered Gaussians to non-centered Sub-Gaussians (Lemma~\ref{lem_exp_aat_norm}, \cref{app_chp_hermite}), extending prior work on centered Gaussian cases \citep{od14, nonlin24}. We also adapt key results for centered Sub-Gaussians \citep{ver10, ver18} to the non-centered setting (\cref{app_sec_trun_subg}).

\section{Feature Decomposition}
\label{sec_featuredecomposition}
This section analyzes the one-step trained feature extractor in the proportional regime.
As a first step, we linearize the gradient $G$ in the proportional regime to approximate the trained feature.
\begin{theorem}[Gradient Approximation]
    \label{thm_rankone_bound}
Let $\mathbb{A}_{ij} \triangleq \frac{c_{1}}{n}X_{ij}^{\top}ya_{ij}^{\top}$, a rank-one structure for each $ij$-th classification problem. 
        Under Assumptions \ref{assum_activation} and \ref{assum_traindata}, and for sufficiently large $\ppn$,
    \begin{equation}
        \lVert G - \sum_{i<j} \mathbb{A}_{ij} \rVert \leq \kappa \frac{\log^2 \ppn}{\ppn}, \quad \text{w.p. } 1 - o(1).
    \end{equation}
\end{theorem}
For the proof, please refer to \cref{app_sec_onerank}.

Next, leveraging $\sum_{i<j} \mathbb{A}_{ij}$ and the Hermite decomposition of the activation $\sigma$, we deterministically decompose the one-step trained feature $F(x) = \sigma((W_0 + G)^\top x)$ into its dominant and residual components, in order to analyze the feature structure for new inputs based on its deterministic and dominant terms.

\begin{definition}[Spike Direction]
\label{def_beta}
    The \emph{spike direction} is defined as
    \(
    \beta_{ij} = \frac{1}{n} X_{ij}^\top y \in \mathbb{R}^{\ppd}.
    \)  If the distinction between $i$ and $j$ is not essential, we omit the subscripts.
\end{definition}

\begin{theorem} [Feature Decomposition]
\label{thm_final_feature_approx}
Under Assumptions \ref{assum_activation} and \ref{assum_traindata},
let 
$ \tilde X \in \mathbb{R}^{\ppn\times \ppd}$ follow Sub-Gaussian,
$L \triangleq \log n$, 
$F_{0,L} \triangleq \sum_{k=1}^L c_k H_k(\tilde X W_0)$, and, 
$s_L \triangleq \sum_{k=1}^{L}c_{1}^{k}c_{k}(\tilde X \sum_{i<j}\beta_{ij}a_{ij}^{\top})^{ok}$.
        \begin{equation}
            F = F_{0,L} + s_L + \Delta , \quad \text{w.p. } 1 - o(1),
        \end{equation} 
     where $\lVert s_L \rVert = \Omega (\sqrt \ppn)$, $\lVert F_{0,L} \rVert = \Theta(\sqrt \ppn)$, and $\lVert \Delta\rVert = o(\sqrt \ppn)$. 
\end{theorem}
Please refer to \cref{app_nonlin_sec} for the proof.

Under Theorems \ref{thm_rankone_bound} and \ref{thm_final_feature_approx}, it follows that for sufficiently large $\ppn$, the one-step trained feature is primarily described by the term $F_{0,L} + s_L$. Therefore, we introduce the deterministic Dominant Feature $F_L(x)$ below, which serves as the foundation for our subsequent analysis.

\begin{definition}[Dominant Feature $F_L(x)$] For sufficiently large $\ppn$, w.h.p and retaining only components of $F$ larger than $o(\sqrt{\ppn})$, we define the dominant feature $F_L$ as follows.
\label{def_fl} 
    \begin{equation} \label{eq_fl}
        F_L(x) \triangleq \underbrace{\sum_{k=1}^L c_k H_k( W_0^\top x)}_{F_{0,L}(x)} + \underbrace{\sum_{k=1}^L c_{1}^{k}c_k(\sum_{i<j} (\beta_{ij}^\top x )a_{ij}^{\top})^{\circ k}}_{s_L(x)}, 
    \end{equation}
where \( F_{0,L} \) is the approximated randomly initialized feature, and \( s_L \) is the trained \textit{Spike Component}.
\end{definition}
$F_L(x)$ defined in \cref{def_fl} represents the dominant part of the feature decomposition using the Hermite expansion for sufficiently large $\ppn$.

\section{Analysis in Additional Regimes}
\subsection{Linear activation}

When using a linear activation function, $\sigma(x)=x$, the loss becomes
\begin{equation}
L(x,y;\theta)=\frac{1}{2n}\Vert y-XWa\Vert^2.
\end{equation}

The corresponding gradient with respect to $W$ is
\begin{equation}
\begin{aligned}
    G &= -\frac 1 n [X^\top (XWa - y) a^\top]  \\
    &=\frac 1 n X^\top y a^\top - \frac 1 n X^\top X W a a^\top
\end{aligned}
\end{equation}

Notably, the $\mathbb{B}$ term that appears in the nonlinear setting vanishes entirely. In contrast, the $\mathbb{A}$ term remains due to the MSE objective, preserving the key quantity
\begin{equation}
    \beta=\frac{1}{n}X^\top y,
\end{equation}
which plays a central role throughout our analysis.

We now proceed to the feature-level analysis. Remark
\begin{equation}
    F_0(x)=W_0^\top x.
\end{equation}

After a single gradient update, the feature representation becomes
\begin{equation}
\begin{aligned}
    F(x)
    &= (W_0+G)^\top x \\
    &= W_0^\top x
    + \frac{1}{n}X^\top y\,a^\top x
    - \frac{1}{n}X^\top XWaa^\top x .
\end{aligned}
\end{equation}

By \cref{lemma_opbndabc}, the term
\begin{equation}
    -\frac{1}{n}X^\top XWaa^\top x
\end{equation}
is negligible. Therefore,
\begin{equation}
    F_L(x)=W_0^\top x + (\beta^\top x)a.
\end{equation}

We now compute the Cohesion (\cref{chp:clustertheory}) and Local Elasticity (\cref{chp:le}) quantities. Taking the expectation over $x\sim\mathcal N(\mu,I)$,
\begin{equation}
    \mathbb{E}_{x}[F_L(x)]
    = W_0^\top \mu + (\beta^\top\mu)a .
\end{equation}

Applying the inner product and then taking the expectation over the parameter initialization yields
\begin{equation}
\begin{aligned}
    &\mathbb{E}_\theta\!\left[
    \bigl(W_0^\top\mu+(\beta^\top\mu)a\bigr)^\top
    \bigl(W_0^\top\mu+(\beta^\top\mu)a\bigr)
    \right] \\
    &= \mathbb{E}_\theta\!\left[
    \mu^\top W_0W_0^\top\mu
    +2(\beta^\top\mu)\mu^\top W_0a
    +(\beta^\top\mu)^2 a^\top a
    \right] \\
    &= \|\mu\|^2 + (\beta^\top\mu)^2.
\end{aligned}
\end{equation}
Thus, cohesion is $\Vert \mu\Vert^2 + (\beta^\top \mu)^2 $ and LE is $(\beta^\top \mu)^2$.
These results suggest that the cohesion and LE phenomena studied in this work arise from the $\mathbb{A}$ term induced by updating neural features under the MSE objective. In this sense, our findings share the same underlying principle as \cite{nam2025positionsolvelayerwiselinear}, where a broad class of neural network dynamics can be explained solely by the use of MSE in linear network architectures.

\subsection{Infinite-Width Regime}

We now consider the classical infinite-width setting, where $n$ and $d$ are fixed while only $N \to \infty$. In this regime, \cref{lemma_opbndabc} simplifies as follows.

\begin{corollary}[Corollary of \cref{lemma_opbndabc}]
Suppose $n$ and $d$ are fixed and $N \to \infty$. Then, with probability $1-o(1)$,
\begin{equation}
    \begin{aligned}
        &\Vert \mathbb{A} \Vert \geq \frac{\kappa}{\sqrt{\ppN}}, \\
        &\Vert \mathbb{B} \Vert \leq \frac{C \log \ppN}{\ppN}, \\
        &\Vert \mathbb{C} \Vert \leq \frac{C \log \ppN}{\ppN}.
    \end{aligned}
\end{equation}
\end{corollary}

Consequently, we obtain an approximation result analogous to \cref{thm_rankone_bound}.

On the other hand, for \cref{thm_final_feature_approx}, we have
\[
\Vert F_{0,L}\Vert = \Theta(\sqrt n)=\Theta(1),
\]
since $n$ is fixed. Moreover,
\[
\Vert X\Vert = \Theta(1), \qquad
\Vert \beta\Vert = \Theta(1), \qquad
\Vert a\Vert = \Theta(1),
\]
which implies
\[
\left\Vert \sum_{k=1}^{L} c_1^k c_k \, X\beta a^\top \right\Vert
= \Theta(1).
\]
Therefore, the learned feature and the initialized feature remain of the same order. This corresponds to the lazy-training regime characterized by the Neural Tangent Kernel (NTK) framework \cite{jacot2020neuraltangentkernelconvergence}, where training stays close to initialization and the learned features do not become meaningfully distinguishable from the initial ones.

\section{Conclusion}
In this study, we investigated the feature learning of a two-layer classifier in the proportional regime by extending the conventional regression setting and introducing novel technical lemmas.
Our first theoretical results, summarized in \cref{thm_rankone_bound}, show that the gradient $G$ exhibits an almost Rank-$\mathrm{P}$ structure and can be expressed as $\sum_{i<j} \mathbb{A}{ij}$.
Bulid on above results, \cref{thm_final_feature_approx} demonstrates that the learned features are primarily composed of the \textit{spike component}, which maps new inputs via inner products with the data-label covariance $\beta{ij}$, and $F_{0,L}$, inherited from the random initialization.
This decomposition not only provides a clear characterization of the feature dynamics but also enables a tractable approximation through linear operations and polynomials without significant loss of information, facilitating an explicit closed-form representation of clustering criteria.
This approximation enables us to gain insights into the generalization to unseen data in clustering, as well as the geometric structure of unseen features. Furthermore, it provides a useful polynomial framework that can be leveraged for a range of theoretical analyses.

\chapter{Theoretical Study of Unseen Data Representation}
\label{chp:clustertheory}

\section{Introduction}
Neural networks learn effective feature representations, which can be transferred to new tasks without additional training.
A wide range of techniques, from open-set clustering \citep{roth2020revisiting} to vision-language models \citep{li2023blip2bootstrappinglanguageimagepretraining} and language models \citep{kojima2023largelanguagemodelszeroshot}, leverage feature transfer for downstream tasks.
Recent successes in feature transfer have been largely attributed to the increasing volume of available data \citep{brown2020languagemodelsfewshotlearners, radford2021learningtransferablevisualmodels, an2023unicomuniversalcompactrepresentation}.
However, the underlying theoretical conditions under which features can be effectively transferred remain underexplored. 
Using the deterministically learned polynomial approximation of a one-step trained classifier derived in the previous chapter, this work investigates feature transfer in networks trained for classification and identifies the conditions that enable effective clustering in unseen classes.

Among various applications, classification-based visual open-set clustering \citep{musgrave2020metriclearningrealitycheck} is a fundamental benchmark for evaluating feature transferability on unseen data.
The task typically involves training a classifier on one set of classes and then testing it on a disjoint set of unseen classes to assess whether the extracted features form cohesive and separable class-wise clusters in unseen data~\citep{wang2018cosfacelargemargincosine, seidenschwarz2021learningintrabatchconnectionsdeep, Deng_2022}.
Given this context, we aim to investigate feature transfer through open-set clustering with the following research questions:

\vspace{0.11cm}
 \begin{tcolorbox}[colframe=black, colback=white, rounded corners, boxrule=0.3mm, boxsep=0pt, arc=1mm]
Can we \textbf{identify the conditions under which features cluster effectively} in new distributions?
\end{tcolorbox}
\vspace{0.11cm}

Our contributions are summarized as follows: \begin{itemize} [leftmargin=*, topsep=0pt, parsep=0pt]
\item Higher \textit{train-unseen similarity} increases \textit{Cohesion}.
\item Higher \textit{train-unseen similarity} increases \textit{Separability} between data \textit{assigned} to different classes but reduces it otherwise.
\item Feature expressiveness improves as more \textit{spike directions} become non-orthogonal to the input.
\end{itemize}

Leveraging the dominant features, we identify conditions for effective clustering in unseen distributions.
\begin{figure}
    \centering
    \includegraphics[width=0.8\textwidth]{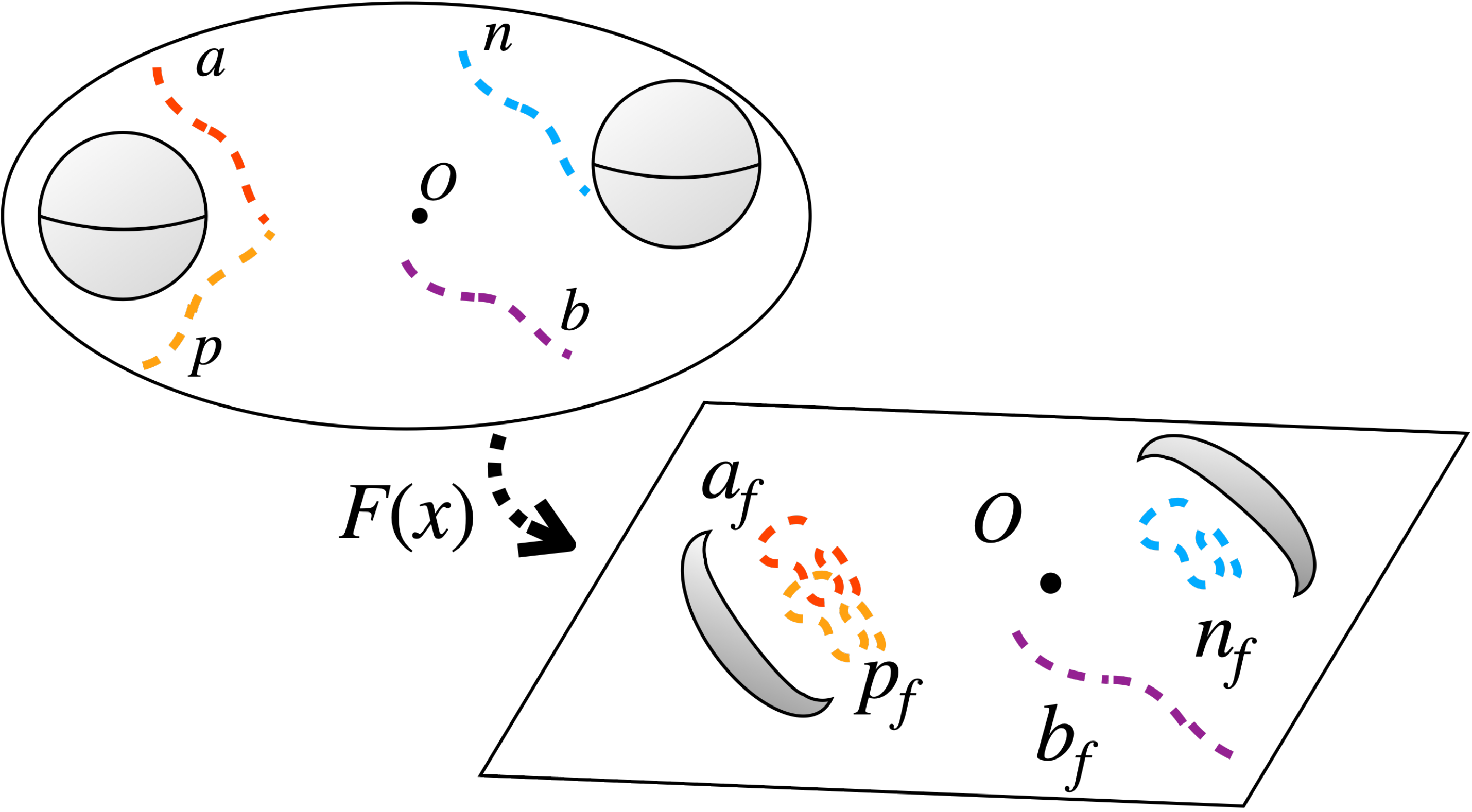}
	\caption{Mapping input data (left) to learned feature space (right); Training classes are solid balls, unseen classes $a$,$b$,$p$,$n$ are dashed lines. \textit{Cohesion}: Strong \textit{Cohesion} occurs for $a$,$p$,$n$, which have high similarity to the training data compared to $b$. \textit{Separability} of $a$,$n$: \textit{assigned} to different training class, they show high \textit{Separability}. \textit{Separability} of $a$,$p$: \textit{assigned} to the same training class, they exhibit low \textit{Separability}.}
    \label{fig:placeholder}
\end{figure}
First, we assess the intra-class \textit{Cohesion} and inter-class \textit{Separability} of trained features through numerical and analytical analysis, as standard measures of clustering performance~\citep{NIPS2011_a1d0c6e8, NIPS2015_67e103b0, liu2017largemarginsoftmaxlossconvolutional, pmlr-v139-li21k}. 
As a result, we find that \textit{Cohesion} increases as the \textit{train-unseen similarity} grows. 
Meanwhile, for \textit{Separability}, if classes are \textit{assigned} to different training classes, it also increases with the \textit{train-unseen similarity}; otherwise, it decreases, as shown in \cref{fig_main}.

Second, we analyze the ``spike component,'' the predominant element of the feature function in multi-class settings.
We show that the inner product between the \textit{spike component} and a new input governs the feature's expressiveness.
Specifically, the \textit{spike component} maps new inputs using a linear combination of randomly initialized classifier-head weights.
Therefore, we find that the \textit{spike direction} contributes to feature extraction  only when it aligns with the input data, as illustrated in \cref{fig_mcls_one_dir_lineplot}.

Empirically, we evaluate \textit{train-unseen similarity}, \textit{Cohesion}, \textit{Separability} under our theoretical assumptions using synthetic datasets.
As predicted by our analysis, \textit{Cohesion} and \textit{Separability} follow the expected trends with respect to \textit{train-unseen similarity}.

Moreover, we validate our analysis on real image benchmark datasets, including CAR, CUB, SOP, ISC, and ImageNet.
Our validation highlights the importance of the similarity between training classes and the input distribution for successful feature transfer.

\section{Clustering Criteria Analysis}
\label{sec_cca}
We analyze two key criteria, \textit{Cohesion} and \textit{Separability}, which capture intra-class compactness and inter-class distinction of features to identify the conditions under which features from unseen classes form coherent and separable clusters.  
We suggest that these quantities are governed by the \textit{train} ($\beta$)-\textit{unseen} ($\mu$) \textit{similarity} under \cref{cond_coh_sep_analysis_gauss_assumption} in binary classification.
Specifically, we express both \textit{Cohesion} and \textit{Separability} (\cref{def_cs}) as closed-form polynomials of $\beta^\top \mu$.

\begin{definition}[\textit{Train-Unseen Similarity}]
	\label{def_tus}
	Given the \textit{spike direction} $\beta$ in Definition \ref{def_beta} and the mean of the unseen distribution $\mu$, the 
	\textit{Train-Unseen Similarity} is defined as \( \beta^\top \mu \).
\end{definition}
\begin{condition}
\label{cond_coh_sep_analysis_gauss_assumption}
	Suppose $\ppn, \ppd, \ppN$ are fixed and sufficiently large. Under Assumptions \ref{assum_activation}, \ref{assum_traindata}, let \(\mathscr{c}_i = \mathcal{N}(\mu_i, I_\ppd)\) for $i \in \llbracket 2\rrbracket$ be the class conditional distributions. 
	Define $\rho_{k, k^\prime, r, r^\prime} > 0$ to depend only on $\ppN$ and $\ppd$, and to be independent of $\mu$ and $\beta$, as in \cref{def_rhos}.
\end{condition}
\begin{definition}[\textit{Cohesion} and \textit{Separability}]
	\label{def_cs}
	We define two clustering performance criteria as functionals based on the inner product similarity between features, for given any feature $G$:
\begin{equation*}
\mathcal{C}(G) \triangleq \E_{\theta}[ \E_{x \sim \mathscr{c}} G(x)^{\top} \E_{x^\prime \sim \mathscr{c}} G(x^\prime) ],
\end{equation*}
\begin{equation*}
\mathcal{S}(G) \triangleq -\E_{\theta}[ \E_{x \sim \mathscr{c}_{1}} G(x)^{\top} \E_{x^\prime \sim \mathscr{c}_{2}} G(x^\prime) ].
\end{equation*}

\textit{Cohesion} $\mathcal{C}(G)$ quantifies the expected inner product similarity between i.i.d. features belonging to the same class $\mathscr{c}$, with the expectation taken over network parameters $\theta$.
\textit{Separability} $\mathcal{S}(G)$ quantifies the expected dissimilarity between independent features from different classes $\mathscr{c}_1$ and $\mathscr{c}_2$, again with the expectation taken over $\theta$.
\end{definition}

To reduce redundancy and complexity, we first introduce the following notation.

\begin{definition}
    \label{def_rhos}
    Given fixed $N, d \in \bR$, $e_1$ s.t. the  first standard basis of euclidean space, $\mu_1, \mu_2 \in \bR^d$,  $\hat \mu$ is normalized vector to unit length and let 
    \begin{equation}
        \begin{aligned}
            & S^{(1)}_{d, k} = \E_{w\sim Unif( \mathbb{S}^{d-1} )} [(w^{\top} e_1)^{k}] \in \mathbb{R}_+ \\
            & S^{(2)}_{d, k, k^\prime} =  E_w[ (w^{\top} \hat{\mu_1})^k (w^{\top} \hat{\mu_2})^{k^\prime} ] \\
            & \rho^{(1)}_{k, k^\prime} = N S^{(1)}_{d, k+k^\prime} \indi{k+k^\prime \text{ is even}} \in \mathbb{R}_+ \\
            & \rho^{(2)}_{k, k^\prime}(\cos(\mu_1, \mu_2)) = NS^{(2)}_{d, k, k^\prime} \indi{k+k^\prime \text{ is even}}  \in \mathbb{R}_+\\
            & \rho^{(3)}_{k, k^\prime, r} = \frac{c_1^{k} S^{(1)}_{d,k^\prime}}{N^{\frac{k}{2} -1 }}
                \binom{k}{r}
                (r-1)!! (k-1)!!
                \indi{ k,k^\prime,r \text{ is even}}  \in \mathbb{R}_+ \\
            & \rho_{k, k^\prime, r, r^\prime} = \frac{2c_1^{k+k^\prime} S^{(1)}_{d,k}}{N^{ \frac{k +k^\prime}{2} -1 }}
                \binom{k^\prime}{r^\prime}
                (r^\prime-1)!! (k^\prime-1)!!
                \indi{ k,k^\prime,r^\prime \text{ is even}}  \in \mathbb{R}_+
        \end{aligned}
    \end{equation}
    
	We note that $\rho^{(1)}_{k, k^\prime},  \rho^{(3)}_{k, k^\prime, r} >0$.
    For \( S^{(2)}_{d, k, k'} \), it depends on \( \cos(\mu_1, \mu_2) \). As \( \cos(\mu_1, \mu_2) \) increases, \( S^{(2)}_{d, k, k'} \) grows, while it decreases as \( \cos(\mu_1, \mu_2) \) decreases. \eg when \( \mu_1 = \mu_2 \), \( S^{(2)}_{d, k, k'} = S^{(1)}_{d, k + k'} \), and when \( \mu_1 = -\mu_2=  -S^{(1)}_{d, k + k'} \).
    \end{definition}

\paragraph{\textit{Cohesion} and \textit{Separability} for $s_L$}
Since $\nicefrac{\lVert F_{0,L} \rVert}{\lVert s_L \rVert} \rightarrow 0$ as $\ppn \rightarrow \infty$ by \cref{thm_final_feature_approx}, we focus on presenting $\mathcal{C}(s_L)$ and $\mathcal{S}(s_L)$\footnote{Empirical support for the dominance of $s_L$ in $\mathcal{C}(F_L)$ and $\mathcal{S}(F_L)$ is presented in \cref{sec_aymtotic}.}. 
\begin{proposition} [Cohesion of $s_L$]
	\label{prop_c_main} Following \cref{cond_coh_sep_analysis_gauss_assumption},  
	the \textit{Cohesion} $\mathcal{C}(s_L)$ for $\mathscr{c}$, is given by:
	\begin{equation} \label{eq_c_main}
	\mathcal{C}(s_L) = \sum_{\substack{k=1 \\ k' = 1}}^{L} c_k c_{k^\prime}  \Bigg[ \sum_{r = 0}^{k} \sum_{r' = 0}^{k'}  \rho_{k, k^\prime, r, r^\prime} \lvert\beta^{\top} \mu\rvert^{k+k^\prime-r-r^\prime} \lVert \beta \rVert ^{r+r^\prime} \Bigg].
	\end{equation}
\end{proposition}

\begin{proposition} [Separability of $s_L$]
	\label{prop_s_main} Under \cref{cond_coh_sep_analysis_gauss_assumption}, 
	the \textit{Separability} $\mathcal{S}(s_L)$ for $\mathscr{c}_1, \mathscr{c}_2$ yields:
	\begin{equation} \label{eq_s_main}
	\mathcal{S}(s_L) = - \sum_{\substack{k=1 \\ k' = 1}}^{L} c_k c_{k^\prime} \Bigg[ \sum_{r = 0}^{k} \sum_{r' = 0}^{k'}  \rho_{k, k^\prime, r, r^\prime} (\beta^{\top} \mu_1)^{k-r} (\beta^{\top} \mu_2)^{k^\prime-r^\prime} \lVert \beta \rVert^{r+r^\prime} \Bigg].
	\end{equation}	
\end{proposition}
The proofs of Propositions \ref{prop_c_main} and \ref{prop_s_main} are in \cref{app_sec_coh_sep_pf}.

In the above Propositions, $\mathcal{C}(s_L)$ and $\mathcal{S}(s_L)$ are computed in closed-form expressions and expressed as polynomials of \textit{Train-Unseen Similarity}.

\paragraph{\textit{Cohesion} and \textit{Separability} for $F_L$}

We introduce Propositions \ref{prop_c_full} and \ref{prop_s_full}, which serve as extensions of the main results presented in Propositions \ref{prop_c_main} and \ref{prop_s_main}. 
These extended versions incorporate the complete expansion of the dominant feature representation.

\begin{proposition} [Cohesion of $F_L$, extension of Proposition \ref{prop_c_main}]
	\label{prop_c_full} Following condition \ref{cond_coh_sep_analysis_gauss_assumption},  
	the \textit{Cohesion} of $F_L$ for $\mathscr{c}_i$, $i \in \llbracket 2\rrbracket$ is given by:
	\begin{equation} \label{eq_c_full}
		\begin{aligned}
		 \mathcal{C}(F_L) =\sum_{\substack{k=1 \\ k' = 1}}^{L} c_k c_{k^\prime} 
		\left[
		\begin{array}{l}
			\rho^{(1)}_{k, k^\prime} \lVert \mu \rVert ^{k+k^\prime}  \\
		 	+ 2\sum_{r^\prime=0}^{k^\prime}  
				\rho^{(3)}_{k, k^\prime, r^\prime}
			 	\lvert\mu^{\top} \beta\rvert^{k^\prime-r^\prime} \lVert \beta \rVert ^{r^\prime} \lVert \mu \rVert ^k \\
		 	+ \sum_{r = 0}^{k} \sum_{r' = 0}^{k'}  
			 	\rho_{k, k^\prime, r, r^\prime}
			 	\lvert\mu^{\top} \beta\rvert^{k+k^\prime-r-r^\prime} \lVert \beta \rVert ^{r+r^\prime}.
		\end{array}
		\right]
	\end{aligned}
	\end{equation}
\end{proposition}
\begin{proposition} [Separability of $F_L$, extension of Proposition \ref{prop_s_main}]
	\label{prop_s_full} Following condition \ref{cond_coh_sep_analysis_gauss_assumption}, 
	the \textit{Separability} of $F_L$ for $\mathscr{c}_1, \mathscr{c}_2$ is given by:
	\begin{equation} \label{eq_s_full}
		\begin{aligned}
		\mathcal{S}(F_L) =  -\sum_{\substack{k=1 \\ k' = 1}}^{L}
		\left[ 
		\begin{array}{l}
				\rho^{(2)}_{k, k^\prime}(\cos(\mu_1, \mu_2)) \lVert \mu_1 \rVert^k \lVert \mu_2 \rVert^{k^\prime} \\
				+\sum_{r=0}^{k}  \rho^{(3)}_{k, k^\prime, r}
					\lvert\mu_1^{\top} \beta\rvert^{k-r}
					\lVert \beta \rVert^{r^\prime} \lVert\mu_2\rVert ^{k^\prime} \\
				+\sum_{r^\prime=0}^{k^\prime}
					\rho^{(3)}_{k, k^\prime, r^\prime}
					\lvert\mu_2^{\top} \beta\rvert^{k^\prime-r^\prime} \lVert \beta \rVert^{r^\prime} \lVert\mu_1\rVert^k\\
	  			+\sum_{r = 0}^{k} \sum_{r' = 0}^{k'}
				  	\rho_{k, k^\prime, r, r^\prime}
					  (\mu_1^{\top} \beta)^{k-r} (\mu_2^{\top} \beta)^{k^\prime-r^\prime} \lVert \beta \rVert^{r+r^\prime}.
		\end{array}
		\right]
	\end{aligned}
	\end{equation}	
\end{proposition}

Also, $\mathcal{C}(F_L)$ and $\mathcal{S}(F_L)$, which include the $F_{0,L}$ term, are polynomials of the \textit{train-unseen similarity}.

\paragraph{Interpretation}
With the polynomial from, to identify conditions that improve the clustering criteria, we numerically evaluate $\mathcal{C}(F_L)$ and $\mathcal{S}(F_L)$ by varying \( \mu_1^{\top} \beta \) and \( \mu_2^{\top} \beta \).

\begin{figure}
	\centering
	\begin{minipage}{0.40\textwidth}
		\centering
		\includegraphics[width=\textwidth]{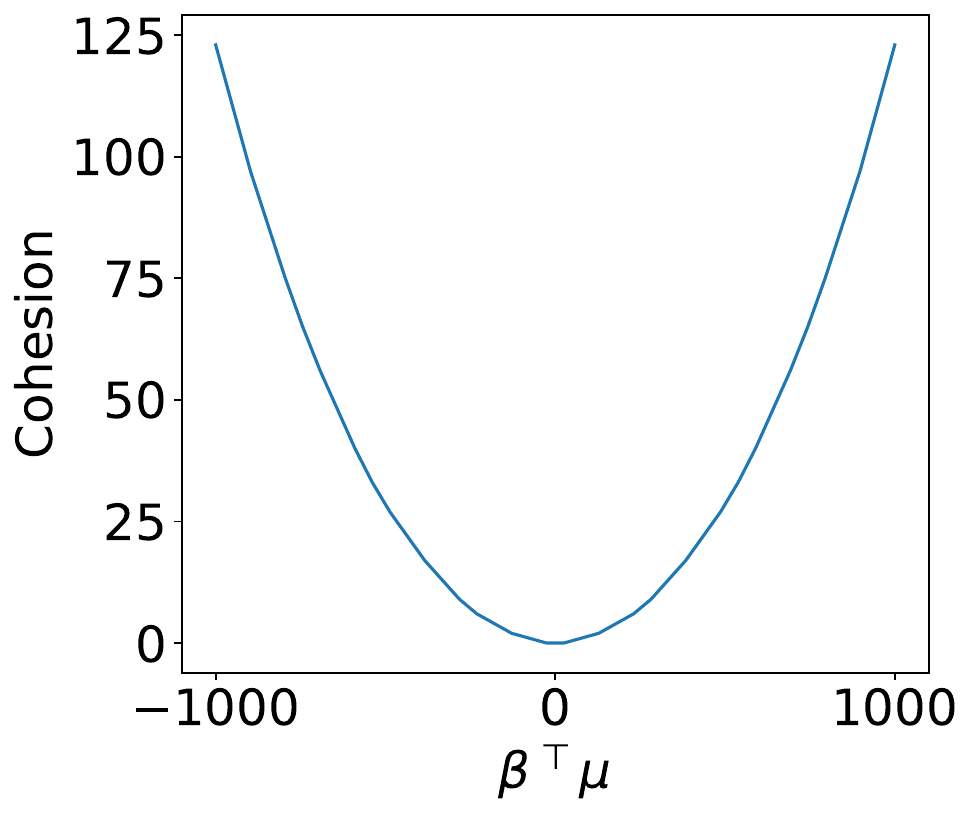}
		\caption*{(a) \textit{Cohesion} $\mathcal{C}(F_L)$}
	\end{minipage}
	\begin{minipage}{0.47\textwidth}
		\centering
		\includegraphics[width=\textwidth]{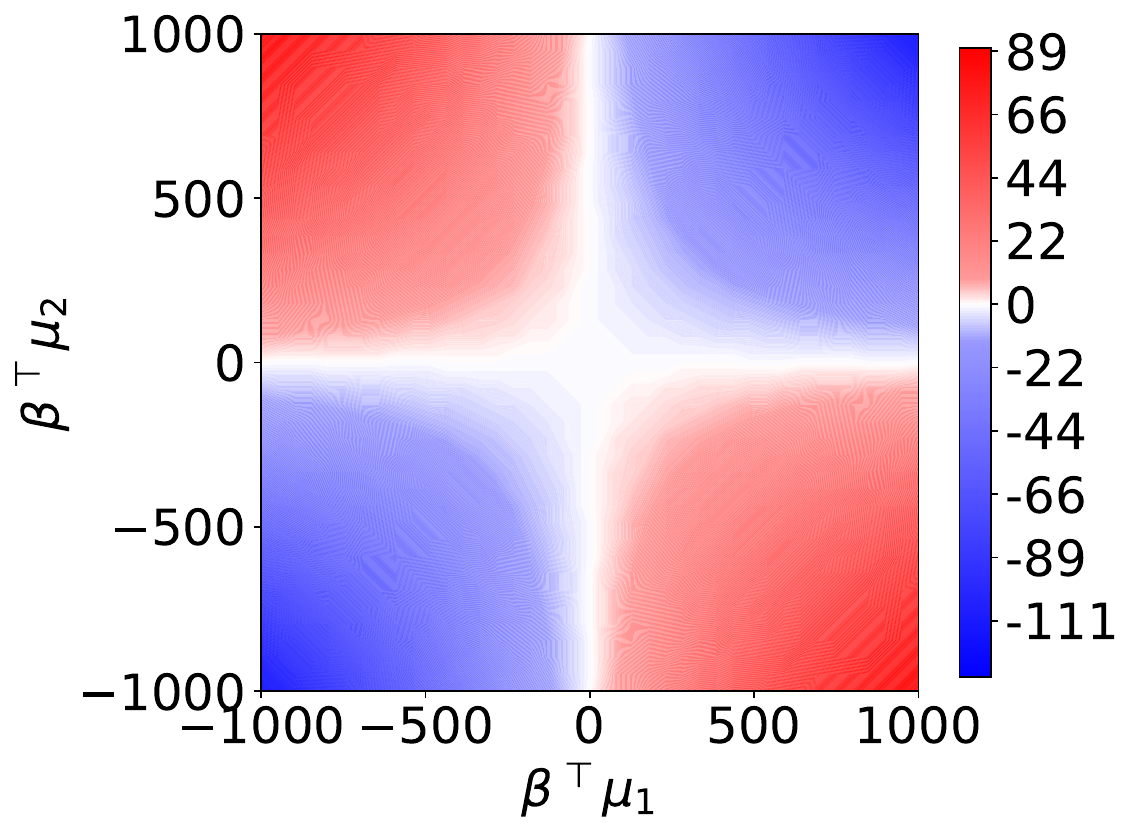}
		\caption*{(b) \textit{Separability} $\mathcal{S}(F_L)$}
	\end{minipage}
	\caption{F by adjusting $\beta^\top\mu_1$ and $\beta^\top\mu_2$. We set $\ppn=320000$, \( \mu_1 = -\mu_2 \in \mathbb{R}^\ppn \) and \( \lVert \mu_1 \rVert, \lVert \mu_2 \rVert, \lVert \beta \rVert = 1 \).}
	\label{fig_emp_obs_sep_coh}
\end{figure}

As illustrated in \cref{fig_emp_obs_sep_coh}, we find that \textit{Cohesion} increases with \( \lvert \mu^{\top} \beta \rvert \), i.e., as the ``unseen'' data becomes more aligned with the \textit{Spike Direction} $\beta$.
Also, \textit{Separability} rises when the magnitudes of \( \mu_1^{\top} \beta  \) and \(  \mu_2^{\top} \beta  \) grow with opposite signs and decreases when they grow with the same sign i.e., it increases when the two ``unseen'' classes are \textit{assigned} to different classes as explained below:

\begin{note}[Explanation of \textit{assignment} and \( \beta^\top \mu \)]
	\label{note_beta_mu_assign}
    $\beta$ represents the normal vector of the linear decision boundary in binary classification within the data space before training, \ie the direction that determines class assignment based on the sign of its inner product with the data.
    Therefore, the sign of \( \beta^\top \mu \) indicates the class \textit{assignment} of unseen data with mean $\mu$.
\end{note}

\begin{note}[Discussion on the $\lVert\beta\rVert$ term]
\label{normbeta_note}
    We note that when $\lVert\beta\rVert$ decreases, it reduces magnitude of term inside the brackets of Eqs. (\ref{eq_c_main}) and (\ref{eq_s_main}). This aligns with the intuitive notion that noisier training data leads to less transferable features.
    To illustrate, suppose the training data consists of two classes drawn from $c_1 \sim \mathcal{N}(\mu, I)$ and $c_2 \sim \mathcal{N}(R\mu, I)$, where $R$ is a rotation matrix. Then the spike direction converges (under large $n$) to $\beta \rightarrow \frac{1}{2} (\mu - R\mu)$ by law of large numbers
    $$\beta = \frac{1}{n} X^\top y = \frac{1}{n} X_i y_i = \frac{1}{2} (\frac{n}{2} \sum_{c_1} X_i - \frac{n}{2} \sum_{c_2} X_j) \rightarrow \frac{1}{2} (\mu - R \mu) .$$
    In the extreme case where $R = I$, the classes are indistinguishable and $\beta = 0$, eliminating both Cohesion and Separability. When $R = -I$, $\beta = \mu$, which yields maximal separation.
\end{note}

These two phenomena can be interpreted based on the property of the leading term $s_L$ in $F_L$. The phenomena follow the expressions inside the brackets of Eqs. (\ref{eq_c_main}) and (\ref{eq_s_main}). 
Furthermore, if the Shifted ReLU is used as the activation function, the analysis in \cref{sec_hermite_coef_analysis} shows that the first Hermite coefficient $c_1$ takes a significantly positive value, while the subsequent coefficients oscillate and gradually diminish in magnitude. This suggests that the positive contribution may dominate the summation \( \sum c_k c_{k^\prime} \), which is consistent with our empirical  observations. However, further investigation is required to validate this hypothesis rigorously.
Additionally, in \cref{sec_aymtotic}, we show that our theory tends to hold over a wider range as \( \ppn \) increases, and in \cref{normbeta_note}, we discuss the $\lVert \beta \rVert$ term.

\section{Spike Component Analysis}

This section examines the impact of the \textit{spike component} $s_L$ on $F_L = F_{0,L} + s_L$, specifically how  the learned component $s_L$ contributes to feature extraction for unseen inputs.
\begin{corollary}[Corollary of \cref{thm_final_feature_approx}]
\label{coro_spike_compo_analysis}
Let the inputs $x_1, x_2 \in \bR^{\ppd}$ and remark Dominant Feature $F_L(x) = F_{0, L}(x) + s_L(x)$ in \cref{def_fl}.
If $\lvert \beta^\top x_1 - \beta^\top x_2 \rvert \to 0$ (e.g., when $x_1, x_2 \perp \beta$). Then,
\vspace{-0.1cm}
\[
\lVert s_L(x_1) - s_L(x_2) \rVert \rightarrow 0 \quad \text{and} \quad
\lVert F_L(x_1) - F_L(x_2) \rVert \rightarrow \lVert F_{0, L}(x_1) - F_{0, L}(x_2)\rVert.
\]
\end{corollary}
\vspace{-0.1cm}
Corollary \ref{coro_spike_compo_analysis} shows how the dominant feature $F_L$ behaves under different conditions. Specifically,
if the direction of \( x \) is not orthogonal to \( \beta_{ij} \), then spike of \( \beta_{ij} \) involve feature extraction.
Conversely, when \( x \) is orthogonal to \( \beta_{ij} \), the impact of spike \( \beta_{ij} \) is eliminated, indicating that the training becomes irrelevant and the feature extractor relies solely on the random features.

\begin{figure}[ht]
\centering
    \begin{minipage}{0.49\textwidth}
        \centering
        \tdplotsetmaincoords{80}{89} %
        \begin{tikzpicture}[tdplot_main_coords, scale=1.3]
        \draw[->] (0,0,0) -- (0,2.5,0) node[anchor=north west]{};
        \draw[->] (0,0,0) -- (0,0,2.5) node[anchor=south]{};
        \draw[dashed] (0,0,0) -- (5,0,0) node[anchor=west]{$\beta_4$};
        
        \draw[->, color={rgb,255:red,255; green,100; blue,100}] (0,0,0) -- (0, {2*cos(30)}, {2*sin(30)}) node[anchor=south, xshift=5pt, yshift=-0.5pt]{$x_1$};
        
        \draw[->, color={rgb,255:red,100; green,100; blue,255}] (0,0,0) -- (0, {2*cos(60)}, {2*sin(60)}) node[anchor=south west, xshift=-2.9pt]{$x_2$};
        
        \draw[dashed, color={rgb,255:red,0; green,0; blue,0}] (0,0,0) -- (0, {2.5*cos(45)}, {2.5*sin(45)}) node[anchor=south west]{$\beta_1$};
        
        \draw[dashed, color={rgb,255:red,0; green,0; blue,0}] (0,0,0) -- (0, {1.5173}, {1.9868}) node[anchor=south west, xshift=-2pt, yshift=2pt]{$\beta_2$};
        
        \draw[dashed, color={rgb,255:red,0; green,0; blue,0}] (0,0,0) -- (0, {0.48483}, {2.4525}) node[anchor=south west, xshift=-3pt]{$\beta_3$};
        \tdplotsetrotatedcoords{0}{90}{90} %
        \tdplotdrawarc[tdplot_rotated_coords]{(0,0,0)}{2}{0}{90}{anchor=south west}{}
        \end{tikzpicture}
    \end{minipage}
    \begin{minipage}{0.49\textwidth}
        \centering
        \begin{tikzpicture}[scale=3]
            \foreach \x/\a in {0/4, 0.25/3, 0.5/2, 0.75/1} {
                \draw[->] (0, \x) -- (1, \x) node[anchor=west] {$a_{\a}$}; %
                \fill (0.5, \x) circle (1pt);
                \node[below left, font=\small] at (0.5, \x) {$O$}; 
            }
            \fill[color={rgb,255:red,200; green,0; blue,0}] (0.1, 1.0) circle (1pt);
            \node[right, font=\small] at (0.20, 1.0){ $\beta_i^\top x_1$};
            \fill[color={rgb,255:red,0; green,0; blue,200}] (0.65, 1.0) circle (1pt);
            \node[right, font=\small] at (0.75, 1.0){ $\!\beta_i^\top x_2$};
            
            \fill[color={rgb,255:red,200; green,0; blue,200}] (0.8, 0.75) circle (1pt);        
            \fill[color={rgb,255:red,0; green,0; blue,200}] (0.9, 0.5) circle (1pt);        
            \fill[color={rgb,255:red,200; green,0; blue,0}] (0.7, 0.5) circle (1pt);
            \fill[color={rgb,255:red,0; green,0; blue,200}] (0.92, 0.25) circle (1pt);
            \fill[color={rgb,255:red,200; green,0; blue,0}] (0.6, 0.25) circle (1pt);
            \fill[color={rgb,255:red,200; green,0; blue,200}] (0.5, 0.0) circle (1pt); 
    \end{tikzpicture}
    \end{minipage}
\caption{Illustration of $\beta_1$, $\beta_2$, $\beta_3$, and $\beta_4$. Including $\beta_1$ and $\beta_4$ does not contribute to distinguish $x_1$ and $x_2$.}
    \label{fig_mcls_one_dir_lineplot}
\end{figure}
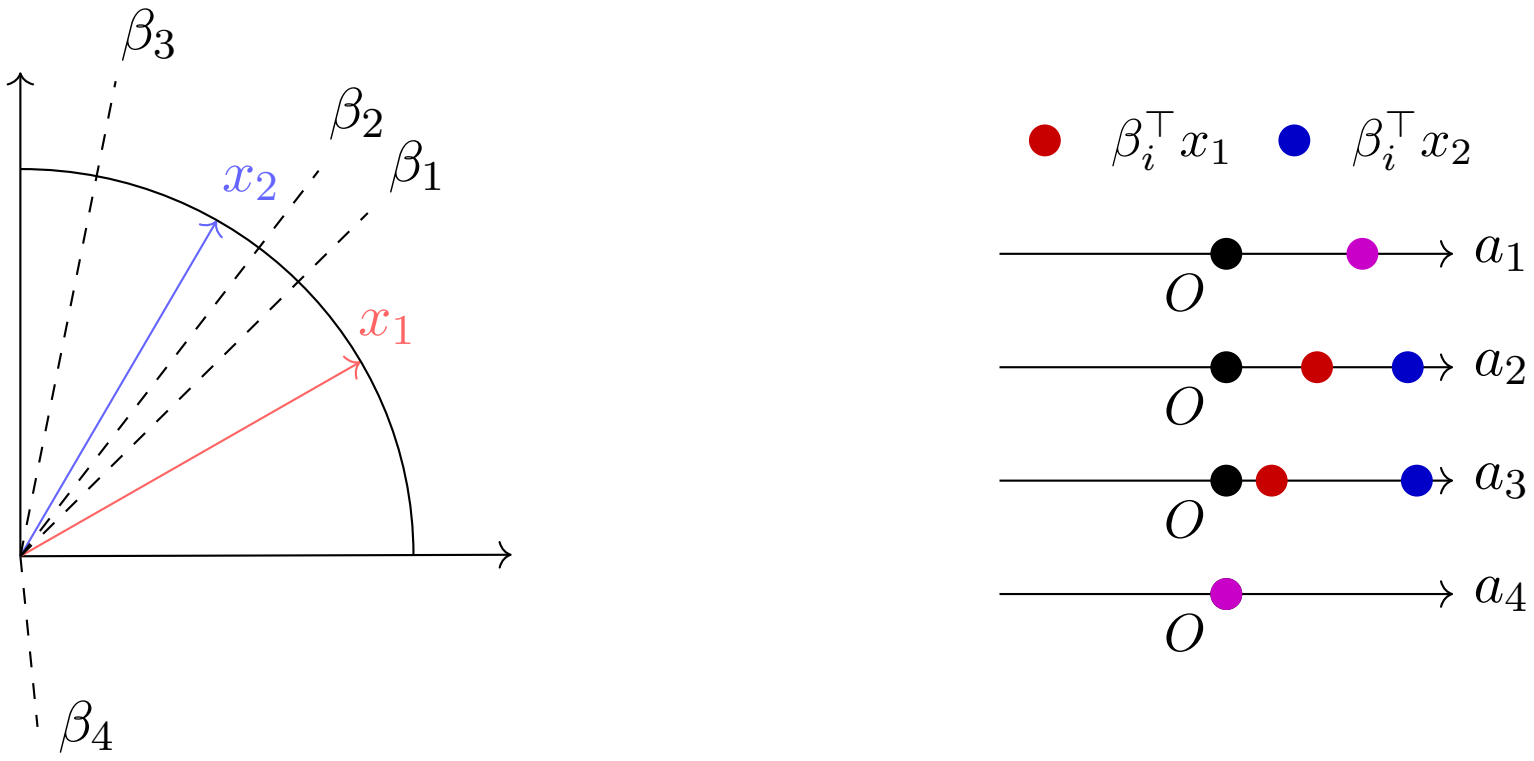

To demonstrate this, we define four $\beta$ directions based on two test inputs \( x_1, x_2 \in \mathbb{S}^{d-1}(\sqrt{\ppd}) \) as   
Midpoint \( \beta_1 = \frac{x_1 + x_2}{2} \),  
Interpolation \( \beta_2 = \frac{x_1 + 3x_2}{4} \),  
Extrapolation \( \beta_3 = \frac{-x_1 + 5x_2}{4} \), and  
Orthogonal \( \beta_4 \), a random unit vector orthogonal to both \( x_1 \) and \( x_2 \) s.t. \(\lVert \beta_i \rVert = \sqrt{\ppd} \), $ \forall i \in \llbracket 4\rrbracket$. 
By construction, \( \beta_1 \) and \( \beta_4 \) cannot contribute to distinguishing the two inputs via inner product, while $\beta_2$ and $\beta_3$ can distinguish the two inputs.
See \cref{fig_mcls_one_dir_lineplot} for an illustration.

We evaluate both the approximated features $F_L$ and the trained two-layer neural network $F$ on four binary classification tasks, where each task involves Gaussian distributions with means $\beta_i$ and $-\beta_i$ to form given \( \beta_i \), and covariance $0.1I$ with $\ppn = \ppd = \ppN = 2^{11}$.
For all non-empty combinations of $\beta_i$, the $L_2$ distances between $F(x_1)$ and $F(x_2)$, and between $F_L(x_1)$ and $F_L(x_2)$, are measured by varying the angle between $x_1$ and $x_2$ from 0 to $\frac{\pi}{2}$ radians.
The results are summarized using \textit{Expressibility}, defined as the maximum $L_2$ distance between two feature vectors for a given class combination, normalized by the global maximum distance observed across all combinations. This metric quantifies how well a representation distinguishes structural variations in the input space.
In other words, \textit{Expressibility} is the maximum feature distance achievable when two data points are rotated to maximize their angular separation. 

\begin{figure}[ht]
	\centering
	\begin{minipage}{0.45\textwidth}
		\centering
		\includegraphics[width=\textwidth]{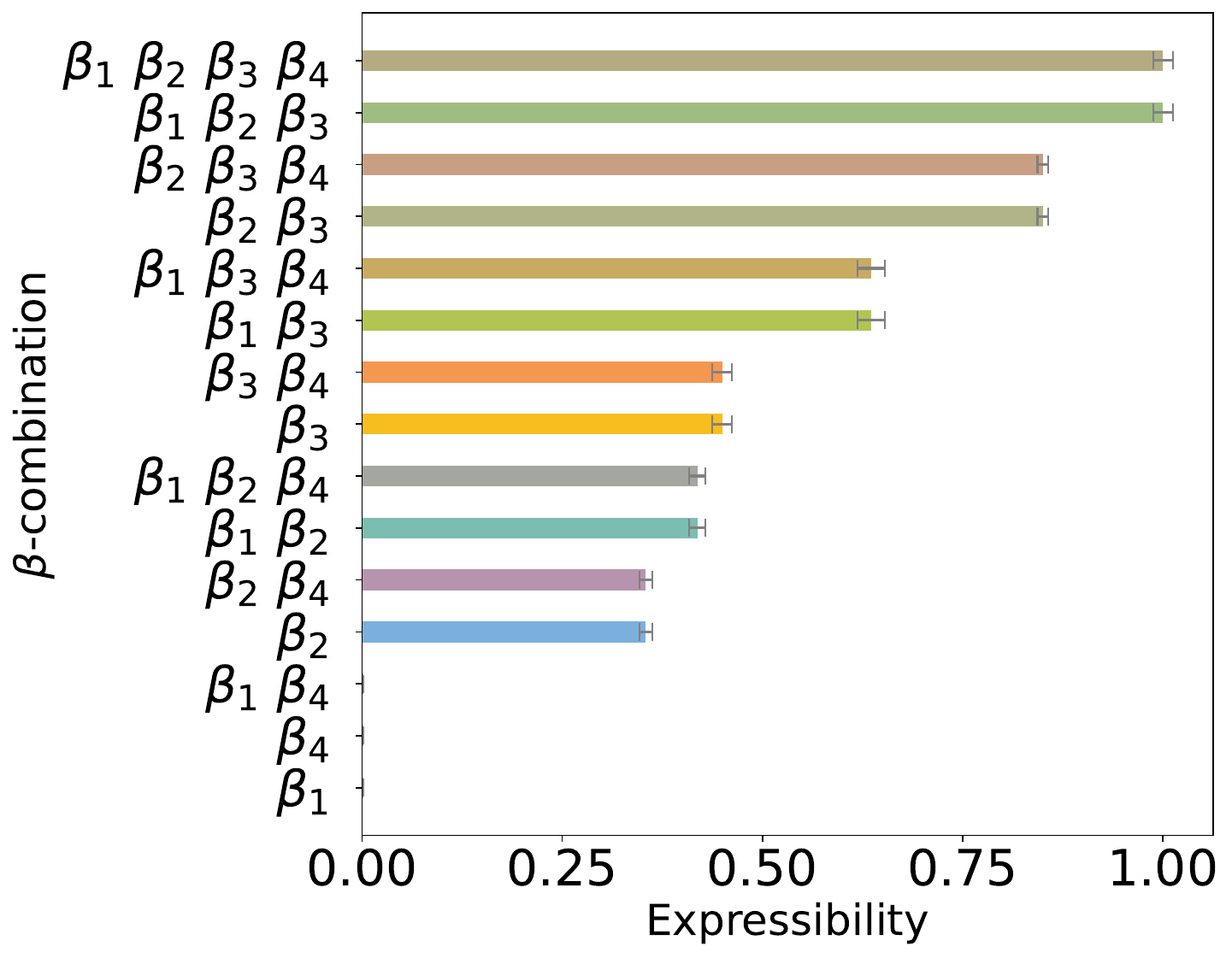}
		\caption*{(a) Theory}
	\end{minipage}
	\hfill
	\begin{minipage}{0.45\textwidth}
		\centering
		\includegraphics[width=\textwidth]{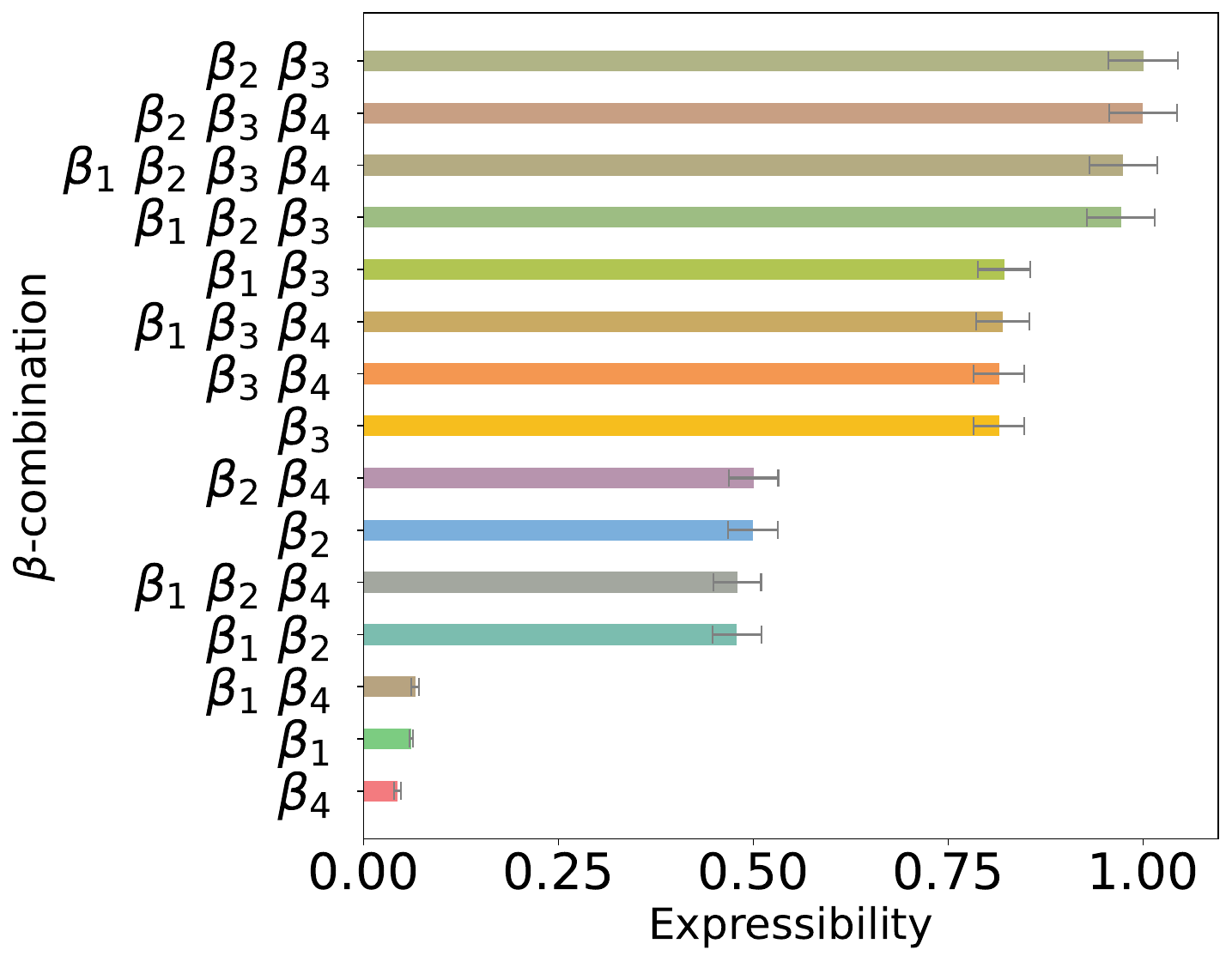}
		\caption*{(b) Two-layer Network}
	\end{minipage}

	\vspace{0.5em}

	\begin{minipage}{0.45\textwidth}
		\centering
		\includegraphics[width=\textwidth]{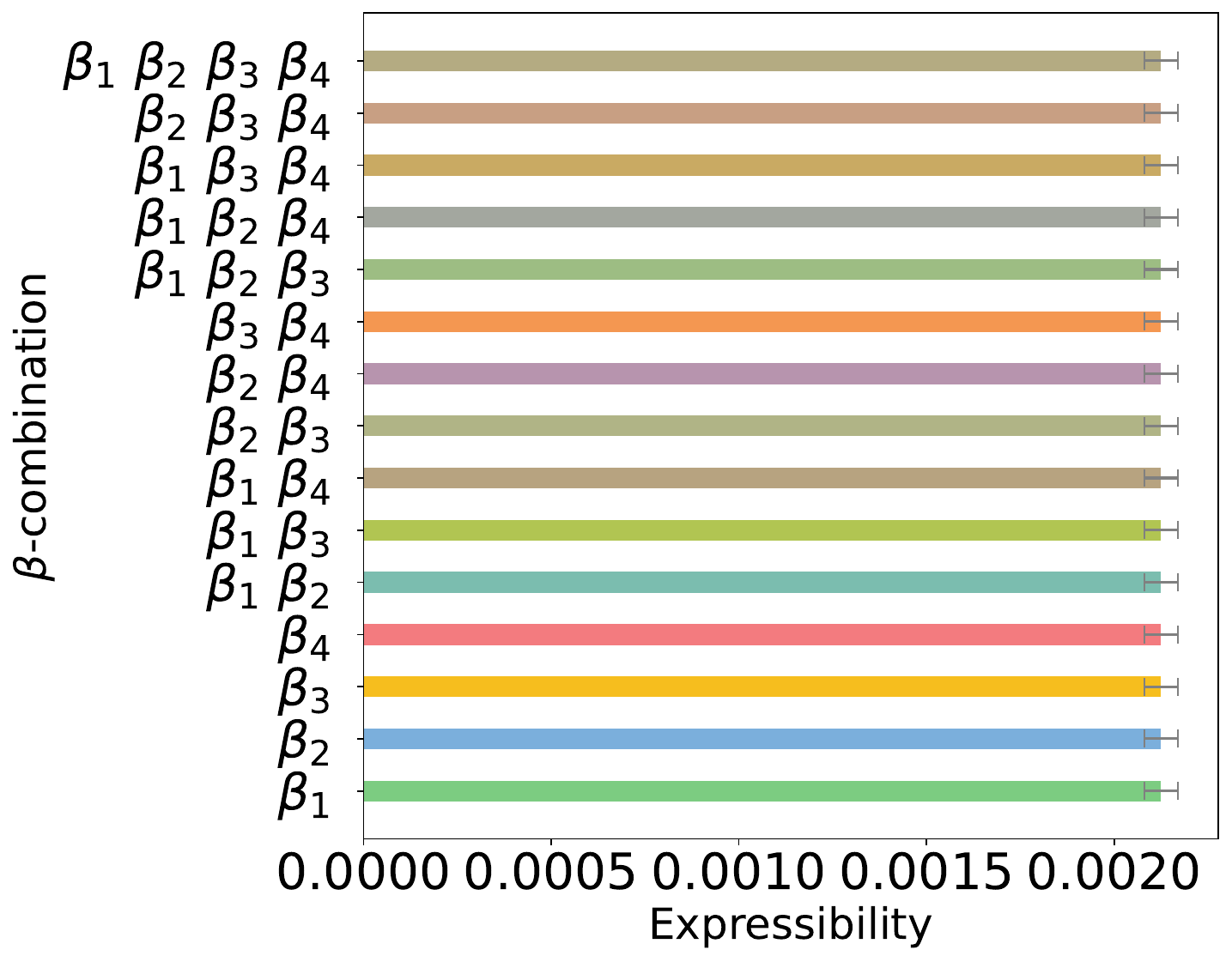}
		\caption*{(c) $F_{0,L}$}
	\end{minipage}
	\hfill
	\begin{minipage}{0.45\textwidth}
		\centering
		\includegraphics[width=\textwidth]{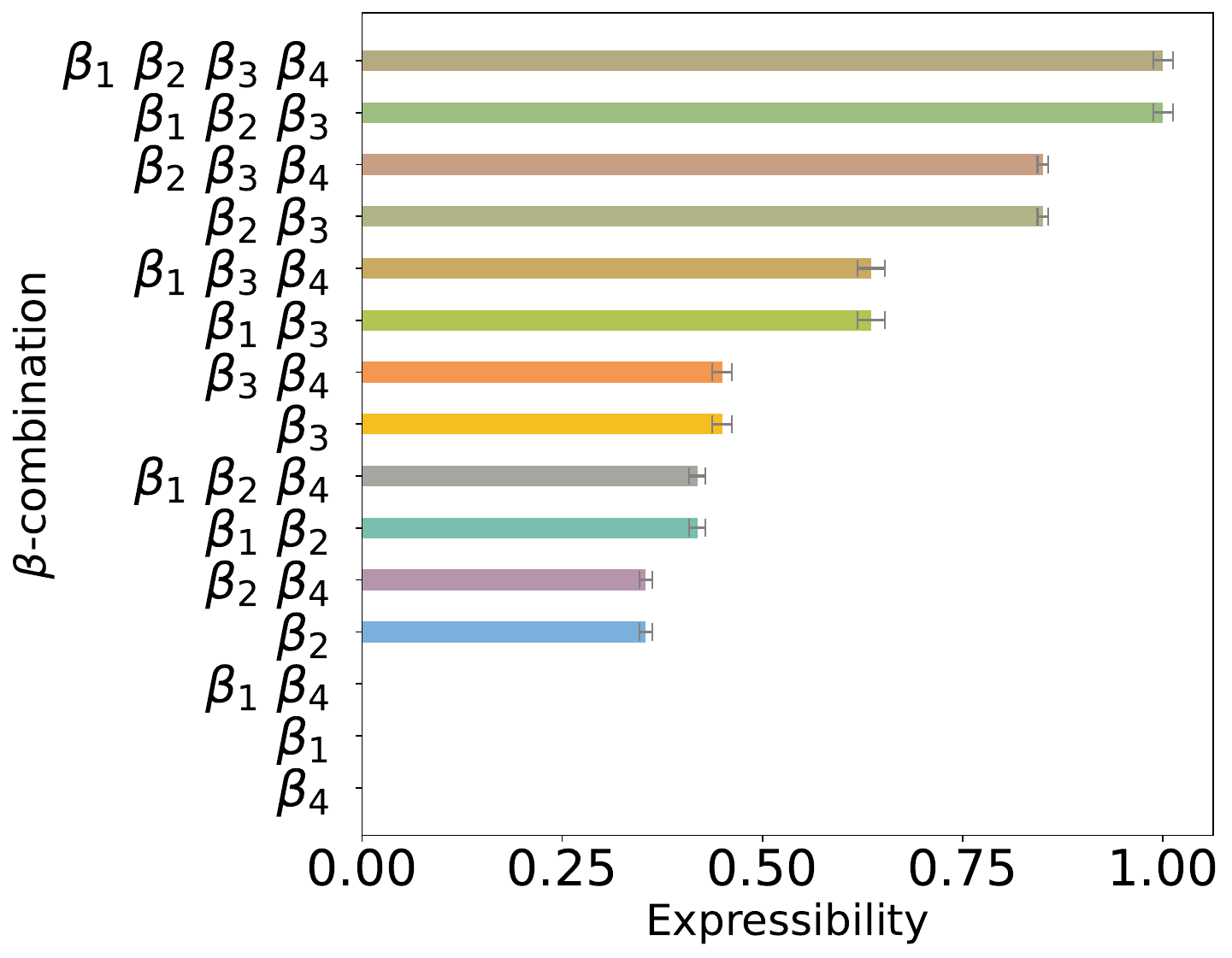}
		\caption*{(d) $s_L$}
	\end{minipage}

	\caption{
		\textit{Expressibility} measurement with $F, F_L, F_{0,L}, s_L$ over $\sum_k \binom{4}{k}-1$ combinations of $\beta_i$s. 
		All cases are strongly influenced by $\beta_2$ and $\beta_3$. 
		In contrast, directions $\beta_1$ and $\beta_4$ contribute little, leading to features being mapped to nearly identical positions when only these directions are used. 
		While $F_{0,L}$ is not influenced by training data and produces random features, $s_L$ exhibits behavior similar to $F$ and $F_L$, being primarily governed by $\beta_2$ and $\beta_3$.
	}
	\label{fig_mcls_vbar_all}
\end{figure}

As shown in \cref{fig_mcls_vbar_all}, features derived from $\beta_1$ and $\beta_4$ exhibit limited \textit{Expressibility}.
In contrast, features from $\beta_2$ and $\beta_3$ are more responsive to input variations, capturing meaningful structural differences.
When multiple expressive $\beta$s (e.g., $\beta_2$ and $\beta_3$) are combined, the resulting features are even more sensitive to input changes, reflecting improved representational capacity. These results suggest that training with structurally relevant training classes enhances feature \textit{Expressibility}, while incorporating unrelated classes as $\beta_1$ or $\beta_4$ has minimal impact.
Experiments isolating the contributions of the $F_{0,L}$ and $s_L$ components are in \Cref{fig_mcls_vbar_all} (c, d).
This decomposition confirms that the observed phenomenon primarily originates from $s_L$.

In summary, Consistent with $\beta_4$, $\beta_1$ also shows limited expressiveness. In addition, the $s_L$ component from $\beta_1$ and $\beta_4$ maps $x_1$ and $x_2$ to nearly identical feature vectors. In contrast, the $F_{0,L}$ component introduces some separability, suggesting that $F_L$ and $F$ calculated from less expressive $\beta$ can still extract weakly distinguishable features.

We also provide the original data used in the \textit{Expressibility} computation of \cref{origi_multi_analysis}. 

\section{Numerical Observation}
We conduct three experimental setups to validate our analysis using the clustering criterion.
In Experiments \RNum{1}–\RNum{3}, we examine how \textit{train-unseen similarity} (i.e., $\beta^\top \mu$) relates to \textit{Cohesion}, \textit{Separability} (as defined in \cref{sec_cca}), and Recall@1 under theoretical assumptions.
The choice of recall@1 is motivated by its ability to reflect clustering quality: when both \textit{Cohesion} and \textit{Separability} are high, the nearest neighbor is more likely to belong to the same class, leading to a higher recall@1.

 \begin{figure}[ht]
    \centering
    \begin{minipage}{0.66\textwidth}
        \centering
        \begin{minipage}{0.23\textwidth}
            \centering
            \includegraphics[width=\textwidth]{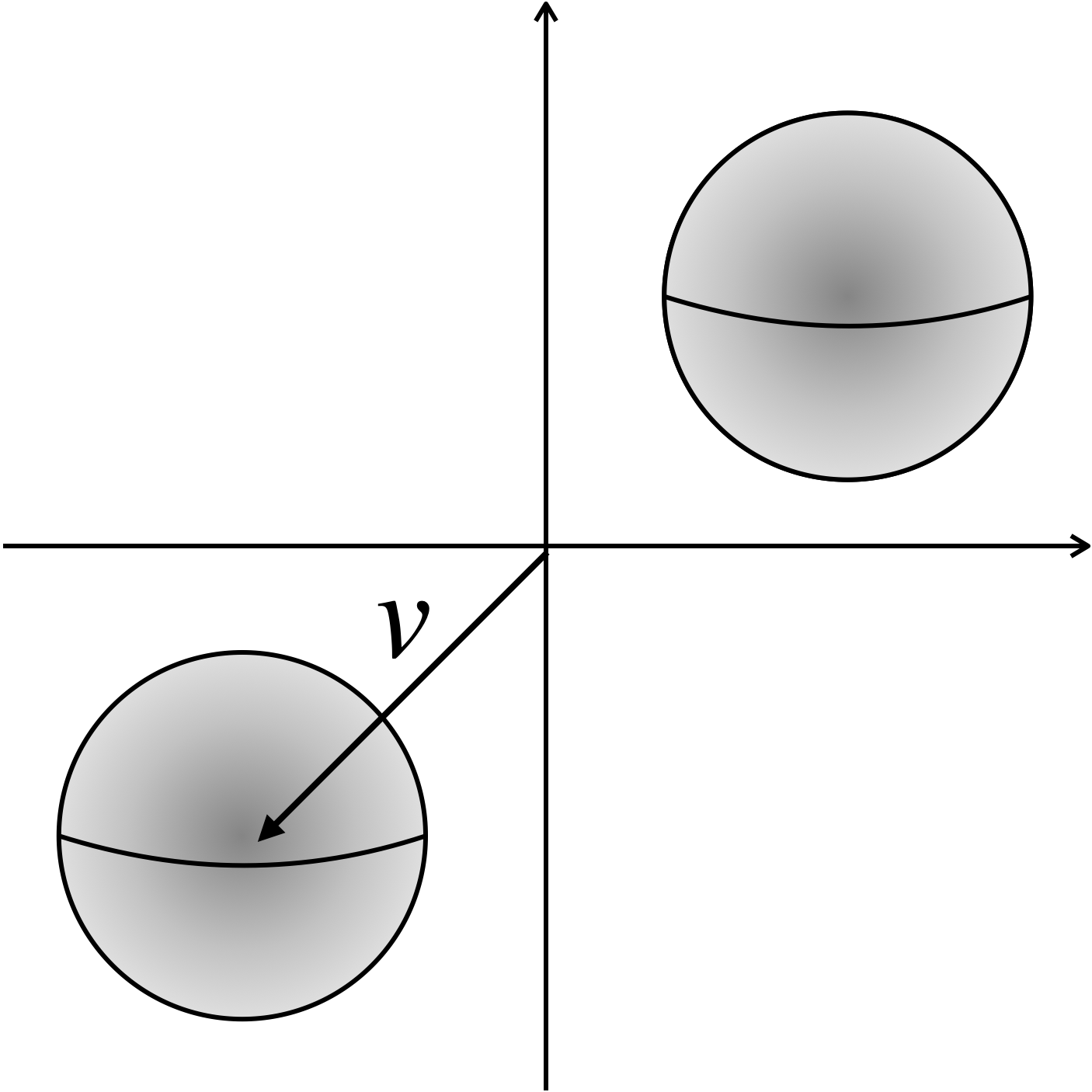}
        \end{minipage}
        \hfil
        \begin{minipage}{0.23\textwidth}
            \centering
            \includegraphics[width=\textwidth]{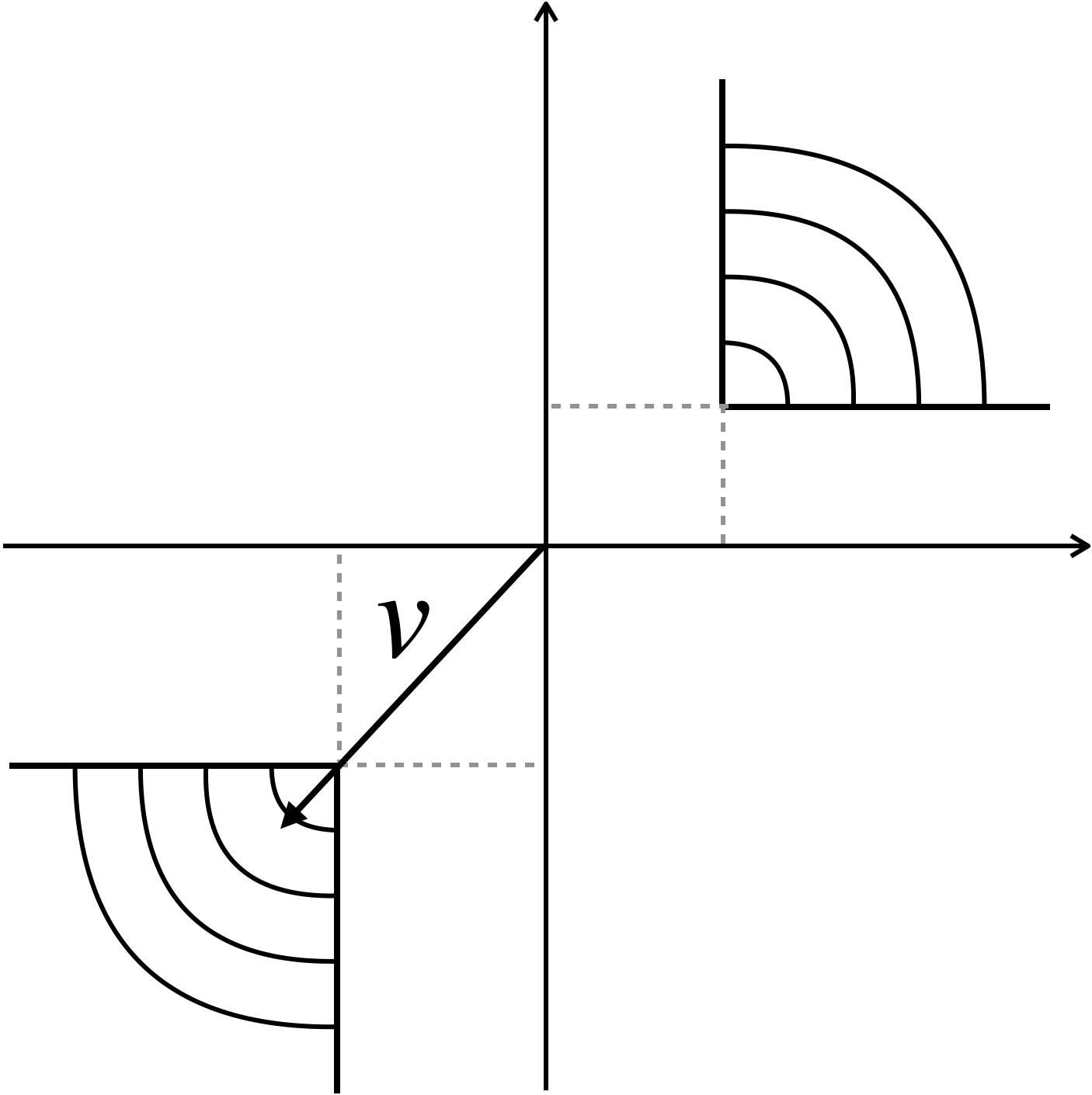}
        \end{minipage}
        \hfil
        \begin{minipage}{0.23\textwidth}
            \centering
            \includegraphics[width=\textwidth]{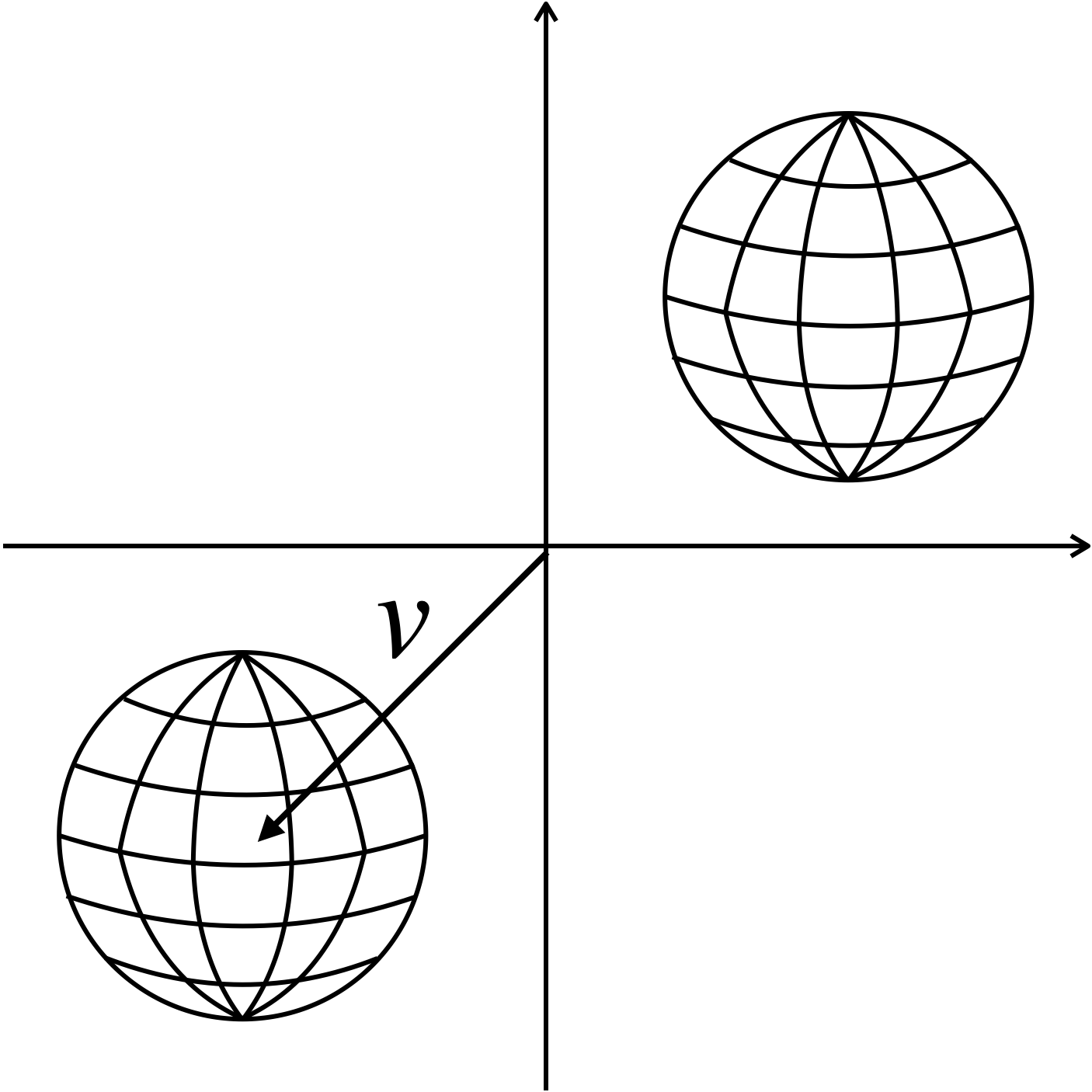}
        \end{minipage}
        \caption*{Train Data 1, 2, 3}
    \end{minipage}
    \hfil
    \begin{minipage}{0.33\textwidth}
        \centering
        \includegraphics[width=\textwidth]{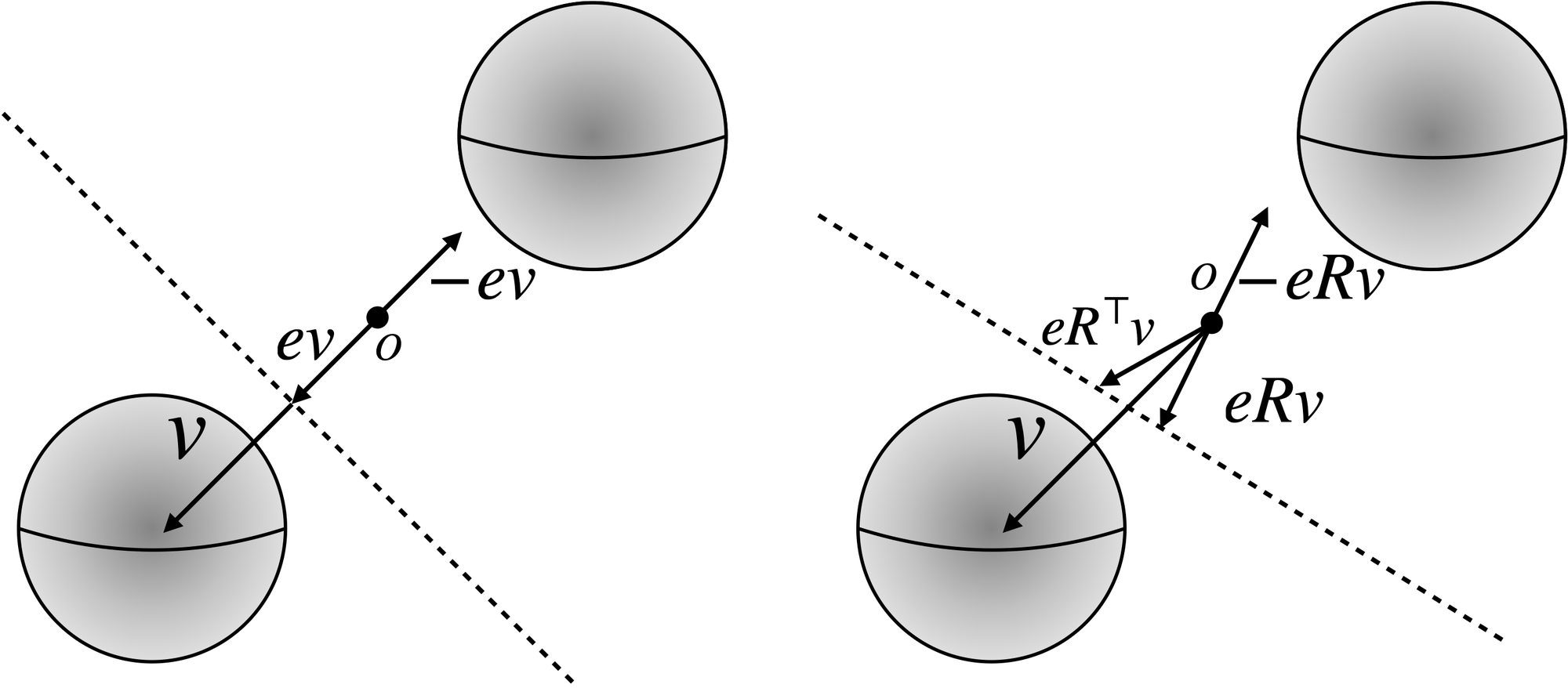}
        \caption*{Eval 1, 2}
    \end{minipage}
    \caption{Examples of training datasets (Data 1, 2, 3) and evaluation data Eval 1, 2.}
    \label{fig_syn}
\end{figure}

\subsection{Setup for Theory Vaildation}
This section introduces the setup for Experiments \RNum{1}, \RNum{2}, and \RNum{3}.

\paragraph{Synthetic Data Design} 
We set \( \ppd = \ppn = \ppN = 2^{11} \) and use Shifted ReLU.
Based on Assumptions \ref{assum_activation} and \ref{assum_traindata}, and \cref{cond_coh_sep_analysis_gauss_assumption}, we construct three types of non-centered sub-Gaussian training datasets—uniform ball, truncated Gaussian, and uniform sphere (Data 1, 2, and 3). All distributions are origin-symmetric. 
For illustration, see \cref{fig_syn}.
(Data 1) two uniform distributions over a radius-$\sqrt{\ppd}$ ball, 
(Data 2) two multi-dimensional element-wise truncated Gaussian distributions,
and (Data 3) two uniform distributions over a radius-$\sqrt{\ppd}$ sphere, symmetric about the origin \footnote{The Sub-Gaussian property is proven for Data 1 and 3 in \citet{ver18}, and for Data 2 in Lemma \ref{lem_tg_sg}.}.
The two means of training class are denoted as $v$ and $-v$, respectively.
For Data 1, 3, we set $v \triangleq 2r \cdot \mathbf{u}$, with $\mathbf{u} \sim \text{Unif}\left(\mathbb{S}^{\ppd-1}\right)$.
For Data 2, one class has support on $[1, \infty)$ across all dimensions, while the other class has support on $(-\infty, -1]$.

\paragraph{Evaluation Datasets}
For evaluation, we introduce two Gaussian test distributions—Eval $1$ and Eval $2$—parameterized by a translation vector \( e \) and a rotation matrix \( R \in \mathrm{SO}(n) \) which control the \textit{train-unseen similarity}. Specifically, as \( e \) increases from 0 to 1, \( \beta^\top \mu \) increases due to mean shift; similarly, as \( R \) approaches the identity matrix \( I \), \( \beta^\top \mu \) also increases due to rotational alignment.
Eval 1 and 2 use the projected Gaussian distribution, which is projected onto the mean direction of one training data $v$, as defined in \cref{note_proj_gauss}.

\begin{note}[Sampling projected Gaussian distribution]
\label{note_proj_gauss}
For Eval 1, let $\nu \triangleq ev$, $c=1$ and for Eval 2, let $\nu \triangleq Rev$, $c=10^{-1}$ with $e=0.01$ for Data 2 experiment and $e=0.008$ for Data 1 and 3 experiments. Note $R \in SO(d)$.
The projected Gaussian distribution is sampled as follows, 
\begin{equation}
    z - \frac{z^\top \nu \nu}{\lVert \nu \rVert^4} + \nu, \quad \text{where} \quad z \sim \mathcal{N}(0, cI).
\end{equation}
\end{note}

For Eval 1, we translate the mean of the projected Gaussian distribution with $e$; for Eval 2, we rotate the mean of the projected Gaussian distribution with $R \in \mathcal{R}$ and fixed $e$. 
Note that we generate distinct rotation matrices \( \mathcal{R} \) using the process in \cref{sec_rot_gen}.

\paragraph{Experiment Design} For each experiment, we utilize Data $1$, $2$, and $3$, with each dataset paired with a distinct evaluation dataset.
Expr. \RNum{1} uses two Eval $1$ distributions with translation parameter $e_1 \in [-0.9, 0.9]$ and $e_2 = -e_1$, so they are \textit{assigned} to opposite training classes.
Experiments \RNum{2} and \RNum{3} are based on two Eval $2$ distributions, each parameterized by a small-angle random rotation matrix \( R \) generated as described in  \cref{sec_rot_gen}. 
In Expr. \RNum{2}, considering the case where the datasets are \textit{assigned} to opposite classes, the first distribution uses \( R \), and the second distribution uses $-R$.
In Expr. \RNum{3}, considering the situation where the datasets are \textit{assigned} to the same class, the first distribution uses \( R \) and the second uses \( R^\top \).

\subsection{Results of Theory Vaildation}
\begin{figure*}[ht]
    \centering
       \begin{minipage}{0.31\textwidth}
        \centering
        \includegraphics[width=\textwidth]{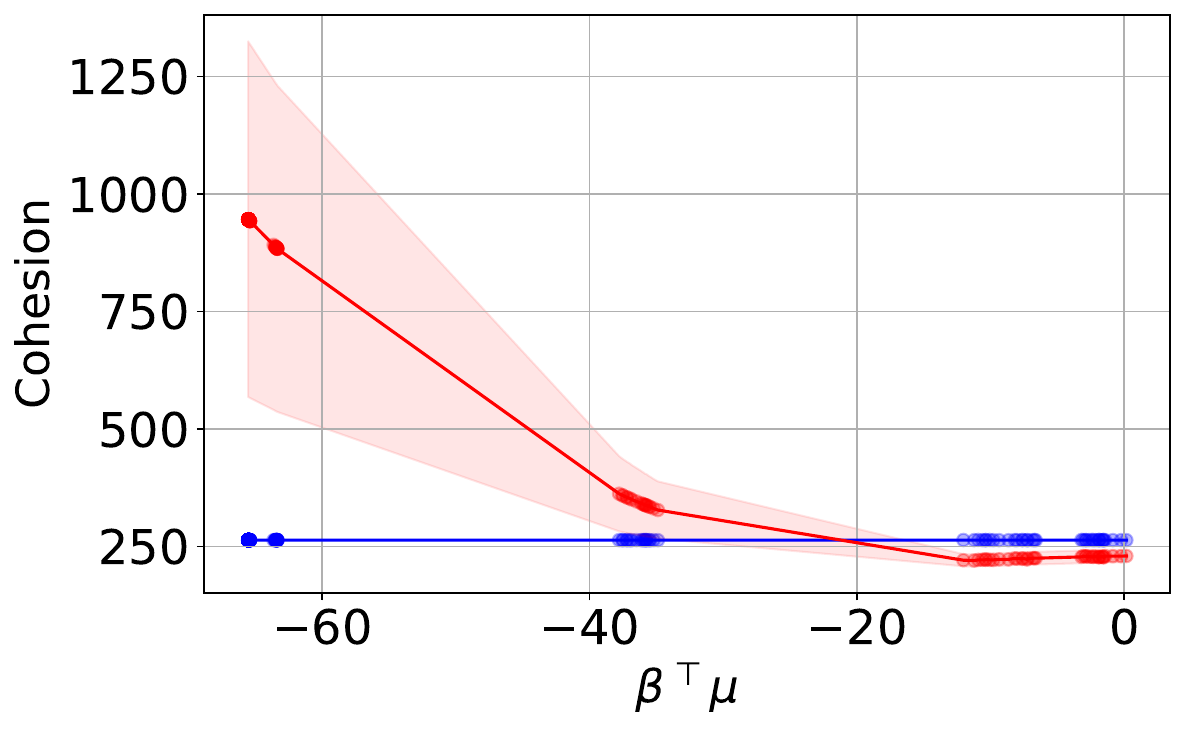}
        \caption*{\textbf{(a)} Coh.: Expr \RNum{2}}
    \end{minipage}
    \hfill
    \begin{minipage}{0.31\textwidth}
        \centering
        \includegraphics[width=\textwidth]{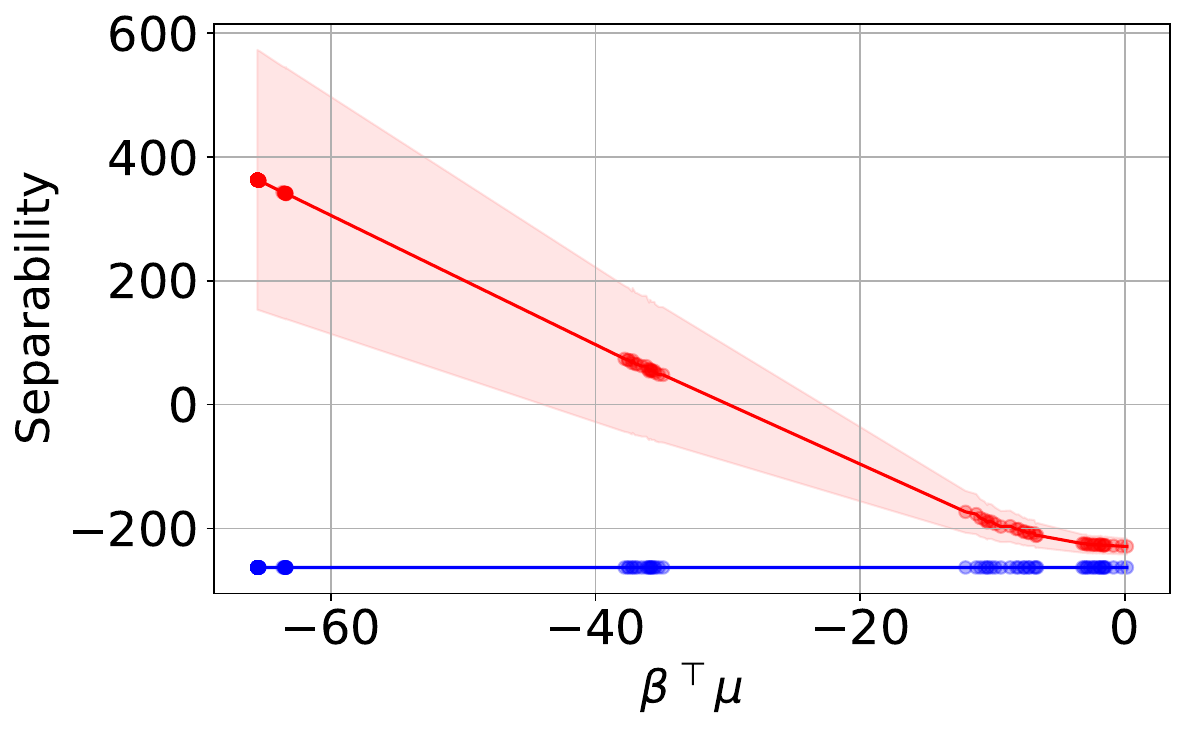}
        \caption*{\textbf{(b)} Sep.: Expr \RNum{2}}
    \end{minipage}
    \hfill
   \begin{minipage}{0.31\textwidth}
        \centering
\includegraphics[width=\textwidth]{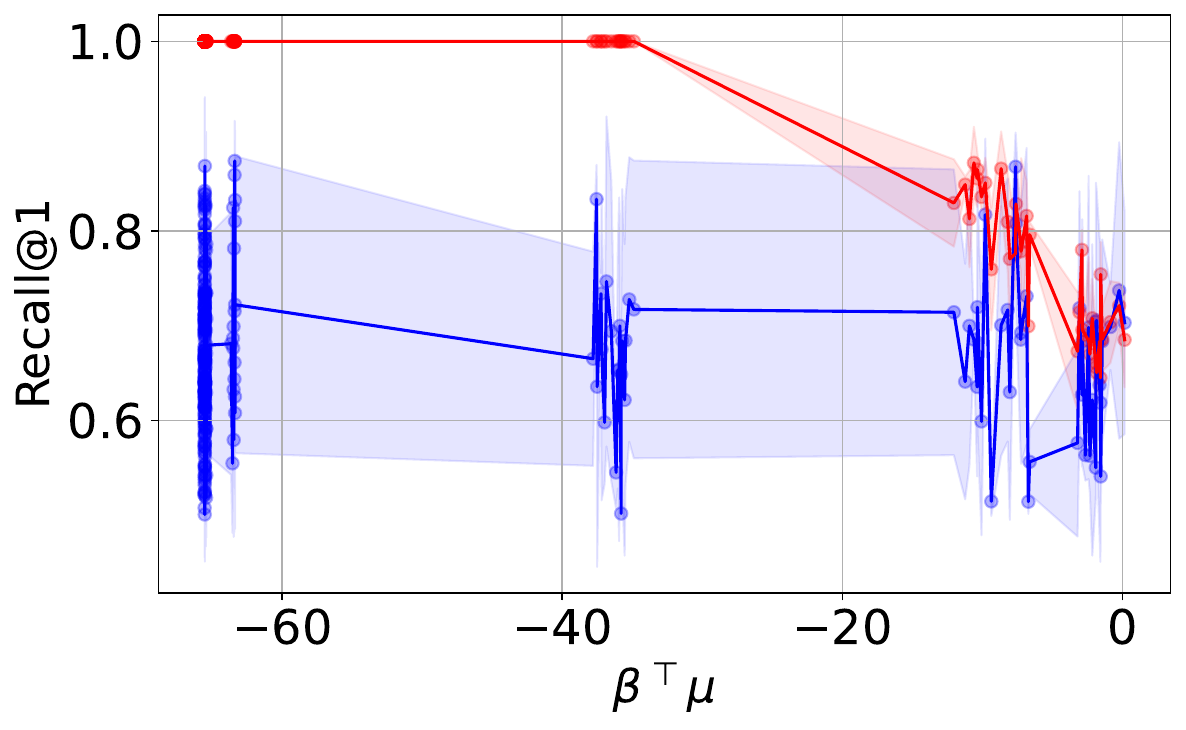}
        \caption*{\textbf{(c)} \textit{R@1}(IP): Expr \RNum{2}}
    \end{minipage}  
  \vspace{0.2cm}
	\begin{minipage}{0.31\textwidth}
        \centering
\includegraphics[width=\textwidth]{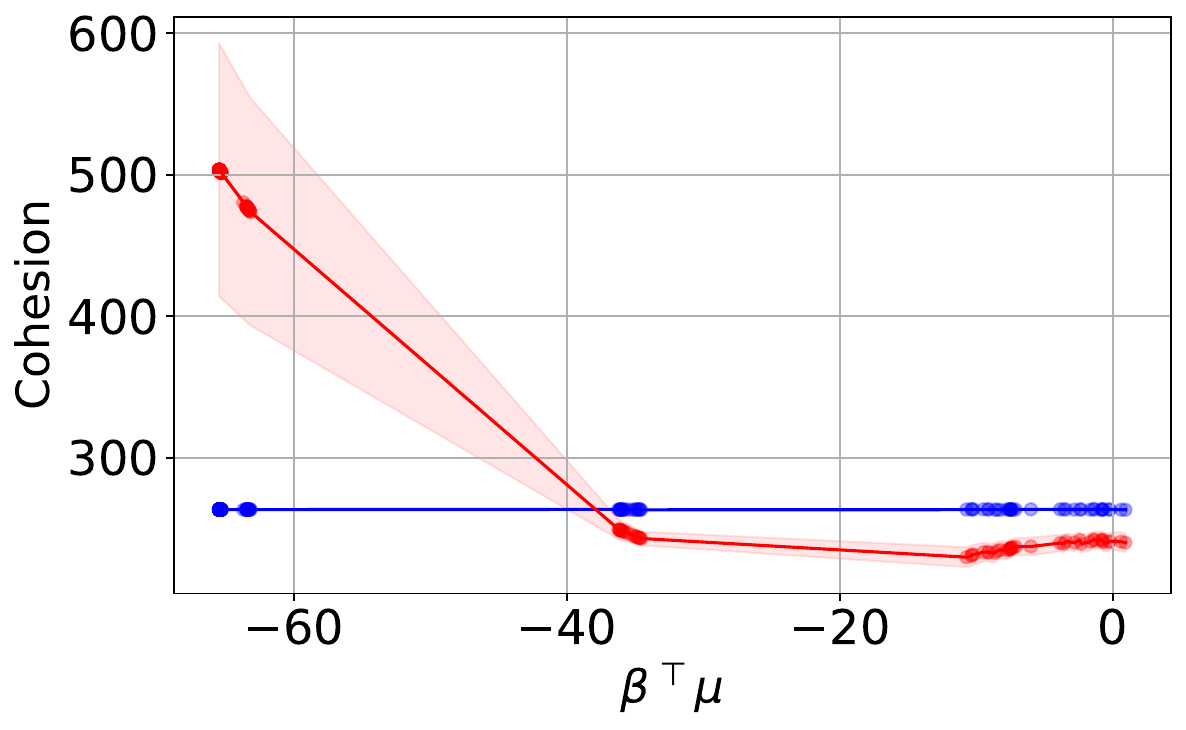}
        \caption*{\textbf{(d)} Coh.: Expr \RNum{3}}
    \end{minipage}
    \hfill
    \begin{minipage}{0.31\textwidth}
        \centering
\includegraphics[width=\textwidth]{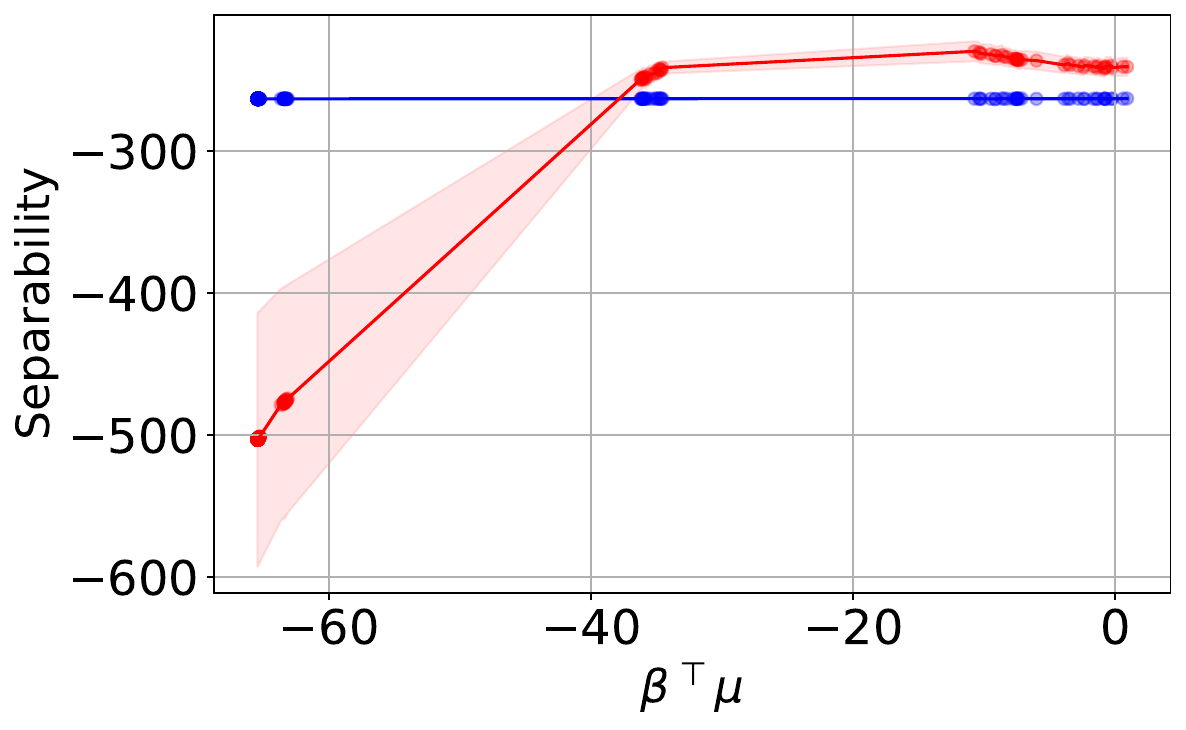}
        \caption*{\textbf{(e)} Sep.: Expr \RNum{3}}
    \end{minipage}
    \hfill
    \begin{minipage}{0.31\textwidth}
        \centering
\includegraphics[width=\textwidth]{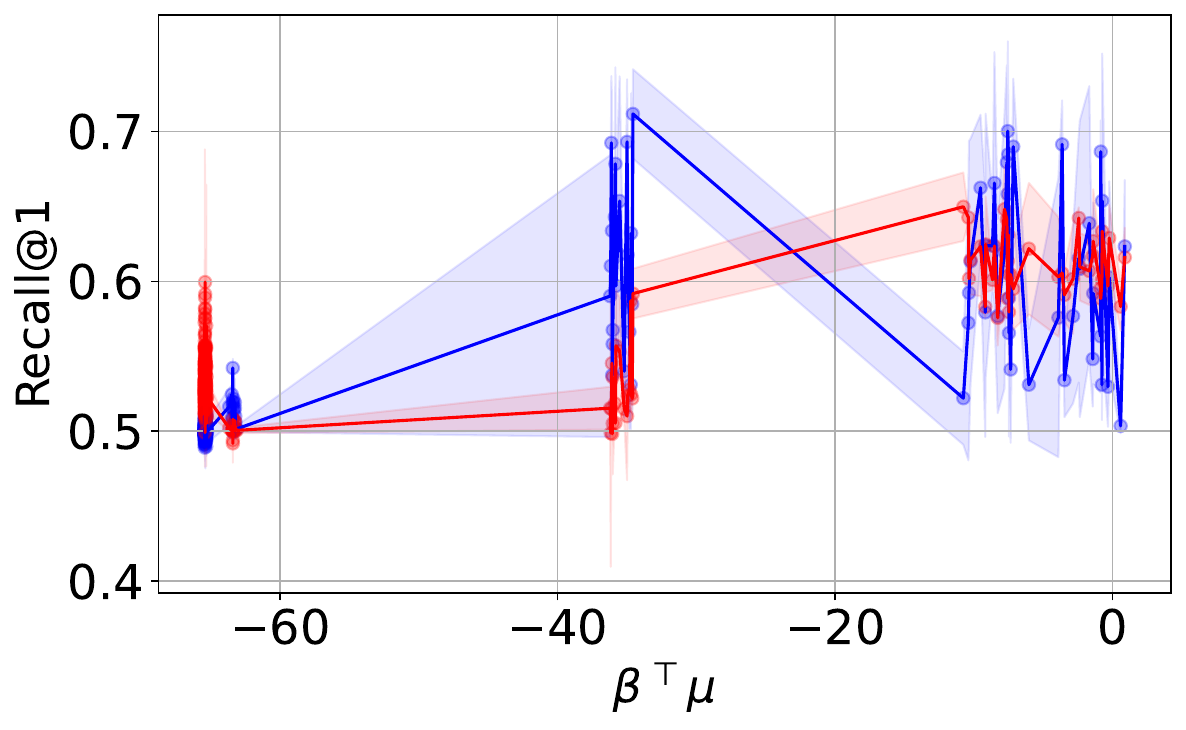}
      \caption*{\textbf{(f)} \textit{R@1}(IP): Expr \RNum{3}}
    \end{minipage}
    \caption{Upper row: In Expr \RNum{2}, all metrics increase as $\lvert \beta^\top \mu \rvert$ increases. Lower row: In Expr \RNum{3}, where two test classes are \textit{assigned} to a single train class, \textit{Recall@1} and \textit{Separability} tend to decrease as $\lvert \beta^\top \mu \rvert$ increases. This aligns with our predictions. In all cases, results using Data $1$ are reported.
    The red line
    \begin{tikzpicture}[baseline=-0.5ex] \protect\draw[line width=0.8pt, color={rgb,255:red,255; green,0; blue,0}] (0, 0) -- (0.4, 0); \end{tikzpicture}
    represents the values after one step of training, i.e., $F$.
    The blue line 
    \begin{tikzpicture}[baseline=-0.5ex] \protect\draw[line width=0.8pt, color={rgb,255:red,0; green,0; blue,255}] (0, 0) -- (0.4, 0); \end{tikzpicture}
    represents the values from initialization, i.e., $F_0$.
    }
    \label{fig_eval_2_data1}
\end{figure*}

\begin{figure}[ht]
    \centering
\begin{minipage}{0.95\textwidth}
        \includegraphics[width=0.325\textwidth]{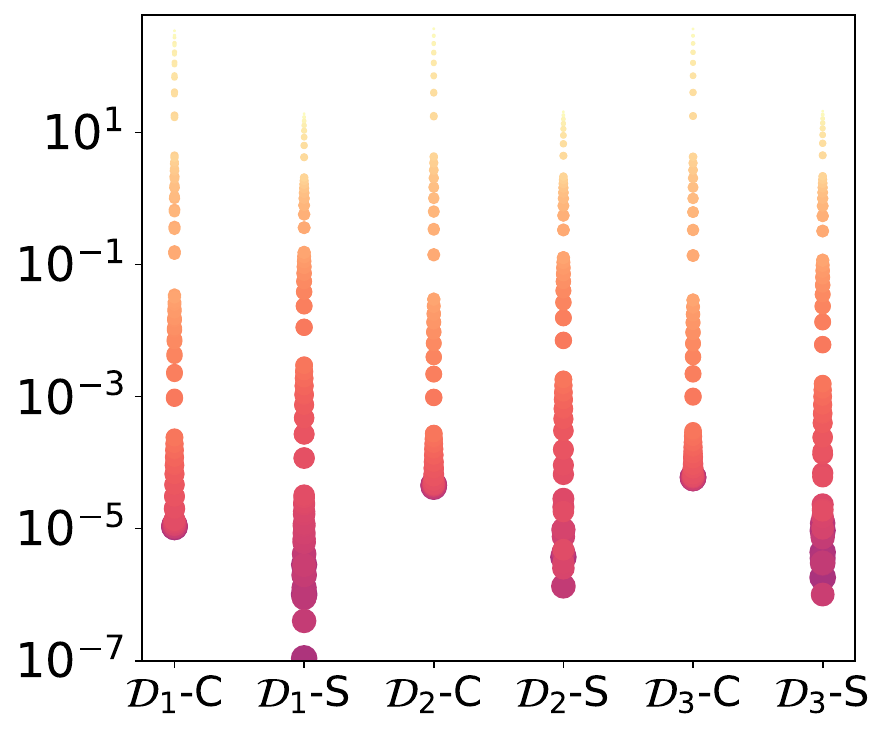}
        \includegraphics[width=0.325\textwidth]{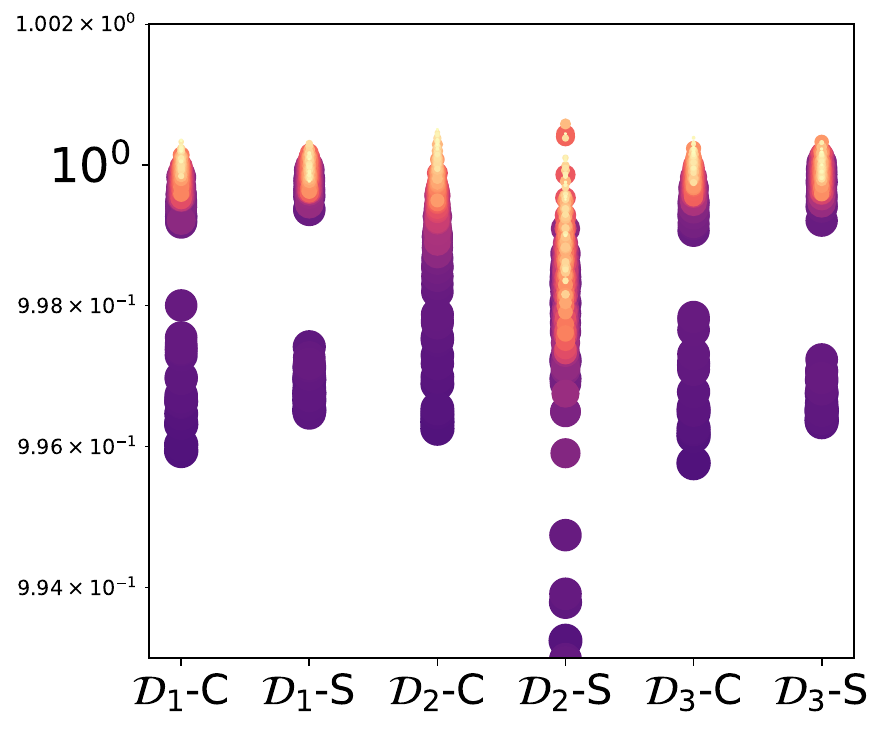}
        \includegraphics[width=0.325\textwidth]{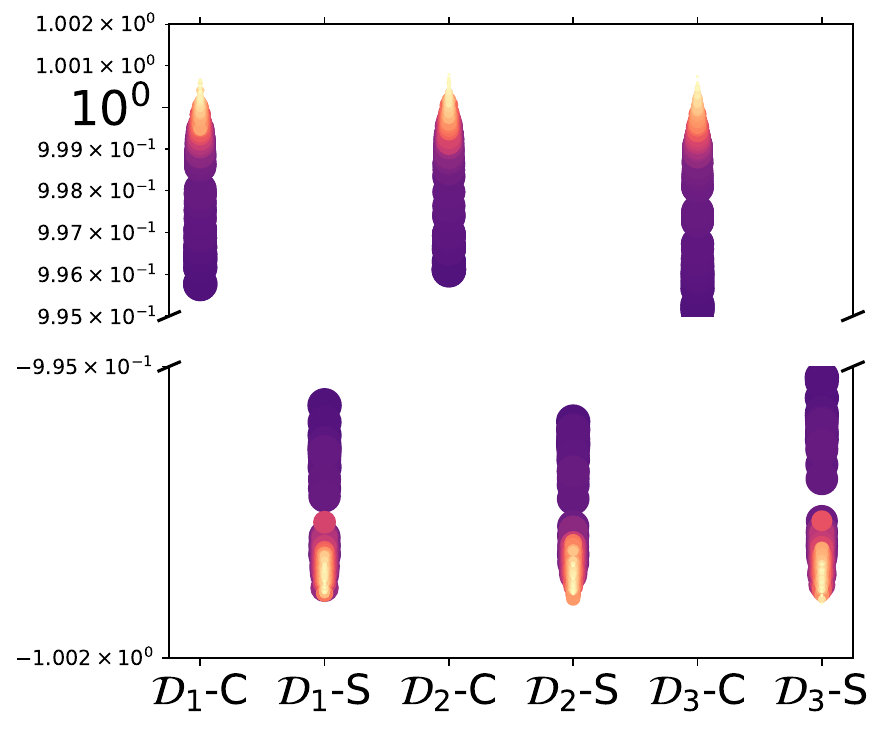}
    \end{minipage}%
    \begin{minipage}{0.04\textwidth}
    \hspace{-0.25cm}
    \vspace{0.24cm}
        \includegraphics[height=3.2cm]{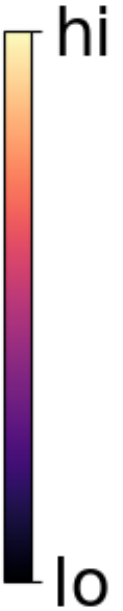}
    \end{minipage}
    
    \begin{minipage}[b]{0.3\textwidth}
        \hspace{3.05em}
        \textbf{Expr. \RNum{1}}
    \end{minipage}
    \begin{minipage}[b]{0.3\textwidth}
        \hspace{3.05em}
        \textbf{Expr. \RNum{2}}
    \end{minipage}
    \begin{minipage}[b]{0.3\textwidth}
        \hspace{3.05em}
        \textbf{Expr. \RNum{3}}
    \end{minipage}
    \caption{Summary of the experiments: The large and dark circles represent low \textit{train-unseen similarity}, while the small and light circles indicate high \textit{train-unseen similarity}. The datasets $D_1$, $D_2$, and $D_3$ correspond to synthetic Data 1, 2, and 3, respectively. C denotes \textit{Cohesion}, and S denotes \textit{Separability}. We scale all measurements using the absolute value at the 85th percentile.
    } 
    \label{fig_summary_total}
\end{figure}

In \cref{fig_eval_2_data1}, we present the results of Expr. \RNum{2} and \RNum{3} using Data 1; uniform ball. These results show that as the \textit{train-unseen similarity} increases, the \textit{Cohesion} consistently increases. On the case of \textit{Separability}, in Expr. \RNum{2}, the two unseen classes are \textit{assigned} to different training classes. As the \textit{train-unseen similarity} increases, the \textit{Separability} also increases accordingly. In contrast, in Expr. \RNum{3}, where the two unseen classes are \textit{assigned} to the same training class, we observe that \textit{Separability} decreases as the \textit{train–unseen similarity} increases.
A similar trend is observed for \textit{Recall@1}, which follows the behavior of \textit{Separability}.

\Cref{fig_summary_total} summarizes the results across all cases. For individual plots, refer to \cref{app_sec_indi_plot_expr123}. 
Except for the \textit{Separability} in Expr. \RNum{3}, both \textit{Cohesion} and \textit{Separability} generally increase with \textit{train-unseen similarity} (from big dark points to small light ones), with the drop in Expr. \RNum{3} attributed to duplicated training class assignment. These observations align with our analysis.
On top of that, \cref{app_multi_extension} provides empirical evidence that the relationship between the clustering criteria and \textit{train-unseen similarity} holds in both multi-step and multi-layer settings. These findings suggest that our theoretical framework remains valid, at least to some extent, beyond the two-layer, one-step setting.

\subsection{Empirical Observations in Multi-Step and Multi-Layer Settings}
\label{app_multi_extension}
To further examine the potential validity of our theory in multi-step and multi-layer settings, we empirically observe that increasing $\beta^\top \mu$ generally leads to improvements in both \textit{Cohesion} and \textit{Separability}, consistent with our theoretical predictions.
\subsubsection{Setups}
To avoid gradient explosion or vanishing issues, we set the learning rate to 0.001 for multi-step experiments, and to 0.1 for multi-layer experiments. 
For the multi-step experiments, we performed gradient descent on all parameters, including $W$ and $a_{ij}$.
For the multi-layer experiments, we constructed deep networks by repeatedly applying the feature structure defined in \cref{sec_ps}. For example, in a three-layer setting, the network is defined as
$$F(x) \triangleq \sigma\big(W_2^\top \sigma(W_1^\top x)\big). $$

\subsubsection{Results}
Please refer Figures \ref{fig:multistep_coh23}, \ref{fig:multistep_coh45}, \ref{fig:multistep_sep23}, \ref{fig:multistep_sep45}, \ref{fig:multilayer_coh23}, \ref{fig:multilayer_coh45}, \ref{fig:multilayer_sep23}, and \ref{fig:multilayer_sep45} for results.
For \textit{Cohesion}, we observe that as training progresses or the network depth increases, \textit{Cohesion} also increases with larger values of $\beta^\top\mu$. For \textit{Separability}, although it generally tends to increase with larger $\beta^\top\mu$ as training proceeds or the network deepens, we note two exceptions: when training is extensive, \textit{Separability} decrease at small $\beta^\top\mu$, and when the network is deeper, \textit{Separability} decline at high $\beta^\top\mu$. These behaviors are likely due to nonlinear learning dynamics and the nonlinearity of the model. This suggests an interesting direction for future work: identifying a potential critical threshold of alignment strength in deep models that balances directional consistency and proximity.

\subsubsection{Insights}
We discuss potential phenomena that may arise in multi-step training and deeper models, and consider the possible extensions of our theoretical framework.
\paragraph{Multi-step training.}
Our findings suggest that extending the analysis beyond a single-step update may provide additional insights. In particular, one possible hypothesis is that multi-step training progressively refines the spike component by amplifying directions that enhance \textit{Cohesion} and \textit{Separability} while suppressing others. Such a process could also facilitate more efficient information compression for classification and improved transferability. The analytical framework of \citet{dandi2023howtwo}, which characterizes the ``staircase property'' in multi-step dynamics, may offer a promising starting point for developing such an extension.
\paragraph{Deeper models.}
Although our two-layer model captures key aspects of feature learning, extending the framework to deeper architectures could shed further light on how transferable features emerge. Previous studies \citet{fw20, nichani2023provable, wang2023learning} have already generalized conjugate kernel analysis to multi-layer settings, suggesting that a similar extension of our approach might be feasible. Interestingly, our preliminary multi-layer experiments indicate that when the depth increases, particularly in 3- and 4-layer models, improvements in \textit{Separability} are not always sustained. Exploring this potential threshold effect represents an intriguing direction for future investigation.

\section{Conclusion}
In this study, we provide a deeper understanding of the mechanisms underlying feature transferability.
To our knowledge, this is the first work to quantitatively connect train-unseen alignment with open-set clustering performance, rather than relying solely on hypothesis-level arguments.
Our analyses reveal that \textit{Cohesion} increases with higher similarity between training and unseen data, while \textit{Separability} depends not only on this similarity but also on avoiding redundant class \textit{assignments}.
Furthermore, our framework characterizes how feature \textit{expressiveness} for unseen classes depends on the number of semantically related training classes, showing that only \textit{spike directions} non-orthogonal to the input contribute meaningfully to feature extraction.

\subsection{Limitations and Future Works}
While our study provides valuable insights into feature learning and transferability, two important directions remain for future research. 
\textit{First}, while the Hermite approximation was helpful for our feature analysis, it introduced challenges due to discrepancies between nonlinear neural networks and the polynomial functions used to approximate them.
Specifically, we observed that our theoretical predictions tend to align better as the dimensionality increases (\cref{fig_emp_obs_sep_coh}). In finite dimensions, while a similar trend could be identified in the unnormalized results shown in \cref{fig_mcls_one_dir_lineplot}, a precise scaling alignment was lacking.
Moreover, in \cref{sec_cca}, we hypothesized that the influence of Hermite approximation coefficients would be positive and confirmed this experimentally, although a theoretical verification remains an open avenue for future work. These observations suggest promising directions for future research exploring alternative approximation techniques or more refined analytical methods.
\textit{Second}, an important direction for future research is to extend the concepts of Cohesion and Separability to multi-step, multi-layer and multi-class softmax, integrating techniques like normalization and temperature scaling. This could help align our analysis more closely with practical settings, particularly in the context of Neural Collapse research under arbitrary input distributions.

\chapter{Theoretical Study of Local Elasticity}
\label{chp:le}

\begin{figure}[ht]
\centering
\includegraphics[width=\textwidth]{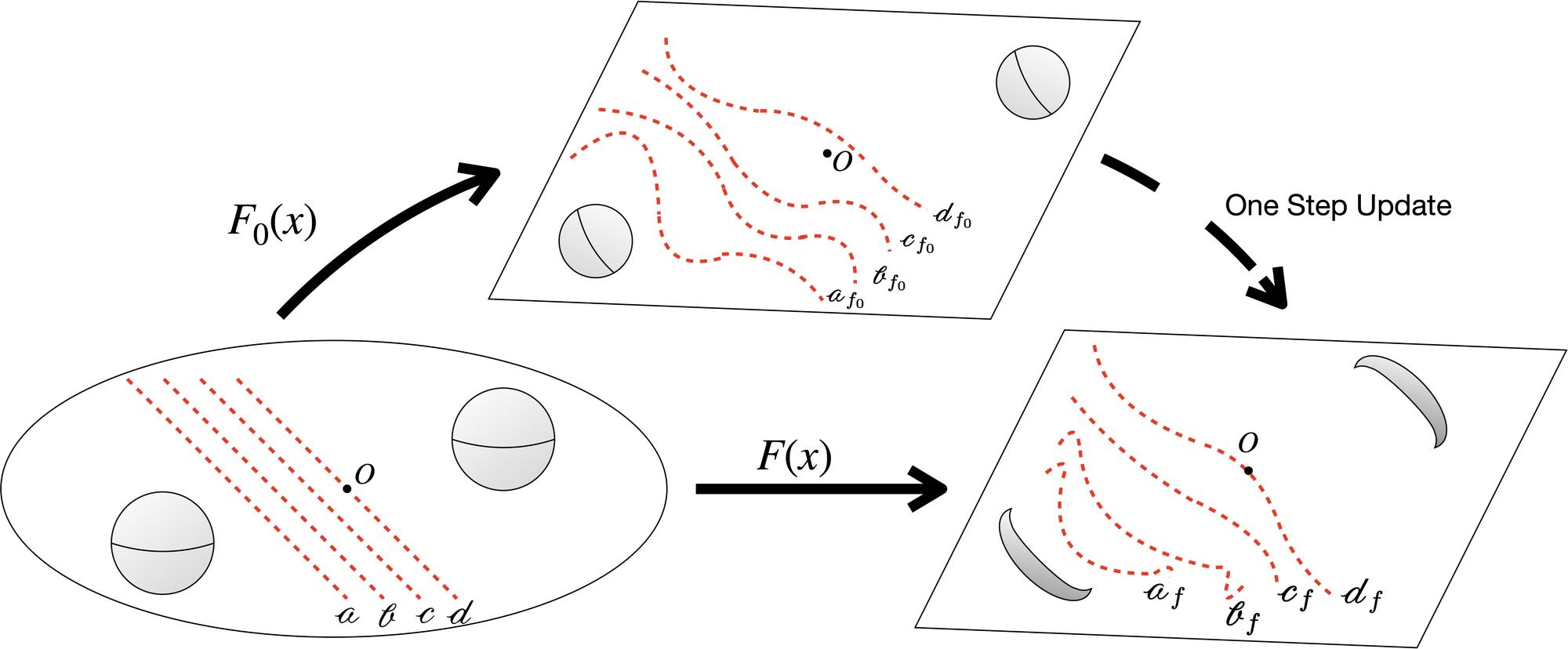}
\caption{Emergence of Local Elasticity: The Neural Networks feature $F(x), F_0(x)$ from data points surrounding the training data (may unseen data) are influenced by the gradient step, leading to Local Elasticity.
We denote probe data as $\mathscr{a}, \mathscr{b}, \mathscr{c}, \mathscr{d}$ and two classes of training data are represented as a sphere.
Notably, distribution $\mathscr{a}$, being closer to the training data, undergoes stronger Local Elasticity
\ie the features undergo substantial movement during this single step, 
compared to other distant distributions. $\mathscr{b},\mathscr{c},\mathscr{d}$.}
    \label{fig_main}
\end{figure}

\section{Introduction}
The concept of Local Elasticity (LE) was introduced following the observation that data points closer to the training samples undergo larger feature updates than those farther away~\citep{he2019local}.
Motivated by this behavior, LE was initially described in terms of the `similarity' or `closeness' between input data and training data, where higher similarity was associated with stronger elasticity. 
To formalize this intuitive notion, \citet{he2019local} subsequently proposed the elasticity score as a quantitative metric that captures this relationship. 
Meanwhile, there have been attempts to theoretically understand LE.
\citet{zhang2021imitating} model the learning process of neural networks using SDEs to capture its occurrence and dynamics; however, their approach is limited by the assumption that it does not involve actual neural network models.
\citet{dan2023dynamics} sort training steps into two phases by whether LE occurs or not using Gradient Flow, but they only empirically observed the basic condition of LE \ie feature of ``similar'' sample is updated more, without engaging in theoretical exploration.

Therefore, despite these efforts, a comprehensive theoretical account of LE remains lacking. 
To address this gap, we provide a principled analysis of Local Elasticity: building on our CK modeling in \cref{chp:featuredecomp}, we establish that the underlying notion of similarity can be rigorously captured and quantified through what we term \textbf{train–unseen similarity}, derived under clear and realistic theoretical assumptions.

\section{Analysis of Local Elasticity}
Unlike the definition in the original paper~\citet{he2019local}, which uses network's predictions, this chapter examines Elasticity in the feature level as follows. 

\begin{definition}[Local Elasticity score of class $c$]
\label{def_ela_sco}
The \textbf{Elasticity score} is defined as the expected $L2$ distance between $F(x), F_0(x)$. $$\E_{x \sim c, \theta} [\lVert F(x) -  F_0(x)\rVert^2].$$
\end{definition}

Given separable Sub-Gaussian training data $\mathcal{D}$, we compute the \textbf{Local Elasticity score} with approximated dominant feature $F_L$ (\cref{def_fl} after a single gradient step in the above section.
Under the assumption that new data is sampled from a multivariate normal distribution, \ie $x \sim \mathcal{\ppN}(\mu, \Sigma)$,

\begin{proposition} [Local Elasticity]
\label{thm_le}
Following Condition in \cref{sec_ps},
Then, the average \( L^2 \) distance between the initialized features \( F_{0, L}(x) \) and the approximated one step trained features \( F_L(x) \) is as follows:
\begin{equation}
    \begin{aligned}
	\E_{x, \theta}\lVert F_L(x) - F_{0,L}(x) \rVert^2=  \sum_{\substack{k=1 \\ k' = 1}}^{L} c_k c_{k^\prime} \bigg[ \sum^{k+k^\prime}_{r=0}  \kappa  \lvert \mu^\top\beta\rvert^{k+k^\prime -r} \lVert \beta \rVert^r \bigg]
    \end{aligned}
\end{equation}
where $\kappa_{r, k+k^\prime} \triangleq \frac{1}{\ppN^{\frac{k+k^\prime}{2} -1}} c_1^{k+k^\prime} (r-1)!! (k+k^\prime-1)!! \indi{r, k+k^\prime \text{ is even}} >0$
\end{proposition}
\begin{proof}
	
\begin{equation}
\begin{aligned}
	&\E_{x, \theta}||F_l(x) - F_0(x)||^2 = \\
    &= \E_{x, \theta}\lVert s_L(x) \rVert^2 = \E_{x, \theta}  s_L(x)^\top s_L(x)\\
    &= \E_{x, \theta}[\sum^L_{k=1} c_1^k c_k (\beta^\top x)^{k} (a^{\circ k})]^\top [\sum^L_{k^\prime=1} c_1^{k^\prime} c_{k^\prime}  (\beta^\top x)^{k^\prime} (a^{\circ k^\prime})] \\
    &= \sum_{\substack{k=1 \\ k' = 1}}^{L} c_k c_{k^\prime} c_1^{k+k^\prime} \E_{x, \theta} \bigg[ (\beta^\top x)^{k+k^\prime} (a^{\circ k})^\top (a^{\circ k^\prime}) \bigg] \\ 
    & = \sum_{\substack{k=1 \\ k' = 1}}^{L} c_k c_{k^\prime} c_1^{k+k^\prime} \Bigg[ \sum^{k+k^\prime}_{r=0} \binom{k+k^\prime}{r} \lvert \mu^\top \beta \rvert ^{k+k^\prime - r} \lVert \beta \rVert^r (r-1)!! \indi{r \text{ is even}} \\
    &\quad \quad \quad \quad \quad \quad \quad \quad \quad \quad  \cdot (k+k^\prime - 1)!! \indi{k+k^\prime  \text{ is even} } \frac{1}{\ppN^{\frac{k+k^\prime}{2} -1}}\Bigg]
\end{aligned}
\end{equation}
In the last step, the two indicators inside the expression produce an absolute.
\end{proof}

We provide a theoretical interpretation of the \textit{local elasticity score}, noting that data points closer to the training set (i.e., with higher \( |\beta^\top \mu| \) undergo larger updates.

\section{Experiments}
\label{sec_expr}

In our experiments, we examine the relationships between \textbf{train-unseen similarity} (\ie $\lvert\beta^\top \mu\rvert$) and \textbf{Local Elasticity}.
The experimental setups range from synthetic datasets trained with two-layer networks to real-world datasets, including CARS196~\citep{Krause_2013_ICCV_Workshops} and CUB200~\citep{wah2011caltech}, trained with multi-layer networks such as ResNet18.

\paragraph{Setup for Synthetic Data Experiment}
To evaluate the theory, we follow the configurations described in \autoref{sec_ps}. We use three different non-centered Sub-Gaussian distributions as training datasets: (i) a uniform distribution over a radius-$\sqrt{\ppd}$ ball (Data 1); (ii) a multi-dimensional element-wise truncated Gaussian distribution (Data 2); and (iii) a uniform distribution over a radius-$\sqrt{\ppd}$ sphere (Data 3).
We set \( \ppd = \ppn = \ppN = 2^{11} \), and $\eta = \ppn^{0.25}$ in accordance with the assumptions.
The means of Data 1 and 3 are $v$ and $-v$, respectively, where $v \triangleq 5r^2 \cdot \mathbf{u}$, with $\mathbf{u} \sim \text{Unif}\left(\mathbb{S}^{\ppd-1}\right)$. For Data 2, one class has support on $[1, \infty)$ across all dimensions, while the other class has support on $(-\infty, -1]$. We define $v \triangleq (1, 1, \cdots, 1)^\top$ for Data 2 used in Evaluation data generation.

For the evaluation data, we introduce unseen samples $x_{unseen}$, which are projected Gaussian distributed and defined as $x_{unseen} \triangleq z - \nicefrac{ (z^\top \nu \nu)}{\lVert \nu \rVert^4}  + \nu$, where $z \sim \mathcal{N}(0, I)$, and $\nu \triangleq  ev$ for \textbf{\textit{Setup 1}} and $\nu \triangleq  Rv$ for \textbf{\textit{Setup 2}}, with $e \in (-1, 1)$, $R \in SO(d)$. We use this data for measuring Local Elasticity. By adjusting $e$ and $R$, one can control the \textbf{train-unseen similarity} $\beta^\top \mu$, where $\mu \triangleq \E[x_{unseen}]$. Please refer to \cref{fig_syn} for illustrations of these setups.

\paragraph{Setup for Empirical Validation}
We also conduct the experiment with practical settings \ie the multi-layer networks and the real-world data. We designate either the CAR or CUB dataset and randomly select two classes as the training set.
Then we sample five classes from each evaluation set of CAR and CUB as our new evaluation set. We set \( \ppd = \ppN = 2^{11}, \ppn = 96 \). 
The whole model consists of ResNet18 whose output dimension is $\ppd$, a single nonlinear layer \( F(x) = \sigma(W^\top x) \), and classifier $a_1, a_2$.
We measure $\beta$ and $\mu$ from the representations after ResNet18 architecture.
Then they are passed through $F(x)$ and final classifier $a_1, a_2$.
Note that we randomly initialize ResNet18 and do not freeze its layers during training.

\begin{figure}[ht]
    \centering
    \begin{minipage}{0.32\textwidth}
        \centering
        \includegraphics[width=\textwidth]{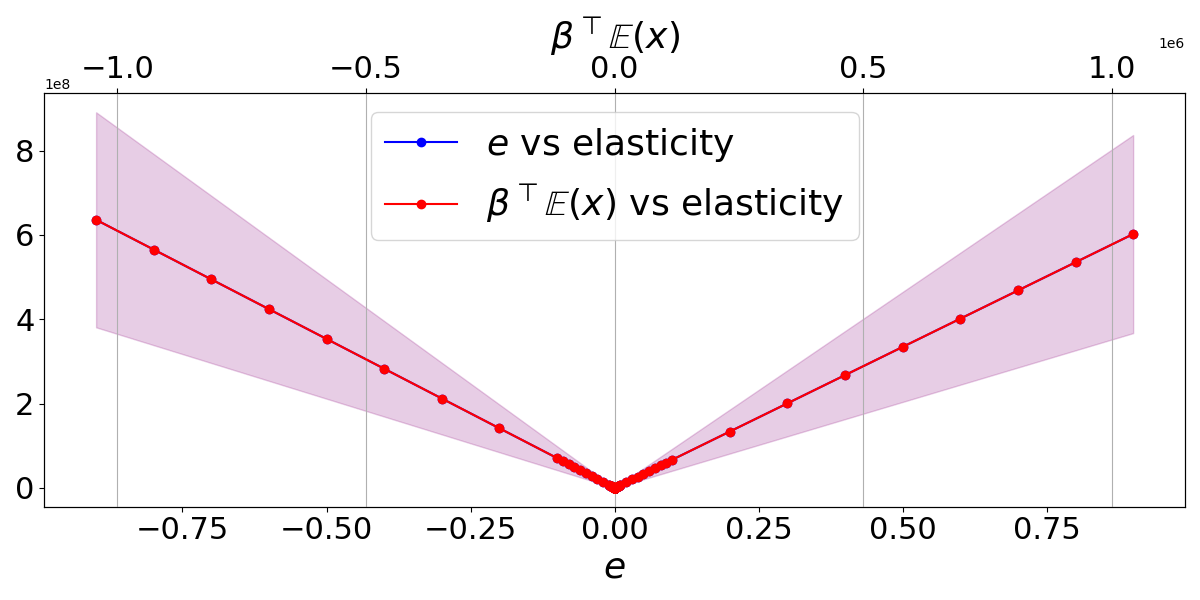}
        \caption*{Data 1}
    \end{minipage}
    \hfill
    \begin{minipage}{0.32\textwidth}
        \centering
        \includegraphics[width=\textwidth]{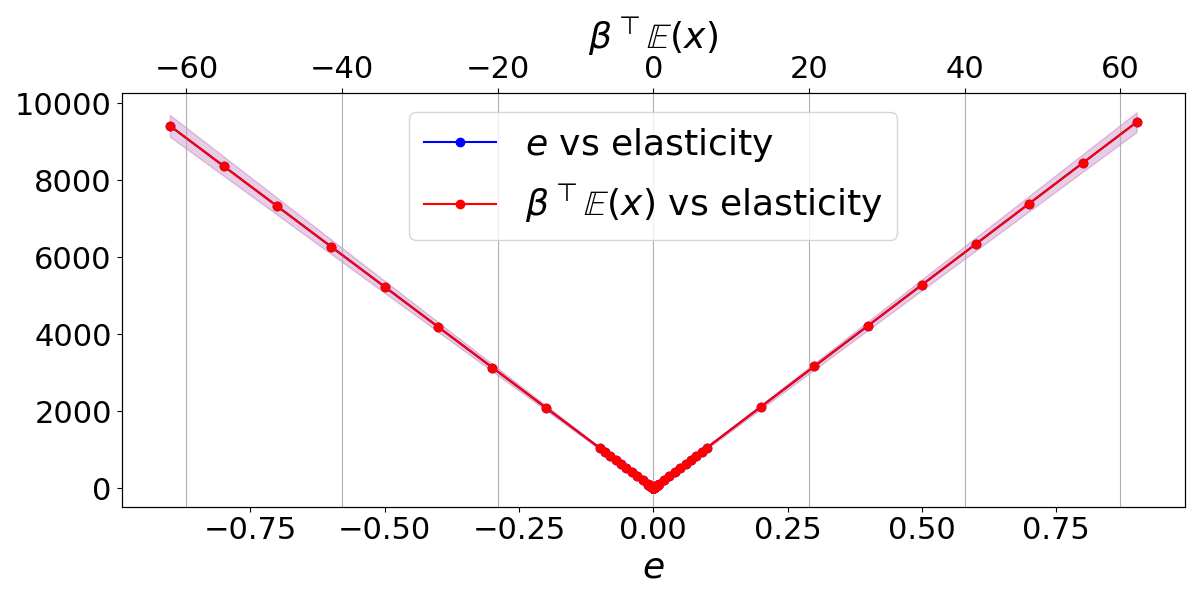}
       \caption*{Data 2}
    \end{minipage}
    \hfill
    \begin{minipage}{0.32\textwidth}
        \centering
        \includegraphics[width=\textwidth]{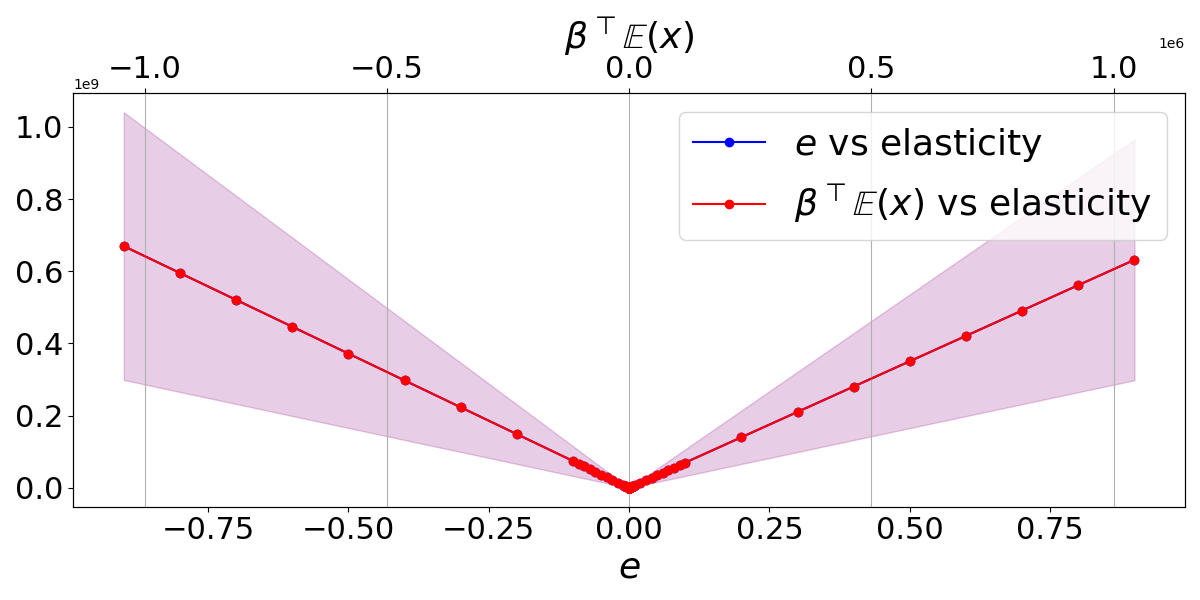}
       \caption*{Data 3}
    \end{minipage}
    
    \caption{\textbf{Setup 1} Observation of Local Elasticity (y-axis) across different $e$ (blue, lower x-axis, exactly overlaped) and $\beta^\top\mu$ (red, upper x-axis) values.}
    \label{fig_expr_setup1_data123}
\end{figure}

\begin{figure}[ht]
    \centering
    \begin{minipage}{0.32\textwidth}
        \centering
        \includegraphics[width=\textwidth]{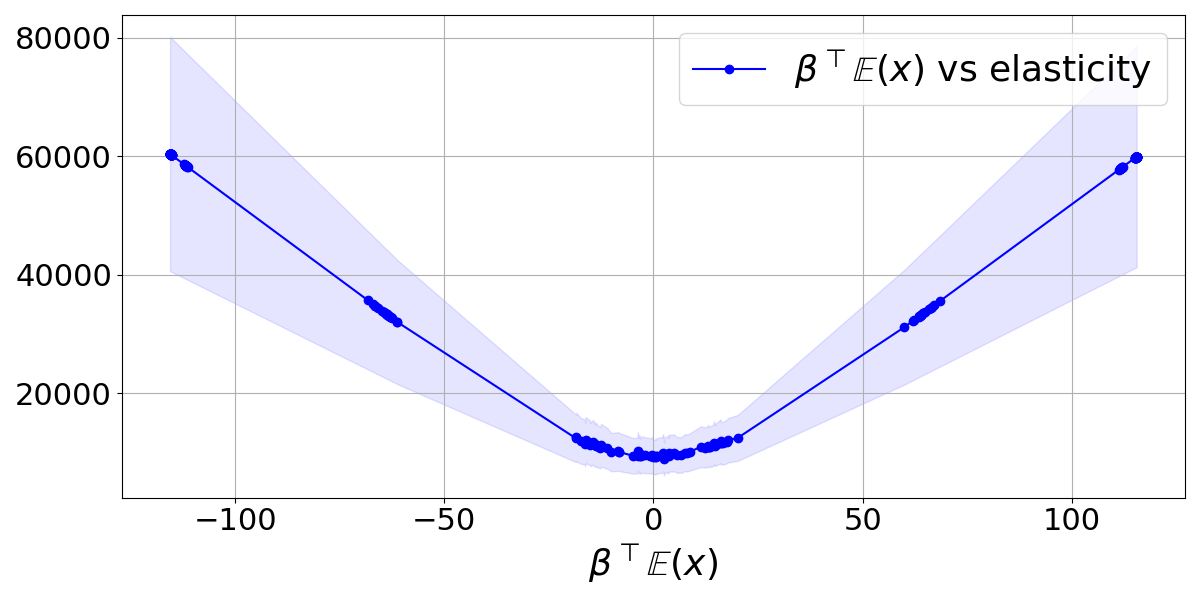}
        \caption*{Data 1}
    \end{minipage}
    \hfill
    \begin{minipage}{0.32\textwidth}
        \centering
        \includegraphics[width=\textwidth]{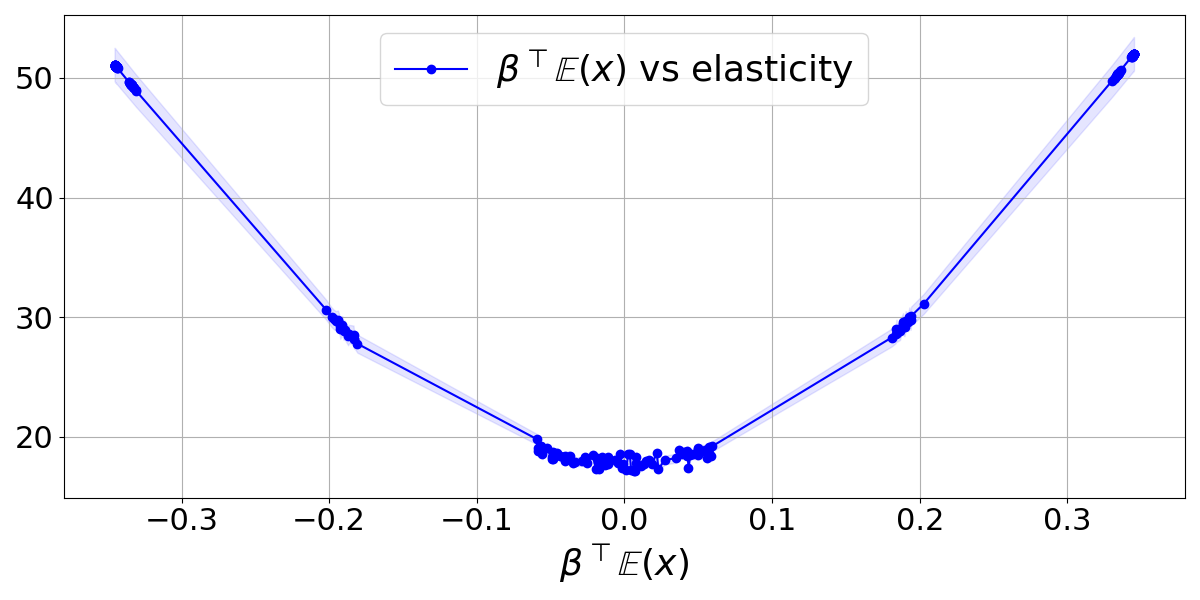}
       \caption*{Data 2}
    \end{minipage}
    \hfill
    \begin{minipage}{0.32\textwidth}
        \centering
        \includegraphics[width=\textwidth]{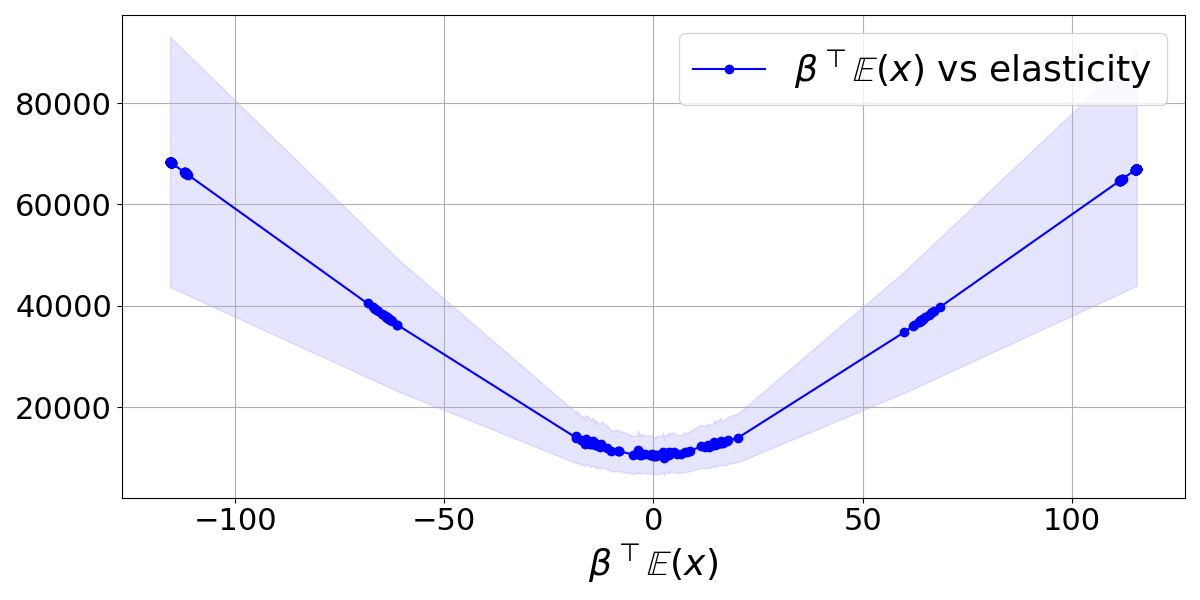}
       \caption*{Data 3}
    \end{minipage}
    \caption{\textbf{Setup 2} The observation of Local Elasticity (y-axis), across different values of $\beta^\top \mu$ (x-axis) with varying $R$.}
    \label{fig_expr_setup2_data123}
\end{figure}

\paragraph{Synthetic Data Experiment Results}
We analyze the behavior of Local Elasticity as $\lvert\beta^\top \mu\rvert$ varies with $e$ and $R$.
Following \ref{thm_le}, as $\lvert\beta^\top \mu\rvert$ increases, we expect to observe a positive tendency in Local Elasticity score defined in \cref{def_ela_sco}.
In this experiment, the variable $e$ span from -0.9 to 0.9, and the 300 random rotation matrix is generated using a process in \cref{sec_rot_gen} for $R$. 
We repeat the experiment 30 times with different initializations of the neural network parameters and include the results along with the mean and standard deviation as in Figure \ref{fig_expr_setup1_data123}, and \ref{fig_expr_setup2_data123}.
It demonstrates that Local Elasticity score occur strongly as $e$ or $\beta^\top\mu$ increase.
This phenomenon corresponds to the results of our theoretical findings, which suggest that the features from distributions closer to the training data emerge the stronger Local Local Elasticity.

\subsection{Validation of the Linear Relationship between Generated Data Parameter and Train-Unseen Similarity in Synthetic Data Experiment}
\label{sec_betamuvse}
\begin{figure}[ht]
    \centering
    \begin{subfigure}[b]{0.3\textwidth}
        \centering
        \includegraphics[width=\textwidth]{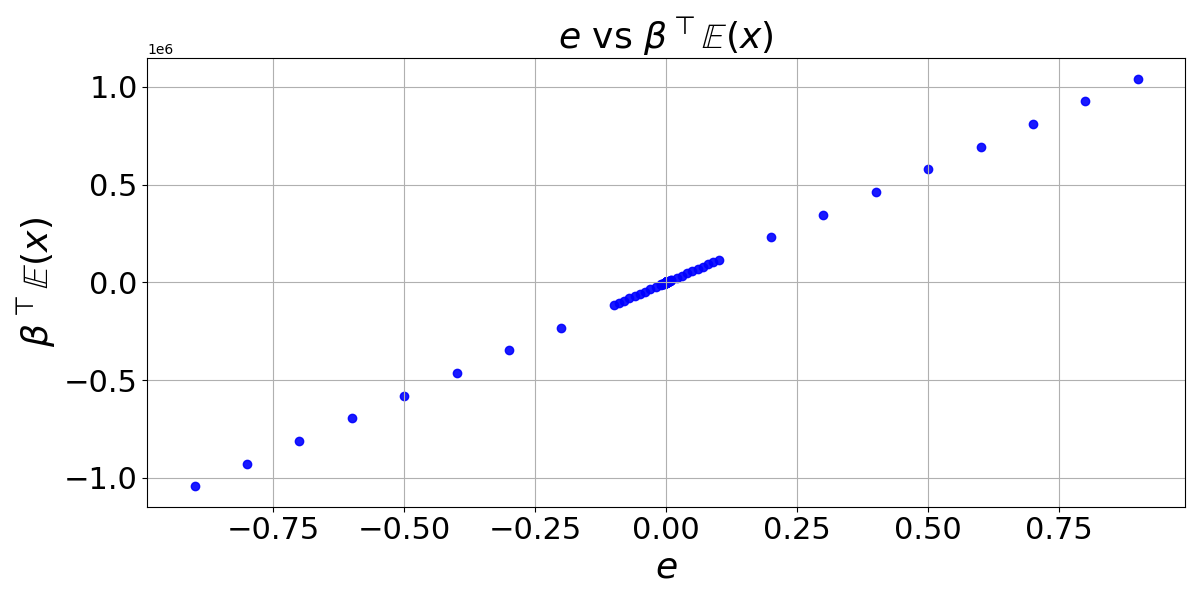}
        \caption{$\beta$ from Data 1}
        \label{fig:subfig1}
    \end{subfigure}\hfill
    \begin{subfigure}[b]{0.3\textwidth}
        \centering
        \includegraphics[width=\textwidth]{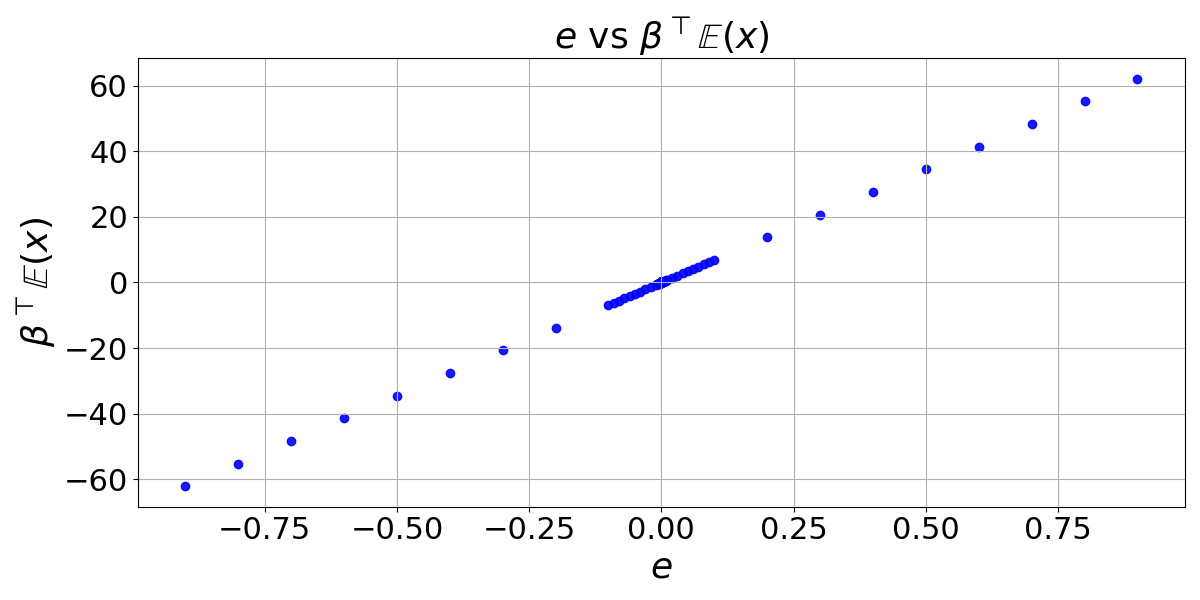}
        \caption{$\beta$ from Data 2}
        \label{fig:subfig2}
    \end{subfigure}\hfill
    \begin{subfigure}[b]{0.3\textwidth}
        \centering
        \includegraphics[width=\textwidth]{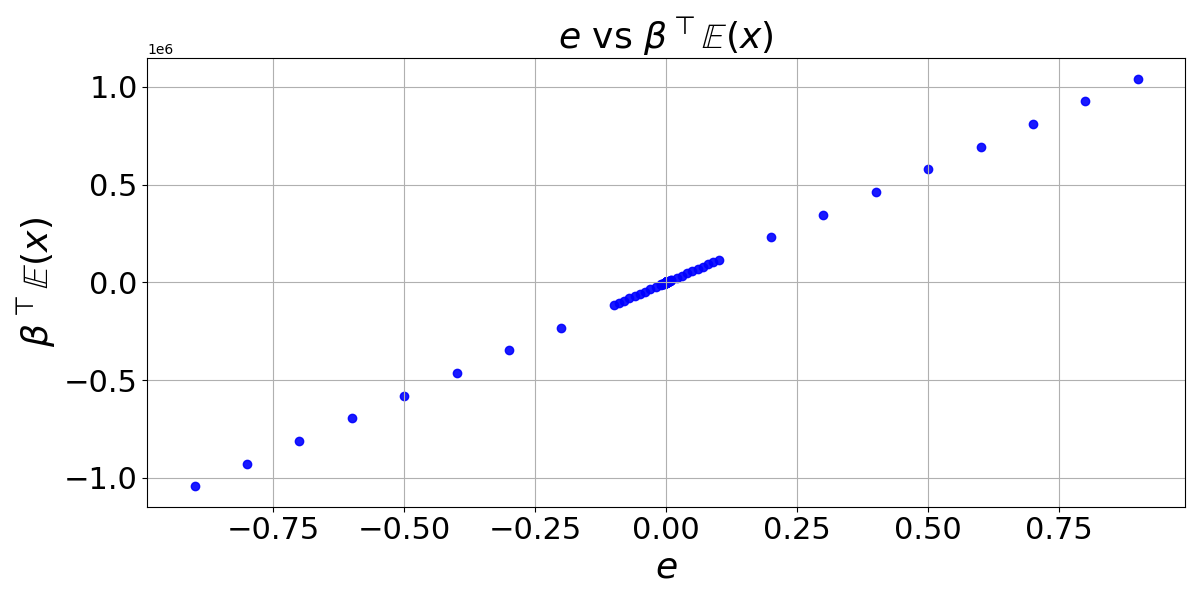}
        \caption{$\beta$ from Data 3}
        \label{fig:subfig3}
    \end{subfigure}
    \caption{We calculated \( \beta \) from Training Datasets 1, 2, and 3, and then computed \( \beta^\top \mu \) by adjusting \( e \) to determine \( \mu \) in the test data. The x-axis represents \( e \), and the y-axis shows the values of \( \beta^\top \mu \).
}
    \label{fig:evsbeta}
\end{figure}

As shown in \autoref{fig:evsbeta}, we observe a positive, linear relationship between \( e \) and \( \beta^\top \mu \) as \( e \) is varied. This confirms the validity of our test data generation method based on \( e \).

\section{Empirical Validation}
\label{app_sec_expr3}
\subsection{Settings}
In Table \ref{table:exp34}, we provide the detailed parameters for the experiments.
For gradient stability and fair evaluation, all classes are truncated to include only 48 images.
The batch size is set to 96 for Full gradient descent.

\begin{table}[ht]
    \centering
    \begin{tabular}{|c|c|c|}
    \hline
    \textbf{Model}          & ResNet18                  \\ \hline
    \textbf{Learning Task}  & Binary Classification     \\ \hline
    \textbf{Loss}           & Mean Squared Error        \\ \hline
    \textbf{Epoch}          & 20                        \\ \hline
    \textbf{Batch Size}     & 96 (Full GD)              \\ \hline
    \textbf{Optimizer}      & Adam                      \\ \hline
    \textbf{Learning Rate}  & 0.001                     \\ \hline
    \end{tabular}
    \caption{Details of Empirical Validation}
    \label{table:exp34}
    \end{table}

\subsection{Results}
\label{sec_addiexpr3}
\begin{figure}[ht]
    \centering

    \begin{subfigure}[b]{0.45\textwidth}
        \centering
        \includegraphics[width=\textwidth]{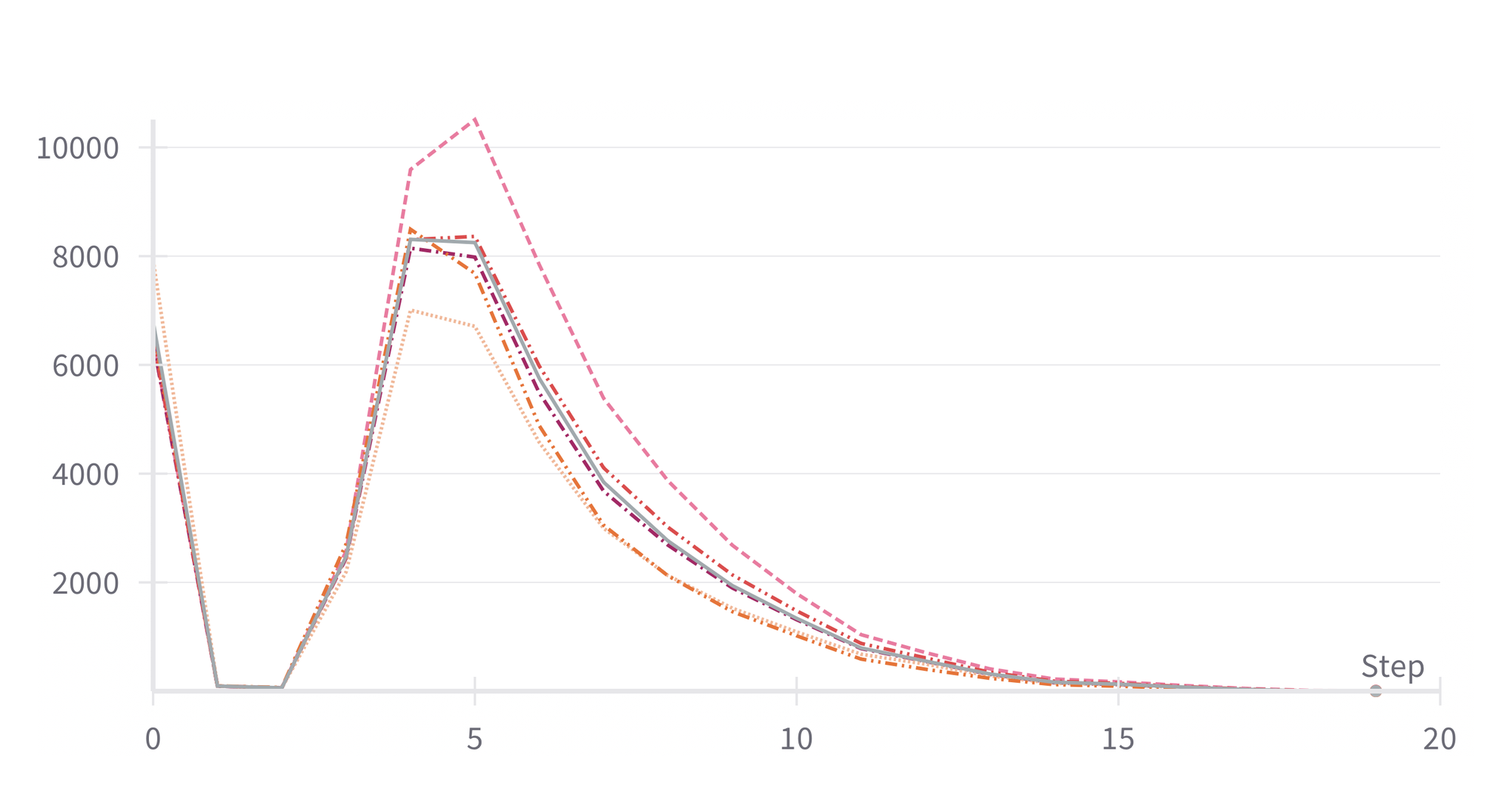}
        \caption{$|\beta^\top \mu|$}
    \end{subfigure}
    \hspace{0.05\textwidth}
    \begin{subfigure}[b]{0.45\textwidth}
        \centering
        \includegraphics[width=\textwidth]{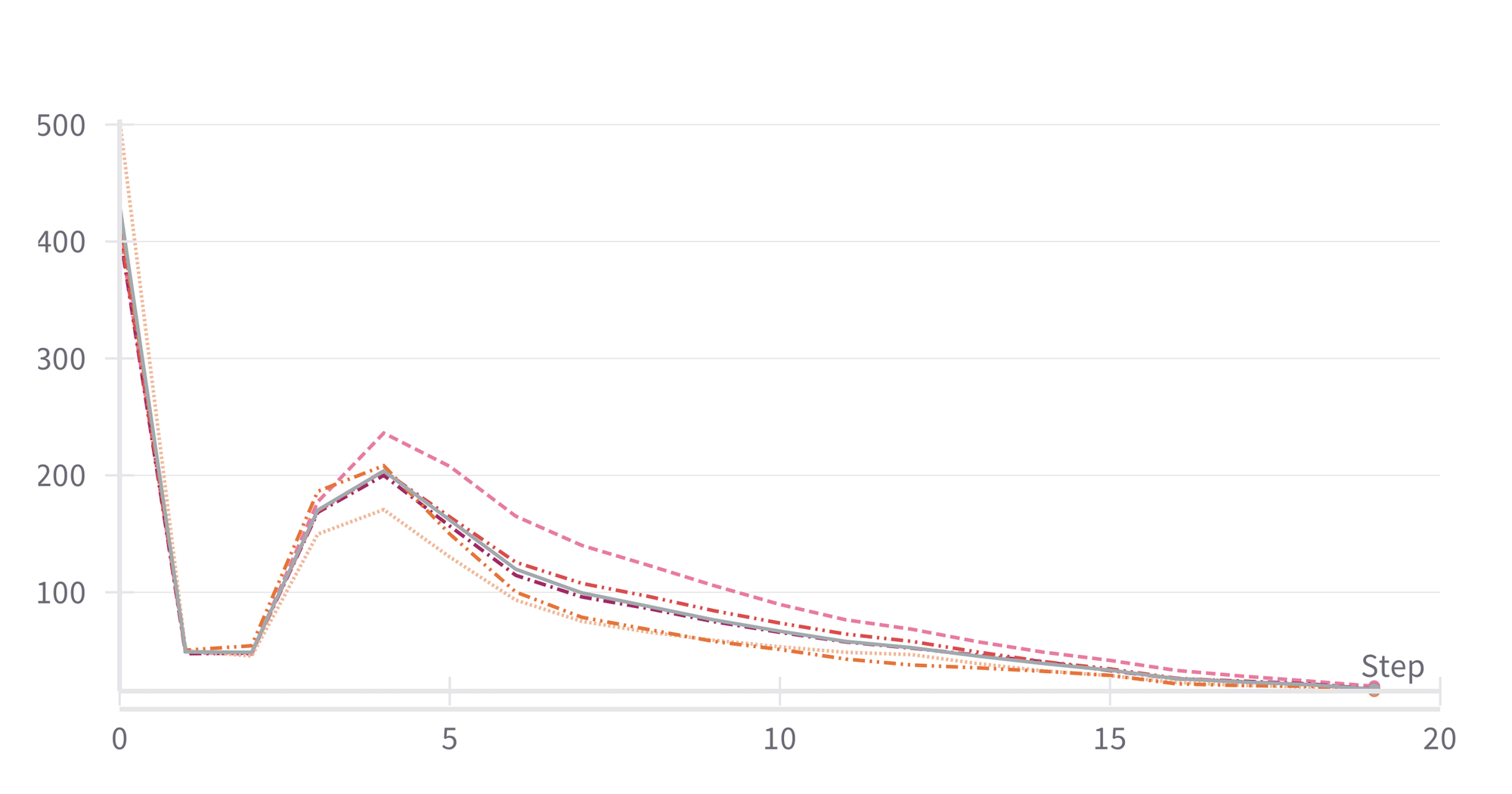}
        \caption{LE}
    \end{subfigure}

    \vspace{1em}

    \begin{subfigure}[b]{0.45\textwidth}
        \centering
        \includegraphics[width=\textwidth]{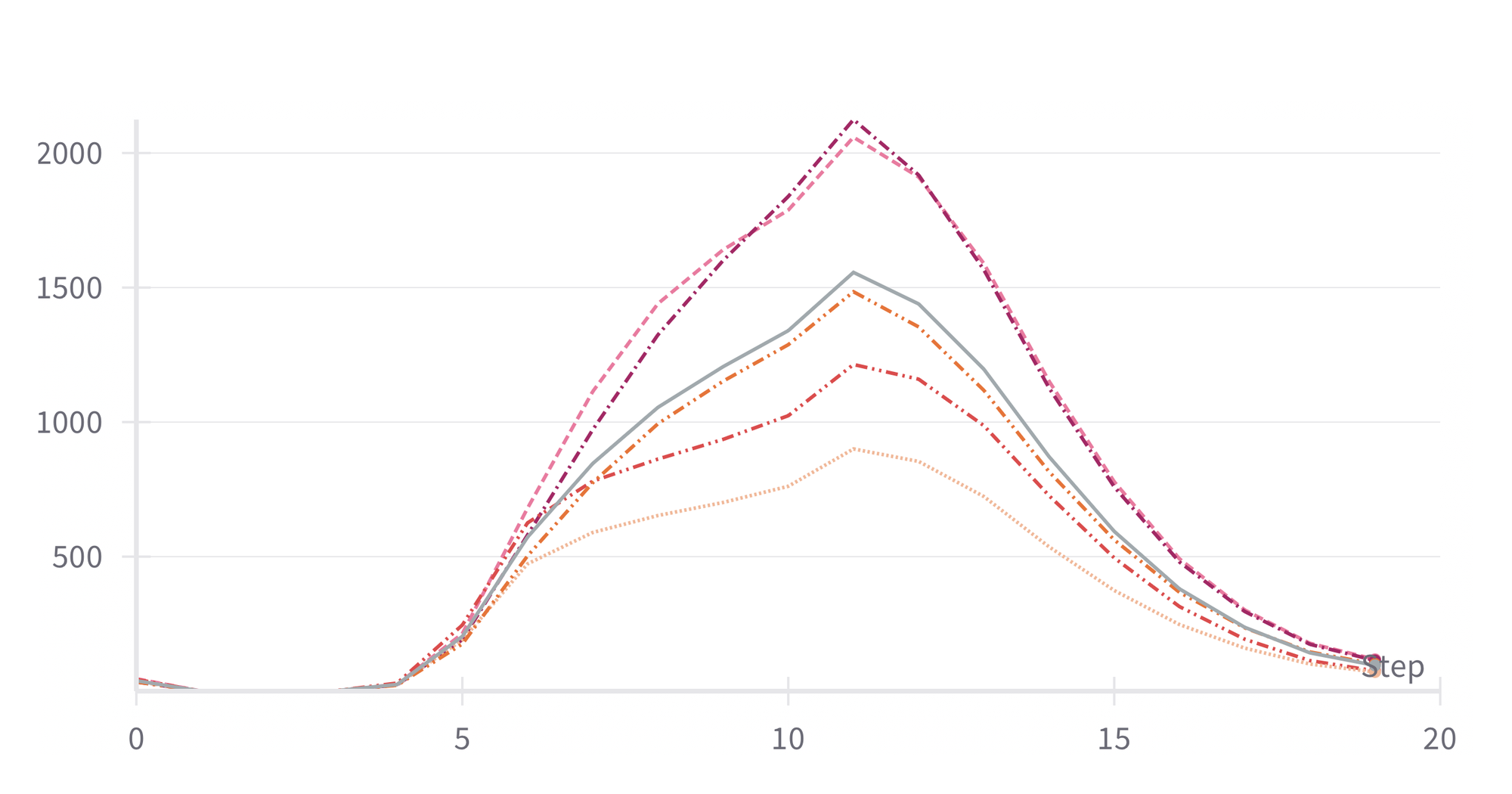}
        \caption{$|\beta^\top \mu|$}
    \end{subfigure}
    \hspace{0.05\textwidth}
    \begin{subfigure}[b]{0.45\textwidth}
        \centering
        \includegraphics[width=\textwidth]{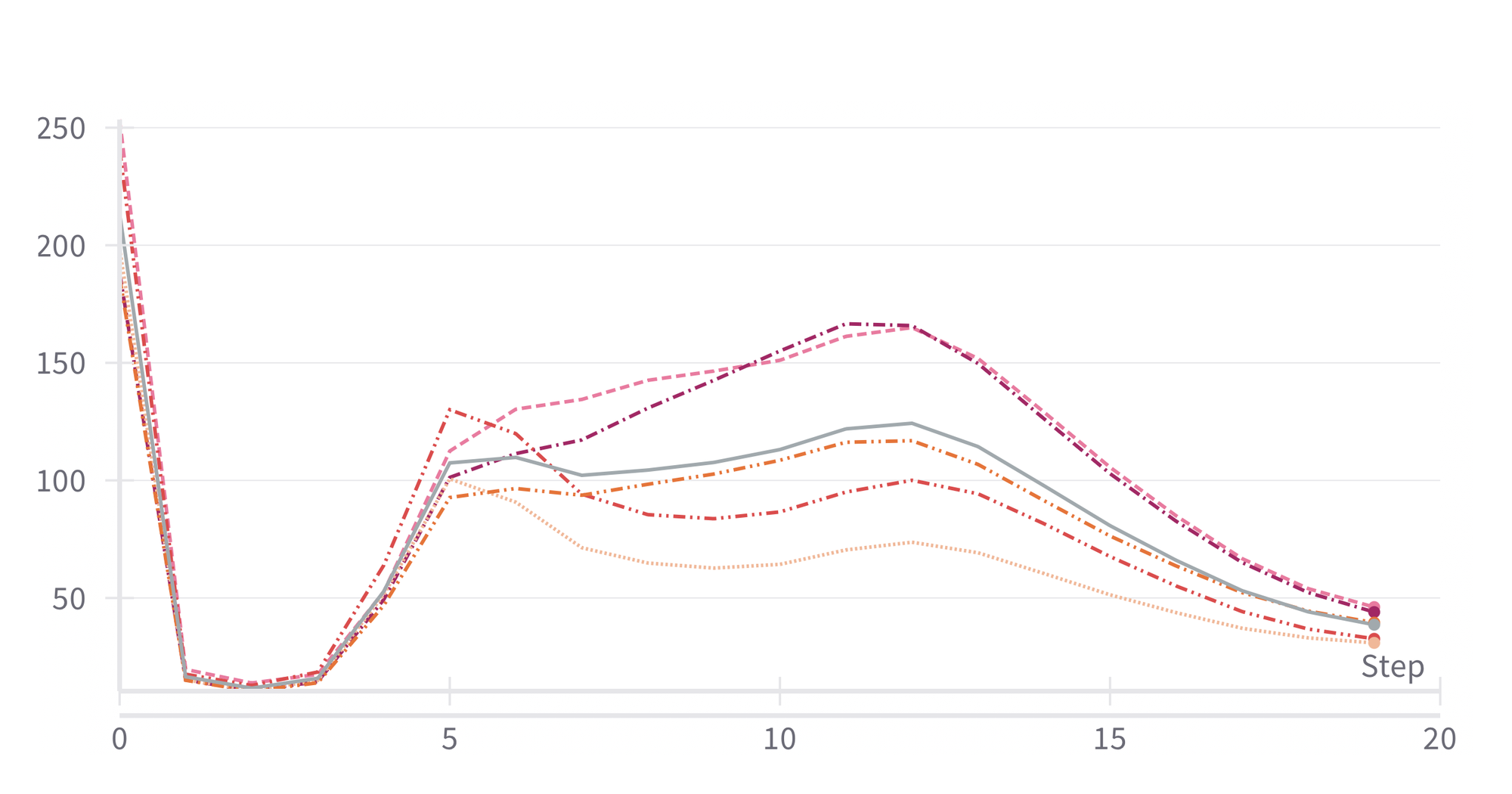}
        \caption{LE}
    \end{subfigure}

    \vspace{1em}

    \begin{subfigure}[b]{0.45\textwidth}
        \centering
        \includegraphics[width=\textwidth]{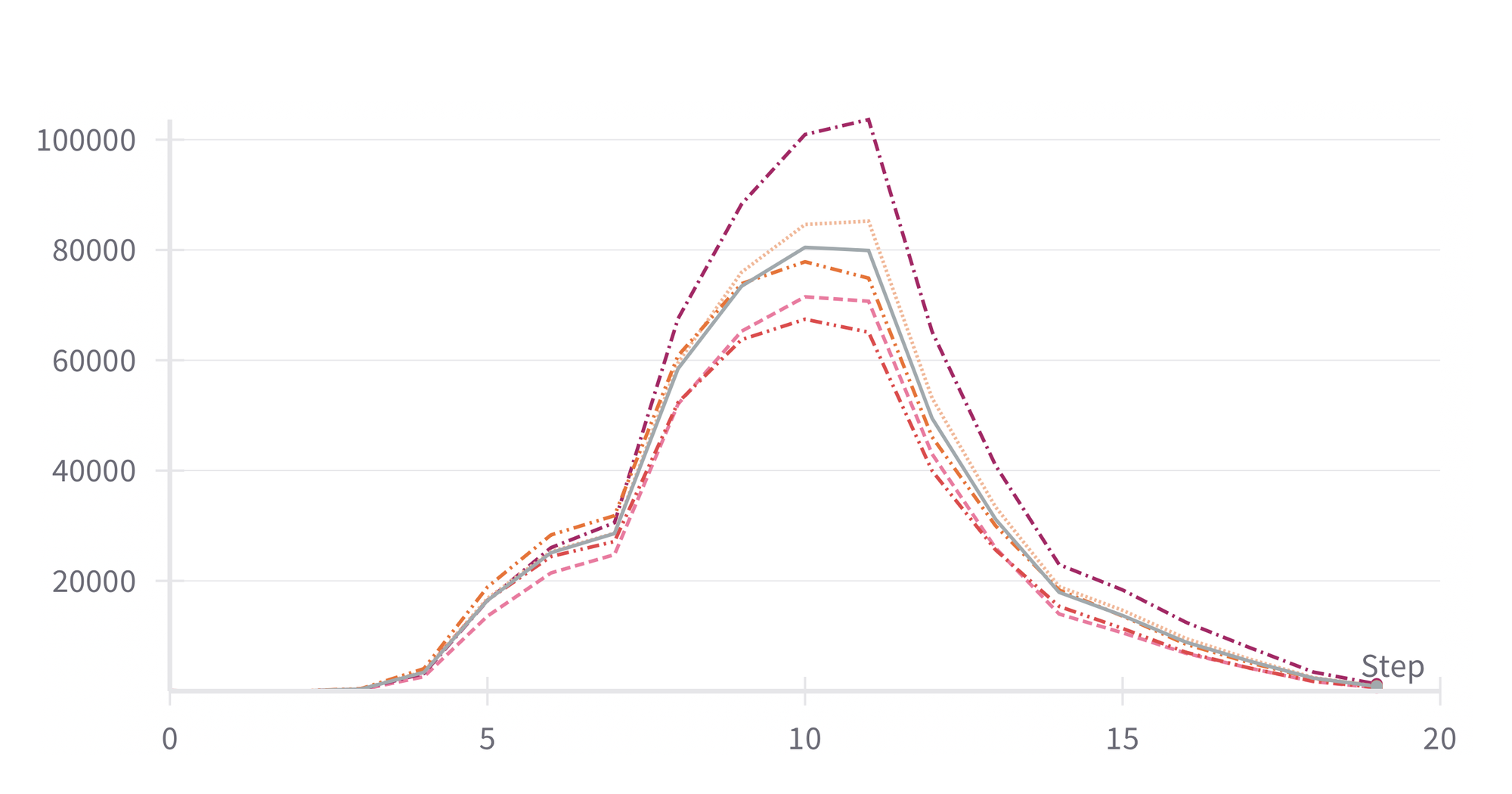}
        \caption{$|\beta^\top \mu|$}
    \end{subfigure}
    \hspace{0.05\textwidth}
    \begin{subfigure}[b]{0.45\textwidth}
        \centering
        \includegraphics[width=\textwidth]{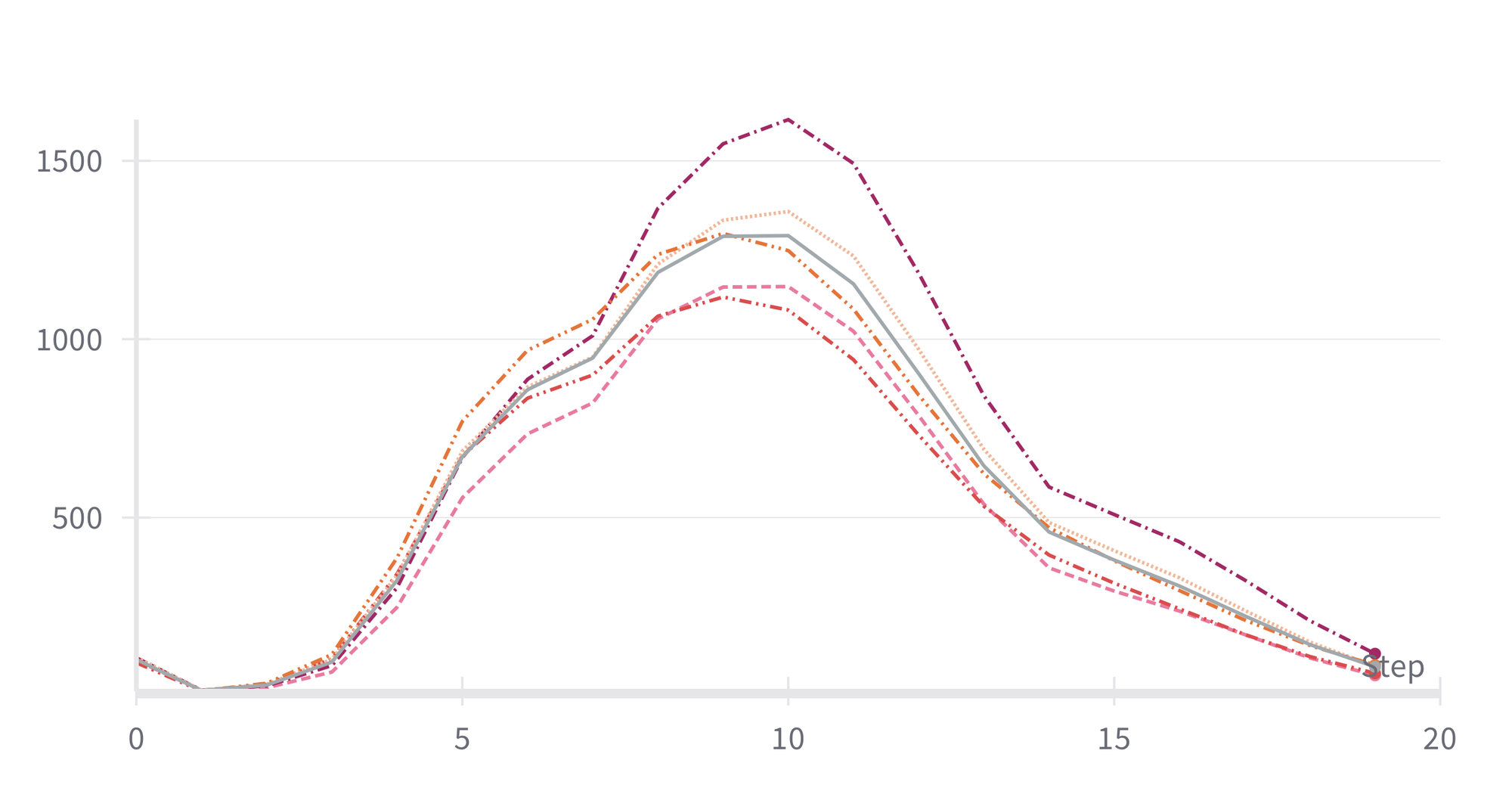}
        \caption{LE}
    \end{subfigure}

    \vspace{1em}

    \begin{subfigure}[b]{0.45\textwidth}
        \centering
        \includegraphics[width=\textwidth]{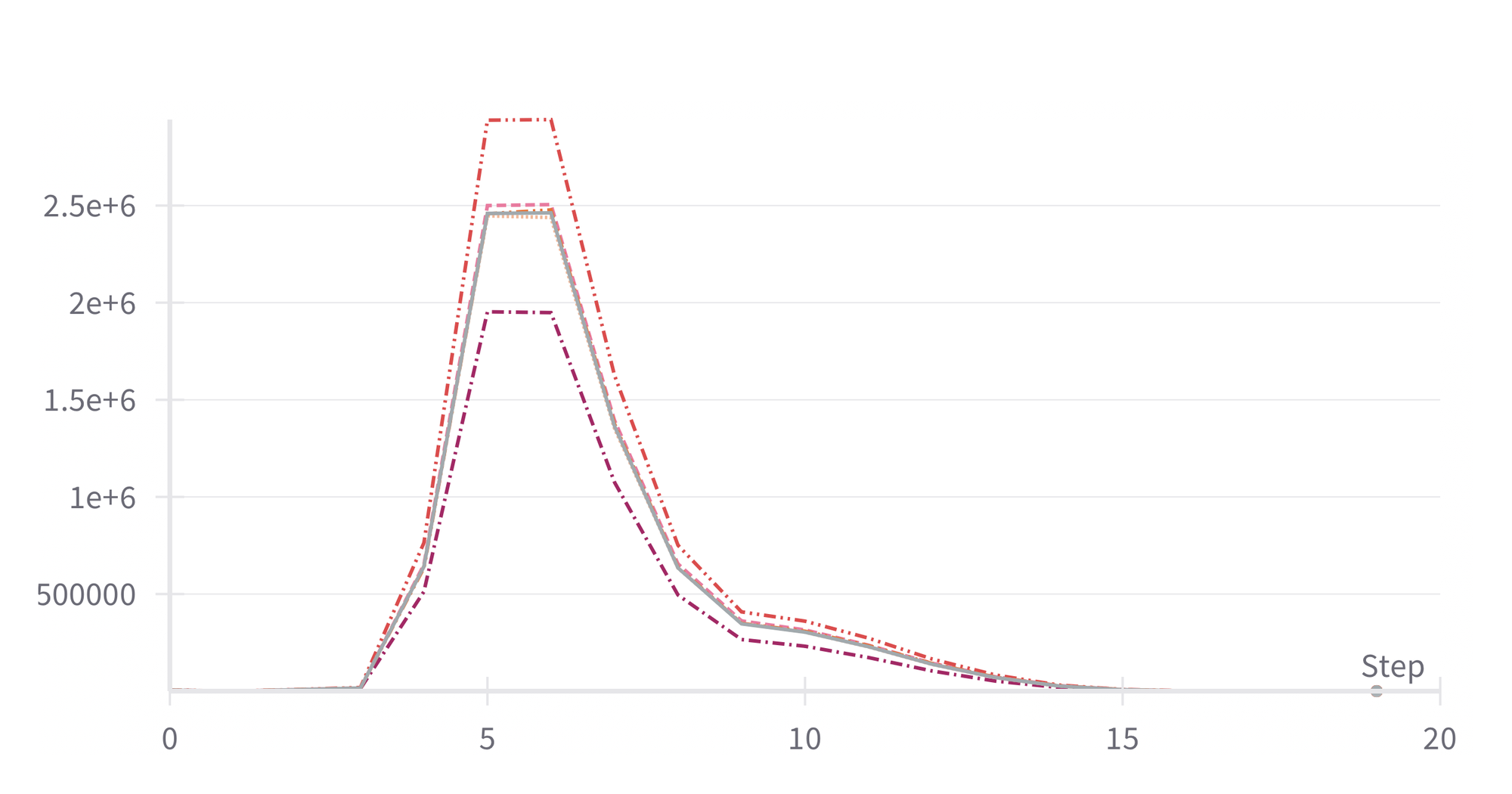}
        \caption{$|\beta^\top \mu|$}
    \end{subfigure}
    \hspace{0.05\textwidth}
    \begin{subfigure}[b]{0.45\textwidth}
        \centering
        \includegraphics[width=\textwidth]{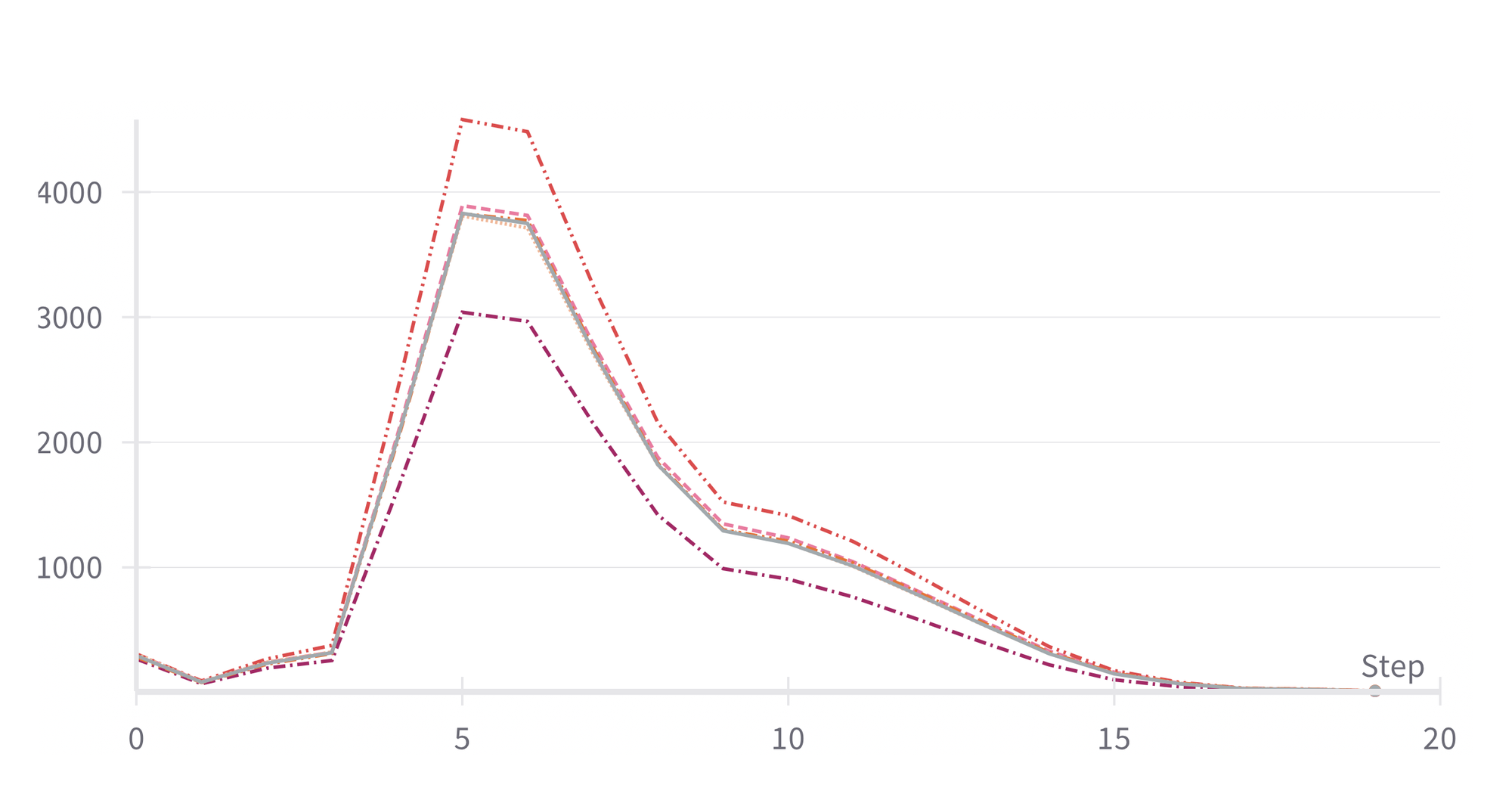}
        \caption{LE}
    \end{subfigure}

    \caption{
    CAR dataset training results across four different seeds.
    Each row corresponds to a different seed (Seed 1–4 from top to bottom).
    For each seed, the left and right plots represent $|\beta^\top \mu|$ and LE, respectively.
    Results were computed using the features of five randomly selected classes from the CAR dataset test set.
    }
        \label{subsec_cars}
\end{figure}

\begin{figure}[ht]
    \centering

    \begin{subfigure}[b]{0.45\textwidth}
        \centering
        \includegraphics[width=\textwidth]{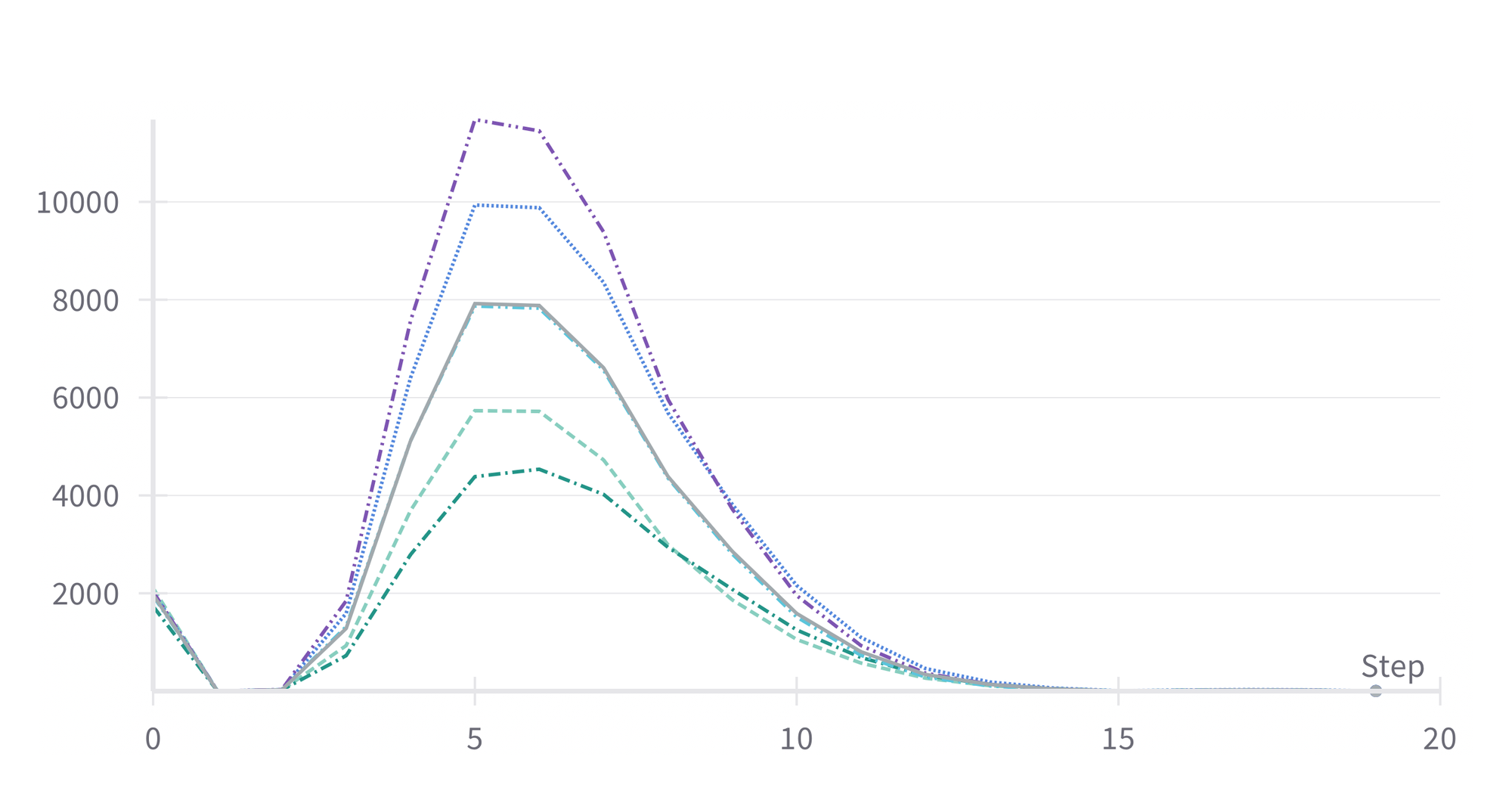}
        \caption{$|\beta^\top \mu|$}
    \end{subfigure}
    \hspace{0.05\textwidth}
    \begin{subfigure}[b]{0.45\textwidth}
        \centering
        \includegraphics[width=\textwidth]{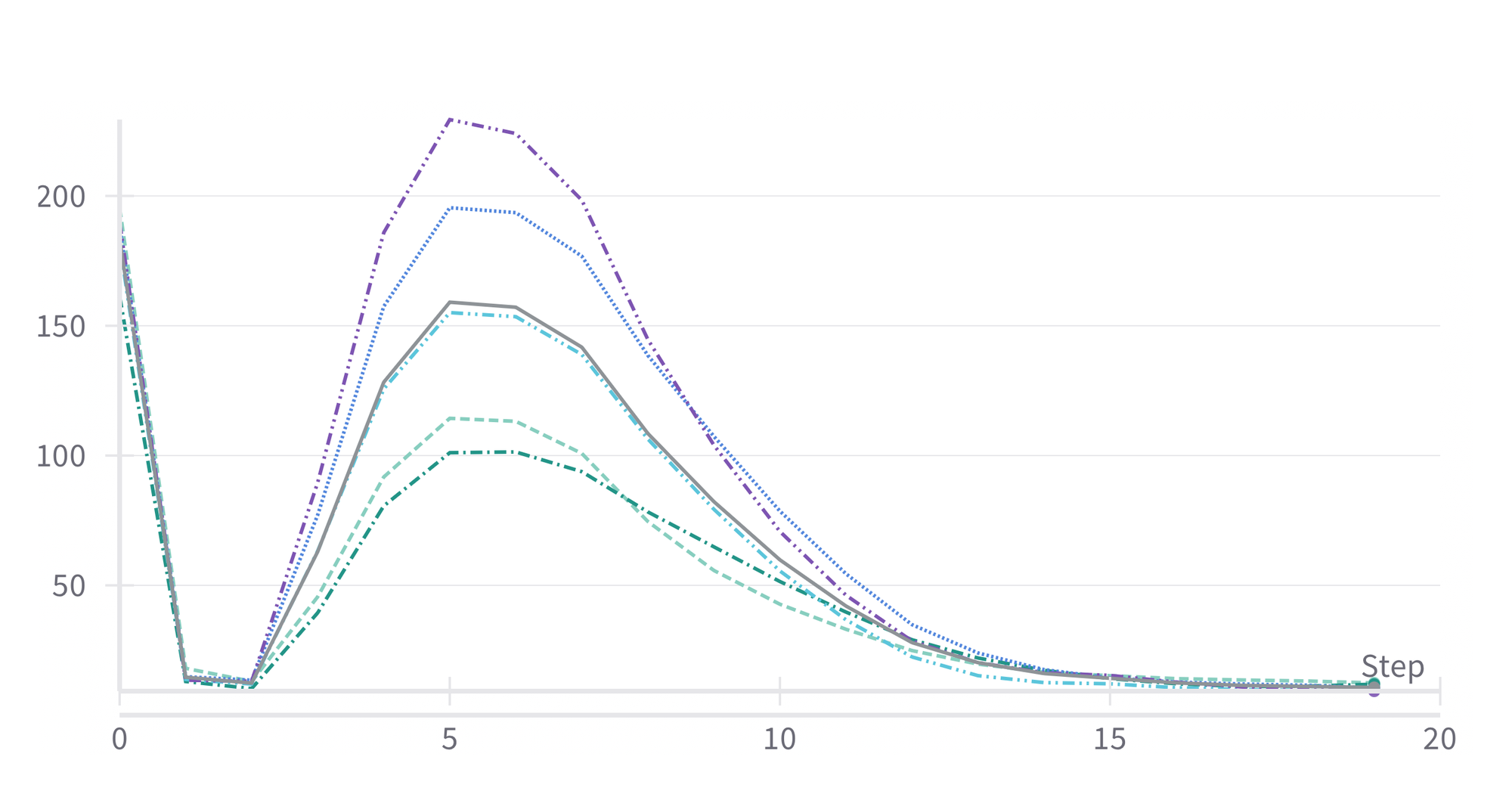}
        \caption{LE}
    \end{subfigure}

    \vspace{1em}

    \begin{subfigure}[b]{0.45\textwidth}
        \centering
        \includegraphics[width=\textwidth]{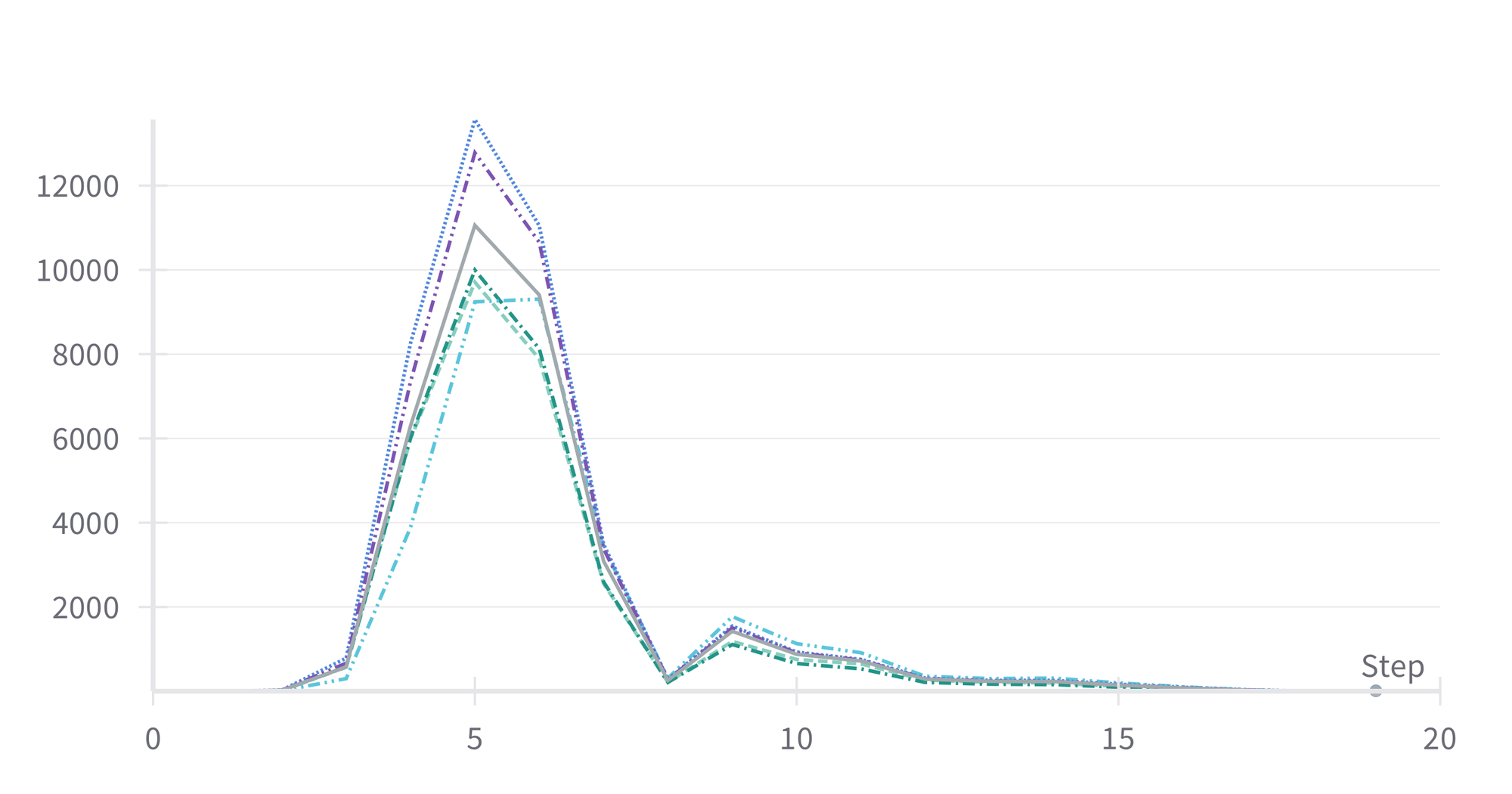}
        \caption{$|\beta^\top \mu|$}
    \end{subfigure}
    \hspace{0.05\textwidth}
    \begin{subfigure}[b]{0.45\textwidth}
        \centering
        \includegraphics[width=\textwidth]{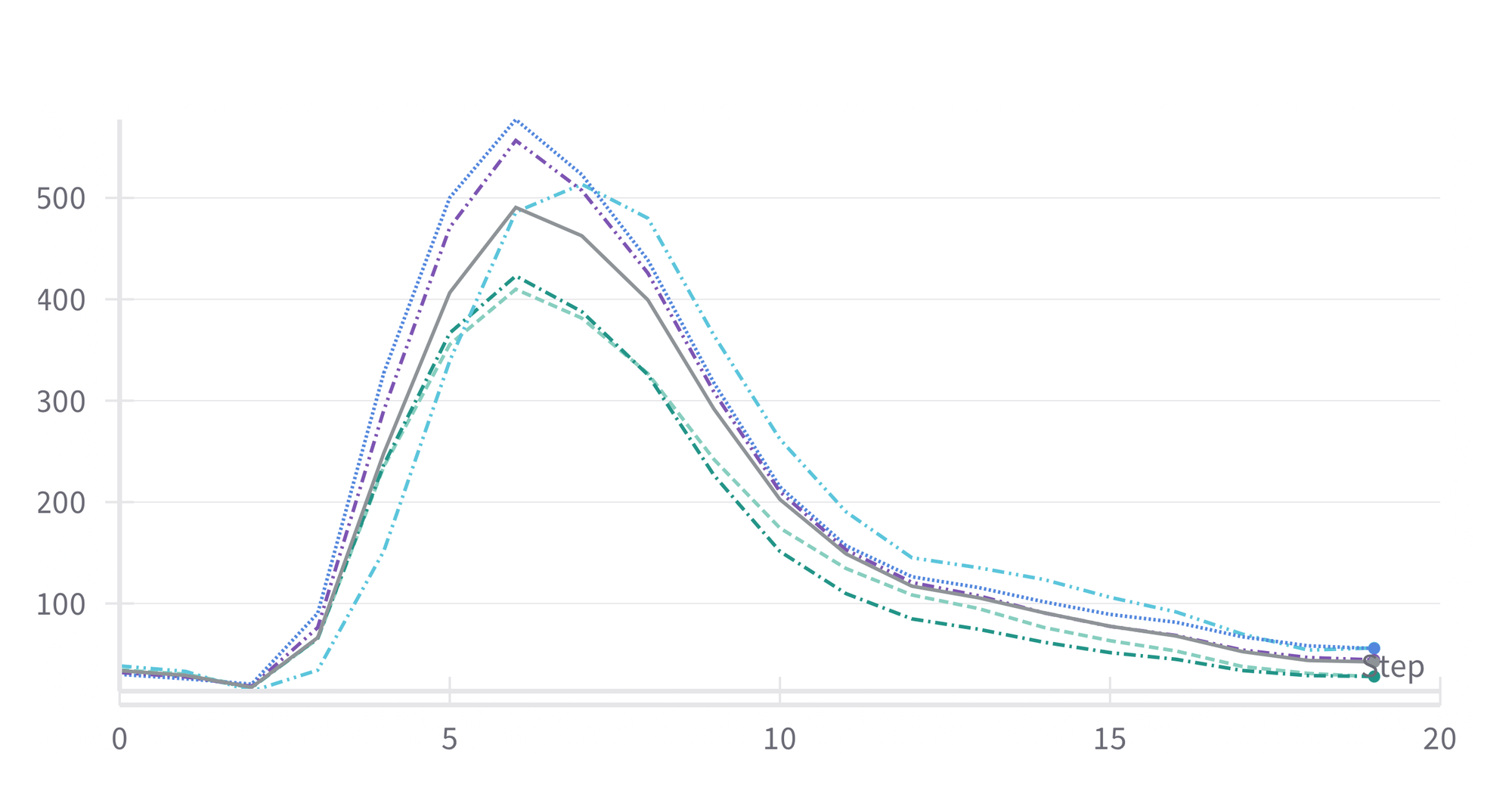}
        \caption{LE}
    \end{subfigure}

    \vspace{1em}

    \begin{subfigure}[b]{0.45\textwidth}
        \centering
        \includegraphics[width=\textwidth]{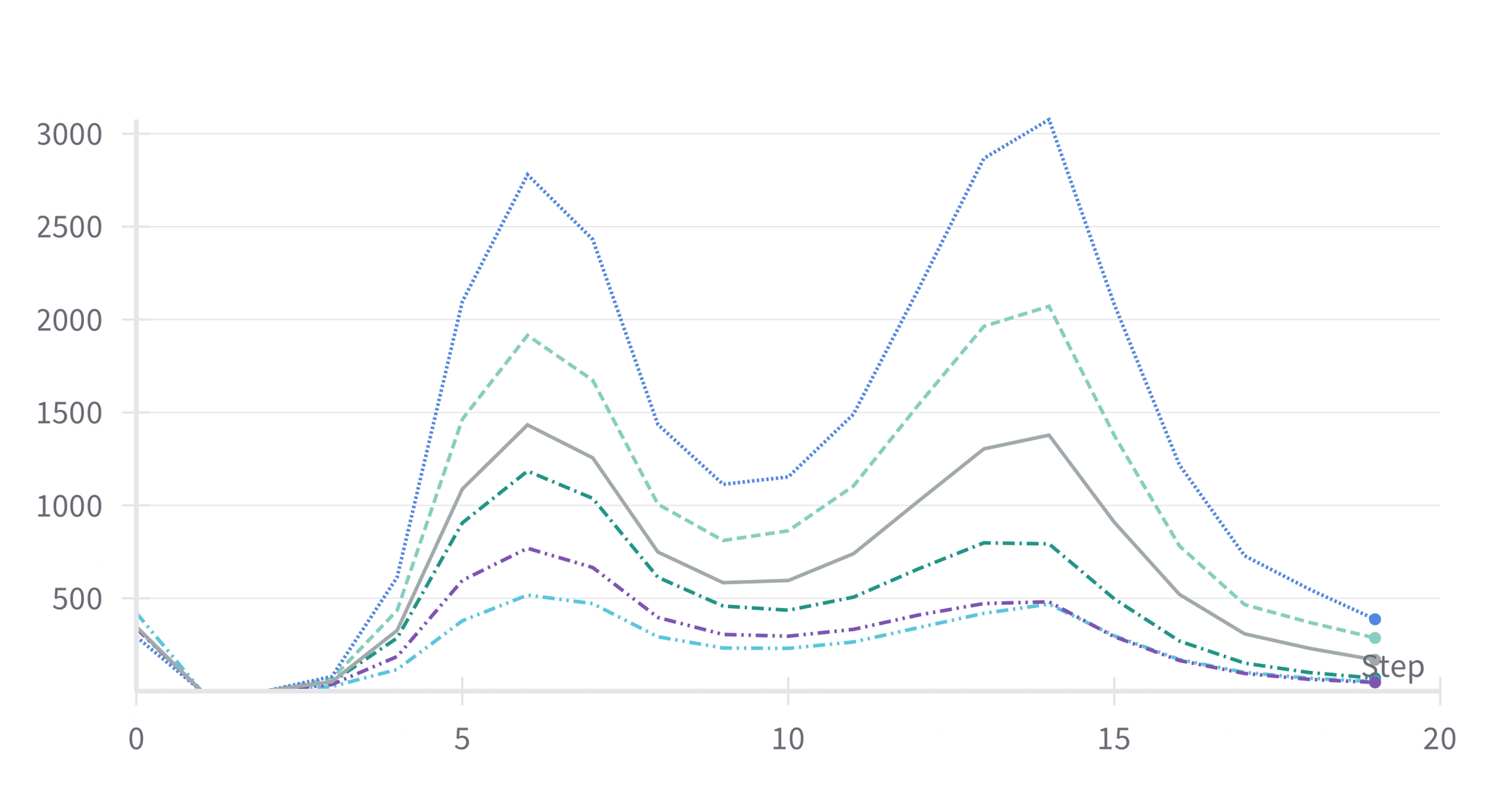}
        \caption{$|\beta^\top \mu|$}
    \end{subfigure}
    \hspace{0.05\textwidth}
    \begin{subfigure}[b]{0.45\textwidth}
        \centering
        \includegraphics[width=\textwidth]{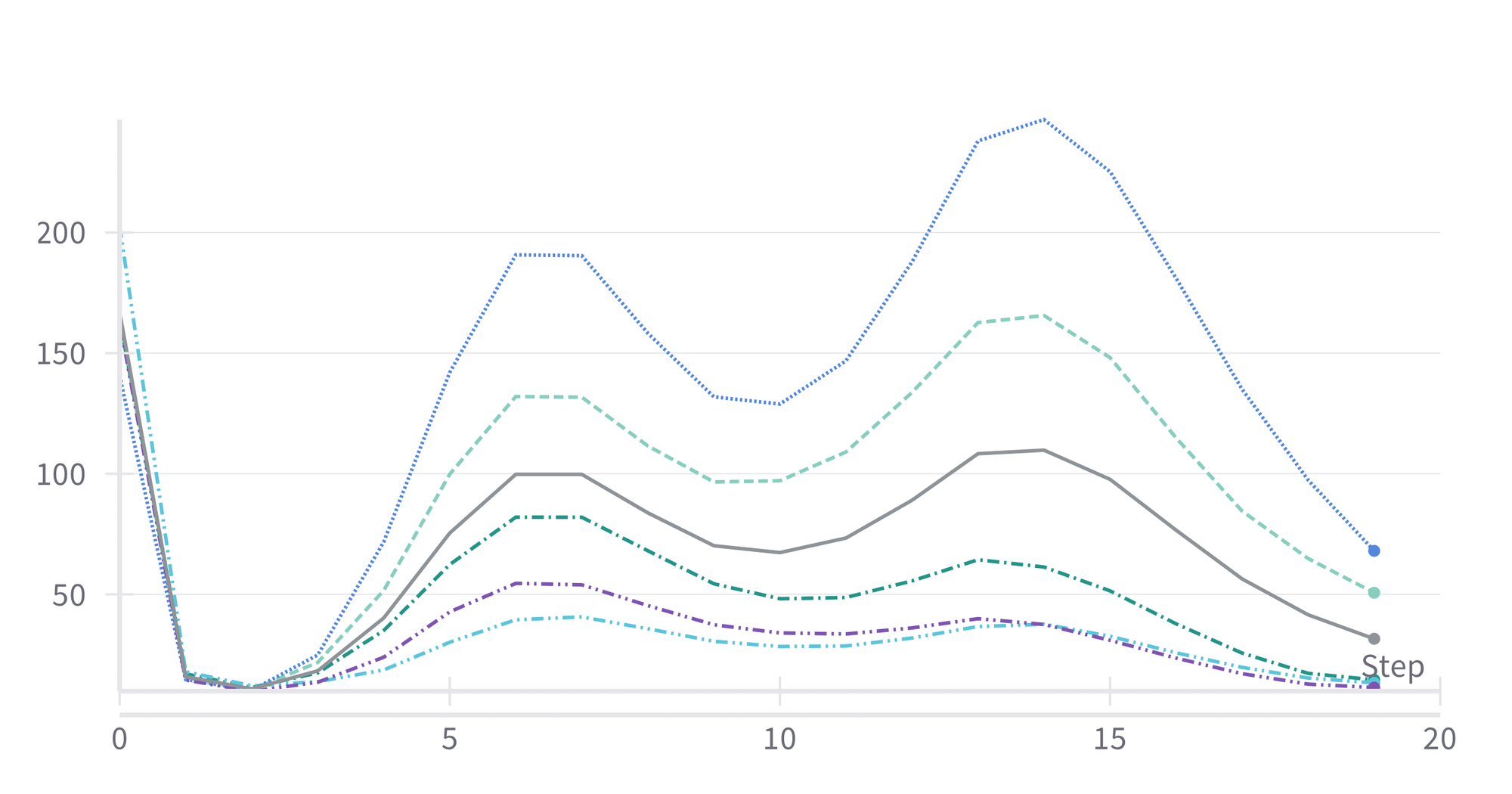}
        \caption{LE}
    \end{subfigure}

    \vspace{1em}

    \begin{subfigure}[b]{0.45\textwidth}
        \centering
        \vspace{1.3em}
        \includegraphics[width=\textwidth, trim=0 0 0 200, clip]{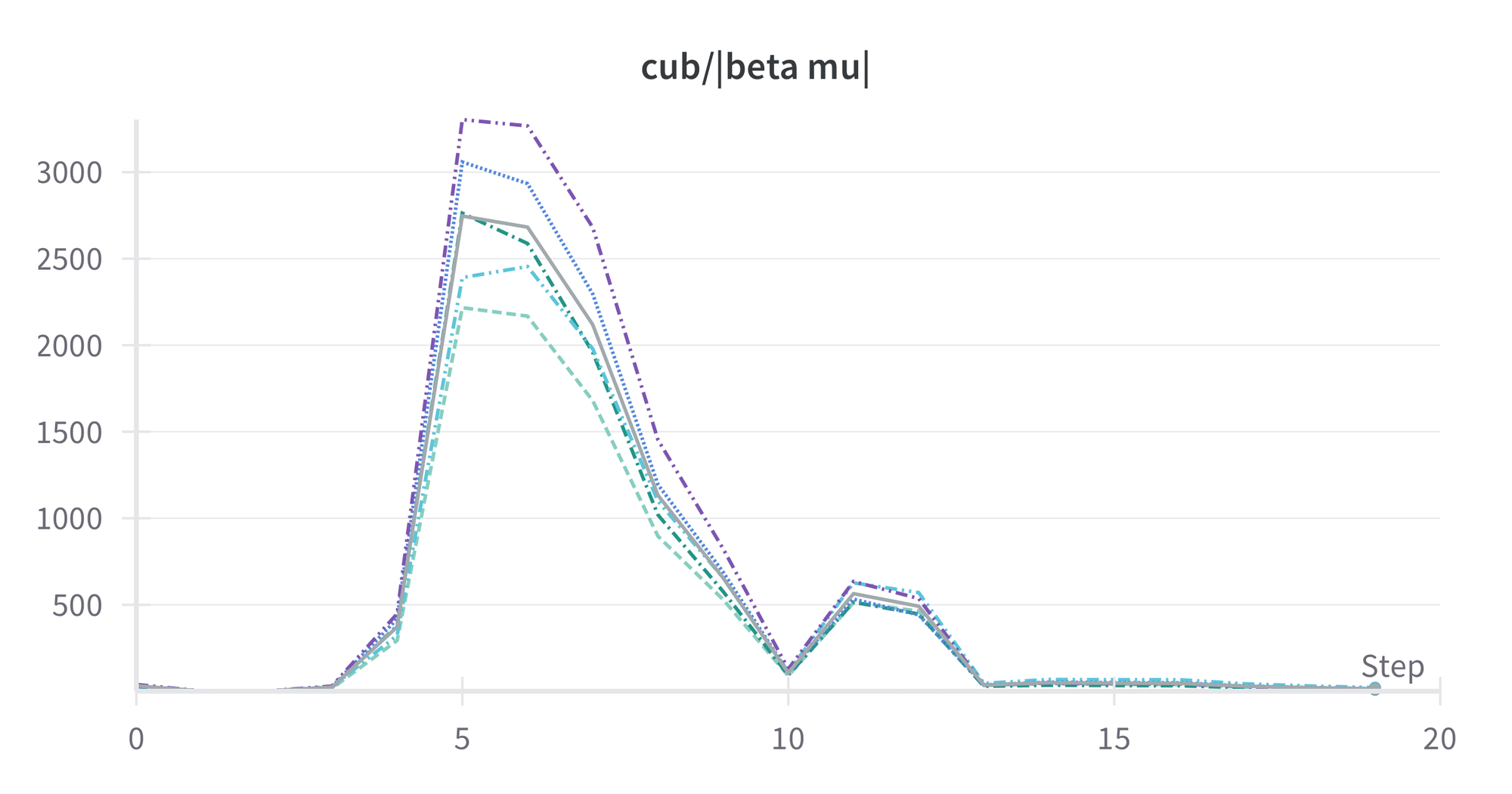}
        \caption{$|\beta^\top \mu|$}
    \end{subfigure}
    \hspace{0.05\textwidth}
    \begin{subfigure}[b]{0.45\textwidth}
        \centering
        \vspace{1.3em}
        \includegraphics[width=\textwidth, trim=0 0 0 200, clip]{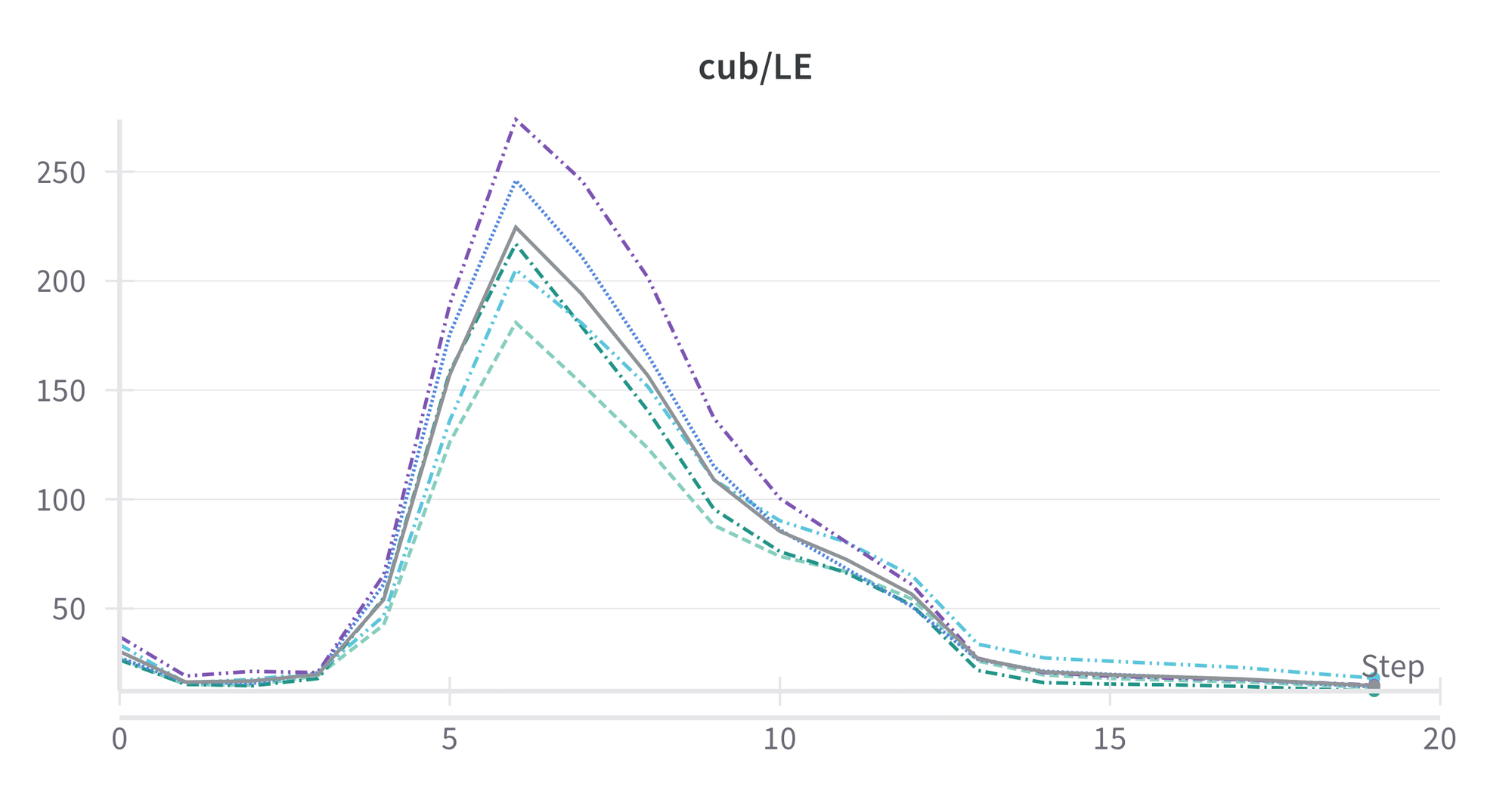}
        \caption{LE}
    \end{subfigure}

    \caption{
    CUB dataset training results across four different seeds.
    Each row corresponds to a different seed (Seed 1–4 from top to bottom).
    For each seed, the left and right plots represent $|\beta^\top \mu|$ and LE, respectively.
    Results were computed using the features of five randomly selected classes from the CUB dataset test set.
    }
\label{subsec_cub}
\end{figure}

The results of the empirical validation are presented in \cref{subsec_cars} for the model trained with the CARS196 dataset and in \cref{subsec_cub} for the model trained with the CUB200 dataset.
In most cases, we observe that LE and \( |\beta^\top \mu| \) individually rise and fall in similar trends during training.
The gray line represents metrics calculated on the entire dataset, while the colored lines denote individual test classes.
Since classes were randomly sampled per seed, the same color represents the same class only within a single seed.

\section{Conclusion}
In this chapter, we explored the emergence of Local Elasticity in two-layer neural networks, focusing on their behavior when trained in the proportional regime. 
We demonstrate that Local Elasticity arise simultaneously after just one step of training, especially in cases where data distributions closely resemble the training data. 
Furthermore, we validated our theoretical findings through experiments across various setups.
These experiments confirmed the theoretical predictions, showing that neural networks exhibit stronger Local Elasticity when evaluated on data distributions closer to the training set.

\chapter{Experimental Validation}
\label{chp:clusteremp}

\begin{figure}[ht]
    \centering
    \includegraphics[width=0.66\textwidth, trim=0 10 0 5, clip]{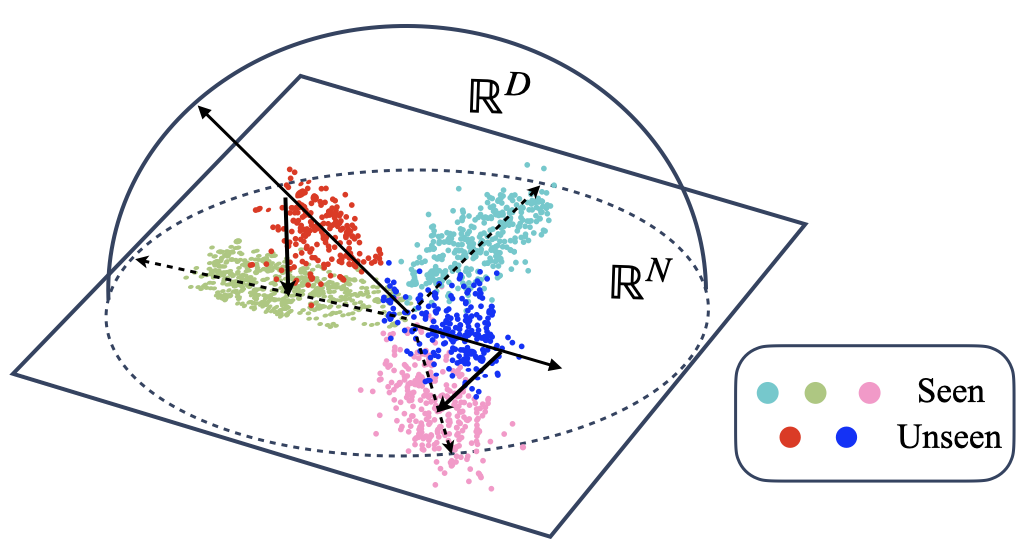}
      \caption{Unseen embedding in feature space: When classification training is performed, the seen features (neural) collapse to an effective dimensional space $\mathscr{F} \approx \mathbb{R}^{\lvert C \rVert}$ lower than the embedding space $\mathbb{R}^D$. Also, unseen features exist in the neighborhood of the subeigenspace which are constructed by the seen features.}
      \label{fig:1}
\end{figure}

\section{Introduction}
Our analysis identified two key theoretical insights regarding feature clustering under unseen distributions. In this chapter, we intend to verify this in an actual setting.

First, effective feature transfer depends on the \textit{train-unseen similarity}. 
To validate this insight, we conducted experiments to examine whether higher Train–Unseen Semantic Similarity improves \textit{Recall@1} performance. 
In addition, we evaluated the impact of adding similar versus dissimilar classes, showing that adding semantically similar classes effectively enhances \textit{Recall@1}. 
We further demonstrated that \textit{Effect of Redundant Assignment Reduction} outperforms random class reduction. 
Finally, to support our experimental setting, we analyzed the relationship between train-unseen similarity and semantic similarity, as well as the relationship between clustering criteria and \textit{Recall@1}.

Second, we demonstrate that unseen features are embedded based on their similarity to seen features.
To validate this in real data setup, we applied spectral analysis to both seen and unseen embeddings.
Our findings show that a significant portion of the feature space is redundant, and unseen data largely resides within the span of the seen class features. Specifically, we analyzed the effective rank of the feature space and confirmed that features occupy only a effective subspace of the available dimensions.
We then inspected the sub-eigenspace of seen features, verifying that clustering remains effective even when restricted to the low-dimensional span of seen classes.
Moreover, by projecting unseen features onto the span of a few eigenvectors derived from the seen features, accounting for only 20\% of the original dimension, the projected features resulted in a \textit{Recall@1} drop of less than 5\% in a retrieval task.
Finally, to provide an intuitive validation of our claims, we inspected the 2D embedding space using the MNIST dataset, visually confirming the validity of our findings.
These analyses offer practical insights into the role of feature similarity in enabling effective feature transfer under unseen distributions, and highlight the representation redundancy in neural network feature spaces.

\subsection{Common Setup}

We use the datasets CAR (Vehicle,  \citet{Krause_2013_ICCV_Workshops}), CUB (Bird, \citet{wah2011caltech}), SOP (Product, \citet{song2015deepmetriclearninglifted}), and ISC (Clothing,  \citet{Liu_2016_CVPR}), referred as \textit{Domain}.
We define ImageNet \citep{in1k} subsets for the Vehicle, Bird, Product, and Clothing domains, denoted as I(V), I(B), I(P), and I(C), and refer to them as \textit{sub In1k}. The classes are manually selected and listed in \cref{app_sec_in1ksubset}.
We also define a dataset called \textit{subsampled whole In1k}, which includes all classes.
To balance the number of samples per class with those in \textit{Domain} data, we subsample 82, 58, 5, and 6 samples per class in ImageNet variants, respectively. 
Most experimental configurations follow the approach of \citet{zhai2019classificationstrongbaselinedeep}, a seminal baseline.
We utilize ResNet-18 and 50~\citep{he2015deepresiduallearningimage} with random initialization and ImageNet pre-trained weights.

\section{Effect of Train–Unseen Semantic Similarity on Clustering}
We examine if the positive relationship between \textit{train-unseen similarity} and clustering criteria also holds for semantic similarity and \textit{Recall@1}. 
In most cases, clustering performance is higher when the unseen classes belong to the same semantic domain as the training classes.

\begin{figure}
    \centering
     \begin{minipage}{0.48\textwidth}
        \centering
    \includegraphics[scale=0.35]{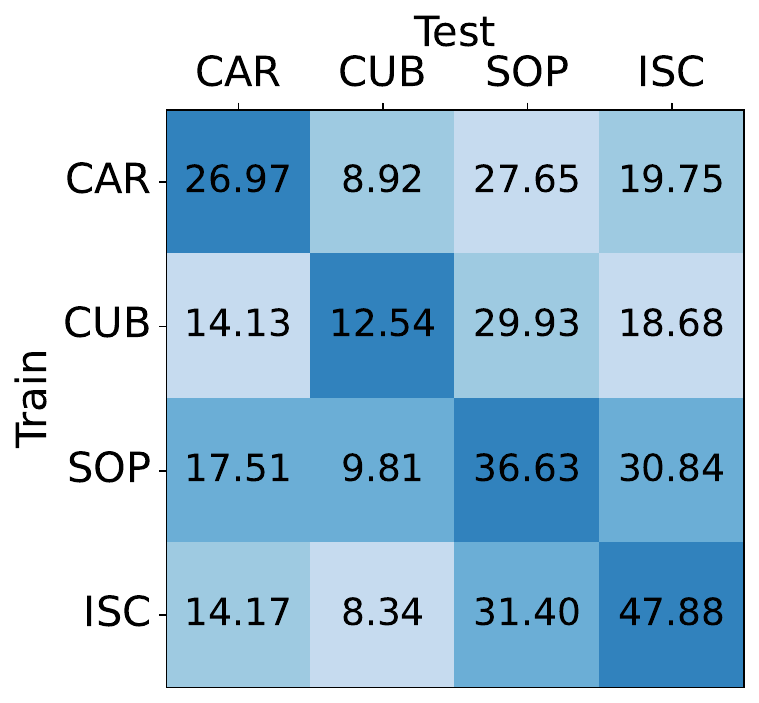}
        \caption*{\hspace{0.7cm}ResNet18 (init)}
    \end{minipage}
    \begin{minipage}{0.48\textwidth}
        \centering
        \includegraphics[scale=0.35]{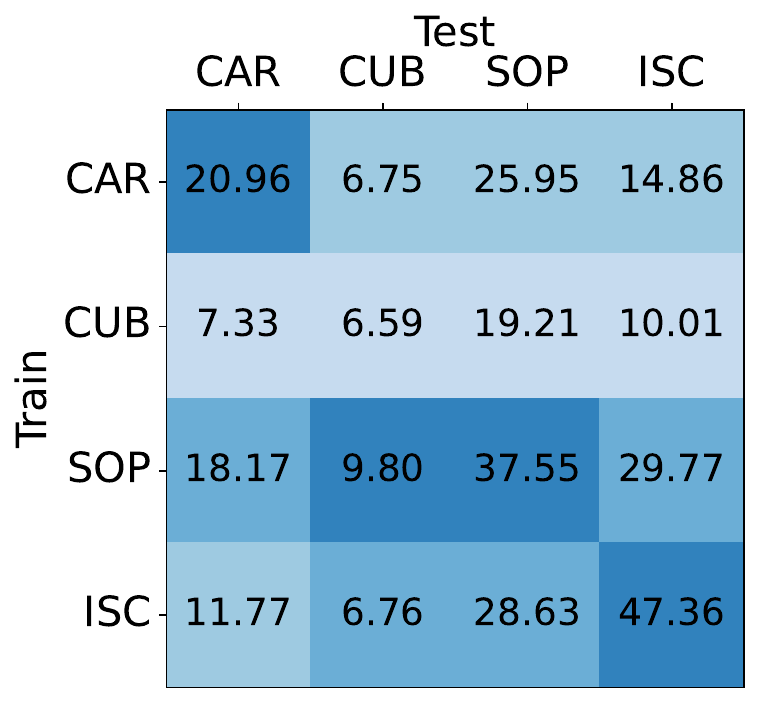}
        \caption*{\hspace{1cm}ResNet50 (init)}
    \end{minipage}  
    \begin{minipage}{0.48\textwidth}
        \centering
        \includegraphics[scale=0.35]{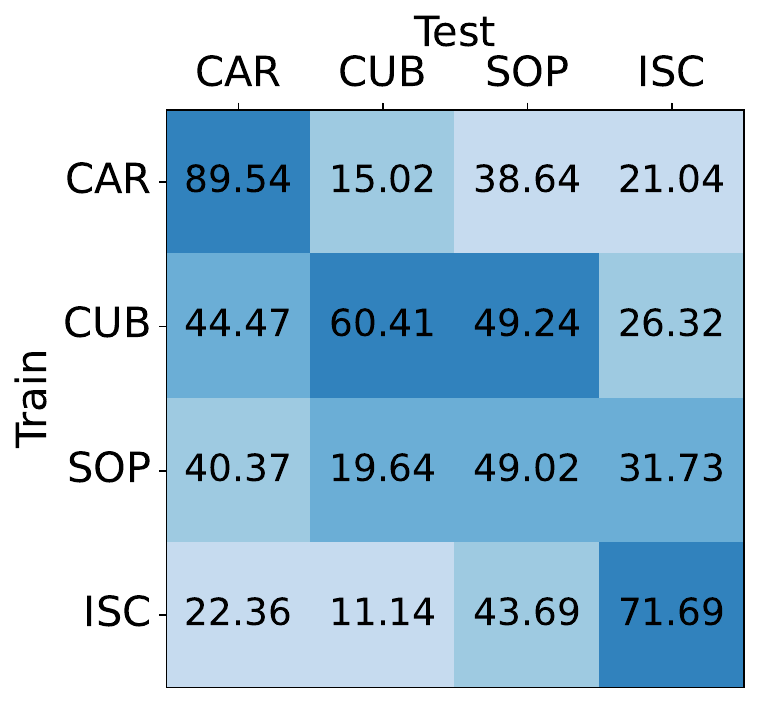}
        \caption*{\hspace{0.7cm}ResNet18 (pre)}
    \end{minipage}
        \begin{minipage}{0.48\textwidth}
        \centering
        \includegraphics[scale=0.35]{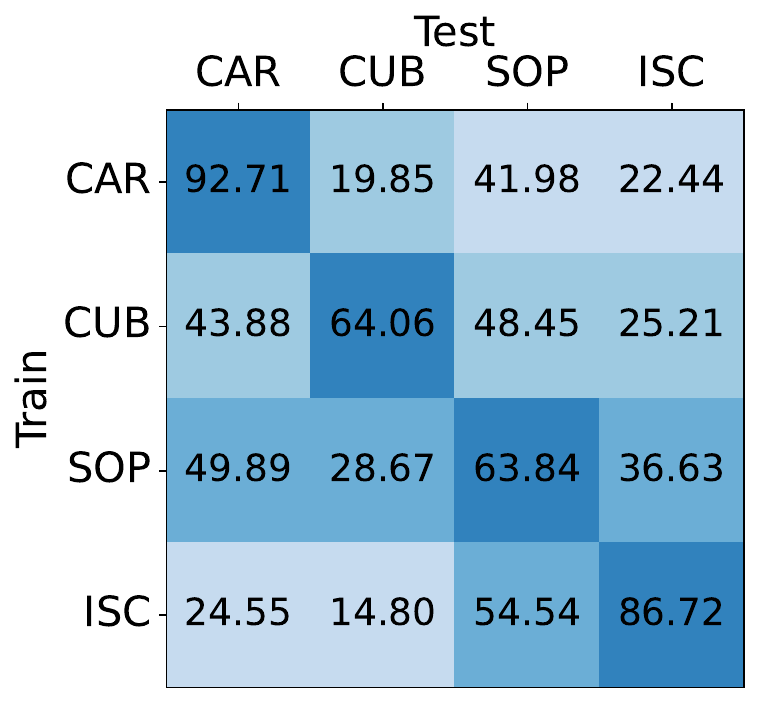}
        \caption*{\hspace{1cm}ResNet50(pre)}
    \end{minipage}
    \caption{Expr. \RNum{4}, \textit{Recall@1} measurements. In most cases, the highest performance is observed when the domains of the training and test datasets correspond.
    }  
    \label{fig_heatmap_main}
\end{figure}

We train with each \textit{Domain} dataset (CAR, CUB, SOP, and ISC train) and \textit{Domain}+\textit{sub In1k} dataset (CAR+I(V), CUB+I(B), SOP+I(P), and ISC+I(C)), and then measured how well each model clusters across all test datasets (CAR, CUB, SOP, and ISC test).  We repeat each experiment with three repetitions.
\Cref{fig_heatmap_main} demonstrates that clustering test data semantically related to training classes is more effective than using classes from unrelated domains. This observation aligns with our theoretical prediction that clustering performance increases as \textit{train-unseen similarity} increases, provided under limited redundant \textit{assignments}. The trend held in 29 out of 32 experiments. Refer to 
Also \Cref{fig_heatmap_dom_ins} shows results using the \textit{Domain}+\textit{sub In1k} dataset across both initialized and pretrained models.  
In both cases, models trained on a specific domain exhibit superior performance on test data from the same domain. \Cref{tab_heatmap_backdata1}, \cref{tab_heatmap_backdata2} contain the original data prior to plotting.

\section{Evaluating the Impact of Similar vs. Dissimilar Class Additions}
We evaluate whether the theoretical result that feature expressiveness improves only with a larger number of non-orthogonal spike directions holds in practice.
Specifically, we examine whether increasing the number of semantically similar training classes enhances clustering performance, while adding semantically dissimilar classes does not. We repeat each experiment with three repetitions.

\begin{figure}[t]
    \centering
\begin{subfigure}{0.48\textwidth}
    \includegraphics[width=\textwidth]{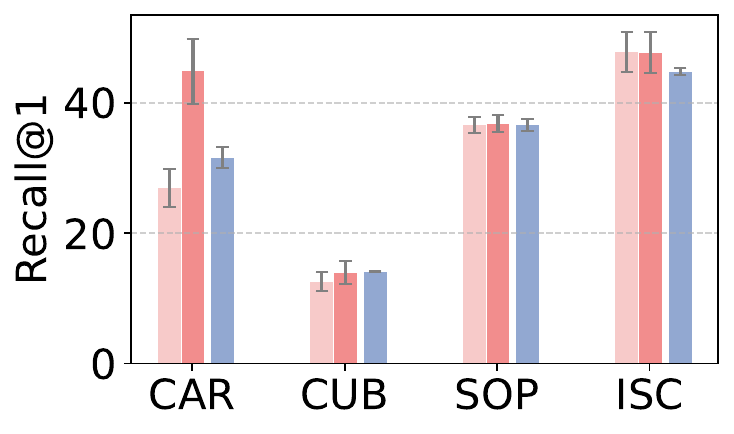}
    \caption*{\hspace{1cm}ResNet18(init)}
\end{subfigure}
\begin{subfigure}{0.48\textwidth}
    \includegraphics[width=\textwidth]{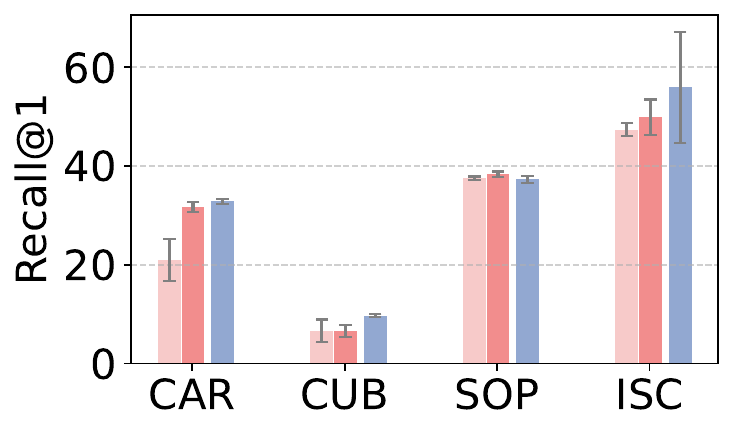}
    \caption*{\hspace{1cm}ResNet50(init)}
\end{subfigure}
\begin{subfigure}{0.48\textwidth}
    \includegraphics[width=\textwidth]{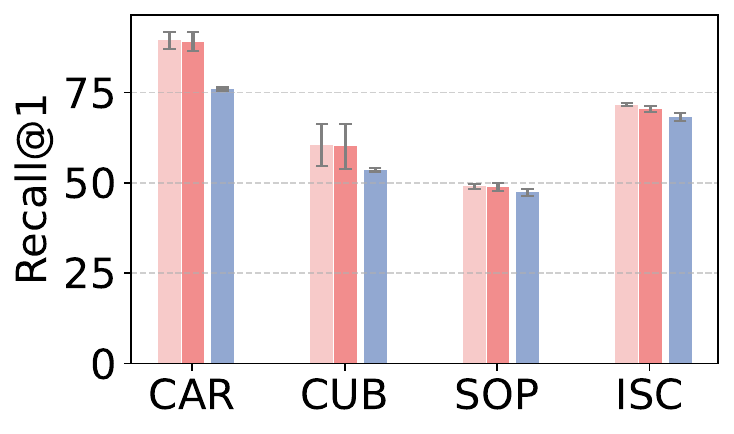}
    \caption*{\hspace{1cm}ResNet18(pre)}
\end{subfigure}
\begin{subfigure}{0.48\textwidth}
    \includegraphics[width=\textwidth]{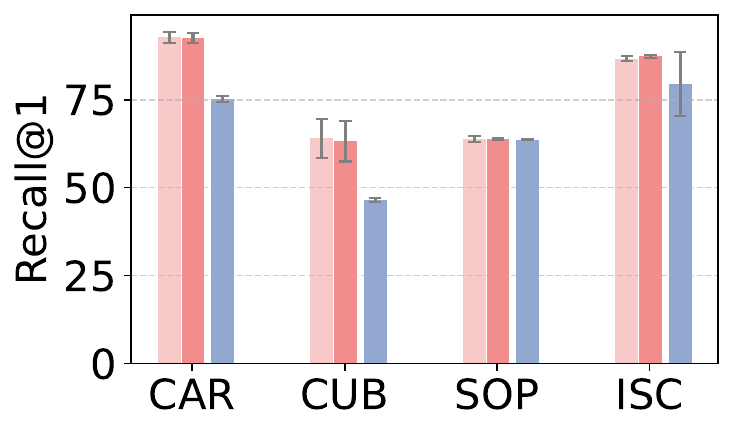}
    \caption*{\hspace{1cm}ResNet50(pre)}
\end{subfigure}
\caption{Expr \RNum{5}. 
    The pink \begin{tikzpicture}
    \fill[fill={rgb,255:red,247; green,202; blue,201}] (0,0) rectangle (0.3,0.15);
\end{tikzpicture}, red \begin{tikzpicture}
    \fill[fill={rgb,255:red,242; green,141; blue,141}] (0,0) rectangle (0.3,0.15);
\end{tikzpicture}, and blue \begin{tikzpicture}
    \fill[fill={rgb,255:red,146; green,168; blue,209}] (0,0) rectangle (0.3,0.15);
\end{tikzpicture} represent \textit{Domain}, \textit{Domain}+\textit{sub In1k}, \textit{Domain}+\textit{subsampled whole In1k}, respectively.
Adding all ImageNet classes (\textit{Domain} + \textit{subsampled whole In1k}) yields similar performance gains to adding only domain-relevant classes (\textit{Domain} + \textit{sub In1k})}
\label{fig_bar_main}
\end{figure}

In \cref{fig_bar_main}, after learning the \textit{Domain}, \textit{Domain+sub In1k}, and \textit{Domain+subsampled whole In1k}, we measure \textit{Recall@1} for corresponding test sets. 
Including all ImageNet classes to \textit{Domain} offers no clear advantage over including only related ImageNet classes. 
This supports our results that feature extraction is driven by similar training classes with the input forming non-orthogonal \textit{spike directions}. See \cref{fig_barplot_data_num} for numerical results. \cref{tab_bar_backdata} contain the original data prior to plotting.

\begin{figure}[ht]
    \centering
    \includegraphics[scale=0.32]{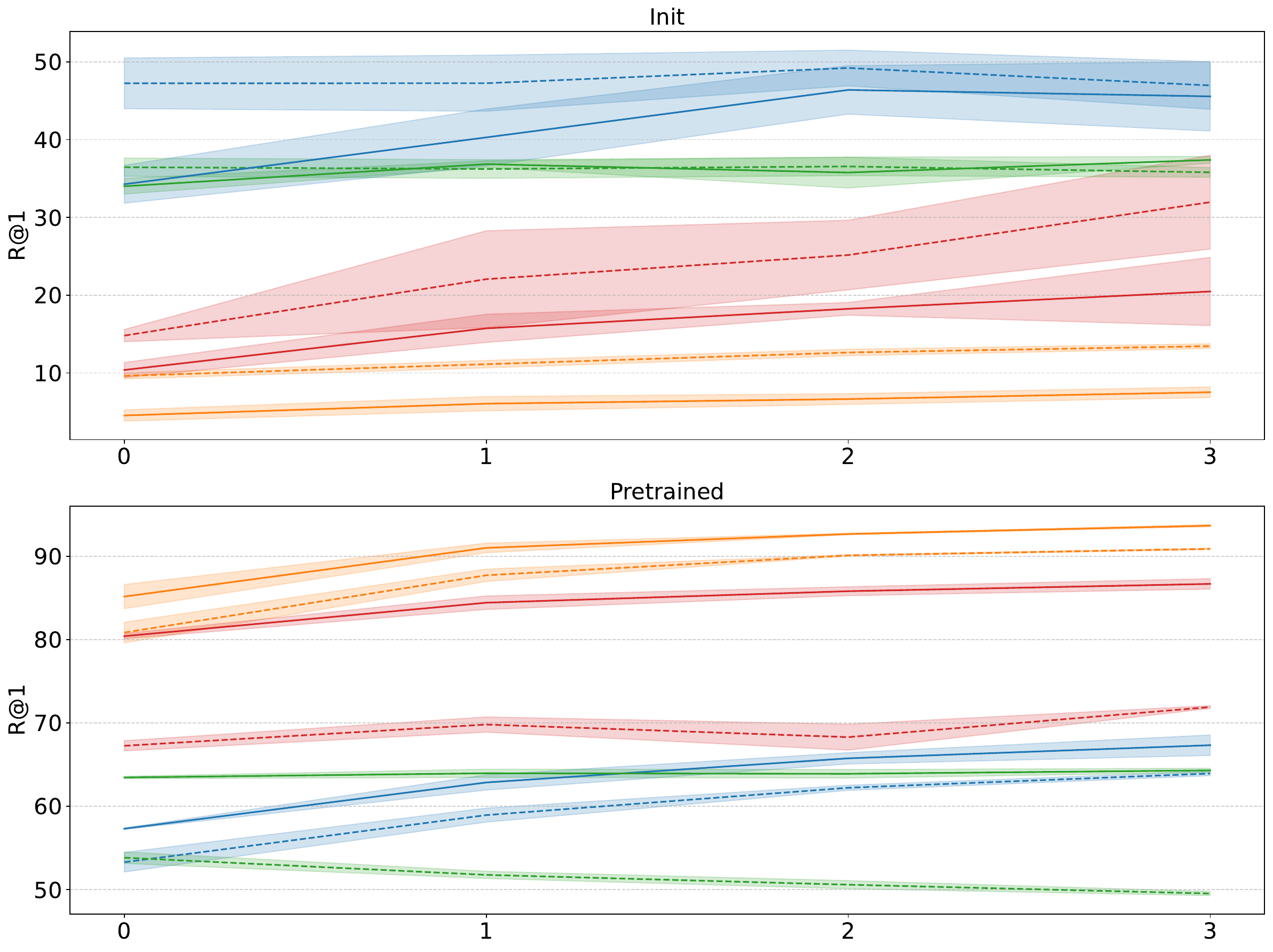}
    \caption{Expr \RNum{6}, it is represented as follows: ResNet18 \begin{tikzpicture}[baseline=-0.5ex]
        \protect\draw[line width=0.8pt, color={rgb,255:red,0; green,0; blue,0}, dashed] (0, 0) -- (0.4, 0);
    \end{tikzpicture}, 
    ResNet50 \begin{tikzpicture}[baseline=-0.5ex]
        \protect\draw[line width=0.8pt, color={rgb,255:red,0; green,0; blue,0}] (0, 0) -- (0.4, 0);
    \end{tikzpicture}, 
    Dataset \textcolor[HTML]{d62728}{CAR}, \textcolor[HTML]{ff7f0e}{CUB},  \textcolor[HTML]{2ca02c}{SOP}, \textcolor[HTML]{1f77b4}{ISC}. 
    As the steps increased and related classes were added, performance generally improved consistently. 
    }
    \label{fig_cls_inc_init_main}
\end{figure}

In \cref{fig_cls_inc_init_main}, we investigate how gradually increasing the number of semantically related training classes affects clustering performance on each \textit{Domain} test dataset.
Each \textit{Domain} training datasets is divided into four stages, introducing 25\%, 50\%, 75\%, and 100\% of its classes at Steps 0 through 3, respectively. The classes are randomly sampled. We note that \cref{tab_cls_inc_setup} shows the number of classes per step for each dataset.
This results show that increasing the number of semantically related training classes improves performance.

\section{Effect of Redundant Assignment Reduction}
We test if removing redundantly \textit{assigned} unseen classes improves performance more than random removal.
As suggested by the theoretical results on \textit{Separability}, we validated whether eliminating duplicate in the \textit{assignments} improves performance.
To clarify, we will provide an example of duplicate \textit{assignment} at Note \ref{note_dup_assign_example}.
\begin{note}[Example of duplicate \textit{assignment}]
    \label{note_dup_assign_example}
    For two train classes \(\mathscr{c}^{(train)}_1, \mathscr{c}^{(train)}_2\) and two test classes \(\mathscr{c}^{(test)}_1, \mathscr{c}^{(test)}_2\), if most instances of \(\mathscr{c}^{(test)}_1\) and \(\mathscr{c}^{(test)}_2\) are classified as \(\mathscr{c}^{(train)}_1\), both test classes are assigned to \(\mathscr{c}^{(train)}_1\), resulting in duplication. Conversely, if \(\mathscr{c}^{(test)}_1\) is classified as \(\mathscr{c}^{(train)}_2\) and \(\mathscr{c}^{(test)}_2\) as \(\mathscr{c}^{(train)}_1\), they are assigned without duplication.
\end{note}

\paragraph{Experiment Settings}
To validate, we introduce treatment and control groups.
For the treatment group, we eliminate duplicate in the \textit{assignments} for the train classes, i.e., for each unseen class, the most frequently classified training class is aggregated, and the classes are randomly removed to ensure that the selected training classes become unique (refer Algorithm \cref{alg:reduced_sampling}).
For the control group, we randomly selected the same number of classes as the treatment group (refer to Algorithm \cref{alg:random_sampling}).
This process is repeated five times.
For the dataset, we used the following categories corresponding to each domain: \textit{Domain}, \textit{sub In1k}, \textit{Domain+sub In1k}, and \textit{subsampled whole In1k} for Vehicle, Bird, Product, and Clothing.
In the case of the \textit{subsampled whole In1k} dataset for this Experiment, we performed sampling by selecting 100 instances per class.

\begin{algorithm}[ht]
    \caption{Random Sampling}
    \label{alg:random_sampling}
 \begin{algorithmic}
    \State \textbf{Input:} Number if unseen classes $u$, number of classes $|L|$
    \State \textbf{Output:} Sampled class set $S_{\text{random}}$
    \State Set $S_{\text{random}} \leftarrow \text{random.sample}(\{0, 1, \dots, u - 1\}, |L|)$
    \State \textbf{return} $S_{\text{random}}$
 \end{algorithmic}
 \end{algorithm}
 
\begin{algorithm} [ht]
  \caption{Duplicated \textit{assignment} reduction sampling}
  \label{alg:reduced_sampling}
  \begin{algorithmic}[1]
    \State \textbf{Input:} Model $f$, unseen data loader $\mathcal{D}$, number of train classes $C_{\text{train}}$, number of unseen classes $C_{\text{unseen}}$
    \State \textbf{Output:} Sampled class set $S_{\text{nondup}}$
    \State Initialize counter matrix $\texttt{counter} \leftarrow \mathbf{0}^{C_{\text{unseen}} \times C_{\text{train}}}$
    \For{$(\texttt{img}, \texttt{label})$ in $\mathcal{D}$}
      \State $\texttt{pred}\leftarrow f(\texttt{img})$ \hfill \textit{Predicted class indices}
      \State Update counter: $\texttt{counter}[\texttt{label}, \texttt{pred}] \mathrel{+}= 1$
    \EndFor
    \State $\texttt{top1\_index} \leftarrow \text{argsort}(\texttt{counter}, \text{dim}=1, \text{descending}=\texttt{True})[..., 0]$
    \State $\texttt{unique\_label} \leftarrow \texttt{unique}(\texttt{top1\_index})$
    \State Initialize $S_{\text{nondup}} \leftarrow \emptyset$
    \For{each label $\ell$ in $\texttt{unique\_label}$}
      \State $I_{\ell} \leftarrow \{ i \mid \texttt{top1\_index}[i] = \ell \}$ \hfill \textit{Indices corresponding to label $\ell$}
      \State $i_{\text{sample}} \leftarrow \text{random.sample}(I_{\ell}, 1)$ \hfill \textit{Select one random index}
      \State $S_{\text{nondup}} \leftarrow S_{\text{nondup}} \cup \{ i_{\text{sample}} \}$
    \EndFor
    \State \textbf{return} $S_{\text{nondup}}$
  \end{algorithmic}
\end{algorithm}

\paragraph{Results}
Results for Expr. \RNum{7} is in \Cref{octa_1}, \Cref{octa_2}, \Cref{octa_3} and \Cref{octa_4}.
A total of 64 experiments are conducted, of which 51 demonstrated performance improvements; the estimated success rate is 79\%.
There is a 1.73\%$\pm$ 2.87 average percentage point improvement in \textit{Recall@1}, with a maximum improvement of 13.65 percentage point and a minimum decrease of -3.28 percentage point.
These results suggest that the duplicate reduction treatment group outperforms the randomly removed group with a binomial test p-value of $9.40 \times 10^{-7}$ \ie duplicate \textit{assignments} hinder clustering, corroborating our analysis of \textit{Separability}.

\section{Relationship between train-unseen similarity and semantic similarity}
In real world validation of our feature transfer theory, we surrogate the theoretical quantity (\textit{train-unseen similarity}) using a semantic similarity of the dataset domain. This analogy is justified, as data points in each dataset (CUB, CAR, SOP, ISC) exhibit consistent visual characteristics within the dataset. Nevertheless, to strengthen our claim, we conducted the following additional experiment.

For each dataset (CUB, CAR, SOP, ISC) with three seeds, we trained a model and extracted the class-wise mean embeddings from the training set as a surrogate for $\beta$. Similarly, we computed class-wise mean embeddings from the test sets as a surrogate for $\mu$. Then, for each test class, we computed the maximum cosine similarity with any of the train class means as Listing \ref{lst:example}.

As shown in Figures \ref{fig_tus_surrogate_test_resnet18_False}, \ref{fig_tus_surrogate_test_resnet50_False}, \ref{fig_tus_surrogate_test_resnet18_True} and \ref{fig_tus_surrogate_test_resnet50_True} for estimated kernel density, and \cref{tab_tussem_val} for statistics, the maximum cosine similarity between unseen and train class means tends to be highest when the train and test domains match. This supports our interpretation that semantic similarity across domains serves as a valid proxy for theoretical train-unseen alignment.

\begin{listing}[htbp]
    \caption{Observing train–unseen vs. semantic similarity}%
    \label{lst:example}
    \begin{lstlisting}[style=pythonstyle]
    # same procedure for mean_embeddings_train
    for test_dataset in [cub, car, sop, isc]:
    	embeddings, labels = extract_feature(model, test_dataset)
    	mean_embeddings_test = torch.zeros(num_unseen_classes, dim)
    	for uc in range(num_unseen_classes):
    		mean_embeddings_test[uc] =\
                embeddings[labels == uc].mean(dim=0).normalize()
    		# get statistics, sim: (num_unseen, num_seen) 
    		sim = mean_embeddings_test @ mean_embeddings_train.T 
    		max_values = sim.max(dim=1) # (num_unseen) 
    		median(max_values), mean(max_values), std(max_values)
    \end{lstlisting}
\end{listing}

\section{Relationship between clustering criteria and Recall@1}
To further validate the use of \textit{Recall@1} as a surrogate for clustering criteria, we evaluated \textit{Separability} as defined in Definition \cref{def_cs} for Expr. \RNum{4}. Following standard practice \citep{zhai2019classificationstrongbaselinedeep}, all models were trained with unit-normalized features, and thus we report only \textit{Separability}. Please refer \cref{tab_sep_rebuttal_expr4}.
The results indicate that models achieve the best \textit{Separability} of test data when trained on the corresponding domain (e.g., CAR test dataset trained on CAR training dataset), consistent with the trends observed in \textit{Recall@1}, thereby supporting the validity of \textit{Recall@1} as a surrogate.

\section{Analyzed the effective rank of feature space}
We analyzed the effective rank \cite{roy2007effective} for the seen and unseen features. 
Some properties of rank is naturally passed to the effective rank so it is able to be a practical method to prune out the redundant eigenvectors with small singular values near zero. It is assessed by the entropy of the normalized eigenvalues.
The target subeigenspace of seen embeddings is acquired by SVD.
The detailed algorithm is in Algorithm \ref{algo:rank}. 

Table \ref{table:effectivedim} shows the effective rank and its differences between the seen and unseen classes. We confirmed that the features effectively occupy a space that is much lower-dimensional than the actual feature dimension.
In addition, the effective rank of the seen classes is lower than that of unseen classes in all models with different backbones. This can be interpreted by feature embeddings of unseens located along the ETF of seen features with perturbations \textit{i.e.} unseen is not a pattern recognized by the neural network and cannot be collapsed well. We interpret this as arising from our theory, which suggests that the gradients are composed of low-rank directions that separate the classes.

\begin{table}[t]
\centering
\begin{tabular}{|c|c|cc|c|c|}
\hline
\multirow{2}{*}{Model}    & \multirow{2}{*}{$\text{Backbone}^\text{Emb. Dim.}$}  & \multicolumn{3}{c|}{Eff. Rank}     & \multirow{2}{*}{R@1} \\ \cline{3-5}
                          &                                                                                                         & \multicolumn{1}{c|}{Seen} & Unseen &   $\Delta$                             &                           \\ \hline
 Softmax               & BN-Inception$^{512}$                 &  \multicolumn{1}{|c|}{357}  & 354    &3                             & 80.8                      \\ \hline
NormSoftmax               & BN-Inception$^{512}$                                                                                         & \multicolumn{1}{c|}{348}  & 349    & -1                             & 83.0                      \\ \hline
Proxy synthesis           & BN-Inception$^{512}$                                                                                          & \multicolumn{1}{c|}{346}  & 352    & -6                             & 83.9                      \\ \hline
Softtriple                & BN-Inception$^{512}$                                                                                            & \multicolumn{1}{c|}{308}  & 324    & -16                            & 84.3                      \\ \hline
CosFace                   & BN-Inception$^{512}$                                                                                          & \multicolumn{1}{c|}{337}  & 345    & -8                             & 83.0                      \\ \hline
ArcFace                   & BN-Inception$^{512}$                                                                                       & \multicolumn{1}{c|}{325}  & 334    & -9                             & 82.4                      \\ \hline
NormSoftmax               & Resnet50$^{2048}$                                                                                        & \multicolumn{1}{c|}{1216} & 1293   & -77                            & 85.6                      \\ \hline
Sph-ViT                   & ViT-S16$^{2048}$                                                                                    & \multicolumn{1}{c|}{238}  & 246    & -8                             & 76.8                      \\ \hline
\end{tabular}
\caption{The effective rank for each seen/unseen class in Cars196. We included ResNet50 and sph-ViT to explore the general properties of the pairwise methodology or backbone and found similar results to our other observations. The subscript above the model indicates the model's output dimension. Softmax in the first line is the classification method for comparison.}
\label{table:effectivedim}
\end{table}

\begin{algorithm}
    \caption{Algorithm \ref{algo:rank} : Rank of sub-eigenspace.}
    \label{algo:rank}
    \textbf{Input 1: } Class index set $\mathcal{C}$ \\ 
    \textbf{Input 2: } Seen data feature set $F$
    \begin{algorithmic}
\State $\_, \Sigma, \_$= SVD($F$)
\State $\sigma = $diag($\Sigma$)
\State $N = |F|$
\State ${\vert\vert \sigma \vert\vert}_{1} = \sum_{j}^{N}{|\sigma_j|}$
\State let \space $p_j = \frac{\sigma_j}{{\vert\vert \sigma \vert\vert}_{1}}$, \space then
\State $\mathrm{erank}(F) = \exp({-\sum_{j}^{N}{p_j\log{p_j}}})$ 
\\
\Return  $\mathrm{erank}(F$)
    \end{algorithmic}
\end{algorithm}

\section{Inspect of the subeigenspace of seen features}
\label{sec:unc2}
According to our theory, a trained neural network maps new data into feature space that are primarily used to separate the seen classes. Thus, we further assert that unseen features can also be explained by the span of only a few seen class-specific eigenvectors. In other words, projecting unseen features onto the sub-eigenspace of the seen features largely preserves the performance of metric-learning models, with only a minor degradation.
We observe that projecting unseen features onto the sub-eigenspace spanned by the leading eigenvectors of the seen classes preserves most of the information and maintains recall performance in metric space.
From this section, All the model we investigate has a backbone with BN-InceptionV2 with 512 embedding dimensions. We use the CARS196 dataset.
We gathered empirical evidence that the neural network performs most clustering in low dimensions.
Specifically, we take up to \textit{n}-th eigenvectors from each class of seen images and project unseen features to that spanspace of eigenvector. Detail is in Algorithm \ref{algo:info}. 

\begin{figure}[t]
 \centering
  \includegraphics[width=0.98 \textwidth , trim=0 6 0 35, clip]{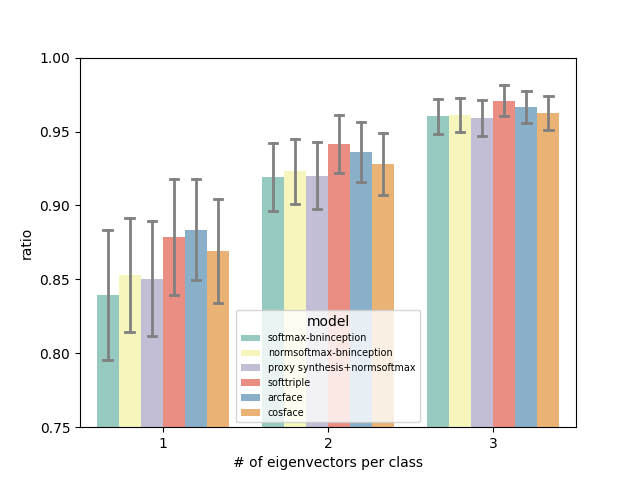}
\caption{Information preservation rate of unseen features projected on the subeigenspace of up to the n-th seen classes' eigenvector}
\label{fig:info_preserve}
\end{figure}

Figure \ref{fig:info_preserve} compared the ratio between the norm of the projected vectors $F_{Proj}$ on the subeigenspace and the original ones $F_{unseen}$, $\frac{\lVert F_{Proj}\rVert}{\lVert F_{unseen}\rVert}$ in $1 \leq n \leq 3$ \textit{measure of information preserving}. The result closer to $1.0$ indicates that unseen embeddings are in the span of seen features.
Overall, all models preserve more than 80\% of the information of the original ones when projected 1st subeigenspaces. If we use only the first eigenvector, we observe that the regular softmax classifier has low information preservation. This relates to the high effective dimensions of Softmax compared to other models with the same embedding dimensions in Table~\ref{table:effectivedim} since using redundant dimensions can lead to a less transferable. 
Table~\ref{tab:recall} measures the Recall@1 of the projected features. All models show performance drops less than 5\% with the subeigenspace generated with the first eigenvectors of each seen class ($n = 1$).
To summarize, the neural network representation performs clustering in the low dimensions where seen exists, and the other dimensions are redundant. We can also see that metric learning losses cause unseen features to concentrate information in the 1st subeigenspace of the seen.

\begin{table}[t]
    \centering
    \begin{tabular}{|c||c|ccc|}
    \hline
    \cellcolor[HTML]{B0B3B2} Model                       & \cellcolor[HTML]{B0B3B2} orig. & \cellcolor[HTML]{B0B3B2} 1, 2, 3 & \cellcolor[HTML]{B0B3B2} 1, 2 & \cellcolor[HTML]{B0B3B2} 1 \\ \hline
    Softmax     & 80.8&     80.2  &79.8&  78.1   \\ \hline
    Normsoft     & 83.0&    82.3  &81.5& 79.7    \\ \hline
    PS+Normsoft & 83.9&     83.2  &82.7&  80.2    \\ \hline
    Softtriple  & 84.3&     83.9   &83.4& 81.5   \\ \hline
    ArcFace     & 82.4&     81.7   &80.8&  78.8  \\ \hline
    CosFace     & 83.0&     81.8  &80.9&   78.7  \\ \hline
\end{tabular}
\caption{Recall@1 of unseen features projected on the subeigenspace of up to the n-th seen classes' eigenvector, PS is short for proxy synthesis }
\label{tab:recall}
\end{table}

\begin{algorithm}
\caption{Projection in Seen Eigenspaces}
\label{algo:info}
\begin{algorithmic}
\Require $F_{i}$ \Comment{\small{seen feature for label $i \in \mathcal{C}$}}
\Require $F_{unseen}$ \Comment{\small{all unseen feature}}
\Require $\mathcal{C}$ \Comment{\small{class index set}}
\Require $n$ \Comment{\small{\# of eigenvector for each class}}
\State $\Lambda= []$

\For{$i \in \mathcal{C}$}
\State $U, \Sigma, V^t$= SVD($F_{i}$)
\State $V_{sub} = V[:n]$
\State $\Lambda \leftarrow \Lambda \cup V_{sub}$
\EndFor
\State $Proj_\Lambda$ = $\Lambda(\Lambda^T\Lambda)^{-1}\Lambda^T$
\State $F_{Proj} = Proj_\Lambda F_{unseen}$
\\
\Return $F_{Proj}$ %
\end{algorithmic}
\end{algorithm}

\section{Inspect 2D embedding space with MNIST dataset}
\begin{sidewaysfigure}[ht]
     \centering
     \includegraphics[width=\textwidth]{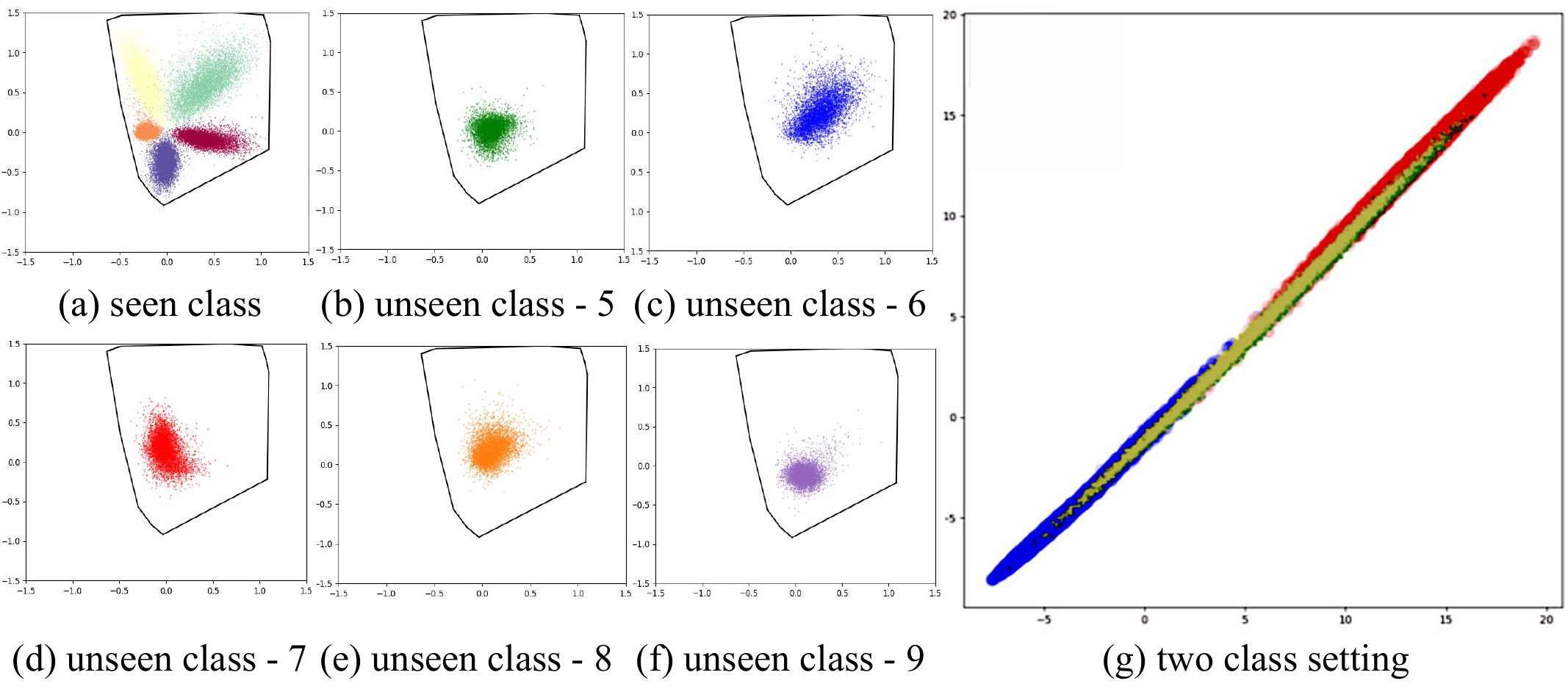}
    \caption{\textbf{Left}: (a) - 2D embedding space trained with NormSoft using class $0,1,2,3,4$. as training(seen) data. The black border is the convex hull of the seen class embedding. (b, c, d, e, f) - After drawing the convex hull, the unseen data was embedded. \textbf{Right}: (g) - When training a neural network using only two classes $0$ and $1$, red and blue are the seen classes, and olive and green are the unseen classes $4$ and $5$.
    We can observe the neural collapse in both experiments.
    }
    \label{fig:twodimembed}
\end{sidewaysfigure}

We also performed experiments on MNIST in 2D feature space to gain intuition about the embedding space.
To separate seen and unseen classes, we used $0,1,2,3,4$ for training and $5,6,7,8,9$ for inspection of embedding as unseen.
We constructed a CNN network for MNIST classification and specified the embedding space as 2-dimensional. The training was performed using NormSoftmax loss.
After training converged, we identified the seen and unseen features as shown in Fig.~\ref{fig:twodimembed} At this time, we calculated the convex hull~\cite{boyd2004convex} for the seen feature and expressed the boundary in the figure. In this experiment, we confirmed the neural collapse of the seen feature.

We also experimented with training using classes $0$ and $1$ and then embedding classes $4$ and $5$. In this case, the optimal decision boundary for the neural network to perfectly separate the two seen data in two dimensions can be obtained by placing weights in opposite directions. We can see that the neural network trained in this setting does not embed the features of the unseen data outside the region occupied by the seen data, as shown in Fig.~\ref{fig:twodimembed}. This can be interpreted as supporting evidence for our theory.

\section{Towards Large Vision-Language and Multimodal Models}

To further validate the theoretical findings presented in this thesis, we conduct a structural analysis of Vision-Language Models and multimodal neural networks. For the VLM experiments, we employ Qwen2.5-VL-3B \cite{qwen2025qwen25technicalreport}, while CLIP-ViT-B/32 \cite{radford2021learningtransferablevisualmodels} is adopted as a representative multimodal model.

For Qwen2.5-VL-3B, two types of feature representations are investigated in order to separately examine visual and vision-language characteristics. The first utilizes features extracted solely from the vision encoder, whereas the second employs token features from the final hidden states generated in response to the prompt ``Describe the image.''

The dimensionalities of the extracted feature representations are as follows. CLIP produces features in $\mathbb{R}^{512}$, the Qwen2.5-VL-3B vision encoder outputs features in $\mathbb{R}^{1280}$, and the Qwen2.5-VL-3B vision-language representations reside in $\mathbb{R}^{2048}$. Prior to analysis, all feature representations are centered and normalized. Specifically, the mean feature vector is removed from each representation, and the resulting features are normalized to have unit norm.

Experiments are conducted on both fine-grained and general-purpose image classification benchmarks. The fine-grained datasets include CARS, CUB, SOP, and ISC, while the general-purpose datasets consist of CIFAR-10, CIFAR-100, Tiny ImageNet \cite{le2015tiny}, and STL-10 \cite{pmlr-v15-coates11a}.

\subsection{Verification of Low-Dimensional Structure}

To investigate whether the low-dimensional structure of neural representations persists in large-scale multimodal models, we conduct an empirical analysis of the feature representations produced by each model. Specifically, features are extracted from every model-dataset pair, and their effective ranks are computed.

The experimental results show that the effective ranks are substantially smaller than the corresponding feature dimensions across all settings. This observation suggests that the learned representations occupy only a limited subspace of the ambient feature space, despite their high-dimensional embeddings. Consequently, the results provide empirical evidence supporting our theoretical claim that neural networks tend to generate intrinsically low-dimensional feature representations.

The detailed results for CLIP, the Qwen vision encoder, and the Qwen vision-language encoder are reported in \Cref{tab:eff:clip}, \Cref{tab:eff:qwenvis}, and \Cref{tab:eff:qwenvl}, respectively.

\begin{table}[]
\centering
\begin{tabular}{lc}
\toprule
Dataset       & Effective Rank   \\ 
\midrule
CAR           & 71.55            \\
CUB           & 76.04            \\
SOP           & 65.93            \\
ISC           & 79.14            \\
CIFAR10       & 88.55            \\
CIFAR100      & 125.79           \\
Tiny-ImageNet & 153.56           \\
STL10         & 92.19            \\
\bottomrule
\end{tabular}
\caption{Effective Rank of CLIP Feature Space}
\label{tab:eff:clip}
\end{table}

\begin{table}[]
\centering
\begin{tabular}{lc}
\toprule
Dataset       & Effective Rank   \\ 
\midrule
CAR           & 76.04            \\
CUB           & 95.56            \\
SOP           & 109.83           \\
ISC           & 87.67            \\
CIFAR10       & 33.88            \\
CIFAR100      & 39.53            \\
Tiny-ImageNet & 61.63            \\
STL10         & 144.99           \\
\bottomrule
\end{tabular}
\caption{Effective Rank of Qwen-Vis Feature Space}
\label{tab:eff:qwenvis}
\end{table}

\begin{table}[]
\centering
\begin{tabular}{lc}
\toprule
Dataset       & Effective Rank   \\ 
\midrule
CAR           & 52.11            \\
CUB           & 25.78            \\
SOP           & 31.15            \\
ISC           & 43.34            \\
CIFAR10       & 31.78            \\
CIFAR100      & 36.75            \\
Tiny-ImageNet & 39.19            \\
STL10         & 32.05            \\
\bottomrule
\end{tabular}
\caption{Effective Rank of Qwen-VL Feature Space}
\label{tab:eff:qwenvl}
\end{table}

\subsection{Verification of Intra-Class and Inter-Class Collapse}
We further investigate whether the Intra-Class Collapse and Inter-Class Collapse phenomena observed in \cref{chp:ncinit} also emerge in large-scale multimodal models.

To examine Intra-Class Collapse, we compute pairwise cosine similarities among up to 10,000 feature representations for each model-dataset pair after sorting samples according to their class labels. The resulting similarity matrices exhibit clear class-wise block structures, indicating that features belonging to the same class are highly aligned as \cref{fig:main_intercollapse}. This observation provides empirical evidence that feature representations collapse toward a common direction within each class. For completeness, the results on the remaining datasets are presented in the appendix (\cref{fig:intercollapse_CAR,fig:intercollapse_CIFAR10,fig:intercollapse_CIFAR100,fig:intercollapse_CUB,fig:intercollapse_ISC,fig:intercollapse_SOP,fig:intercollapse_STL10,fig:intercollapse_TinyImageNet}).

\begin{figure}[]
\centering
\includegraphics[width=\linewidth]{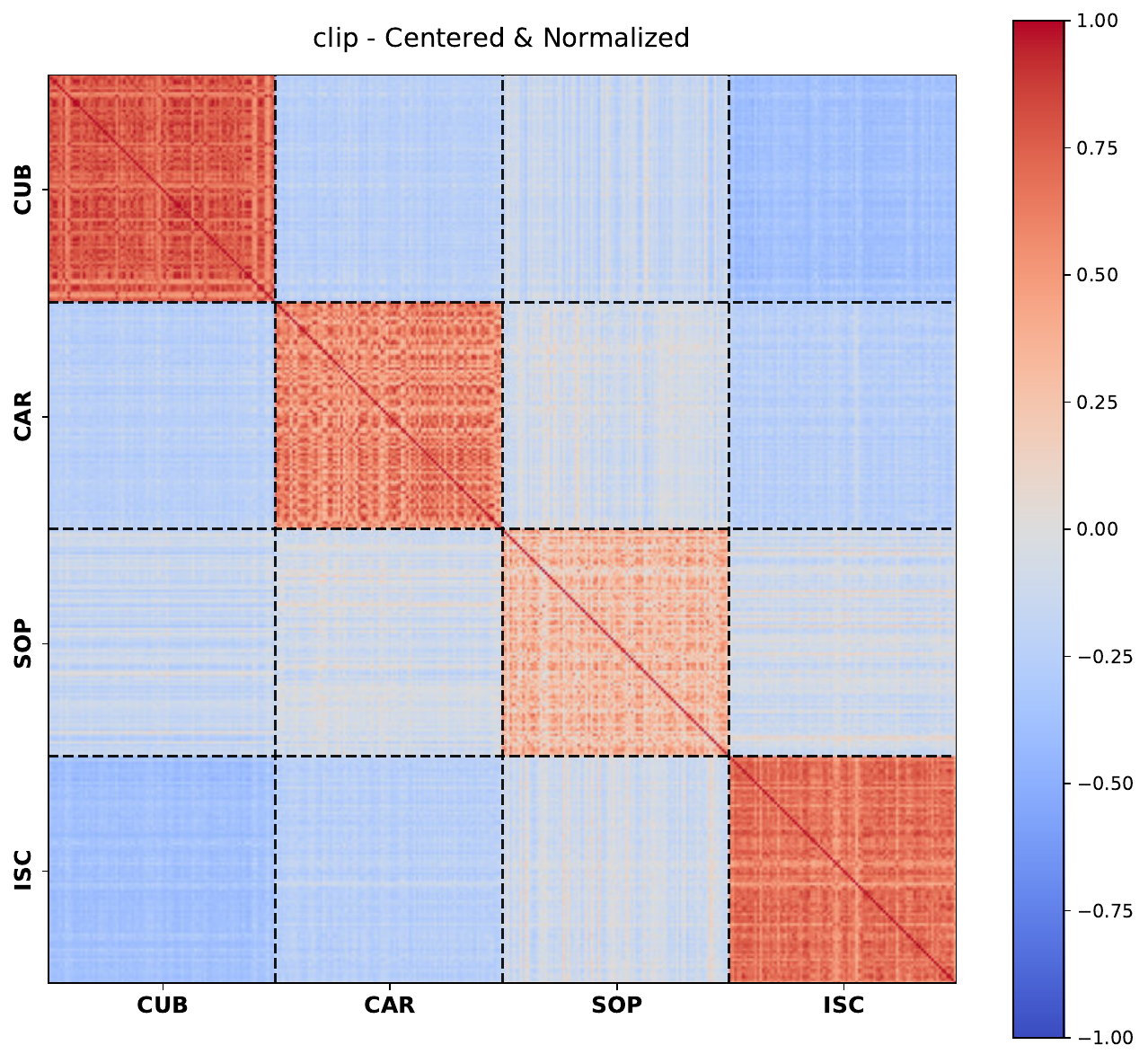}
\caption{Intra-Class Collapse analysis of CLIP feature representations.}
\label{fig:intra_collapse_clip}
\end{figure}

\begin{figure}[]
\centering
\includegraphics[width=\linewidth]{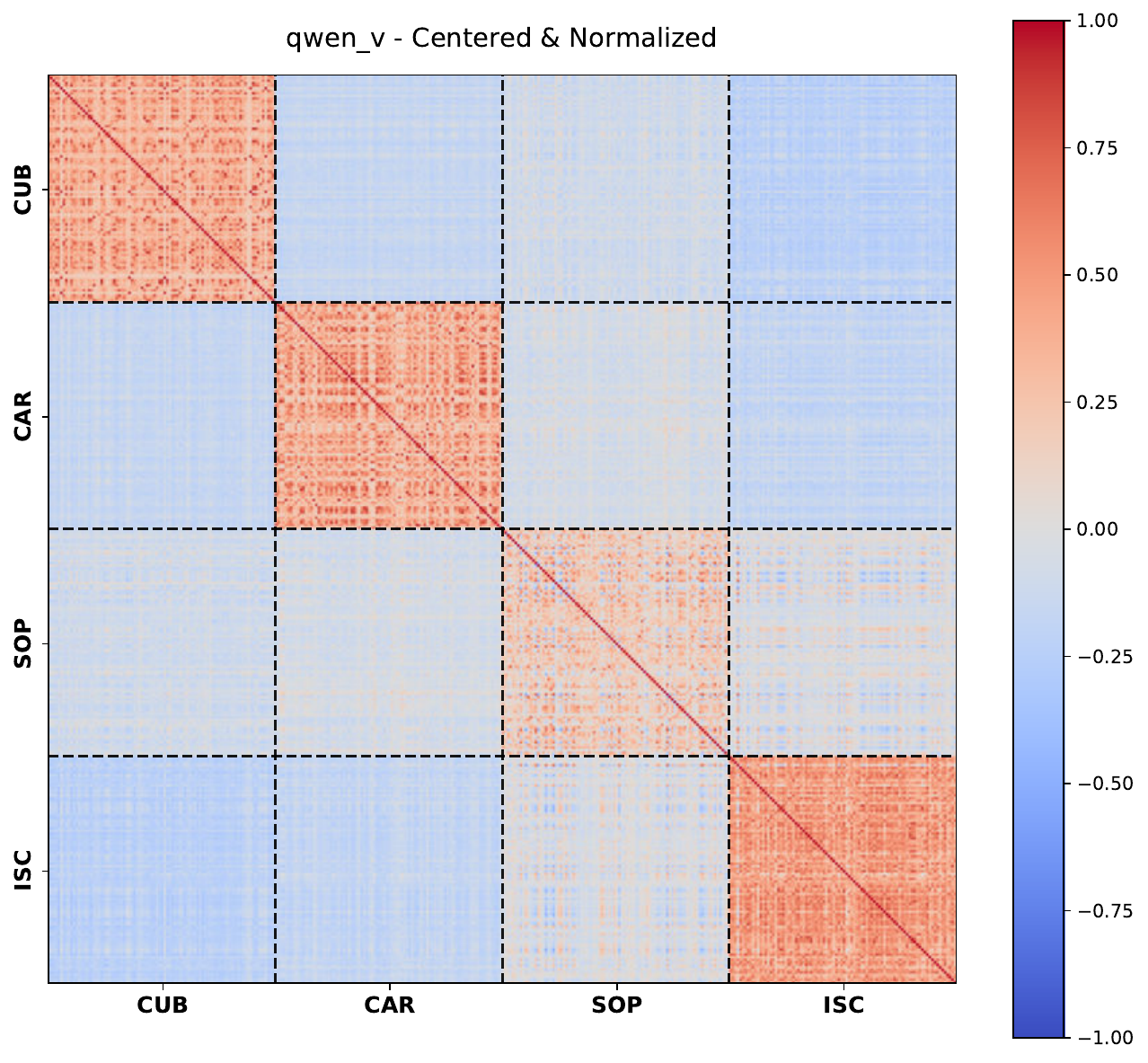}
\caption{Intra-Class Collapse analysis of Qwen-Vis feature representations.}
\label{fig:intra_collapse_qwenvis}
\end{figure}

\begin{figure}[]
\centering
\includegraphics[width=\linewidth]{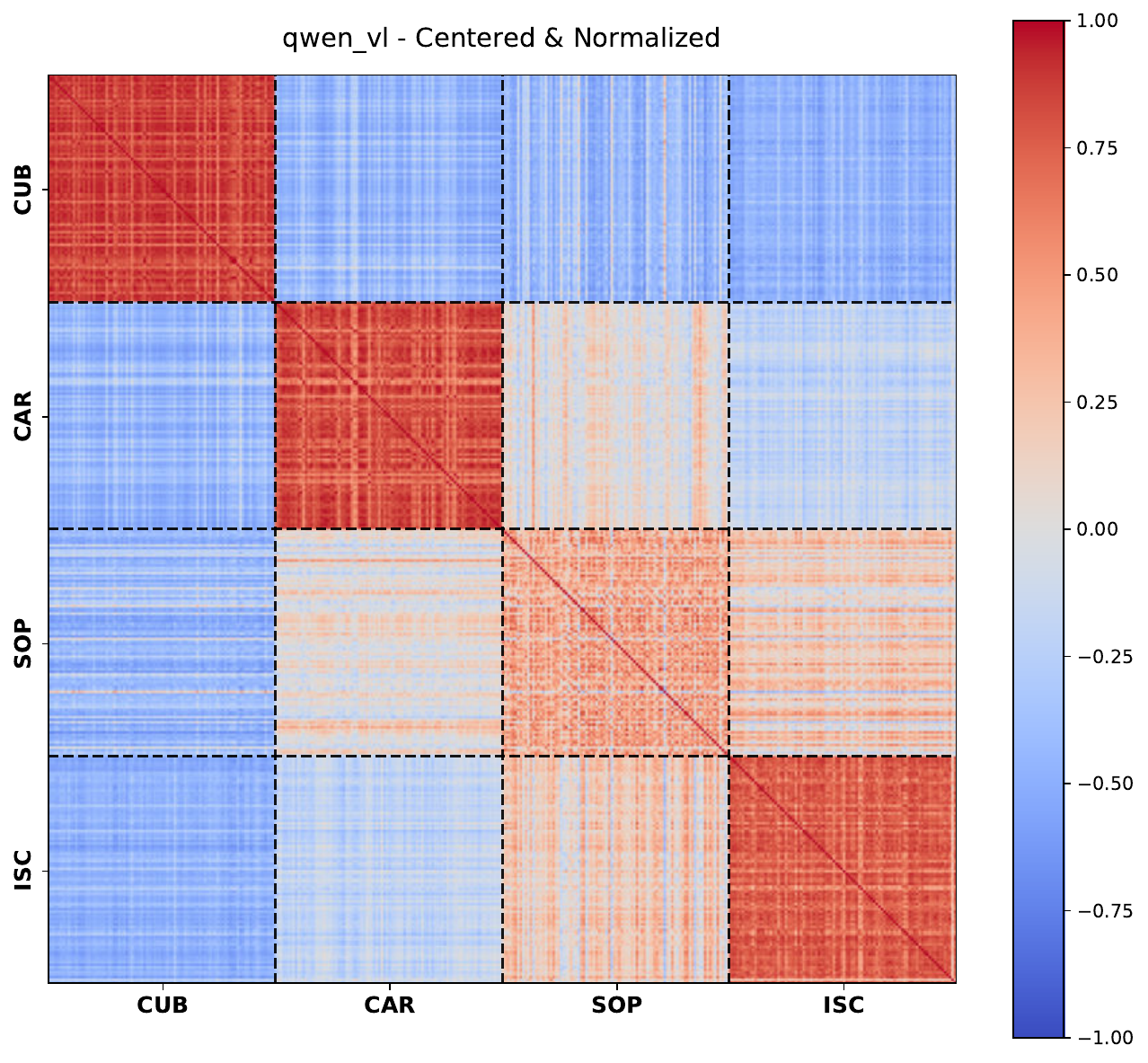}
\caption{Intra-Class Collapse analysis of Qwen-VL feature representations.}
\label{fig:intra_collapse_qwenvl}
\end{figure}

\begin{sidewaysfigure}[ht]
    \centering
    \includegraphics[width=1\linewidth]{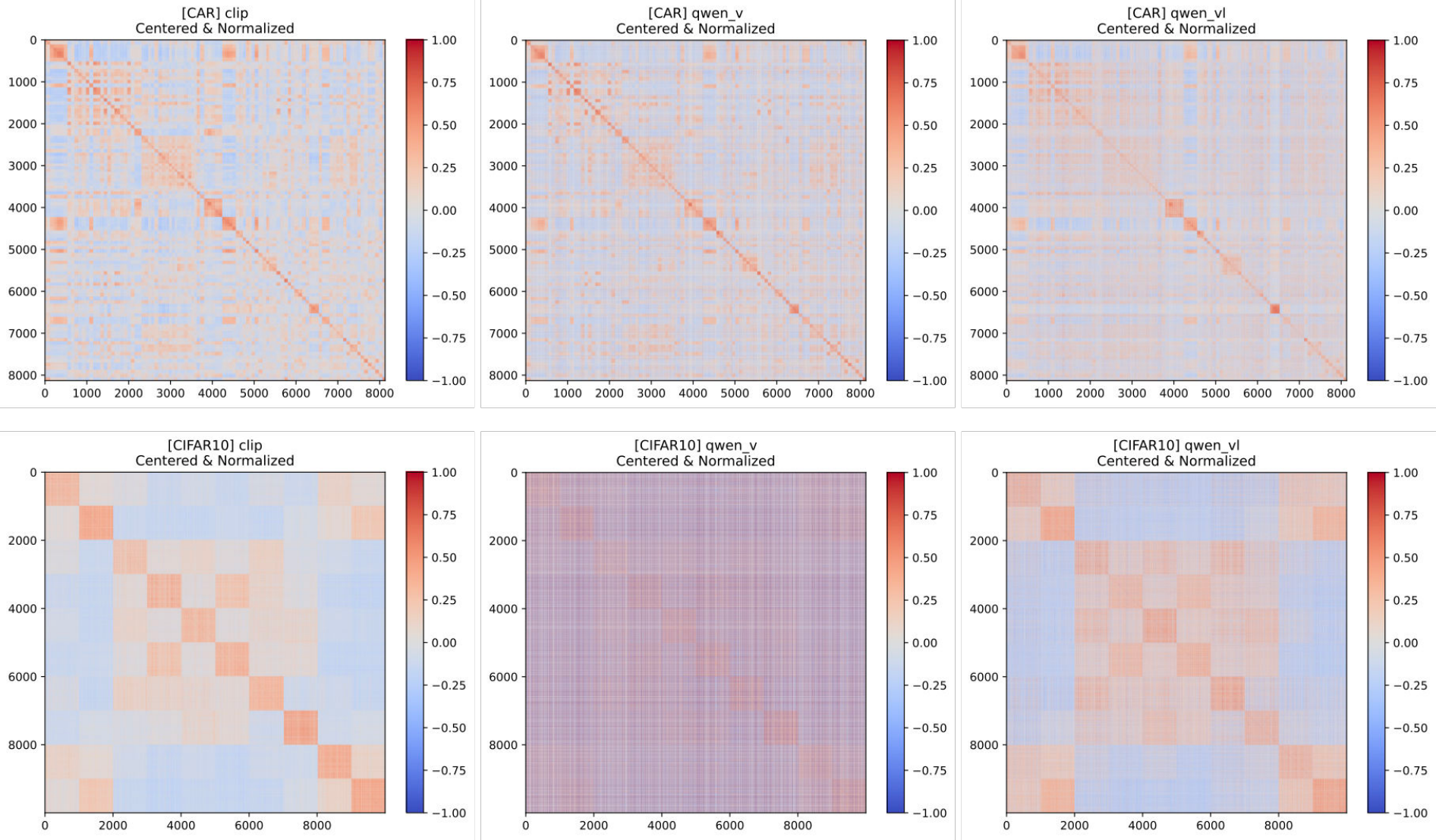}
    \caption{Inter-Class Collapse Analysis on the CARS and CIFAR-10 Datasets.}
    \label{fig:main_intercollapse}
\end{sidewaysfigure}

To investigate Inter-Class Collapse, we focus on the fine-grained datasets (CAR, CUB, SOP, and ISC) and compute cosine similarities between class mean representations. The results for CLIP, Qwen-Vis, and Qwen-VL are shown in
\Cref{fig:intra_collapse_clip,fig:intra_collapse_qwenvis,fig:intra_collapse_qwenvl}, respectively. The resulting similarity matrices reveal dataset-level block structures, suggesting that class means are also aligned in a shared direction within each fine-grained dataset. This observation supports the existence of Inter-Class Collapse at the dataset level.

Overall, the experimental results indicate that both Intra-Class Collapse and Inter-Class Collapse persist in large-scale multimodal models, providing further empirical support for our theoretical claims.

\subsection{Validation of Local Elasticity}

We investigate whether the phenomenon observed in \cref{chp:le} is a general property that also emerges in large multimodal neural networks. To this end, for each model and dataset, we selected the first sample and performed a single gradient descent update using the MSE loss with a target value of $y=1$ and a learning rate of $10^{-4}$. This yielded a pair of models: the original model and the model after one optimization step.

Using the original model, we first measured the cosine similarity between the feature of the selected sample and the features of all remaining samples. We then measured the $L_2$ displacement of each feature before and after the optimization step.

\begin{figure}
    \centering
    \includegraphics[width=1\linewidth]{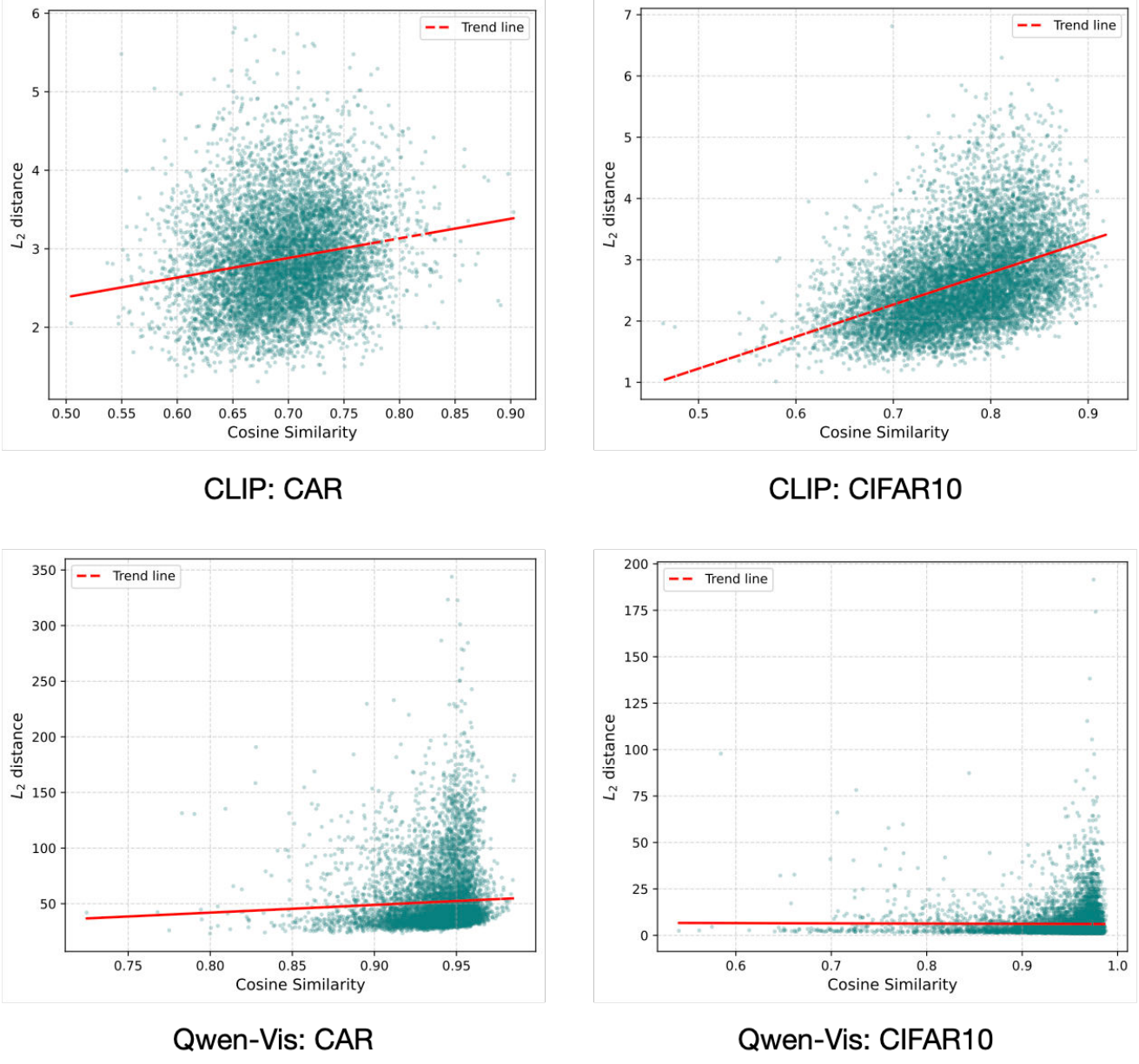}
    \caption{Validation of Local Elasticity on the CAR and CIFAR10 datasets using CLIP and Qwen-Vis models. CLIP exhibits an approximately linear Local Elasticity relationship, whereas Qwen-Vis demonstrates a distinctly nonlinear Local Elasticity behavior. Despite the difference in functional form, both models show that samples with higher feature similarity to the updated sample undergo larger feature displacements after training, consistent with the Local Elasticity hypothesis.}
    \label{fig:main_le_vlm}
\end{figure}

According to our Local Elasticity (LE) analysis, samples whose features exhibit higher similarity to the updated sample should experience larger feature displacements after training.
As shown in \cref{fig:main_le_vlm}, a similar trend can be observed in large multimodal models, where samples with higher pre-training feature similarity tend to exhibit larger feature displacements after training. For completeness, additional results are presented in \cref{fig:le_clip,fig:le_qwen}.

\section{Conclusion}
Through the results in this chapter, we experimentally validate two key theoretical insights.

First, beyond validation on synthetic datasets in \cref{chp:clustertheory}, we confirm that our theoretical insights also hold for real-world datasets, where clustering performance improves when the training classes are semantically aligned with the target domain.

Second, we show that when a neural network trained on a classification task receives new inputs, it generates features by interpolating between existing classes in a relatively low-dimensional space.
We argue that this property is a key factor enabling transferability across different classes within the same domain.

These findings provide new insights demonstrating that features can be learned in a data-efficient manner without relying on large-scale datasets. In contrast to prior work that emphasizes large-scale datasets across broad domains \citep{brown2020languagemodelsfewshotlearners, an2023unicomuniversalcompactrepresentation}, this chapter highlights the importance of domain-relevant datasets for effective feature transfer.

This perspective aligns with recent research on efficient training coresets~\citep{mirzasoleiman2020coresetsdataefficienttrainingmachine, paul2023deeplearningdatadiet, xia2023moderate, zhang2023selectivitydrivesproductivityefficient, jain2022databasedperspectivetransferlearning}, and suggests a new direction of representation-aware coreset selection. For example, reducing the number of training classes or excluding data that do not contribute to relevant directions can lower computational complexity while still enabling successful clustering and feature transfer.

\chapter{Neural Collapse-Informed Initialization with Perturbation Injection in Classification-based Metric Learning}
\label{chp:ncinit}

\begin{figure}[t]
  \centering
  \begin{subfigure}[t]{0.49\linewidth}
    \centering
    \includegraphics[width=\linewidth, trim=0 0 23.5 0, clip]{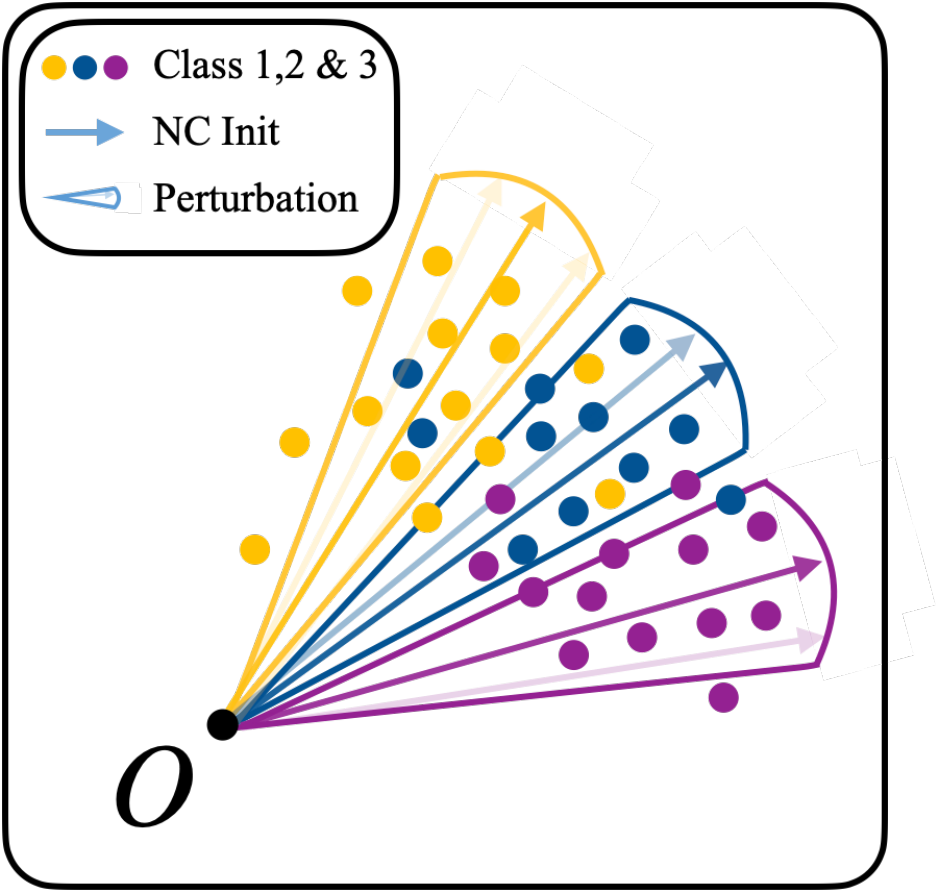}
    \caption{NC-Init with PI}
    \label{fig:sim_matrix}
  \end{subfigure}
\hfill
    \begin{subfigure}[t]{0.49\linewidth}
    \centering
    \includegraphics[width=\linewidth]{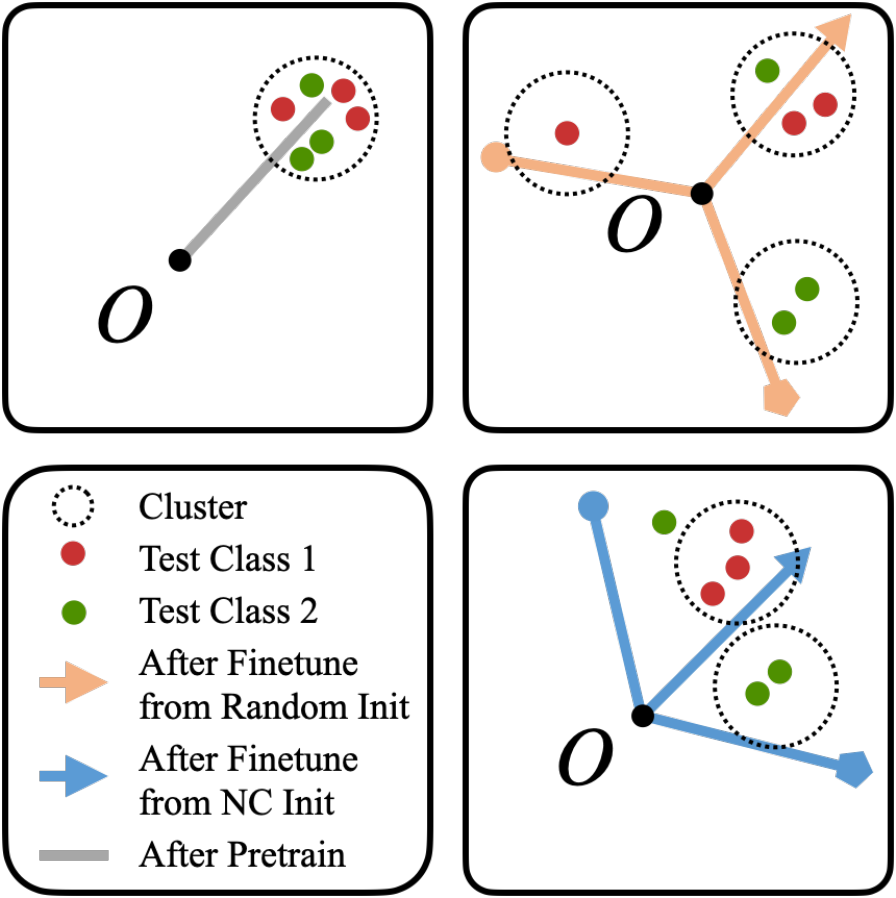}
    \caption{Motivational Illustration}
    \label{fig:motivation}
  \end{subfigure}
\caption{
  (a) \textit{Our Method}: Initializing with collapsed directions leverages transferable structure, while perturbations promote broader utilization of the feature space.
  (b) \textit{Motivation}: 
(Top left) Neural collapse leads pretrained features to converge along class-specific directions, resulting in feature collapse on fine-grained data.
(Top right) Random initialization misaligns feature representations, thereby underutilizing the transferable structure learned during pretraining.
(Bottom right) Our method preserves the transferable structure for coherent downstream
clustering.
}
  \label{fig:illustration}
\end{figure}

\section{Introduction}
\label{sec:intro}
Deep neural classifiers using softmax and cross-entropy loss exhibit a phenomenon called Neural Collapse (NC)~\cite{papyan2020prevalence}.
Class features converge to their means, forming a simple geometric structure known as an equiangular tight frame (ETF)~\cite{zhu2021geometricanalysisneuralcollapse}. Moreover,
pretrained classifiers exhibit NC, which has been exploited in transfer learning for generalization bounds and transferability~\cite{galanti2022improved, li2022understanding, wang2023far}. However, despite these promising developments, this emergent geometry remains largely underutilized in downstream tasks such as deep metric learning.

Metric learning has shown effectiveness on fine-grained domain-specific datasets such as CUB~(\cite{wah2011caltech}) and CAR~(\cite{krause20133d}), which are considered subsets of broader datasets like ImageNet~(\cite{deng2009imagenet}).
Notably, metric learning typically builds on pretrained models trained on large‐scale broader datasets, whose final layers exhibit NC, yielding highly transferable representations.
However, this emergent geometry is rarely leveraged in metric learning, which still commonly rely on randomly initialized heads, while prior works have incorporated NC as an inductive bias during training~\cite{zhu2021geometricanalysisneuralcollapse, yang2022inducing, kasarla2022maximum}.

To address this oversight, we analyze features extracted from fine‐grained datasets using a model pretrained on ImageNet, and report two key observations on how the collapsed features of the pretrained model are inherited as theoretically predicted in \cref{chp:clustertheory} and empirically validated in \cref{chp:clusteremp}, where we showed that unseen data are embedded via inner products with the statistics of seen data:
\begin{itemize}
\item\textbf{Observation 1.} Intra-class Collapse: The embedded features from one class of the fine-grained dataset are already tightly concentrated into its class mean—a direct consequence of NC—even before additional finetuning.

\item\textbf{Observation 2.} Inter-class Collapse: Due to the nature of domain similarity of fine-grained dataset, the principal component of embeddings of different classes tend to exhibit high angular similarity.
\end{itemize}

These two observations motivate two key design principles in Fig.\ref{fig:illustration}(a).
\textit{First,} by initializing the downstream classifier head along the collapsed directions extracted from a pretrained backbone as Observation 1, we fully leverage the rich, transferable structure learned on large‐scale data. 
However, \textbf{NC-informed initialization} (NC‐Init) alone can leave embeddings confined to a narrow concentrated region, due to Observation 2.
\textit{Second,} to address this, we introduce small \textbf{Perturbation Injection} (PI) at each update.
This perturbation encourages exploration beyond the concentrated regions of the feature space, leading to more generalizable representations~\cite{he2019parametric, lim2021noisyfeaturemixup}.

We claim that our proposed method preserves transferable structure and induce coherent downstream clustering, as depicted in Fig.\ref{fig:illustration}(b). 
To support this, we empirically confirm that both the drift between initial and final weights (Table~\ref{table:eta_sigma}), indicating preservation of transferable structure, and the NC1 measure (Fig.~\ref{fig:nc1}), indicating coherent downstream clustering, are consistently reduced. Moreover, these reductions jointly correlate with improved Recall@k.

Moreover, we theoretically show in Theorem~\ref{main_thm} that the hyperparameter of our method  offer precise control over cumulative drift during finetuning. Specifically, small perturbations anchor the weights to the NC‐initialization, maximizing utilization of the pretrained information, whereas large perturbations allow for broader exploration of the feature space. 
This interpretable mechanism enables a controllable trade-off between preserving pretrained information and encouraging feature space exploration.

\noindent \textbf{Contributions and Novelty of Our Method} 
\begin{itemize}
  \item We propose a novel metric learning method that, for the first time, leverages and preserves the pretrained feature structure by initializing classifier weights along NC directions and introducing controlled perturbations.
  \item We derive a novel \emph{drift bound}, providing the first theoretical characterization of weight drift in metric learning. Our analysis shows that the proposed perturbation maintains strictly smaller deviation from pretrained weights compared to standard finetuning. 
  \item We empirically show that constrained drift promotes stronger intra-class cohesion, preserving pretrained feature geometry and boosting performance, confirming that maintaining pretrained geometry yields practical improvements in metric learning.
\end{itemize}

In contrast, our method in \cref{chp:ncinit} employs perturbation injection to smooth the embedding space, under the guiding principle of preserving as much of the pretrained model’s information as possible. Inspired by noise injection~\cite{he2019parametric, lim2021noisyfeaturemixup}, which injects noise into network training, we apply small isotropic Gaussian perturbations. This NC-Init+Perturbation strategy faithfully preserves the pretrained model’s structural priors to smooth decision boundaries and boost metric learning performance.

\begin{figure*}[p]
        \begin{minipage}[t]{0.45\linewidth}
		\centering
		\includegraphics[width=\linewidth]{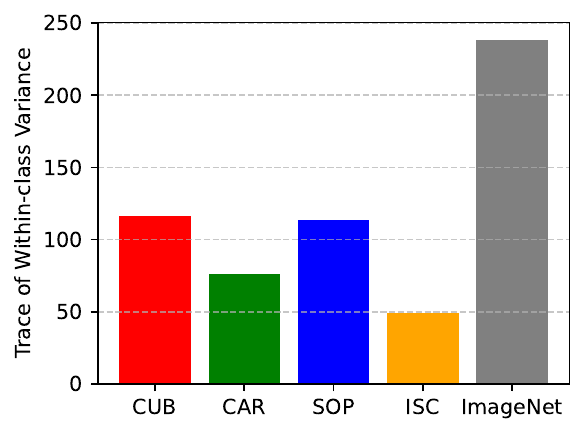}
		\subcaption{Intra-class variance}
        \end{minipage}
        \begin{minipage}[t]{0.45\linewidth}
		\centering
		\includegraphics[width=\linewidth]{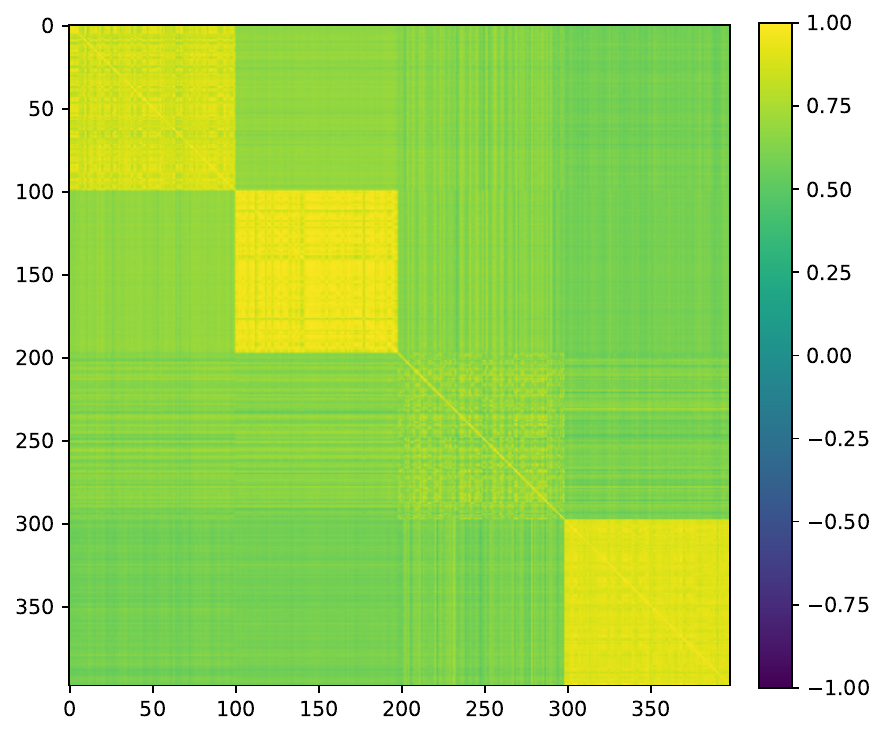}
		\subcaption{Class-mean cosine similarity}
	\end{minipage}
	\begin{minipage}[t]{0.45\linewidth}
		\centering
		\includegraphics[width=\linewidth]{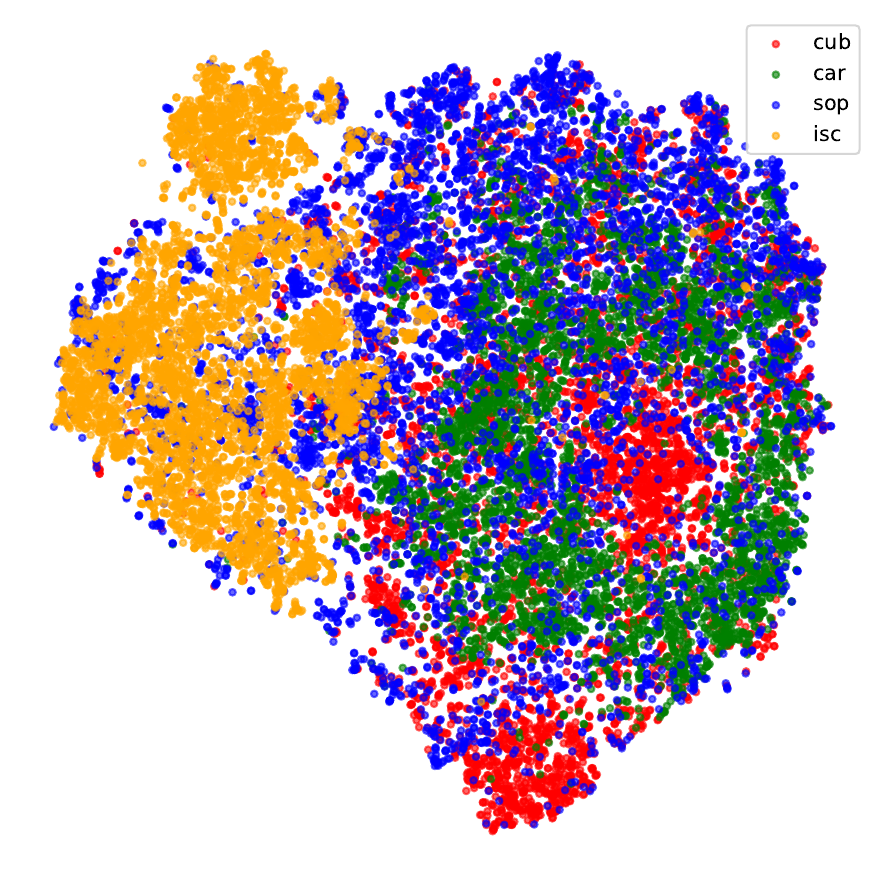}
		\subcaption{Random-init embeddings}
	\end{minipage} 
	\begin{minipage}[t]{0.45\linewidth}
		\centering
		\includegraphics[width=\linewidth]{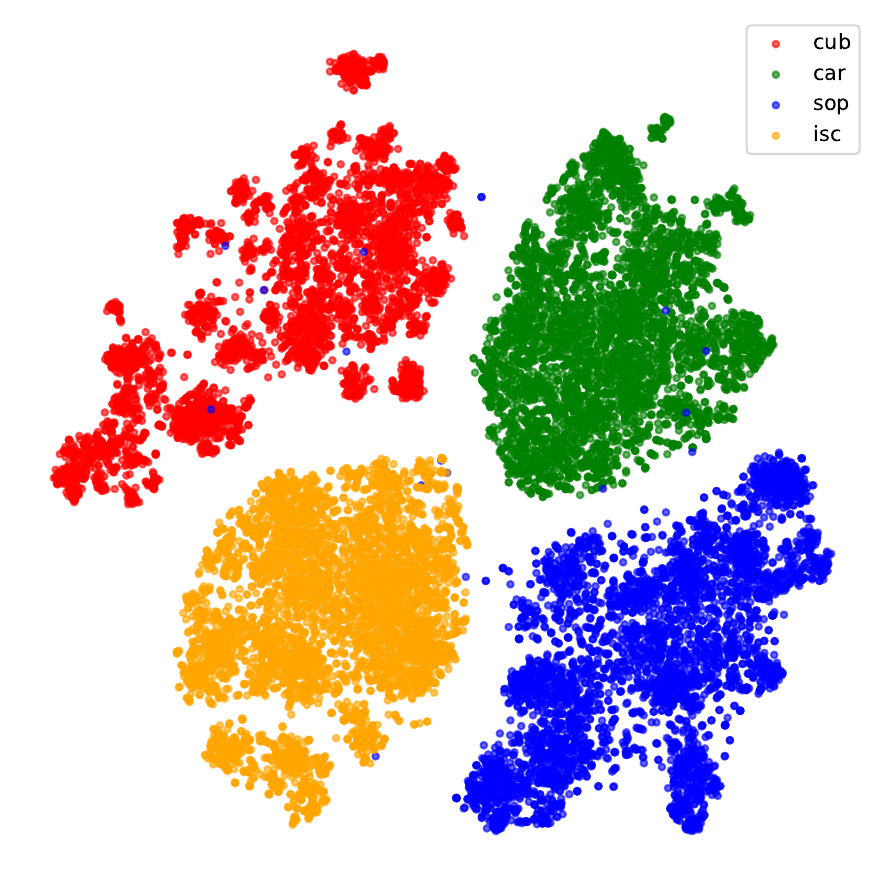}
		\subcaption{Pretrained embeddings}
	\end{minipage} 
\caption{\textbf{Characterization of metric-learning benchmark embeddings.} (a) Observation 1: Intra-class variance measured for each dataset and compared against that of ImageNet; (b) Observation 2: Cosine similarity heatmap of the first principal component from the pretrained model (indices 0–98: CAR, 99–198: CUB, 199–298: SOP, 299–398: ISC), showing strong intra-dataset coherence. (c-d) t-SNE produced by a randomly initialized and ImageNet-1K pretrained networks, respectively. } %
	\label{fig:embedding}
\end{figure*}

\section{Neural Collapse-Informed Initialization  with Perturbation Injection}\label{sec:methodology}

We introduce Neural Collapse-Informed Initialization (NC-Init) with Perturbation Injection (PI), a novel method that leverages the structure induced by the NC phenomenon to enhance class representation discriminability and improve the generalization performance of Deep Metric Learning (DML) models.
We first analyze NC in the features of fine‑grained datasets produced by a backbone pre‑trained on a large‑scale, general dataset. We then present our approach in detail and theoretically demonstrate that it better preserves the geometry of the pre-trained embedding.

\subsection{Analysis of the NC Phenomenon}\label{sec:embedding}
\begin{figure}[t]
  \centering
  \begin{subfigure}[t]{0.48\linewidth}
    \centering
    \includegraphics[width=\linewidth]{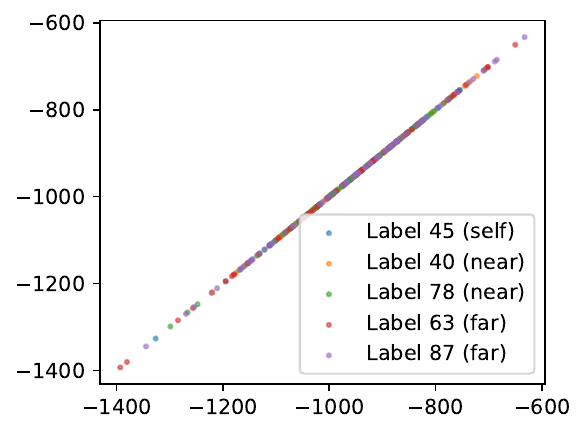}
    \caption{$f_0$}
    \label{fig:f_0}
  \end{subfigure}
  \hfill
  \begin{subfigure}[t]{0.48\linewidth}
    \centering
    \includegraphics[width=\linewidth]{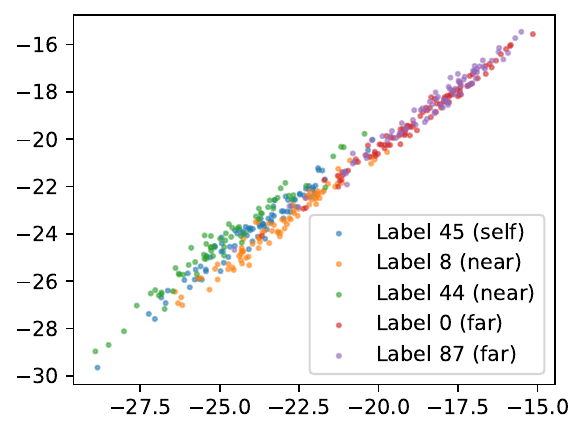}
    \caption{$f_1$}
    \label{fig:f_1}
  \end{subfigure}  
  \hfill
\caption{%
\textbf{Analysis on Principal Components Space.} We select a target class and extract features from it and the classes most similar and dissimilar to it. We then project features into the principal component space of the far classes for (a) the random network $f_0$ and (b) the pretrained network $f_1$, where $f_1$ exhibits both intra- and inter-class collapse.} %
  \label{fig:PC1}
\end{figure}

For our analysis in Figs.\ref{fig:embedding} and \ref{fig:PC1}, we used a ResNet-50 with random initialization and ImageNet 1K pretraining.
All experiments were executed on an NVIDIA RTX 3090, Intel Xeon 5218, and 128GB RAM with Ubuntu 18.04.

\paragraph{Observation 1: \textit{Intra-class collapse}}
Fig.\ref{fig:embedding}(a) shows the trace of average intra-class covariance measured for each dataset compared to ImageNet. Each dataset exhibits lower variance, indicating that the embedded class features in fine-grained datasets are already tightly concentrated around their class centroids before any additional finetuning.
\paragraph{Observation 2: \textit{Inter-class Collapse}}
Fig.\ref{fig:embedding}(b) presents a cosine similarity heatmap of the first principal component for each class feature. %
Fig.\ref{fig:embedding}(c)(d) visualizes t-SNE embeddings of a random initialized network and an ImageNet-pretrained network. The visualization confirms that the pretrained backbone already produces dataset-specific clusters before any finetuning, although the clusters are not yet separable at the class level.
These findings collectively indicate the presence of inter-class collapse.

This can be explained by the influence of the pretrained model: for example, if it includes a general class such as ``cat,'' and the fine-tuning dataset contains subclasses like ``Persian,'' ``Ragdoll,'' and ``Siamese,'' the resulting embeddings for these subclasses are likely to align along similar directions shaped by the original ``cat''. 
To further support this, we include prediction histogram by the ImageNet-pretrained model on the fine-grained datasets in Appendix. We observed that most samples are inferred to a few ImageNet classes that align with their domain.

\paragraph{Analysis on Principal Components Space}
We further investigate these phenomena on the principal components space from feature space of a randomly initialized model ($f_0$) and and an ImageNet‐pretrained model ($f_1$). 
We selected a target class (No. 45 in CAR) and defined near and far classes based on cosine similarity between their uncentered first principal components and that of the target class.
We construct a projection space using the first principal directions of far classes, expected to capture high between-class variance for analyzing class separability, motivated by Linear Discriminant Analysis.
Fig.\ref{fig:PC1} visualizes projections, mirroring the patterns observed in Fig.\ref{fig:embedding} (c)(d): the randomly initialized model ($f_0$) yields a scattered distribution, while The pretrained model ($f_1$) exhibits tight clustering with collapsed intra- and inter-class variance.
This PCA-based analysis further validates the NC-induced alignment and collapse in the embedding space.
Results on the remaining datasets, exhibiting similar trends are in the appendix.

\paragraph{Brief Discussion}
Through the preceding analyses, we confirmed that, given a domain-specific fine-grained dataset, the pretrained embeddings tend to align and collapse along specific directions.
Since these features inherently reflect the pretrained model's feature structure, we argue that randomly initializing a new classification head and fine-tuning distort the embedded features and degrade the underlying semantic information.
To preserve the NC-induced geometry, in the next section, we propose \textit{NC-Init with PI} for maintaining robust, smooth representations that generalize effectively.

\subsection{Proposed Method}\label{sec:NC init_perturbation}

We present our method, \textbf{NC‐Init+PI}, for metric learning, which explicitly leverages the pretrained neural collapse geometry.
\textbf{NC‐Init} initializes the classifier weights along equiangular tight‐frame directions derived from a pretrained model, effectively capturing the rich and transferable structure learned from large-scale data.
To prevent overfitting to the narrow region defined by NC-Init and to encourage broader feature exploration, \textbf{PI} injects small isotropic Gaussian noise at each update step.
We further derive a theoretical drift bound that guarantees limited cumulative weight drift from the NC-initialized parameters, indicating that our method preserves the pretrained structure while enabling robust and discriminative embedding learning.

\paragraph{Notations.}
We denote our features and labels of training set by \(\mathcal{D}=\{(\mathbf{x},y)\}\), where \(\mathbf{x}\in\mathbb{R}^d\) is the \(d\)-dimensional embedding, and \(y\in\{1,\dots,C\}\) is its class label. %
The final classification head consists of weights \(\{\mathbf{w}_1,\dots,\mathbf{w}_C\}\subset\mathbb{R}^d\), one for each class.%
We denote by \(w_c^T\) the weight after \(T\) noisy-gradient updates, and by \(w_c^*=\arg\min_w \mathcal{L}_{\rm NS}(w)\) the global optimum, where \(\mathcal{L}_{\rm NS}\) is the loss defined in Eq.\ref{eq:ns}.

\paragraph{NC-Init (Algorithm~\ref{alg:nc_init}).}  
We initialize classifier head \(w_c^0\) to the first principal component \(v_c\) of its pretrained embedding cluster. This NC‐informed initialization anchors the weights to meaningful directions, avoiding the abrupt and arbitrary shifts of features from random initialization, which can erode pretrained semantic information and cause feature degradation.

\paragraph{PI (Algorithm~\ref{alg:perturbation_injection}).}  
At each training step \(t\), we add isotropic Gaussian noise \(\varepsilon_t\) to the proxies before computing gradients:
\begin{equation}
\begin{split}
  &\widetilde w_c^t
  = w_c^t + \varepsilon_t,~~\varepsilon_t\sim\mathcal{N}(0,\sigma^2I),\\
  &w_c^{t+1}
  = w_c^t 
     - \eta\,\nabla \mathcal{L}_{\mathrm{NS}}\bigl(\widetilde w^t_c;\{x_i,y_i\}\bigr),
\end{split}
\end{equation}
where $\eta>0$ is the learning rate used in the gradient update.
Although the same \(\sigma\) is used across all classes, the NC-based initialization causes these small perturbations to have a larger relative effect on nearby classes than on distant ones. As a result, the proxies remain anchored to their pretrained directions while still adapting to task-specific adjustments, leading to better preservation of the pretrained structure and improved generalization.

\subsection{Theoretical Analysis}

NC‐Init mitigates the abrupt and semantically damaging shifts from random initialization, while PI promotes adaptation to downstream tasks. However, excessive noise in PI may cause weight drift similar to random finetuning, degrading embedding quality. 
We address this trade‐off by deriving a theoretical drift bound, showing that with properly chosen learning rate \(\eta\) and noise scale \(\sigma\), cumulative deviation from NC initialization is strictly lower than that from random initialization. This bound guarantees that our method preserves the pretrained model’s class‐specific geometry while permitting controlled feature refinement for downstream tasks.

\begin{definition}[Drift from Initialization]
To quantify the extent of drift from the initialized proxy $v_c$, we define the drift $D$ between the $v_c$ and a current weight $w_c$ as the squared $\ell_2$ distance $\|w_c - v_c\|^2$.  At initialization, $w_c^0 = v_c$, so
$D_{\rm init} = 0.$
Under our NC-Init+PI scheme, the drift after $T$ updates is
$D_{\rm PI}(T) $
which incorporates the expectation over the injected Gaussian noise $\varepsilon$.  Finally, we define
$D_{\rm grad} $
with $w_c^*$ is the global optimum obtained by standard fine-tuning. In summary, this can be compactly written as in
\begin{equation} \label{eq:dpi}
\begin{split}
  D_{\rm init} 
    &:= \|w^0_c - v_c\|^2 = 0,\\
  D_{\rm PI}(T) 
    &:= \mathbb{E}_\varepsilon\bigl[\|w^T_c - v_c\|^2\bigr], \,
  D_{\rm grad} 
    := \|w^*_c - v_c\|^2.
\end{split}
\end{equation}
\end{definition}

\begin{algorithm}[t]
  \caption{NC-Init}
  \label{alg:nc_init}
  \begin{algorithmic}[1]
    \Require Training set $\mathcal{D}$, classes $\mathcal{C}$, backbone $f_1$
    \For{$c\in\mathcal{C}$}
      \State $E_c \gets \{f_1(x)\mid (x,y)\in\mathcal{D},\,y=c\}$
      \State $v_c \gets \mathrm{PCA}_1(E_c)$
      \State $w_c^0 \gets v_c / \|v_c\|$
    \EndFor
    \State \Return $\{w_c^0\}$
  \end{algorithmic}
\end{algorithm}

\begin{algorithm} [t]
  \caption{Perturbation Injection}
  \label{alg:perturbation_injection}
  \begin{algorithmic}[1]
    \Require Proxies $\{w_c^t\}$, batch $\{(x_i,y_i)\}$, learning rate $\eta$, noise scale $\sigma$
    \For{$c\in\mathcal{C}$}
      \State $\varepsilon_{t,c} \sim \mathcal{N}(0,\,\sigma^2 I)$
      \State $\widetilde w_c^t \gets w_c^t + \varepsilon_{t,c}$
      \State $\hat w_c^t \gets \widetilde w_c^t / \|\widetilde w_c^t\|$
    \EndFor
    \State $\displaystyle \mathcal{L}_t \gets \frac{1}{N}\sum_i \mathcal{L}_{\mathrm{NS}}(\{\hat w_c^t\};x_i,y_i)$
    \For{$c\in\mathcal{C}$}
      \State $w_c^{t+1} \gets w_c^t - \eta\,\nabla_{w_c}\mathcal{L}_t$
    \EndFor
    \State \Return $\{w_c^{t+1}\}$
  \end{algorithmic}
\end{algorithm}

\begin{definition}[Norm-Softmax loss]
\label{def_ns}
The Norm-Softmax loss for a single example \((\mathbf{x},y)\) is
\begin{equation}\label{eq:ns}
\begin{split}
  \mathcal{L}_{\rm NS}(w;\mathbf{x},y)
    &= -\log\frac{\exp\bigl((\tilde{\mathbf{x}}^\top\tilde w_y)/\tau\bigr)}
              {\sum_{c=1}^C\exp\bigl((\tilde{\mathbf{x}}^\top\tilde w_c)/\tau\bigr)},\\
  \text{where}\quad
    \tilde{\mathbf{x}} &= \frac{\mathbf{x}}{\|\mathbf{x}\|},\quad
    \tilde w_c         = \frac{w_c}{\|w_c\|},
\end{split}
\end{equation}
enforcing unit-norm on both embeddings and proxies, respectively. \(\tau>0\) is the temperature.
\end{definition}
\begin{assumption}[Regularity Conditions]
\label{assumption:regularity}
Let $L>0$ denote the Lipschitz‐gradient constant of $\mathcal{L}_{\rm NS}$, 
$\mu>0$ its PL constant, and $G>0$ an upper bound on its gradient norm.
\begin{subequations}
\begin{align}
  \|\nabla \mathcal{L}(u)-\nabla \mathcal{L}(v)\| &\le L\,\|u-v\|, 
    \tag{A1}\label{eq:A1}\\
  \tfrac12\,\|\nabla \mathcal{L}(w)\|^2 
    &\ge \mu\,\bigl(\mathcal{L}(w)-\mathcal{L}(v)\bigr), 
    \tag{A2}\label{eq:A2}\\
  \|\nabla \mathcal{L}_{\rm NS}(w)\| 
    &\le G.
    \tag{A3}\label{eq:A3}
\end{align}
\end{subequations}
\end{assumption}

\begin{theorem}[T-step Drift Upper Bound]
\label{main_thm}
Under Assumption \ref{assumption:regularity}, for any time step $T\ge1$, $\exists(\eta,\sigma)$ s.t. our PI drift satisfies:

\begin{equation}
\begin{split}
  D_{\rm PI}(T)
  &\;\le\;
    \frac{\eta^2G^2 + \eta\frac{L^2d\,\sigma^2}{\mu}}{\eta\mu}
    \Bigl(1 - (1-\eta\mu)^T\Bigr).
\end{split}
\end{equation}

\begin{equation}
\begin{split}
  \limsup_{T\to\infty}D_{\rm PI}(T)
  &\;\le\;
    R^2 < D_{\rm grad},\\
  \text{where}\quad
    R^2
    &= \frac{\eta\,G^2}{\mu}
      + \frac{L^2d\,\sigma^2}{\mu^2}.
\end{split}
\end{equation}
\end{theorem}

This suggest that despite the perturbations ($\sigma>0$), NC-Init+PI preserves the pretrained proxy directions more faithfully than pure-gradient training. Although our theoretical analysis focuses on classifier weights, the alignment between features and weights in the terminal phase of training suggests that similar conclusions hold for the feature representations. \textit{The full proof is in the supplementary material.}

\section{Experiments} \label{sec:experiments}

We followed the standard protocol in DML~\cite{oh2016deep} to evaluate the effectiveness of the proposed method. The experiments were conducted on widely used metric learning benchmark datasets, including Caltech-UCSD Birds (CUB)~\cite{wah2011caltech}, CARS196 (CAR)~\cite{krause20133d}, Stanford Online Products (SOP)\cite{oh2016deep}, and InShop Cloths (ISC)~\cite{liu2016deepfashion}.
We selected several baseline methods and evaluated the proposed NC-init and PI techniques by applying them to these baselines. Specifically, we chose Proxy Anchor (CNN-based) and HypViT (ViT-based) as baselines due to their relatively few hyperparameters and strong reproducibility, making them well-suited for evaluation.

To ensure a fair comparison, all baseline hyperparameters, including the optimizer, embedding size, and pooling type, were kept consistent across experiments. For Proxy Anchor, all experimental settings remained identical to the baseline, except for the hyperparameters ($ \eta, \sigma$) introduced in the proposed method. In contrast, HypViT required additional modifications. Since the baseline lacks a pre-softmax layer corresponding to class weights, we added a head to the ViT model to incorporate class weights initialized by our proposed NC-Init. Additionally, we introduced a NormSoftmax loss with perturbations applied to the class weights, complementing HypViT's original pairwise cross-entropy loss to effectively learn class weights during training.
To demonstrate how effectively our proposed method leverages the pre-trained dataset, we also compared Proxy Anchor with a ResNet50 backbone pre-trained on ImageNet-21K. By analyzing the difference between the reproduced baseline results and the outcomes of our proposed method in this setting, we highlight the effectiveness of our approach in utilizing the advantages of pre-trained models.

The dataset‐specific hyperparameters (warmup learning rate $\eta$, perturbation noise $\sigma$) were set as follows: for CUB, ($\eta, \sigma$) = (0.001, 0.01); for CAR, (0.005, 0.0001); for SOP,  (0.005, 0.0001), and for ISC, (0.005, 0.001).

\begin{sidewaystable}[p]
\centering
\scriptsize{
\setlength{\tabcolsep}{5pt}
\renewcommand{\arraystretch}{0.8}
\begin{tabular}{l|l|l|cccc|cccc|cccc}
\toprule
\multirow{2}{*}{\rotatebox{90}{}} & \multirow{2}{*}{BB} & \multirow{2}{*}{Method} & \multicolumn{4}{c|}{CUB} & \multicolumn{4}{c|}{CAR} & \multicolumn{4}{c}{SOP} \\ 
& & & 1 & 2 & 4 & 8 & 1 & 2 & 4 & 8 & 1 & 10 & 100 & 1000 \\ 
\midrule
\multirow{24}{*}{\rotatebox{90}{ImageNet1K}} 
& \multirow{11}{*}{BN-I} 
& $\text{NS}_{1024}$\tablefootnote{Subscript specifies the embedding dimension (default 512).} \cite{zhai2019classification} & 62.2 & 73.9 & 82.7 & 89.4 & 87.9 & 93.2 & 96.2 & 98.1 & 74.7 & 88.3 & 95.2 & - \\ 
& & MS \cite{wang2019multi} & 65.7 & 77.0 & 86.3 & 91.2 & 84.1 & 90.4 & 94.0 & 96.5 & 78.2 & 90.5 & 96.0 & 98.7 \\ 
& & SoftTriple \cite{qian2019softtriple} & 65.4 & 76.4 & 84.5 & 90.4 & 84.5 & 90.7 & 94.5 & 96.9 & 78.3 & 90.3 & 95.9 & - \\ 
& & ProxyGML \cite{zhu2020fewer} & 66.6  & 77.6  & 86.4 & -    & 85.5  & 91.8  & 95.3  & -    & 78.0 & 90.6 & 96.2 & -  \\
& & DRML-PA \cite{zheng2021deep}  & 68.7  & 78.6  & 86.3 & 91.6 & 86.9  & 92.1  & 95.2  & 97.4 & 71.5 & 85.2 & 93.0 & -  \\
& & CircleLoss \cite{sun2020circle}& 66.7  & 77.4  & 86.2 & 91.2 & 83.4  & 89.8  & 94.1  & 96.5 & 78.3 & 90.5 & 96.1 & 98.6\\
& & DAM \cite{xu2021discrimination} & 69.1  & 79.8  & 87.2 & 91.8 & 86.9  & 92.1  & 95.3  & 97.9 &  -    & -    & -  & - \\
& & PADS \cite{roth2020pads}  & 66.6  & 77.2  & 85.6 & - & 81.7 & 88.3  & 93.0  & - & - & - & - & - \\
& & HIST \cite{lim2022hypergraph} & 69.7  & 80.0  & 87.3 & - & 87.4  & 92.5  & 95.4 & - & 79.6 & 91.0 & 96.2 & - \\
& & PA \cite{kim2020proxy} & 68.4 & 79.2 & 86.8 & 91.6 & 86.1 & 91.7 & 95.0 & 97.3 & 79.1 & 90.8 & 96.2 & 98.7 \\    
\cmidrule{2-15}
& \multirow{13}{*}{R50} 
& NS \cite{zhai2019classification} & 61.3 & 73.9 & 83.5 & 90.0 & 84.2 & 90.4 & 94.4 & 96.9 & 78.2 & 90.6 & 96.2 & - \\ 
& & $\text{Div\&Conq}_{128}$ \cite{sanakoyeu2019divide} & 65.9  & 76.6  & 84.4 & 90.6 & 84.6  & 90.7  & 94.1  & 96.5 & 75.9 & 88.4 & 94.9 & 98.1\\
& &$\text{MIC}_{128}$  \cite{roth2019mic} & 66.1 & 76.8 & 85.6 & - & 82.6 & 89.1 & 93.2 & - & 77.2 & 89.4 & 95.6 & - \\ 
& &  $\text{PADS}_{128}$ \cite{roth2020pads} & 67.3  & 78.0  & 85.9 & -    & 83.5  & 89.7  & 93.8  & -    & 76.5 & 89.0 & 95.4 & - \\
& & $\text{RankMI}_{128}$ \cite{kemertas2020rankmi} & 66.7  & 77.2  & 85.1 & 91.0 & 83.3  & 89.8  & 93.8  & 96.5 & 74.3 & 87.9 & 94.9 & 98.3\\
& & EPSHN \cite{xuan2020improved} & 64.9  & 75.3  & 83.5 & -    & 82.7  & 89.3  & 93.0  & -    & 78.3 & 90.7 & 96.3 & - \\
& & DiVA \cite{milbich2020diva}  & 69.2  & 79.3  & -    & -    & 87.6  & 92.9  & -     & -    & 79.6 & 91.2 & -    & - \\
& & IBC \cite{seidenschwarz2021learningintrabatchconnectionsdeep} & 70.3 & 80.3 & 87.6 & \underline{92.7} & 88.1 & 93.3 & \underline{96.2} & \textbf{98.2} & 81.4 & 91.3 & 95.9 & - \\ 
& & HIST \cite{lim2022hypergraph} & \underline{71.4}  & \underline{81.1}  & \underline{88.1} & -    & \textbf{89.6}  & \textbf{93.9}  & \textbf{96.4}  & -    & 81.4 & 92.0 & 96.7 & - \\
& & HIER \cite{kim2023hier} & 70.1  & 79.4  & 86.9 & -    & 88.2  & 93.0  & 95.6  & -    & 80.2 & 91.5 & 96.6 & - \\
\cmidrule{3-15}
& & PA \cite{kim2020proxy} & 69.7 & 80.0 & 87.0 & 92.4 & 87.7 & 92.9 & 95.8 & 97.9 & - & - & - & - \\ 

\midrule

\multirow{8}{*}{\rotatebox{90}{ImageNet21K}} 
& \multirow{2}{*}{R50} 

 & PA (reproduced) & 81.8 & 88.5 & 92.9 & 95.7 & 86.8 & 92.4 & 95.5 & 97.5 & 81.8 & 92.6 & 97.1 & 99.0 \\ 

& & \cellcolor{gray!20}PA + Ours & \textbf{83.2} & \textbf{89.2} & \textbf{93.3} & \textbf{95.8} & \underline{89.2} & \underline{93.4} & \underline{96.2} & 97.8 & \textbf{82.1} & \textbf{92.7} & \textbf{97.2} & \textbf{99.1} \\ 
\cmidrule{2-15}
& \multirow{5}{*}{ViT} 
& HIER \cite{kim2023hier} & 85.7 & 91.3 & 94.4 & - & 88.3 & 93.2 & 96.1 & - & 86.1 & 95.0 & 98.0 & - \\ 
& & VPTSP-G \tablefootnote{It leverages LLM model.} \cite{ren2024learning} & \textbf{86.6} & \textbf{91.7} & \textbf{94.8} & - & 87.7 & 93.3 & 96.1 & - & 84.4 & 93.6 & 97.3 & - \\ 
& & DFML-PA \cite{wang2023deep} & 79.1 & 86.8 & - & - & \textbf{89.5} & 93.9 & - & - & 84.2 & 93.8 & - & - \\ 
\cmidrule{3-15}
& & HypViT \cite{ermolov2022hyperbolic} & 85.6 & 91.4 &  \textbf{94.8} & 96.7 & 86.5 & 92.1 & 95.3 & 97.3 & 85.9 & 94.9 & 98.1 & \textbf{99.5} \\ 
& &  \cellcolor{gray!20}HypViT + Ours &  \underline{85.9} &   \underline{91.5} &  \textbf{94.8} &  \textbf{96.8} & 88.5 & 93.2& 95.7 & 97.6 & \textbf{86.3} &\textbf{95.2}  & \textbf{98.2}  &  \textbf{99.5} \\ 
\bottomrule
\end{tabular} }
\caption{\textbf{Comparison on the CUB, CAR, and SOP datasets} in Recall@k. Pre-trained datasets are grouped first, followed by backbones and their respective methods. The best performance is boldfaced, while the second-best performance is underlined.}
\label{table:comparision_CNN_ViT_SOTA}
\end{sidewaystable}

\begin{table}[!t]

  \centering
  \scriptsize
  \setlength{\tabcolsep}{8pt}
  \renewcommand{\arraystretch}{0.8}
  \begin{tabular}{l|l|l|cccc}
    \toprule
    \multirow{2}{*}{\rotatebox{90}{}} 
      & \multirow{2}{*}{BB} 
      & \multirow{2}{*}{Method} 
      & \multicolumn{4}{c}{ISC} \\ 
    & & & 1 & 10 & 20 & 30 \\ 
    \midrule
    \multirow{10}{*}{\rotatebox{90}{ImageNet1K}} 
      & \multirow{3}{*}{BN-I} 
        & $\text{NS}_{1024}$ & 86.6 & 97.0 & 98.0 & 98.5 \\ 
      & & MS      & 89.7 & 97.9 & 98.5 & 98.8 \\ 
      & & PA      & 91.5 & 98.1 & 98.8 & –    \\ 
    \cmidrule{2-7}
      & \multirow{6}{*}{R50} 
        & NS               & 88.6 & 97.5 & 98.4 & 98.8 \\ 
      & & $\text{Div\&Conq}_{128}$   & 85.7 & 95.5 & 96.9 & 97.5 \\ 
      & & $\text{MIC}_{128}$         & 88.2 & 97.0 & –    & 98.0 \\ 
      & & EPSHN           & 87.8 & 95.7 & 96.8 & –    \\ 
      & & IBC             & \textbf{92.8} & \textbf{98.5} & \textbf{99.1} & – \\ 
      & & HIER            & 92.4 & \underline{98.2} & \underline{98.8} & – \\ 
    \midrule
    \multirow{6}{*}{\rotatebox{90}{ImageNet21K}} 
      & \multirow{2}{*}{R50} 
        & PA (reproduced)  & 92.0 & 98.2 & 98.8 & 99.1 \\ 
      & & \cellcolor{gray!20}PA + Ours 
                         & \underline{92.5} & \underline{98.2} & \underline{98.8} & \underline{99.1} \\ 
    \cmidrule{2-7}
      & \multirow{4}{*}{ViT} 
        & HIER            & \underline{92.8} & \textbf{98.4} & \textbf{99.0} & –    \\ 
      & & VPTSP-G         & 91.2 & 97.6 & 98.4 & –    \\ 
      & & HypViT          & 92.5 & 98.3 & 98.8 & \underline{99.1} \\ 
      & & \cellcolor{gray!20}HypViT + Ours
                         & \textbf{92.9} & \textbf{98.4} & \textbf{99.0} & \textbf{99.2} \\ 
    \bottomrule
  \end{tabular}
  \caption{\textbf{Comparison on the ISC dataset} in Recall@k.}
  \label{table:comparision_ISC_only}
\end{table}

To ensure a fair comparison, all baseline hyperparameters, including the optimizer, embedding size, and pooling type, were kept consistent across experiments. For Proxy Anchor, all experimental settings remained identical to the baseline, except for the hyperparameters ($ \eta, \sigma$) introduced in the proposed method. In contrast, HypViT required additional modifications. Since the baseline lacks a pre-softmax layer corresponding to class weights, we added a head to the ViT model to incorporate class weights initialized by our proposed NC-Init. Additionally, we introduced a NormSoftmax loss with perturbations applied to the class weights, complementing HypViT's original pairwise cross-entropy loss to effectively learn class weights during training.
To demonstrate how effectively our proposed method leverages the pre-trained dataset, we also compared Proxy Anchor with a ResNet50 backbone pre-trained on ImageNet-21K. By analyzing the difference between the reproduced baseline results and the outcomes of our proposed method in this setting, we highlight the effectiveness of our approach in utilizing the advantages of pre-trained models.

The dataset‐specific hyperparameters (warmup learning rate $\eta$, perturbation noise $\sigma$) were set as follows: for CUB, ($\eta, \sigma$) = (0.001, 0.01); for CAR, (0.005, 0.0001); for SOP,  (0.005, 0.0001), and for ISC, (0.005, 0.001). 

\textit{Additional results in the supplementary material include: (i) applying our method to an ImageNet-1K pretrained model, (ii) an ablation study of PI alone, (iii) a comparison with other regularization methods, and (iv) experiments on class imbalance.}

\begin{table}[t]
  \centering

  \scriptsize
  \setlength{\tabcolsep}{6pt}
  \renewcommand{\arraystretch}{0.8}

  \begin{tabular}{c|cc|cc|cc}
    \toprule
    \multicolumn{7}{c}{\bfseries CUB} \\
    \midrule
    \multirow{2}{*}{$\eta$}
      & \multicolumn{2}{c|}{Baseline}
      & \multicolumn{2}{c|}{NC-Init only}
      & \multicolumn{2}{c}{NC-Init+PI} \\
    & Drift & R@1 & Drift & R@1 & Drift & R@1 \\
    \midrule
    $1\times10^{-4}$ 
      & 2.0106 & 81.18 & 0.1214 & 80.33 & 0.0878 & 80.55 \\
    $5\times10^{-4}$ 
      & 2.0154 & 81.63 & 0.3218 & 82.14 & 0.3257 & 82.34 \\
    $1\times10^{-3}$
      & 2.0146 & 81.75 & 0.5146 & 82.70 & 0.5512 & 83.23 \\
    $5\times10^{-3}$
      & 2.0210 & 81.85 & 1.1606 & 82.48 & 1.1609 & 82.48 \\
    \bottomrule
  \end{tabular}

  \begin{tabular}{c|cc|cc|cc}
    \toprule
    \multicolumn{7}{c}{\bfseries CAR} \\
    \midrule
    \multirow{2}{*}{$\eta$}
      & \multicolumn{2}{c|}{Baseline}
      & \multicolumn{2}{c|}{NC-Init only}
      & \multicolumn{2}{c}{NC-Init+PI} \\
    & Drift & R@1 & Drift & R@1 & Drift & R@1 \\
    \midrule
    $1\times10^{-4}$ 
      & 2.0047 & 81.68 & 0.1620 & 80.25 & 0.1615 & 80.62 \\
    $5\times10^{-4}$ 
      & 2.0112 & 83.22 & 0.3490 & 84.81 & 0.3496 & 84.90 \\
    $1\times10^{-3}$
      & 2.0164 & 84.28 & 0.5500 & 86.11 & 0.5502 & 86.34 \\
    $5\times10^{-3}$
      & 2.0275 & 86.80 & 1.1896 & 88.70 & 1.1912 & 89.15 \\
    \bottomrule
  \end{tabular}
  \caption{\textbf{Comparison of three configurations of our method}—baseline, NC-Init only, and NC-Init+PI—across different warm‐up LR \(\eta\) on the CUB and CAR datasets.}
  \label{table:eta_sigma}
\end{table}

\subsection{Comparison with Other DML Methods}

Tables \ref{table:comparision_CNN_ViT_SOTA} and \ref{table:comparision_ISC_only} compare the proposed method with other state-of-the-art approaches across the CUB, CAR, SOP, and ISC datasets. Table \ref{table:comparision_CNN_ViT_SOTA} focuses on CNN-based and ViT-based methods evaluated on the CUB, CAR, and SOP datasets, while Table \ref{table:comparision_ISC_only} highlights results of the ISC dataset. To facilitate comparison, methods were grouped into CNN-based and ViT-based categories. Within each group, the best-performing result was highlighted in \textbf{boldface} and the second-best result in \underline{underlined}.

\begin{figure}[t]
  \centering
  \begin{subfigure}[b]{\linewidth}
    \centering
    \includegraphics[width=0.9\linewidth]{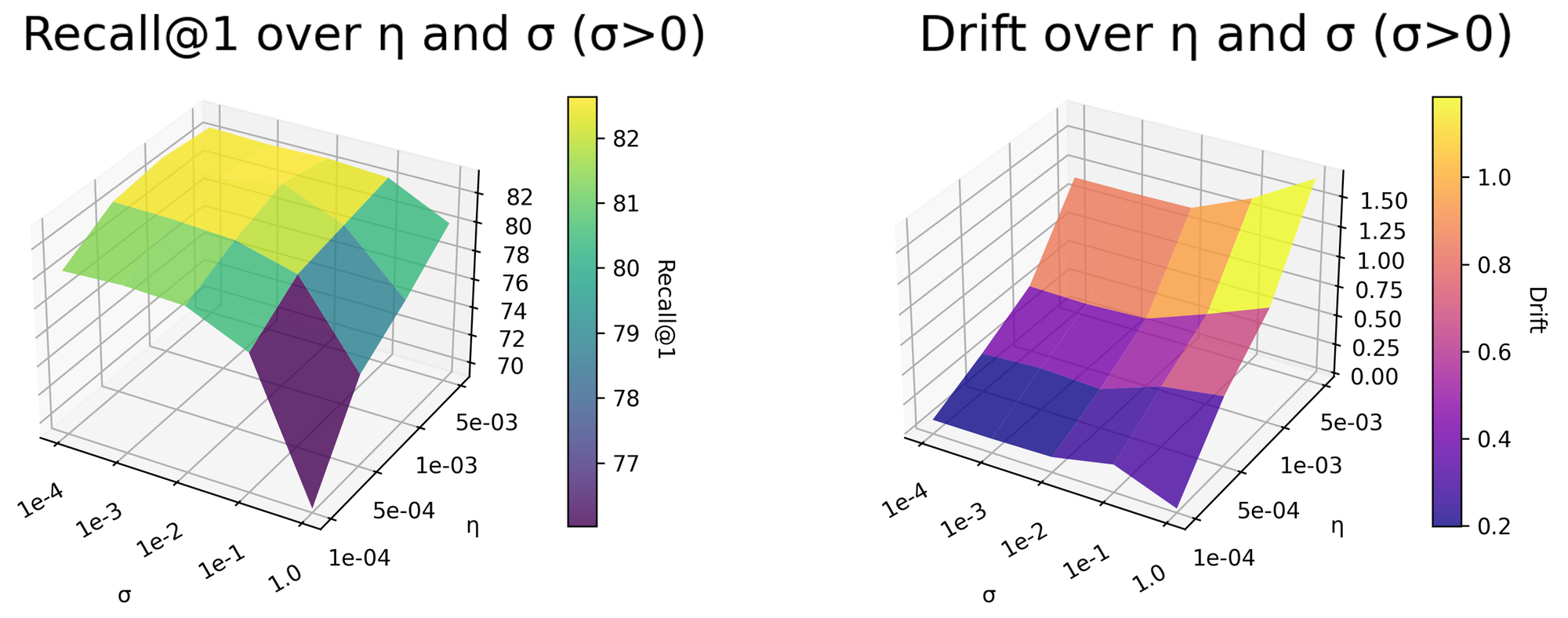}
    \caption{CUB}
    \label{fig:drift_vs_recall_scatter_cub}
  \end{subfigure}
  \begin{subfigure}[b]{\linewidth}
    \centering
    \includegraphics[width=0.9\linewidth]{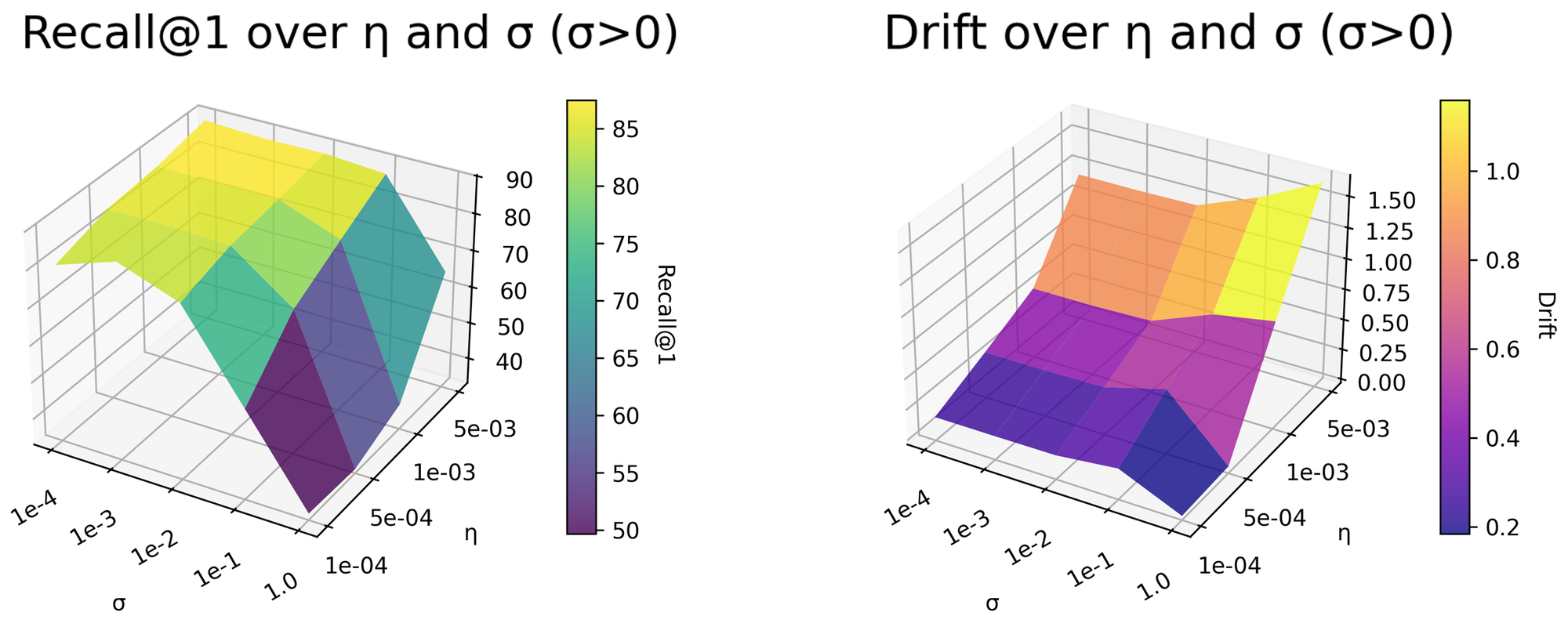}
    \caption{CAR}
    \label{fig:drift_vs_recall_scatter_car}
  \end{subfigure}
  \caption{\textbf{Recall@1 vs. Drift} over the grid of warm-up LR \(\eta\) and PI noise levels \(\sigma\).}
  \label{fig:drift_vs_recall_scatter_cub_car}
\end{figure}

In the CUB dataset, our method, \colorbox{gray!20}{PA + Ours}, combined with PA and ImageNet-21K pre-training, achieved the highest performance among CNN-based methods. It surpasses the second-best method, HIST, by a substantial margin of 11.8 pts in Recall@1 (83.2\% vs. 71.4\%). While the use of ImageNet-21K as a pre-training dataset significantly contributed to the performance gains, the additional improvement of  1.4\% over the baseline PA (PA (reproduced)) shows that our method not only benefits from a larger pre-trained dataset but also effectively enhances generalization.
For ViT-based methods, the proposed \colorbox{gray!20}{HypViT + Ours} achieved the second-highest performance, with Recall@1 of 85.9. The best performance was recorded by VPTSP-G (86.6), a method that uses prompts. In contrast to the added complexity and information of VPTSP-G, our approach maintains a simpler architecture and delivers competitive performance.

When the proposed method is applied to PA trained on ImageNet-21K, performance increases by 2.4\% (from 86.8 to 89.2 in Recall@1), resulting in the second-highest score among CNN-based methods. 
Additionally, for \colorbox{gray!20}{HypViT + Ours}, a 2\% improvement in Recall@1 was observed on the CAR dataset, increasing from 86.5 to 88.5 compared to the baseline HypViT. The substantial performance boost in CNN backbones indicates that \textit{the proposed method effectively mitigates the limitations of using a larger pre-trained dataset, possibly by improving alignment and regularization effects.}

On SOP, our method boosted Recall@1 from 81.8 to 82.1 (+0.3\%) for PA and from 85.9 to 86.3 (+0.4\%) for HypViT, achieving the best results in each category. On ISC, it improved Recall@1 by 0.5\% (92.0$\rightarrow$92.5) for PA and by 0.4\% (92.5$\rightarrow$92.9) for HypViT, ranking second among CNNs and first among ViTs—demonstrating consistent effectiveness across architectures.

\subsection{Ablation Study on the Proposed Method}

The proposed method begins with a \emph{warmup} stage, during which the pretrained backbone is frozen—except for its batch normalization layers—and only the newly added embedding projection and proxy weights are trained using a learning rate \(\eta\) and PI noise \(\sigma\). After the warmup phase, the entire network is unfrozen and trained using the baseline learning rate schedule. 

In this ablation study, we varied the \emph{warmup} learning rate (warmup LR) \(\eta\) and the PI noise \(\sigma\), while keeping the main-training schedule fixed.
We performed a sweep over the following hyperparameters:
$\eta \in \{0.0001,\allowbreak\ 0.0005,\allowbreak\ 0.001,\allowbreak\ 0.005\}$, 
$\sigma \in \{0,\allowbreak\ 0.0001,\allowbreak\ 0.001,\allowbreak\ 0.01,\allowbreak\ 0.1,\allowbreak\ 1.0\}$
and evaluated each configuration by measuring the final proxy drift
$D_{\rm PI}(T)$ in Eq.\ref{eq:dpi} after the warmup stage, along with the Recall@1 on the CUB and CAR datasets.
In addition, we evaluated the contributions of each component: NC-Init and PI.

\paragraph{Analysis on drift and clustering.}
Table \ref{table:eta_sigma} presents the proxy drift and Recall@1 for each warmup LR \(\eta\), evaluated under three configurations: the random‐initialization baseline (no PI), NC-Init only (\(\sigma=0\)), and NC-Init + PI with \(\sigma=10^{-2}\) on CUB and \(\sigma=10^{-4}\) on CAR. Once NC-Init is applied with a suitably chosen warm-up \(\eta\), proxy drift sharply decreases from approximately 2.0 to within the range [0.1, 1.2]. This result empirically supports our theoretical claim that NC-Init aligns proxies closely with their pretrained NC directions. Adding PI on top of NC-Init yields drift values comparable to NC-Init alone—except for a slight increase at the smallest \(\eta\)—while consistently improving Recall@1 for all but the smallest \(\eta\) setting on both datasets. These findings suggest that PI offers a modest yet consistent enhancement in retrieval performance without significantly disrupting the NC alignment preserved by NC-Init.

\begin{figure}[t]
  \centering
  \begin{subfigure}[t]{0.32\linewidth}
    \centering
    \includegraphics[width=\linewidth]{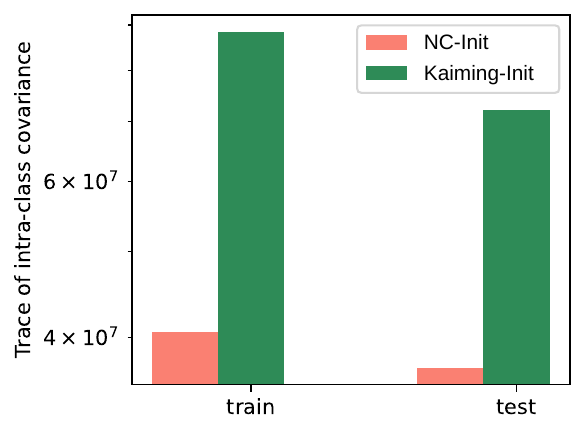}
     \caption{\centering CUB: Intra-class variance}
    \label{fig:cub_intra}
  \end{subfigure}
  \begin{subfigure}[t]{0.32\linewidth}
    \centering
    \includegraphics[width=\linewidth]{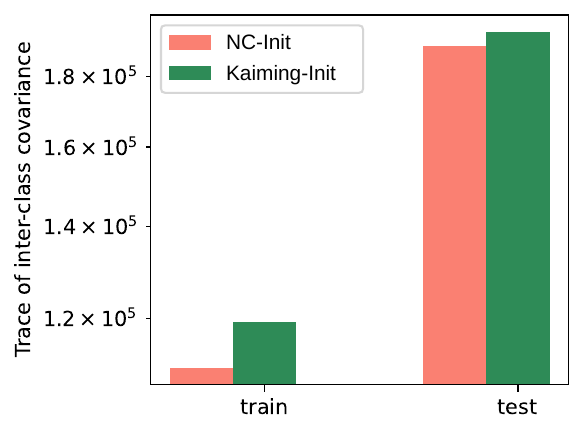}
    \caption{\centering CUB: Inter-class variance}
    \label{fig:cub_inter}
  \end{subfigure}
  \begin{subfigure}[t]{0.32\linewidth}
    \centering
    \includegraphics[width=\linewidth]{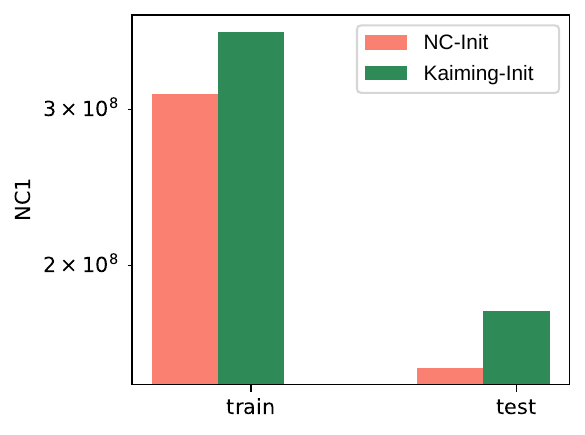}
    \caption{CUB: NC1}
    \label{fig:cub_nc1}
  \end{subfigure}

  \begin{subfigure}[t]{0.32\linewidth}
    \centering
    \includegraphics[width=\linewidth]{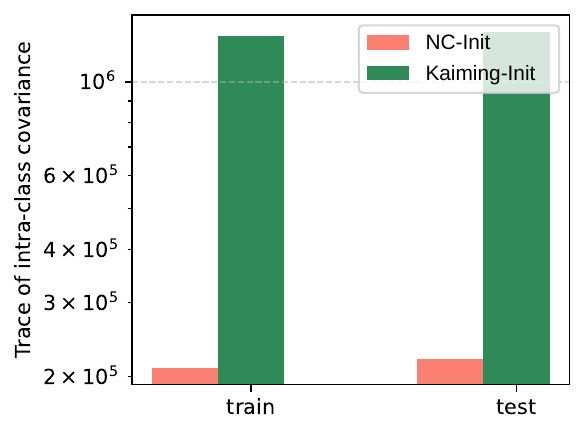}
    \caption{\centering CAR: Intra-class variance}
    \label{fig:car_intra}
  \end{subfigure}
  \begin{subfigure}[t]{0.32\linewidth}
    \centering
    \includegraphics[width=\linewidth]{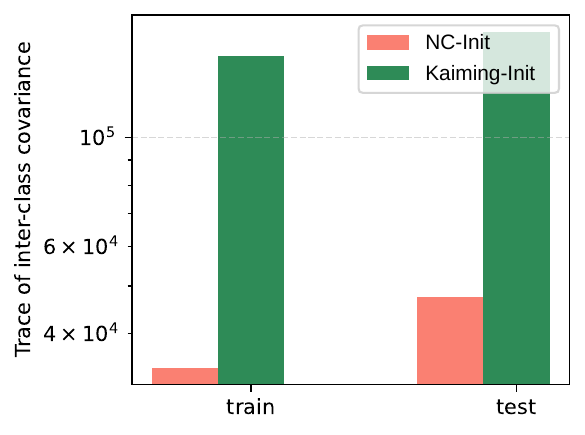}
    \caption{\centering CAR: Inter-class variance}
    \label{fig:car_inter}
  \end{subfigure}
  \begin{subfigure}[t]{0.32\linewidth}
    \centering
    \includegraphics[width=\linewidth]{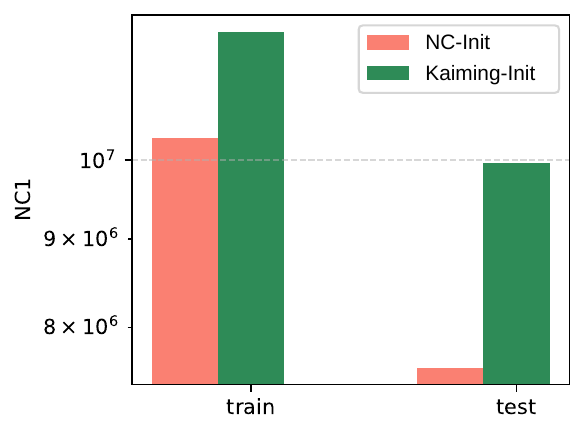}
    \caption{CAR: NC1}
    \label{fig:car_nc1}
  \end{subfigure}
  \vspace{-2mm}
  \caption{\textbf{Intra-/inter-class variances and NC1} for CUB (top row: (a)–(c)) and CAR (bottom row: (d)–(f)).}
  \label{fig:nc1}
  \vspace{-3mm}
\end{figure}

\paragraph{Hyperparameter vs. performance.}
Fig.\ref{fig:drift_vs_recall_scatter_cub_car} presents the complete surfaces of Recall@1 and drift over the \((\eta,\sigma>0)\) grid.  The performance surface indicates that Recall@1 is maximized when moderate to large warm-up learning rates are paired with small noise magnitudes. The corresponding drift surface shows that this performance peak coincides with an intermediate level of drift—neither minimal nor excessive. These findings support the conclusion that optimal performance in metric learning arises from a balance between preserving pretrained geometric structure and allowing sufficient adaptation. This balance can be effectively tuned via the warm-up learning rate and perturbation magnitude. \textit{Additional results for CAR, SOP and ISC are provided in the supplementary material}.

\paragraph{Analysis on intra/inter covariance.}
Fig.\ref{fig:nc1} reports the trace of intra-class covariance, inter-class covariance, and the NC1 metric (capturing the relative intra-class variance normalized by inter-class variance ~\cite{papyan2020prevalence}) for CUB ((a)–(c)). Compared to a random‐init baseline, NC‐Init+Perturbation achieves a modest reduction in inter‐class variance but, crucially, a much larger decrease in intra‐class variance, indicating tighter class cohesion. Consequently, the NC1 values for our method are lower, demonstrating enhanced class separability with tighter class cohesion.

\subsection{Effects: Classifier-Weight Analysis}
    \begin{figure}[t]
  \centering
  \begin{subfigure}[t]{0.48\columnwidth}
    \centering
    \includegraphics[width=\linewidth]{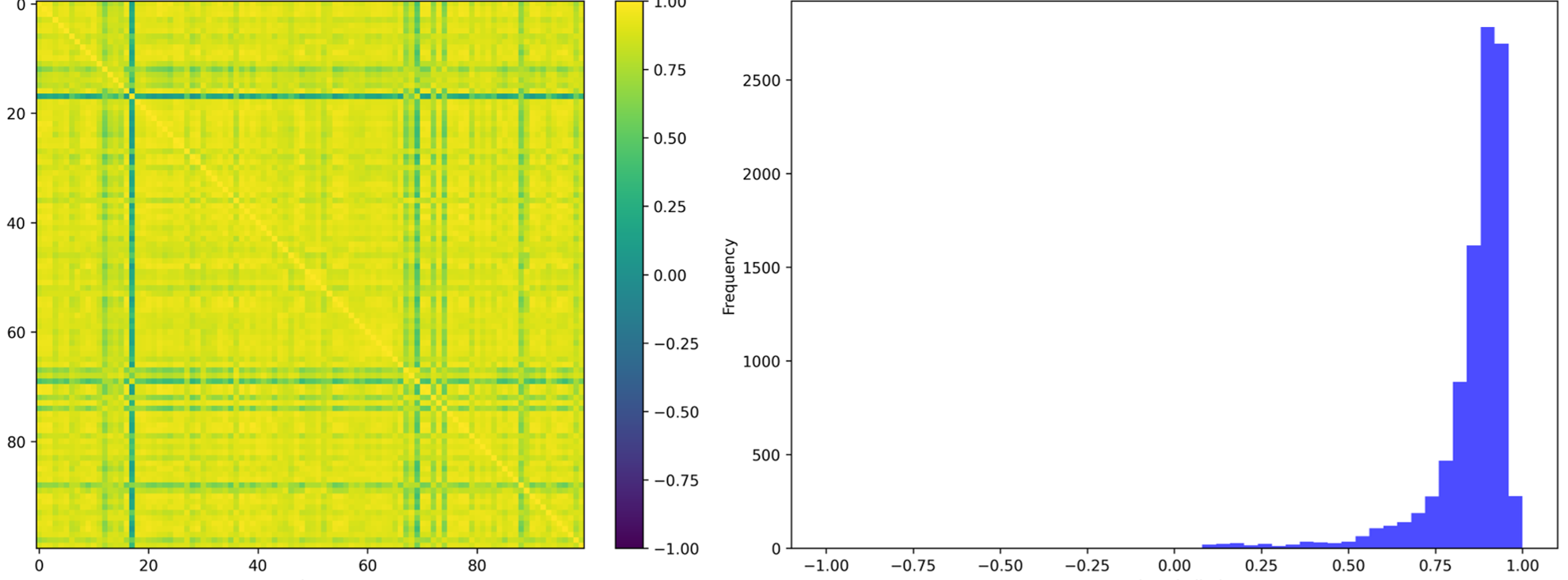}
    \caption{NC-Init only}
    \label{fig:aff_nc_init}
  \end{subfigure}\hfill
  \begin{subfigure}[t]{0.48\columnwidth}
    \centering
    \includegraphics[width=\linewidth]{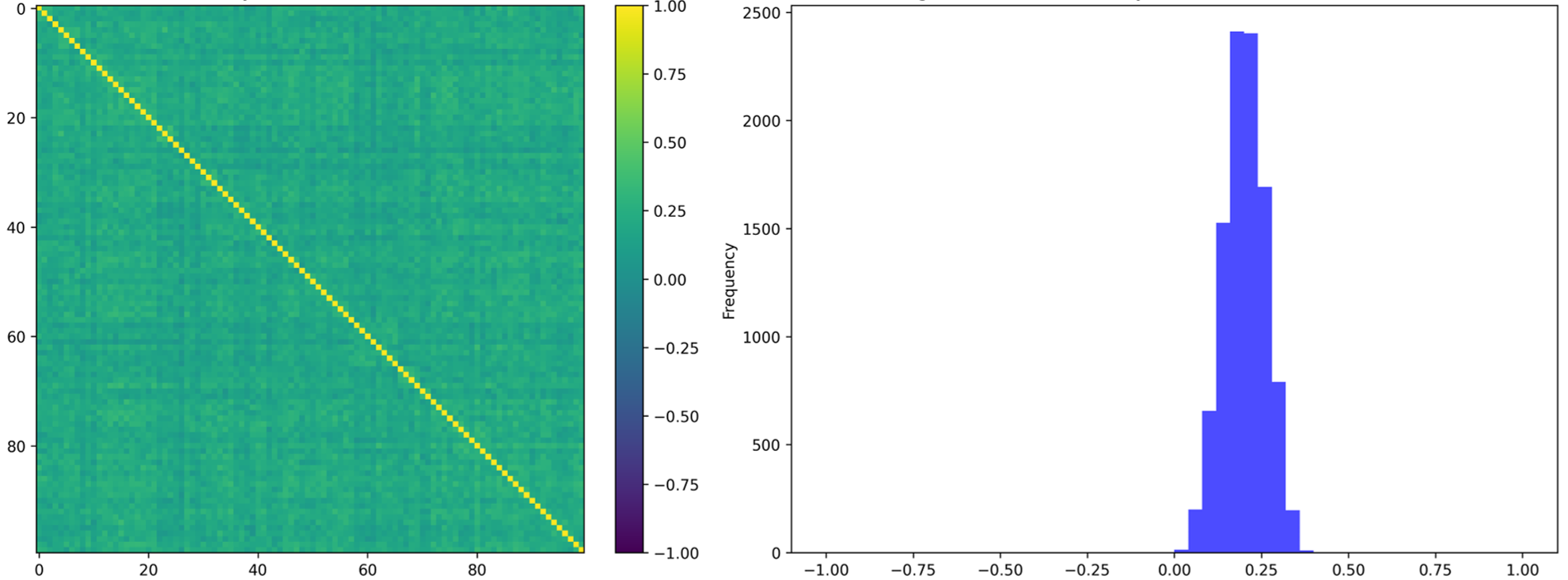}
    \caption{Random init + PA}
    \label{fig:aff_random}
  \end{subfigure}

  \begin{subfigure}[t]{0.48\columnwidth}
    \centering
    \includegraphics[width=\linewidth]{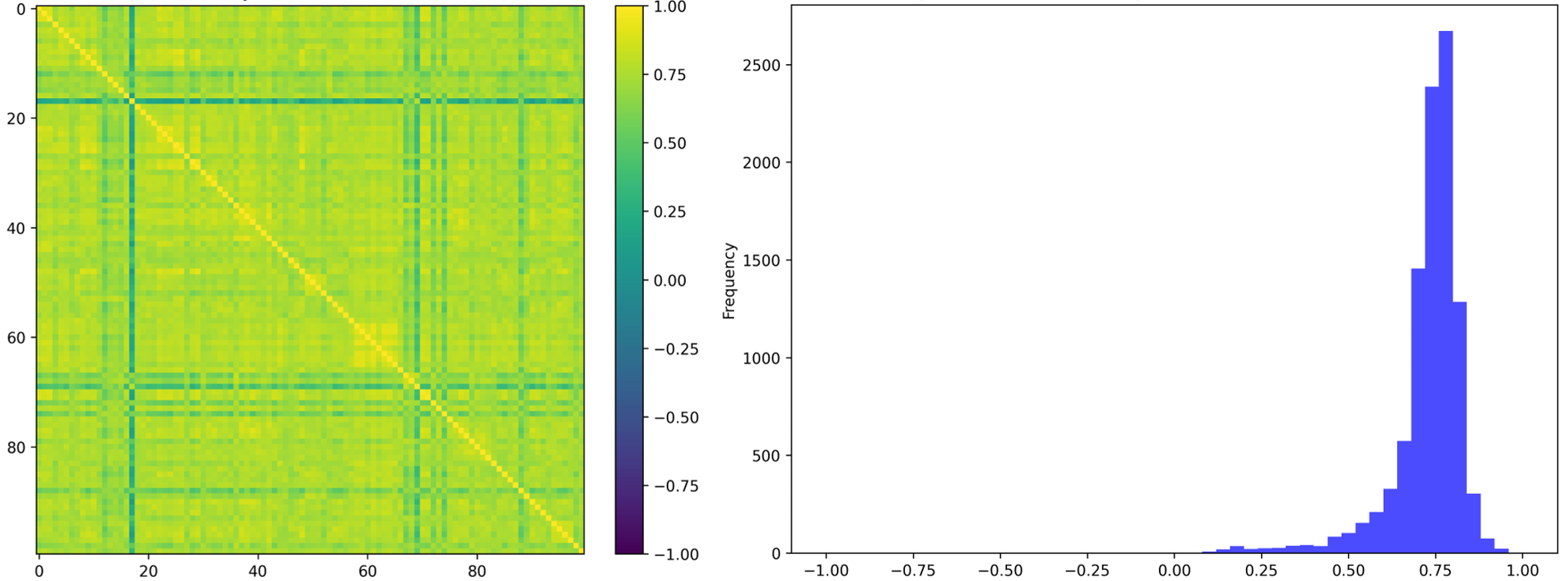}
    \caption{NC-Init + PA}
    \label{fig:aff_nc_pa}
  \end{subfigure}\hfill
  \begin{subfigure}[t]{0.48\columnwidth}
    \centering
    \includegraphics[width=\linewidth]{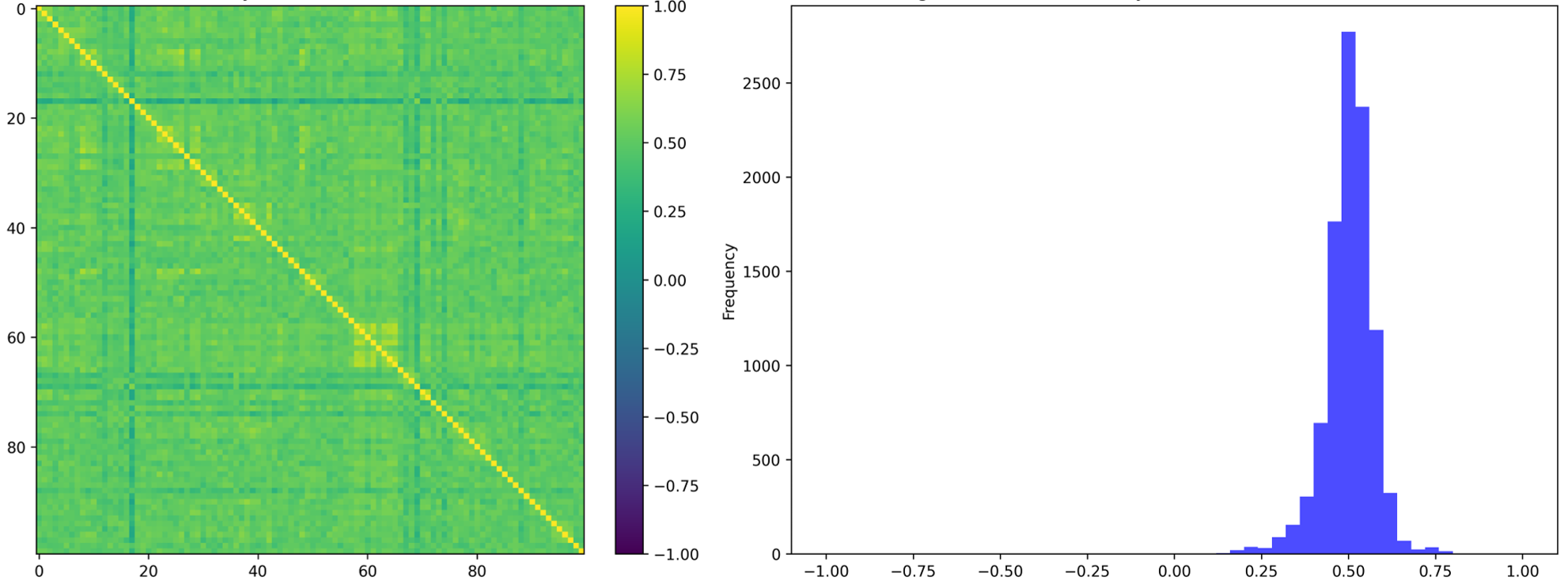}
    \caption{NC-Init + PI + PA}
    \label{fig:aff_nc_pi}
  \end{subfigure}
  \caption{\textbf{Proxy-to-proxy affinity matrices and off-diagonal cosine similarity histograms}.  
  (a) immediately after NC‐Init (R@1=62.20);  
  (b) after random‐Init + PA (R@1=81.75);  
  (c) after NC‐Init + PA (R@1=82.70);  
  (d) after NC‐Init + PI + PA (R@1=83.23).}
  \label{fig:affinity_histograms}
\end{figure}

Fig.\ref{fig:affinity_histograms} displays the proxy-to-proxy cosine similarity and corresponding off-diagonal similarity distributions across four distinct training stages. In (a), we show the state immediately following NC-Init—prior to any metric-learning updates, where the affinity matrix appears almost entirely yellow, and the off-diagonal histogram peaks near 1. This reflects the strong NC structure present in the pretrained embeddings. Fig.\ref{fig:affinity_histograms}(b) illustrates the result of applying the Proxy-Anchor loss to a randomly initialized classifier (our Proxy-Anchor baseline), where inter-class affinities collapse toward zero, with off-diagonal similarities concentrated in the 0–0.3 range, resulting in a near-orthogonal affinity matrix. In (c), NC-Init followed by Proxy-Anchor training reduces the initially high affinities seen in the pretrained state, while still preserving moderate inter-class alignment compared to random initialization. Finally, Fig.\ref{fig:affinity_histograms}(d) presents the full NC-Init + PI + Proxy-Anchor pipeline: perturbation injection further suppresses inter-proxy similarities, yielding affinity values lower than in (c) but higher than the near-zero levels of (b). This progression illustrates how our method effectively balances the retention of pretrained structure with the flexibility required for fine-grained adaptation.

\section{Conclusion}

In this chapter, we introduce a simple yet principled method that first aligns classifier weights with the NC directions of a pretrained model, followed by the injection of small isotropic Gaussian noise. We theoretically demonstrate that this NC-Init + Perturbation scheme explicitly constrains cumulative weight drift from the pretrained solution via a novel drift bound, ensuring strictly smaller deviations compared to conventional fine-tuning. Empirically, we show that moderate, bounded drift consistently correlates with the highest Recall@K, confirming that our theoretical insights yield tangible retrieval improvements. To our knowledge, we are the first to propose that preserving Neural Collapse structure benefits fine‐tuning; further research is needed to elucidate the information encoded by pretrained models and to develop strategies for exploiting it in fine‐grained tasks.

\section{Limitations}\label{sec:lim}
Dependence on Dataset Alignment: The effectiveness of NC-Init + PI varies with the degree of alignment between the pretraining and fine-tuning domains. In our experiments, we observe pronounced gains on CUB and CAR—datasets whose class vocabularies closely mirror those of ImageNet—whereas on more semantically distant or fine-grained benchmarks like SOP, improvements are markedly smaller. This pattern indicates that the value of preserving pretrained Neural-Collapse structure and injecting controlled perturbations depends critically on overlap and compatibility between source and target distributions. At the same time, the rise of increasingly large and general-purpose pretraining models—including vision–language hybrids—underscores the need for techniques that can capitalize on their rich, multi-modal representations. Extending NC-Init + PI to such heterogeneous backbones thus represents a promising avenue for future work.

\chapter{PeriUn: Enhancing Unlearning by Selectively Forgetting Peripheral Samples}
\label{chp:periun}

\section{Introduction}
With growing concerns over privacy regulations and the ``right to be forgotten'' \citep{mantelero2013eu, cl2017ab}, unlearning techniques designed to remove the influence of specific data from networks have garnered increasing attention \citep{cao15towards}.
As an ideal solution, a retrained-from-scratch model trained only on the retain set, i.e., samples not subject to deletion requests, serves as the oracle, but it is prohibitively expensive to obtain.
Therefore, recent studies \citep{triantafillou2024makingprogressunlearningfindings, ebrahimpourboroojeny2025amunadversarialmachineunlearning} have aimed to make unlearning methods approximate the accuracy of retraining.
For instance, various studies have proposed to encourage sparsity \citep{jia2024modelsparsitysimplifymachine} or preserve non-salient parameters \citep{fan2024salunempoweringmachineunlearning}.
However, approximation based approaches have inherent limitations, as they may unintentionally remove useful information from the retain set, i.e., catastrophic forgetting, an issue addressed by \citet{he2024naturalmachineunlearning, chen2024machineunlearningnullspace, peng2025adversarialmixupunlearning} through explicit retain set information preservation.

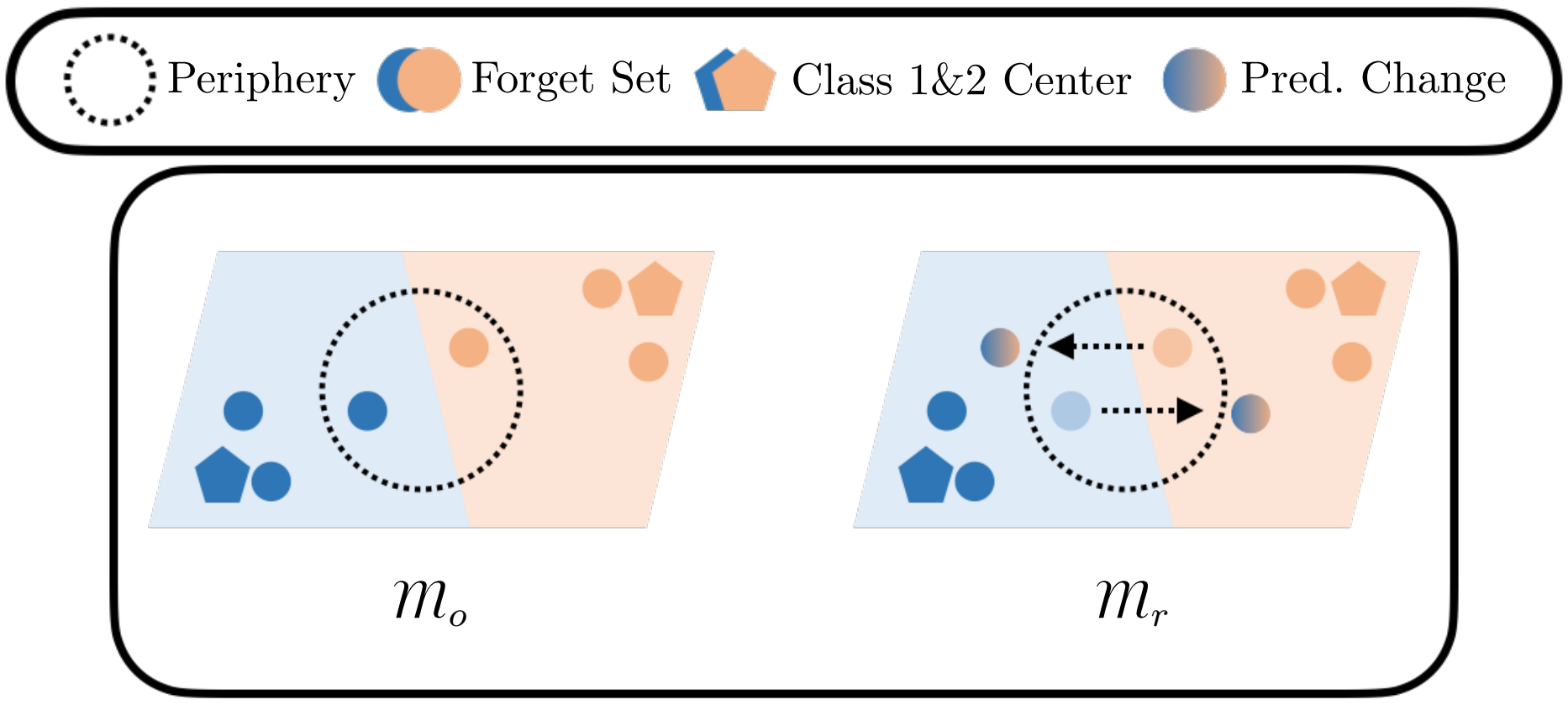
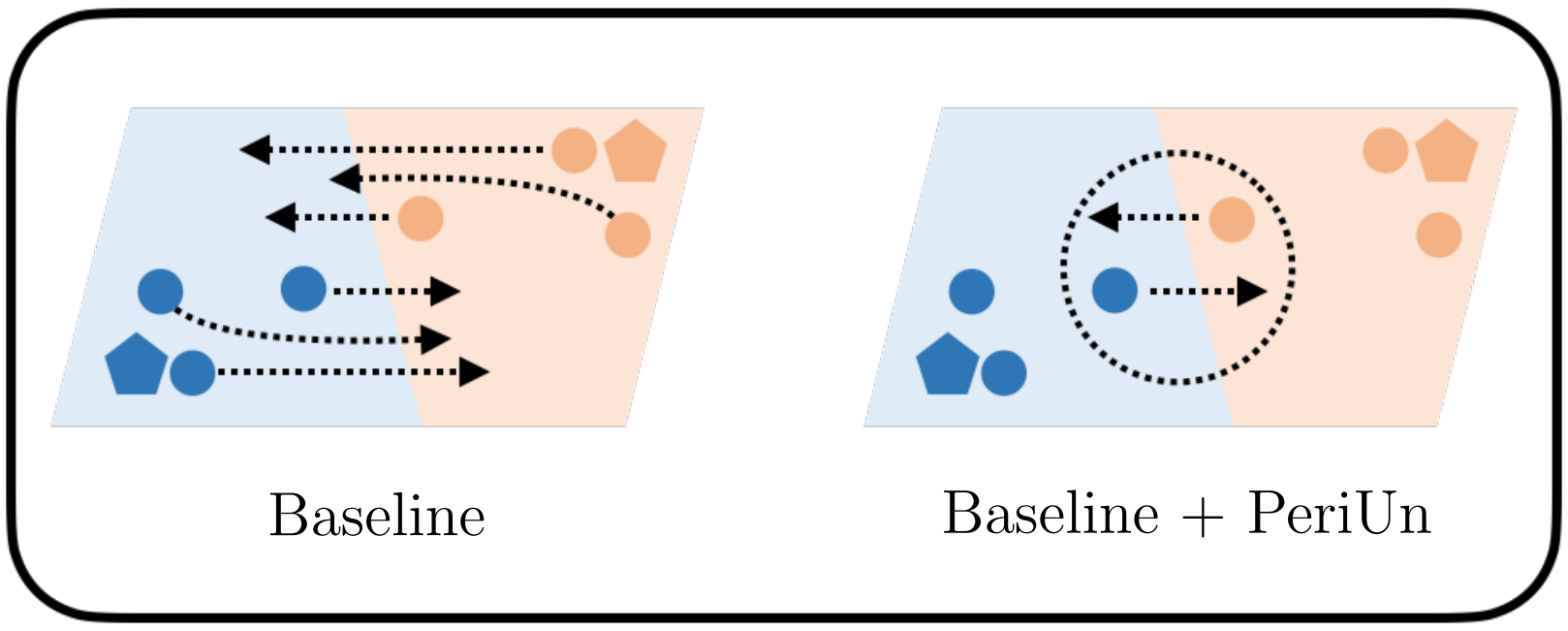
\begin{figure}[p]
    \centering
    \begin{subfigure}{0.98\columnwidth}
        \centering
        \begin{tikzpicture}
            \node[inner sep=0] (img) {\includegraphics[width=0.95\linewidth]{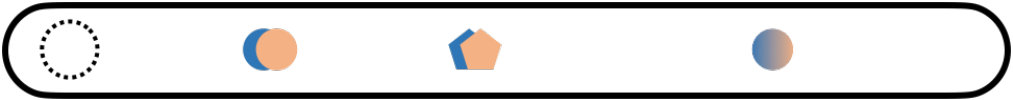}};
           \node[font=\small, text=black] at (-4.11,0) {Periphery};
           \node[font=\small, text=black] at (-1.67,0) {Forget Set};
           \node[font=\small, text=black] at (1.40,0.02) {Class 1\&2 Center};
           \node[font=\small, text=black] at (4.64,0) {Pred. Change};
        \end{tikzpicture}
    \end{subfigure}
    \begin{subfigure}{0.85\columnwidth}
        \centering
        \begin{tikzpicture}
            \node[inner sep=0] (img) {\includegraphics[width=0.95\linewidth]{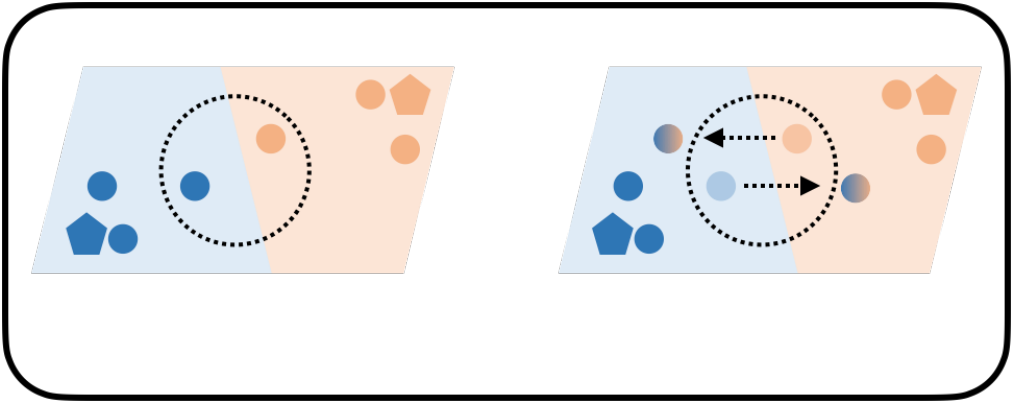}};
           \node[font=\large, text=black] at (-2.78,-1.35) {$\mathcal{M}_{o}$};
           \node[font=\large, text=black] at (2.75,-1.35) {$\mathcal{M}_{r}$};
        \end{tikzpicture}
        \caption{Discrepancy analysis}
    \end{subfigure}
    \begin{subfigure}{0.85\columnwidth}
        \centering
        \begin{tikzpicture}
            \node[inner sep=0] (img) {\includegraphics[width=0.95\linewidth]{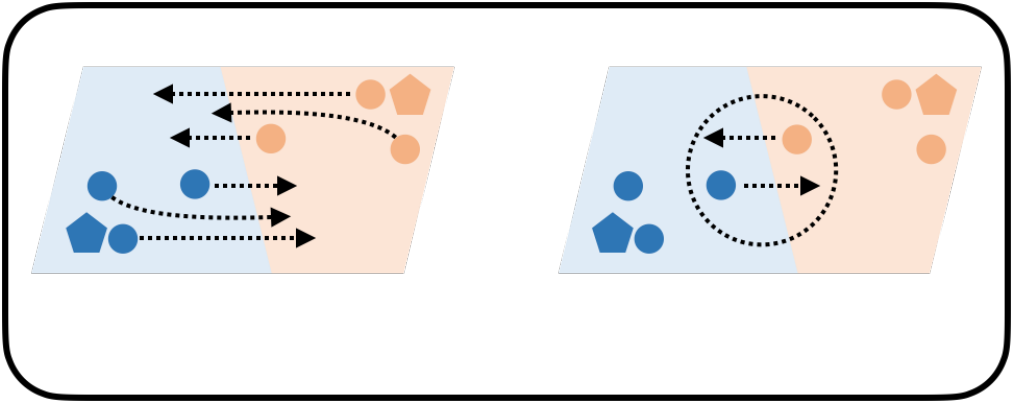}};
            \node[font=\large, text=black] at (-2.78,-1.35) {Baseline};
            \node[font=\large, text=black] at (2.75,-1.35) {Baseline $+$ PeriUn};
        \end{tikzpicture}
        \caption{Proposed method PeriUn}
        \label{fig:main_method}
    \end{subfigure}
    \caption{(Top) Discrepancy observed between original model $\mathcal{M}_o$ and retrained model $\mathcal{M}_r$, where peripheral samples predominantly contribute to confidence and prediction changes. (Bottom) Comparison between PeriUn and the standard baseline.
    PeriUn is a selective unlearning strategy that provides only the periphery samples in the forget set to the unlearning algorithm.
    This approach mimics the behavior of retraining, thereby mitigating catastrophic forgetting.
    }
    \label{fig:main}
\end{figure}

Notably, catastrophic forgetting does not occur in the oracle retrained model.
This observation motivates our central arguments; understanding and mimicking the behavior of the retrained model can guide more effective unlearning methods that mitigate catastrophic forgetting and improve performance. 
To explore these arguments, we investigate the following research questions:
\begin{quote}
\emph{What are the differences between the original and retrained models, and their causes? Can these differences be leveraged to enhance unlearning?}
\end{quote}

\noindent To investigate these questions, we analyze changes in terms of confidence and prediction correctness of forget set samples by comparing the original and retrained models.
In the original model, these samples tend to be predicted with overconfidence and near-perfect accuracy, whereas both of their confidence and accuracy noticeably decline in the retrained model.
To identify the causes responsible of this shift, we conduct additional analyses at the individual sample level.
A notable finding is that predictions change from correct to incorrect with reduced confidence, and this occurs primarily in peripheral samples near decision boundaries.
This directly addresses our first research question.
In addition, our fine-grained analysis extends prior work \citep{seo2025revisit, georgiev2025machine}, which focuses solely on macroscopic changes between the original and retrained models.

Building on these observations and the concept of Local Elasticity \cref{chp:le}, we hypothesize that selectively unlearning only peripheral samples can prevent catastrophic forgetting while preserving core, highly informative samples and therefore improve performance. This hypothesis guides our approach to the second research question.
From this perspective, selectively unlearning only peripheral samples ensures that the core, highly informative samples remain intact. Removing core samples, in contrast, could propagate unintended changes to neighboring samples that we aim to retain, potentially destabilizing the learned representations. 
Inspired by this insight, we propose Peripheral Unlearning, \textbf{PeriUn}, a selective strategy that targets only peripheral samples within the forget set (see \Cref{fig:main}), mimicking the retrained model by focusing on samples that mainly cause changes in confidence and prediction and leveraging Local Elasticity to minimize forgetting while effectively performing unlearning.

Using PeriUn, we conducted comparative experiments with various leading unlearning methods across diverse architectures and datasets, evaluating their ability to mimic retraining in terms of performance, privacy, and prediction behavior.
In particular, combining PeriUn with the Saliency Unlearn \citep{fan2024salunempoweringmachineunlearning} led to significant improvements.
For instance, on the TinyImageNet dataset with the VGG16-bn model, the ToW score improved by 22.04 points on a 100-point scale compared to the best baseline. 
Moreover, the MIA gap score surpasses the previous best method, improving by 8.7 points relative to baselines without PeriUn.
In addition, we quantitatively and qualitatively analyzed the prediction showing PeriUn enables the unlearned model to better mimic the retrained model compared to the baseline, while reducing catastrophic forgetting. Furthermore, we validated the effectiveness of PeriUn through ablations.

The main contributions of this work are as follows:
\begin{itemize}
    \item Our work presents a novel analysis of how individual forget-set samples change from the original to retrained models, uncovering patterns for effective unlearning.
    \item Building on these insights, we introduce a selective forgetting strategy that closely approximates the retrained model and mitigates catastrophic forgetting.
    \item Extensive experiments on image classification benchmarks demonstrate state-of-the-art ToW and MIA gap performance of PeriUn, validating its effectiveness.
\end{itemize}

\section{Problem Setup}
We consider the problem of machine unlearning in image classification \citep{zhao2024makesunlearninghard, fan2024salunempoweringmachineunlearning}. In particular, we focus on handling random instance removal requests to comply with user data deletion demands \citep{golatkar2021mixedprivacyforgettingdeepnetworks, ijcai2021p137, he2021deepobliviatepowerfulcharmerasing}.
Given a training dataset $\mathcal{D}_{\text{train}}$, test dataset $\mathcal{D}_{t}$, and an original model $\mathcal{M}_{o}$ trained on $\mathcal{D}_{\text{train}}$, a user may request to remove the influence of a specific subset $\mathcal{D}_f \subset \mathcal{D}_{\text{train}}$, referred to as the forget set.

\subsubsection{Approximate Unlearning.} The ideal way to fulfill this request is to retrain a model from scratch on the remaining data $\mathcal{D}_r = \mathcal{D}_{\text{train}} \setminus \mathcal{D}_f$, resulting in a retrained model $\mathcal{M}_{r}$. This process, referred to as exact unlearning, produces an oracle model for comparison.
However, retraining from scratch incurs computational costs equivalent to training $\mathcal{M}_{o}$, which is often prohibitively expensive in practice.
As a result, approximate unlearning methods aim to transform $\mathcal{M}_{o}$ into an unlearned model $\mathcal{M}_{u}$ without full retraining. These methods are given access to $\mathcal{M}_{o}$, the forget set $\mathcal{D}_f$, and the retain set $\mathcal{D}_r$, and seek to approximate the behavior of $\mathcal{M}_{r}$.

\subsubsection{Evaluation Metric.} To evaluate the quality of unlearning, we adopt the Tug-of-War (ToW) and MIA gap metric introduced by \citet{zhao2024makesunlearninghard}.
ToW evaluates how well $\mathcal{M}_{u}$ mimics the predictive behavior of $\mathcal{M}_{r}$. At the same time, the MIA gap captures the similarity in membership inference attack success rates, reflecting alignment in privacy behavior.

\begin{definition}[Tug-of-War]
Let $a^m_s$ denote the classification accuracy of model $\mathcal{M}_m$ on dataset $\mathcal{D}_s$. The ToW score between $\mathcal{M}_{u}$ and $\mathcal{M}_{r}$ is defined as:
\begin{equation}
\begin{aligned}
    &\text{ToW}(\mathcal{M}_r, \mathcal{M}_u, \mathcal{D}_f, \mathcal{D}_r, \mathcal{D}_t) \\
    & = (1 - |a^{r}_f - a^{u}_f|) \cdot 
           (1 - |a^{r}_r - a^{u}_r|) \cdot 
           (1 - |a^{r}_t - a^{u}_t|) \cdot 100.
\end{aligned}
\end{equation}
\end{definition}
\noindent A ToW score closer to 100 indicates a better approximation of the retrained model’s behavior across all data splits.

\begin{definition}[Membership Inference Attack score]
Given model \(\mathcal{M}\), membership inference attack (MIA) introduce a binary classifier using the \(\kappa\)-outputs (e.g., confidence) of \(\mathcal{M}\).
The classifier is trained to distinguish training-exposed (\(\mathcal{D}_r\)) from unexposed (\(\mathcal{D}_t\)) samples.
Denote the MIA score(success rate)  as 
\begin{equation}
    \operatorname{MIA}(\mathcal{M}, \mathcal{D}_f; \kappa).
\end{equation}
\end{definition}

\begin{definition}[Membership Inference Attack Gap]
The MIA gap between $\mathcal{M}_{r}$ and $\mathcal{M}_{u}$ is then defined as the absolute difference in their MIA success rates:
\begin{equation}
\begin{aligned}
    &\text{MIAgap}(\mathcal{M}_{r}, \mathcal{M}_{u}, \mathcal{D}_{f};\, \kappa) \\
    & = \big| \operatorname{MIA}(\mathcal{M}_{r}, \mathcal{D}_{f};\, \kappa) - \operatorname{MIA}(\mathcal{M}_{u}, \mathcal{D}_{f};\, \kappa) \big|.
\end{aligned}
\end{equation}
\end{definition}
\noindent A smaller MIA gap indicates that $\mathcal{M}_{u}$ closely approximates $\mathcal{M}_{r}$, reflecting similar privacy guarantees.

\noindent \textbf{Experimental Setup.}\enspace We evaluate unlearning performance on four dataset – architecture pairs. Specifically, we use CIFAR10, CIFAR100~\citep{krizhevsky09learningmultiple}, and TinyImageNet~\cite{le2015tiny} with ResNet18, ResNet50~\citep{he2015deepresiduallearningimage}, and VGG16-bn~\cite{simonyan2015deepconvolutionalnetworkslargescale} following \citet{zhao2024makesunlearninghard}. 
Each row in \Cref{tab:orig_model_perf} corresponds to \textit{Setup 1–4} and reports the accuracy of $\mathcal{M}_o$.
For statistical significance, we use three different fixed random initializations. 
Then, we generate and fix three random forget sets of size 3000.
We utilize an NVIDIA RTX 3090, an Intel Xeon 5218, and 128 GB of memory with Ubuntu 18.04.

All hyperparameters used to train the baseline models are listed in \Cref{tab:hyper1} and \Cref{tab:hyper2}. The implementation is based on PyTorch \citep{paszke2019pytorchimperativestylehighperformance}.

\begin{table}[t]
        \centering
        {\fontsize{9}{11}\selectfont
        \begin{tabular}{cc|cc}
            \hline
             & Dataset - Model    & Train          & Test           \\ \hline
            1 & CIFAR10 - ResNet18 & 99.46$\pm$0.11 & 92.31$\pm$0.42 \\
            2 & CIFAR100 - ResNet50 & 99.97$\pm$0.01 & 76.32$\pm$0.26 \\
            3 & TinyImagenet - ResNet18 & 99.98$\pm$0.00 & 65.19$\pm$0.35 \\
            4 & TinyImagenet - VGG16-bn & 99.98$\pm$0.00 & 60.40$\pm$0.59 \\ \hline
        \end{tabular}
        }
        \captionof{table}{Train/test classification accuracy of the original models $\mathcal{M}_o$ used in the unlearning experiments. The networks classify the training data with near-perfect accuracy.}
        \label{tab:orig_model_perf}
\end{table}

\section{Preliminary Analysis of the Retrained Model}
\label{sec:preanalysisretrain}
To address the first question, we analyze output differences between \(\mathcal{M}_o\) and \(\mathcal{M}_r\), especially on \(\mathcal{D}_f\), and examine how these results can be leveraged to improve unlearning.

\noindent \textbf{Observation 1.}\enspace 
We demonstrate that the output prediction of data subsets ($\mathcal{D}_r, \mathcal{D}_f, \mathcal{D}_t$) drawn from the same underlying distribution, split by i.i.d.\ sampling, can be separated based on whether the data were used during training or not. %

\noindent \textbf{Observation 2.}  \enspace
Building on the above observation and considering that \(\mathcal{D}_f\) is used for training in \(\mathcal{M}_o\) but not in \(\mathcal{M}_r\), we analyze what individual samples in \(\mathcal{D}_f\) change to exhibit distinct characteristics as seen and unseen in train.

\begin{figure}[ht]
	\centering
	\begin{subfigure}[b]{0.485\columnwidth}
		\centering
		\includegraphics[width=\linewidth]{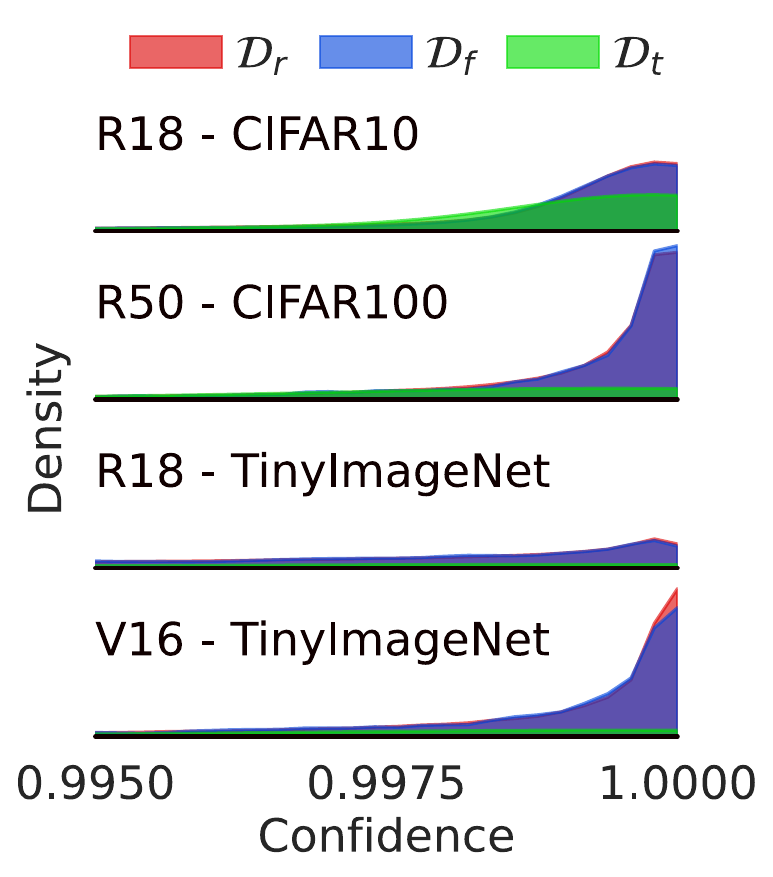}
		\caption{$\mathcal{M}_o$}
	\end{subfigure}
	\begin{subfigure}[b]{0.485\columnwidth}
		\centering
		\includegraphics[width=\linewidth]{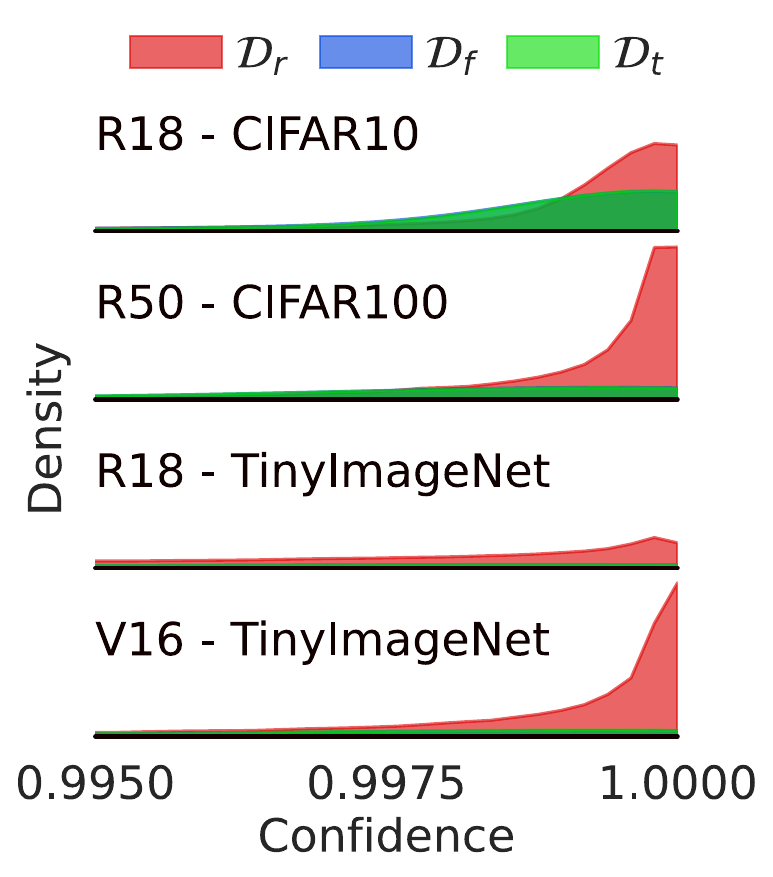}
		\caption{$\mathcal{M}_r$}
	\end{subfigure}
	\caption{
    Observation 1: Seen vs. Unseen confidence analysis. 
    Seen data refers to $(\mathcal{D}_r, \mathcal{D}_f)$ under $\mathcal{M}_o$, as well as $\mathcal{D}_r$ under $\mathcal{M}_r$, which are used in training, while all others are considered unseen. We observe that the model is overconfident in seen data, while exhibiting low confidence in unseen. Note that in (b), $\mathcal{D}_f$ and $\mathcal{D}_t$ overlap.}
	\label{fig:confidence-analysis}
\end{figure}

\subsection{Observation 1: Seen vs. Unseen}
We observe that the confidence distributions are distinguishable concerning whether \(\mathcal{D}_r\), \(\mathcal{D}_f\), or \(\mathcal{D}_t\) was used during training, and samples within each data subset share common internal characteristics.  
Note that we define confidence as the maximum softmax probability across all classes.
We measure the confidence density of \(\mathcal{M}_o\) and \(\mathcal{M}_r\) trained under four different setups and visualize the results of the distributions. In detail, we subsample each set to match the size of \(\lvert \mathcal{D}_f \rvert\) for a fair comparison and plot the histogram’s KDE.

Our experimental results in \Cref{fig:confidence-analysis} show that samples in the seen subsets tend to exhibit overconfidence, while those in the unseen set generally show underconfidence.
This observation is consistent with findings from prior studies \citep{ shokri2017membershipinferenceattacksmachine, %
datta2025topologyoutofdistributionexamplesdeep}.  
We also found consistent differences in accuracy between seen and unseen data, regardless of data subsets or random seed.
As shown in \Cref{tab:orig_model_perf} and \Cref{tab:comparision}, the average accuracy on seen datasets is always near 100\% within one percentage point. In comparison, accuracy differences among unseen datasets remain within one percentage point.  
These results confirm that the datasets \(\mathcal{D}_{r}\), \(\mathcal{D}_{f}\), and \(\mathcal{D}_t\), which are separated via i.i.d. sampling, can be divided into two groups based on their training exposure, i.e., seen vs. unseen, and that each group shares nearly identical accuracy and confidence distribution patterns. Additional results are in the appendix \emph{Confidence Distribution Results}.

\begin{figure}[p]
	\centering
	\begin{subfigure}[b]{0.9\columnwidth}
		\centering
		\includegraphics[width=\linewidth]{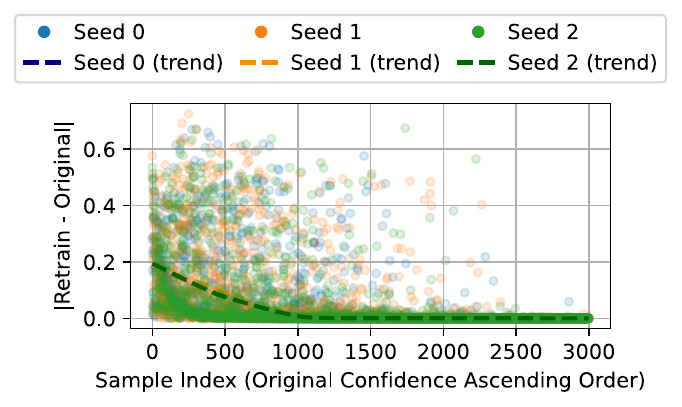}
		\caption{Confidence difference between $\mathcal{M}_o$ and $\mathcal{M}_r$ on $\mathcal{D}_f$}
		\label{fig:conf-diff}
	\end{subfigure}
	\begin{subfigure}[b]{0.9\columnwidth}
		\centering
		\includegraphics[width=\linewidth]{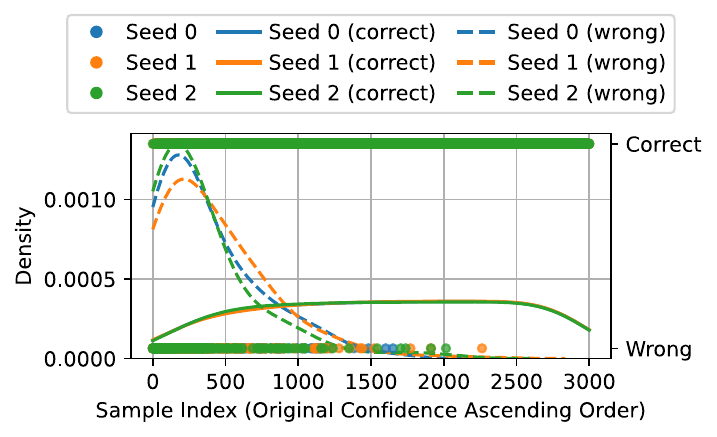}
		\caption{Correctness density of $\mathcal{M}_r$ on $\mathcal{D}_f$.}
		\label{fig:correctness}
	\end{subfigure}
	\caption{Discrepancy analysis on $\mathcal{D}_f$ in Setup 1. %
    Low-confidence samples exhibit greater confidence shifts and are the most misclassified samples in $\mathcal{M}_r$.}
	\label{fig:conf-diffandcorr}
\end{figure}

\begin{figure}[p]
	\centering
    \begin{subfigure}[b]{\columnwidth}
		\centering
		\includegraphics[width=0.5\linewidth]{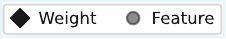}
	\end{subfigure}
	\begin{subfigure}[b]{0.485\columnwidth}
		\centering
		\includegraphics[width=\linewidth]{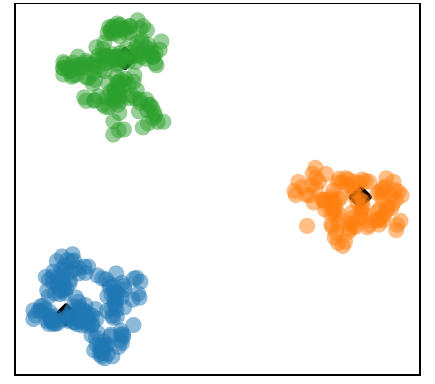}
		\caption{High confidence samples in $\mathcal{M}_o$ feature space.}
        \label{fig:main_tsne_a}
	\end{subfigure}
	\begin{subfigure}[b]{0.485\columnwidth}
		\centering
		\includegraphics[width=\linewidth]{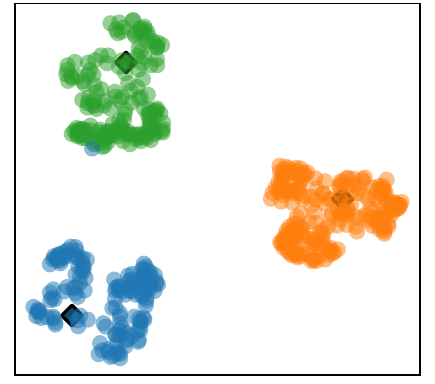}
		\caption{Low confidence samples in $\mathcal{M}_o$ feature space.}
        \label{fig:main_tsne_b}
	\end{subfigure}
	\begin{subfigure}[b]{0.485\columnwidth}
		\centering
		\includegraphics[width=\linewidth]{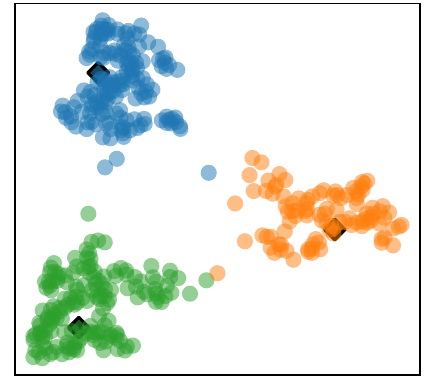}
		\caption{High confidence samples in $\mathcal{M}_r$ feature space.}
        \label{fig:main_tsne_c}
	\end{subfigure}
	\begin{subfigure}[b]{0.485\columnwidth}
		\centering
		\includegraphics[width=\linewidth]{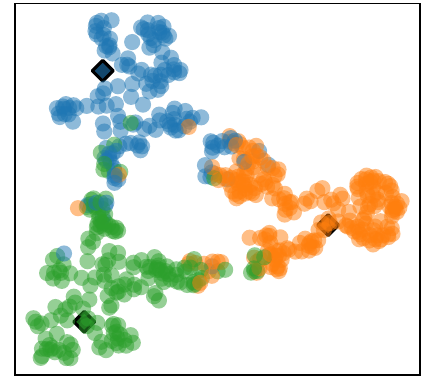}
		\caption{Low confidence samples $\mathcal{M}_r$ feature space.}
        \label{fig:main_tsne_d}
	\end{subfigure}
	\caption{T-SNE of $\mathcal{D}_f$ features from $\mathcal{M}_o$ and $\mathcal{M}_r$ in Setup 1. Samples are split by the median $\mathcal{M}_o$ confidence. High-confidence samples cluster near class weights; low-confidence ones scatter. At retraining, high-confidence samples stay clustered, while low ones blur decision boundaries.
    }
	\label{fig:tsne}
\end{figure}

\subsection{Observation 2: Discrepancy Analysis on Forget Set}
The forget dataset \(\mathcal{D}_f\) is seen by \(\mathcal{M}_o\) but unseen by \(\mathcal{M}_r\), leading \(\mathcal{M}_o\) to show overconfident, near-perfect accuracy, while \(\mathcal{M}_r\) has lower confidence and accuracy on \(\mathcal{D}_f\).
To understand what drives this difference at the level of individual samples, we perform an analysis to identify samples that contribute to the shift from seen to unseen behavior.

\noindent \textbf{Confidence Difference Analysis.}  \enspace
We measured the confidence of each sample in the forget set \(\mathcal{D}_f\) using both \(\mathcal{M}_o\) and \(\mathcal{M}_r\), then compared their differences.  
As in \Cref{fig:conf-diff}, samples were sorted in ascending order based on their confidence from \(\mathcal{M}_o\), and Locally Weighted Scatterplot Smoothing was applied to visualize the overall trend.  
High-confidence samples in \(\mathcal{M}_o\) showed little change and, thus, remained confident in \(\mathcal{M}_r\), while lower-confidence samples exhibited larger changes.
This suggests that less confident samples are more susceptible to retraining.
This result can be interpreted from the perspective of the Neural Collapse (NC) \citep{papyan2020prevalence}, where features align with the corresponding classifier weight, inducing overconfidence.
From this view, \textit{periphery} features that are farther from the class center, i.e., those with lower confidence, tend to show prediction changes in retraining.

\noindent \textbf{Correctness Change Analysis.}  \enspace
We evaluated the correctness of each sample in \(\mathcal{D}_f\) under \(\mathcal{M}_r\), then sorted the samples in ascending order based on confidence from \(\mathcal{M}_o.\) 
We applied Kernel Density Estimation to visualize the distributions of correctly and incorrectly predicted samples.
Note that, due to the interpolation regime \citep{gamba2023deepdoubledescentsmooth, block2025machineunlearningoverparameterization}, \(\mathcal{D}_f\) achieved near-perfect accuracy in \(\mathcal{M}_o\). Therefore, we interpret the incorrect samples in \(\mathcal{D}_f\) as those whose labels changed from correct to incorrect.
As shown in \Cref{fig:correctness}, samples with low confidence in \(\mathcal{M}_o\) tended to be misclassified by \(\mathcal{M}_r\), whereas correctly predicted samples were distributed evenly.

\noindent \textbf{Feature Change Analysis.}  \enspace
For qualitative analysis, we extracted features from the penultimate layer for \(\mathcal{M}_{o}\) and \(\mathcal{M}_{r}\).  
We performed T-SNE on samples split by the lower and upper 50\% confidence from \(\mathcal{M}_{o}\).
The results in \Cref{fig:tsne} show that samples with high confidence form tight clusters around the class weight, while low-confidence samples are more peripheral. 
Moreover, in $\mathcal{M}_r$, as low-confidence samples become more intermixed near class boundaries than high-confidence samples.
These results provide visual evidence that low-confidence \textit{periphery} samples undergo greater changes in features and predictions at retraining.

\section{Discussion} We identified low-confident \textit{peripheral} samples as the primary drivers of change during retraining and thus interpretable as `` forgotten.''
This trend was consistent across setups.

\section{Method}

\begin{figure*}[t]
	\centering
	\begin{subfigure}[b]{0.32\textwidth}
		\centering
		\includegraphics[width=\linewidth]{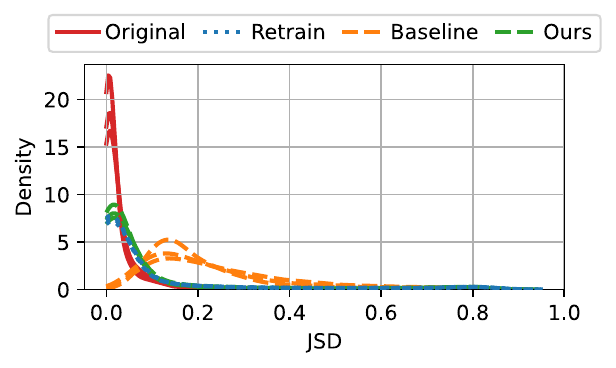}
		\caption{Forget Set}
	\end{subfigure}
	\begin{subfigure}[b]{0.32\textwidth}
		\centering
		\includegraphics[width=\linewidth]{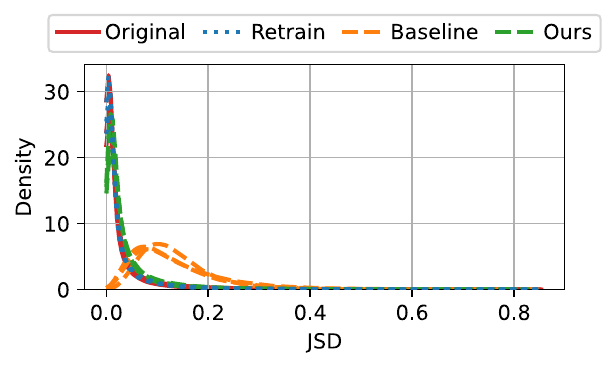}
		\caption{Retain Set}
	\end{subfigure}
	\begin{subfigure}[b]{0.32\textwidth}
		\centering
		\includegraphics[width=\linewidth]{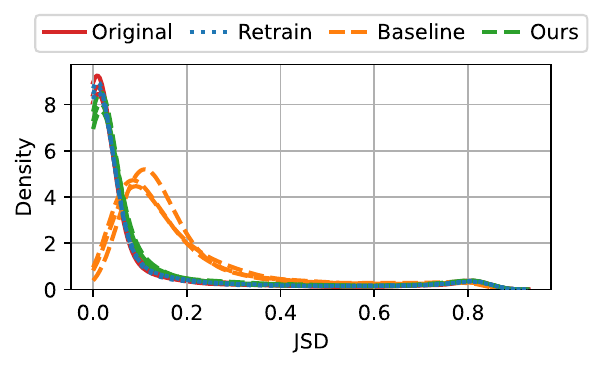}
		\caption{Test Set}
	\end{subfigure}
	\caption{Jenson-Shannon distance distribution between one-hot label vectors and softmax outputs in CIFAR10 / ResNet18 (Setup 1). Our PeriUn alleviates catastrophic forgetting and better approximates the retrain model compared to the SU baseline. We visualize the distribution using the first unlearn seed and all three init seeds, overlaid in the same color.}
    \label{fig:damagelessthreecol}
\end{figure*}

\begin{sidewaysfigure}[p]
  \centering

  \begin{subfigure}{0.23\textwidth}
    \centering
    \includegraphics[width=\linewidth]{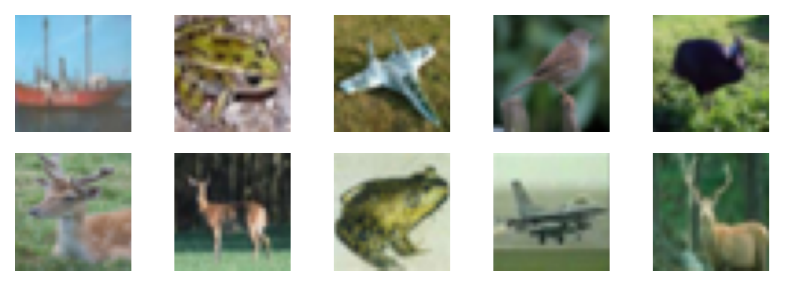}
  \end{subfigure}
  \hfill
  \begin{subfigure}{0.23\textwidth}
    \centering
    \includegraphics[width=\linewidth]{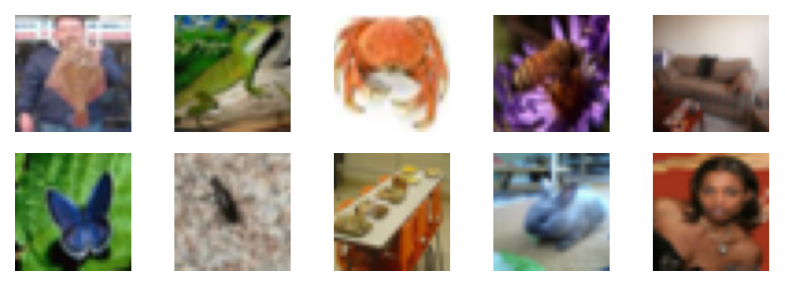}
  \end{subfigure}
  \hfill
  \begin{subfigure}{0.23\textwidth}
    \centering
    \includegraphics[width=\linewidth]{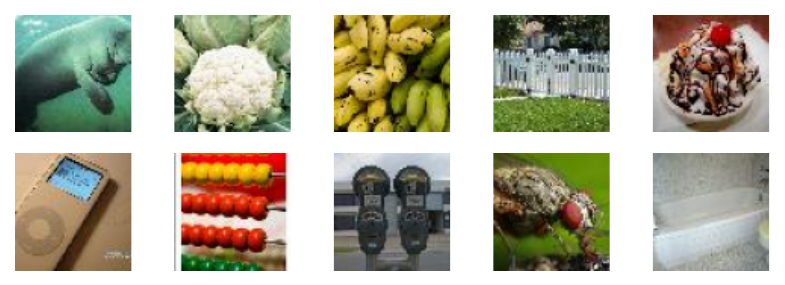}
  \end{subfigure}
  \hfill
  \begin{subfigure}{0.23\textwidth}
    \centering
    \includegraphics[width=\linewidth]{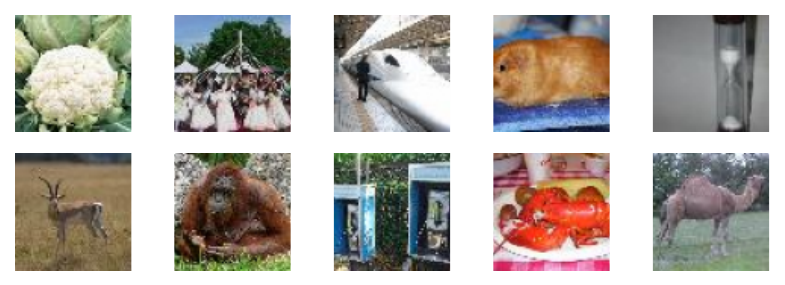}
  \end{subfigure}

  \begin{subfigure}{0.23\textwidth}
    \centering
    \includegraphics[width=\linewidth]{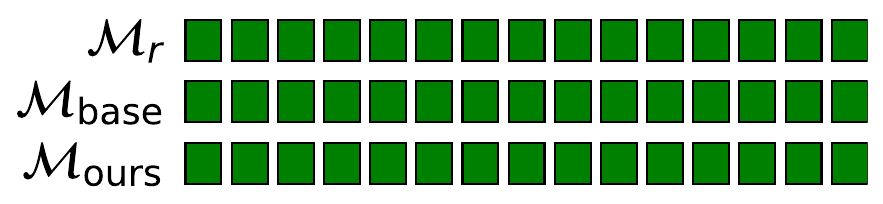}
  \end{subfigure}
  \hfill
  \begin{subfigure}{0.23\textwidth}
    \centering
    \includegraphics[width=\linewidth]{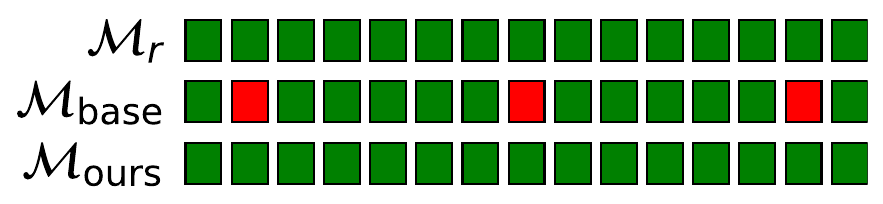}
  \end{subfigure}
  \hfill
  \begin{subfigure}{0.23\textwidth}
    \centering
    \includegraphics[width=\linewidth]{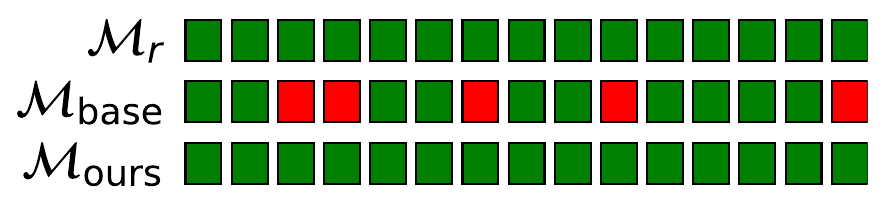}
  \end{subfigure}
  \hfill
  \begin{subfigure}{0.23\textwidth}
    \centering
    \includegraphics[width=\linewidth]{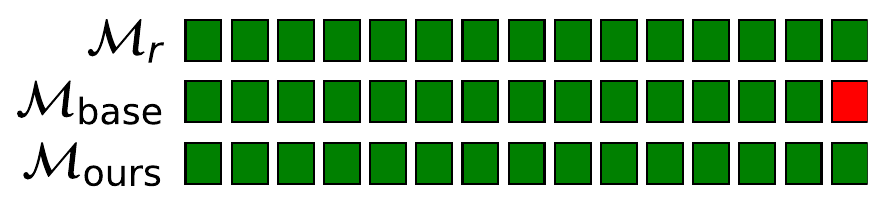}
  \end{subfigure}

\begin{subfigure}{0.23\textwidth}
          \centering
          \includegraphics[width=\linewidth]{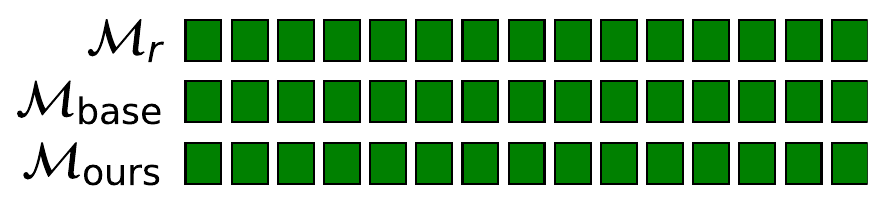}
          \caption{Setup 1}
        \end{subfigure}
        \hfill
        \begin{subfigure}{0.23\textwidth}
          \centering
          \includegraphics[width=\linewidth]{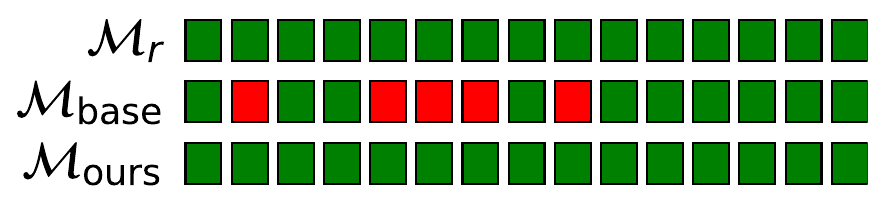}
          \caption{Setup 2}
        \end{subfigure}
        \hfill
        \begin{subfigure}{0.23\textwidth}
          \centering
          \includegraphics[width=\linewidth]{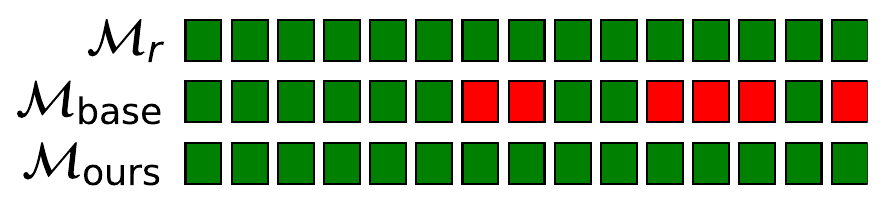}
          \caption{Setup 3}
        \end{subfigure}
        \hfill
        \begin{subfigure}{0.23\textwidth}
          \centering
          \includegraphics[width=\linewidth]{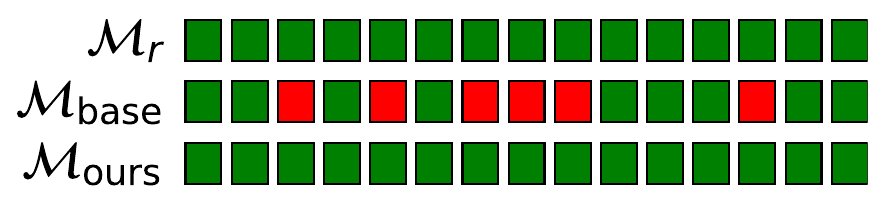}
          \caption{Setup 4}
        \end{subfigure}
        
  \caption{Qualitative comparison between PeriUn and Baseline (SU and RL). (Above) Top 10 most confident samples in $\mathcal{M}_f$ selected, mostly visually normal. Images are ordered from left to right, top to bottom, in descending order of confidence. (Mid-SU, Bottom-RL) The top 15 highest-confidence samples are highlighted in red for those that were originally correct but later changed to incorrect (i.e., deletion) by each model. Retrain and Periun tend to preserve high-confidence samples, while Baseline deletes all requested samples, including high-confidence ones that do not need to be removed, which suggests catastrophic forgetting.
}
  \label{fig:random_saliency_4x2}
\end{sidewaysfigure}

Building on our analysis that \textit{periphery} samples contribute significantly to changes caused by retraining, and motivated by the concept of Local Elasticity \cref{chp:le}, we propose a simple principle to improve approximate unlearning: \emph{unlearn only uncertain}.
Local Elasticity suggests that unlearning core, highly confident samples can substantially disrupt nearby, already collapsed samples, whereas peripheral samples near decision boundaries have less impact due to having fewer neighboring samples.
By selectively unlearning these peripheral samples, we hypothesize that the core samples of the forget set $\mathcal{D}_f$ are preserved, which remain largely unchanged in retraining, thereby preventing catastrophic forgetting and more closely approximating the retrained model $\mathcal{M}_r$.
Based on this insight, we introduce \textbf{Peri}pheral \textbf{Un}learning (\textbf{PeriUn}) (see \Cref{fig:main_method}), a selective strategy that targets only the low-confidence, peripheral subset of $\mathcal{D}_f$.

PeriUn is described in \Cref{alg:main} and \Cref{lst:lowconf-forget} presents the pseudocode. Given an original model \(\mathcal{M}_o\), a forget set \(\mathcal{D}_{f} = (X_{f}, Y_{f})\), and a selection ratio \(\alpha \in (0,1)\), 
PeriUn constructs a new forget set by selecting the least confident samples in \(\mathcal{D}_{f}\).  
Specifically, for each input \(x_i \in X_f\), the model outputs a probability vector $p_i \leftarrow \mathcal{M}_{o}(x_i)$, and the confidence score is computed as \(c_i \leftarrow \max_j p_{ij}\).
We then compute the threshold \(\tau\) as the \(\alpha\)-quantile of these confidence scores.  
Samples with confidence \(c_i \leq \tau\), i.e., confidence lower than or equal to this threshold \(\tau\), are selected to form the new forget set \(\mathcal{D}^{\text{new}}_{f}\).

\begin{algorithm} [ht]
  \caption{Selecting low confident samples in \(\mathcal{D}_{f}\)}
   \label{alg:main}
     \textbf{Input 1}: Original model \(\mathcal{M}_{o}\) \\
     \textbf{Input 2}: Forget set \(\mathcal{D}_{f} = (X_{f}, Y_{f})\) \\
     \textbf{Parameter}: Number of classes \(K\), Selection ratio \(\alpha\) \\
     \textbf{Output}: New forget set \(\mathcal{D}^{new}_{f}\)
  \begin{algorithmic}[1]
    \State Compute probabilities \[p \gets \mathcal{M}_{o}(X_{f}) \in \mathbb{R}^{|\mathcal{D}_{f}| \times K}.\]
    \State Let confidence $c \in \mathbb{R}^{\lvert \mathcal{D}_{f} \rvert}$ where $c_i \gets \max_j p_{ij}$
    \State Determine threshold \(\tau \gets \text{Quantile}_\alpha(c)\).
    \State Select indices \(I = \{ i \mid c_i \leq \tau \}\).
    \State Extract truncated forget set \(\mathcal{D}^{new}_{f} = \mathcal{D}_{f}[I]\).
    \State \textbf{return} \(\mathcal{D}^{new}_{f}\)
  \end{algorithmic}
\end{algorithm}

\section{Experiments}
Our experiments aim to assess whether PeriUn effectively mimics retraining behavior and improves unlearning performance, thereby addressing our second research question. 
To this end, we pursue the following objectives.

\begin{itemize}
    \item Analyze whether PeriUn produces softmax predictions that more closely resemble those of the retrained model.
    \item Evaluate whether PeriUn enhances existing methods in terms of generalization and privacy performance.
    \item Investigate the impact of the selection ratio $\alpha$.
    \item Assess the compatibility of PeriUn on various baselines.
\end{itemize}

\subsubsection{Hyperparameter.}
We share hyperparameter search procedures and values in Appendix Hyperparameter Information.

\begin{sidewaystable}[p]
	\centering
	{\fontsize{9}{11}\selectfont
		\begin{tabular}{l|cccc|cccc}
			\hline
			  Setup         & \multicolumn{4}{c}{1 - CIFAR10 / ResNet18}      & \multicolumn{4}{c}{2 - CIFAR100 / ResNet50}                                                                                                                                      \\
			           & Forget                                                        & Retain                                                        & Test           & ToW                        & Forget          & Retain          & Test            & ToW                        \\
			Retrain    & 92.55$\pm$0.43                                                & 99.55$\pm$0.11                                                & 92.13$\pm$0.31 &                            & 76.15$\pm$0.98  & 99.97$\pm$0.00  & 76.01$\pm$0.67  &                            \\
			FT         & 95.93$\pm$0.51                                                & 98.51$\pm$0.37                                                & 90.62$\pm$0.49 & 94.18$\pm$0.84             & 74.79$\pm$1.93  & 87.67$\pm$1.41  & 64.86$\pm$1.06  & 76.37$\pm$3.05             \\
			FT+L1      & 95.06$\pm$0.54                                                & 97.90$\pm$0.25                                                & 90.16$\pm$0.41 & 94.00$\pm$0.63             & 99.98$\pm$0.02  & 99.97$\pm$0.00  & 76.18$\pm$0.29  & 75.59$\pm$0.99             \\
			GA         & 99.47$\pm$0.17                                                & 99.46$\pm$0.10                                                & 92.21$\pm$0.29 & 92.60$\pm$0.68             & 99.92$\pm$0.05  & 99.97$\pm$0.00  & 76.19$\pm$0.34  & 75.69$\pm$0.96             \\
			GAGD       & 94.62$\pm$0.58                                                & 99.40$\pm$0.07                                                & 91.52$\pm$0.27 & \underline{97.12$\pm$0.79} & 79.32$\pm$2.60  & 99.04$\pm$0.17  & 70.73$\pm$0.44  & 90.73$\pm$1.67             \\
			RL         & 80.64$\pm$2.01                                                & 98.21$\pm$0.38                                                & 89.70$\pm$0.66 & 84.82$\pm$2.87             & 48.70$\pm$1.20  & 91.88$\pm$1.24  & 64.95$\pm$0.89  & 59.33$\pm$2.40             \\
			SU      & 94.36$\pm$2.12                                                & 99.42$\pm$0.17                                                & 91.46$\pm$0.56 & 96.77$\pm$1.63             & 73.20$\pm$3.13  & 99.95$\pm$0.01  & 73.90$\pm$0.40  & \underline{94.58$\pm$2.49} \\
			SU+ours & 93.92$\pm$0.70                                                & 99.60$\pm$0.10                                                & 91.60$\pm$0.31 & \textbf{97.92$\pm$0.83}    & 76.22$\pm$0.74  & 99.94$\pm$0.01  & 74.62$\pm$0.29  & \textbf{97.78$\pm$0.89}    \\ \hline
		Setup	           & \multicolumn{4}{c}{3 - TinyImagenet / ResNet18} & \multicolumn{4}{c}{4 - TinyImagenet / VGG16-bn}                                                                                                                                  \\
			           & Forget                                                        & Retain                                                        & Test           & ToW                        & Forget          & Retain          & Test            & ToW                        \\
			Retrain    & 64.21$\pm$1.14                                                & 99.98$\pm$0.00                                                & 64.49$\pm$0.34 &                            & 59.90$\pm$1.27  & 99.98$\pm$0.00  & 60.28$\pm$0.39  &                            \\
			FT         & 81.09$\pm$1.52                                                & 96.57$\pm$0.75                                                & 58.00$\pm$0.96 & 75.06$\pm$0.88             & 71.67$\pm$2.21  & 82.66$\pm$2.30  & 49.04$\pm$1.57  & 64.70$\pm$1.38             \\
			FT+L1      & 68.79$\pm$0.90                                                & 90.21$\pm$1.59                                                & 55.79$\pm$0.79 & 78.61$\pm$1.41             & 68.20$\pm$1.08  & 85.96$\pm$1.52  & 50.98$\pm$0.69  & 71.49$\pm$1.03             \\
			GA         & 99.88$\pm$0.07                                                & 99.98$\pm$0.01                                                & 64.48$\pm$0.24 & 64.14$\pm$1.12             & 97.58$\pm$3.54  & 98.58$\pm$3.14  & 57.83$\pm$2.59  & 59.79$\pm$1.21             \\
			GAGD       & 60.22$\pm$2.14                                                & 99.44$\pm$1.07                                                & 60.26$\pm$0.65 & \underline{91.45$\pm$1.94} & 57.74$\pm$16.81 & 87.94$\pm$24.81 & 45.75$\pm$11.96 & 73.48$\pm$25.23            \\
			RL         & 31.99$\pm$1.32                                                & 87.06$\pm$1.11                                                & 52.86$\pm$0.80 & 52.18$\pm$1.93             & 29.63$\pm$1.28  & 86.19$\pm$1.69  & 49.25$\pm$1.12  & 53.51$\pm$2.52             \\
			SU      & 55.41$\pm$1.23                                                & 99.97$\pm$0.01                                                & 62.51$\pm$0.43 & 89.39$\pm$1.53             & 35.64$\pm$1.96  & 99.97$\pm$0.00  & 58.00$\pm$0.32  & \underline{74.01$\pm$1.64} \\
			SU+ours & 64.08$\pm$0.86                                                & 99.97$\pm$0.01                                                & 63.27$\pm$0.27 & \textbf{97.55$\pm$0.68}    & 62.94$\pm$0.80  & 99.98$\pm$0.00  & 59.34$\pm$0.30  & \textbf{96.05$\pm$1.26}    \\ \hline
		\end{tabular}
	}
	\caption{Comparison with existing methods. Forget, retain, and test accuracies, along with ToW scores, are reported across four setups. Applying our method to SU improves performance in all cases.}
    \label{tab:comparision}
\end{sidewaystable}

\subsubsection{Understanding the Effect of PeriUn.} 
\label{subsec:periun_understand}
We claim that PeriUn better approximates the retrained model than baselines, while preventing catastrophic forgetting that would overly alter the output. %
To verify this, we use RL and SU, which directly manipulate features and integrate well with \textbf{PeriUn}, and conduct quantitative and qualitative analyses.

To quantitatively analyze the prediction behavior, we measure the Jensen-Shannon distance (JSD) distributions between one-hot labels and the softmax outputs from \(\mathcal{D}_f\), \(\mathcal{D}_r\), and \(\mathcal{D}_t\) to compare \(\mathcal{M}_o\), \(\mathcal{M}_r\), baseline, and baseline+PeriUn.
\Cref{fig:damagelessthreecol} presents the results for CIFAR10 and ResNet18 (Setup 1) on SU.
The results indicate that baseline+PeriUn yields output distributions consistently closer to $\mathcal{M}_r$ than the baseline.
Moreover, the baseline exhibits higher JSD after unlearning, reflecting lower confidence in the correct class and weaker convergence toward Neural Collapse, which suggests more severe catastrophic forgetting.
These suggest that, unlike baseline methods that indiscriminately modify all forget set samples and cause redundant damage, our method selectively unlearns, more closely mimicking retraining without catastrophic forgetting.

For qualitative analysis, we confirmed in \Cref{fig:random_saliency_4x2} that PeriUn imitates the correctness behavior of the retrained model, which preserves high-confidence ones.
Visual inspection showed the top 10 highest-confidence \(\mathcal{D}_f\) samples of \(\mathcal{M}_o\) are regular and recognizable images likely classifiable and indeed remain correct without inclusion in retraining.
Furthermore, an analysis of the top 15 high-confidence samples that changed from correct to incorrect predictions reveals that both the retrained model and PeriUn successfully preserved them, unlike the baseline. This indicates that the baseline removes unnecessary samples to be erased according to retraining, whereas PeriUn effectively replicates the behavior of retrained model. Additional results for this section are in the appendix under \emph{Comparison with Baseline}.

\subsubsection{Comparison with the State-of-the-art Baselines.} 
As shown in \Cref{tab:comparision}, we observed consistent improvements in ToW performance when applying PeriUn to SU, the state-of-the-art unlearning approach based on Random Label.
Our approach, SU$+$PeriUn, outperforms the best ToW scores of all existing baselines across all experimental setups.
Moreover, compared to the best-performing baseline in each case, our method achieves average ToW improvements of 0.8 points on CIFAR-10 with ResNet18, 3.2 points on CIFAR-100 with ResNet50, 6.1 points on TinyImageNet with ResNet18, and 22.04 points on TinyImageNet with VGG16-bn.
These results indicate that PeriUn achieves an ToW score of 96 across all setups, demonstrating its ability to mimic the performance of the retrained model closely.

\begin{table}[ht]
	\centering
	{\fontsize{9}{11}\selectfont
		\begin{tabular}{cc|cc}
			\hline
			\multicolumn{2}{c|}{Setup} & 1 - C10 / Res18      & 2 - C100 / Res50                                                           \\ \hline
			\multirow{5}{*}{$\alpha$}    & 0.1          & \textbf{97.92$\pm$0.83 (+1.14)} & 84.14$\pm$0.59 (-10.44)          \\
			                             & 0.3          & 97.56$\pm$1.69 (+0.79)          & \textbf{97.78$\pm$0.89 (+3.20)}  \\
			                             & 0.5          & 97.06$\pm$1.31 (+0.29)          & 97.12$\pm$1.48 (+2.54)           \\
			                             & 0.7          & 96.95$\pm$1.74 (+0.18)          & 94.09$\pm$3.22 (-0.48)           \\
			                             & 1.0          & 96.77$\pm$1.63 (Base)           & 94.58$\pm$2.49 (Base)            \\ \hline
			\multicolumn{2}{c|}{Setup} & 3 - TinyIn / Res18 & 4 - TinyIn / VGG16                                                       \\ \hline
			\multirow{5}{*}{$\alpha$}    & 0.1          & 80.59$\pm$0.90 (-8.80)          & 76.62$\pm$1.09 (+2.62)           \\
			                             & 0.3          & 89.12$\pm$1.01 (-0.27)          & 89.00$\pm$1.40 (+15.00)          \\
			                             & 0.5          & \textbf{97.55$\pm$0.68 (+8.16)} & \textbf{96.05$\pm$1.26 (+22.04)} \\
			                             & 0.7          & 96.41$\pm$1.20 (+7.01)          & 89.17$\pm$1.30 (+15.17)          \\
			                             & 1.0          & 89.39$\pm$1.53 (Base)           & 74.01$\pm$1.64 (Base)            \\ \hline
		\end{tabular}
	}
	\caption{ToW measure across different selection ratios. As the ratio decreases from 1.0, performance initially increases and then decreases, exhibiting an inverted U-shaped trend.}
    \label{tab:alpha_abla}
\end{table}

\subsubsection{Effect of Selection Ratio.} 
We conduct an ablation study on the selection ratio $\alpha$.
Since high-confidence samples often remain correctly predicted after retraining, excluding them may preserve key information and improve similarity to $\mathcal{M}_r$.
Conversely, excluding too many samples can hinder unlearning.
We thus expect an inverted U-shaped trend with respect to the selection ratio \(\alpha\), where performance improves up to a certain point and then declines.
This supports the notion that our periphery-based selection is an adjustable algorithm that corresponds to our hypothesis.

To test this, under the SU$+$PeriUn setting, we varied the selection ratio $\alpha \in \{0.1, 0.3, 0.5, 0.7, 1.0\}$ and measured ToW as in \Cref{tab:alpha_abla}.
Across all setups, we observed an inverted U-shape trend in performance with respect to the selection ratio.
It validates that excluding high-confidence samples up to a certain level can contribute positively to performance.
This provides empirical support for the design rationale of PeriUn. 
While a slight performance drop was observed at $\alpha = 0.7$ in the CIFAR100 / ResNet50 (Setup 2), it was not statistically significant (paired $t$-test, $p = 0.35$).

\begin{table}[t]
\centering
{\fontsize{9}{11}\selectfont
\begin{tabular}{l|cc|cc} \hline
          \multicolumn{1}{c|}{Setup} & \multicolumn{2}{c}{1 - C10 / Res18}      & \multicolumn{2}{c}{2 - C100 / Res50 }  \\ \hline
           & \multicolumn{1}{c}{MIA}      & \multicolumn{1}{c}{Gap}    & \multicolumn{1}{c}{MIA}     & \multicolumn{1}{c}{Gap}     \\
Retrain    & 14.75$\pm$0.61               & \multicolumn{1}{l}{}           & 46.07$\pm$1.23              & \multicolumn{1}{l}{}            \\
FT         & 9.73$\pm$1.02                & 5.02                           & 30.99$\pm$1.81              & 15.09                           \\
FT+L1      & 10.88$\pm$0.80               & \underline{ 3.87}                     & 1.53$\pm$0.21               & 44.54                           \\
GAGD       & 9.50$\pm$0.83                & 5.25                           & 35.45$\pm$3.76              & \textbf{10.62}                  \\
GA         & 3.74$\pm$0.74                & 11.01                          & 1.76$\pm$0.19               & 44.31                           \\
RL         & 47.62$\pm$4.42               & 32.87                          & 73.69$\pm$1.29              & 27.61                           \\
SU      & 23.28$\pm$6.07               & 8.53                           & 91.79$\pm$1.09              & 45.71                           \\
SU+ours & 12.02$\pm$1.23               & \textbf{2.73}                  & 33.84$\pm$0.40              & \underline{ 12.24}                     \\ \hline
           \multicolumn{1}{c|}{Setup} & \multicolumn{2}{c}{3 - TinyIn / Res18}      & \multicolumn{2}{c}{4 - TinyIn / VGG16}     \\ \hline
           & \multicolumn{1}{c}{MIA}      & \multicolumn{1}{c}{Gap}    & \multicolumn{1}{c}{MIA}     & \multicolumn{1}{c}{Gap}     \\
Retrain    & 63.24$\pm$1.10               & \multicolumn{1}{l}{}           & 61.37$\pm$1.14              & \multicolumn{1}{l}{}            \\
FT         & 31.31$\pm$1.56               & 31.93                          & 29.04$\pm$1.58              & 32.33                           \\
FT+L1      & 37.74$\pm$0.99               & 25.50                          & 33.73$\pm$0.99              & 27.64                           \\
GAGD       & 56.44$\pm$3.67               & \textbf{6.79}                  & 48.56$\pm$11.95             & \underline{ 12.81}                     \\
GA         & 4.71$\pm$0.47                & 58.53                          & 6.84$\pm$4.26               & 54.53                           \\
RL         & 76.84$\pm$1.50               & 13.60                          & 78.03$\pm$1.28              & 16.66                           \\
SU      & 96.42$\pm$0.45               & 33.18                          & 81.73$\pm$0.96              & 20.36                           \\
SU+ours & 50.90$\pm$0.30               & \underline{ 12.34}                    & 49.75$\pm$0.14              & \textbf{11.62}  \\ \hline                
\end{tabular}
}
\caption{Confidence-based MIA gap. Our SU$+$PeriUn achieves comparable or superior performance to existing methods and significantly improves the MIA gap of SU.}
\label{tab:mia_conf}
\end{table}

\subsubsection{Method Evaluation Based on MIA Gap.} 
To evaluate whether our method not only improves ToW but also better approximates the privacy behavior of the retrained model, we measure MIA accuracy for each method and compute the gap to the retrained model, quantifying how closely each method mimics privacy behavior.
Following \citet{zhao2024makesunlearninghard, jia2024modelsparsitysimplifymachine}, we primarily focus on confidence-based MIA. Additionally, we evaluate MIA performance using two further metrics, output probability and entropy, to provide a more comprehensive analysis. Results for these additional metrics are reported in the appendix \emph{MIA Results}.

As shown in \Cref{tab:mia_conf}, SU$+$PeriUn significantly reduces the confidence-based MIA gap compared to SU, suggesting improved alignment with the privacy characteristics of the retrain model.
This highlights that SU in itself is vulnerable in privacy despite its strong ToW performance.
In contrast, our method enhances both utility and privacy, demonstrating better alignment with the retrain model.
Notably, SU$+$PeriUn achieves the best MIA gap in CIFAR10-ResNet18 and TinyImagenet-ResNet18 (Setups 1 and 3), and ranks second-best in the remaining cases.
These results indicate that our approach provides a favorable trade-off between utility and privacy guarantees in unlearning.

More results for membership inference attacks (MIA) based on output probability and entropy, as shown in \Cref{tab:mia_prob} and \Cref{tab:mia_entr}, respectively.
Consistent with the analysis of \Cref{tab:mia_conf}, our method significantly improves the MIA gap of SU.
Furthermore, it achieves performance comparable to or better than that of all other baselines evaluated.

\begin{table}[t]
	\centering
	{\fontsize{9}{11}\selectfont
		\begin{tabular}{l|ll} \hline
			\multicolumn{1}{c|}{Setup} & \multicolumn{1}{c}{1 - C10 / Res18}      & \multicolumn{1}{c}{2 - C100 / Res50 }     \\ \hline
			GAGD                         & 97.12$\pm$0.79                   & 90.73$\pm$1.67                   \\
			GAGD+ours                    & 96.64$\pm$0.75 (-0.48)           & \textbf{93.00$\pm$1.55 (+2.27)}  \\
			GA                           & 92.60$\pm$0.68                   & 75.69$\pm$0.96                   \\
			GA+ours                      & 92.77$\pm$0.65 (+0.17)           & 75.73$\pm$0.89 (+0.04)           \\
			RL                           & 84.82$\pm$2.87                   & 59.33$\pm$2.40                   \\
			RL+ours                      & \textbf{97.76$\pm$0.43 (+12.94)}  & \textbf{95.65$\pm$1.46 (+36.32)} \\ \hline
			\multicolumn{1}{c|}{Setup} & \multicolumn{1}{c}{3 - TinyIn / Res18} & \multicolumn{1}{c}{4 - TinyIn / VGG16} \\ \hline
			GAGD                         & 91.45$\pm$1.94                   & 73.48$\pm$25.23                  \\
			GAGD+ours                    & \textbf{93.07$\pm$1.71 (+1.62)}  & \textbf{76.78$\pm$8.83 (+3.30)}  \\
			GA                           & 64.14$\pm$1.12                   & 59.79$\pm$1.21                   \\
			GA+ours                      & 64.11$\pm$1.10 (-0.03)           & 59.91$\pm$1.35 (+0.12)           \\
			RL                           & 52.18$\pm$1.93                   & 53.51$\pm$2.52                   \\
			RL+ours                      & \textbf{86.90$\pm$1.88 (+34.72)} & \textbf{79.99$\pm$1.91 (+26.48)} \\ \hline
		\end{tabular}
	}
    \caption{Our method was applied to GAGD, GA, and RL.
    Notable improvements are observed in RL, the base of SU.} %
    \label{tab:otherpours} 
\end{table}

\subsubsection{Execution Time Analysis}
\Cref{tab:time} reports the additional computational time required to apply the PeriUn across different setups.
For comparison, we also report the time for a single epoch of SOTA unlearning methods, SU and GAGD.
PeriUn requires less than 5 seconds in all cases before unlearning.
Contrarily, even a single epoch of baseline takes longer, ranging from 10 to over 130 seconds, depending on the setup.
Considering that unlearning requires 5 to 10 epochs, the additional time incurred by PeriUn is negligible.
This demonstrates PeriUn achieves its goal without compromising time efficiency.

\subsubsection{Applying PeriUn to Other Baselines.} 
We applied our method to RL, GA, and GAGD models, all of which utilize the forget set $\mathcal{D}_f$.
In \Cref{tab:otherpours}, RL exhibited a significant performance improvement similar to SalUn, with a notable ToW gain of 36.32 points on Setup 2.
GAGD showed performance improvements in most settings.
We attribute the effectiveness of PeriUn on RL and SU, where samples in $\mathcal{D}_f$ are intentionally reassigned to incorrect classes.
By discarding non-peripheral samples, PeriUn reduces over-deletion and helps RL and SU better mimic the behavior of a retraining.
In contrast, GA and GAGD apply negative gradients that perturb the entire feature space. This disruptive nature likely undermines the benefits of PeriUn, as selective removal of peripheral samples becomes less meaningful.

\section{Discussion}
Our work introduces PeriUn, a method motivated by retrained model analysis \cref{sec:preanalysisretrain}, Local Elasticity \cref{chp:le}, memorization, and coreset. Through this approach, we address two key research questions.
First, we observe that the original and retrained models differ on the forget set, and attribute these differences primarily to peripheral samples.
Second, we propose PeriUn, which improves unlearning while reducing unintended damage.

Moreover, our observation that samples altered to incorrect predictions tend to be low-confidence peripheral samples offers a practical connection to memorization.
Prior work has shown a correlation between average confidence across training and memorization \citep{jiang2021char}, and leveraged average confidence as a proxy \citep{zhao2024makesunlearninghard}.
In contrast, we find that the relative ranking of post-training confidence alone is sufficient to identify such vulnerable samples, without requiring per-epoch tracking.
This significantly reduces computational overhead and offers a direct bridge between memorization and unlearning.

Lastly, we show that unlearning a carefully selected subset is sufficient to approximate retraining and even improves performance across all metrics.
The performance of PeriUn validates our hypothesis that a coreset-like subset exists in unlearning and that removing it selectively is beneficial, a notion we explore here for the first time.

\section{Conclusion}
\textbf{PeriUn} presents a novel yet simple unlearning approach that mimics retraining based on empirical analyses.
This work advances unlearning by introducing a selective strategy, which balances privacy and performance more effectively than indiscriminate forgetting.
Our findings highlight a promising direction that leverages feature space properties for effective and selective forgetting.

\section{Further Work}
As supported by our qualitative and quantitative analysis, avoiding unnecessary deletions mitigates catastrophic forgetting.
We hypothesize that the effectiveness of \textbf{PeriUn} in preventing catastrophic forgetting stems from its ability to reduce feature space distortion and limit the propagation of such damage across dispersed regions where forget set samples exist.
Recent studies have shown that the forget and retain sets are often inseparable in the feature space \citep{jeung2025duskunlearnsharedknowledge}, and that high entanglement between these sets makes unlearning particularly challenging \citep{zhao2024makesunlearninghard}.
Based on these findings, indiscriminate removal of samples is likely to affect not only the forget set but also neighboring retain samples, potentially causing widespread degradation across multiple regions of the feature space.

\chapter{Conclusion}
\label{chp:conclusion}

\section{Discussion}
\paragraph{Answer 1: Can the features formed during neural network training be analyzed theoretically beyond the black-box perspective?}
In this study, we considered a two-layer neural network (\cref{chp:featuredecomp}) and proposed a polynomial form \cref{def_fl} for the features obtained after a single gradient step, which is both deterministic and amenable to expectation-based analysis due to Isserlis's theorem \cite{isserlis18ona, vignat2011a-generalized-i}.
This formulation provides a representation that allows the learned features to be analyzed from a white-box perspective.
Despite the simplicity of this setting, the proposed representation was sufficient to explain several phenomena observed in feature learning. Moreover, this polynomial form closely resembles the results derived from feature learning theories based on regression problems under generalized data assumptions and lemmas \cref{app_chp_hermite} and \cref{app_sec_trun_subg}, suggesting the potential to unify theoretical understandings of neural networks across classification and regression tasks. Beyond the scope of this work, the proposed representation may also serve as a foundation for explaining and extending a wide range of feature analysis theories.

\paragraph{Answer 2: Based on such analysis, can we explain the generalization properties for unseen data?}
In \cref{chp:clustertheory}, we analyzed the generalization properties on unseen data based on the polynomial feature model introduced in \cref{def_fl}. Specifically, we characterized the conditions under which unseen samples from the same class form cohesive clusters in terms of inner products, while remaining separable from samples of other classes.
Our analysis shows that meaningful semantic clustering emerges when the inner product between the training data statistics and the mean of the input data is large (i.e., when \cref{def_tus} is large), and when samples are assigned to distinct training classes (\cref{note_beta_mu_assign}). These theoretical findings were further supported by empirical observations on real neural networks and real-world image datasets in \cref{chp:clusteremp}.

This result provides insight into how feature transfer can occur without additional training. It suggests that neural networks internally generate features for unseen data based on statistics of the training data, effectively interpolating among feature directions associated with the training classes.

From a broader perspective, these findings imply that the relevance of classes may be more important than simply increasing the number of classes.
This challenges the prevailing trend of indiscriminately scaling training datasets, suggesting that not all data may be equally necessary for effective generalization.
Furthermore, our observation that pretrained feature structures are formed through interpolation across class directions provides a new perspective on transfer learning as \cref{chp:ncinit}.
In particular, it suggests that information loss in conventional transfer learning may stem from random initialization, highlighting the importance of approaches that explicitly account for the internal representational structure of neural networks.

\paragraph{Answer 3: Can this framework be applied to the unlearning problem, enabling selective modification of learned information without degrading overall performance?}
We answer this question by proposing PeriUn (\cref{chp:periun}), a peripheral sample unlearning strategy inspired by the notion of local elasticity (\cref{chp:le}), and by demonstrating its effectiveness through both theoretical and empirical analysis.

In \cref{chp:le}, building upon the polynomial feature model in \cref{def_fl}, we provide the first theoretical characterization of the empirically observed phenomenon of local elasticity under standard neural network assumptions. In contrast to prior theoretical works \citet{zhang2021imitating, dan2023dynamics}, our analysis shows that samples closer to the training data distribution undergo larger feature updates during training. Furthermore, we verify that this property persists even after a single gradient step in practical setup as \cref{app_sec_expr3}.

Motivated by this insight, we develop an improved unlearning strategy in \cref{chp:periun}.
We point out that existing unlearning methods typically aim to remove requested data without explicitly accounting for the internal representational structure of neural networks.
However, the local elasticity phenomenon suggests a critical limitation of such approaches: when all samples associated with a target class are removed, including high-confidence core samples, the induced updates can propagate to nearby regions in feature space, thereby significantly affecting retained samples in core feature space. 
As empirically validated in \cref{subsec:periun_understand}, this leads to distortion of the learned feature structure and degradation in overall unlearning performance as \cref{tab:comparision}.

To address this issue, PeriUn selectively focuses on peripheral samples, mitigating unnecessary disruption to the core feature structure. Through this design, we demonstrate near-retraining-level performance, indicating that our method can effectively approximate full retraining while preserving the integrity of the remaining knowledge.

Overall, these findings highlight the importance of understanding the internal geometric structure of neural network representations when performing selective deletion or modification.
They suggest that principled, structure-aware approaches are essential for effective unlearning, and point toward promising directions for future research in controllable model editing.

\paragraph{Discussion from an application perspective}
From an application perspective, there is a crucial reason to advance our understanding of the information inside models to the point where it can be intentionally edited. This need is particularly evident in AI systems that interact continuously with the real world, such as physical AI agents \citep{kang2024prograsppragmatichumanrobotcommunication, kang2025cliprtlearninglanguageconditionedrobotic}. Such systems must continuously learn in changing environments, integrating new information while retaining existing knowledge, and removing unnecessary information \citep{zheng2026lifelonglearninglargelanguage}. Moreover, they must respond reliably to previously unseen inputs \citep{brown2020languagemodelsfewshotlearners}. 
These requirements go beyond performance improvement and directly relate to understanding and controlling neural networks in terms of storing, maintaining, modifying, and deleting information.

On the other hand, modern large language models (LLMs) demonstrate remarkable generative capabilities and versatility based on vast amounts of data and parameters \citep{Radford2018ImprovingLU, touvron2023llamaopenefficientfoundation, zhao2026surveylargelanguagemodels}. One might argue that an approach relying on ``pre-storing as much information as possible'' and training on all collected data at once could address the aforementioned issues.
However, this approach also has fundamental limitations.
LLMs trained on uncontrolled large-scale data can pose serious real-world risks, such as leaking personal information or providing incorrect outputs \citep{carlini2021extractingtrainingdatalarge, nasr2023scalableextractiontrainingdata, duan2024membershipinferenceattackswork, kalai2025languagemodelshallucinate, orgad2025llmsknowshowintrinsic}.
Furthermore, it is also structurally very difficult for LLMs to selectively modify or delete information stored after training \citep{yao2024largelanguagemodelunlearning, wang2025towards}.
As a result, the current best method for completely removing specific data or knowledge still relies on the inefficient process of retraining the entire model.
Additionally, such approaches exponentially increase model size and computational costs, leading to high energy consumption and environmental impact \citep{nguyen2024sustainablelargelanguagemodel, fernandez2025energyconsiderationslargelanguage, solovyeva2026greenaidecodingenergy}, and make deploying these large models in personalized AI systems or on edge devices practically challenging \citep{yee2024ondevicellmssmeschallenges, xu2024ondevicelanguagemodelscomprehensive, mirzadeh2025gsmsymbolicunderstandinglimitationsmathematical}.

\section{Summary}
This dissertation demonstrates that deep neural networks are not merely black-box systems, but can be rigorously understood through principled theoretical analysis. Contrary to the common belief that such analysis is intractable, we show that it is both feasible and practically useful, yielding improved learning strategies and performance. We present a unified perspective on the lifecycle of neural representations, covering their formation, generalization, and unlearning, and establish that feature learning plays a central role in determining the effectiveness and efficiency of modern neural networks.

The key insight of this work is that the internal structure and dynamics of learned representations are fundamental to lifecycle of neural representations, rather than incidental byproducts of training.
By identifying these structures and their governing principles, a white-box perspective provides not only explanatory power but also a principled foundation for designing more controllable, efficient, and reliable learning systems, thereby helping bridge the gap between theory and practice.

\appendix
\chapter{Appendix of Feature Learning of Classifiers and Their Low-Rank Approximations}

\section{Proof of Gradient Approximation}
\label{app_sec_onerank}
This section includes the proof of \cref{thm_rankone_bound}, which builds upon the proof structure introduced by \citet{ba22}, adapting and extending their technique to our classification learning framework. Unlike their assumption of centered Gaussian training data, we consider non-centered Sub-Gaussian data distributions. In this process, we apply a novel approach involving the concentration of the operator norm on a random matrix. Also, since our framework is not in a teacher-student setting, we use class labels instead of a teacher function.

\paragraph{Gradient Decomposition}
We decompose the gradient (\cref{grad}) using Hermite decomposition, which allows us to extract the essential rank-one matrix structure for each $ij$-th classification problem.  Denote $\sigma' = c_1 + \sigma_\perp'$ for the Hermite decomposition result.
\begin{equation}
\begin{aligned}
    G_{ij}&=\frac{c_{1}}{n}X_{ij}^{\top}ya_{ij}^{\top}+\frac{1}{n}X_{ij}^{\top}ya_{ij}^{\top} \odot \sigma_{\perp}'(X_{ij}W_{0})
     -\frac{1}{n}X_{ij}^{\top}\sigma(X_{ij}W_{0})(a_{ij}a_{ij}^{\top}) \odot \sigma'(X_{ij}W_{0}).
\end{aligned}
\end{equation}

Denote 
\begin{equation}
\begin{aligned}
    \bA_{ij} &\triangleq \frac{c_{1}}{n}X_{ij}^{\top}ya_{ij}^{\top} \\
    \bB_{ij} &\triangleq \frac{1}{n}X_{ij}^{\top}ya_{ij}^{\top} \odot \sigma_{\perp}'(X_{ij}W_{0}) \\
    \bC_{ij} &\triangleq -\frac{1}{n}X_{ij}^{\top}\sigma(X_{ij}W_{0})(a_{ij}a_{ij}^{\top}) \odot \sigma'(X_{ij}W_{0}).
\end{aligned}
\end{equation}

We derive the norm bound for the terms \(\bA_{ij}\), \(\bB_{ij}\), and \(\bC_{ij}\) in Lemma \ref{lemma_opbndabc}. We establish the following Theorem \ref{thm_rankone_bound} using these bounds. 

We will omit the subscript $ij$ since it does not cause any confusion in Lemma \ref{lemma_opbndabc}, Remark \ref{app_lin_rmk}, and Proof of Lemma \ref{lemma_opbndabc}. The following statements hold for $\forall ij$.
For the aforementioned $\bA$, $\bB$, and $\bC$, we obtain bounds for each operator norm as follows.
\begin{lemma}[Probabilistic Bounds on Gradient Decomposition Components]
\label{lemma_opbndabc}
  \begin{equation}
    \begin{aligned}
      &\bP\biggl(\lVert\bA\rVert \leq C (\frac{1}{\sqrt{\ppN}} - C\frac{\sqrt{\ppd}}{\sqrt{\ppn\ppN}})\biggr) \leq 2\bigl(e^{-c\ppN} + e^{-c\ppn}\bigr) \\
      &\bP(\lVert\bB\rVert \geq \frac{C}{\ppn\ppN} \bigl(\sqrt{\ppn} + \sqrt{\ppd}) (\sqrt{\frac{\ppn\ppd}{\ppN}} + \sqrt{\ppd}) \log N\bigr) \\
      & \quad \quad \leq C\bigl(e^{-c\ppN} + e^{-c\ppd} + \ppN e^{-c \log^2\ppn} + e^{-(\sqrt{\ppn} + \sqrt{\ppd})^2}\bigr) \\
      &\bP\biggl(\lVert\bC\rVert \geq \frac{C}{\sqrt{\ppn}\ppN} (2\sqrt{\ppd} + \sqrt{\ppn})\log \ppn \log \ppN \biggr) \\
      & \quad \quad \leq 2 \bigl(\ppn e^{-c\ppd} + \ppn e^{-c \log^2 \ppn} + \ppN e^{-c \log^2 \ppn}\bigr).
    \end{aligned}
  \end{equation}
\end{lemma}

\begin{remark}[Reformulated Lemma \ref{lemma_opbndabc}]
\label{app_lin_rmk}
  In the proportional regime, these quantities can be interchanged to a constant as $\ppn, \ppd, \ppN \rightarrow \infty$. Thus, Lemma \ref{lemma_opbndabc} is reformulated as follows
  \begin{equation}
    \begin{aligned}
      &\bP(\lVert\bA\rVert \leq \kappa/\sqrt{\ppn}) \leq Ce^{-c\ppn}) \\
      &\bP\biggl(\lVert\bB\rVert \geq \frac{C \log \ppN}{\ppn}\biggr) \leq C(e^{-c\ppn} + \ppn e^{-c \log^2\ppn}) \\
      &\bP\biggl(\lVert\bC\rVert \geq \frac{C \log^2 \ppN}{\ppn}\biggr) \leq C (\ppn e^{-c\ppn} + \ppn e^{-c \log^2\ppn})
	\end{aligned}
  \end{equation}
  Also, for the gradient, we have
  \begin{equation}
  	\lVert G \rVert=\lVert \bA+\bB+\bC \rVert \leq  \lVert \bA \rVert + \lVert \bB \rVert + \lVert \bC \rVert =O_{\mathbb{P}}(\frac{1}{\sqrt \ppn} + \frac{\log \ppn}{ \ppn} + \frac{\log^2 \ppn}{\ppn}) = O_{\mathbb{P}} (\frac{1}{\sqrt \ppn})
  	\label{eq_grad_norm}
  \end{equation}
\end{remark}

\begin{proof}[Proof of Theorem \ref{thm_rankone_bound}] \label{app_pf_lin_final}
  Using $\lVert G_{ij} - \bA_{ij}\rVert = \lVert\bB_{ij}+\bC_{ij}\rVert \leq \lVert\bB_{ij}\rVert + \lVert\bC_{ij}\rVert$ and Remark~\ref{app_lin_rmk}
  \begin{equation}
    \bP\biggl(\lVert G_{ij} - \bA_{ij} \rVert \geq C\frac{\log^2 \ppn}{\ppn}\biggr)  \leq \bP\biggl(\lVert G_{ij} - \bA_{ij} \rVert \geq C(\frac{\log \ppn}{\ppn} + \frac{\log^2 \ppn}{\ppn})\biggr) \leq C\ppn e^{-c \log^2 \ppn}.
  \end{equation}
  Therefore, almost surely, in the proportional limit, 
  \begin{equation}
    \lVert G_{ij}-\bA_{ij} \rVert \leq C \frac{\log^2 \ppn}{\ppn} = \frac{\kappa}{\sqrt{\ppn}}  \frac{C}{\kappa} \frac{\log^2 \ppn}{\sqrt{\ppn}} \leq \lVert \bA_{ij} \rVert \frac{C}{\kappa} \frac{\log^2 \ppn}{\sqrt{\ppn}} \leq \kappa' \frac{\log^2 \ppn }{\sqrt{\ppn}} \bigl(\lVert G_{ij}\rVert + \lVert G_{ij}-\bA_{ij} \rVert\bigr).
  \end{equation}
  We get $$(1-\kappa'\frac{log^{2}\ppn}{\sqrt \ppn})\lVert G_{ij}-\bA \rVert \leq \kappa'\frac{log^{2}\ppn}{\sqrt \ppn}\lVert G_{ij} \rVert.$$
  
  \noindent For large enough $\ppn$ for $1-\kappa'\frac{log^{2}\ppn}{\sqrt \ppn} \geq \frac{1}{2}$, 
  \begin{equation} \lVert G_{ij}-\bA_{ij} \rVert \leq \kappa'\frac{\log^{2} \ppn}{\sqrt \ppn} \lVert G_{ij} \rVert \leq C\frac{\log^{2}\ppn}{\ppn}\end{equation}
  Sum up for $\forall ij$, 
  \begin{equation} \lVert G-\sum_{i<j}\mathbb{A}_{ij} \rVert = \lVert \sum_{i<j}G_{ij}-\mathbb{A}_{ij} \rVert \leq \sum_{i<j}\lVert G_{ij}-\mathbb{A}_{ij} \rVert \leq C\frac{\log^2{\ppn}}{\ppn} \end{equation}
   with probability $1 - C(\ppn e^{-c \log^2 \ppn} + e^{-c\ppn})$.
\end{proof}

\subsection{Proof of Lemma \ref{lemma_opbndabc}}

Use the norm bound of sub-Gaussian vectors and the spectral bound of sub-Gaussian matrices as the main idea of the proof.

\begin{proof}[Proof of Lemma \ref{lemma_opbndabc} ($\bA$)] 
We obtain
  \begin{equation}
    \bA = \frac{c_1}{\ppn \sqrt{\ppN}} X^\top y a^\top.
  \end{equation}
  Then, we can find an explicit notation of the norm as
  \begin{equation}
  \label{eq_norm_a_sub}
    \begin{aligned}
      \lVert\bA\rVert = \frac{c_1}{\ppn\sqrt{\ppN}} \lVert X^\top y a^\top\rVert 
      = \frac{c_1}{\ppn\sqrt{\ppN}} \lVert X^\top y \rVert_2 \lVert a\rVert_2 
      = \frac{c_1}{\ppn\sqrt{\ppN}} \big( y^\top XX^\top y\big)^{1/2} \lVert a \rVert_2
    \end{aligned}
  \end{equation}

We probabilistically bound the two components of \cref{eq_norm_a_sub} in the following two paragraphs, respectively.
  \paragraph{$\lVert a \rVert_2$ study}
  By definition, $a \sim \mathcal{\ppN} (0, \frac{1}{\ppN})$, so $\sqrt{\ppN} a[i]$ is a Sub-Gaussian. Use Thm 3.1.1 in \citet{ver18},
  \begin{equation}
    \begin{aligned}
      \bP\Bigg(\bigg| \lVert \sqrt\ppN a \rVert - \sqrt{\ppN} \bigg| \geq t\bigg) \leq 2e^{-ct^2} && \text{let } t=\sqrt{\ppN} \\
      \bP(\lVert a\rVert_2 \leq 1) \leq 2e^{-c\ppN} \label{eq_a_bound_l2}
    \end{aligned}
  \end{equation}

  \paragraph{$\big( y^\top XX^\top y\big)^{1/2}$ study}
  Note that the $U, V$ matrices resulting from the SVD belong to the $O$-group, so there is no length transformation.
  \begin{equation}
    \begin{aligned}
      &y^\top X X^\top y = \lVert X^\top y\rVert_2^2 = \lVert U\Sigma V^\top y\rVert_2^2 = \lVert\Sigma V^\top y_1\rVert \\
      &= \sum_i \sigma_i^2 |V^\top y_i|^2 \geq \sigma^2_{\min} \sum_i |V^\top y_i|^2 = \sigma^2_{\min} \lVert y\rVert^2_2 = \ppn\sigma^2_{\min}
    \end{aligned}
  \end{equation}
  We get $ \big( y^\top XX^\top y\big)^{1/2} \geq \sqrt{\ppn} \sigma_{\min}$. $\sigma_{\min}$ is the singular value of $X$ which is an  anistropic Sub-Gaussian matrix. With the result of Remark 1.2 in \citet{liaw16},
  \begin{equation}
    \bP\sigma_{\min} \leq (\sqrt{\ppn} - c\sqrt{\ppd})) \leq e^{-\ppn}.
  \end{equation}
  Therefore, $\bP(\lVert\bA\rVert \leq C (\frac{1}{\sqrt{\ppN}} - C\frac{\sqrt{d}}{\sqrt{\ppn\ppN}})) \leq 2(e^{-c\ppN} + e^{-c\ppn})$.
\end{proof}

\begin{proof}[Proof of Lemma \ref{lemma_opbndabc} ($\bB$)]
Remark on the definition of $\bB$.
  \begin{equation}
    \bB = \frac{1}{\ppn\sqrt{\ppN}} X^\top y a^\top \odot \sigma'_\perp(XW_0).
  \end{equation}

  \begin{equation}
  \label{eq_b_norm_ineq}
    \begin{aligned}
      \lVert\bB\rVert &\leq \frac{1}{\ppn\sqrt{\ppN}} \lVert X\rVert \; \lVert y a^\top  \odot \sigma'_\perp(XW_0) \rVert \quad \text{(by Property of Operator Norm)} \\
           & \leq \frac{1}{\ppn\sqrt{\ppN}} \lVert X\rVert   \lVert y\rVert_\infty \; \lVert \sigma'_\perp(XW_0) \rVert \; \lVert a \rVert_\infty  \quad \text{(by Fact \ref{fact_nom_bnd_hadamad})}  \\
      	& = \frac{1}{\ppn\sqrt{\ppN}} \lVert X\rVert \; \lVert\sigma'_\perp(XW_0) \rVert \lVert a\rVert_\infty   \quad \text{($\lVert y\rVert_\infty = 1$)}
    \end{aligned}
  \end{equation}

We probabilistically bound the three components in the last line of \cref{eq_b_norm_ineq} in the following paragraphs, respectively.

  \paragraph{$\lVert\sigma'_\perp(XW_0) \rVert$ study}
  Use the result of D.4 in \citet{fw20}, which is held for orthogonal columns. $X$ is sampled from continuous support distribution $c_1, c_2$.  The first vector is linearly independent with probability one due to the continuous support of its distribution. For the second vector, which is drawn independently, the probability that it lies in the span of the first vector is 0, as it also has a continuous density. This reasoning extends to $\ppn$ vectors, implying that, with high probability, they are orthogonal or nearly orthogonal because no vector falls into the span of the others. Thus, $\forall B>0$, the following holds.
  \begin{equation}
  \begin{aligned}
    &\bP(\{\lVert\sigma'_\perp\rVert \geq C(\sqrt{\ppn} + \sqrt{\ppN})\lambda_\sigma B \}, \cA_B) \leq 2e^{-c\ppN} 	\\
    & \cA_B = \{\{\lVert W_0\rVert \leq B \} \cup \{ \sum_{i=1}^\ppN (\lVert W_{0, i}\rVert^2 -1 )^2 \leq B^2 \} \}.
  \end{aligned}
  \end{equation}
  Therefore,
  \begin{equation}
    \bP(\lVert\sigma'_\perp\rVert \geq C (\sqrt{\ppn} + \sqrt{\ppN}) \lambda_\sigma B) \leq  2e^{-c\ppN} + \bP(\cA_B^c)
  \end{equation}

  \paragraph{$\bP (\cA_B)$ study}
  We choose $t = C\sqrt{\frac{\ppd}{\ppN}}$, $B = C\sqrt{\frac{\ppd}{\ppN}}$.
  \subparagraph{ case of $ \lVert W_{0, i}\Vert \leq B $}
  By Lemma \ref{lem_opn_bnd}, \begin{equation}
  \begin{aligned}
    \bP (\lVert \sqrt{\ppN} W_0 \rVert \geq 2 \sqrt{\ppN} + \sqrt{\ppd}) \leq 2e^{-c\ppN}& \Rightarrow &
    \bP (\lVert W_0 \rVert \geq C \sqrt{\frac{\ppd}{\ppN}} ) \leq 2e^{-c\ppN}
  \end{aligned}
  \end{equation}
  Therefore, $ \lVert W_0 \rVert \leq B $ at least w.p. $1-2e^{-c\ppN}$
  \subparagraph{case of $\sum_{i=1}^\ppN (\lVert W_{0, i}\rVert^2 -1 )^2 \leq B^2$}
  By definition, $\lVert W_{0, i}\rVert^2 = 1$, so $0 \leq B^2$, trivially.

  We know $\bP (\cA_B^c) \leq 2e^{-c\ppN}$. 
  \begin{equation}
    \bP(\lVert\sigma'_\perp\rVert \geq C (\sqrt{\ppn} + \sqrt{\ppN})  \sqrt{\frac{\ppd}{\ppN}}) \leq  2e^{-c\ppN}
  \end{equation}
  
  \paragraph{Studies of the remaining components}
  Use Lemma \ref{lemma_infnorm_sg}, and \ref{lem_opn_bnd}, 
  \begin{align}
    &\lVert \sigma'_\perp \rVert \leq C\biggl(\sqrt{\frac{\ppn\ppd}{\ppN}} + \sqrt{\ppd}\biggr) &\text{ w.p. } 1- C( e^{-c\ppN} + e^{-c\ppd}) \\
    &\lVert a\rVert_\infty \leq \frac{t}{\sqrt{\ppN}} &\text{ w.p. } 1-2\ppN e^{-ct^2}  \label{ma_infnorm_bnd}\\
    &\lVert X\rVert \leq \sqrt{\ppn} + \sqrt{\ppd} + t' &\text{ w.p. } 1-2e^{-ct'^2}.
  \end{align}

  In summary, we get
  \begin{equation}
    \begin{aligned}
      & \lVert \bB\rVert \leq \frac{C}{\ppn\sqrt{\ppN}} (\sqrt{\ppn} + \sqrt{\ppd} + t') \biggl(\sqrt{\frac{\ppn\ppd}{\ppN}} + \sqrt{\ppd}\biggr) \frac{t}{\sqrt{\ppN}}  \\
      &\text{let $t=\log \ppn$, $t' = \sqrt{\ppn} + \sqrt{\ppd}$} \\
      & \bP(\lVert\bB\rVert \geq \frac{C}{\ppn\ppN} \bigl(\sqrt{\ppn} + \sqrt{\ppd}) (\sqrt{\frac{\ppn\ppd}{\ppN}} + \sqrt{\ppd}) \log N\bigr) \\
      & \quad \quad \leq C\bigl(e^{-c\ppN} + e^{-c\ppd} + \ppN e^{-c \log^2\ppn} + e^{-(\sqrt{\ppn} + \sqrt{\ppd})^2}\bigr).
    \end{aligned}
  \end{equation}
\end{proof}

\begin{proof}[Proof of Lemma \ref{lemma_opbndabc} ($\bC$)]
Remark on the definition of $\bC$, \begin{equation}
    \bC = - \frac{1}{\ppn\ppN} X^\top \sigma(XW_0) \bigl(a a^\top \bigr) \odot \sigma '(XW_0).
  \end{equation}
  
  We can bound the norm as follows,
  \begin{equation}
  \label{eq_c_norm_ineq} 
    \begin{aligned}
      \lVert\bC\rVert &\leq \frac{1}{\ppn\ppN} \lVert X \rVert \lVert \sigma a a^\top \odot \sigma'\rVert \quad \text{(by Property of Operator Norm)} \\
      & \leq \frac{1}{\ppn\ppN} \lVert X\rVert \lVert \sigma a\rVert_\infty \lVert a\rVert_\infty \lVert\sigma'\rVert_F \quad \text{(by Fact \ref{fact_nom_bnd_hadamad})} \\
      & \leq \frac{\lambda_\sigma}{\sqrt{\ppn\ppN}} \lVert X\rVert \lVert\sigma a\rVert_\infty \lVert a\rVert_\infty  \quad \text{($\sigma^\prime$ is bounded, so $\lVert\sigma^\prime \rVert_F \leq \lambda_\sigma \sqrt{\ppn\ppN}$)}.  
    \end{aligned}
  \end{equation}

We probabilistically bound the $\lVert\sigma a\rVert_\infty$ to finish the proof.

  \paragraph{Control of $\lVert\sigma a\rVert_\infty$ }
  Let $t=\sqrt{\ppd}$. Given $X$ \stt $\bP(\big\lvert X_i - \sqrt{\ppd} \big\rvert \geq \sqrt{\ppd} ) \leq 2e^{-ct^2}$, consider one element $\sigma\bigl(X_j^\top W_0\bigr) a = \sum_i^\ppN a_i \sigma\bigl(X_j^\top W_0[i]\bigr)$. 
  
  We know $a_i, \sqrt{\ppn} W_{0, i}$ is an independent centered Sub-Gaussian, and use Fact \ref{fact_bnd_fn_sg}, then $\sigma\bigl(\frac{X_j^\top}{\sqrt{\ppN}} \sqrt{\ppN} W_0\bigr) a$ is sub-exponential and mean is zero, since $ \lVert a \sigma(x_j^\top W_{0, i})\rVert_{\psi_1} \leq \lVert a\rVert_{\psi_2} \lVert \sigma(x_j^\top W_{0, i})\rVert_{\psi_2} < \infty $. Apply the Bernstein inequality for the sub-exponential,
  \begin{equation}
    \bP(\lvert\sigma(X_j^\top a) \rvert \geq \log \ppn \text{ given } \{ \big\lvert X_j - \sqrt{\ppd} \big\rvert \geq \sqrt{\ppd} \}) \leq 2e^{-c \log^2 \ppn}. 
  \end{equation} For every element $\lVert \sigma(XW_0) a\rVert_\infty \leq \log \ppn $ w.p. $1 - [2\ppn e^{-c \log^2 \ppn + 2\ppn e^{-c\ppd}}]$

  By Lemma \ref{lemma_infnorm_sg} $\bP(\lVert a\rVert_\infty \leq t/\sqrt{\ppN}) \geq 1 - 2\ppN e^{-ct^2}$, and Lemma~\ref{lem_opn_bnd} with $t=\sqrt{\ppd}$
  \begin{equation}
    \bP\biggl(\lVert\bC\rVert \geq \frac{C}{\sqrt{\ppn}\ppN} (2\sqrt{\ppd} + \sqrt{\ppn})\log \ppn \log \ppN \biggr) \leq 2 \bigl(\ppn e^{-c\ppd} + \ppn e^{-c \log^2\ppn} + \ppN e^{-c \log^2 \ppn}\bigr).
  \end{equation}        
\end{proof}

\section{Proof of Feature Approximation}
\label{app_nonlin_sec}
This section includes the proof of \cref{thm_final_feature_approx}.
    
    \begin{corollary}[Corollary of Theorem \ref{thm_rankone_bound}]
    \label{coro_rankone_bnd_poly}
        By Lemma \ref{app_lemma_nonlin_base}, we have w.p. $1-o(1)$,
    \begin{equation}
    \lVert  X G-c_{1} X \sum_{i<j}\beta_{ij}a_{ij}^{\top} \rVert = O(\frac{\log^{2}\ppn}{\ppn}\cdot\sqrt{\ppn})=O(\frac{\log^{2}\ppn}{\sqrt{\ppn}})
    \end{equation}
    \end{corollary}
    
    \begin{remark}[Updata Rule]
         $W_1 = W_0 + G$, so $ \tilde X W_1 =  \tilde X W_0 +  \tilde X G$.
         $ \tilde X \in \mathbb{R}^{\ppn\times \ppd}$ is sub-Gaussian random matrix
    \end{remark}

    We generalize Corollary \ref{coro_rankone_bnd_poly}, which provides a monomial approximation of the data-gradient product in polynomial form, into Lemma \ref{lem_grad_poly_app}. This result approximates the Hadamard power of the data-gradient product, enabling the decomposition of the dominant feature.
    
    \begin{lemma}[Polynomial Approximation of Data-Gradient Product]
    \label{lem_grad_poly_app}
    For any $k \in \mathbb{N}$, sufficiently large $\ppn$, and w.p. 1 - o(1),
    \begin{equation}
    \lVert (\tilde X G)^{ok} - c_{1}^{k}( \tilde X \sum_{i<j}\beta_{ij}a_{ij}^{\top})^{ok} \rVert = O(\ppn^{-\frac{k}{2}}\log^{2k}\ppn)
    \end{equation} 
    \end{lemma}

Lemma \ref{lem_hxw_init_bound} below provides norm bounds for a single Hermite polynomial, enabling the Hermite decomposition of the activation function to be bounded in the proof of \cref{thm_final_feature_approx}.
    
    \begin{lemma}[Operator Norm Bound of $H(\tilde XW_0)$]
    \label{lem_hxw_init_bound}
    Following condition in \cref{sec_ps}, Assume event $ \Omega = { \sup_{k \geq 1} \lVert (W_{0}W_{0}^{\top})^{ok} \rVert_{op} \leq C }$ occurs, the following statement holds.
    \begin{equation} \lVert H_{j}(\tilde X W_{0}) \rVert_{op} = O_{\mathbb{P}}(\sqrt{\ppn}\log^{\frac{3}{2}}\ppn\sqrt{j!}) \end{equation}
    \end{lemma}

    We introduce the following lemma to prove Lemma \ref{lem_hxw_init_bound}.
    \begin{lemma}[Bound on {$\mathbb{E} [ \lVert H(\tilde XW_0) H(\tilde XW_0)^\top \rVert ]$}]
    \label{lem_exp_aat_norm}
    Following condition of Lemma \ref{lem_hxw_init_bound}, 
    \begin{equation} \E\lVert H_{j}(\tilde X W_{0})H_{j}(\tilde X W_{0})^\top \rVert_{op} \leq C j! \end{equation}
    \end{lemma}
    
    The proofs of the lemmas above can be found in Section \ref{nonlin_lemma_proof}.

    Finally, we prove \cref{thm_final_feature_approx}.
    
    \begin{proof}[Proof of \cref{thm_final_feature_approx}]
    
    Let $L=O(\log \ppn)$.
    
    Denote $\sigma_{L}(z)=\sum_{k=1}^{L}c_{k}H_{k}(z)$, $F_{L} = \sigma_{L}(\tilde X W)$ and $F_{L, 0} = \sigma_{L}(\tilde X W_{0})$,
    then, \begin{equation} F = F_{L} + (\sigma-\sigma_{L})(\tilde X W). \end{equation}
    
    \paragraph{Bound {$(\sigma-\sigma_{L})(\tilde X W)$} term}
    
    Using Lemma \ref{lem_exp_aat_norm}, $w$ in assumption \ref{assum_activation}, w.p. $1-o(1)$
    \begin{equation}
        \begin{aligned}
            &\lVert E[(\sigma-\sigma_{L})(\tilde X W_{0} )(\sigma-\sigma_{L})(\tilde X W_{0})^{\top}] \rVert  \\
            & \leq C\sum_{k=L+1}^{\infty}k!c_{k}^{2} \leq C\sum_{k=L+1}^{\infty}k^{-3-w} \leq C\int_{L}^{\infty}k^{-\frac{3}{2}-w}dk \leq CL^{-2-w}.
        \end{aligned}
    \end{equation}
    
    Therefore, following same proof technique as Lemma \ref{lem_hxw_init_bound},  \ref{lem_exp_aat_norm}, and \ref{lem_opnorm_a_bnd} one can obtain follows:
    \begin{equation}
        \lVert (\sigma-\sigma_{L})(\tilde X W_{0}) \rVert_{op} = o_{\mathbb{P}}(\sqrt{\ppn\log^{3}\ppn} \cdot L^{-2-w}) = o_{\mathbb{P}}(\sqrt{\ppn})
    \end{equation}
    Also, because $\lVert W \rVert_{op} = O(1)$, 
    \begin{equation}
    \lVert (\sigma-\sigma_{L})(\tilde X W) \rVert_{op} = o(\sqrt{\ppn \log^{3} \ppn} \cdot L^{-2-w}) = o_{\mathbb{P}}(\sqrt{\ppn})	
    \end{equation}
    
    \paragraph{Bound {$F^{L}$} term}
    We write $F_{L}+F_{0,L} = F^{L}+F_{0}^{L}$, then 
    \begin{equation}
    \label{app_eq_fl_decompose}
    	F_{L} = F_{L, 0} + \sum_{k=1}^{L}c_{k}(H_{k}(\tilde X W)-H_{k}(\tilde X W_{0})).
    \end{equation}
    
    Thus, We have to study $H_{k}(\tilde X W)-H_{k}(\tilde X W_{0})$ term.
    \begin{equation}
    \label{eq_hminus_hinit}
        \begin{aligned}
            &H_{k}(\tilde X W)-H_{k}(\tilde X W_{0}) \\
            &=H_{k}(\tilde X W_{0}^{\top}+\tilde X G^{\top})-H_{k}(\tilde X W_{0}) \\
            &= (\tilde X G)^{ok} + \sum_{j=1}^{k-1}\binom{k}{j}H_{k-j}(\tilde X W_{0})\odot(\tilde X G)^{oj}. \quad \text{(by Lemma \ref{lem_her_tay})}
        \end{aligned}
    \end{equation}
    
Substituting \cref{eq_hminus_hinit} into \cref{app_eq_fl_decompose}, we expand the resulting expression and complete the proof by bounding $\Delta_1$, $\Delta_2$, and $\Delta_3$, making use of the facts that $\lVert F_{0,L} \rVert = \Theta(\sqrt{\ppn})$ (as shown by \citet{nonlin24}) and that $$\left\lVert \sum_{k=1}^{L} c_{1}^{k} c_{k} \left(\tilde X \sum_{i<j} \beta_{ij} a_{ij}^{\top} \right)^{ok} \right\rVert = \Omega(\sqrt{\ppn}).$$
    \begin{equation}
        \begin{aligned}
            F^{L} &= F_{0}^{L} + \sum_{k=1}^{L}c_{k}(\tilde X G)^{ok} + \sum_{k=1}^{L}\sum_{j=1}^{k-1}c_{k}\binom{k}{j}H_{k-j}(\tilde XW_{0})\circ (\tilde X G)^{\circ j} \\
            &= F_{0}^{L} + \sum_{k=1}^{L}c_{1}^{k}c_{k}(\tilde X \sum_{i<j}\beta_{ij}a_{ij}^{\top})^{ok} \\
             &  \Delta_1 \left[ \begin{aligned}
                 &-\sum_{k=1}^{L}c_{1}^{k}c_{k}(\tilde X \sum_{i<j}\beta_{ij}a_{ij}^{\top})^{ok} \\
                 &+\sum_{k=1}^{L}c_{k}(\tilde X G)^{ok}
             \end{aligned}  \right. \\
             & \Delta_2 \left[  \begin{aligned}
                 &+\sum_{k=1}^{L}\sum_{j=1}^{k-1}c_{k}\binom{k}{j}H_{k-j}(\tilde X W_{0}) \odot (\tilde X G)^{\circ j} \\
                 &-\sum_{k=1}^{L}\sum_{j=1}^{k-1}c_{1}^{j}c_{k}\binom{k}{j}H_{k-j}(\tilde X W_{0}) \odot [\tilde X \sum_{i<j}\beta_{ij}a_{ij}^{\top}]^{\circ j} 
            \end{aligned}  \right.  \\
            & \Delta_3 \left[  \begin{aligned}
                &+\sum_{k=1}^{L}\sum_{j=1}^{k-1}c_{1}^{j}c_{k}\binom{k}{j}H_{k-j}(\tilde X W_{0}) \odot [\tilde X \sum_{i<j}\beta_{ij}a_{ij}^{\top}]^{\circ j} 
            \end{aligned}  \right.
        \end{aligned}
    \end{equation}
        
    For $\Delta_1, \Delta_2, \Delta_3$, it is derived as follows: 
    \begin{equation}
        \begin{aligned}
            \lVert \Delta_{1} \rVert & \leq \sum_{k=1}^{L}c_{k}\lVert (\tilde X G)^{ok}-c_{1}^{k}(\tilde X \sum_{i<j}\beta_{ij}a_{ij}^{\top})^{ok} \rVert \quad \text{(by Triangle Inequality)}\\
            & \leq C\sum_{K=1}^{L}\log^{2k}\ppn \cdot \ppn^{-\frac{k}{2}} = O(\frac{\log^{2}\ppn}{\sqrt{\ppn}}) = o(1) \quad \text{(by Lemma \ref{lem_grad_poly_app})}
        \end{aligned}
    \end{equation}

    \begin{equation}
        \begin{aligned}
            \lVert \Delta_{2} \rVert & \leq \sum_{k=1}^{L}\sum_{j=1}^{k-1}c_{k}\binom{k}{j} \lVert H_{k-j}(\tilde X W_{0}^{\top}) \\
            & \quad \quad \quad \odot [(\tilde X G^{\top})^{\circ j} - c_{1}^{j}[\tilde X \sum_{i<j}\beta_{ij}a_{ij}^{\top}]^{\circ j}] \rVert \quad \text{(by Triangle Inequality)} \\
            & \leq C\sum_{k=1}^{L}\sum_{j=1}^{k-1} \lVert H_{k-j}(\tilde X W_{0}^{\top}) \rVert  \lVert (\tilde X G^{\top})^{\circ j} - c_{1}^{j}(\tilde X \sum_{i<j}\beta_{ij}a_{ij}^{\top})^{\circ j} \rVert \quad \text{(by Fact \ref{fact_norm_bound_for_nonlin})} \\
            & \leq C\sum_{k=1}^{L}\sum_{j=1}^{k-1} \sqrt{\ppn}\log^{\frac{3}{2}}\ppn \sqrt{j!} \cdot \ppn^{-\frac{j}{2}}\log^{2j}\ppn \quad \text{(by Lemma \ref{lem_hxw_init_bound} and Lemma \ref{lem_grad_poly_app})} \\
            & \leq C\sum_{k=1}^{L}\sum_{j=1}^{k-1} \frac{\sqrt{\ppn}\sqrt{j!}\log^{\frac{3}{2}+2j}\ppn}{\sqrt{\ppn}^{j}} = O(\log^{\frac{7}{2}}\ppn) 
        \end{aligned}
    \end{equation}

    \begin{equation}
        \begin{aligned}
        \lVert \Delta_{3} \rVert & \leq C\sum_{k=1}^{L}\sum_{j=1}^{k-1} \lVert H_{k-j}(\tilde X W_{0}) \odot [\tilde X \sum_{i<j}\beta_{ij}a_{ij}^{\top}]^{\circ j} \rVert \quad \text{(by Triangle Inequality)} \\
        & \leq C\sum_{k=1}^{L}\sum_{j=1}^{k-1} \lVert \diag(\tilde X \beta)^{\circ j} \rVert \lVert H_{k-j}(\tilde X W_{0}) \rVert \lVert \diag(a)^{\circ j} \rVert \quad \text{(by Fact \ref{fact_nom_bnd_hadamad})} \\
        & \leq C\sum_{k=1}^{L}\sum_{j=1}^{k-1} (M_{a}M_{b})^{j} \lVert H_{k-j}(\tilde X W_{0}) \rVert \quad \text{(by Lemma \ref{app_lemma_nonlin_base})} \\
        & \leq C\sum_{k=1}^{L}\sum_{j=1}^{k-1} \ppn^{-\frac{1}{2}j} \log^{j} \ppn \sqrt{\ppn} \log^{\frac{3}{2}} = O(\log^{\frac{5}{2}}\ppn) \quad \text{(by Lemma \ref{lem_hxw_init_bound})} 
        \end{aligned}
    \end{equation}
    
    Therefore, we conclude the proof.
    \end{proof}

 \subsection{Proofs of Lemma \ref{lem_grad_poly_app}, \ref{lem_hxw_init_bound}, and \ref{lem_exp_aat_norm}.}
 \label{nonlin_lemma_proof}
    
    \begin{proof}[Proof of Lemma \ref{lem_grad_poly_app}]
        $k=1$ is trivial Corollary \ref{coro_rankone_bnd_poly}. 
        For $k \geq 2$, we need to show $\exists C>0$, w.p. 1-o(1),
        \begin{equation}
            \lVert (\tilde X G)^{ok} - c_{1}^{k}(\tilde X \sum_{i<j}\beta_{ij}a_{ij}^{\top})^{ok} \rVert \leq C \ppn^{-\frac{k}{2} \log^{2k} \ppn}.
        \end{equation}
     We use Binomial Expansion.
    \begin{equation}
        \begin{aligned}
             (\tilde X G)^{ok} & = (\tilde X G - c_{1} \tilde X \sum_{i<j}\beta_{ij}a_{ij}^{\top} + c_{1}\tilde X \sum_{i<j}\beta_{ij}a_{ij}^{\top})^{ok} \\
             & =\sum_{j=1}^{k}(\binom{k}{j})(\tilde X G - c_{1} \tilde X \sum_{i<j}\beta_{ij}a_{ij}^{\top})^{oj} \odot (c_{1} \tilde X \sum_{i<j}\beta_{ij}a_{ij}^{\top})^{o(k-j)} \\
             & \quad \quad \quad + c_{1}^{k}( \tilde X \sum_{i<j}\beta_{ij}a_{ij}^{\top})^{ok}
        \end{aligned}	
    \end{equation}

    Thus, 
    \begin{equation}
        \begin{aligned}
            & (\tilde X G)^{ok} - c_{1}^{k}(\tilde X \sum_{i<j}\beta_{ij}a_{ij}^{\top})^{ok} \\
            & =\sum_{j=1}^{k} \binom{k}{j} (\tilde X G - c_{1} \tilde X \sum_{i<j}\beta_{ij}a_{ij}^{\top})^{oj} \odot c_{1}^{k-j}(\sum_{i<j}( \tilde X \beta_{ij}a_{ij}^{\top}))^{o(k-j)}
        \end{aligned}
    \end{equation}
    
    Now we will show \begin{equation} \lVert (\tilde X G - c_{1} \tilde X \sum_{i<j}\beta_{ij}a_{ij}^{\top})^{oj} \odot c_{1}^{k-j}(\sum_{i<j}(\tilde X \beta_{ij}a_{ij}^{\top}))^{o(k-j)} \rVert = O_{\mathbb{P}}(\log^{k+j}\ppn \cdot \ppn^{-\frac{1}{2}k}). \end{equation}
    
    \begin{equation}
        \begin{aligned}
            &\lVert (\tilde X G - c_{1} \tilde X \sum_{i<j}\beta_{ij}a_{ij}^{\top})^{oj} \odot c_1^{k-j}(\sum_{i<j}(\tilde X \beta_{ij}a_{ij}^{\top}))^{o(k-j)} \rVert  \\
            & \leq C \lVert (\tilde X G - c_{1} \tilde X \sum_{i<j}\beta_{ij}a^{\top})^{oj} \odot ( \tilde X \beta a^{\top})^{o(k-j)} \rVert \quad \text{(by  triangle inequality)} \\
            & \leq C \lVert \diag( \tilde X \beta)^{ok-j} \rVert_{op} \lVert (\tilde X G^{\top} - c_{1} \tilde X \sum_{i<j}\beta_{ij}a^{\top})^{oj} \rVert_{op} \lVert \diag(a)^{ok-j} \rVert \quad \text{(by  Fact \ref{fact_nom_bnd_hadamad})} \\
            & \leq C(M_{a}M_{b})^{k-j} \lVert (\tilde X G - c_{1} \tilde X \sum_{i<j}\beta_{ij}a^{\top})^{oj} \rVert^{j} \quad \text{(by  Lemma \ref{app_lemma_nonlin_base})}\\
            & \leq C(n^{-\frac{1}{2}(k-j)}\log^{k-j}\ppn)\log^{2j}\ppn \cdot \ppn^{-\frac{1}{2}j} \quad \text{(by  Lemma \ref{lem_grad_poly_app})} \\
            & = O_{\mathbb{P}} (\ppn^{-\frac{1}{2} k} \log^{k+j}\ppn ) 
        \end{aligned}
    \end{equation}

    Therefore, 
    \begin{equation}
        \lVert (\tilde X G)^{ok} - c_{1}^{k}(\tilde X \sum_{i<j}\beta_{ij}a_{ij}^{\top})^{ok} \rVert = O_{\mathbb{P}} (\ppn^{-\frac{k}{2}} \log^{2k} \ppn)
    \end{equation}
    \end{proof}

\begin{proof}[Proof of Lemma \ref{lem_hxw_init_bound}]
    Let $A=H_{j}(\tilde X W_{0})$, then 
    
    \begin{align*}
    & \mathbb{P}(\lVert A \rVert_{op} \geq t) \leq \mathbb{P}\left( \lVert \frac{1}{\ppn}AA^{\top} - \E AA^{\top} \rVert_{op} \geq \frac{t^{2}}{\ppn} - \lVert \E AA^{\top} \rVert_{op} \right) \quad \text{(Lemma \ref{lem_opnorm_a_bnd})} \\
    & \quad \quad \leq \frac{1}{\frac{t^{2}}{\ppn} - \lVert \E AA^{\top} \rVert_{op}} \E \left[ \lVert \frac{1}{\ppn}AA^{\top} - \E AA^{\top} \rVert _{op} \right] \quad \text{(Markov's inequality)} \\
    & \quad \quad  \leq \left[ \frac{t^{2}}{\ppn} - \E \left[ \lVert AA^{\top} \rVert _{op} \right] \right]^{-1} \delta \max\left( \sqrt{\lVert \E AA^{\top} \rVert_{op}}, \delta \right) \quad \text{(\citet{ver10} Thm 5.48)} \\
    & \quad \quad  \leq \left[ \frac{t^{2}}{\ppn} - \E \left[ \lVert AA^{\top} \rVert _{op} \right] \right]^{-1} \delta \max\left( \sqrt{\E \left[ \lVert AA^{\top} \rVert_{op} \right]}, \delta \right) \quad \text{(Jensen's inequality)}.
    \end{align*}

    Let $M=E\max_{i} \lVert H_{j}(W_{0}\tilde X _{i}) \rVert^{2}$ and $\delta = C\sqrt{\frac{M\log \ppn}{\ppN}}$. Moreover, we note that $\frac{\lVert \tilde X _{i} \rVert^{2j}}{\ppN}$ is a sub-Weibull random variable, and the bound of \cite{Kuchibhotla_2022} proposition A.6 can be applied.
    
    Use property of $\frac{\lVert \tilde X _{i} \rVert^{2j}}{\ppN}$, $W_0$ and Hermite polynomials, we have 
    \begin{equation} M \leq c_{j} \E\max_{i} \lVert (W_{0}\tilde X _{i})^{\circ j} \rVert_{2}^{2} \leq c_{j} E\max_{i} \lVert \tilde X_i \rVert^{2j} \leq c_{j} \ppN (\log \ppn)^{\frac{1}{2}}. \end{equation}
    Therefore, $\delta \leq C\log n$. Let $t^{2} = n \cdot Q_{n} \E\lVert AA^{\top} \rVert_{op}$ \stt $Q_n$ is positive and increasing. Building on the result derived above, we can continue expanding the expression as follows:
    \begin{equation}
        \begin{aligned}
            & \left[ \frac{t^{2}}{\ppn} - \E \left[ \lVert AA^{\top} \rVert_{op} \right] \right]^{-1} \delta \max\left( \sqrt{\E\left[ \lVert AA^{\top} \rVert_{op} \right]}, \delta \right) \\
            & \leq [\frac{t^{2}}{\ppn} - \E \lVert AA^{\top} \rVert_{op}]^{-1} C\log \ppn \max(\sqrt{\E \lVert AA^{\top} \rVert_{op}}, \log \ppn) \\
            &= [\E \lVert AA^{\top} \rVert_{op} (Q_{\ppn} -1 )]^{-1} C\log \ppn \max(\sqrt{\E \lVert AA^{\top} \rVert_{op}}, \log \ppn) \\
            & \leq C\frac{\log \ppn \max(\sqrt{\E\lVert AA^{\top} \rVert_{op}}, \log \ppn)}{ \E\lVert AA^{\top} \rVert_{op} Q_{\ppn}}
        \end{aligned}
    \end{equation}
    
    Choosing $Q_{\ppn} = \log^{3} \ppn$, and using Lemma \ref{lem_exp_aat_norm}, we conclude the proof.
    \end{proof}

    \begin{proof}[Proof of Lemma \ref{lem_exp_aat_norm}]
    For this proof, we apply the proof techniques from Lemma \ref{lem_c1} for Gaussian random variables to Sub-Gaussian random variables and extend the non-centered technique from \cref{thm_gengenc1}.

    For non-centered Sub-Gaussian random variable $X$ with mean $\mu$, the following inequalities hold with $t \in \bR$: 
    \begin{equation}
            E(e^{(X-\mu)t}) \leq e^{\frac{k^{2}}{2}t^{2}}
        \label{eq_subgauss_expxt_bnd}
    \end{equation}
    
    Building on the inequalities above, we first prove the case where $\mu = 0$ with $s, t \in \bR$.
    For centered Sub-Gaussian vector $g$, let $z=g^\top u, z'=g^\top v, \rho$-correlated. s.t. $\lVert u \rVert^{2} = \lVert v\rVert^{2} = 1$, $u^{\top}v=\rho$, then by \cref{eq_subgauss_expxt_bnd}
    \begin{equation*}
        \begin{aligned}
            \E\exp(sz+tz') &\leq \exp( \frac{k^2}{2} \lVert u\rVert^{2} s^{2} + k^{2} u^\top v st +  \frac{k^2}{2} \lVert v\rVert^{2}t^{2} ) \\
            & \leq \exp \big( \frac{k^2}{2}(s^{2} + 2\rho st + t^{2}) \big)
        \end{aligned}
    \end{equation*}
    Dividing by $\exp(\frac{k^{2}}{2}(s^{2}+t^{2}))$, then
    \begin{equation*}
        \begin{aligned}
            \E \big[ \exp( sz-\frac{k^{2}}{2}s^{2} )\exp( tz'-\frac{k^{2}}{2}t^{2} ) \big]  \leq \exp(\rho st) = \sum_{j=0}^{\infty}\frac{\rho^{j}}{j!}s^{j}t^{j}
        \end{aligned}
    \end{equation*}

    By applying proof techniques analogous to those in Lemma \ref{lem_c1}, one can derive the following: 
    \begin{equation}
        \label{eq_sg_two_hermite}
        \E H_{j}(u^{\top}g)H_{k}(v^{\top}g)  \leq j!\rho^{j}\mathbf{1}_{j=k}
    \end{equation}
    
    For the $\mu \neq 0$ case, considering a non-centered Sub-Gaussian Random vector $g$ with mean $\mu$ and a centered Sub-Gaussian Random vector $\xi$ \stt  $g=\xi+\mu$. We apply proof techniques analogous to those in \cref{thm_gengenc1}.
    
    Denote $\nu = \min(j,k)$.
    Considering $u^\top g, v^\top g$, 
    \begin{equation*}
    \begin{aligned}
        &\E[H_{j}(u^{\top}\mu+u^{\top}\xi)H_{k}(v^{\top}\mu+v^{\top}\xi)] \\ 
        &=\E[\{ \sum_{i=0}^{j}\binom{j}{i}(u^{\top}\mu)^{i} H_{j-i}(u^{\top}\xi) \} \cdot \{ \sum_{h=0}^{k}\binom{k}{h}(v^{\top}\mu)^{h} H_{k-h}(v^{\top}\xi) \}] \\
        &=\E[\sum_{q=0}^{\nu} \binom{\nu}{q}^{2} (u^{\top}\mu)^{j-q} (v^{\top}\mu)^{k-q} H_{q}(u^{\top}\xi)H_{q}(v^{\top}\xi)] \;\; \text{by \cref{eq_sg_two_hermite}} \\
        & \leq \sum_{q=0}^{\nu} \binom{\nu}{q}^{2} (u^{\top}\mu)^{j-q} (v^{\top}\mu)^{k-q} \cdot \nu!\rho^{\nu} \\
        & \leq C\min(j,k)! \\
        \end{aligned}
    \end{equation*} 
    \end{proof}

\section{Lemmas}

\begin{lemma}[Taylor expansion of Hermite polynomials from Lemma C.2 \citet{nonlin24}]
  \label{lem_her_tay}
    For any $k_1, k_2 \in \{0, 1, \cdots, \}$ and $x, y \in \mathbb{R}$,
    \begin{equation}
      H_k(x+y) = \sum^k_{j=0} \binom{k}{j}x^j H_{k-j}(y).
    \end{equation}
  \end{lemma}

\subsection{Lemmas for Norm Bounds}
The proofs of the lemmas that require justification are provided in Section~\ref{subsec_proof_lemma_suppl}.

\begin{fact}[Norm Bound for Hadamard Product from \citet{ba22}]
    \label{fact_nom_bnd_hadamad}
      For $m \in \bR^{l_1}, n \in \bR^{l_2}, M \in \bR^{l_1\times l_2}$, 
      \begin{equation}
      \begin{aligned}
        & m n^\top \odot M = \diag(m) M \diag(n) \\
        & \lVert m n^\top \odot M\rVert \leq  \lVert\diag(m)\rVert \; \lVert M\rVert \; \lVert\diag(n)\rVert  = \lVert m\rVert_{\infty} \lVert M\rVert \lVert n\rVert_{\infty}
      \end{aligned}
      \end{equation}	
\end{fact}

Using the sufficient conditions for Sub-Gaussianity via the Orlicz norm and bound assumptions on activation, the following fact holds:
\begin{fact}[Sub-Gaussian Property of Random Variables after Activation]
\label{fact_bnd_fn_sg}
  Let a Sub-Gaussian random variable $v$ \stt $\lVert v\rVert_{\psi_2} \leq k$, and bounded function $\sigma$, then $\sigma(v)$ is Sub-Gaussian, \ie 
  \begin{equation}
  \lVert\sigma(v)\rVert_{\psi_2} \leq \lVert\lambda\rVert_{\psi_2} < \infty.
  \end{equation}
\end{fact}

\begin{lemma}[Norm Bounds of Data, Gradient and Parameters]
  \label{app_lemma_nonlin_base}
      The following facts will be used in subsequent proofs.
      Remark \textit{spike direction} $\beta_{ij} \triangleq \frac{1}{n}X_{ij}^{\top}y$ in \cref{def_beta}.
      \begin{enumerate}[label=\Alph*.]
      \item $\lVert X_{ij} \rVert = O_{\mathbb{P}}(\sqrt{\ppn})$, $\lVert y \rVert =O_{\mathbb{P}}(\sqrt{\ppn})$, $\lVert \beta_{ij} \rVert =O_{\mathbb{P}}(1)$
      \item $\lVert X_{ij}\beta_{ij} a_{ij} \rVert = \lVert X\beta_{ij} \rVert_{2} \lVert a_{ij} \rVert_{2}=O_{\mathbb{P}}(\sqrt{\ppn})$ 
      \item $\lVert W_{0} \rVert = O_{\mathbb{P}}(1)$, $\lVert W \rVert = \lVert W_{0}+G \rVert \leq \lVert W_{0} \rVert + \lVert G \rVert = O_{\mathbb{P}}(1)$
      \item $\lVert X_{ij}G \rVert = O_{\mathbb{P}}(\sqrt{\ppn})$
      \item $M_a \triangleq \lVert a_{ij} \rVert_{\infty} = \max_{1\leq k \leq \ppN} |a_{ij}[k]| \leq  \frac{C \log^{1/2} \ppn}{\sqrt{\ppn}}$ w.p $1-2ne^{-c \log \ppn}$ 
      \item $M_b \triangleq \lVert  X \beta \rVert_{\infty} =  \max_{1\leq k \leq \ppn} |< X [k], \beta>| \leq C \log^{1/2} \ppn $, \\ w.p. $1-2\ppn e^{-c \log \ppn}$ 
      \item $M_{W_0} \triangleq \sup_{k\geq 1} \lVert (W_0 W_0^\top)^{\circ k} \rVert \leq C $ w.p. $1-o(1)$
      \item $\lVert A^{\circ k}\rVert \leq \lVert A\rVert^k$
      \end{enumerate}
      \end{lemma}      
  
  \begin{fact}[Bounds of Norms of Vectors and Matrices]
  \label{fact_norm_bound_for_nonlin}
    For any vector $u, v$ and any matrix $A, B$ 
    \begin{enumerate}[label=\Alph*.]
        \item $\lVert uv^{\top} \rVert_{op} = \lVert u \rVert_{2} \lVert v \rVert_{2}$
        \item $\lVert u \rVert_{\infty} \leq \lVert u \rVert_{2} \leq \sqrt{\ppn} \lVert u \rVert _{\infty}$
        \item $\lVert u^{\circ k} \rVert \leq \lVert u \rVert^{k}$
        \item $ \lVert u^{\circ k} \rVert_{2} \leq \sqrt{\ppn} \lVert u^{\circ k} \rVert_{\infty} \leq \sqrt{\ppn} \max_{i}(|u_{i}^{k}|) = \sqrt{\ppn}(\max_{i}|u_{i}|)^{k} = \sqrt{\ppn}\lVert u \rVert_{\infty}^{k}$ 
        \item Schur Product Theorem \begin{equation} \lVert A \circ B \rVert_{op} = \sup_{\lVert x \rVert=1} tr(A^{\top}\diag(x)B \diag(x)) \leq \lVert A \rVert_{op}  \cdot \lVert B \rVert_{op} \end{equation}
    \end{enumerate}
    \end{fact}

\begin{lemma}[Probabilistic Bound on the Inf Norm of Sub-Gaussian Random Vector]
    \label{lemma_infnorm_sg}
     For Sub-Gaussian R.V. $a$, \begin{equation} \bP( \lVert a\rVert_\infty \leq t/\sqrt{\ppN}) \geq 1 - 2\ppN e^{-ct^2}\end{equation}
   \end{lemma}
   
\begin{lemma}[Operator Norm Bound of Random Matrices]
  \label{lem_opnorm_a_bnd}
  Given random matrix $A$, Following statement holds,
  \begin{equation} \mathbb{P}(\lVert A \rVert_{op} \geq t) \leq \mathbb{P}(\lVert \frac{1}{\ppn}AA^{\top} - EAA^{\top} \rVert_{op} \geq \frac{t^{2}}{\ppn} - \lVert EAA^{\top} \rVert_{op})\end{equation}
  \end{lemma}

\subsection{Proofs of Lemma \ref{app_lemma_nonlin_base}, \ref{lemma_infnorm_sg}, and \ref{lem_opnorm_a_bnd}}
\label{subsec_proof_lemma_suppl}
\begin{proof}[proof of Lemma \ref{app_lemma_nonlin_base}]
          It is evident from Lemma \ref{lem_opn_bnd}, \cref{eq_a_bound_l2} in the proportional regime that \textit{A, B, C,} and \textit{D} hold.
          We employ proof techniques adapted from \citet{nonlin24} to prove \textit{E, F,} and \textit{G}.
          For \textit{E}, by Lemma \ref{lemma_infnorm_sg}, with $t=\log^{\frac{1}{2}} \ppn$, $ M_{a} \leq \frac{C\log^{\frac{1}{2}}\ppn}{\sqrt{\ppn}}$, w.p. $1-o(1)$.
           
          For \textit{F}, 
          \begin{equation}
              \begin{aligned}
                  &\mathbb{P}(C|x^{\top}\beta| \geq t) = \mathbb{P}(C|x^{\top}\beta-Ex^{\top}\beta+Ex^{\top}\beta| \geq t) \\
                  & \leq \mathbb{P}(C|x^{\top}\beta-Ex^{\top}\beta| \geq t-C|Ex^{\top}\beta|) \leq 2\exp(-ct^{2}).
              \end{aligned}
          \end{equation}
          Then, $\mathbb{P}(|x^{\top}\beta| \geq t) \leq 2\exp(-c(t-Ex^{\top}\beta)^{2}) \leq 2\exp(-ct^{2})$.
          
          Therefore, $M_{b} \leq C\log^{\frac{1}{2}}n$, w.p. $1-o(1)$ with $t=\log^{\frac{1}{2}} \ppn$.
          
          For \textit{G}, refer \citet{nonlin24}. For \textit{H}, refer \citet{bs10} Corollary A.21. 
      \end{proof}

   \begin{proof}[proof of Lemma \ref{lemma_infnorm_sg}]
     We use the Hoeffding inequality such that
     \begin{equation}
       \begin{aligned}
         &\bP(\lVert a\rVert_\infty \geq \frac{t}{\sqrt{\ppN}}) = \bP\biggl(\max_i |a_i| \geq \frac{t}{\sqrt{\ppN}}\biggr) \leq \bP\biggl( \bigcup_i \{|a_i| \geq \frac{t}{\sqrt{\ppN}} \}\biggr) \leq \sum_i \bP\biggl(|a_i| \geq \frac{t}{\sqrt{\ppN}}\biggr) \\
         &\overset{\text{i.i.d.}}{=} \ppN \bP\biggl(\lvert a_i\rvert \geq \frac{t}{\sqrt{\ppN}}\biggr)  = \bP(|\sqrt{\ppN} a_i| \geq t) \leq 2\ppN \exp(-ct^2) 
       \end{aligned}
     \end{equation}
   \end{proof}
   
     \begin{proof}[Proof of Lemma \ref{lem_opnorm_a_bnd}]
  We use the properties of the norm.
  \begin{equation}
      \begin{aligned}
          \mathbb{P}(\lVert A \rVert_{op} \geq t) &= \mathbb{P}(\lVert A \rVert_{op}^{2} \geq t^{2}) =\mathbb{P}(\lVert \frac{1}{\ppn}AA^{\top} \rVert_{op} \geq \frac{t^{2}}{\ppn}) \\
          &=\mathbb{P}(\lVert \frac{1}{\ppn}AA^{\top} - \E AA^{\top} +  \E AA^{\top} \rVert_{op} \geq \frac{t^{2}}{\ppn}) \\
          &\leq \mathbb{P}(\lVert \frac{1}{\ppn}AA^{\top} - \E AA^{\top} \rVert_{op} + \lVert \E AA^{\top} \rVert_{op} \geq \frac{t^{2}}{\ppn}) \\
          & =\mathbb{P}(\lVert \frac{1}{\ppn}AA^{\top} - \E(AA^{\top}) \rVert_{op} \geq \frac{t^{2}}{\ppn} - \E \lVert AA^{\top} \rVert_{op})
      \end{aligned}
  \end{equation}
  \end{proof}

\subsection{Expectation of the Polynomial form of Two Gaussian Random Variables}

We first introduce Isserlis' theorem. This theorem allows the expectation of the product of centered Gaussian random variables to be expressed as a product of covariances, making the computation feasible.
\begin{theorem} [Isserlis' Theorem \citep{isserlis18ona, vignat2011a-generalized-i}]
\label{thm_iss}
	Let $X = (X_1, \cdots, X_d)$ Gaussian random vector \stt $\E[X] = 0$
, and let $A = \{ \alpha_1, \cdots, \alpha_N\}$ be set of integers \stt $1 \leq \alpha_i \leq d$, $\forall i$.
Denote $X_A = \prod_{\alpha_i \in A} X_{\alpha_i}$, and $X_\emptyset = 1$. Let $\prod(A)$ denote partitions of $A$ into disjoint pairs, and $\sigma \in \prod (A)$ is a pair. 
\begin{equation}
	\E[X_A] = \sum_{\sigma \in \prod(A)} \prod_{(i, j) \in \sigma} \E[X_{\alpha_i} X_{\alpha_{j}}] \indi{d \text{ is even}}.
\end{equation}
\end{theorem}

\begin{lemma}[Moment of Centered Bivariate Gaussian Variables]
  \label{lem_wick_app}
    For $d \in \mathbb{N}$, $u, v \in \mathbb{R}^d$, $g \sim \mathcal{N}(0, I_{d})$, $\bar Z_1 = \langle u, g \rangle$, $\bar Z_2 = \langle v, g \rangle $.
    \begin{equation}
    \binom{\bar Z_1}{\bar Z_2} \sim \mathcal{N} \Bigg( \binom{0}{0}, 
    \begin{pmatrix}
      \lVert u\rVert^2 & \langle u, v \rangle  \\
       \langle v, u \rangle & \lVert v\rVert^2
    \end{pmatrix} \Bigg)
  \end{equation}
  
  $X_{\alpha_i}$ is defined at Thm. \ref{thm_iss}
  
   \begin{equation}
     \begin{aligned}
       & \E_{\bar Z_1, \bar Z_2}[H_j(\bar Z_1) \bar Z_2^k] \\
       &= j! \sum^{\floor{\frac{j}{2}}}_{m=0} \frac{(-1)^m}{m! (j-2m)! 2^m} \sum_{\sigma \in \prod(\{ \{\bar Z_1\} \times j-2m \} \cup  \{ \{ \bar Z_2\} \times k \} \})} \prod_{(p, q) \in \sigma} \E[X_{\alpha_p} X_{\alpha_{q}}] \indi{j+k - 2m  \text{ is even} } \\ 
       & \E_{  \bar Z_1, \bar Z_2}[\bar Z_1^j \bar Z_2^k] \\
       &= \sum_{\sigma \in \prod(\{ \{ \bar Z_1\} \times j \} \cup  \{ \{ \bar Z_2\} \times k \} \})} \prod_{(p, q) \in \sigma} \E[X_{\alpha_p} X_{\alpha_q}] \indi{j+k  \text{ is even} }
     \end{aligned}
    \end{equation}
  \end{lemma}
  
  \begin{proof}
    By the explicit formula of Hermite polynomials
    \begin{equation}
      \begin{aligned}
        \E_{\bar Z_1, \bar Z_2}[H_j(\bar Z_1) (\bar Z_2)^k] = j! \sum^{\floor{\frac{j}{2}}}_{m=0} \frac{(-1)^m}{m! (j-2m)! 2^m} \E_{\bar Z_1, \bar Z_2}[\bar Z_1^{j-2m}\bar Z_2^k]  
      \end{aligned}
    \end{equation}
    
    Therefore, we need to figure out $\E_{\bar Z_1, \bar Z_2}[ \bar Z_1^{p} \bar Z_2^q]$. We know $ \bar Z_1,\bar  Z_2$ is a mean-zero Gaussian. Thus, we can apply \cref {thm_iss} with $A =  \{ \{\bar Z_1\} \times p \} \cup  \{ \{\bar Z_2\} \times q \} \}$, 
  $\E[\bar Z_1^p \bar Z_2^q] = \sum_{\sigma \in \prod(A)} \prod_{(\tau, \upsilon) \in \sigma} \E[X_{\alpha_\tau} X_{\alpha_{\upsilon}}]. \indi{p+q \text{ is even}}$
    
  \end{proof}
  
  \begin{corollary}[Corollary of Lemma \ref{lem_wick_app}, Moment of Centered Univariate Gaussian Variables]
    \label{coll_centgausexp}
    Remark $Z_1 \sim \mathcal{N}(0, \lVert u \rVert^2)$
    For the case $k=0$,
    \begin{equation}
      \E_{  \bar Z_1}[\bar Z_1^j ] = \lVert u \rVert^j (j-1)!! \indi{j  \text{ is even} }
    \end{equation}
    \end{corollary}
    \begin{proof}
      \begin{equation}
    \begin{aligned}
      &\E_{  \bar Z_1, \bar Z_2}[\bar Z_1^j \bar Z_2^k] =\E_{  \bar Z_1}[\bar Z_1^j ] = \sum_{\sigma \in \prod( \{ \bar Z_1\} \times j \}  )} \prod_{(p, q) \in \sigma} \E[X_{\alpha_p} X_{\alpha_q}] \indi{j  \text{ is even} } \\
      &=\sum_{\sigma \in \prod( \{ \bar Z_1\} \times j \}  )} \prod_{(p, q) \in \sigma} \lVert u \rVert^2 \indi{j  \text{ is even} } = \sum_{\sigma \in \prod( \{ \bar Z_1\} \times j \}  )}  \lVert u \rVert^j \indi{j  \text{ is even} } = (j-1)!!  \lVert u \rVert^j \indi{j  \text{ is even} }
    \end{aligned}
    \end{equation}
    \end{proof}

The following Corollary, which calculates the Expectation of the Power of a Gaussian Random Variable, can be derived using the binomial expansion with the reparametrization technique and Corollary \ref{coll_centgausexp}. It corresponds to the case \( k = 0 \) in Lemma \ref{lem_wick_app}.
\begin{corollary}
[Corollary of Lemma \ref{lem_wick_app}, Moments of Gaussian Variables]
\label{col_poly_gauss_exp}
Given $\omega \in \mathbb{R}^d$, let Gaussian Random Variable $Z \sim \mathcal{N}(\mu^\top \omega, \lVert \omega\rVert^2)$, then
	\begin{equation}
	\begin{aligned}
		\E_{Z}(Z)^k	&= \sum^k_{t=0} \binom{k}{t}  (\mu^\top \omega)^{k-t} \E_{\bar{Z} \sim \mathcal{N}(0, \lVert \omega\rVert^2)}  [\bar Z^{\top}] \\ 
		&=\sum^k_{t=0} \binom{k}{t}  (\mu^\top \omega)^{k-t}(t-1)!! \cdot \lVert \omega\rVert^{\top} \indi{t \text{ is even }}.
	\end{aligned}
\end{equation}
\end{corollary}

The following Corollary, which computes the Gaussian expectation of Hermite polynomials, is derived from the explicit form of Hermite polynomials and Corollary \ref{coll_centgausexp}. It corresponds to the case \( k = 0 \) in \cref{thm_gengenc1}.

\begin{corollary}[Corollary of \cref{thm_gengenc1} Gaussian Expectation of Hermite Polynomials]
\label{col_exp_single_hermit}
Given $\omega \in \mathbb{S}^{d-1}$, let Gaussian Random Variable $Z \sim \mathcal{N}(\mu^\top \omega, 1)$, then
\begin{equation}
\begin{aligned}
	\E_x[H_k(\omega^\top x)] &= \E_{\xi \sim \mathcal{N}(0, 1)}  [H_k(\omega ^\top \mu + \xi )] \\
	& = \sum^k_{j=0} \binom{k}{j} (\omega^\top \mu)^{\circ j} E[ H_k( \xi)  H_0(\xi)   ] = (\omega^\top \mu )^k
\end{aligned}
\end{equation}
\end{corollary}

\chapter{Lemmas of Sub-Gaussian Distribution}
\label{app_sec_trun_subg}

For a more detailed explanation and well-known results of the Sub-Gaussian we used, please refer to \citet{ver10, ver18}.
We show below that the truncated Gaussian distribution utilized in our synthetic data experiments is a Sub-Gaussian distribution.

The following lemmas serve distinct purposes:
Lemma \ref{lem_tg_sg} is employed to verify the sub-Gaussianity of Data 2 in Expr. \RNum{1}, \RNum{2} and \RNum{3}
Lemma \ref{lem_noncensg} establishes a key property that is instrumental throughout the entirety of our proof.
Lemmas \ref{lem_opn_bnd} and \ref{lem_opn_exp} provide the necessary extensions of the results by \citet{ba22} and \citet{nonlin24} to settings involving non-centered sub-Gaussian distributions.

\begin{lemma}[Sub-Gaussian Property of Truncated Gaussian]
\label{lem_tg_sg}
The truncated Gaussian distribution has support on $(a,b)$ \stt $a,b \in (-\infty, \infty)$ is Sub-Gaussian. 
\end{lemma}
\begin{proof}
Denote $\mathcal{N}_{(a,b)}(0, \sigma^2)$ is Truncated Gaussian distribution which have support on $(a,b)$ \stt $a,b \in (-\infty, \infty)$. 
We utilize sufficient conditions for Sub-Gaussian distributions based on their tail structure.
	support ($\mathcal{N}_{(a,b)}(0, \sigma^2)$) $\subset \mathbb{R}^d$. Therefore, $\mathbb{P}(|X| \geq t)$ \stt $X \sim \mathcal{N}_{(a,b)}(0, \sigma^2) $ has the same tail behavior as Gaussian, and Gaussian is Sub-Gaussian.
\end{proof}

\section{Generalization of centered Sub-Gaussian results toward non-centered}
We verify below that the results on centered Sub-Gaussian distributions from \citet{ver18} can be extended to non-centered Sub-Gaussian distributions.

\begin{lemma}[Sub-Gaussian Property of Sum of non-centered Sub-Gaussian]
\label{lem_noncensg}
 The sum of non-centered Sub-Gaussian random variables is Sub-Gaussian.
\end{lemma}

\begin{proof}
	If the Orlicz 2 norm is bounded $\lVert X\rVert_{\psi_2} < \infty$, then X is Sub-Gaussian. Also, $\lVert \E X\rVert_{\psi_2} \leq C\lVert X\rVert_{\psi_2}$,  and the sum of the centered Sub-Gaussian random variable is Sub-Gaussian.
	We show $\lVert\sum X_i \rVert_{\psi_2} < \infty $, \stt X is non-centered Sub-Gaussian.
	\begin{equation}
		\begin{aligned}
			&\lVert \sum X_i \rVert_{\psi_2} \leq \lVert \sum (X_i - \E X_i)\rVert_{\psi_2} + \lVert \sum \E X_i\rVert_{\psi_2} \\
			&\leq \lVert \sum (X_i - \E X_i)\rVert_{\psi_2} + \sum  \lVert \E X_i\rVert_{\psi_2} \\
			&\leq \lVert \sum (X_i - \E X_i)\rVert_{\psi_2} + C \sum  \lVert X_i\rVert_{\psi_2} <\infty
		\end{aligned}
	\end{equation}
\end{proof}

\begin{lemma}[Operator norm bound for non-centered Sub-Gaussian matrix, generalization of 4.4.5 in  \citet{ver18}]
 \label{lem_opn_bnd}
let $A \in \mathbb{R}^{m \times n}$, $A[i][j]$ is independent, non-centered Sub-Gaussian. $\forall t > 0$, 
\begin{equation}
\begin{aligned}
	\lVert A\rVert \leq CK(\sqrt{m} + \sqrt{n} + t) \text{ w.p. } 1-\exp(-t^2) \\
	\text{Alternatively, }\lVert A\rVert \leq CK(\sqrt{m + n} + t) \text{ w.p. } 1-\exp(-t^2)
\end{aligned}
\end{equation}
$K = \max_{i,j} \lVert A[i][j] \rVert_{\psi_2}$
\end{lemma}

\begin{lemma}[Expectation of operator norm for non-centered Sub-Gaussian matrix generalization of 4.4.6 in \citet{ver18}]
\label{lem_opn_exp}
	\begin{equation}
	\begin{aligned}
	\E \lVert A \rVert \leq CK(\sqrt{m} + \sqrt{n})  \\
	\text{Alternatively, } \E \lVert A \rVert \leq CK(\sqrt{m + n}), && \text{and}, \; \E \lVert A \rVert^2 \leq C(m + n)
		\end{aligned}
\end{equation}
\end{lemma}

\begin{proof}[Proof of Lemma \ref{lem_opn_bnd} and Lemma \ref{lem_opn_exp}]
	Based on the result of Lemma \ref{lem_noncensg}, one can follow the same proof process of \citet{ver18}
\end{proof}

\chapter{Results of Expectation of Hermite Polynomials}
\label{app_chp_hermite}
The non-standard Gaussian expectation of the product of two Hermite polynomials is computed as follows.
It is a generalization of the results of standard Gaussian distributions in \citet{od14, nonlin24} into a generalized multivariate Gaussian.
These provide a useful analysis tool for Hermite polynomials and may offer a foundation for broader applications in future works involving nonlinear activations decomposable into Hermite polynomials under the assumption of a multivariate Gaussian distribution.
We start with previously known facts and derive our generalized results.

\section{Expectation of a product of two Hermite polynomials}

Here is the result of the expectation of the product of two Hermite polynomials, obtained by utilizing the orthogonality of Hermite polynomials with bivariate centered unit-variance correlated random variables.

\begin{lemma}[Gaussian Expectation of the Product of Two Hermite Polynomials from Lemma C.1 \citet{nonlin24}] 
\label{lem_c1}
See also derivation in Chapter 11.2 \citet{od14}.
	
Let $(Z_1, Z_2)$ be jointly Gaussian with $\E[Z_1] = \E[Z_2] = 0$, $\E[Z_1^2] = \E[Z_2^2] = 1$, and $\E[Z_1Z_2] = \rho$. Then for any $k_1, k_2 \in \{0, 1, \cdots, \}$
\begin{equation} \E[H_{k_1} (Z_1) H_{k_2} (Z_2)] = k_1! \rho^{k_1} \indi{k_1=k_2} \end{equation}

In the other form, for $d \in \mathbb{N}$, $Z \sim \mathcal{N}(0, I_{d})$, $a, b \in  \mathbb{S}^{d-1}$,
\begin{equation} \E[H_{k_1} (Z^\top a) H_{k_2} (Z^\top b)] = k_1! (a^\top b)^{k_1} \indi{k_1=k_2} \end{equation}
	
\end{lemma}

We extend Lemma \ref{lem_c1} to vector form for application in multiple dimensions.

\begin{fact}[Vector Form of Lemma \ref{lem_c1}]
\label{fact_mat_hermit}
Let $W \in \mathbb{R}^{d\times N}$ \stt $\forall i\; W[i] \in \mathbb{S}^{d-1}$.
For $Z \sim \mathcal{N}(0, I)$, 
\begin{equation}
	\E_{Z\sim \mathcal{N}(0,1)} [H_j(W^\top Z) H_k(W^\top Z)^\top] = k! (W^\top W)^{\circ j} \indi{j=k}
\end{equation}	
\begin{equation}
	\E_{Z\sim \mathcal{N}(0,1)} [H_j(W^\top Z)^\top H_k(W^\top Z)] = k! \sum \lVert W[i] \rVert^{2j} \indi{j=k} = k!N \indi{j=k}
\end{equation}	
\end{fact}
\begin{proof}
	We apply $H_j$ element-wise. We can acquire the above result by Lemma \ref{lem_c1}.
\end{proof}

The following remark presents a modified condition of Lemma \ref{lem_c1} for the case where \(a, b \notin \mathbb{S}^{d-1}\) in Lemma \ref{lem_c1}. In this case, the variances of \(Z^\top a\) and \(Z^\top b\) are not equal to 1, and the covariance may exceed the bounds \([-1, 1]\). Under this condition, we will compute the expectation of the product of two Hermite polynomials as in Lemma \ref{lem_c1}.

\begin{remark}[the modified condition of Lemma \ref{lem_c1}]
\label{fact_condi}

For $d \in \mathbb{N}$, $u, v \in \mathbb{R}^d$, $Z \sim \mathcal{N}(0, I_{d})$, 

$Z_1 = \langle u, Z \rangle \sim \mathcal{N}(0, \lVert u \rVert^2_2)$, $Z_2 = \langle v, Z \rangle \sim \mathcal{N}(0, \lVert v \rVert^2_2)$.

Then, $Z_1, Z_2$ is $\rho=\triangleq \langle \frac{u}{ \lVert u\rVert }, \frac{v}{\lVert v \rVert} \rangle$ - correlated
\begin{equation}
		 \text{corr}(Z_1, Z_2) =\frac{\E_Z \langle u, Z\rangle \langle v, Z\rangle}{\lVert u\rVert \; \lVert v \rVert}
		  = \frac{\langle u, v\rangle}{\lVert u\rVert \; \lVert v\rVert}
\end{equation}

Additionally, \begin{equation}
	\binom{Z_1}{Z_2} \sim \mathcal{N} \Bigg( \binom{0}{0}, 
	\begin{pmatrix}
		\lVert u \rVert^2 &  \langle u, v \rangle \\
		\langle v, u \rangle & \lVert v \rVert^2
	\end{pmatrix} \Bigg)
\end{equation}

\end{remark}

Now, we generalize the unit variance distribution assumptions so that Lemma \ref{lem_c1} holds for arbitrary vectors as in Remark \ref{fact_condi}. This could allow the networks' weights to become analyzable when they go beyond the assumption of lying on the unit spheres. 

\begin{theorem} [Generalization of Lemma \ref{lem_c1} for non unit variance Gaussian distribution as Remark \ref{fact_condi}]
\label{thm_genc1}
For $d \in \mathbb{N}$, $u, v \in \mathbb{R}^d$, $g \sim \mathcal{N}(0, I_{d})$, $\langle u, g\rangle \sim \mathcal{N}(0, \lVert u \rVert^2_2)$, $\langle v, g \rangle \sim \mathcal{N}(0, \lVert v \rVert^2_2)$.

\begin{equation}
\begin{aligned}
& \E_g[H_j(u^\top g) H_k(v^\top g)] \\ 
 & =   \frac{j! \langle u, v \rangle^j }{\lVert u\rVert^2 \lVert v\rVert^2} \indi{j=k}  - \frac{ (\lVert u \rVert^2 - 1 )  (\lVert v \rVert^2 - 1)}{\lVert u\rVert^2 \lVert v \rVert^2} \E_g[  (v^\top g)^k (u^\top g)^j ] \\
 & + \frac{(\lVert v \lVert^2 -1) }{\lVert v \rVert^2}  \E_g[ H_j(u^\top g)  (v^\top g)^k] 
 + \frac{(\lVert u\rVert^2 -1) }{\lVert u \rVert^2} \E_g[ H_k(v^\top g) (u^\top g)^j] \\
 \end{aligned}
\end{equation}

\end{theorem}

\begin{remark}[Unit-variance case of Theorem \ref{thm_genc1}]
        The same results can be derived as in Lemma \ref{lem_c1} when the variance is $1$ in Thm. \ref{thm_genc1}.
	
\end{remark}

\begin{proof}[Proof of Theorem \ref{thm_genc1}]
  (Generalize Chapter 11.2 \citet{od14}'s derivation to non-unit variance)

\textbf{$\E_{z \sim \mathcal{N}(0, \sigma^2)}[e^{tz}]$ study}

First, we study about $\E_{g \sim \mathcal{N}(0, \sigma^2)}[e^{tg}]$ in order to analysis non-unit variance case.
\begin{equation}
\label{eqn_nonunit}
	\begin{aligned}
		\E_{g \sim \mathcal{N}(0, \sigma^2)}[e^{tg}] &= \frac{1}{\sqrt{2 \pi} \sigma} \int e^{tg} e^{- \frac{g^2}{2\sigma^2}} dg \\
		& =\frac{1}{\sqrt{2 \pi} \sigma} e^{\frac{1}{2} t^2} \int \exp (- \frac{(g-\sigma^2t)^2}{2\sigma^2})& \text{complete square} \\
		&= e^{\frac{1}{2}t^2}
	\end{aligned}
\end{equation}

\textbf{$\E_{Z, Z'} [\exp(sZ + tZ')]$ study}

Studying $\E_{Z, Z'} [\exp(sZ + tZ')]$, we can derive what we need to show.

\begin{equation}
	\begin{aligned}
		\E_{Z, Z'} \Bigg[\exp(sZ + tZ') \Bigg] &= \E_{g\sim \mathcal{N}(0, I)} \Bigg[\exp \big( s \langle u, g \rangle \big) + \exp \big(t  \langle v, g \rangle \big) \Bigg] \\
		&= \prod_i \E_{g\sim \mathcal{N}(0, 1)} \Bigg[ \exp \big( (s u_i + t v_i)g_i \big) \Bigg] \quad \text{Use \cref{eqn_nonunit}} \\
		& = \prod_i \exp \big(\frac{1}{2} (su_i + tv_i)^2 \big) = \prod_i \exp \big(\frac{1}{2} s^2 \lVert u \rVert^2 + \langle u, v\rangle st + \frac{1}{2}t^2 \lVert v\rVert ^2 \big)
	\end{aligned}
\end{equation}
Therefore, 
\begin{equation}
	 \exp \big(\langle u, v\rangle st \big) = \E_g \Bigg[\exp \big(s u^\top g - \frac{1}{2} s^2 \lVert u\rVert^2 \big) \exp \big(t v^\top g - \frac{1}{2} t^2 \lVert v\rVert^2 \big) \Bigg].
\end{equation}

\begin{fact}[Facts for the Proof of Lemma \ref{thm_genc1}]
	One can verify the propositions below with simple calculations. \\
Let $P_j(z) + z^j = H_j(z)$, $C_u = \lVert u \rVert^2 -1$, $a>0$. \\
Let $f(s) = \exp(sz - \frac{1}{2} s^2)$, $\bar f(s) = \exp(sz - \frac{1}{2} as^2)$, then
\begin{enumerate}[label=\Alph*.]
\item 	By Taylor expansion, $\exp( \langle u, v \rangle st) = \sum^\infty_{j=0} \frac{1}{j!} \langle u, v\rangle^j s^j t^j$.
\item By Taylor expansion, $\bar f(s) = \sum^\infty_{j=0} \frac{1}{j!} \bar{f}^{(n)}(0) s^j$
\item $\bar{f}^{(n)}(0) = H_n(z) + C_u P_n(z)$
\end{enumerate}

\end{fact}

By using the fact that $\exp \big( \langle u, v \rangle st \big) = \E_g \big[\exp(s u^\top g - \frac{1}{2} s^2 \lVert u \rVert^2) \exp(t v^\top g - \frac{1}{2} t^2 \lVert v \rVert^2) \big]$, we can eliminate the different orders of $s$ $t$ by a Taylor expansion and equating all monomials of the resulting polynomials.
\begin{equation}
	\begin{aligned}
	& j! \langle u, v\rangle^j \indi{j=k}	 = \E_g\Big[ (H_j(u^\top g)  + P_j(u^\top g) C_u  )  (H_j(v^\top g)  + P_j(v^\top g) C_v  )\Big] \\
	& = \E_g\Big[ (H_j(u^\top g)  + (H_j(u^\top g) -(u^\top g)^j) C_u  )  (H_j(v^\top g)  + ( H_j(v^\top g) - (v^\top g)^j ) C_v  )\Big] \\
	& = \lVert u \rVert^2 \lVert v\rVert^2 \E_g \Big[H_j(u^\top g) H_j(v^\top g) \Big]  + (\lVert u\rVert^2 - 1 )  (\lVert v \rVert^2 - 1) \E_g \Big[  (v^\top g)^j (u^\top g)^j \Big] \\ 
	& \; - \lVert u\rVert^2 (\lVert v \rVert^2 -1) \E_g \Big[ H_j(u^\top g)  (v^\top g)^j \Big] - \lVert v \rVert^2 (\lVert u \rVert^2 -1) \E_g \Big[ H_j(v^\top g) (u^\top g)^j \Big]
	\end{aligned}
	\label{eq_hermite_poly_prod_exp}
\end{equation}

Therefore, \begin{equation}
\begin{aligned}
& \E_g \Big[H_j(u^\top g) H_j(v^\top g) \Big] \\
 & =   \frac{j! \langle u, v \rangle ^j }{\lVert u \rVert^2 \lVert v \rVert^2} \indi{j=k}  - \frac{ (\lVert u \rVert^2 - 1 )  (\lVert v \rVert^2 - 1)}{\lVert u \rVert^2 \lVert v\rVert^2} \E_g \Big[  (v^\top g)^j (u^\top g)^j \Big] \\
 & + \frac{(\lVert v \rVert^2 -1) }{\lVert v\rVert^2}  \E_g\Big[ H_j(u^\top g)  (v^\top g)^j \Big] 
 + \frac{(\lVert u \rVert^2 -1) }{\lVert u \rVert^2} \E_g \Big[ H_j(v^\top g) (u^\top g)^j \Big] \\
 \end{aligned}
\end{equation}

Note that the result of Lemma \ref{lem_wick_app} can be applied for the concrete calculation of results in Theorem \ref{thm_genc1} and conclude the proof.
\end{proof}

\section{Expectation of a product of two Hermite polynomials---Generalization toward non-centered Gaussian}
\label{app_sec_dual_gen_hermite}

We will change Theorem \ref{thm_genc1} and Lemma \ref{lem_wick_app} to adopt a generalized Gaussian assumption with non-centered mean.

\begin{theorem} [Generalization of Thm. \ref{thm_genc1} for any Gaussian distribution] \label{thm_gengenc1}
For $d \in \mathbb{N}$, $u, v \in \mathbb{R}^d$, $\xi \sim \mathcal{N}(0,1)$, $g \sim \mathcal{N}(\mu, \Sigma)$, $Z_1 = \langle u, g \rangle \sim \mathcal{N}(\mu^\top u, u^\top \Sigma u)$, $Z_2 = \langle v, g \rangle  \sim \mathcal{N}(\mu^\top v, v^\top \Sigma v)$.
\begin{equation}
\label{eqn_two_hermit_poly_exp}
	\begin{aligned}
		& \E_g[H_j(Z_1) H_k(Z_2)]  \\
		 &= \sum^j_{\alpha=0} \sum^k_{\beta=0} \binom{j}{\alpha}\binom{k}{\beta} (u^\top \mu)^\alpha   (v^\top \mu)^\beta \\
		  & \times \Bigg[ \frac{(j-\alpha)! (u^\top\Sigma v )^{j-\alpha} }{u^\top\Sigma u  v^\top\Sigma v} \indi{j-\alpha=k-\beta}  \\
          & \quad \quad \quad - \frac{ (u^\top\Sigma u  - 1 )  (v^\top\Sigma v - 1)}{u^\top\Sigma u  v^\top\Sigma v} \E_g[ (\sqrt{u^\top \Sigma u} \xi)^{j-\alpha} (\sqrt{v^\top \Sigma v} \xi)^{k-\beta} ] \\
        & \quad \quad \quad  + \frac{(v^\top\Sigma v -1) }{v^\top\Sigma v }  \E_g[ H_{j-\alpha}(\sqrt{u^\top \Sigma u} \xi)  (\sqrt{v^\top \Sigma v} \xi)^{k-\beta}] \\ 
        & \quad \quad \quad + \frac{(u^\top\Sigma u  -1) }{u^\top\Sigma u } \E_g[ (\sqrt{u^\top \Sigma u} \xi)^{j-\alpha} H_{k-\beta}(\sqrt{v^\top \Sigma v} \xi) ] \Bigg]
	\end{aligned}	 
	\end{equation}
	
\end{theorem}

\begin{proof}[Proof of Theorem \ref{thm_gengenc1}]
	By reparametrization \ie $Z_1 = \sqrt{u^\top \Sigma u} \xi + u^\top \mu$, $Z_2 = \sqrt{v^\top \Sigma v} \xi + v^\top \mu$, and Lemma \ref{lem_her_tay},
	 \begin{equation}
	H_j( \sqrt{u^\top \Sigma u} \xi + u^\top \mu) = \sum^j_{\alpha=0} \binom{j}{\alpha} (u^\top \mu)^\alpha H_{j-\alpha} (\sqrt{\mu^\top \Sigma u} \xi). 
\end{equation}

	\begin{equation}
	\begin{aligned}
		& \E_g[H_j(u^\top g) H_k(v^\top g)] = \E_{\xi} [H_j( \sqrt{u^\top \Sigma u} \xi + u^\top \mu)  H_k( \sqrt{v^\top \Sigma v} \xi + v^\top \mu) ]  \\
		&= \E_{\xi}  \Big[ \sum^j_{\alpha=0} \binom{j}{\alpha} (u^\top \mu)^\alpha H_{j-\alpha} (\sqrt{\mu^\top \Sigma u} \xi)  \Big]
		 \Big[ \sum^k_{\beta=0} \binom{k}{\beta} (v^\top \mu)^\beta H_{k-\beta} (\sqrt{\mu^\top \Sigma v} \xi) \big] \\
		 &= \sum^j_{\alpha=0} \sum^k_{\beta=0} \binom{j}{\alpha}\binom{k}{\beta} (u^\top \mu)^\alpha   (v^\top \mu)^\beta \E_{\xi} [    H_{j-\alpha} (\sqrt{\mu^\top \Sigma u} \xi)    H_{k-\beta} (\sqrt{\mu^\top \Sigma v} \xi)  ]
	\end{aligned}	 
	\end{equation}

	Use the same proof technique as \cref{thm_genc1}, with 	$$
	\binom{\sqrt{u^\top \Sigma u} \xi }{\sqrt{v^\top \Sigma v} \xi} \sim \mathcal{N} \Bigg( \binom{0}{0}, 
	\begin{pmatrix}
		u^\top\Sigma u  & u^\top\Sigma v \\
		v^\top\Sigma u& v^\top\Sigma v
	\end{pmatrix} \Bigg). $$

	\begin{equation}
\begin{aligned}
& \E_\xi[H_{j-\alpha}(\sqrt{u^\top \Sigma u} \xi) H_{k-\beta}(\sqrt{v^\top \Sigma v} \xi)] \\ 
 & =   \frac{(j-\alpha)! (u^\top\Sigma v )^{j-\alpha} }{u^\top\Sigma u  v^\top\Sigma v} \indi{j-\alpha=k-\beta}  \\
 & \quad \quad \quad - \frac{ (u^\top\Sigma u  - 1 )  (v^\top\Sigma v - 1)}{u^\top\Sigma u  v^\top\Sigma v} \E_g[ (\sqrt{u^\top \Sigma u} \xi)^{j-\alpha} (\sqrt{v^\top \Sigma v} \xi)^{k-\beta} ] \\
 & \quad \quad \quad  + \frac{(v^\top\Sigma v -1) }{v^\top\Sigma v }  \E_g[ H_{j-\alpha}(\sqrt{u^\top \Sigma u} \xi)  (\sqrt{v^\top \Sigma v} \xi)^{k-\beta}]  \\
 & \quad \quad \quad  + \frac{(u^\top\Sigma u  -1) }{u^\top\Sigma u } \E_g[ (\sqrt{u^\top \Sigma u} \xi)^{j-\alpha} H_{k-\beta}(\sqrt{v^\top \Sigma v} \xi) ] \\
 \end{aligned}
\end{equation}

In summary, 
\begin{equation}
	\begin{aligned}
		& \E_g[H_j(u^\top g) H_k(v^\top g)]  \\
		 &= \sum^j_{\alpha=0} \sum^k_{\beta=0} \binom{j}{\alpha}\binom{k}{\beta} (u^\top \mu)^\alpha   (v^\top \mu)^\beta \\
		  & \times \Bigg[ \frac{(j-\alpha)! (u^\top\Sigma v )^{j-\alpha} }{u^\top\Sigma u  v^\top\Sigma v} \indi{j-\alpha=k-\beta}  \\
          &  \quad \quad \quad  - \frac{ (u^\top\Sigma u  - 1 )  (v^\top\Sigma v - 1)}{u^\top\Sigma u  v^\top\Sigma v} \E_\xi[ (\sqrt{u^\top \Sigma u} \xi)^{j-\alpha} (\sqrt{v^\top \Sigma v} \xi)^{k-\beta} ] \\
        & \quad \quad \quad   + \frac{(v^\top\Sigma v -1) }{v^\top\Sigma v }  \E_\xi[ H_{j-\alpha}(\sqrt{u^\top \Sigma u} \xi)  (\sqrt{v^\top \Sigma v} \xi)^{k-\beta}]  \\    
        & \quad \quad \quad  + \frac{(u^\top\Sigma u  -1) }{u^\top\Sigma u } \E_\xi[ (\sqrt{u^\top \Sigma u} \xi)^{j-\alpha} H_{k-\beta}(\sqrt{v^\top \Sigma v} \xi) ] \Bigg]
	\end{aligned}	 
	\end{equation}
\end{proof}

\chapter{Appendix of Theoretical Study of Unseen Data Representation}

\section{Proof of Clustering Criteria Analysis}
\label{app_sec_coh_sep_pf}
In the following, we provide detailed proofs of Propositions \ref{prop_c_full} and \ref{prop_s_full}. Note that if we exclude the contribution from the component $F_{0, L}$ in the computation, the resulting expressions reduce to those in Propositions \ref{prop_c_main} and \ref{prop_s_main}. 
    
We use the following Lemma to prove Proposition \ref{prop_c_full} and Proposition \ref{prop_s_full}. The role of each Lemma is as follows:
Lemma \ref{sphere_expectation_single} is a foundational result in deriving the expected value associated with the initialized weights of the first layer and the corresponding input data distribution.
Lemma \ref{lem_moment_of_prod_gauss} forms the basis of the computation of the expected value of the \textit{spike component} with the data distribution. 
    
    \begin{lemma}[Expectation of the Inner Product Between Uniform Sphere Sample and Given Vector]
    \label{sphere_expectation_single}
    Let $C_{d, k} \triangleq \E_{\omega} [ (\omega ^\top e_1)^k]$ \stt $\omega \sim  \text{Unif}(\mathbb{S}^{d-1})$, then 
    \begin{equation}
        \begin{aligned}
            \E_{\omega} [ (\omega^\top \mu )^k] = \lVert \mu \rVert^k S^{(1)}_{d, k} \indi{k \text{ is even}}
        \end{aligned}
    \end{equation}
    \end{lemma}
    
    \begin{proof}[Proof of \ref{sphere_expectation_single}]
        The uniform distribution on the sphere is origin-symmetric. Therefore, when $k$ is odd, the Expectation is zero. In the other case, also use the isotropic property of a uniform sphere,
        \begin{equation} \E_{\omega} [ (\omega^\top \mu )^k] = \lVert \mu \rVert^k E_{\omega} [ (\omega^\top e_1)^k] = \lVert \mu \rVert^k  S^{(1)}_{d, k} \end{equation}
    \end{proof}

    \begin{lemma}[Moment of the Product of Gaussian Random Vectors]
    \label{lem_moment_of_prod_gauss}
        Given vector $a \in \mathbb{R}^\ppN$ $\beta \in \mathbb{R}^\ppd $ and Gaussian Random vector $x \sim \mathcal{N}(\mu, I)$.
             Let $b = x^\top \beta \sim \mathcal{N}(\mu^\top \beta, \lVert \beta \rVert^2)$, then 
             \begin{equation}
             \begin{aligned}
                 \E_x(x^\top \beta a^\top)^{\circ k} &= \sum^k_{r=0} \binom{k}{r}(\mu^\top \beta)^{k-r}\lVert \beta \rVert ^r (r-1)!! \indi{r \text{ is even}} a^{\circ k \top} \\
                 \E_a a^{\circ k} &= \frac{(k-1)!! \indi{k \text{ is even}}}{\ppN^{\frac{k}{2}} } \mathbbm{1} \\
                 \E_a a^{\circ k \top} a^{\circ k^\prime} &=  \frac{(k+k^\prime -1)!! \indi{k+k^\prime \text{ is even}}}{\ppN^{\frac{k+k^\prime}{2} - 1}} 
             \end{aligned}
             \end{equation}
        \end{lemma}
        \begin{proof}
            This follows directly from Corollary \ref{col_poly_gauss_exp}.
        \end{proof}

    In the proof below, we utilize the results of Corollary \ref{col_poly_gauss_exp}, Corollary \ref{col_exp_single_hermit}, and Lemma \ref{sphere_expectation_single}.

    \begin{proof}[Proof of Proposition \ref{prop_c_full}]
        Let the \textit{Cohesion} of the initialized feature be 
        \begin{equation}
            \mathcal{C}(F_{0,L}) = \mathbb{E}_{W_{0}}[ \mathbb{E}_{x \sim c_{1}} F_{0,L}(x)^{\top} \mathbb{E}_{x^\prime \sim c_{1}} F_{0,L}(x^\prime) ]
        \end{equation}
        
        Let the \textit{Cohesion} of the feature after training be 
        \begin{equation}
            \mathcal{C}(F_{L}) = \mathbb{E}_{W_{0}, a}[ \mathbb{E}_{x \sim c_{1}} F_L(x)^{\top} \mathbb{E}_{x^\prime \sim c_{1}} F_L(x^\prime) ]
        \end{equation}
        
        \paragraph{Calculate $\mathcal{C}(F_{0,L})$}
        By Lemma \ref{sphere_expectation_single},
        \begin{equation}
            \begin{aligned}
                \mathcal{C}(F_{0,L}) &= \mathbb{E}_{W_{0}}[ \mathbb{E}_{x \sim c_{1}} 
                            [\sum_{k=1}^{L}{c_k H_k (W_{0}^{\top} x)}]^{\top} \mathbb{E}_{x^\prime \sim c_{1}} 
                            [\sum_{k^\prime =1}^{L}{c_{k^\prime} H_{k^\prime} (W_{0}^{\top} x)}] ] \\
                        & = \sum_{\substack{k=1 \\ k' = 1}}^{L} c_k c_{k^\prime} \mathbb{E}_{W_{0}}[ \sum_{q=1}^{N} (W_{0}[q]^{\top} \mu_1)^{k+k^\prime} ]\\
                        & = \ppN\sum_{\substack{k=1 \\ k' = 1}}^{L}  c_k c_{k^\prime} ( \lVert \mu_1 \rVert ^{k+k^\prime} S^{(1)}_{d, k+k^\prime} )\indi{(k+k^\prime) even} \\
                        & = \sum_{\substack{k=1 \\ k' = 1}}^{L}  c_k c_{k^\prime}  \rho^{(1)}_{k, k^\prime} \lVert \mu \rVert ^{k+k^\prime}
            \end{aligned}
        \end{equation}
        
        \paragraph{Calculate $\mathcal{C}(F_{L})$}
        \begin{equation*}
            \begin{aligned}
                \mathcal{C}(F_{L}) &= \mathbb{E}_{W_{0}, a} \Bigg[ \mathbb{E}_{x \sim c_{1}} [ \sum_{k=1}^{L}c_k H_k (W_{0}^{\top} x) + c_k c_1^k (x^{\top} \beta a)^{ok} ]^{\top} \\
                & \quad \quad \quad \quad \quad \quad \mathbb{E}_{x^\prime \sim c_{1}} [ \sum_{k^\prime=1}^{L}(c_{k^\prime} H_{k^\prime} (W_{0}^{\top} x) + c_1^k (x^{\top} \beta a)^{\circ k} ] \Bigg] \\
                & = \mathbb{E}_{W_{0}, a} \Bigg[ \sum_{\substack{k=1 \\ k' = 1}}^{L} c_k c_{k^\prime} 
    \bigg[ \mathbb{E}_x H_k(W_{0}^{\top} x)^{\top} \mathbb{E}_{x^\prime} H_{k^\prime}(W_{0}^{\top} x^\prime) \\
    & \quad \quad \quad \quad \quad \quad \quad \quad +2\mathbb{E}_x H_k(W_{0}^{\top} x)^{\top} \mathbb{E}_{x^\prime} c_1^{k^\prime}(x^{\top} \beta a)^{\circ k^\prime} \\
    & \quad \quad \quad \quad \quad \quad \quad \quad +c_1^{k+k^\prime} \mathbb{E}_x (x^\top \beta a)^{\circ k \top} \mathbb{E}_{x^\prime} (x^{\prime \top} \beta a)^{\circ k^\prime} \bigg ] \Bigg ] \\
    & = \mathcal{C}(F_{0,L})+ 2\sum_{\substack{k=1 \\ k' = 1}}^{L}c_k c_{k^\prime} c_1^{k^\prime}
    \mathbb{E}_{W_{0}} \mathbb{E}_x H_k(W_{0}^{\top} x)^{\top} \mathbb{E}_a \mathbb{E}_{x^\prime} (x^{\prime \top} \beta a)^{\circ k^\prime} \\
    & \quad \quad \quad \;\;+ \sum_{\substack{k=1 \\ k' = 1}}^{L} c_k c_{k^\prime} c_1^{k+k^\prime} \mathbb{E}_a [ \mathbb{E}_x {(x^\top \beta a)^{ok}}^{\top}
    \mathbb{E}_{x^\prime} (x^{\prime \top} \beta a)^{ok} ] \\
    & = \mathcal{C}(F_{0,L})+ 2\ppN\sum_{k,k^\prime=1}^{L} c_k c_{k^\prime} c_1^{k^\prime}
    ( \lVert \mu_1 \rVert ^k  S^{(1)}_{d, k}) \Bigg( \frac{1}{\ppN^{ \frac{k^\prime}{2} }} \sum_{r^\prime=0}^{k^\prime}
    \binom{k^\prime}{r^\prime} \\ 
    & \quad \quad \quad \quad \;\; \; \quad \quad \quad \quad \quad   (\mu_1^{\top} \beta)^{k^\prime-r^\prime} 
      \lVert \beta \rVert ^{r^\prime} (r^\prime-1)!! (k^\prime-1)!! \indi{ k,k^\prime,r^\prime \text{is even}} \Bigg)\\
    & \quad \quad \quad \;\;+ \sum_{\substack{k=1 \\ k' = 1}}^{L} \frac{c_k c_{k^\prime} c_1^{k+k^\prime}}{\ppN^{\frac{k+k^\prime}{2}}-1}
    \sum_{r=0}^{k} \sum_{r^\prime=0}^{k^\prime} \Bigg( \binom{k}{r} \binom{k^\prime}{r^\prime} \\ 
     &  \quad \quad \quad  \quad \quad \quad  (\mu_1^{\top} \beta)^{k+k^\prime-r-r^\prime} \lVert \beta \rVert ^{r+r^\prime}
    (r-1)!! (r^\prime-1)!! \indi{ k+k^\prime, r, r^\prime \text{is even}} \Bigg)
    \end{aligned}
    \end{equation*}
    \end{proof}

    \begin{proof}[Proof of Proposition \ref{prop_s_full}]
        Let the \textit{Separability} of the initialized feature be 
        \begin{equation}
            \mathcal{S}(F_{0,L}) = -\mathbb{E}_{W_{0}}[ \mathbb{E}_{x \sim c_{1}} F_{0,L}(x)^{\top} \mathbb{E}_{x^\prime \sim c_{2}} F_{0,L}(x^\prime) ] 
        \end{equation}
        
        Let the \textit{Separability} of the feature after training be 
        \begin{equation}
            \mathcal{S}(F_{L}) = -\mathbb{E}_{W_{0}, a}[ \mathbb{E}_{x \sim c_{1}} F_L(x)^{\top} \mathbb{E}_{x^\prime \sim c_{2}} F_L(x^\prime) ]
        \end{equation}
        
        \paragraph{Calculate $\mathcal{S}(F_{0,L})$}
        By Lemma \ref{sphere_expectation_single},
        \begin{equation}
            \begin{aligned}
                \mathcal{S}(F_{0,L}) &= -\sum_{\substack{k=1 \\ k' = 1}}^{L} c_k c_{k^\prime} \mathbb{E}_{W_{0}}[ \sum_{q=1}^{N} (W_{0}[q]^{\top} \mu_1)^k (W_{0}[q]^{\top} \mu_2)^{k^\prime} ] \\
                    & = -\ppN\sum_{\substack{k=1 \\ k' = 1}}^{L} c_k c_{k^\prime}  \mathbb{E}_{w\sim Unif( \mathbb{S}^{d-1} )} [ (w^{\top} \mu_1)^k (w^{\top} \mu_2)^{k^\prime} ] \\
                    & = -\ppN\sum_{\substack{k=1 \\ k' = 1}}^{L} c_k c_{k^\prime} \lVert \mu_1 \rVert^k \lVert \mu_2 \rVert^{k^\prime} E_w[ (w^{\top} \hat{\mu_1})^k (w^{\top} \hat{\mu_2})^{k^\prime} ] \\
                    & = -\ppN\sum_{\substack{k=1 \\ k' = 1}}^{L} c_k c_{k^\prime} \lVert \mu_1 \rVert^k \lVert \mu_2 \rVert^{k^\prime}  S^{(2)}_{d, k, k^\prime} \indi{k+k^\prime \text{ is even}}\\
                    & = -\sum_{\substack{k=1 \\ k' = 1}}^{L} c_k c_{k^\prime} \lVert \mu_1 \rVert^k \lVert \mu_2 \rVert^{k^\prime}  \rho^{(1)}_{k, k^\prime}
            \end{aligned}
        \end{equation}
        \paragraph{Calculate $\mathcal{S}(F_{L}) $}
        \begin{equation*}
            \begin{aligned}
                &\mathcal{S}(F_{L}) \\
                &= -\sum_{\substack{k=1 \\ k' = 1}}^{L} c_k c_{k^\prime} \mathbb{E}_{W_{0},a} \left[ 
                \begin{aligned}
                 &\;\;\;\;\mathbb{E}_{x\sim c_1} H_k(W_{0}^{\top} x)^{\top} \mathbb{E}_{x^\prime\sim c_2} H_{k^\prime}(W_{0}^{\top} x^\prime) \\
                & +\mathbb{E}_{x\sim c_1} H_k(W_{0}^{\top} x)^\top \mathbb{E}_{x^\prime\sim c_2} c_1^{k^\prime}(x^{\prime \top} \beta a)^{\circ k^\prime} \\
                & + \mathbb{E}_{x\sim c_1} {c_1^k(x^{\top} \beta a)^{ok}}^{\top} \mathbb{E}_{x^\prime\sim c_2} H_{k^\prime} (W_{0}^{\top} x) \\
                & + c_1^{k+k^\prime} \mathbb{E}_{x\sim c_1} {(x^{\top} \beta a)^{ok}}^{\top} \mathbb{E}_{x^\prime\sim c_2} (x^{\prime\top} \beta a)^{\circ k^\prime} 
                \end{aligned}
                \right] \\
                &= \mathcal{S}(F_{0,L}) 
                 -\sum_{\substack{k=1 \\ k' = 1}}^{L} \\ & c_k c_{k^\prime} \; \left[ 
                \begin{aligned} 
     & c_1^{k^\prime} (\lVert \mu_1 \rVert^k S^{(1)}_{d, k}) \frac{1}{\ppN^{\frac{k^\prime}{2}-1}}
    \sum_{r^\prime=0}^{k^\prime} \binom{k^\prime}{r^\prime} (\mu_2^{\top} \beta)^{k^\prime-r^\prime}
    \lVert \beta \rVert^{r^\prime} (r^\prime-1)!! (k^\prime-1)!! \indi{ k,k^\prime,r^\prime \text{ is even}} \\
    & +c_1^{k} (\lVert \mu_2 \rVert^{k^\prime} S^{(1)}_{d, k^{\prime}}) \frac{1}{\ppN^{\frac{k}{2}-1}}
    \sum_{r=0}^{k} \binom{k}{r} (\mu_1^{\top} \beta)^{k-r}
    \lVert \beta \rVert^{r} (r-1)!! (k-1)!! \indi{k,r,k^\prime \text{ is even}} \\ 
    & +c_1^{k+k^\prime} \sum_{r=0}^{k} \sum_{r^\prime=0}^{k} \binom{k}{r} \binom{k^\prime}{r^\prime}
    (\mu_1^{\top} \beta)^{k-r} (\mu_2^{\top} \beta)^{k^\prime-r^\prime} \lVert \beta \rVert^{r+r^\prime} (r-1)!! (r^\prime-1)!!\\
    & \quad \quad\quad\quad\quad\quad\quad\quad\quad\quad\quad\quad\quad\quad\quad \frac{1}{\ppN^{\frac{k+k^\prime}{2}-1}} (k+k^\prime-1)!! \indi{k+k^\prime, r, r^\prime \text{ is even}}
            \end{aligned} \right]
            \end{aligned}
        \end{equation*}
    \end{proof}

\begin{figure}[p]
    \centering
    \begin{minipage}{0.25\textwidth}
        \centering
        \includegraphics[width=\textwidth]{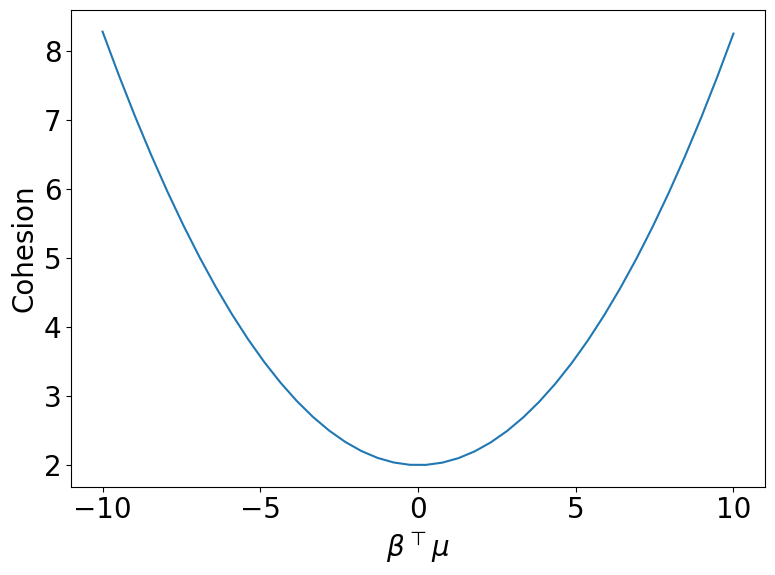}
        \caption*{}
    \end{minipage}
    \hfill
    \begin{minipage}{0.25\textwidth}
        \centering
        \includegraphics[width=\textwidth]{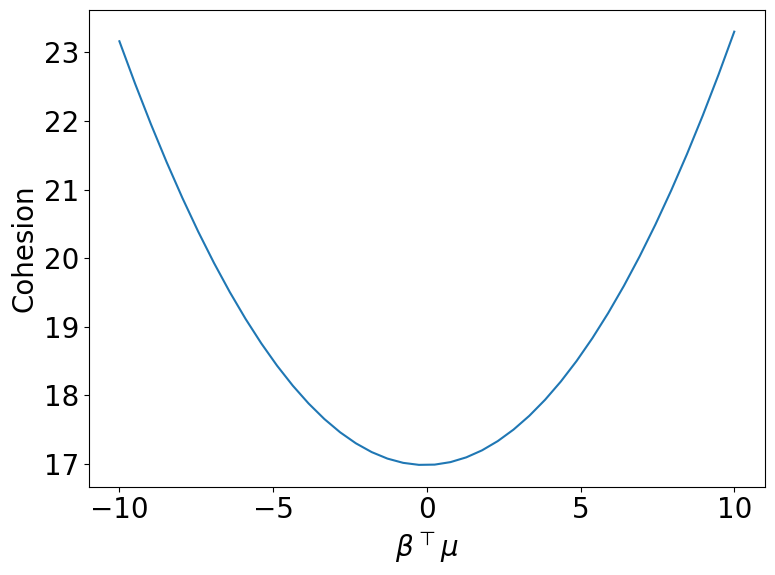}
        \caption*{}
    \end{minipage}
    \hfill
    \begin{minipage}{0.25\textwidth}
        \centering
		\includegraphics[width=\textwidth]{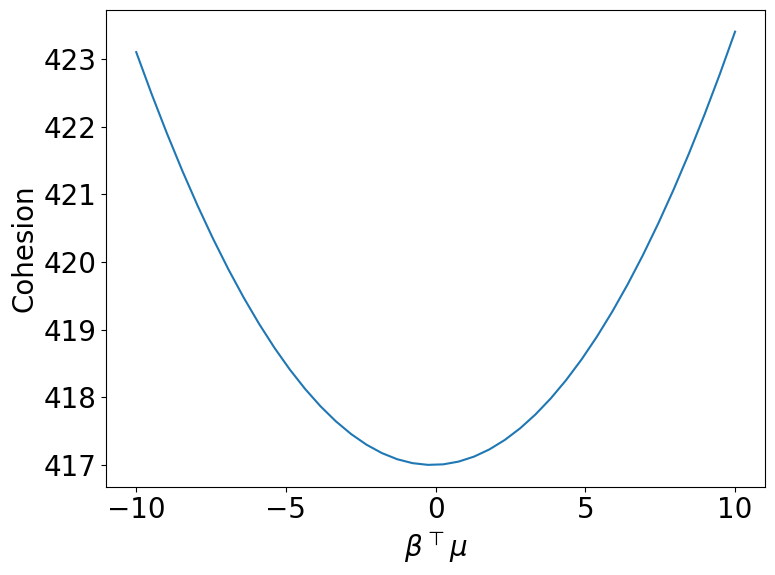}
        \caption*{}
    \end{minipage}
    \vspace{-0.01cm}
    \begin{minipage}{0.25\textwidth}
        \centering
        \includegraphics[width=\textwidth]{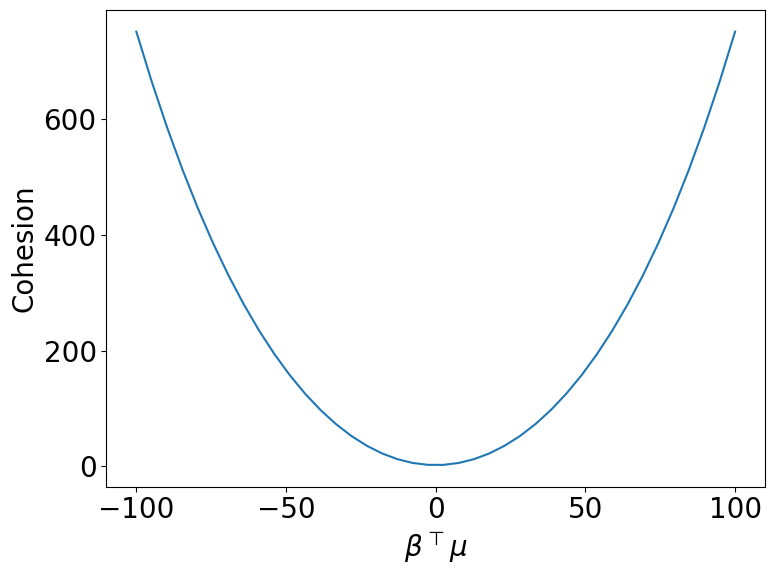}
        \caption*{}
    \end{minipage}
    \hfill
    \begin{minipage}{0.25\textwidth}
        \centering
        \includegraphics[width=\textwidth]{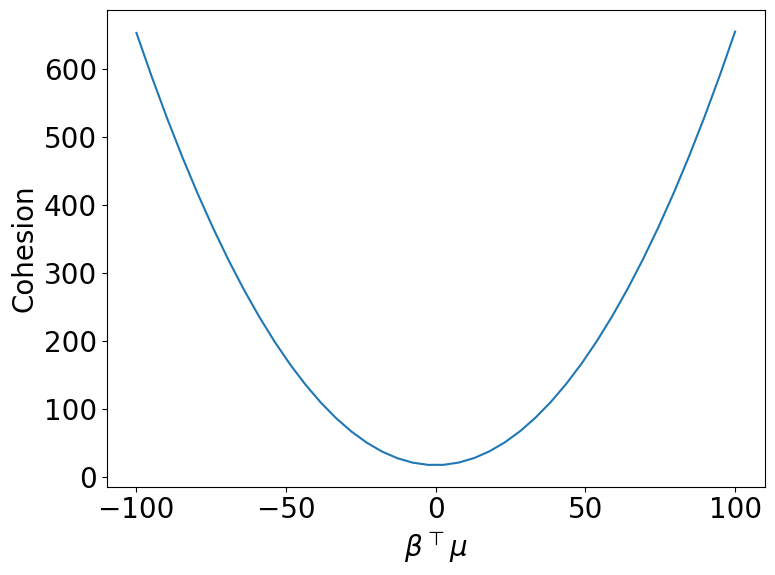}
        \caption*{}
    \end{minipage}
    \hfill
    \begin{minipage}{0.25\textwidth}
        \centering
		\includegraphics[width=\textwidth]{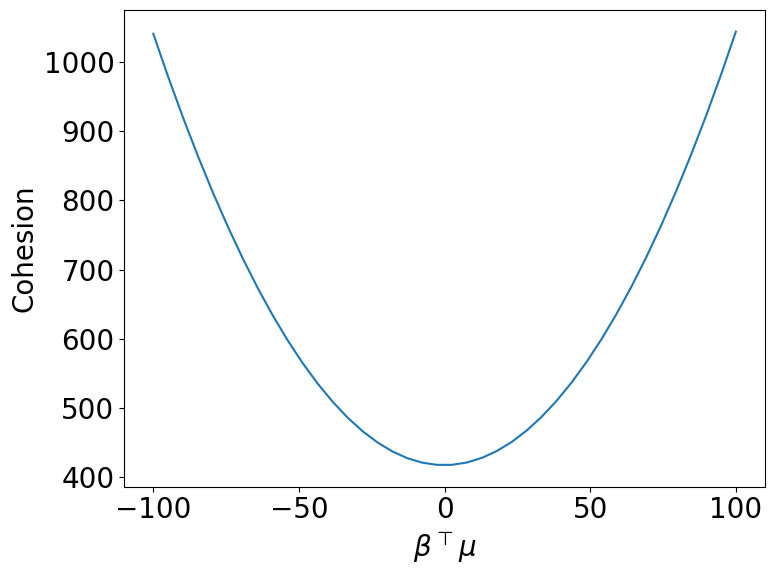}
        \caption*{}
    \end{minipage}
    \vspace{-0.01cm}
        \begin{minipage}{0.25\textwidth}
        \centering
        \includegraphics[width=\textwidth]{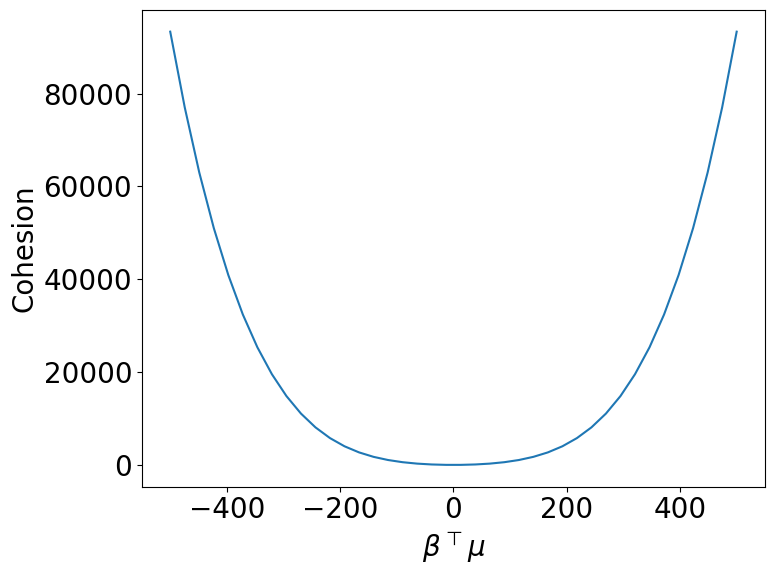}
        \caption*{}
    \end{minipage}
    \hfill
    \begin{minipage}{0.25\textwidth}
        \centering
        \includegraphics[width=\textwidth]{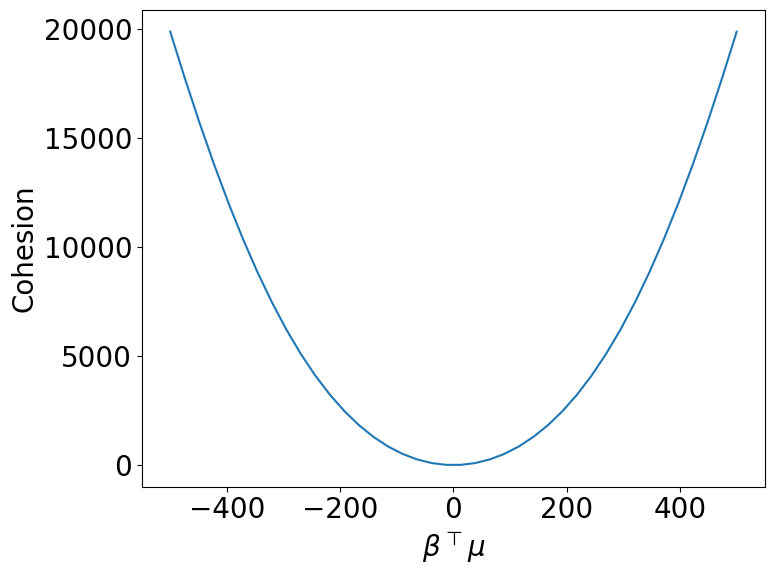}
        \caption*{}
    \end{minipage}
    \hfill
    \begin{minipage}{0.25\textwidth}
        \centering
		\includegraphics[width=\textwidth]{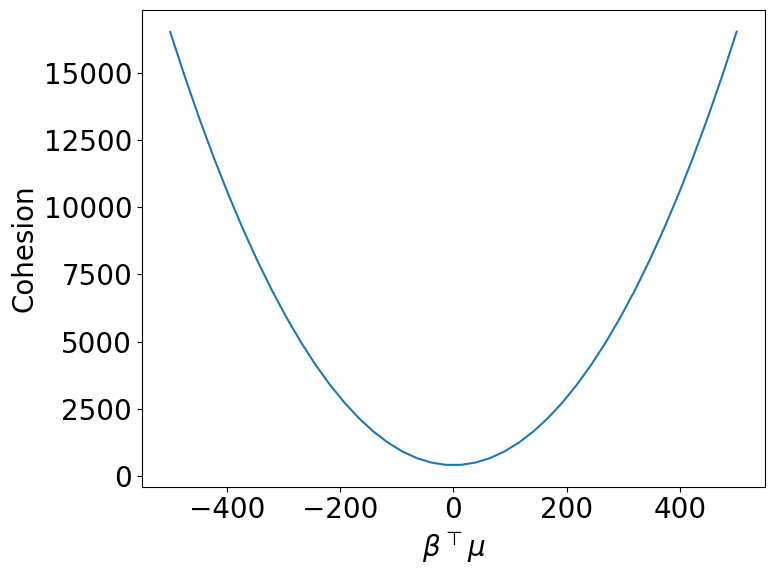}
        \caption*{}
    \end{minipage}
    \vspace{-0.01cm}
    \begin{minipage}{0.25\textwidth}
        \centering
        \includegraphics[width=\textwidth]{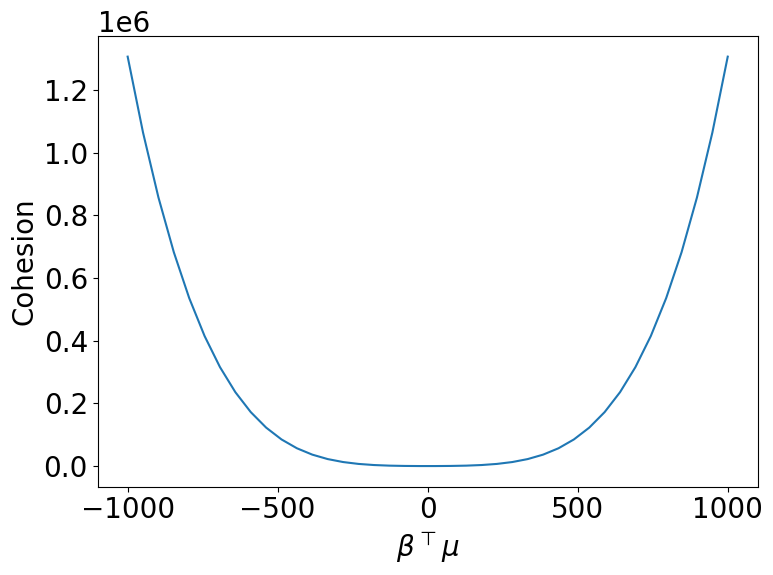}
        \caption*{}
    \end{minipage}
    \hfill
    \begin{minipage}{0.25\textwidth}
        \centering
        \includegraphics[width=\textwidth]{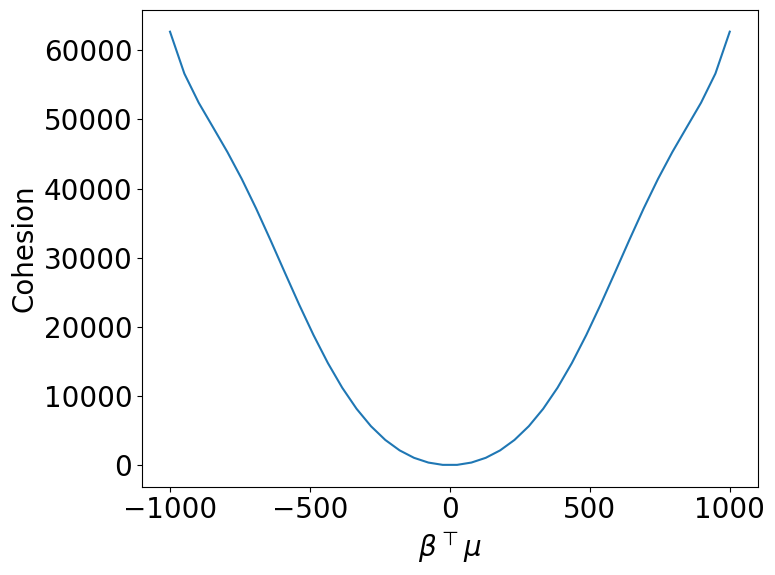}
        \caption*{}
    \end{minipage}
    \hfill
    \begin{minipage}{0.25\textwidth}
        \centering
		\includegraphics[width=\textwidth]{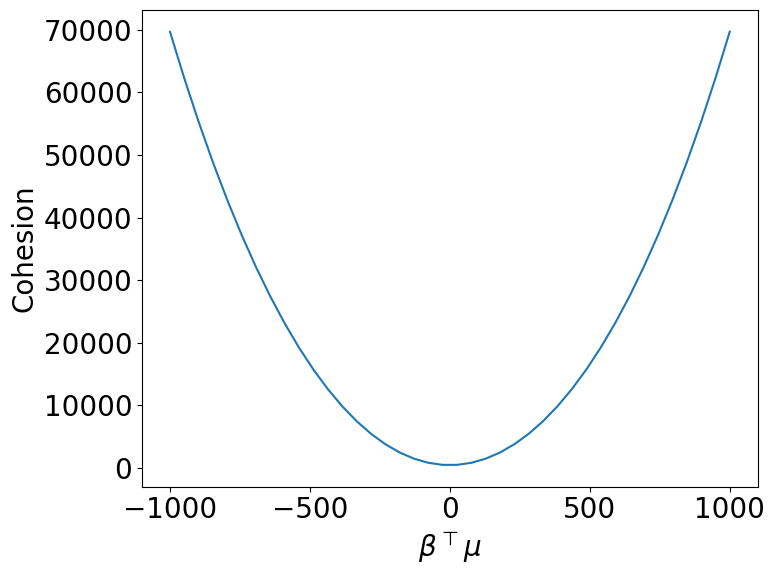}
        \caption*{}
    \end{minipage}
    \vspace{-0.01cm}
    \begin{minipage}{0.25\textwidth}
        \centering
        \includegraphics[width=\textwidth]{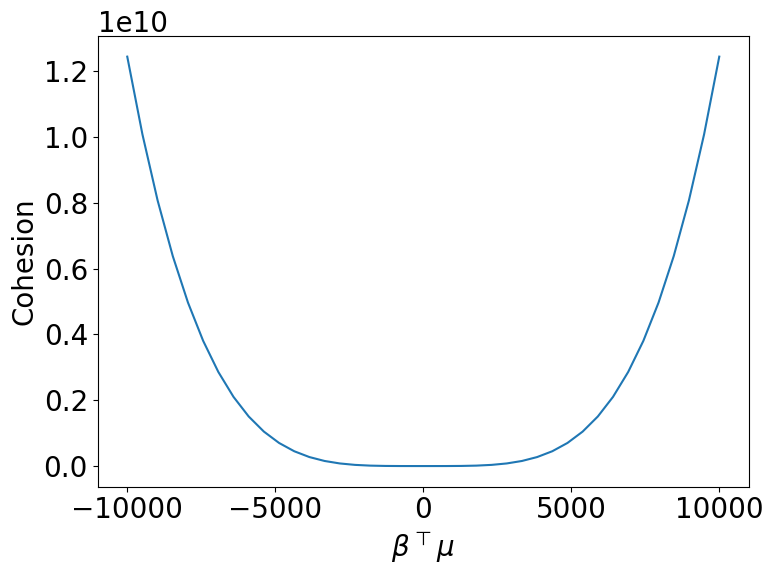}
        \caption*{}
    \end{minipage}
    \hfill
    \begin{minipage}{0.25\textwidth}
        \centering
        \includegraphics[width=\textwidth]{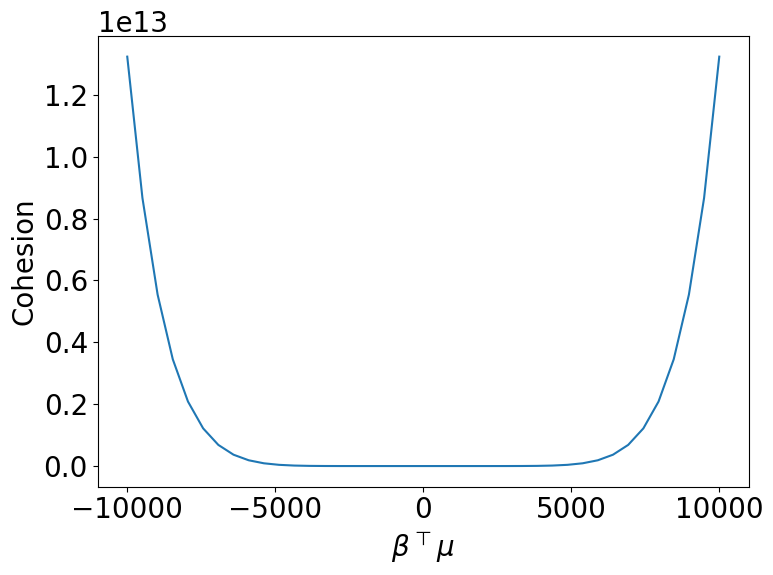}
        \caption*{}
    \end{minipage}
    \hfill
    \begin{minipage}{0.25\textwidth}
        \centering
		\includegraphics[width=\textwidth]{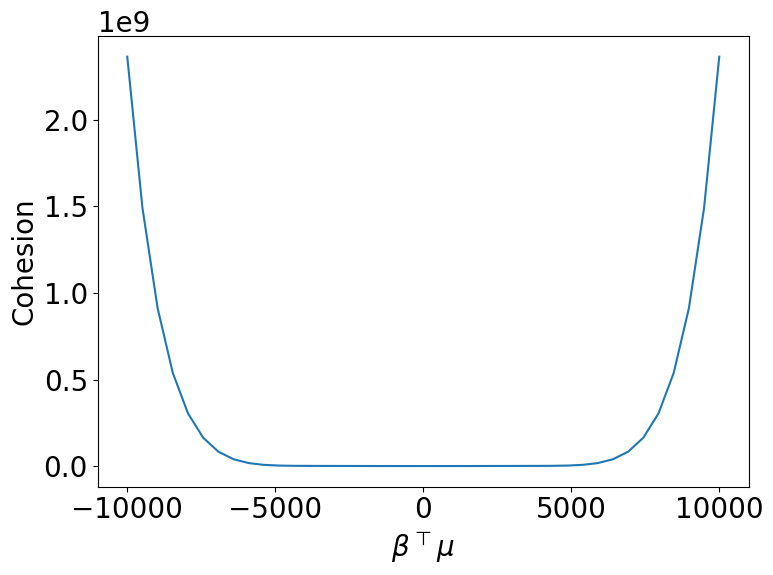}
        \caption*{}
    \end{minipage}
\caption{Cohesion in $\mathbb{R}^{2000}, \mathbb{R}^{20000}, \mathbb{R}^{320000}$ (left to right), with the computed range expanding from top to bottom.}
\label{fig_coh_theory}
\end{figure}

\begin{figure}[p]
    \centering
    \begin{minipage}{0.32\textwidth}
        \centering
        \includegraphics[width=\textwidth]{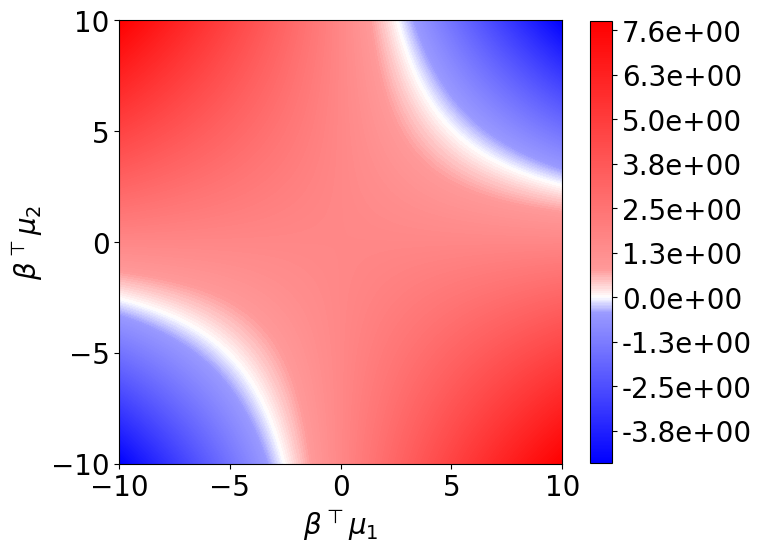}
        \caption*{}
    \end{minipage}
    \hfill
    \begin{minipage}{0.32\textwidth}
        \centering
        \includegraphics[width=\textwidth]{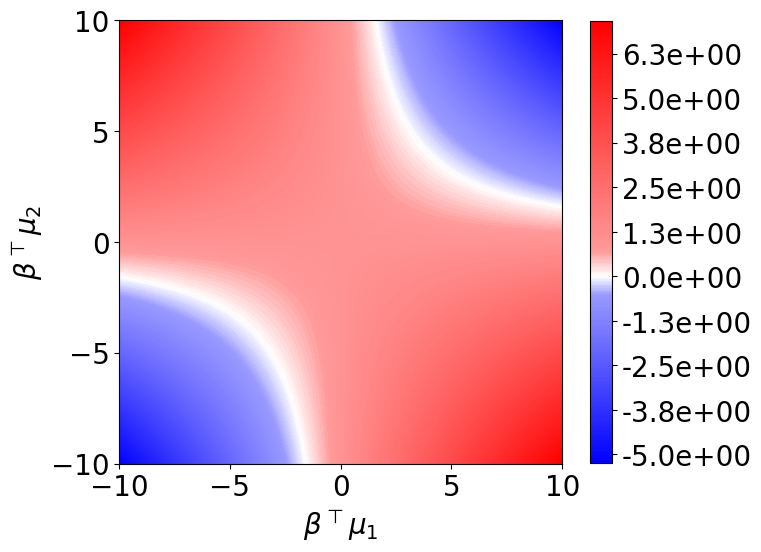}
        \caption*{}
    \end{minipage}
    \begin{minipage}{0.32\textwidth}
        \centering
		\includegraphics[width=\textwidth]{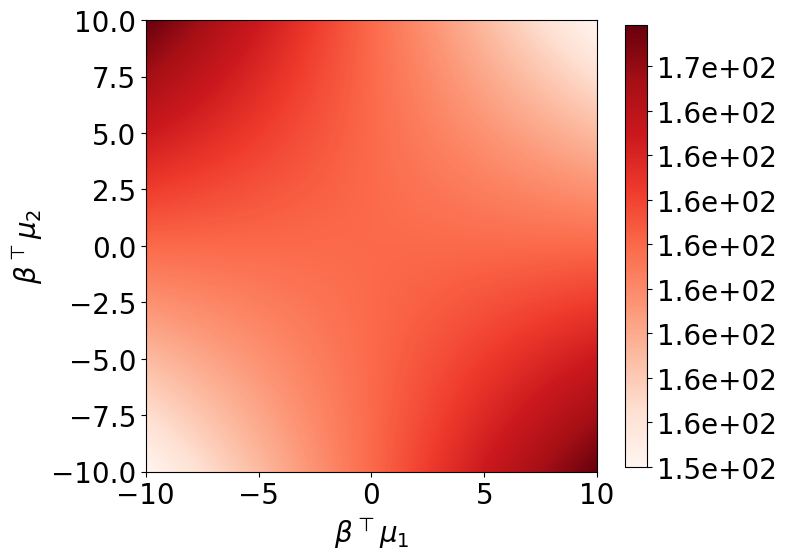}
        \caption*{}
    \end{minipage}
    \vspace{-0.2cm}
    \begin{minipage}{0.32\textwidth}
        \centering
        \includegraphics[width=\textwidth]{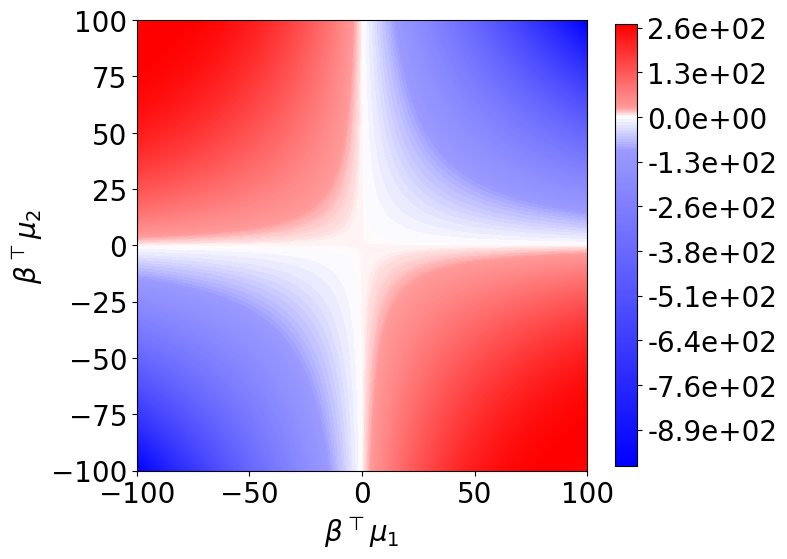}
        \caption*{}
    \end{minipage}
    \hfill
    \begin{minipage}{0.32\textwidth}
        \centering
        \includegraphics[width=\textwidth]{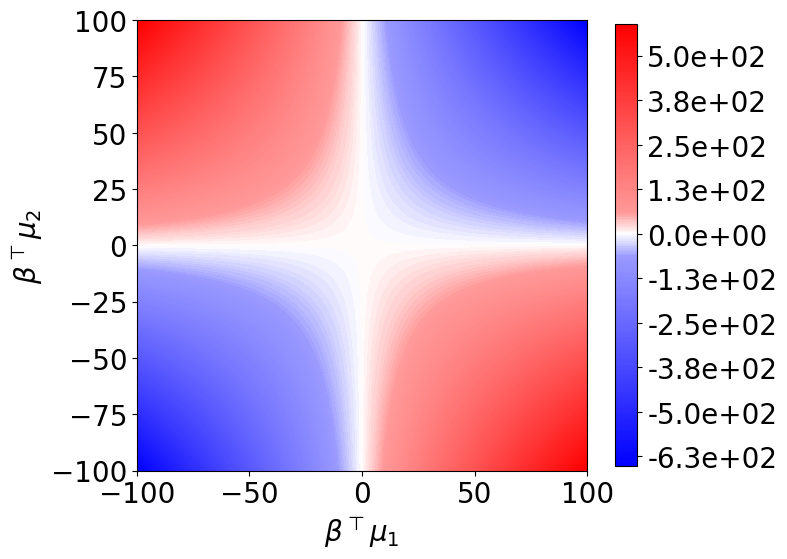}
        \caption*{}
    \end{minipage}
    \hfill
    \begin{minipage}{0.32\textwidth}
        \centering
		\includegraphics[width=\textwidth]{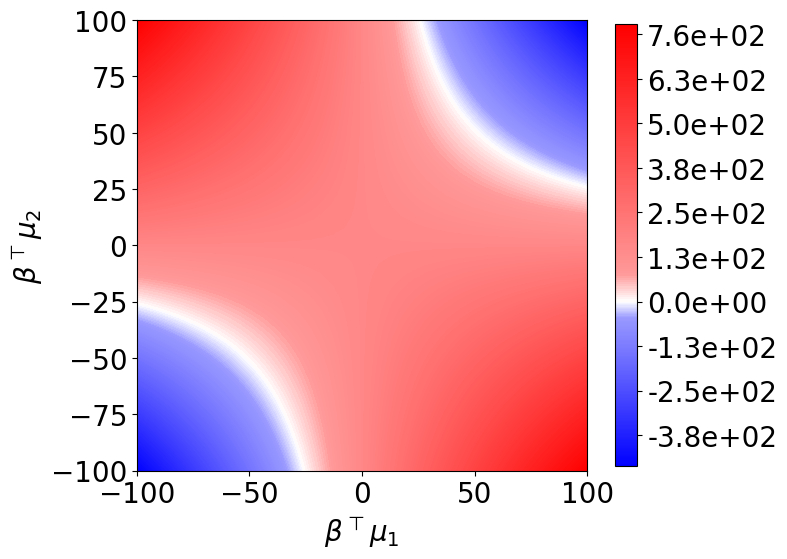}
        \caption*{}
    \end{minipage}
    \vspace{-0.2cm}
        \begin{minipage}{0.32\textwidth}
        \centering
        \includegraphics[width=\textwidth]{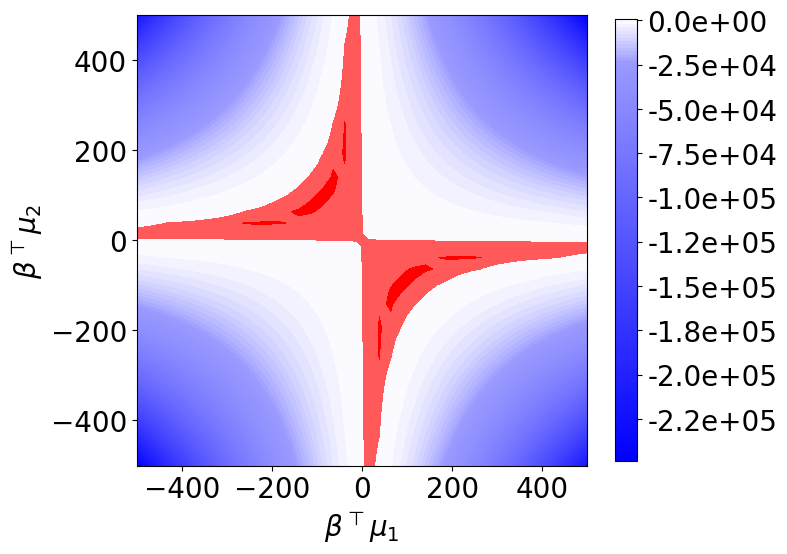}
        \caption*{}
    \end{minipage}
    \hfill
    \begin{minipage}{0.32\textwidth}
        \centering
        \includegraphics[width=\textwidth]{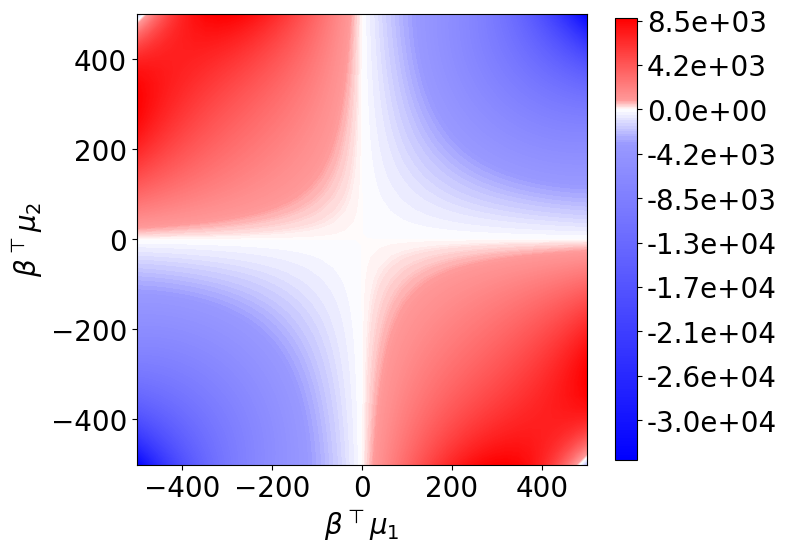}
        \caption*{}
    \end{minipage}
    \hfill
    \begin{minipage}{0.32\textwidth}
        \centering
		\includegraphics[width=\textwidth]{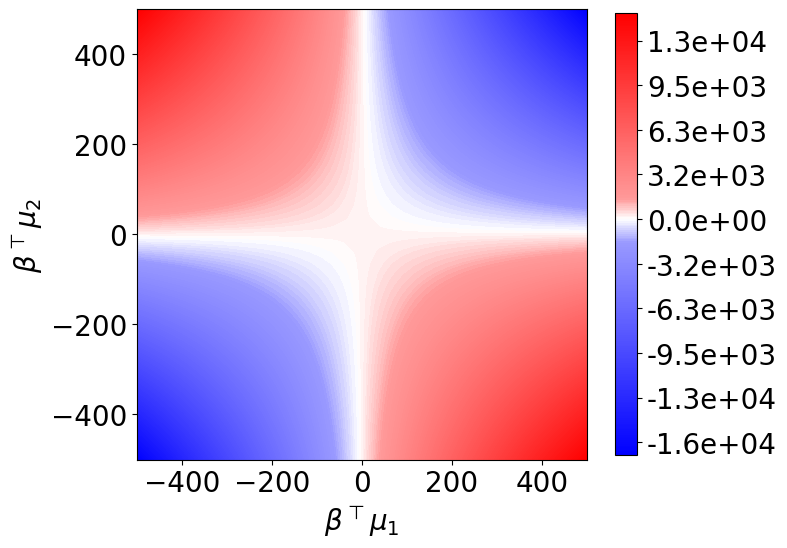}
        \caption*{}
    \end{minipage}
    \vspace{-0.2cm}
    \begin{minipage}{0.32\textwidth}
        \centering
        \includegraphics[width=\textwidth]{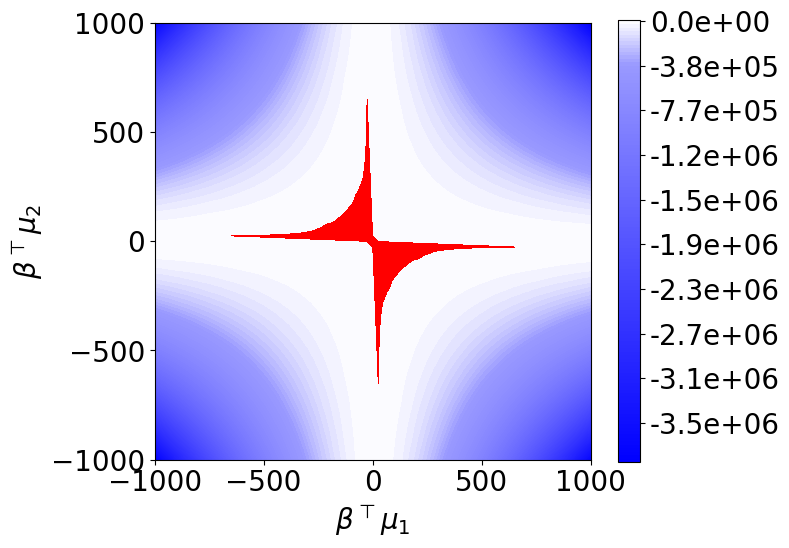}
        \caption*{}
    \end{minipage}
    \hfill
    \begin{minipage}{0.32\textwidth}
        \centering
        \includegraphics[width=\textwidth]{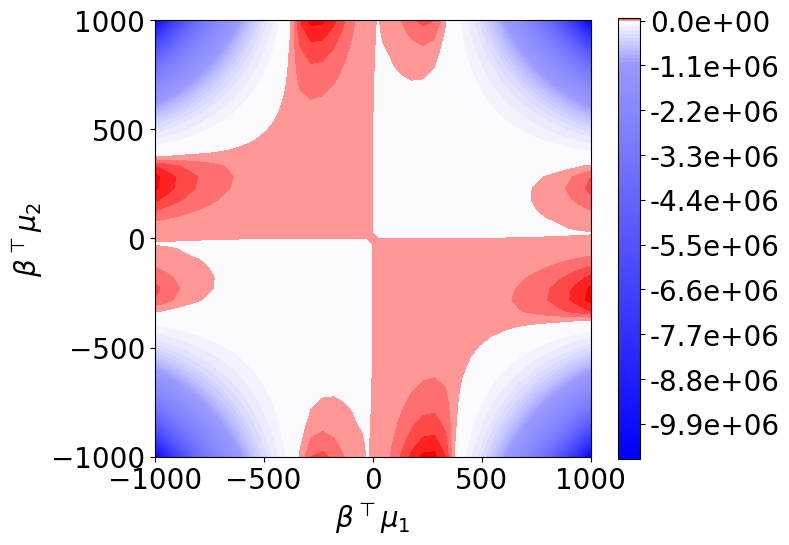}
        \caption*{}
    \end{minipage}
    \hfill
    \begin{minipage}{0.32\textwidth}
        \centering
		\includegraphics[width=\textwidth]{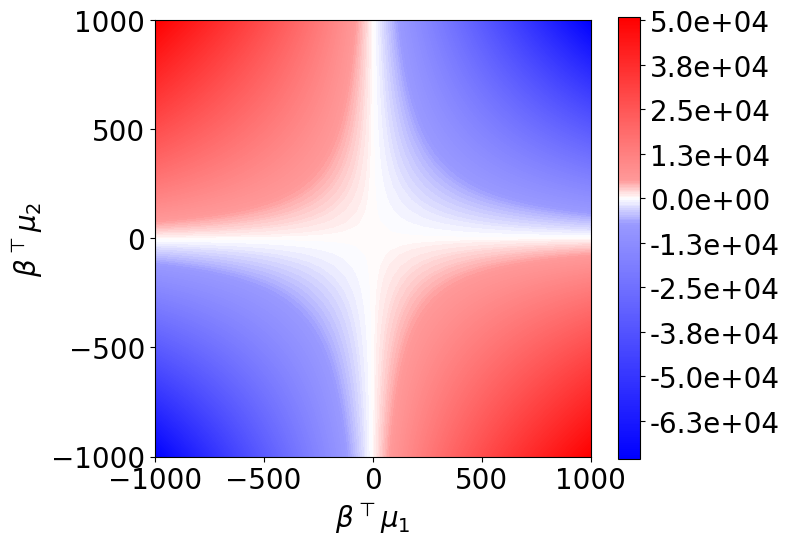}
        \caption*{}
    \end{minipage}
    \vspace{-0.2cm}
    \begin{minipage}{0.32\textwidth}
        \centering
        \includegraphics[width=\textwidth]{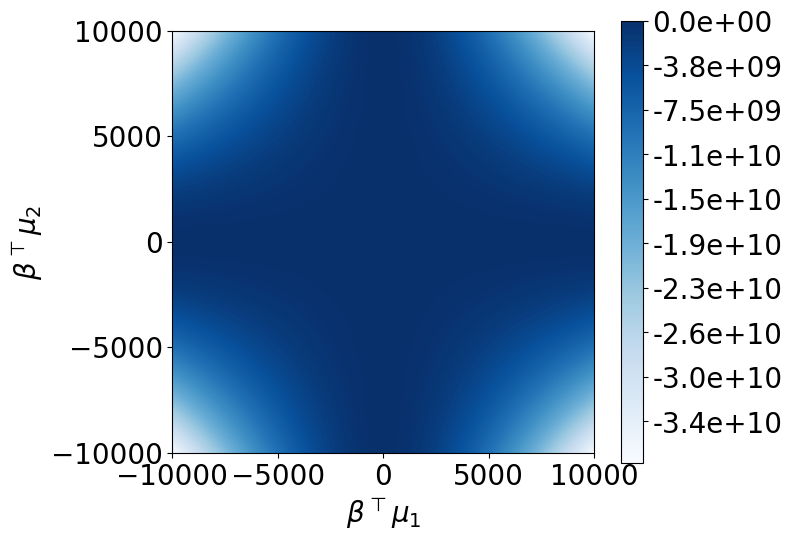}
        \caption*{}
    \end{minipage}
    \hfill
    \begin{minipage}{0.32\textwidth}
        \centering
        \includegraphics[width=\textwidth]{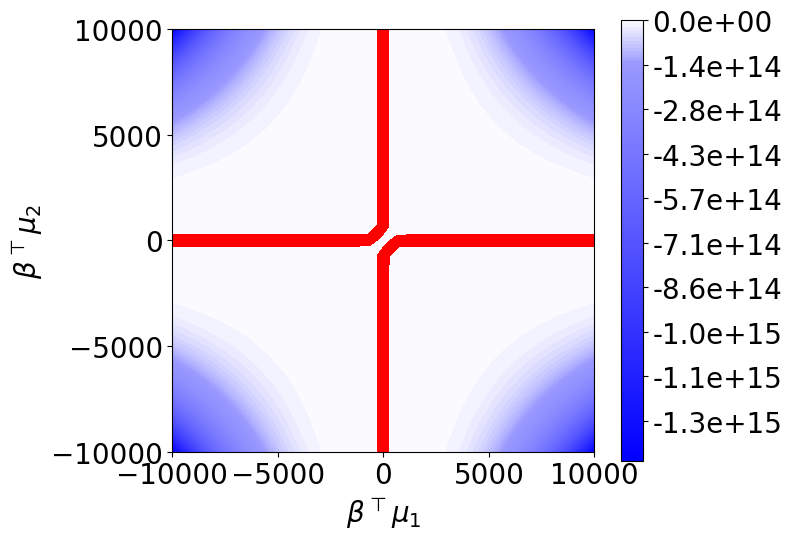}
        \caption*{}
    \end{minipage}
    \hfill
    \begin{minipage}{0.32\textwidth}
        \centering
		\includegraphics[width=\textwidth]{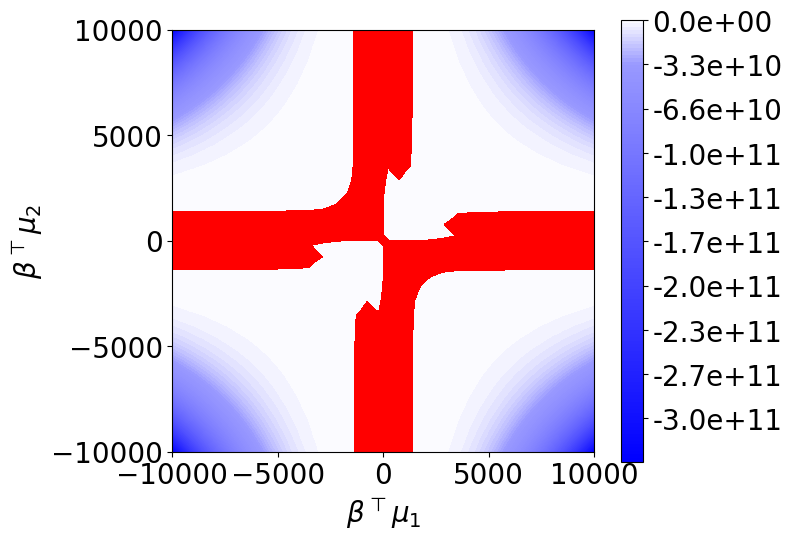}
        \caption*{}
    \end{minipage}
    \vspace{-0.2cm}
\caption{Separability in $\mathbb{R}^{2000}, \mathbb{R}^{20000}, \mathbb{R}^{320000}$ (left to right), with the computed range expanding from top to bottom.}
\label{fig_sep_theory}
\end{figure}

\begin{figure}[p]
    \centering
    \begin{minipage}{0.32\textwidth}
        \centering
        \includegraphics[width=\textwidth]{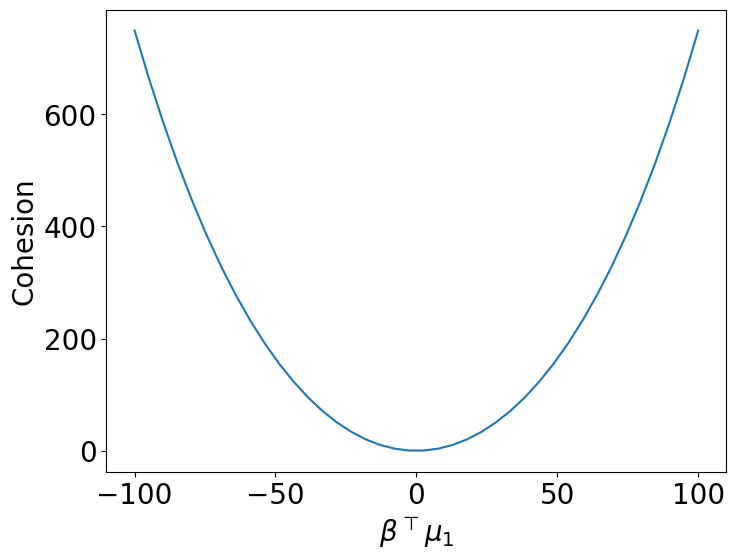}
        \caption*{}
    \end{minipage}
    \hfill
    \begin{minipage}{0.32\textwidth}
        \centering
        \includegraphics[width=\textwidth]{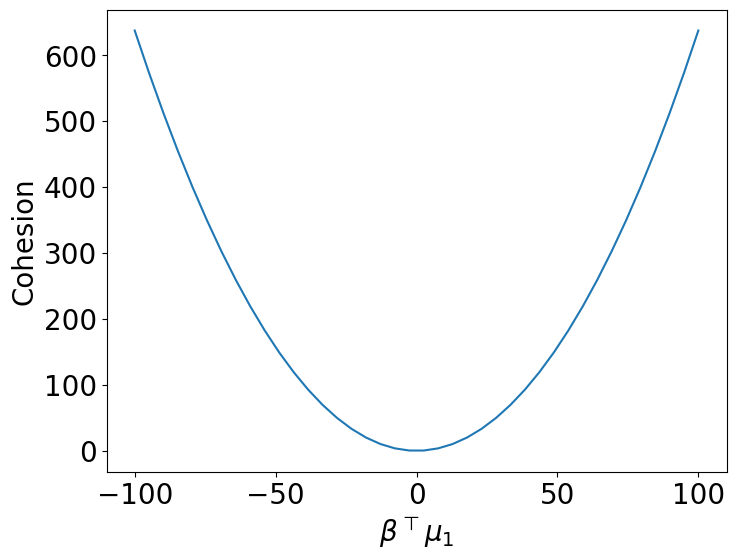}
        \caption*{}
    \end{minipage}
    \begin{minipage}{0.32\textwidth}
        \centering
		\includegraphics[width=\textwidth]{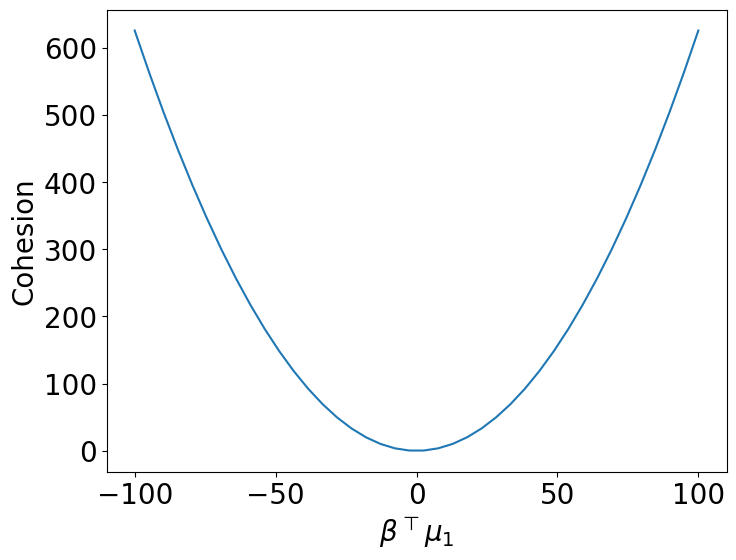}
        \caption*{}
    \end{minipage}
    \vspace{-0.2cm}
    \begin{minipage}{0.32\textwidth}
        \centering
        \includegraphics[width=\textwidth]{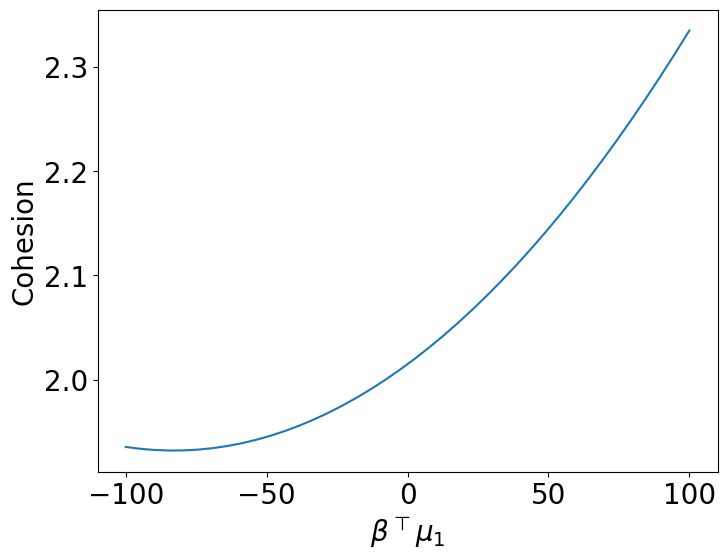}
        \caption*{}
    \end{minipage}
    \hfill
    \begin{minipage}{0.32\textwidth}
        \centering
        \includegraphics[width=\textwidth]{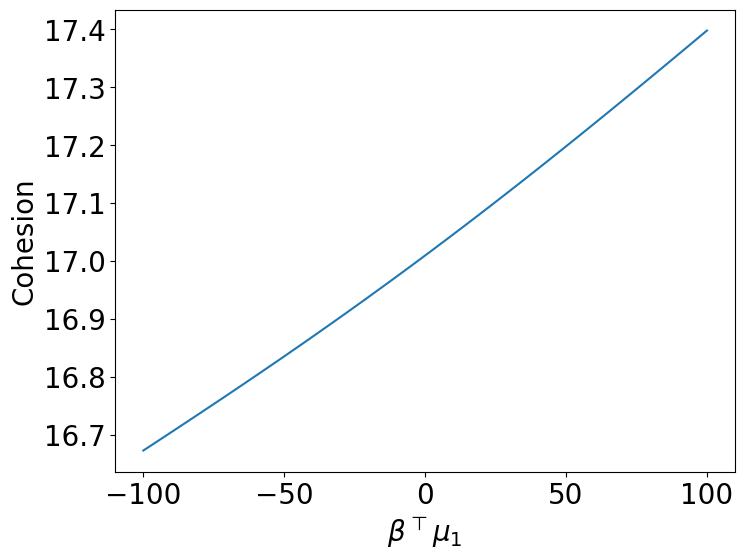}
        \caption*{}
    \end{minipage}
    \hfill
    \begin{minipage}{0.32\textwidth}
        \centering
		\includegraphics[width=\textwidth]{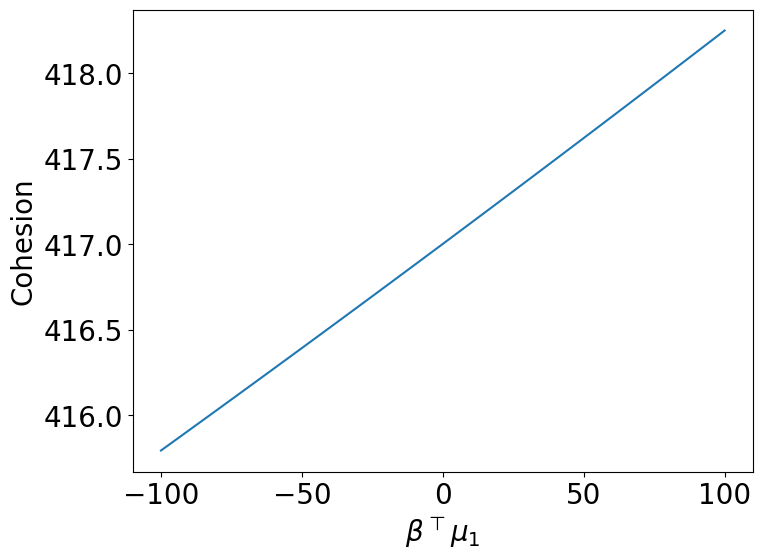}
        \caption*{}
    \end{minipage}
    \vspace{-0.2cm}
\caption{Component analysis of \textit{Cohesion} in $\mathbb{R}^{2000}, \mathbb{R}^{20000}, \mathbb{R}^{320000}$ (left to right) in the range $[-100, 100]$. Top: \textit{Cohesion} of the dominant component $s_L$ i.e. \cref{eq_c_main}. Bottom: sum of the other terms in \cref{eq_c_full}, which make only suppressed contributions.}
\label{fig_compo_coh_range_100}
\end{figure}

\begin{figure}[p]
    \centering
    \begin{minipage}{0.32\textwidth}
        \centering
        \includegraphics[width=\textwidth]{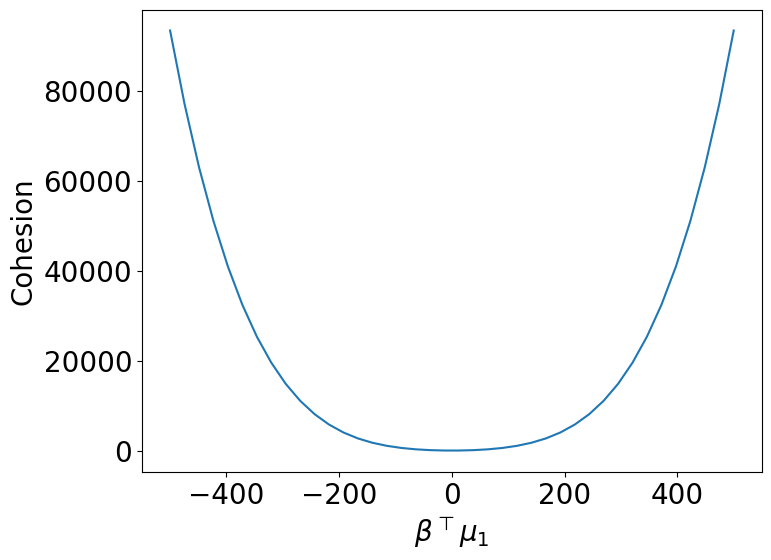}
        \caption*{}
    \end{minipage}
    \hfill
    \begin{minipage}{0.32\textwidth}
        \centering
        \includegraphics[width=\textwidth]{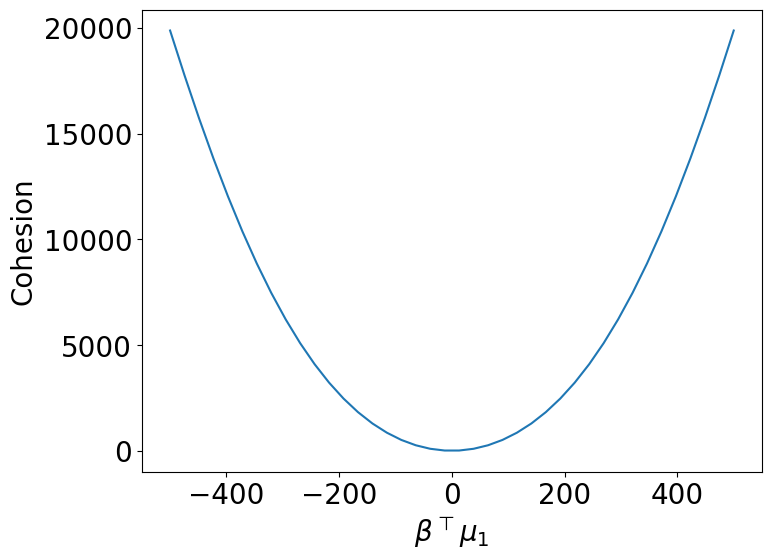}
        \caption*{}
    \end{minipage}
    \begin{minipage}{0.32\textwidth}
        \centering
		\includegraphics[width=\textwidth]{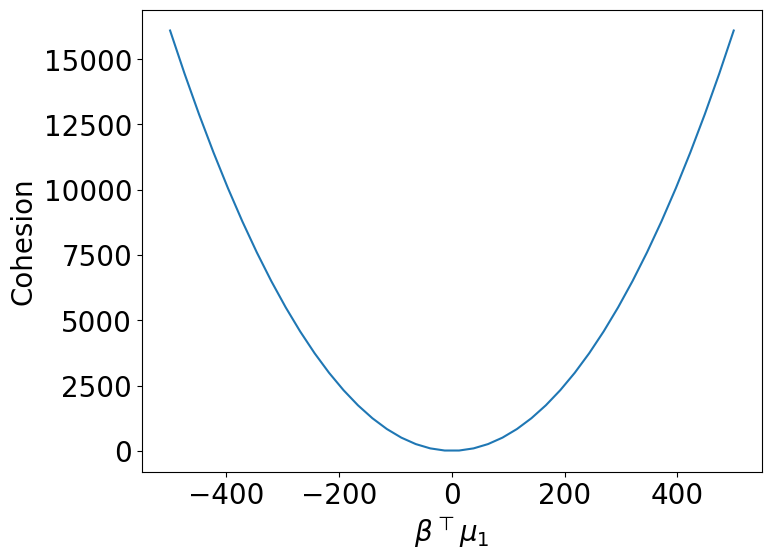}
        \caption*{}
    \end{minipage}
    \vspace{-0.2cm}
    \begin{minipage}{0.32\textwidth}
        \centering
        \includegraphics[width=\textwidth]{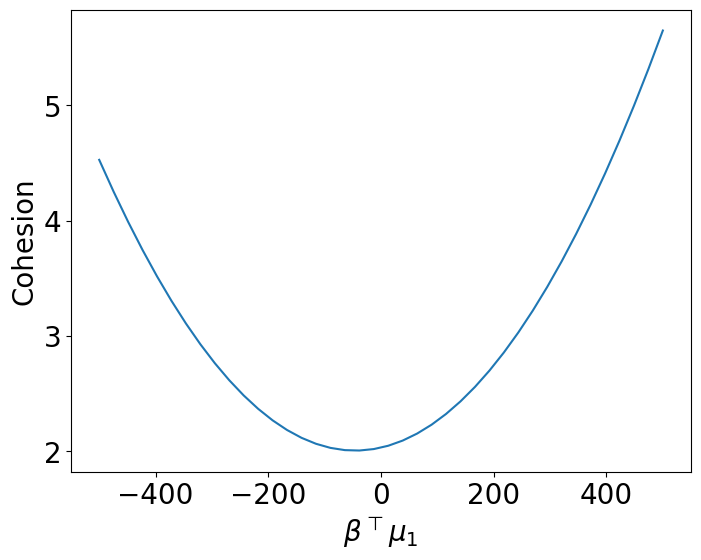}
        \caption*{}
    \end{minipage}
    \hfill
    \begin{minipage}{0.32\textwidth}
        \centering
        \includegraphics[width=\textwidth]{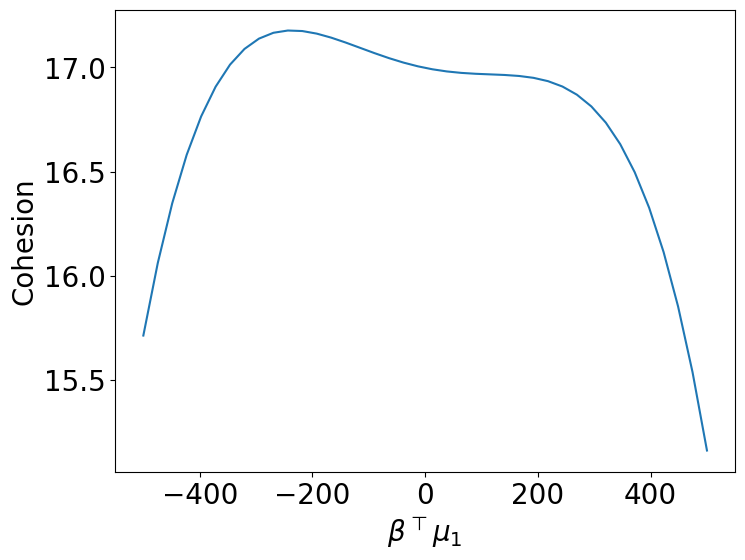}
        \caption*{}
    \end{minipage}
    \hfill
    \begin{minipage}{0.32\textwidth}
        \centering
		\includegraphics[width=\textwidth]{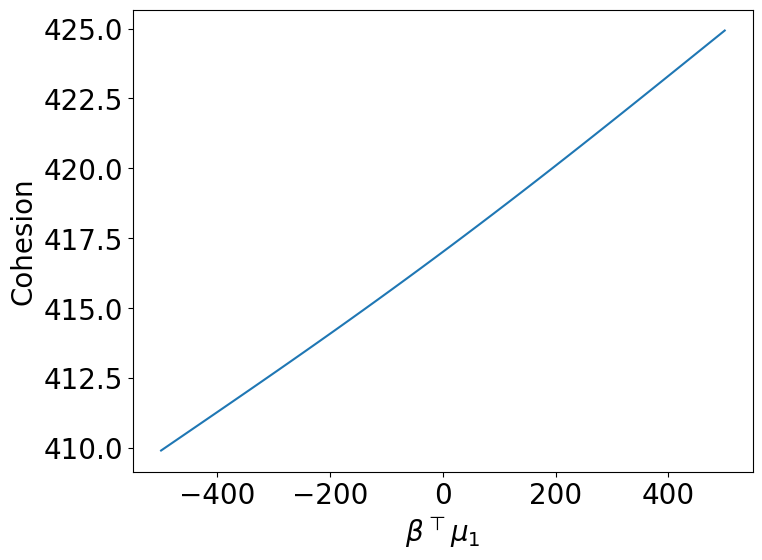}
        \caption*{}
    \end{minipage}
    \vspace{-0.2cm}
\caption{Component analysis of \textit{Cohesion} in $\mathbb{R}^{2000}, \mathbb{R}^{20000}, \mathbb{R}^{320000}$ (left to right) in the range $[-500, 500]$. Top: \textit{Cohesion} of the dominant component $s_L$ i.e. \cref{eq_c_main}. Bottom: sum of the other terms in \cref{eq_c_full}, which make only suppressed contributions.}
\label{fig_compo_coh_range_500}
\end{figure}

\begin{figure}[p]
    \centering
    \begin{minipage}{0.32\textwidth}
        \centering
        \includegraphics[width=\textwidth]{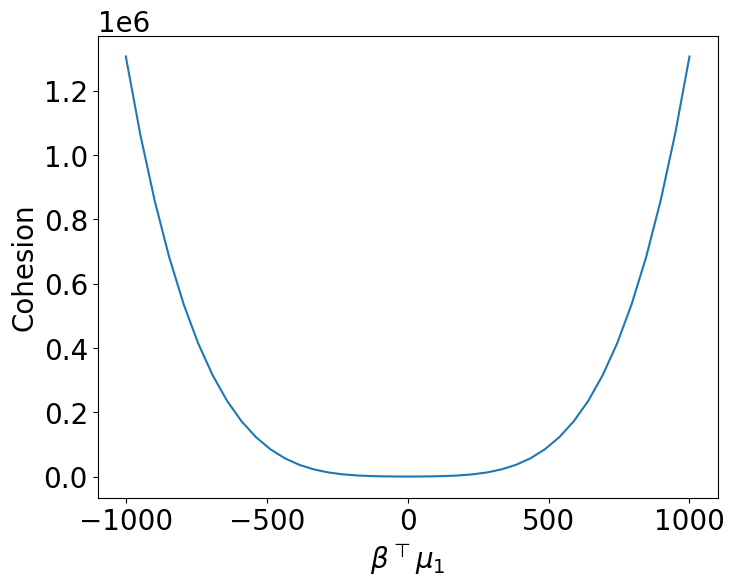}
        \caption*{}
    \end{minipage}
    \hfill
    \begin{minipage}{0.32\textwidth}
        \centering
        \includegraphics[width=\textwidth]{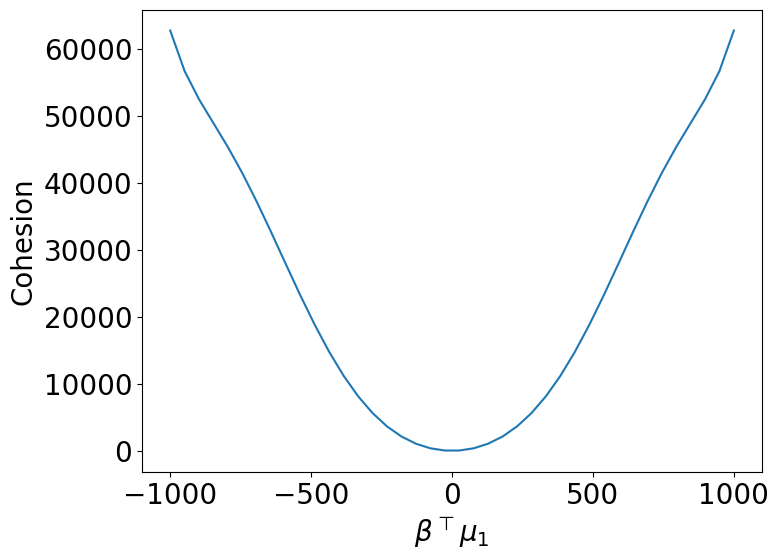}
        \caption*{}
    \end{minipage}
    \begin{minipage}{0.32\textwidth}
        \centering
		\includegraphics[width=\textwidth]{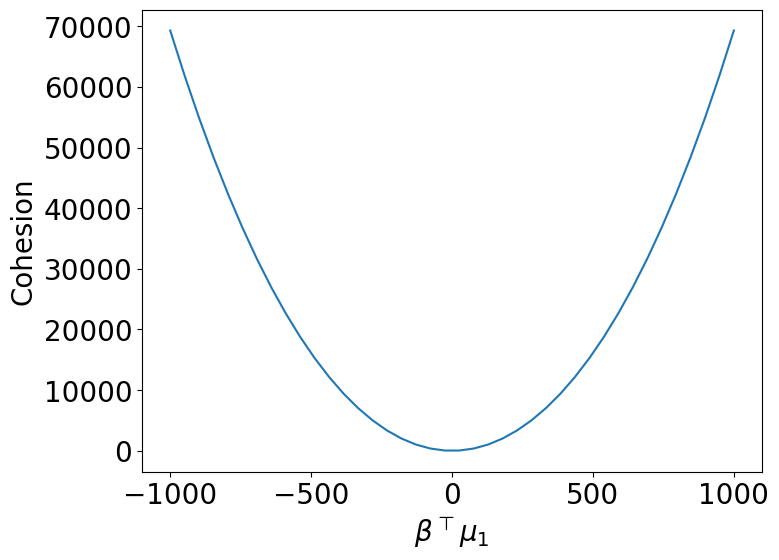}
        \caption*{}
    \end{minipage}
    \vspace{-0.2cm}
    \begin{minipage}{0.32\textwidth}
        \centering
        \includegraphics[width=\textwidth]{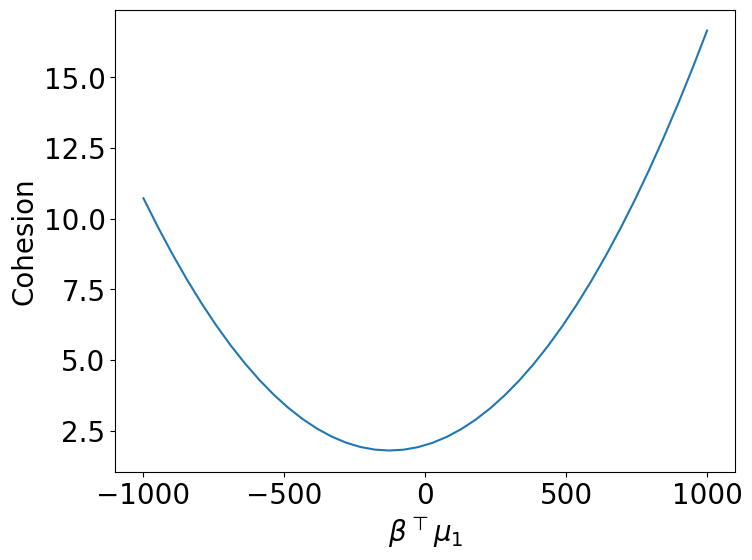}
        \caption*{}
    \end{minipage}
    \hfill
    \begin{minipage}{0.32\textwidth}
        \centering
        \includegraphics[width=\textwidth]{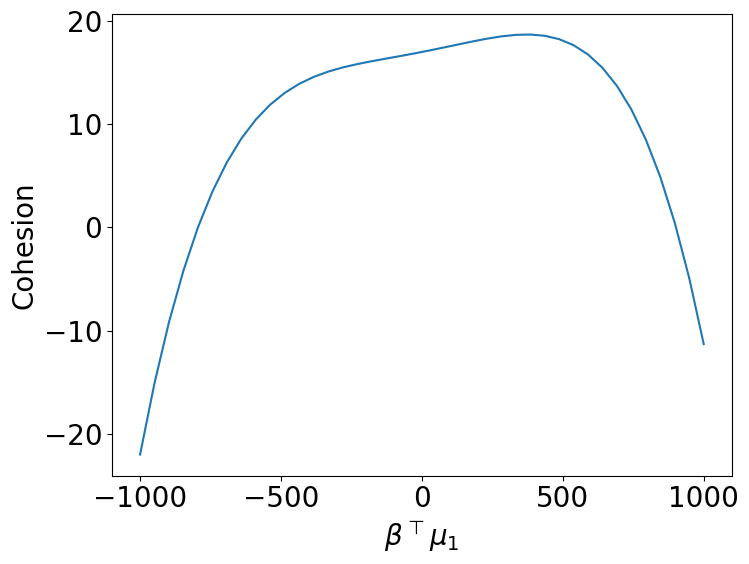}
        \caption*{}
    \end{minipage}
    \hfill
    \begin{minipage}{0.32\textwidth}
        \centering
		\includegraphics[width=\textwidth]{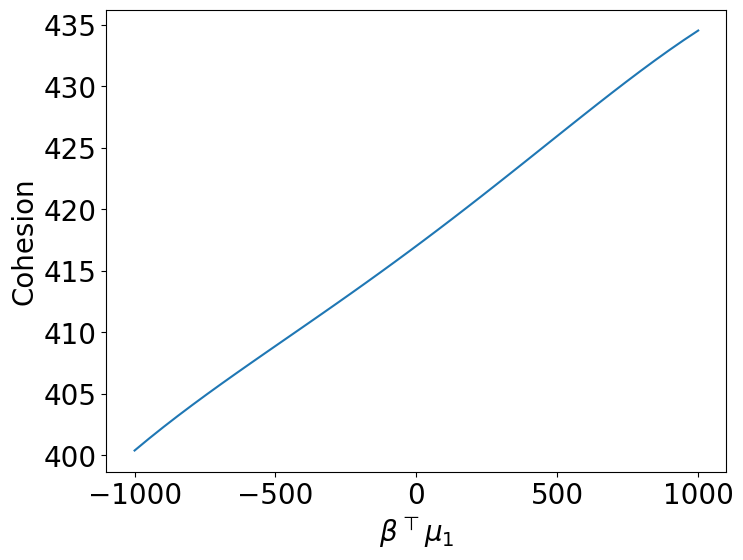}
        \caption*{}
    \end{minipage}
    \vspace{-0.2cm}
\caption{Component analysis of \textit{Cohesion} in $\mathbb{R}^{2000}, \mathbb{R}^{20000}, \mathbb{R}^{320000}$ (left to right) in the range $[-1000, 1000]$. Top: \textit{Cohesion} of the dominant component $s_L$ i.e. \cref{eq_c_main}. Bottom: sum of the other terms in \cref{eq_c_full}, which make only suppressed contributions.}
\label{fig_compo_coh_range_1000}
\end{figure}

\begin{figure}[p]
    \centering
    \begin{minipage}{0.32\textwidth}
        \centering
        \includegraphics[width=\textwidth]{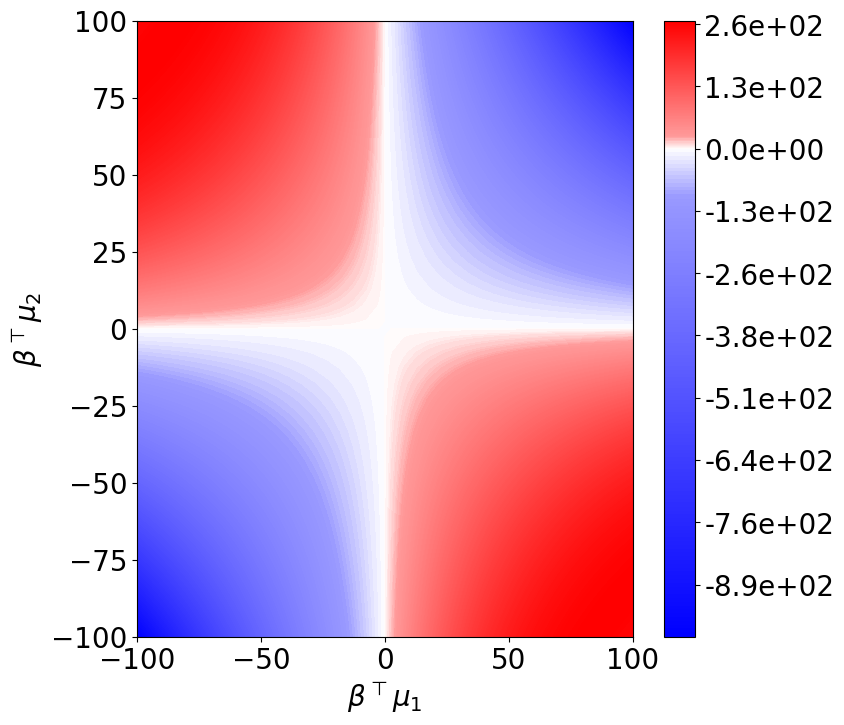}
        \caption*{}
    \end{minipage}
    \hfill
    \begin{minipage}{0.32\textwidth}
        \centering
        \includegraphics[width=\textwidth]{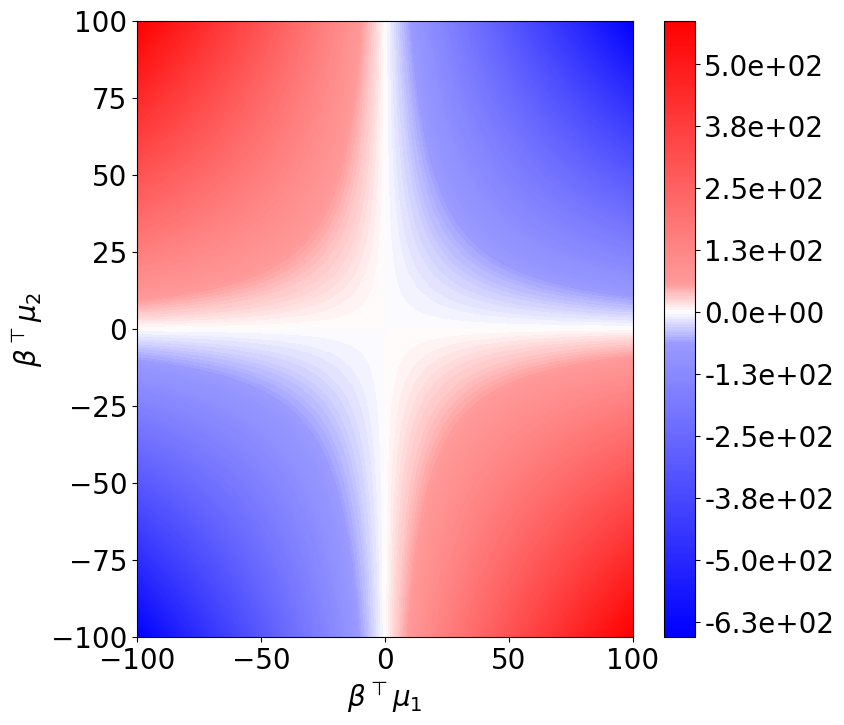}
        \caption*{}
    \end{minipage}
    \begin{minipage}{0.32\textwidth}
        \centering
		\includegraphics[width=\textwidth]{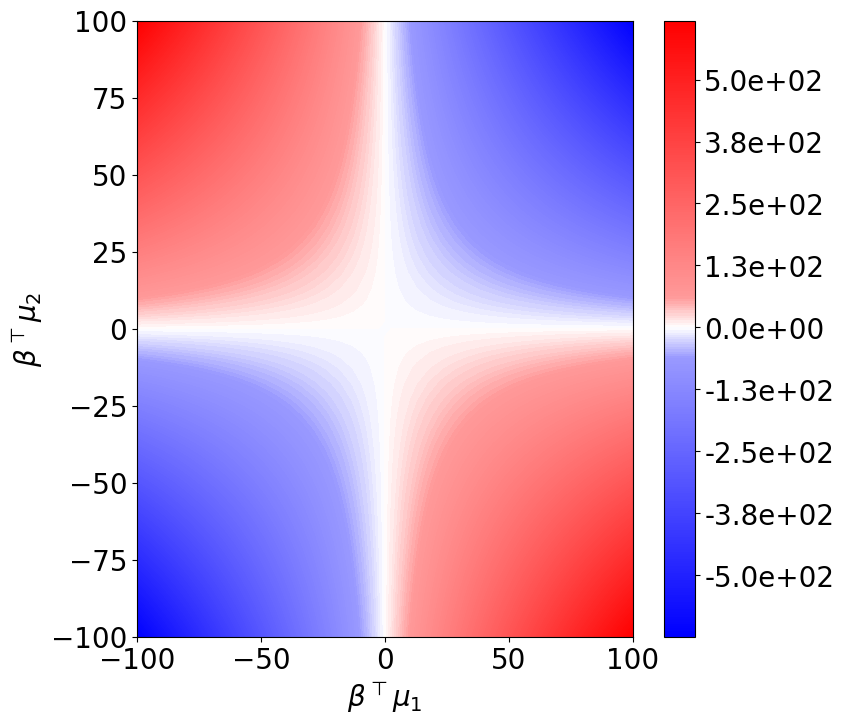}
        \caption*{}
    \end{minipage}
    \vspace{-0.2cm}
    \begin{minipage}{0.32\textwidth}
        \centering
        \includegraphics[width=\textwidth]{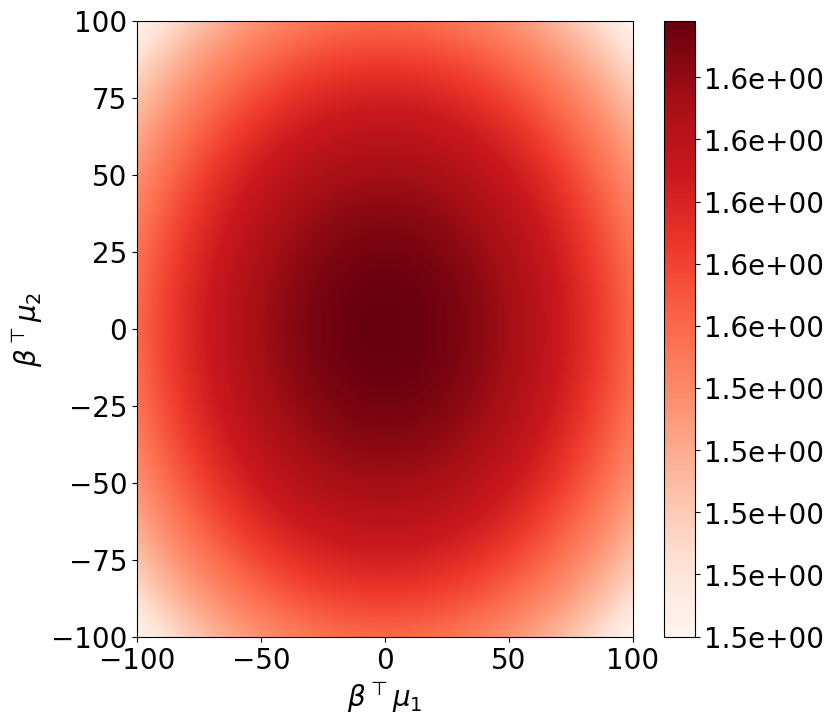}
        \caption*{}
    \end{minipage}
    \hfill
    \begin{minipage}{0.32\textwidth}
        \centering
        \includegraphics[width=\textwidth]{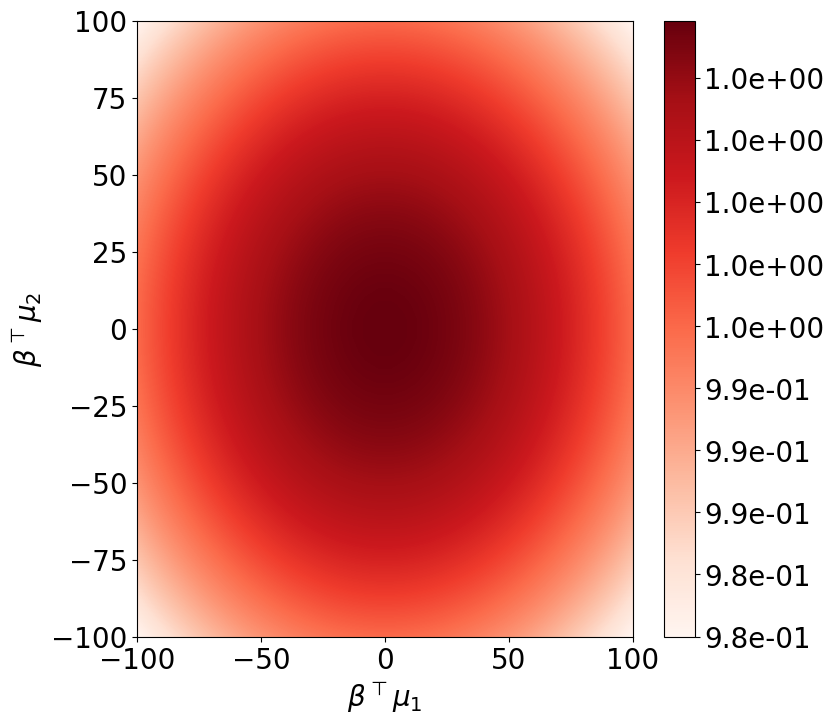}
        \caption*{}
    \end{minipage}
    \hfill
    \begin{minipage}{0.32\textwidth}
        \centering
		\includegraphics[width=\textwidth]{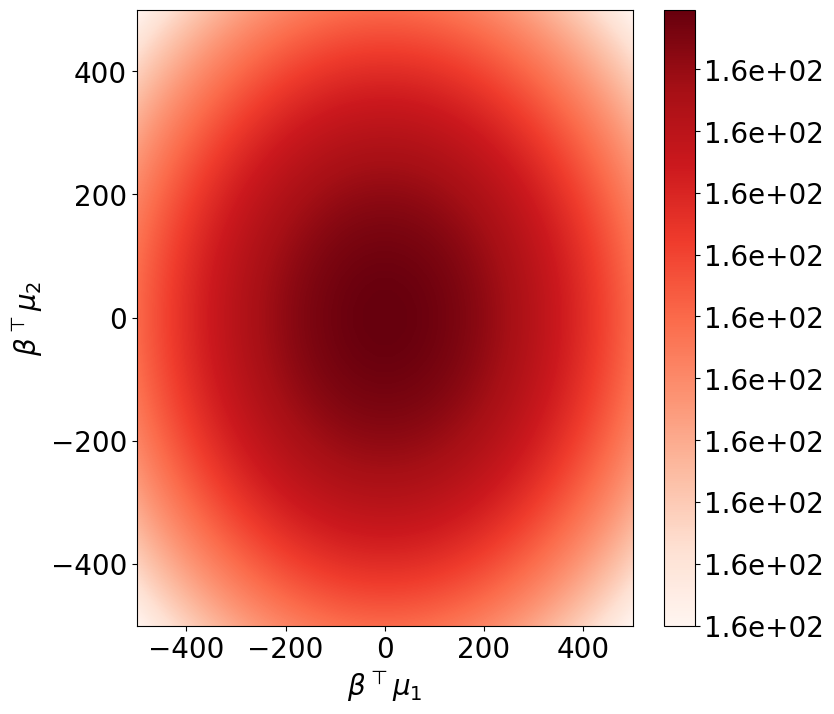}
        \caption*{}
    \end{minipage}
    \vspace{-0.2cm}
\caption{Component analysis of \textit{Separability} in $\mathbb{R}^{2000}, \mathbb{R}^{20000}, \mathbb{R}^{320000}$ (left to right) in the range $[-500, 500]$. Top: \textit{Separability} of the dominant component $s_L$ i.e. \cref{eq_s_main}. Bottom: sum of the other terms in \cref{eq_s_full}, which make only suppressed contributions.}
\label{fig_compo_sep_range_100}
\end{figure}

\begin{figure}[p]
    \centering
    \begin{minipage}{0.32\textwidth}
        \centering
        \includegraphics[width=\textwidth]{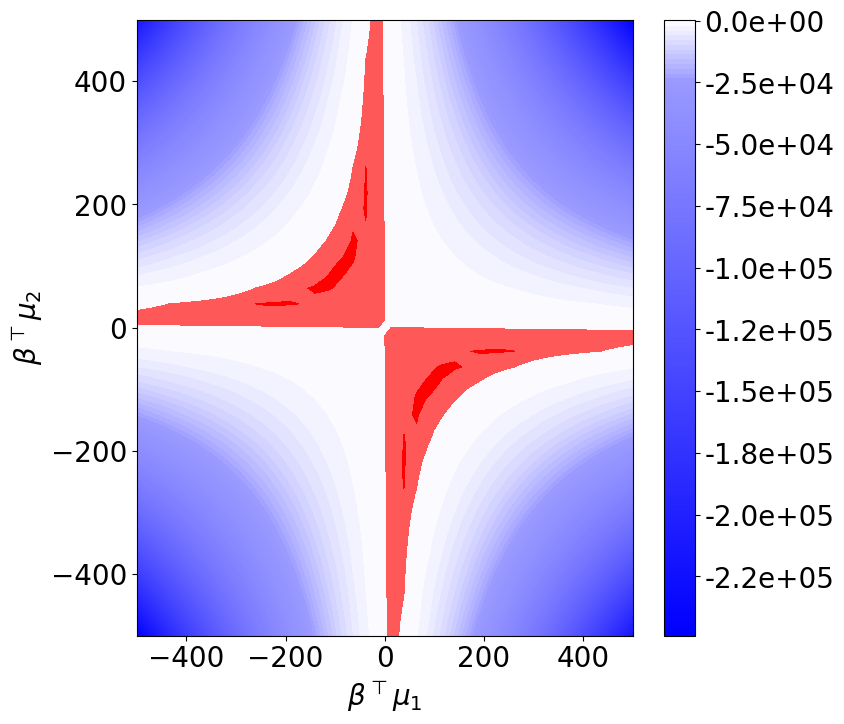}
        \caption*{}
    \end{minipage}
    \hfill
    \begin{minipage}{0.32\textwidth}
        \centering
        \includegraphics[width=\textwidth]{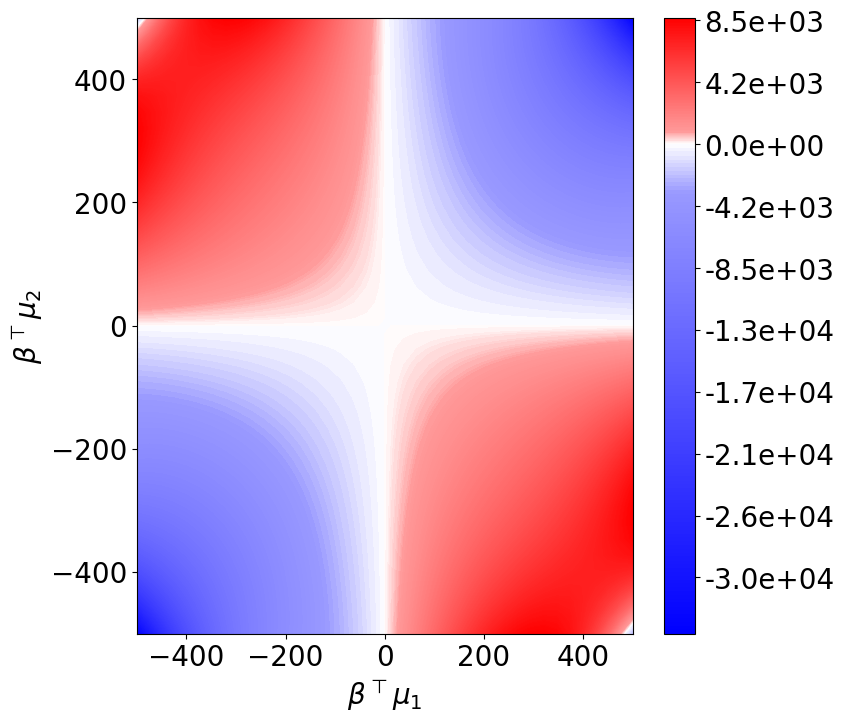}
        \caption*{}
    \end{minipage}
    \begin{minipage}{0.32\textwidth}
        \centering
		\includegraphics[width=\textwidth]{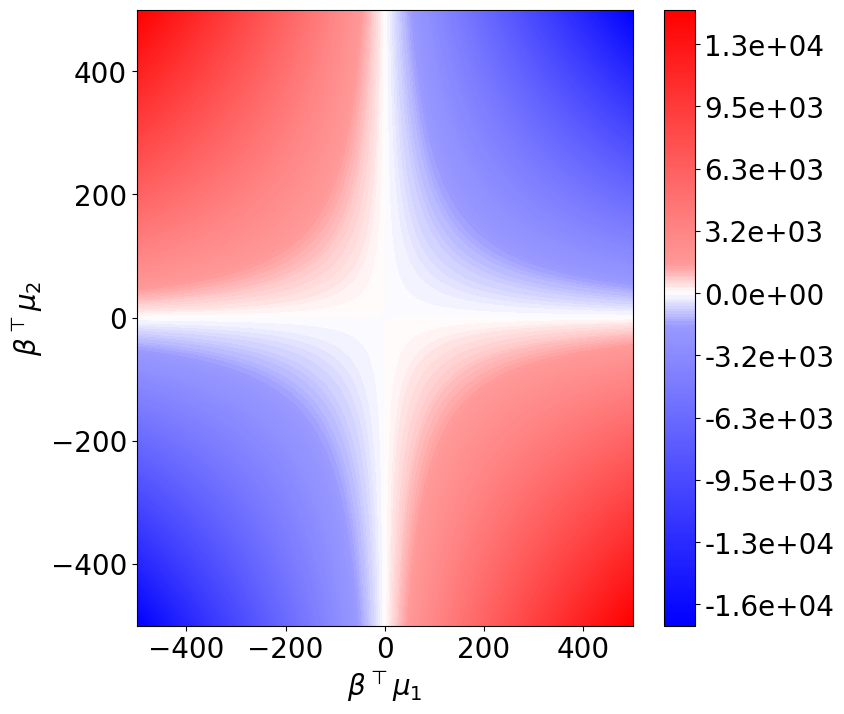}
        \caption*{}
    \end{minipage}
    \vspace{-0.2cm}
    \begin{minipage}{0.32\textwidth}
        \centering
        \includegraphics[width=\textwidth]{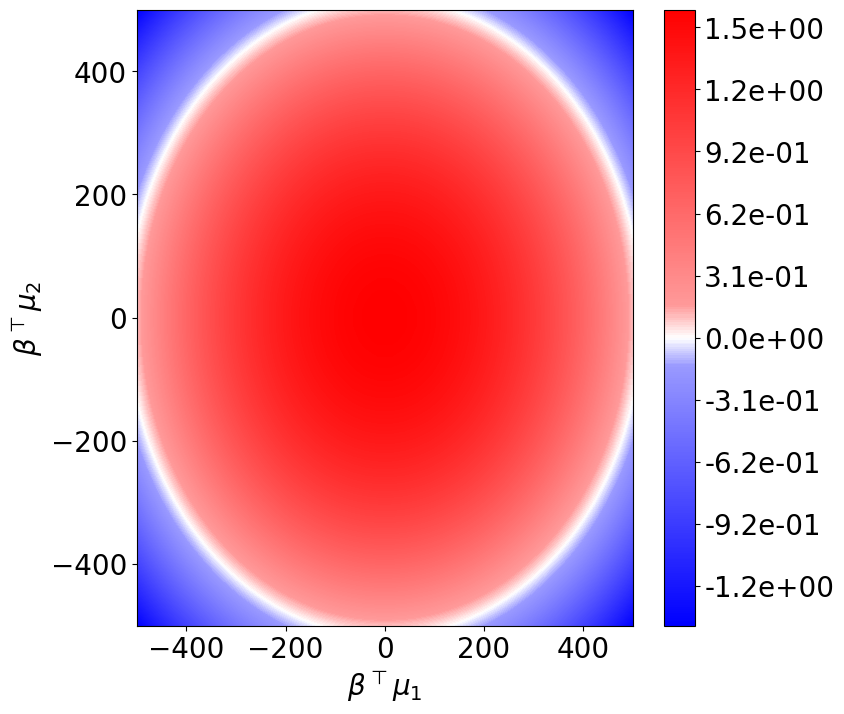}
        \caption*{}
    \end{minipage}
    \hfill
    \begin{minipage}{0.32\textwidth}
        \centering
        \includegraphics[width=\textwidth]{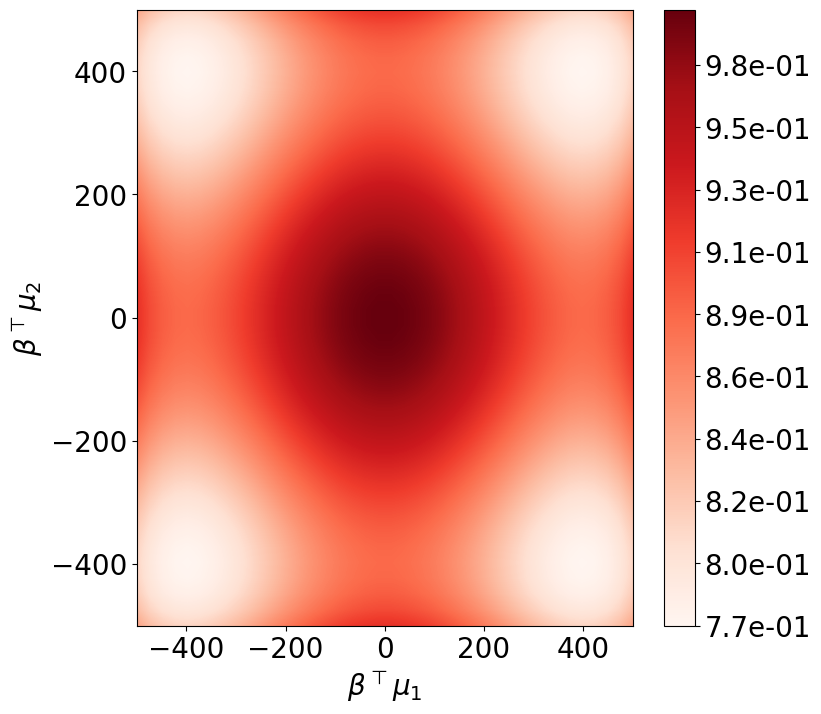}
        \caption*{}
    \end{minipage}
    \hfill
    \begin{minipage}{0.32\textwidth}
        \centering
		\includegraphics[width=\textwidth]{Figures/how/theory_check/component_analysis/sep_320000_dim_500_range_first_part.png}
        \caption*{}
    \end{minipage}
    \vspace{-0.2cm}
\caption{Component analysis of \textit{Separability} in $\mathbb{R}^{2000}, \mathbb{R}^{20000}, \mathbb{R}^{320000}$ (left to right) in the range $[-500, 500]$. Top: \textit{Separability} of the dominant component $s_L$ i.e. \cref{eq_s_main}. Bottom: sum of the other terms in \cref{eq_s_full}, which make only suppressed contributions.}
\label{fig_compo_sep_range_500}
\end{figure}

\begin{figure}[p]
    \centering
    \begin{minipage}{0.32\textwidth}
        \centering
        \includegraphics[width=\textwidth]{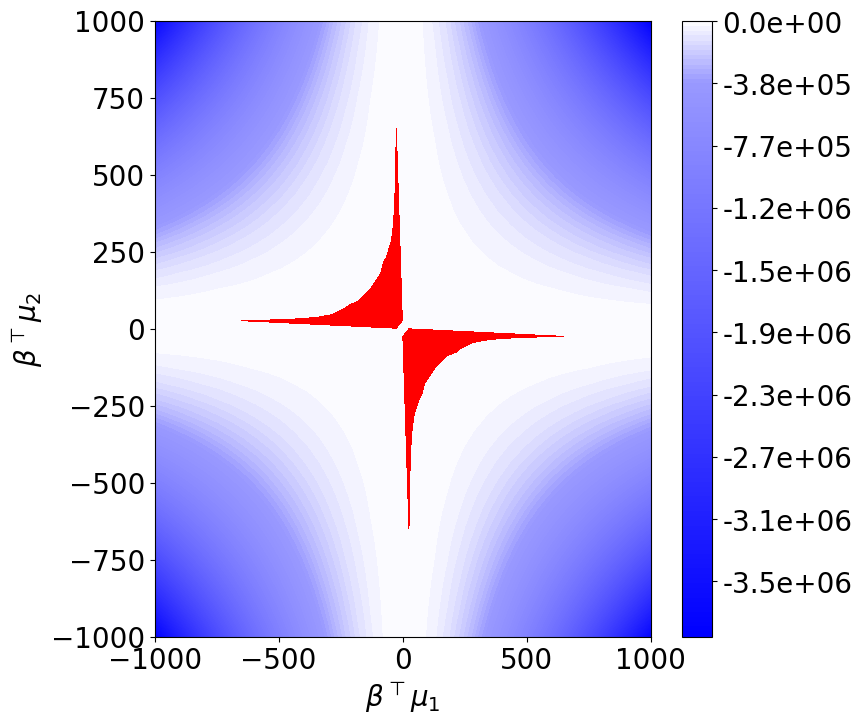}
        \caption*{}
    \end{minipage}
    \hfill
    \begin{minipage}{0.32\textwidth}
        \centering
        \includegraphics[width=\textwidth]{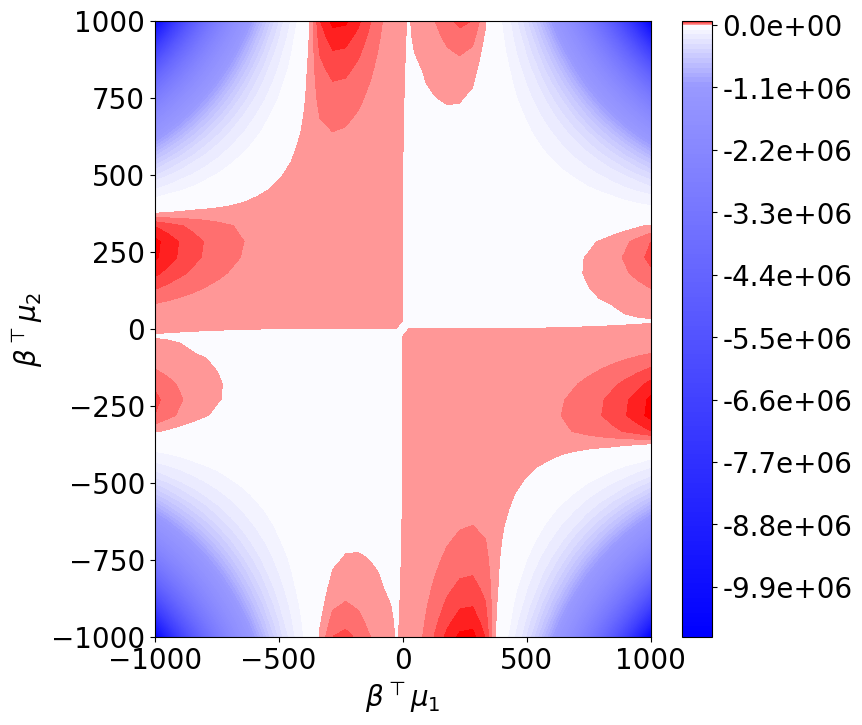}
        \caption*{}
    \end{minipage}
    \begin{minipage}{0.32\textwidth}
        \centering
		\includegraphics[width=\textwidth]{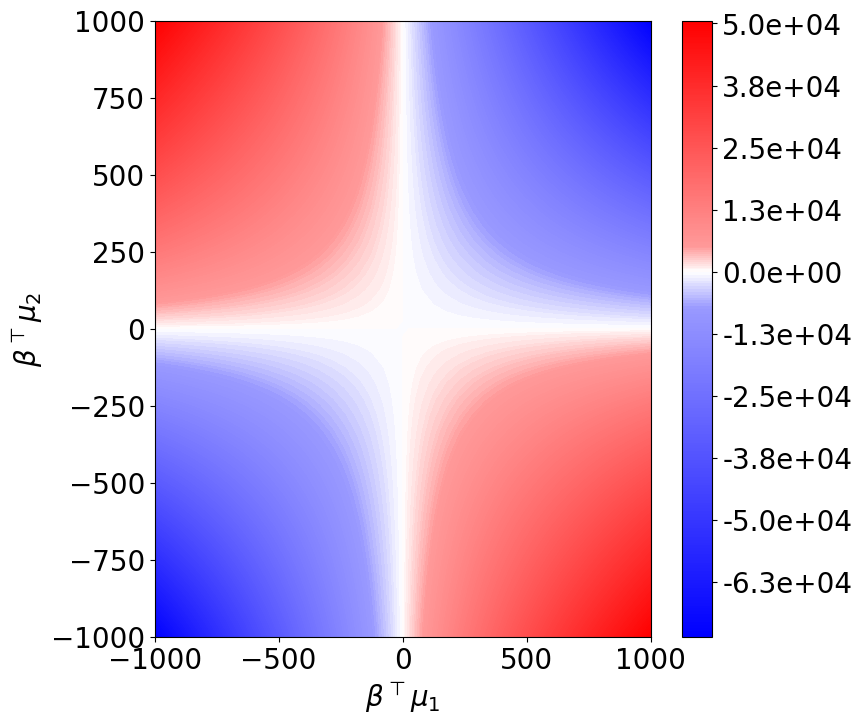}
        \caption*{}
    \end{minipage}
    \vspace{-0.2cm}
    \begin{minipage}{0.32\textwidth}
        \centering
        \includegraphics[width=\textwidth]{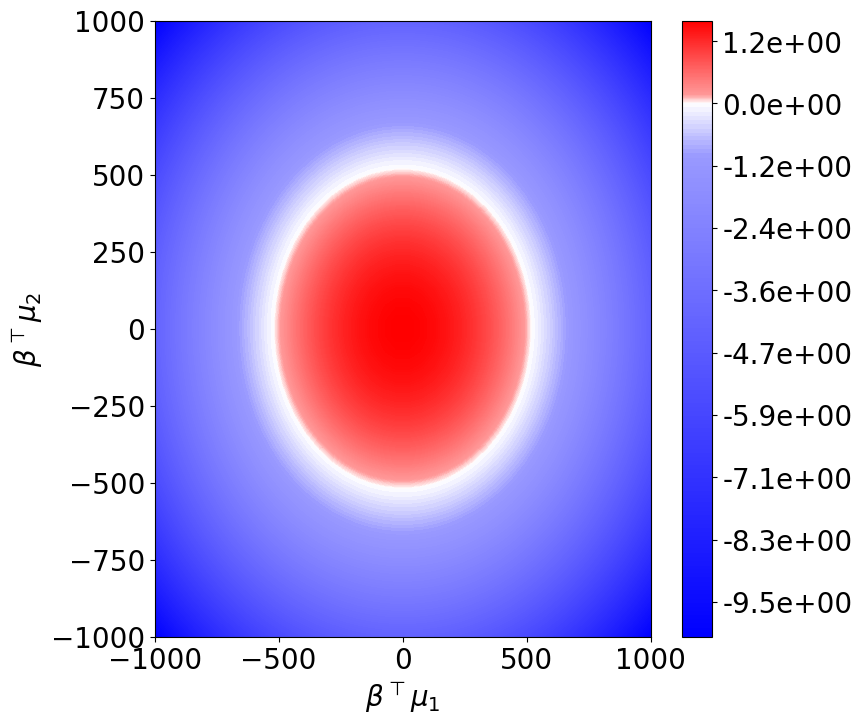}
        \caption*{}
    \end{minipage}
    \hfill
    \begin{minipage}{0.32\textwidth}
        \centering
        \includegraphics[width=\textwidth]{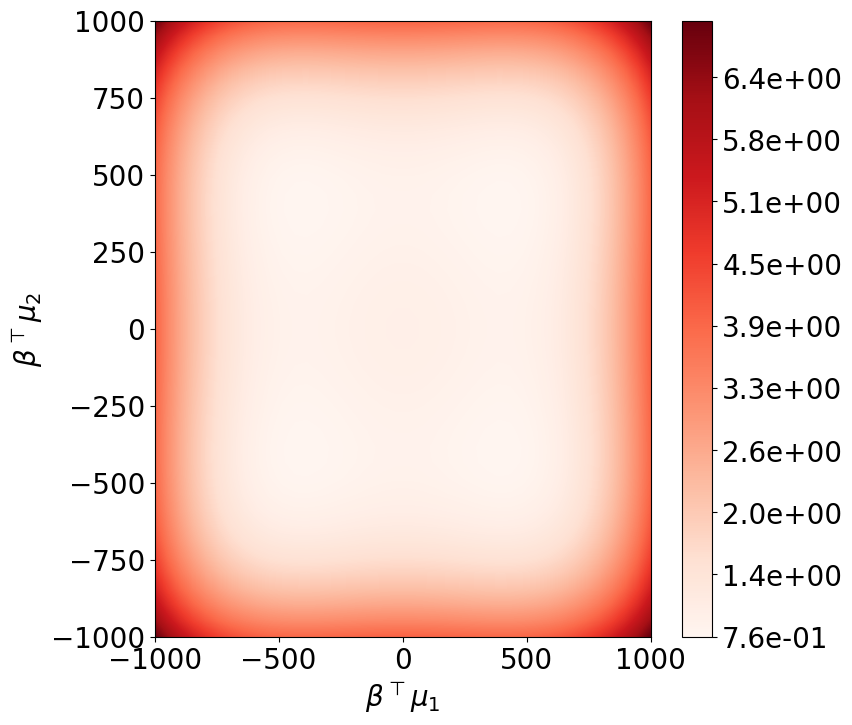}
        \caption*{}
    \end{minipage}
    \hfill
    \begin{minipage}{0.32\textwidth}
        \centering
		\includegraphics[width=\textwidth]{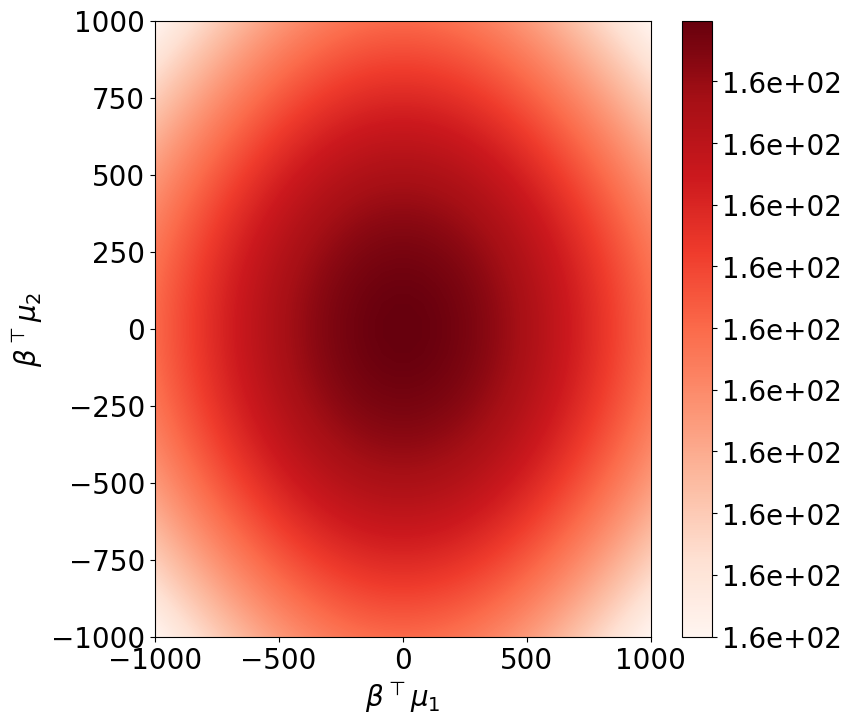}
        \caption*{}
    \end{minipage}
    \vspace{-0.2cm}
\caption{Component analysis of \textit{Separability} in $\mathbb{R}^{2000}, \mathbb{R}^{20000}, \mathbb{R}^{320000}$ (left to right) in the range $[-1000, 1000]$. Top: \textit{Separability} of the dominant component $s_L$ i.e. \cref{eq_s_main}. Bottom: sum of the other terms in \cref{eq_s_full}, which make only suppressed contributions.}
\label{fig_compo_sep_range_1000}
\end{figure}

\clearpage

\subsection{Empirical Insights into High-Dimensional Asymptotics} 
\label{sec_aymtotic}
We reinforce our claims by demonstrating that the asymegime.
In asymptotic analysis, $\ppn, \ppd, \ppN \rightarrow \infty$ ptotic assumptions underlying our theoretical results become increasingly valid as the dimensionality grows, showing numerical convergence toward the asymptotic ris crucial for observing the result.
Please see \cref{fig_coh_theory}, \cref{fig_sep_theory} for the \textit{Cohesion} and \textit{Separability} in $\mathbb{R}^{2000}, \mathbb{R}^{20000}, \mathbb{R}^{320000}$, respectively.
As the dimension increases, the range where \textit{Cohesion} and \textit{Separability} align with our expectations.

For component analysis, please refer to \cref{fig_compo_coh_range_100}, \cref{fig_compo_coh_range_500}, and \cref{fig_compo_coh_range_1000} for \textit{Cohesion}, which demonstrates progressively wider ranges, and \cref{fig_compo_sep_range_100}, \cref{fig_compo_sep_range_500}, and \cref{fig_compo_sep_range_1000} for \textit{Separability}, which exhibits a same ranges. We compare \textit{Cohesion} and \textit{Separability} from the predominant $s_L$ term (\cref{eq_c_main} and \cref{eq_s_main}), with the suppressed contributions from other terms of \textit{Cohesion} and \textit{Separability} of $F_L$ (\cref{eq_c_full} and \cref{eq_s_full}).

\section{Theory check expr}

\subsection{Additional Observations of two-classes Experiments}
\label{app_sec_indi_plot_expr123}
\begin{figure*}[b!]
    \centering
    \begin{minipage}{0.32\textwidth}
        \centering
\includegraphics[width=\textwidth]{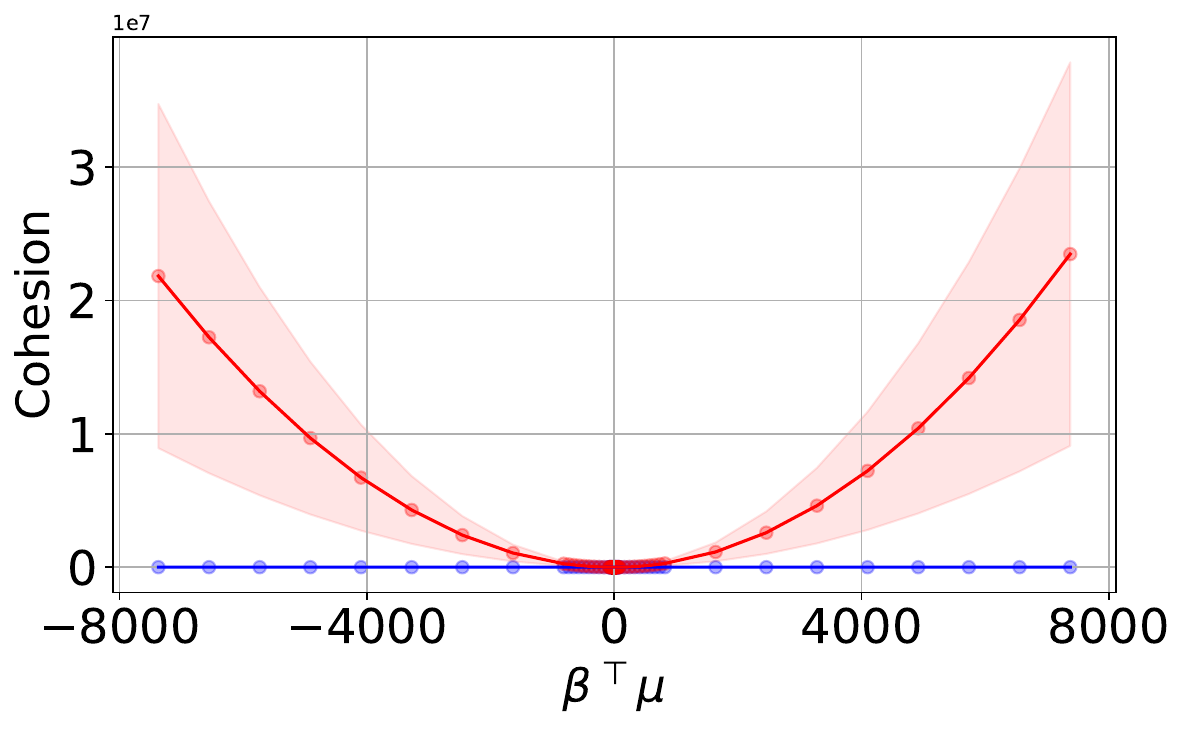}
        \caption*{\textit{Cohesion}: Data 1}
    \end{minipage}
    \hfill
    \begin{minipage}{0.32\textwidth}
        \centering
\includegraphics[width=\textwidth]{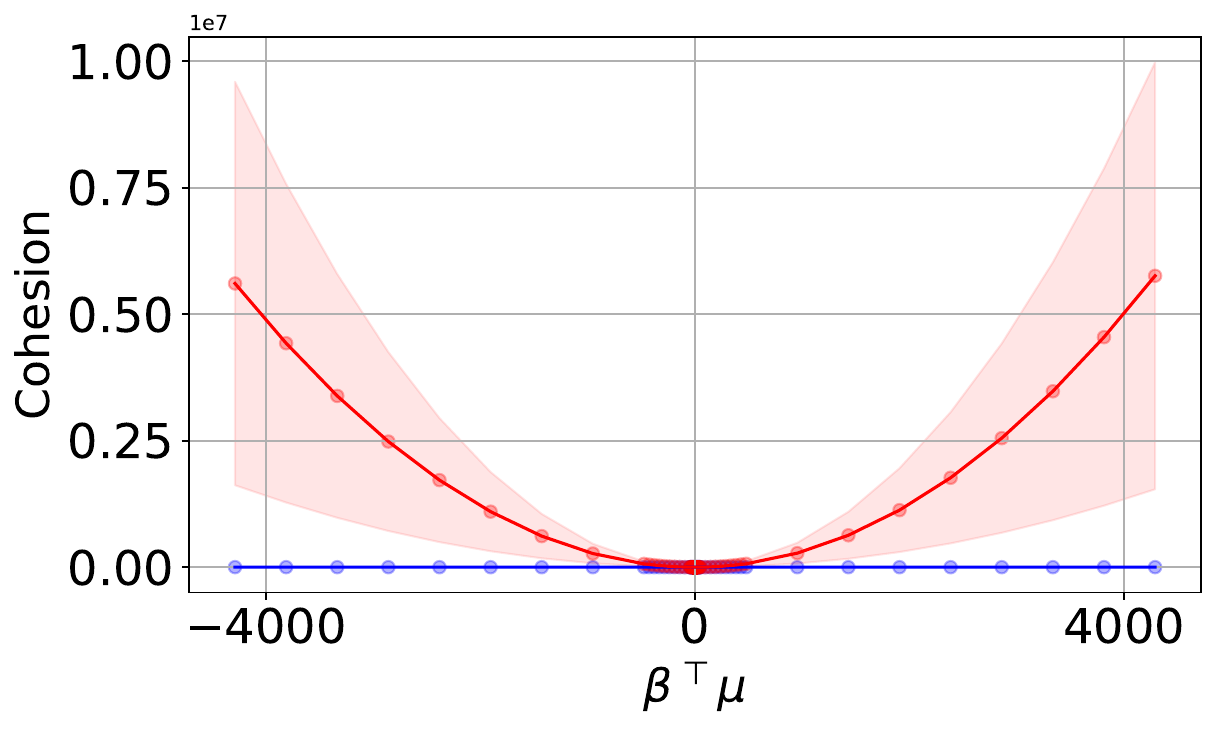}
        \caption*{\textit{Cohesion}: Data 2}
    \end{minipage}
    \hfill
    \begin{minipage}{0.32\textwidth}
        \centering
\includegraphics[width=\textwidth]{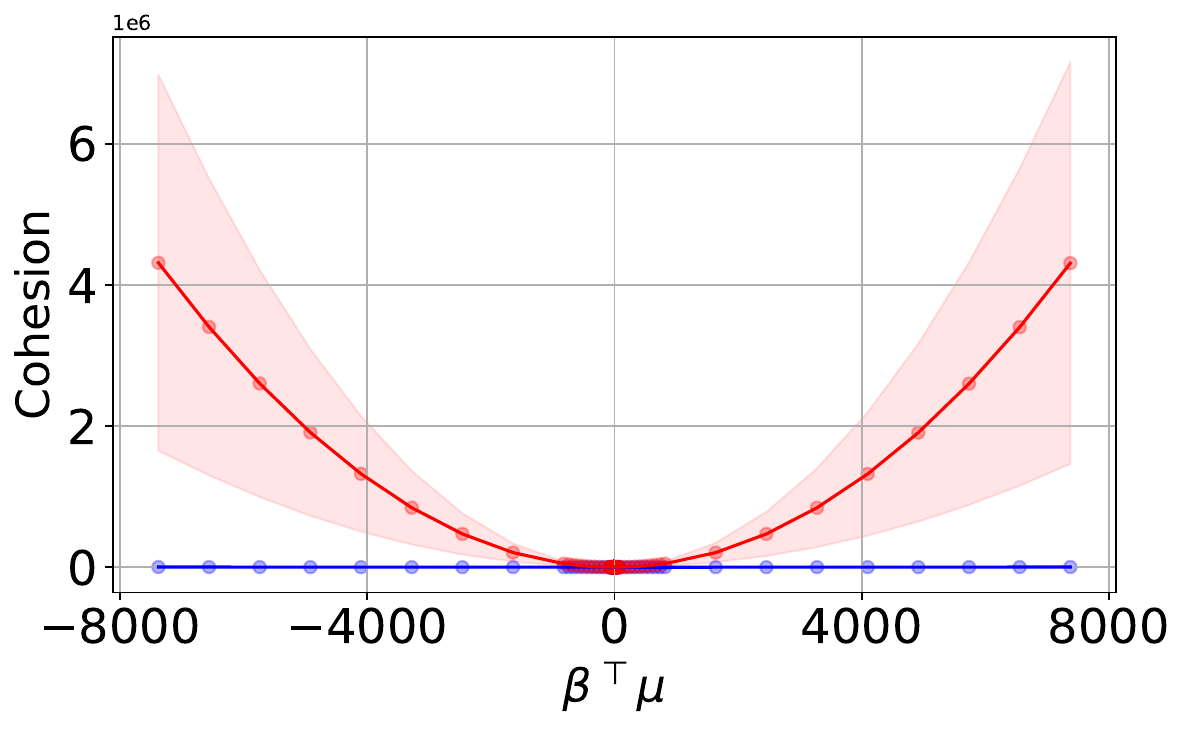}
      \caption*{\textit{Cohesion}: Data 3}
    \end{minipage}
    \vspace{0.2cm}
   \begin{minipage}{0.32\textwidth}
        \centering
\includegraphics[width=\textwidth]{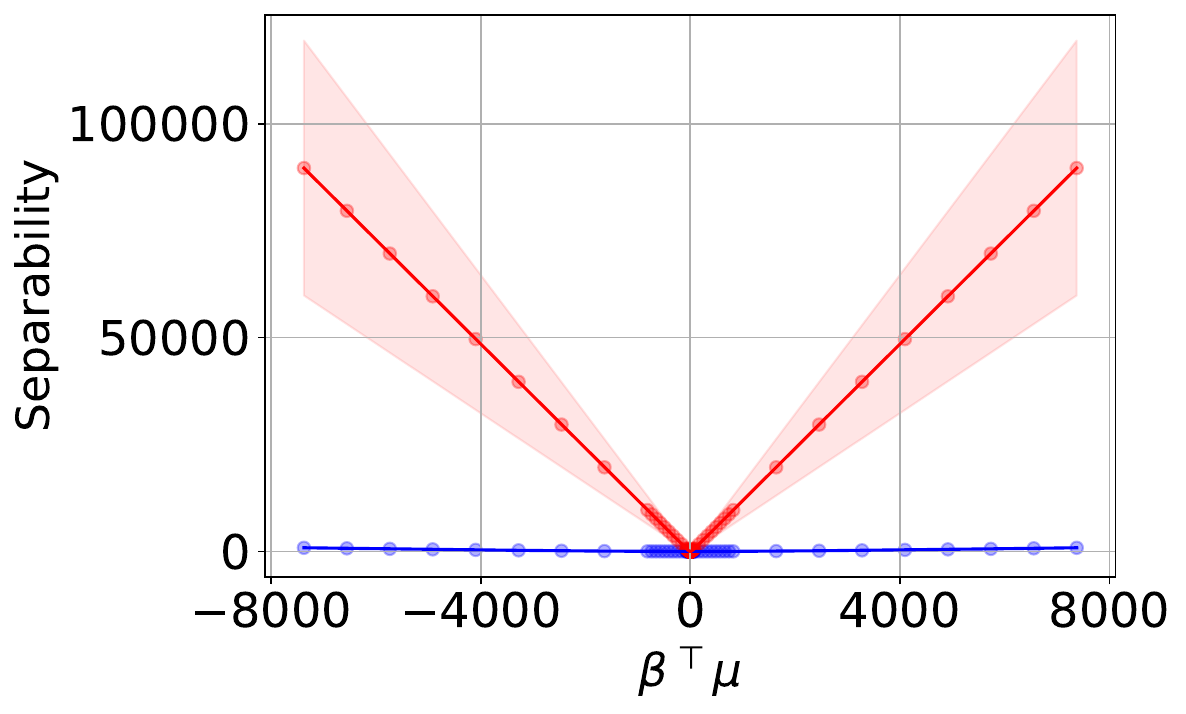}
        \caption*{\textit{Separability}: Data 1}
    \end{minipage}
    \hfill
    \begin{minipage}{0.32\textwidth}
        \centering
\includegraphics[width=\textwidth]{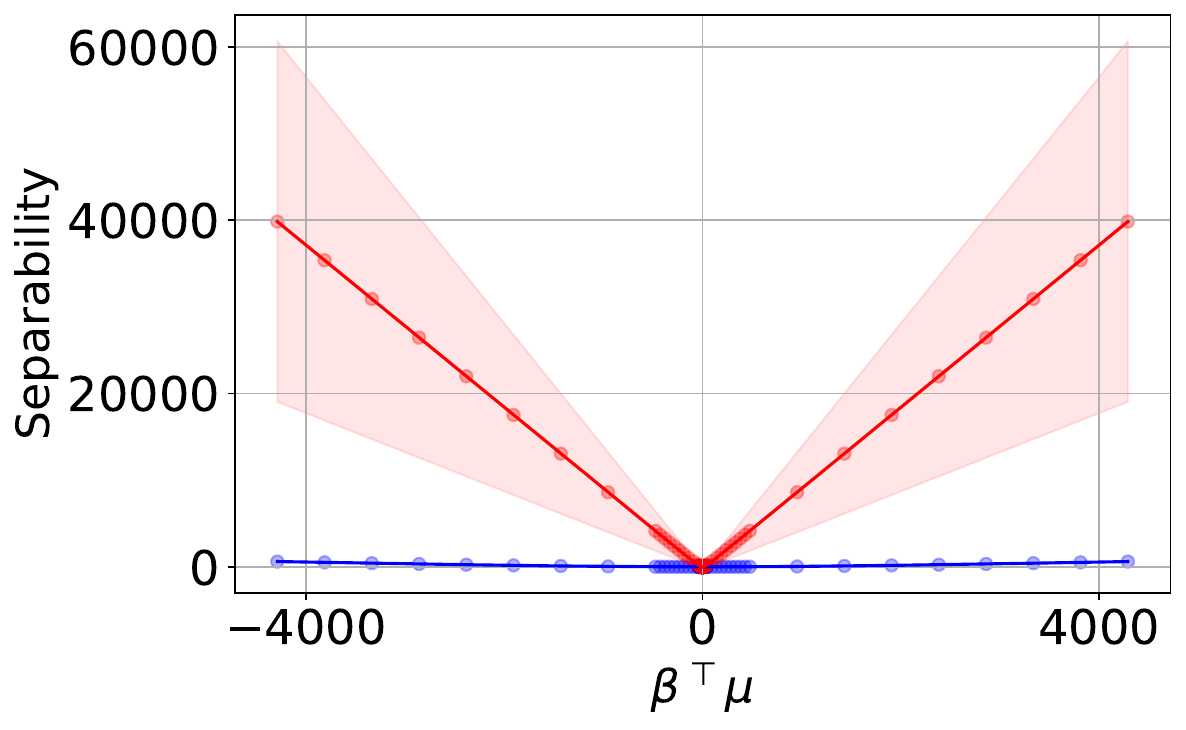}
        \caption*{\textit{Separability}: Data 2}
    \end{minipage}
    \hfill
   \begin{minipage}{0.32\textwidth}
        \centering
\includegraphics[width=\textwidth]{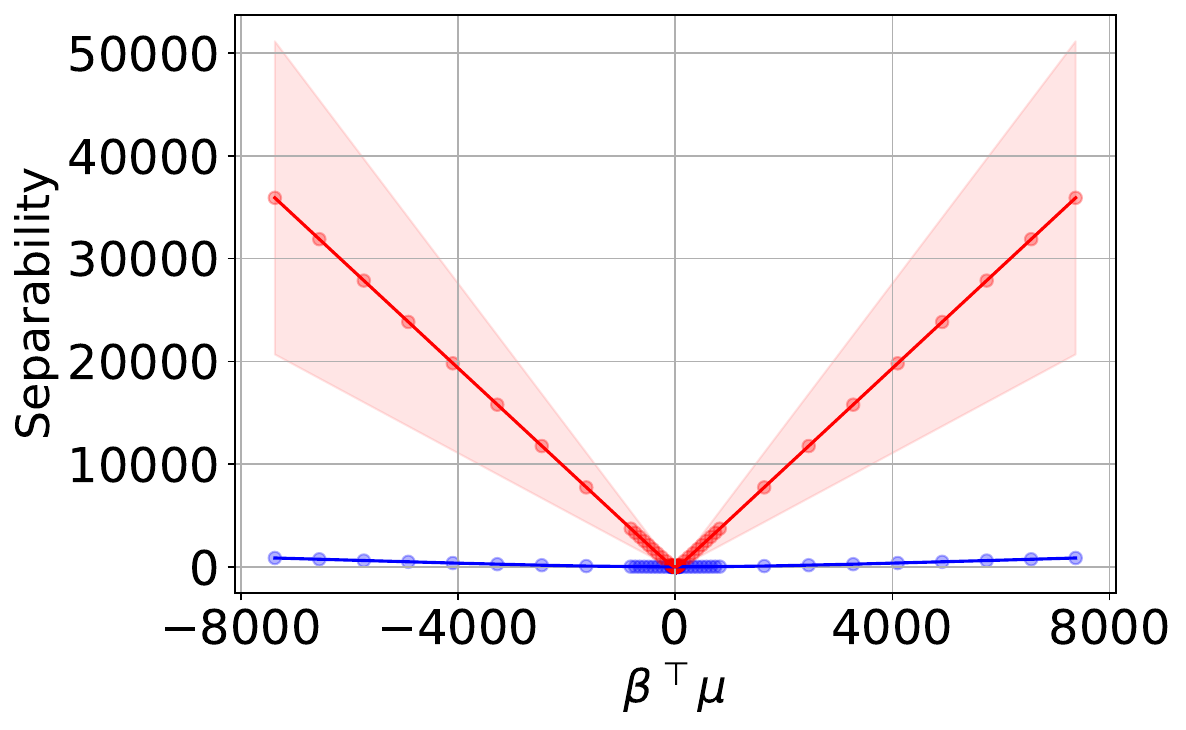}
        \caption*{\textit{Separability}: Data 3}
    \end{minipage}
    \vspace{0.2cm}
       \begin{minipage}{0.32\textwidth}
        \centering
\includegraphics[width=\textwidth]{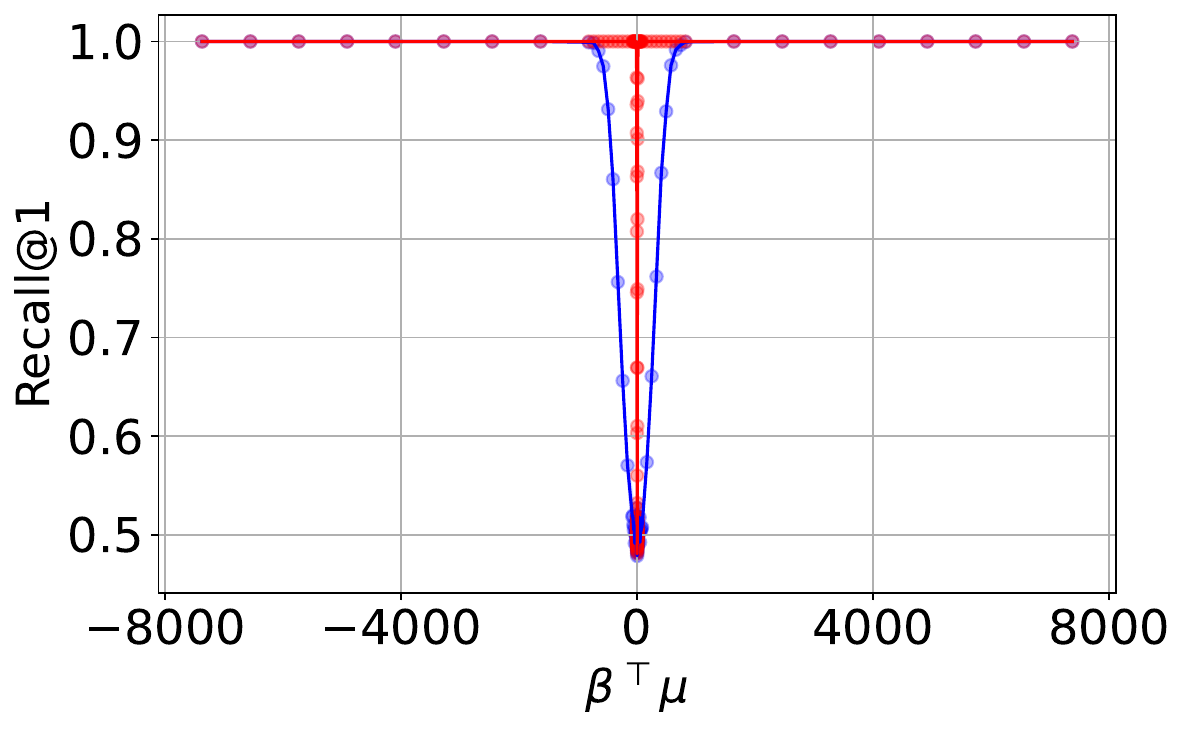}
        \caption*{Recall@1(IP): Data 1}
    \end{minipage}
    \hfill
    \begin{minipage}{0.32\textwidth}
        \centering
\includegraphics[width=\textwidth]{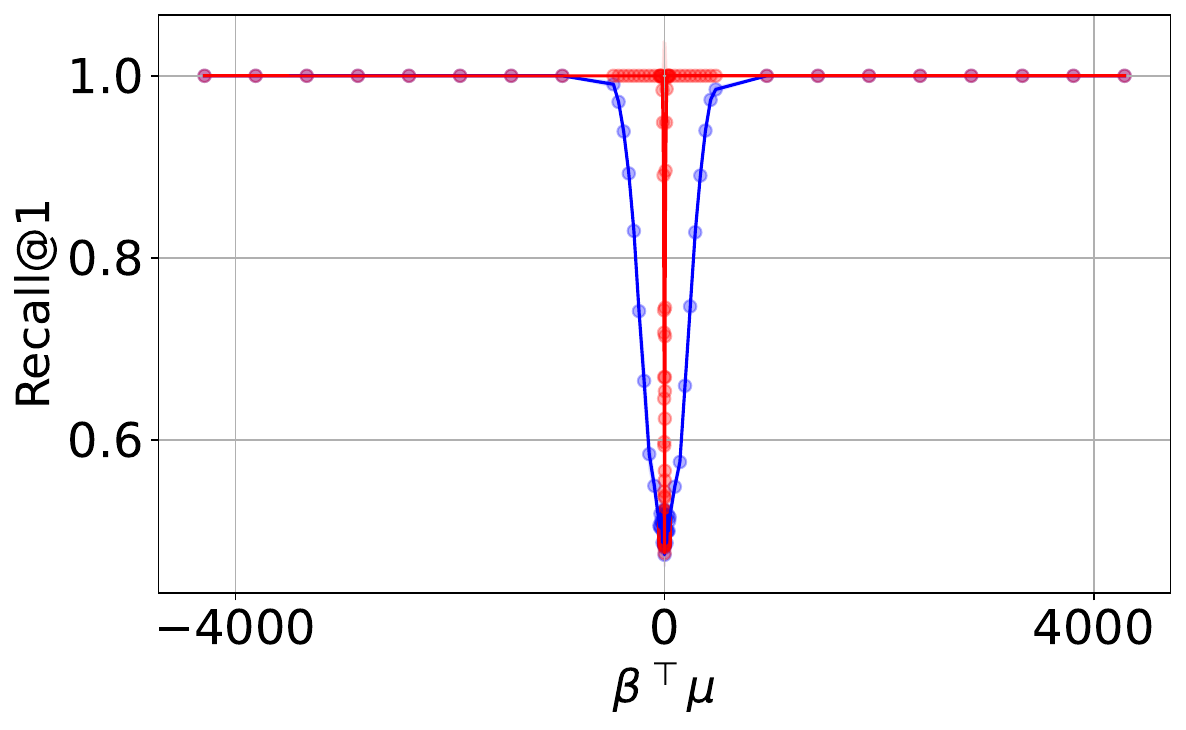}
        \caption*{Recall@1(IP): Data 2}
    \end{minipage}
    \hfill
   \begin{minipage}{0.32\textwidth}
        \centering
\includegraphics[width=\textwidth]{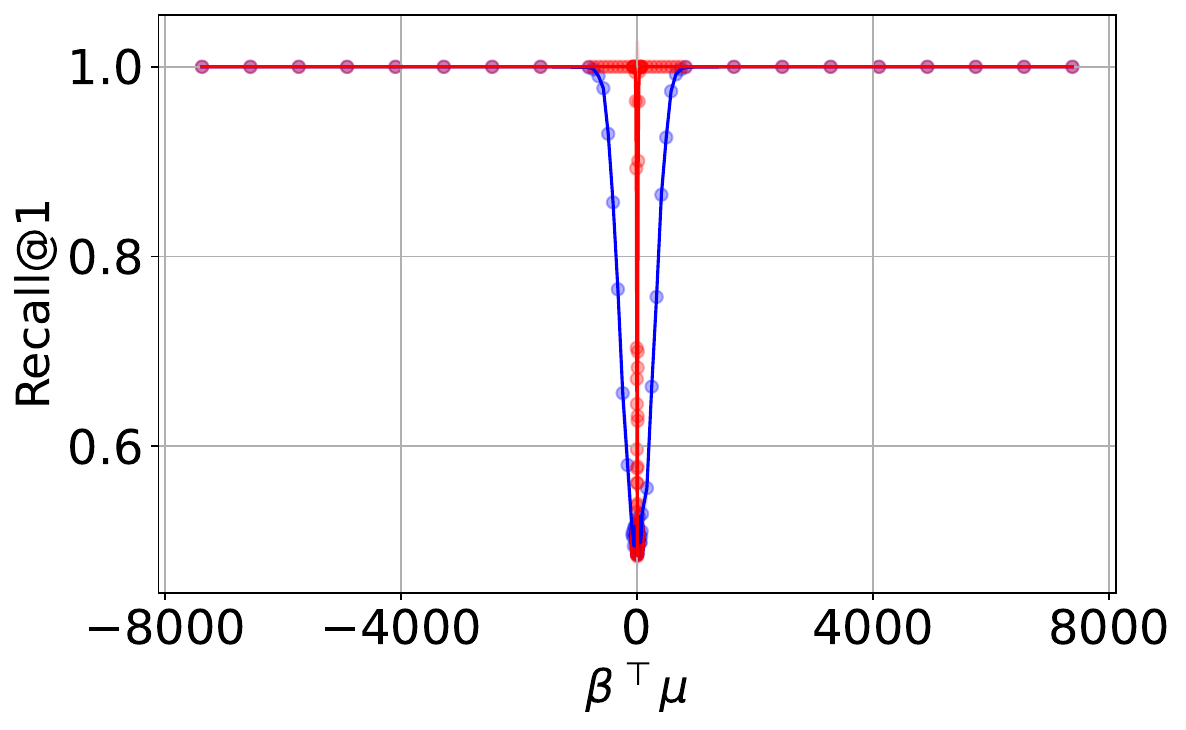}
        \caption*{Recall@1(IP): Data 3}
    \end{minipage}
    \vspace{0.2cm}
       \begin{minipage}{0.32\textwidth}
        \centering
\includegraphics[width=\textwidth]{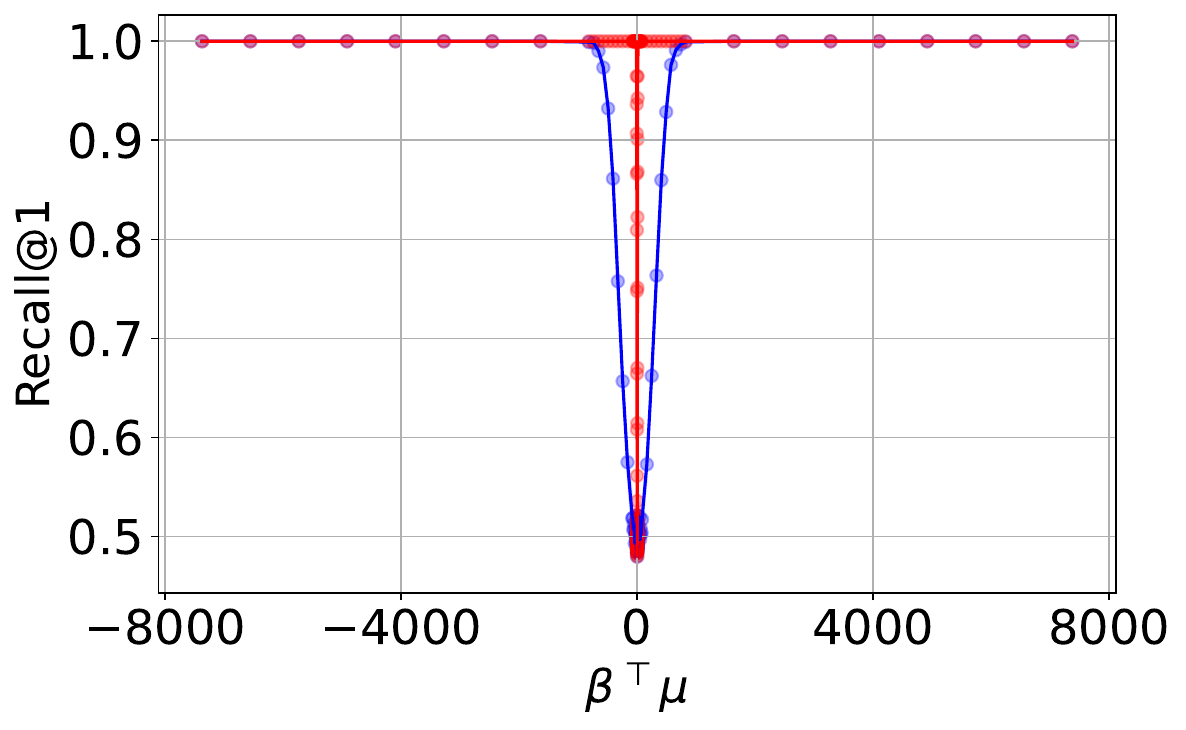}
        \caption*{Recall@1(cos): Data 1}
    \end{minipage}
    \hfill
    \begin{minipage}{0.32\textwidth}
        \centering
\includegraphics[width=\textwidth]{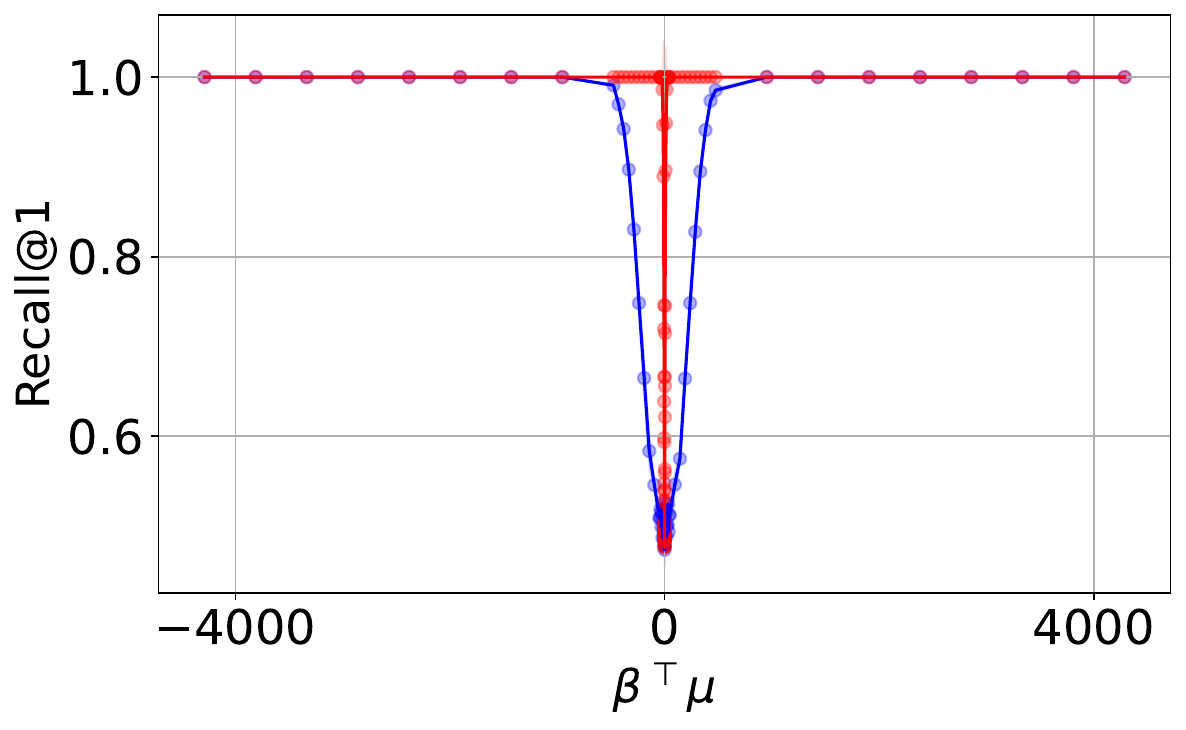}
        \caption*{Recall@1(cos): Data 2}
    \end{minipage}
    \hfill
   \begin{minipage}{0.32\textwidth}
        \centering
\includegraphics[width=\textwidth]{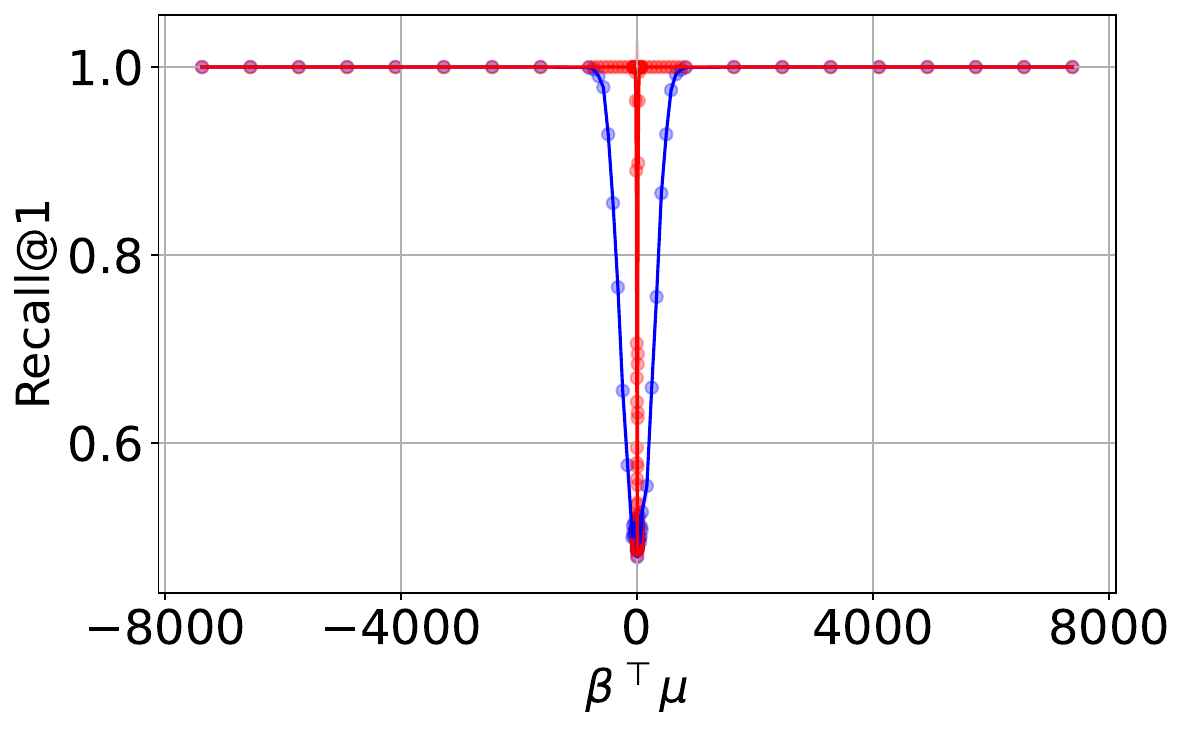}
        \caption*{Recall@1(cos): Data 3}
    \end{minipage}
    \caption{Expr. \RNum{1}: translation ($e$) variation case (linear scale).  \begin{tikzpicture}[baseline=-0.5ex]
        \protect\draw[line width=0.8pt, color={rgb,255:red,255; green,0; blue,0}] (0, 0) -- (0.4, 0);
    \end{tikzpicture} is after one step training. \begin{tikzpicture}[baseline=-0.5ex]
        \protect\draw[line width=0.8pt, color={rgb,255:red,0; green,0; blue,255}] (0, 0) -- (0.4, 0);
    \end{tikzpicture} is from initialization.
     As the \textit{train-unseen similarity} increases, both Cohesion and Separability become larger.
     \textit{Recall@1} follows in a similar trend to \textit{Separability}.}
    \label{fig_eval1}
\end{figure*}

\begin{figure*}[t!]
    \centering
    \begin{minipage}{0.32\textwidth}
        \centering
\includegraphics[width=\textwidth]{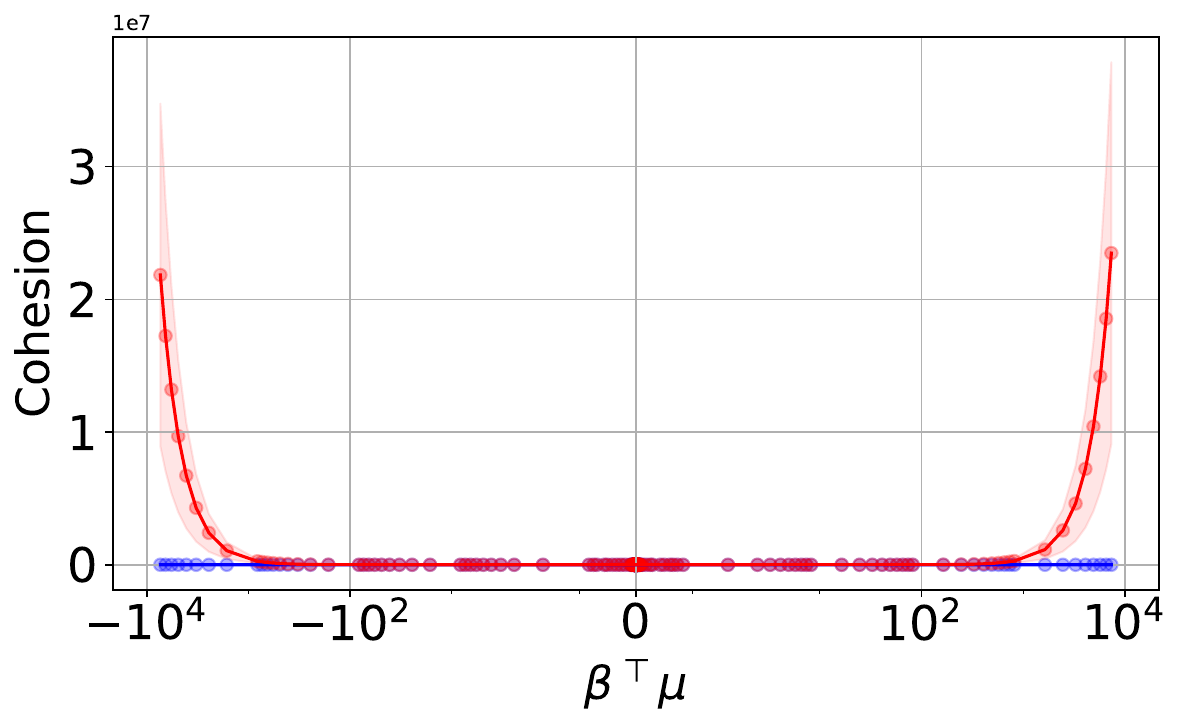}
        \caption*{\textit{Cohesion}: Data 1}
    \end{minipage}
    \hfill
    \begin{minipage}{0.32\textwidth}
        \centering
\includegraphics[width=\textwidth]{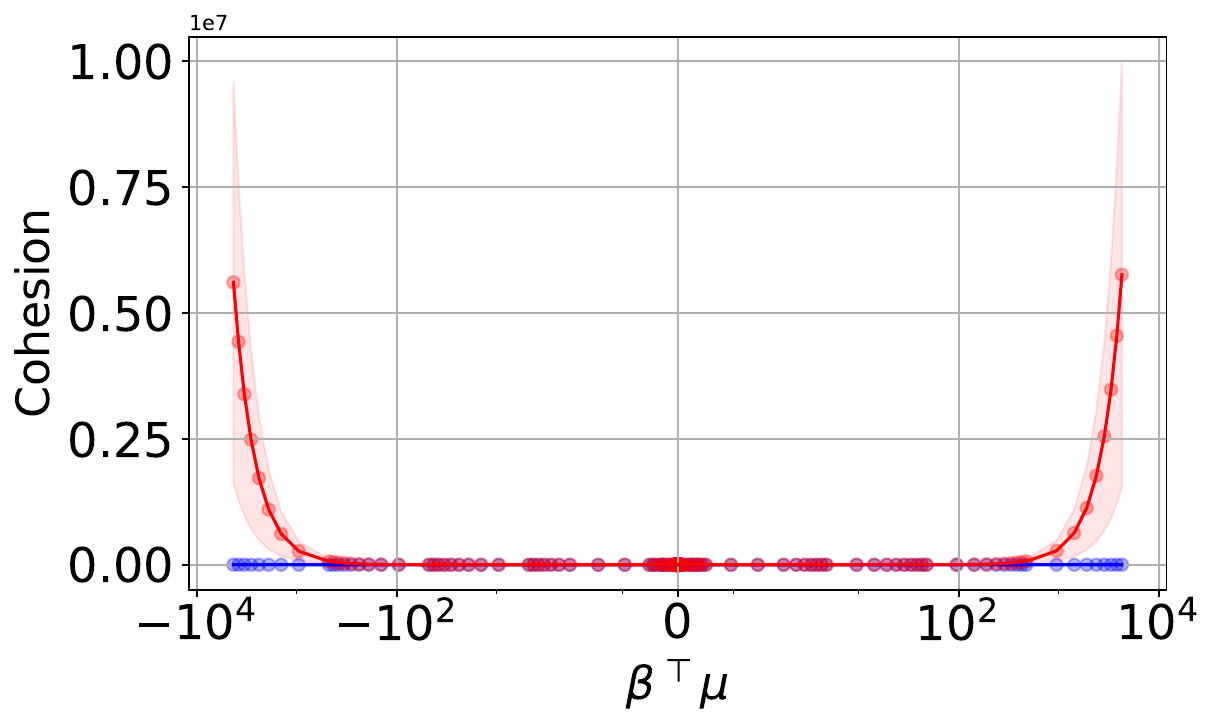}
        \caption*{\textit{Cohesion}: Data 2}
    \end{minipage}
    \hfill
    \begin{minipage}{0.32\textwidth}
        \centering
\includegraphics[width=\textwidth]{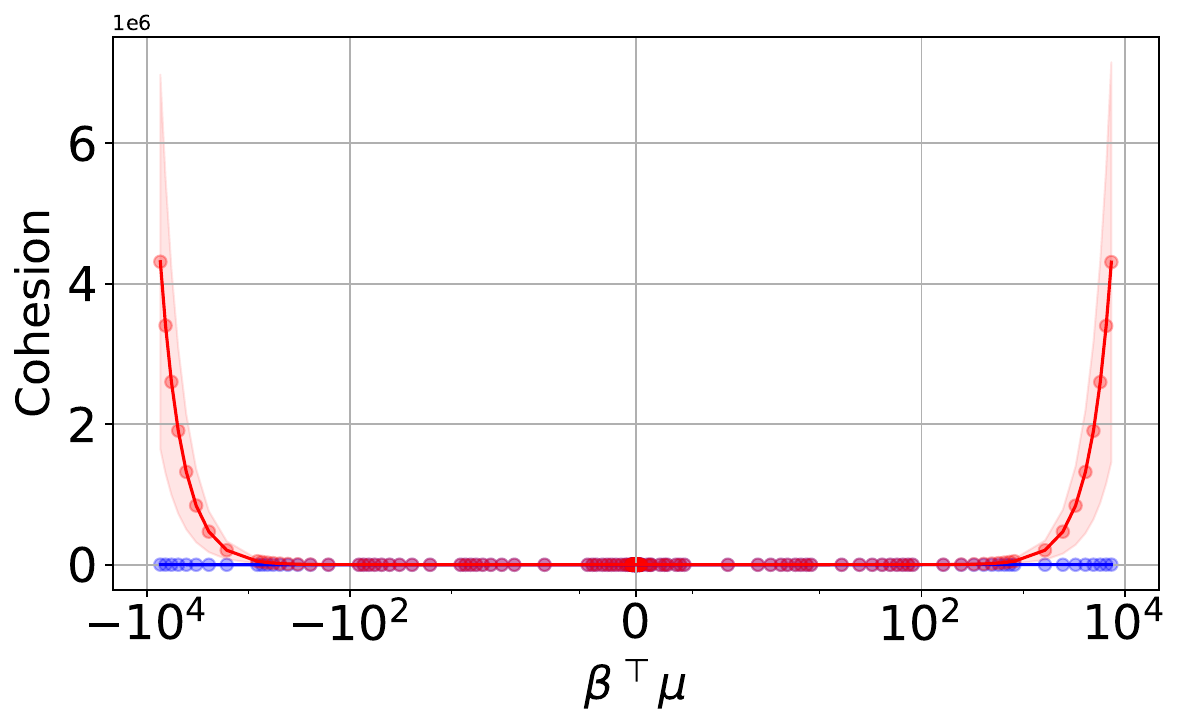}
      \caption*{\textit{Cohesion}: Data 3}
    \end{minipage}
    \vspace{0.2cm}
   \begin{minipage}{0.32\textwidth}
        \centering
\includegraphics[width=\textwidth]{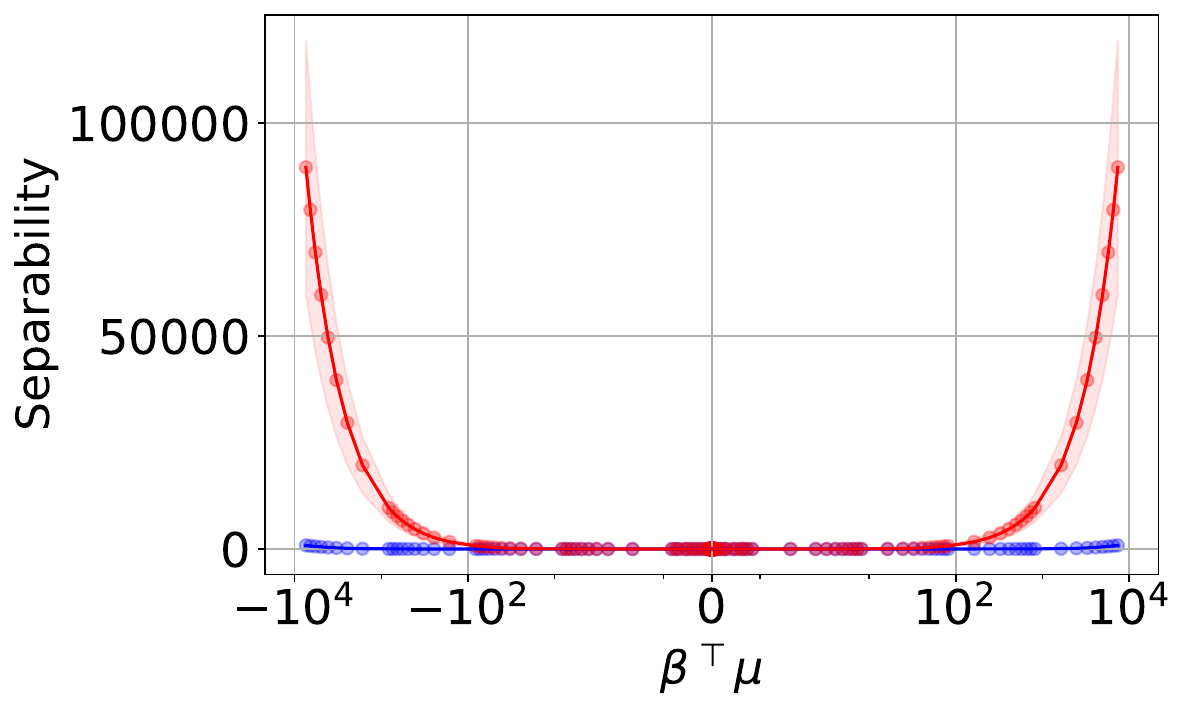}
        \caption*{\textit{Separability}: Data 1}
    \end{minipage}
    \hfill
    \begin{minipage}{0.32\textwidth}
        \centering
\includegraphics[width=\textwidth]{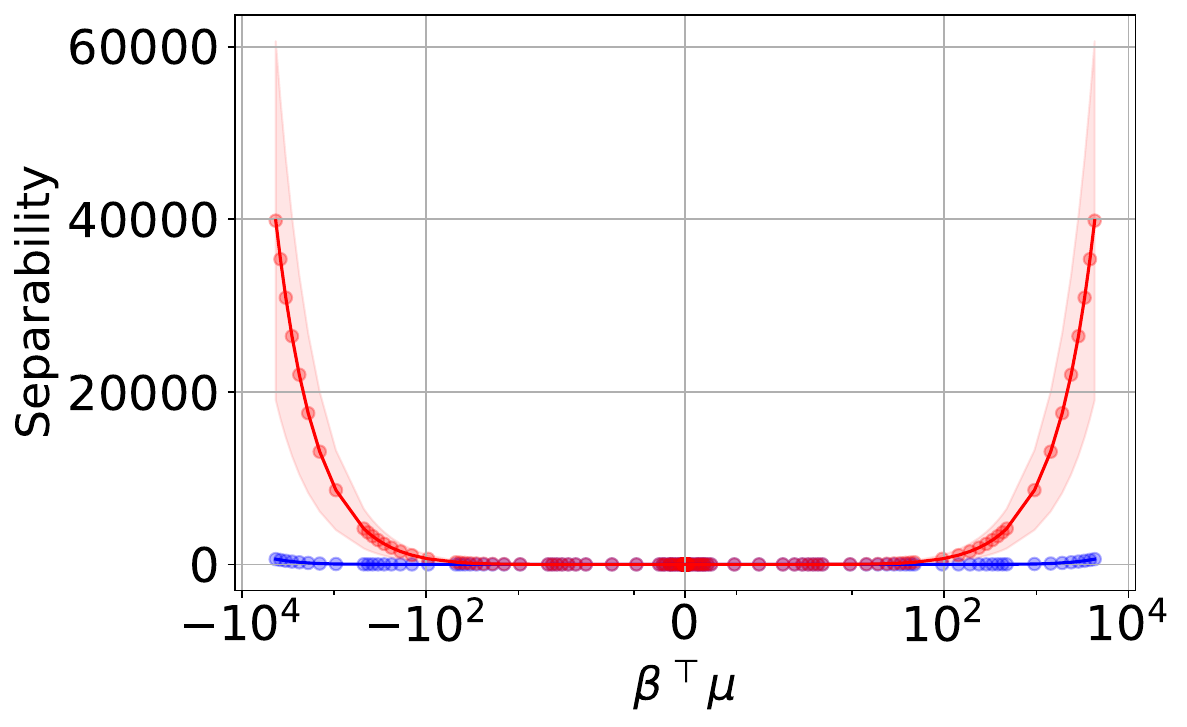}
        \caption*{\textit{Separability}: Data 2}
    \end{minipage}
    \hfill
   \begin{minipage}{0.32\textwidth}
        \centering
\includegraphics[width=\textwidth]{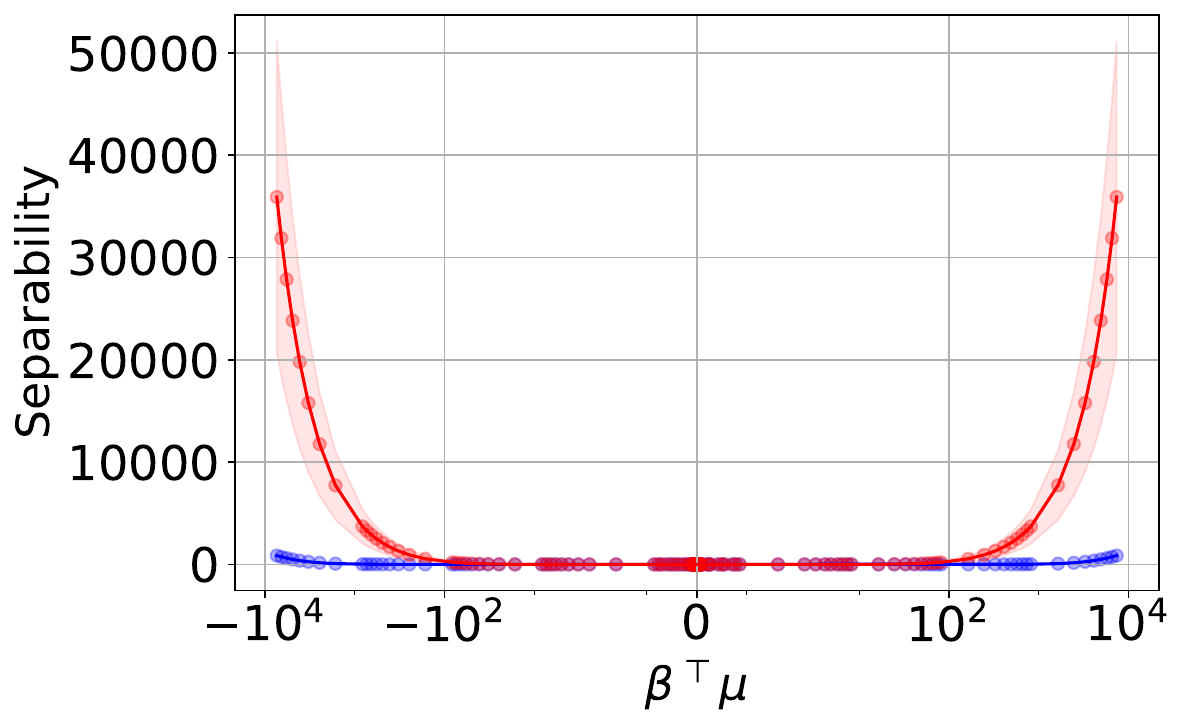}
        \caption*{\textit{Separability}: Data 3}
    \end{minipage}
    \vspace{0.2cm}
       \begin{minipage}{0.32\textwidth}
        \centering
\includegraphics[width=\textwidth]{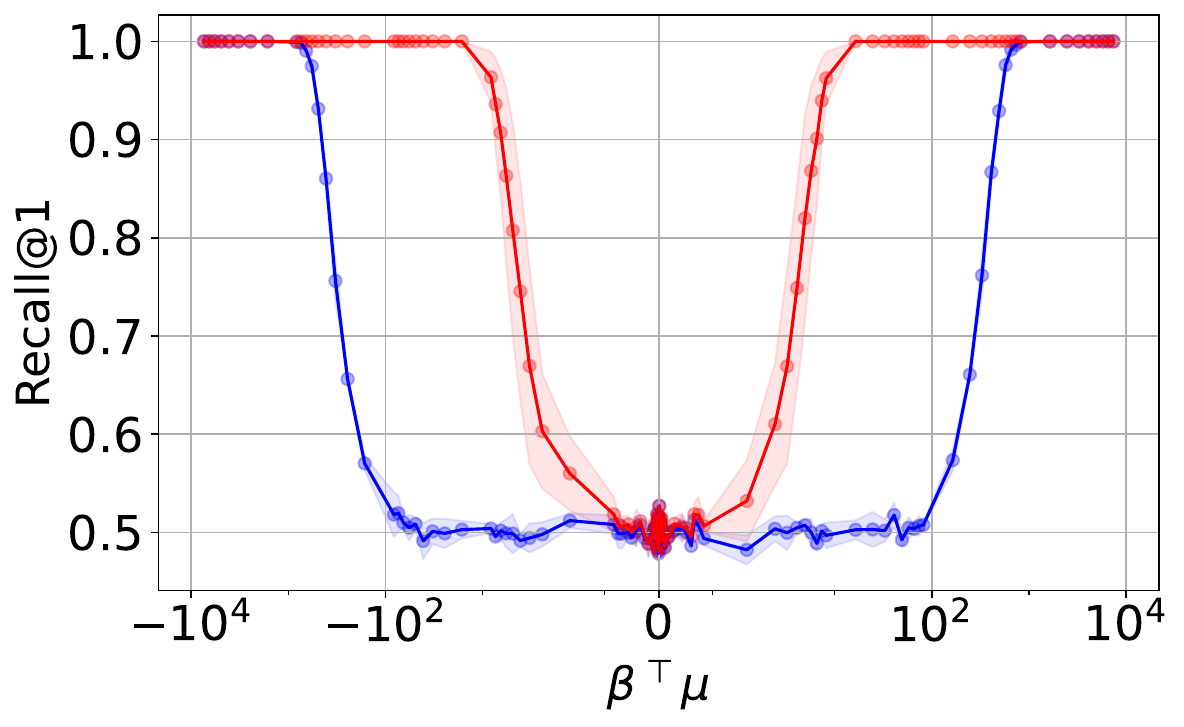}
        \caption*{Recall@1(IP): Data 1}
    \end{minipage}
    \hfill
    \begin{minipage}{0.32\textwidth}
        \centering
\includegraphics[width=\textwidth]{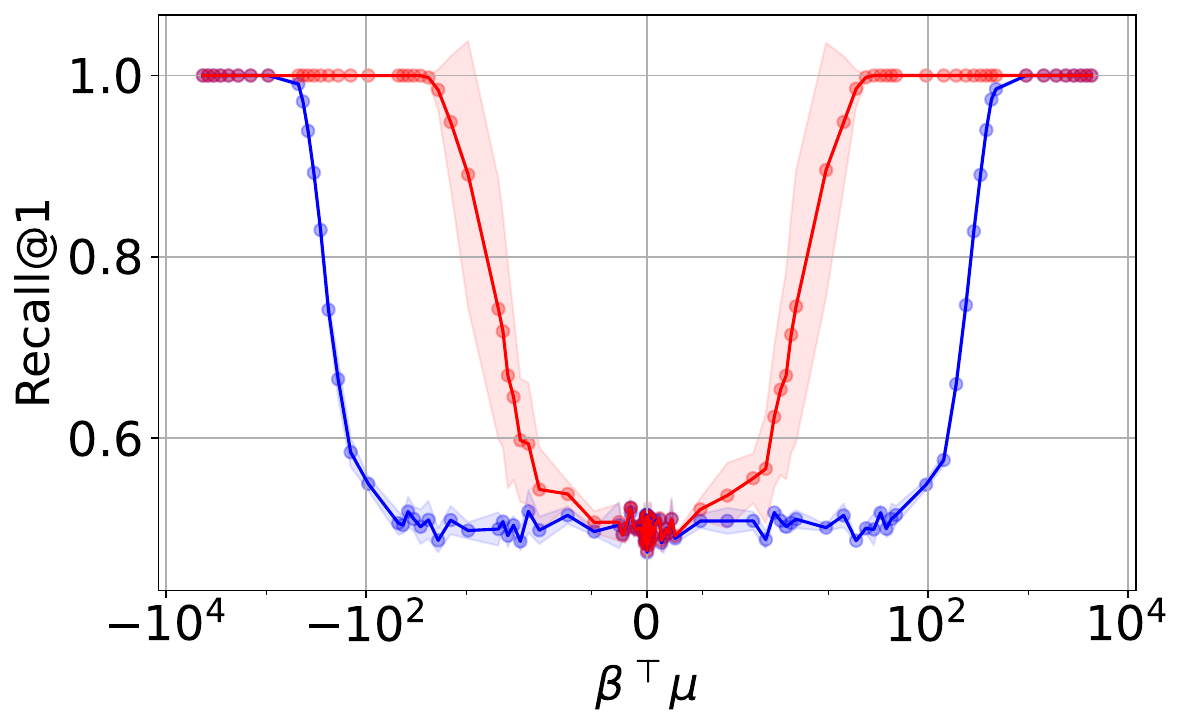}
        \caption*{Recall@1(IP): Data 2}
    \end{minipage}
    \hfill
   \begin{minipage}{0.32\textwidth}
        \centering
\includegraphics[width=\textwidth]{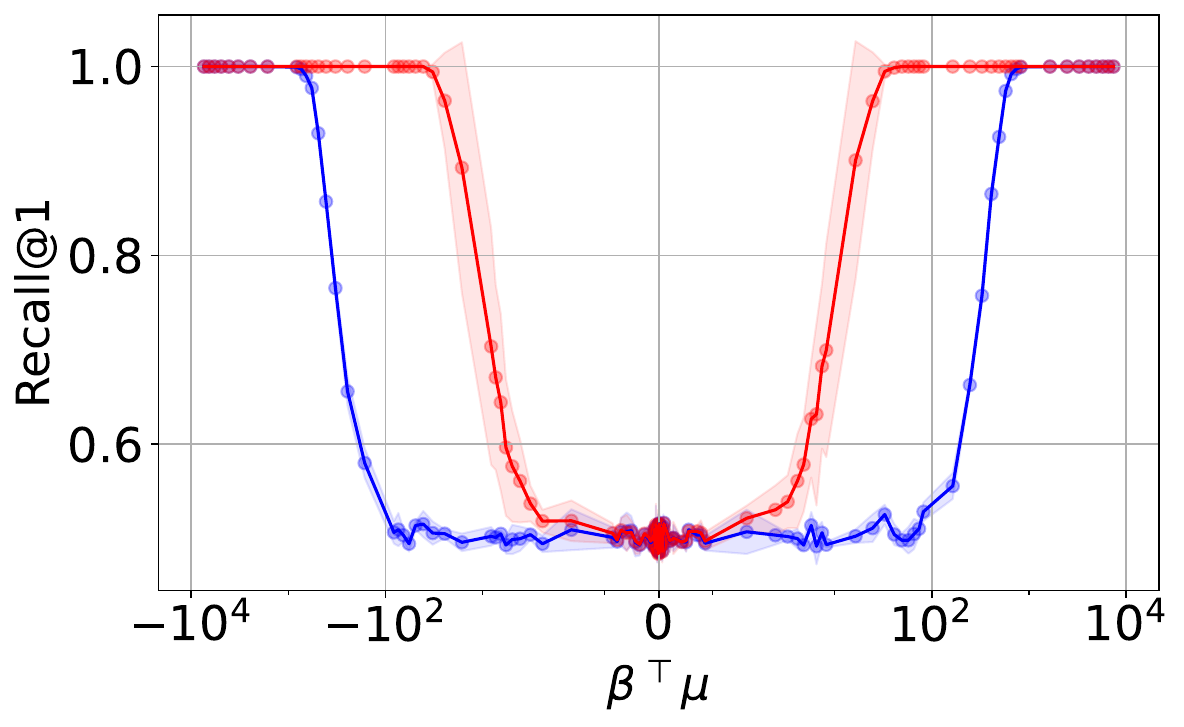}
        \caption*{Recall@1(IP): Data 3}
    \end{minipage}
    \vspace{0.2cm}
       \begin{minipage}{0.32\textwidth}
        \centering
\includegraphics[width=\textwidth]{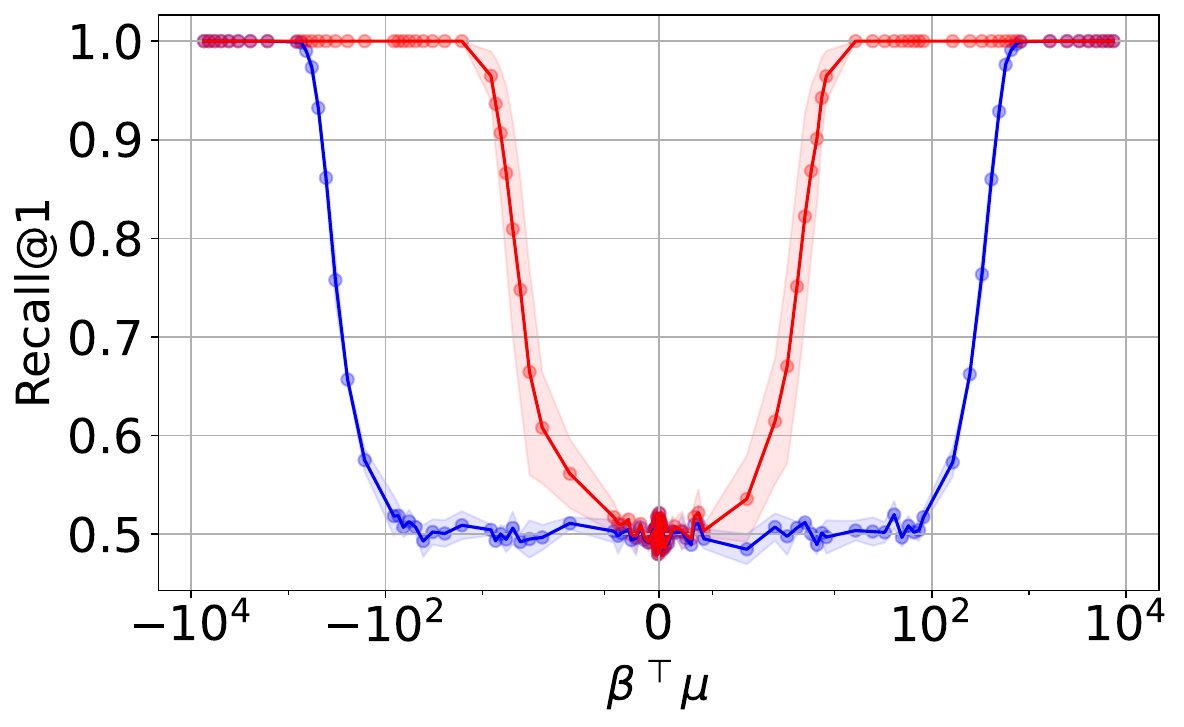}
        \caption*{Recall@1(cos): Data 1}
    \end{minipage}
    \hfill
    \begin{minipage}{0.32\textwidth}
        \centering
\includegraphics[width=\textwidth]{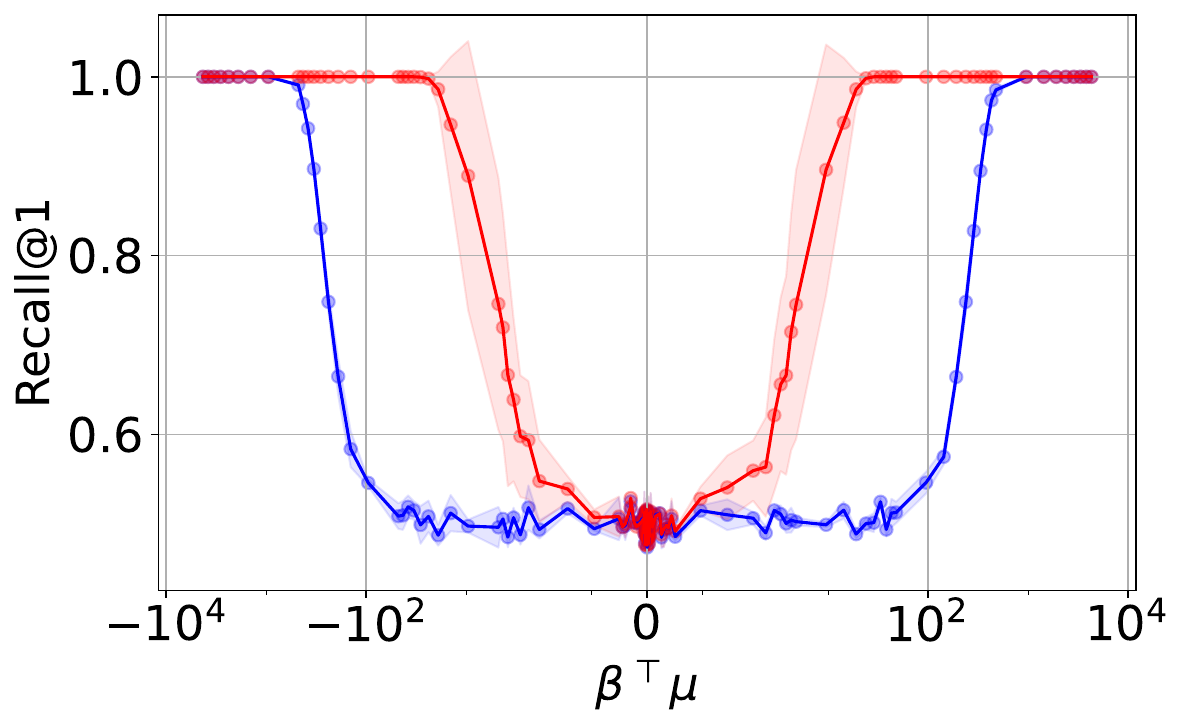}
        \caption*{Recall@1(cos): Data 2}
    \end{minipage}
    \hfill
   \begin{minipage}{0.32\textwidth}
        \centering
\includegraphics[width=\textwidth]{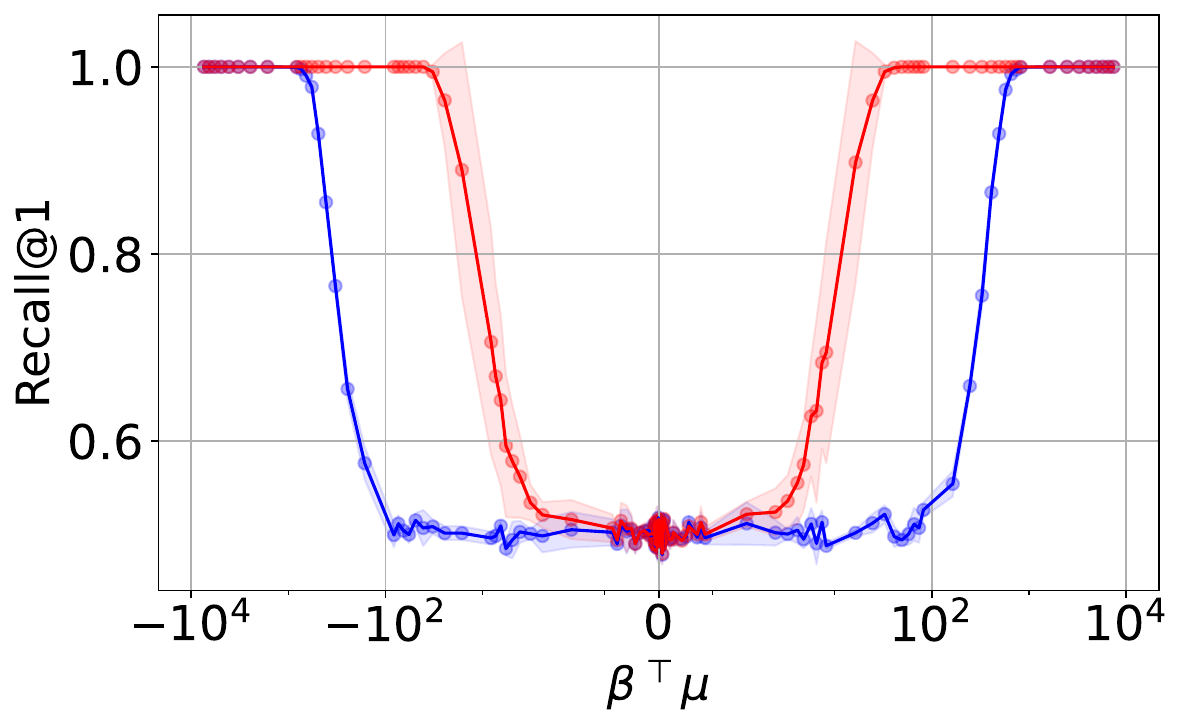}
        \caption*{Recall@1(cos): Data 3}
    \end{minipage}
    
    \caption{Expr. \RNum{1}: translation ($e$) variation (log scale). 
    \begin{tikzpicture}[baseline=-0.5ex]
        \protect\draw[line width=0.8pt, color={rgb,255:red,255; green,0; blue,0}] (0, 0) -- (0.4, 0);
    \end{tikzpicture} is after one step training. \begin{tikzpicture}[baseline=-0.5ex]
        \protect\draw[line width=0.8pt, color={rgb,255:red,0; green,0; blue,255}] (0, 0) -- (0.4, 0);
    \end{tikzpicture} is from initialization.
    As the \textit{train-unseen similarity} increases, both \textit{Cohesion} and \textit{Separability} become larger.
    \textit{Recall@1} follows in a similar trend to \textit{Separability}.}
    \label{fig_eval1_log}
\end{figure*}

\begin{figure*}[t!]
    \centering
       \begin{minipage}{0.32\textwidth}
        \centering
        \includegraphics[width=\textwidth]{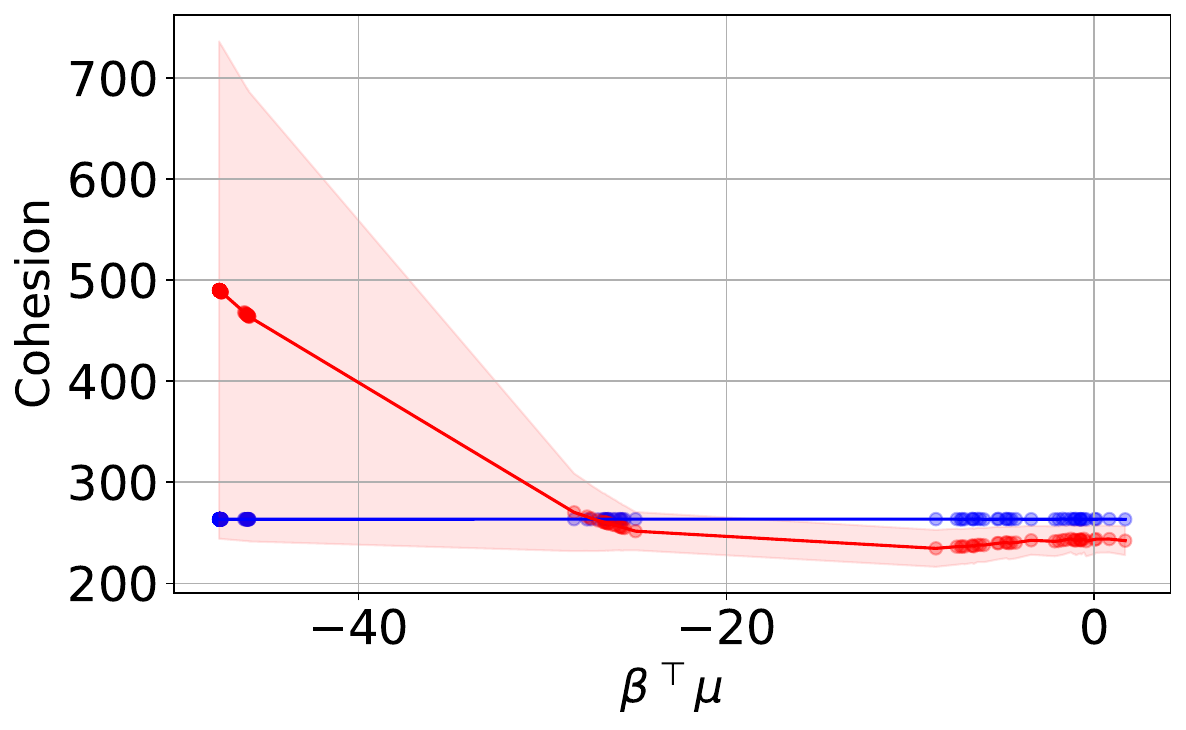}
        \caption*{\textit{Cohesion}: D2, Expr. \RNum{2}}
    \end{minipage}
    \hfill
    \begin{minipage}{0.32\textwidth}
        \centering
        \includegraphics[width=\textwidth]{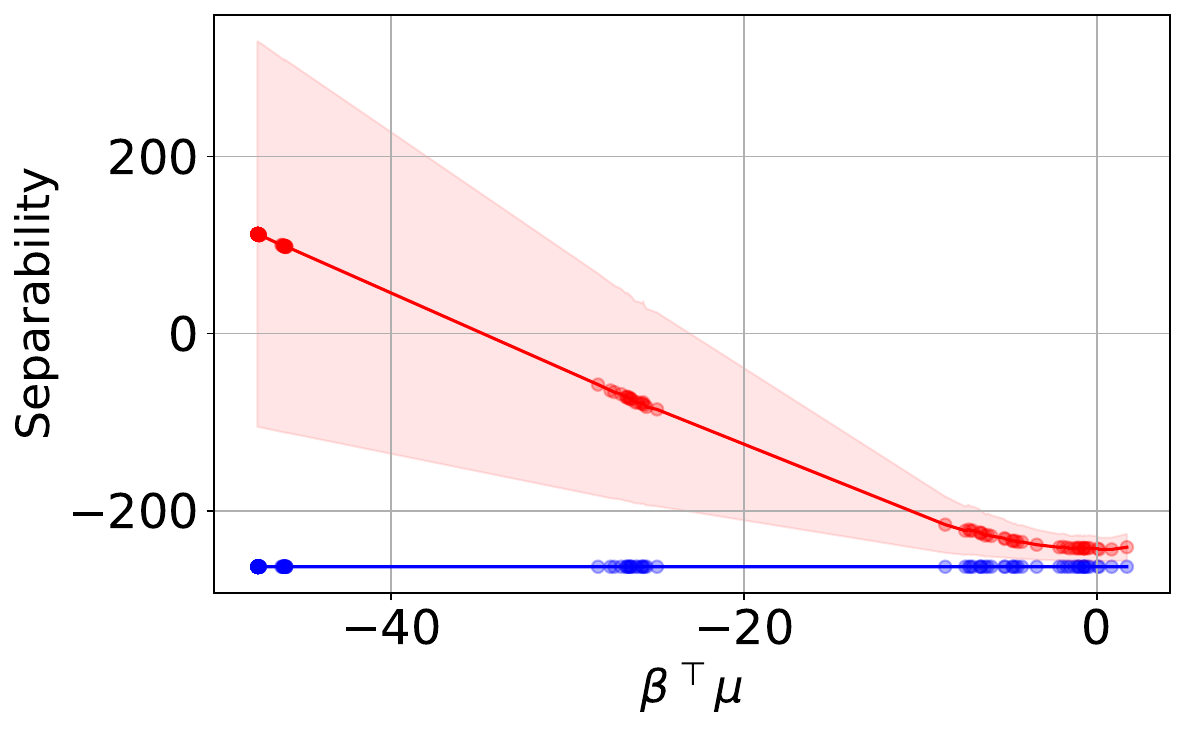}
        \caption*{\textit{Separability}: D2, Expr. \RNum{2}}
    \end{minipage}
    \hfill
   \begin{minipage}{0.32\textwidth}
        \centering
\includegraphics[width=\textwidth]{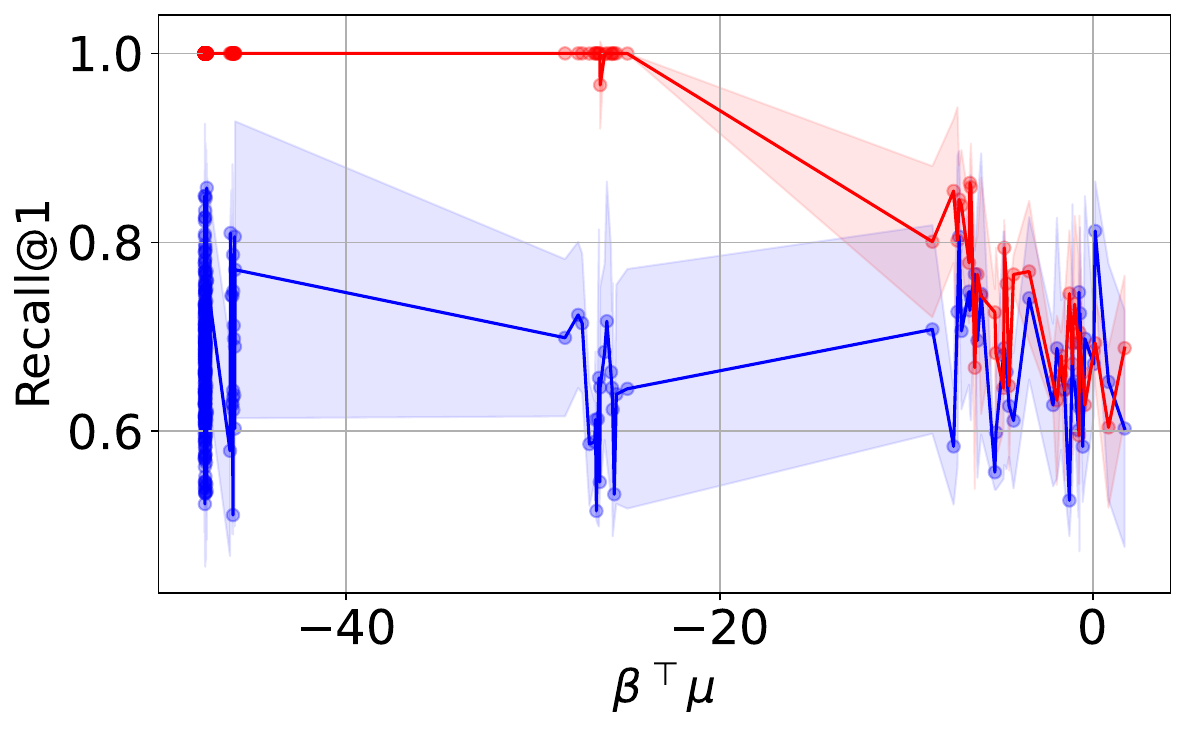}
        \caption*{Recall@1(IP): D2, Expr. \RNum{2}}
    \end{minipage}
    \vspace{0.2cm}
   \begin{minipage}{0.32\textwidth}
        \centering
        \includegraphics[width=\textwidth]{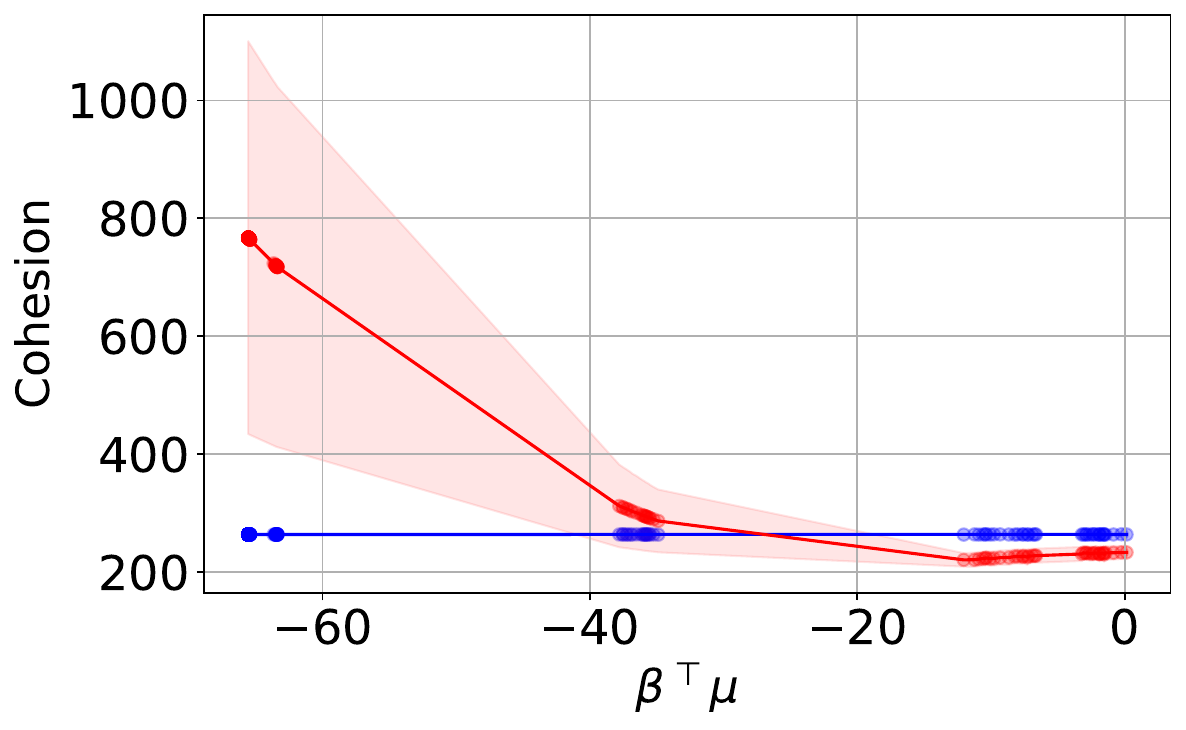}
        \caption*{\textit{Cohesion}: D3, Expr. \RNum{2}}
    \end{minipage}
    \hfill
    \begin{minipage}{0.32\textwidth}
        \centering
        \includegraphics[width=\textwidth]{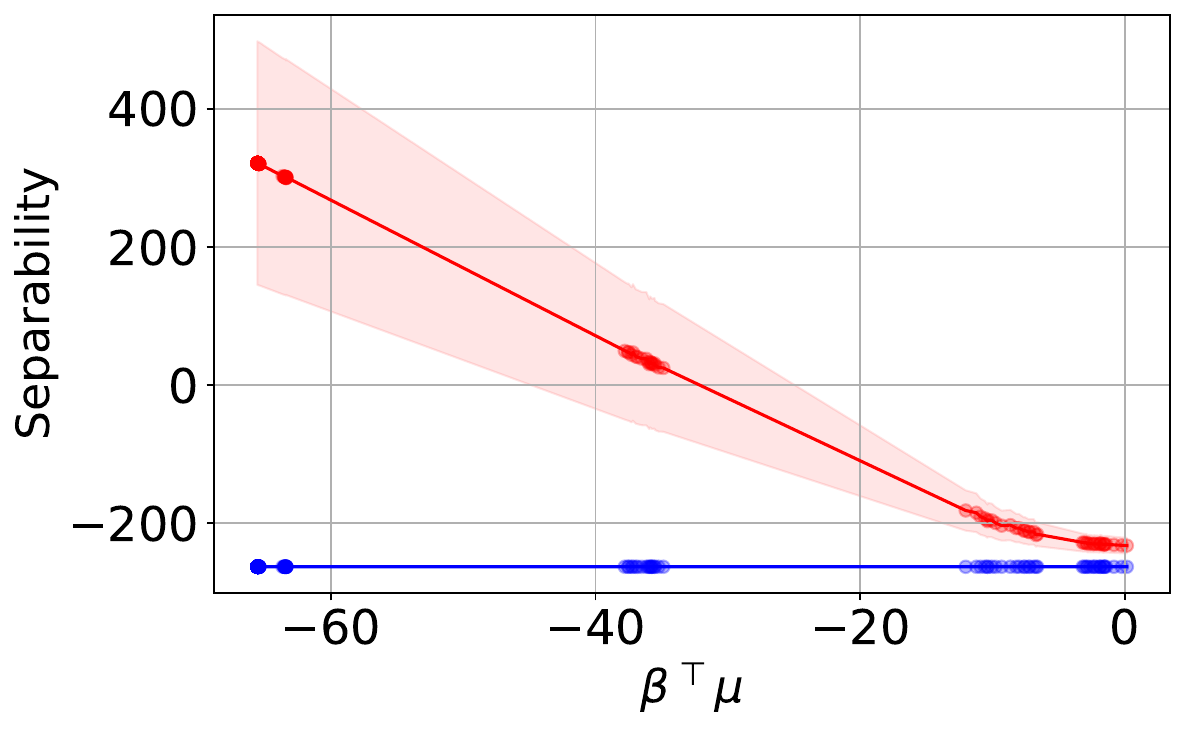}
        \caption*{\textit{Separability}: D3, Expr. \RNum{2}}
    \end{minipage}
    \hfill
   \begin{minipage}{0.32\textwidth}
        \centering
\includegraphics[width=\textwidth]{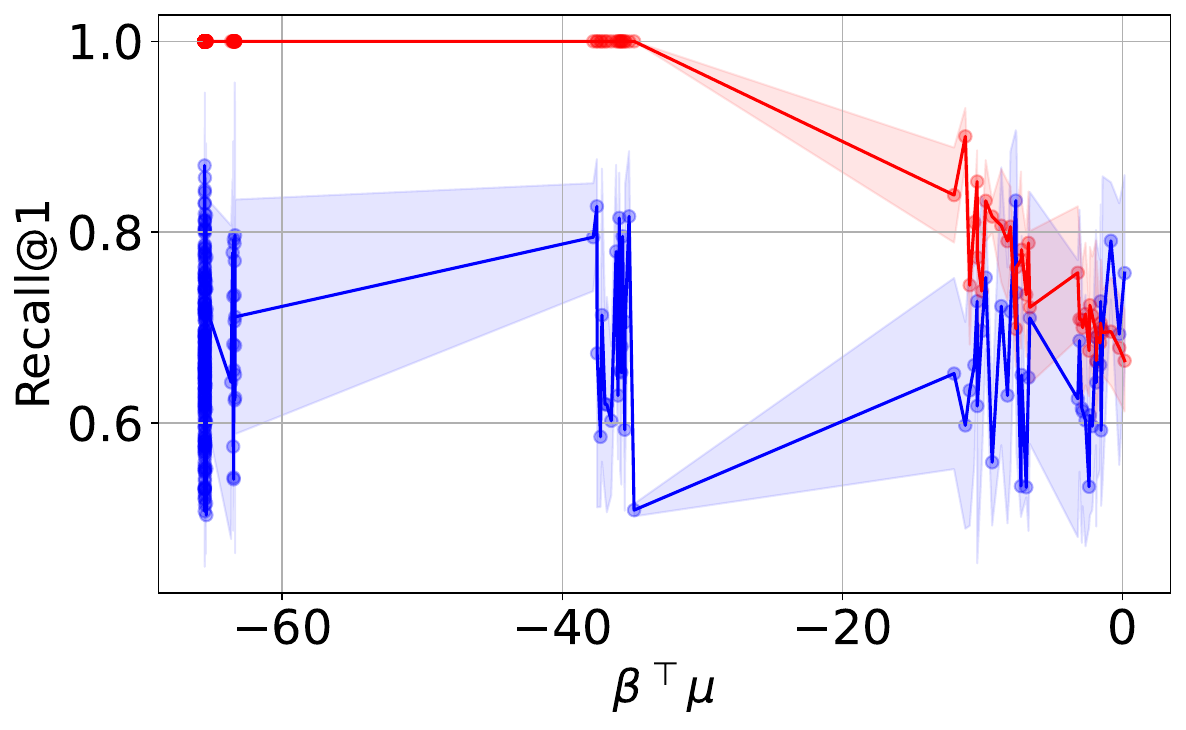}
        \caption*{Recall@1(IP): D3, Expr. \RNum{2}}
    \end{minipage}
    \vspace{0.2cm}
    \begin{minipage}{0.32\textwidth}
        \centering
\includegraphics[width=\textwidth]{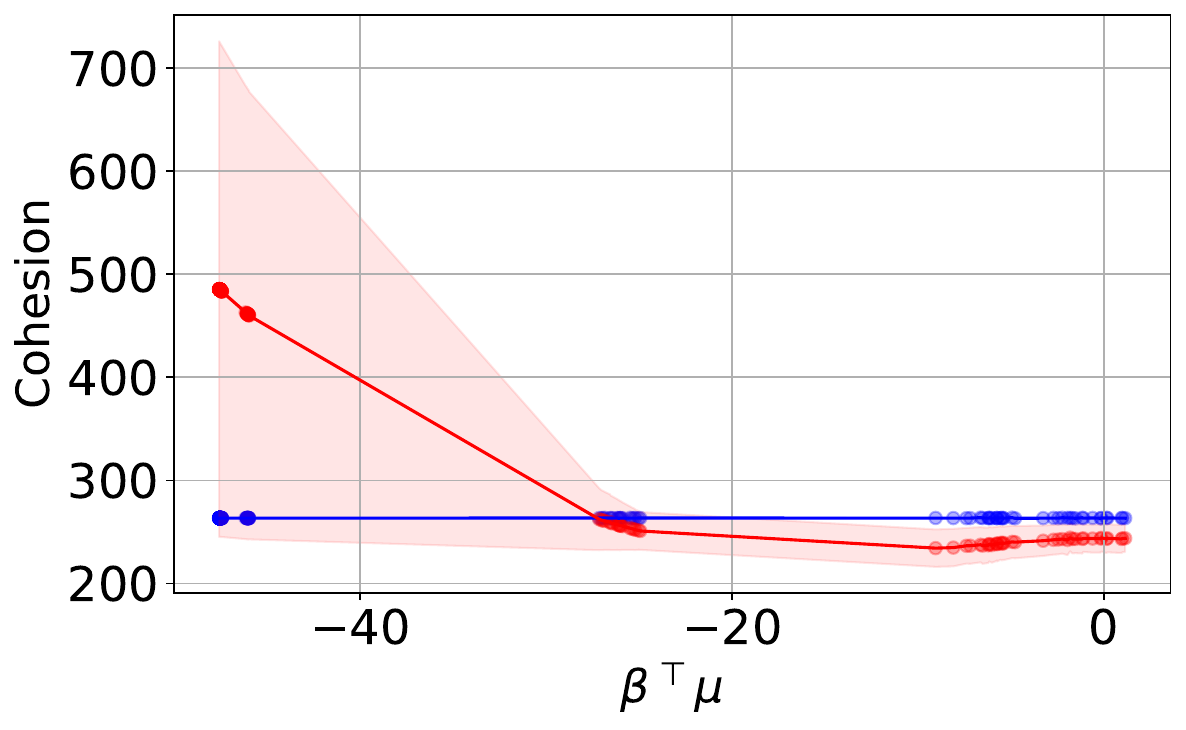}
         \caption*{\textit{Cohesion}: D2, Expr. \RNum{3}}
    \end{minipage}
    \hfill
    \begin{minipage}{0.32\textwidth}
        \centering
\includegraphics[width=\textwidth]{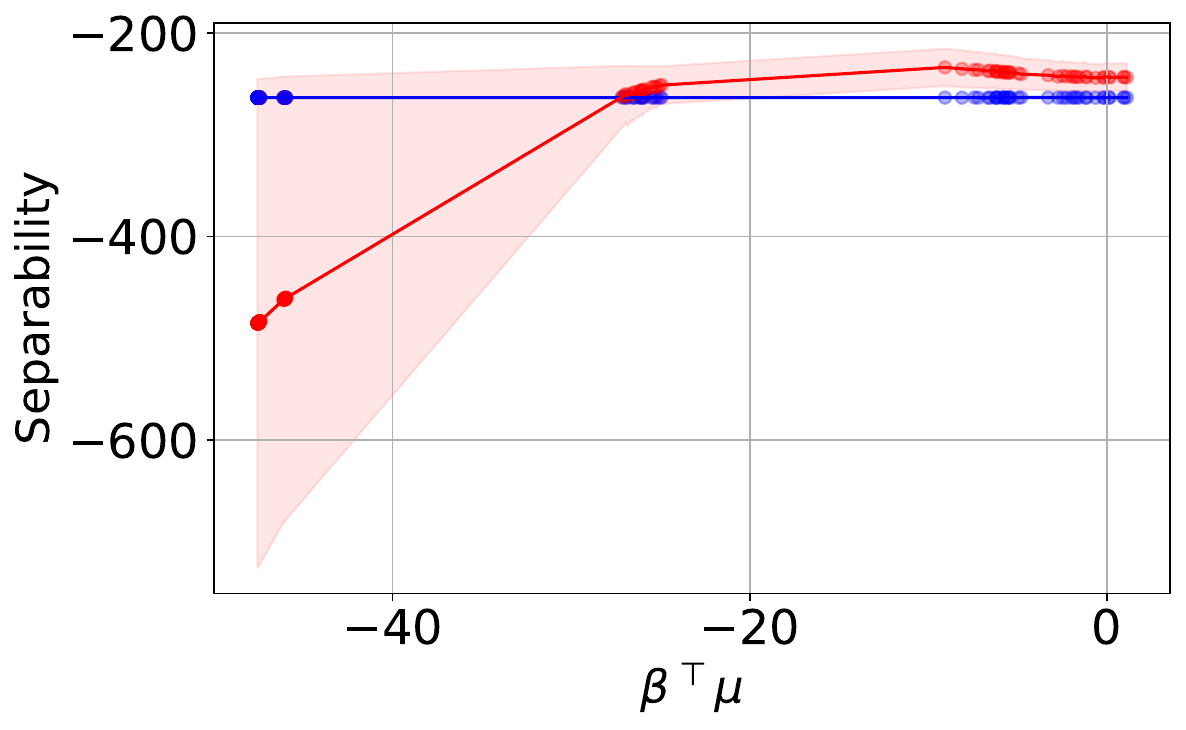}
        \caption*{\textit{Separability}: D2, Expr. \RNum{3}}
    \end{minipage}
    \hfill
    \begin{minipage}{0.32\textwidth}
        \centering
\includegraphics[width=\textwidth]{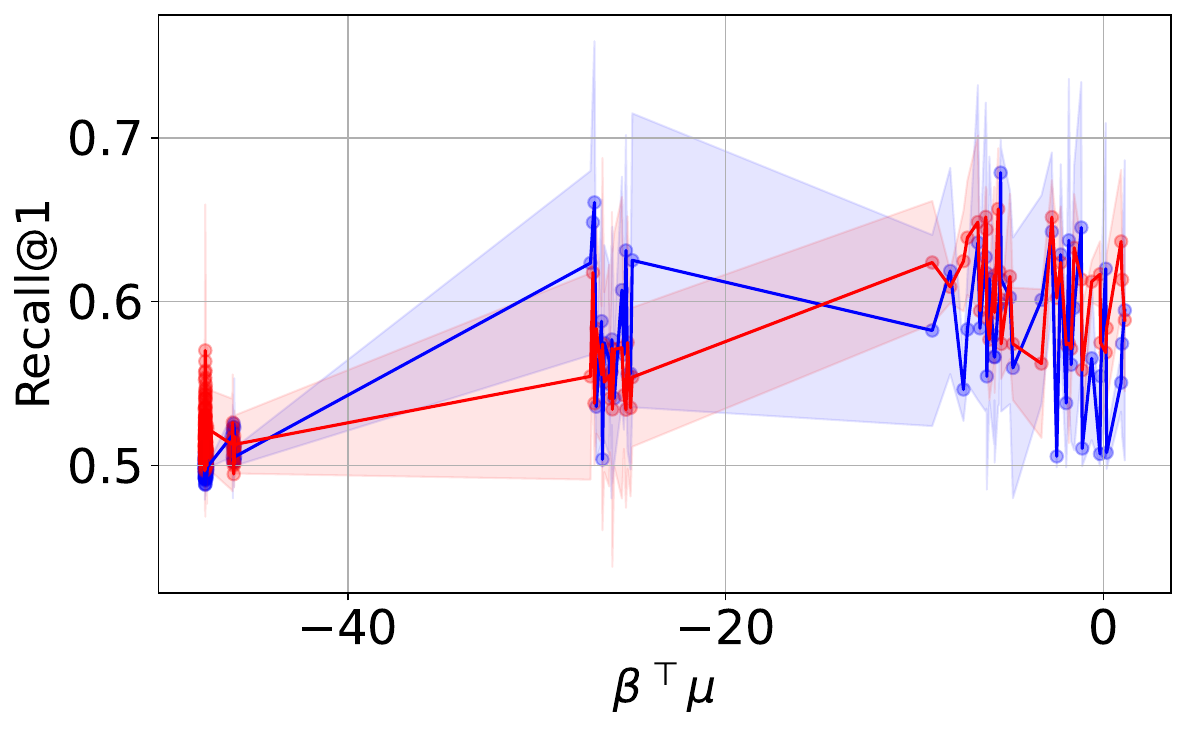}
      \caption*{Recall@1(IP): D2, Expr. \RNum{3}}
    \end{minipage}
    \vspace{0.2cm}
        \begin{minipage}{0.32\textwidth}
        \centering
\includegraphics[width=\textwidth]{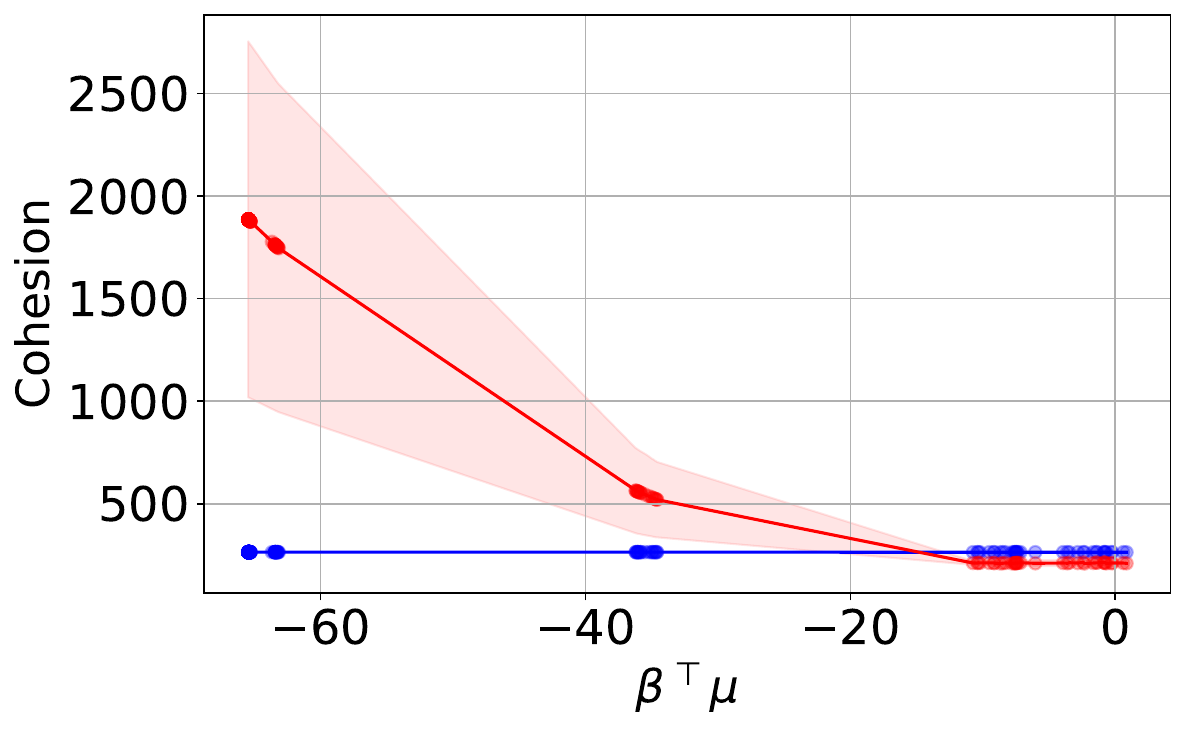}
        \caption*{\textit{Cohesion}: D3, Expr. \RNum{3}}
    \end{minipage}
    \hfill
    \begin{minipage}{0.32\textwidth}
        \centering
\includegraphics[width=\textwidth]{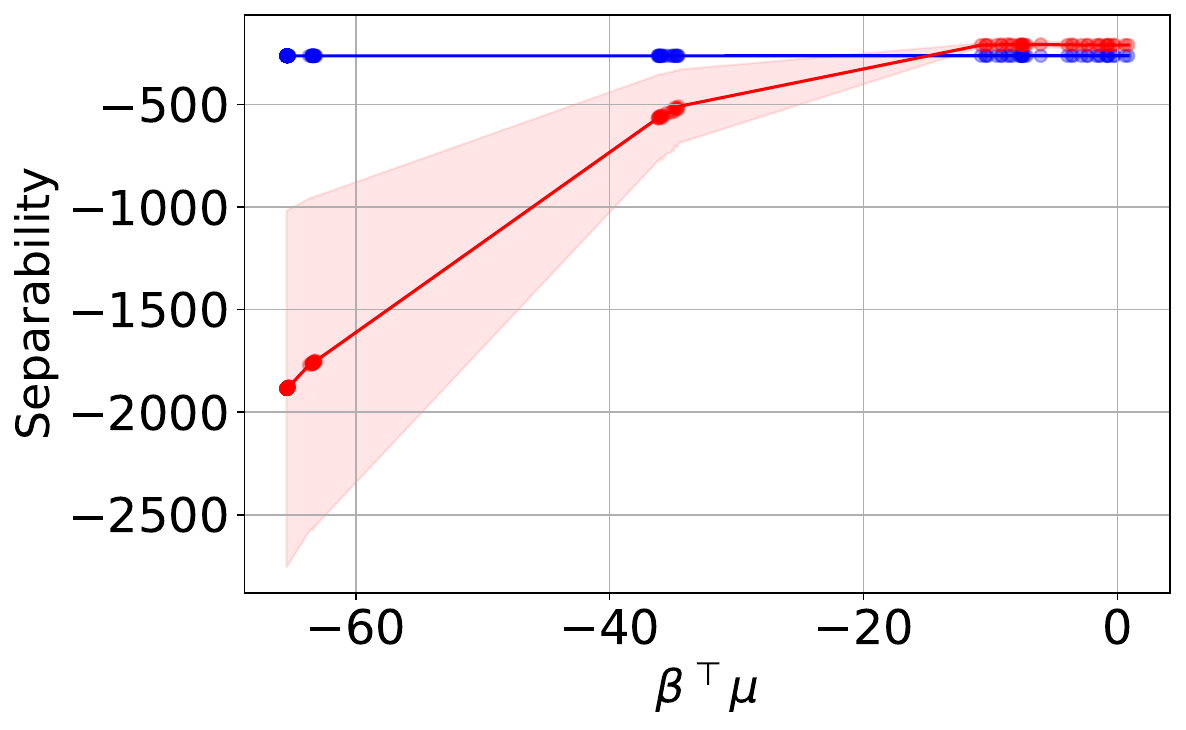}
        \caption*{\textit{Separability}: D3, Expr. \RNum{3}}
    \end{minipage}
    \hfill
    \begin{minipage}{0.32\textwidth}
        \centering
\includegraphics[width=\textwidth]{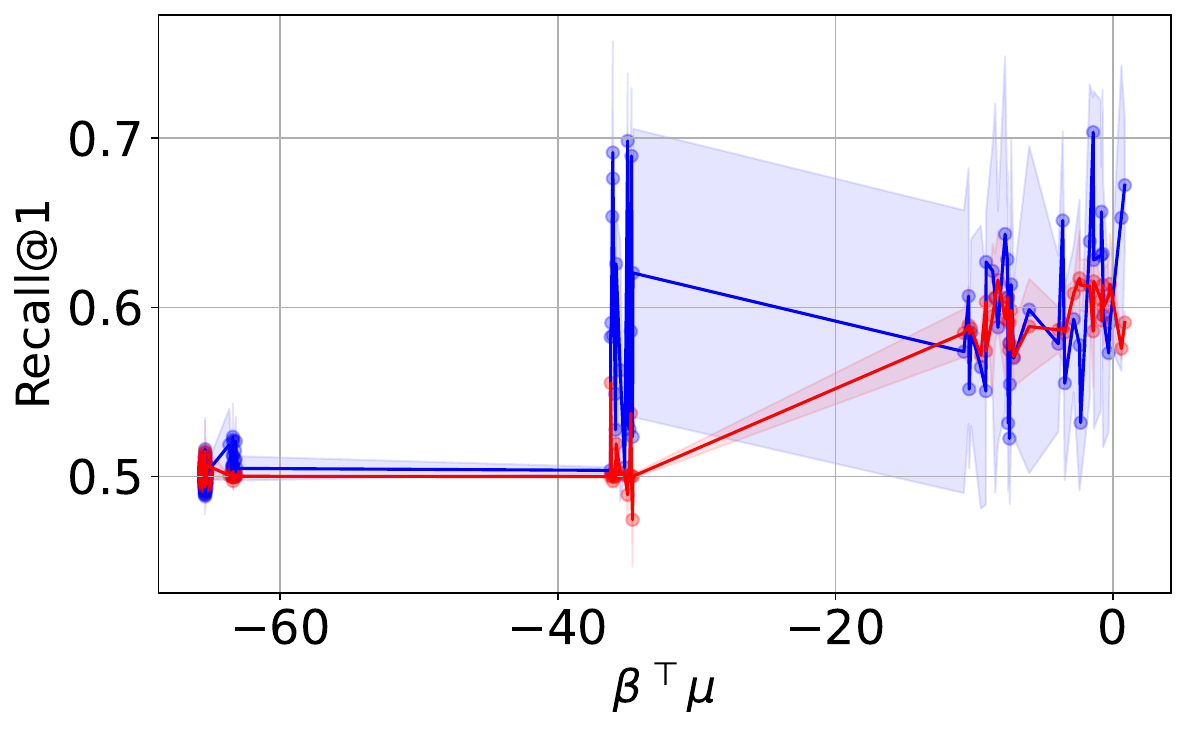}
      \caption*{Recall@1(IP): D3, Expr. \RNum{3}}
    \end{minipage}
    \caption{Expr. \RNum{2} and Expr. \RNum{3};  rotation($R$) variation (linear scale). 
    \begin{tikzpicture}[baseline=-0.5ex]
        \protect\draw[line width=0.8pt, color={rgb,255:red,255; green,0; blue,0}] (0, 0) -- (0.4, 0);
    \end{tikzpicture} is after one step training. \begin{tikzpicture}[baseline=-0.5ex]
        \protect\draw[line width=0.8pt, color={rgb,255:red,0; green,0; blue,255}] (0, 0) -- (0.4, 0);
    \end{tikzpicture} is from initialization.
    In Expr. \RNum{2}, the two unseen classes are \textit{assigned} to different classes, leading to increased \textit{Cohesion} and \textit{Separability} as the \textit{train-unseen similarity} increases, consistent with our analysis.
In contrast, in Expr. \RNum{3}, the two unseen classes are \textit{assigned} to the same class, resulting in increased \textit{Cohesion} and decreased \textit{Separability} as the \textit{train-unseen similarity} increases, which is in line with our analysis.
\textit{Recall@1} follows in a similar trend to \textit{Separability}.
}
    \label{fig_eval2_rot}
\end{figure*}

\begin{figure*}[t!]
    \centering
         \begin{minipage}{0.32\textwidth}
        \centering
\includegraphics[width=\textwidth]{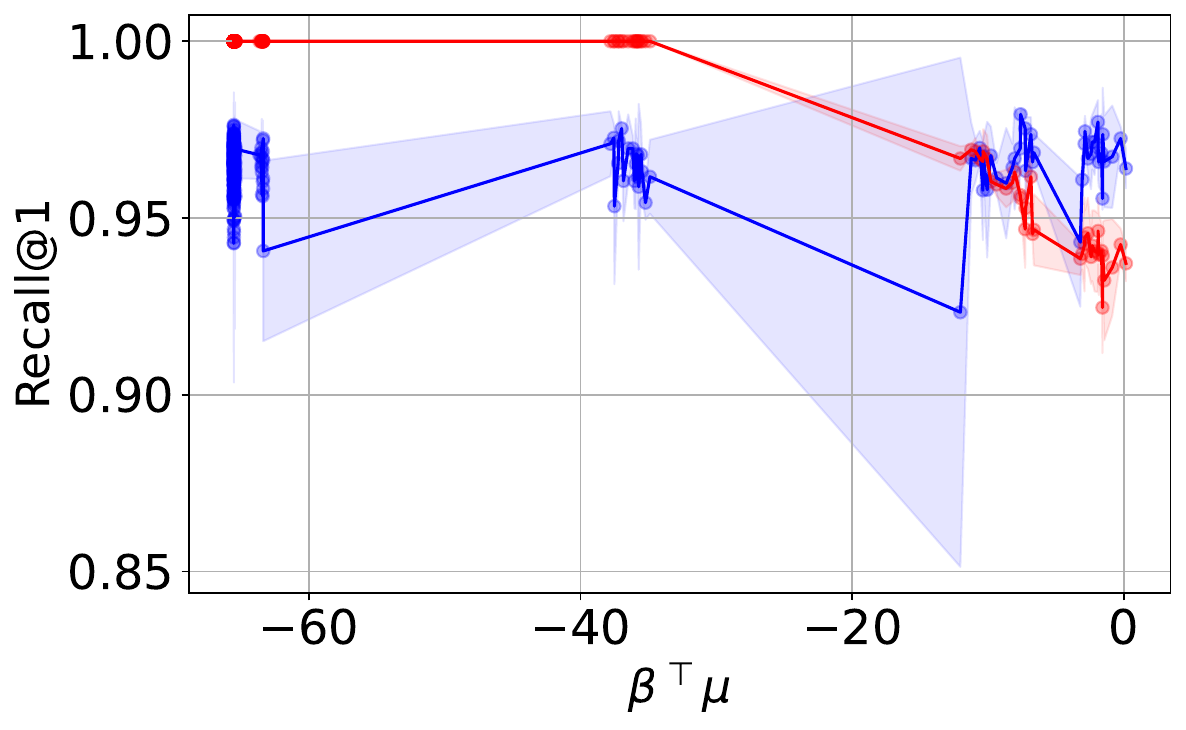}
        \caption*{Data 1, Expr. \RNum{2}}
    \end{minipage}
    \hfill
    \begin{minipage}{0.32\textwidth}
        \centering
\includegraphics[width=\textwidth]{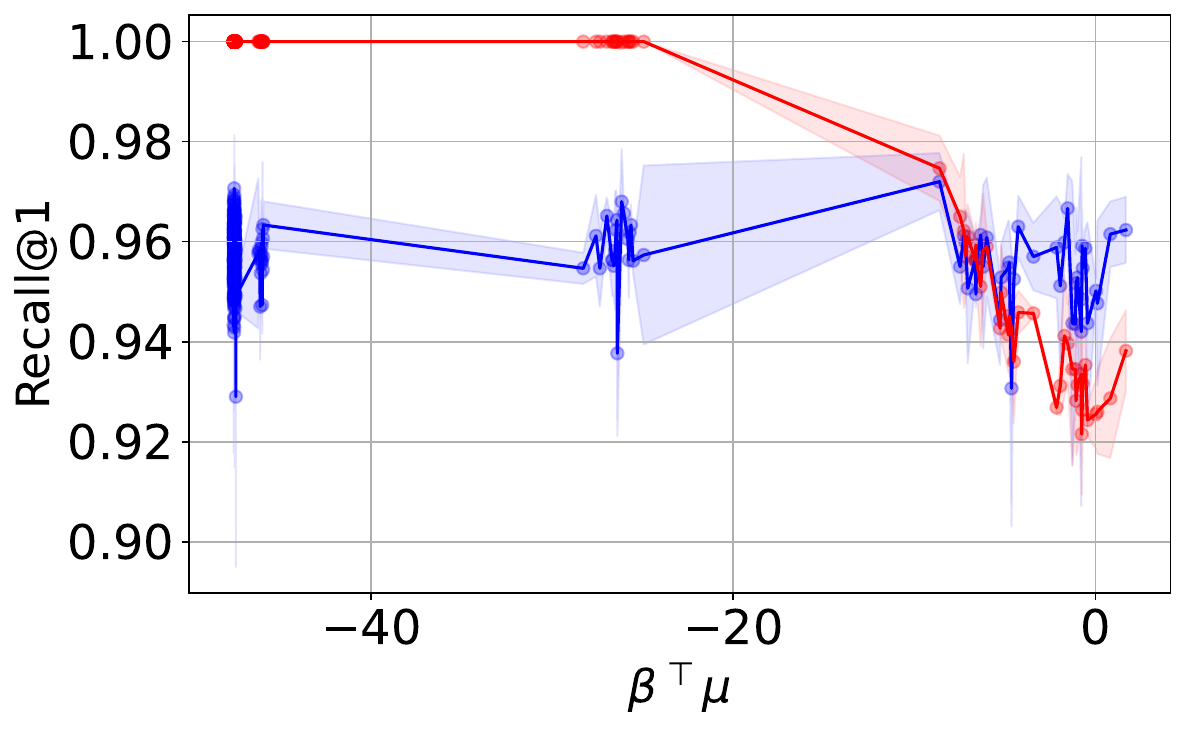}
        \caption*{Data 2, Expr. \RNum{2}}
    \end{minipage}
    \hfill
   \begin{minipage}{0.32\textwidth}
        \centering
\includegraphics[width=\textwidth]{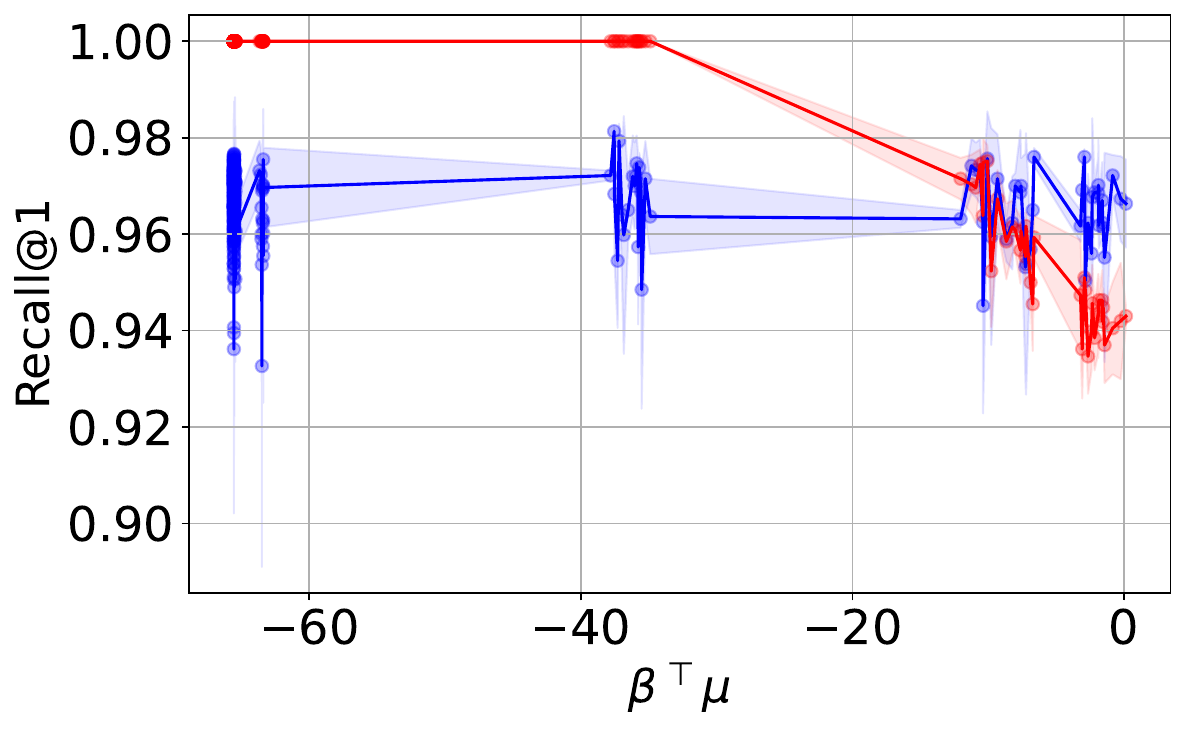}
        \caption*{Data 3, Expr. \RNum{2}}
    \end{minipage}
    \vspace{0.2cm}
     \begin{minipage}{0.32\textwidth}
        \centering
\includegraphics[width=\textwidth]{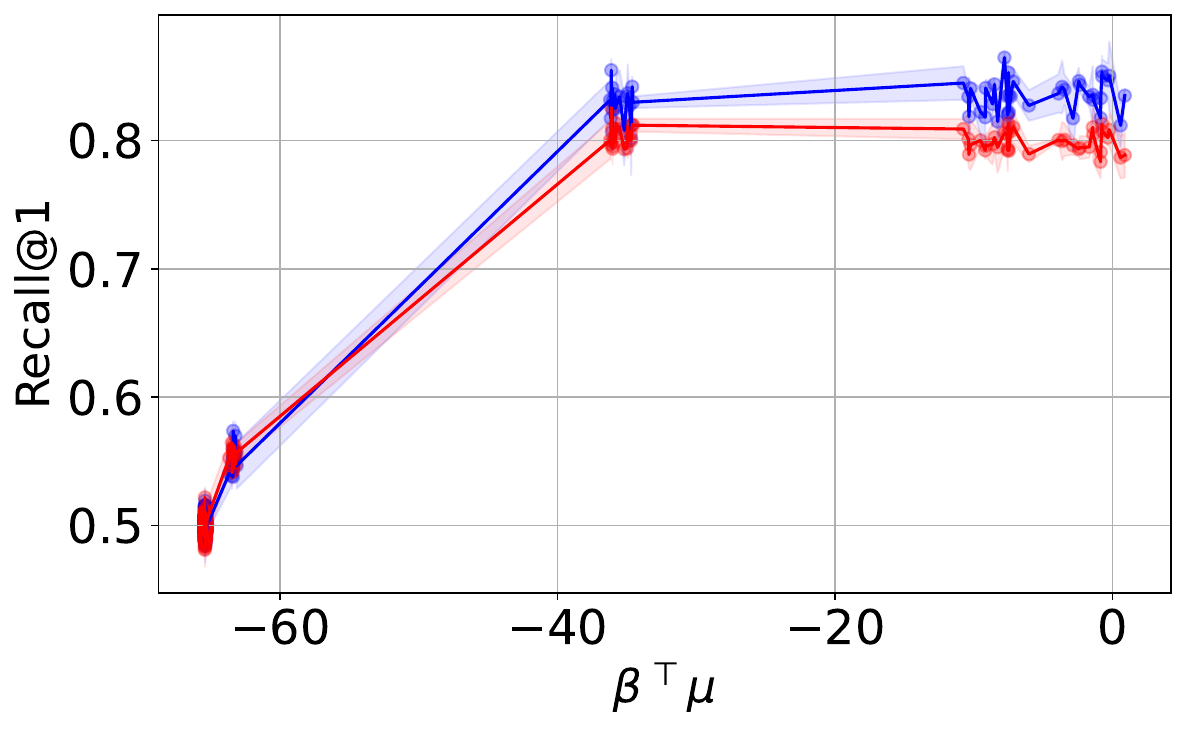}
        \caption*{Data 1, Expr. \RNum{3}}
    \end{minipage}
    \hfill
    \begin{minipage}{0.32\textwidth}
        \centering
\includegraphics[width=\textwidth]{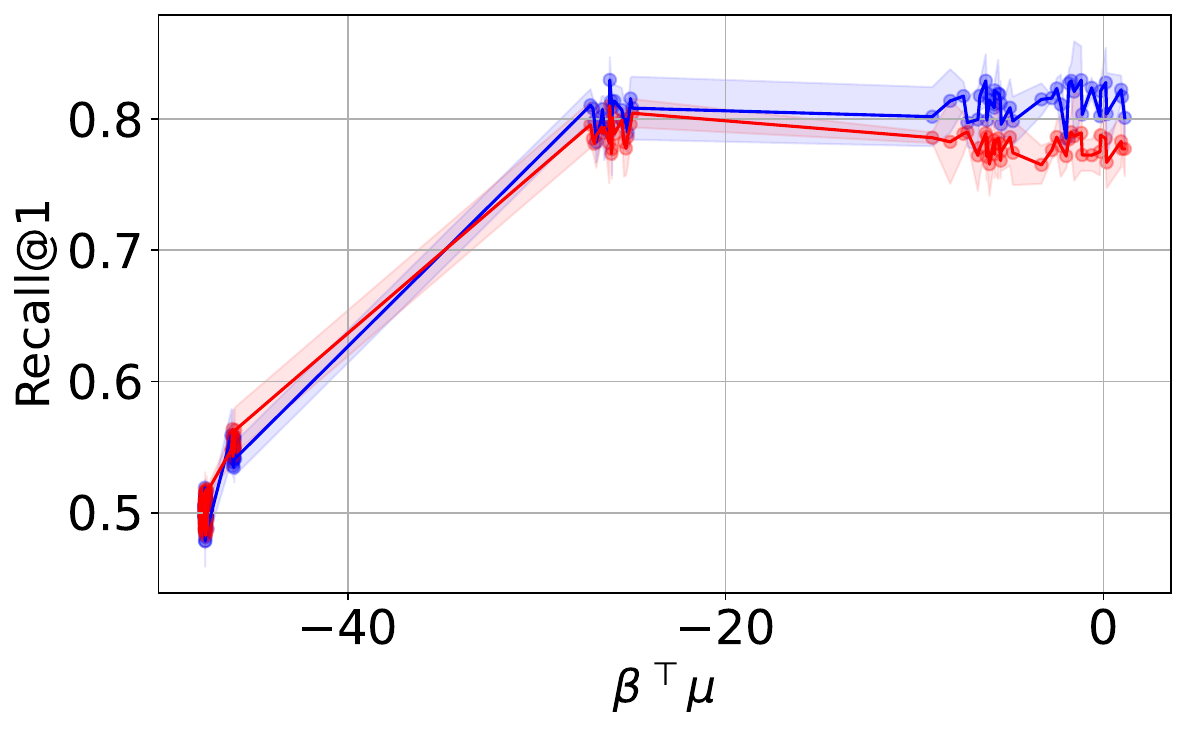}
        \caption*{Data 2, Expr. \RNum{3}}
    \end{minipage}
    \hfill
   \begin{minipage}{0.32\textwidth}
        \centering
\includegraphics[width=\textwidth]{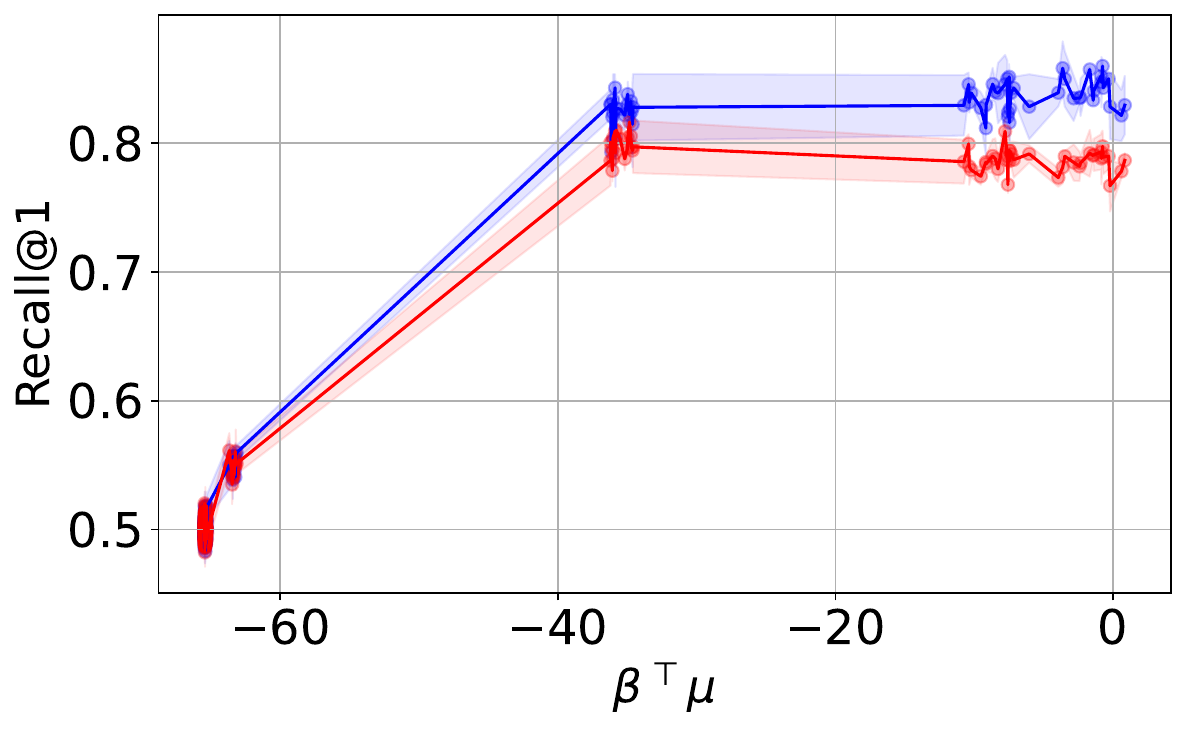}
        \caption*{Data 3, Expr. \RNum{3}}
    \end{minipage}
    \caption{Recall@1 with cosine similarity of Expr. \RNum{2} and Expr. \RNum{3};  rotation($R$) variation (linear scale). \begin{tikzpicture}[baseline=-0.5ex]
        \protect\draw[line width=0.8pt, color={rgb,255:red,255; green,0; blue,0}] (0, 0) -- (0.4, 0);
    \end{tikzpicture} is after one step training. \begin{tikzpicture}[baseline=-0.5ex]
        \protect\draw[line width=0.8pt, color={rgb,255:red,0; green,0; blue,255}] (0, 0) -- (0.4, 0);
    \end{tikzpicture} is from initialization. 
    \textit{Recall@1} follows in a similar trend to corresponding \textit{Separability}.
    }
    \label{fig_rec1_eval2}
\end{figure*}

The results of Expr. \RNum{1} are presented in linear scale in \cref{fig_eval1} and logarithmic scale in \cref{fig_eval1_log}. Additionally, as demonstrated in \cref{fig_eval_2_data1}, experiments for  Expr. \RNum{2} and \RNum{3} settings are shown in linear scale in \cref{fig_eval2_rot}, with results for \textit{Cohesion}, \textit{Separability}, and \textit{Recall@1} (IP). Furthermore, \textit{Recall@1} (cos) results are presented in \cref{fig_rec1_eval2}. 
\textit{Recall@1} in both cosine and inner product follows a similar trend to \textit{Separability}.
All results align with the predictions.
\clearpage

\clearpage

\begin{figure}[p!]
    \centering
    \begin{minipage}{0.32\textwidth}
        \centering
        \includegraphics[width=\textwidth]{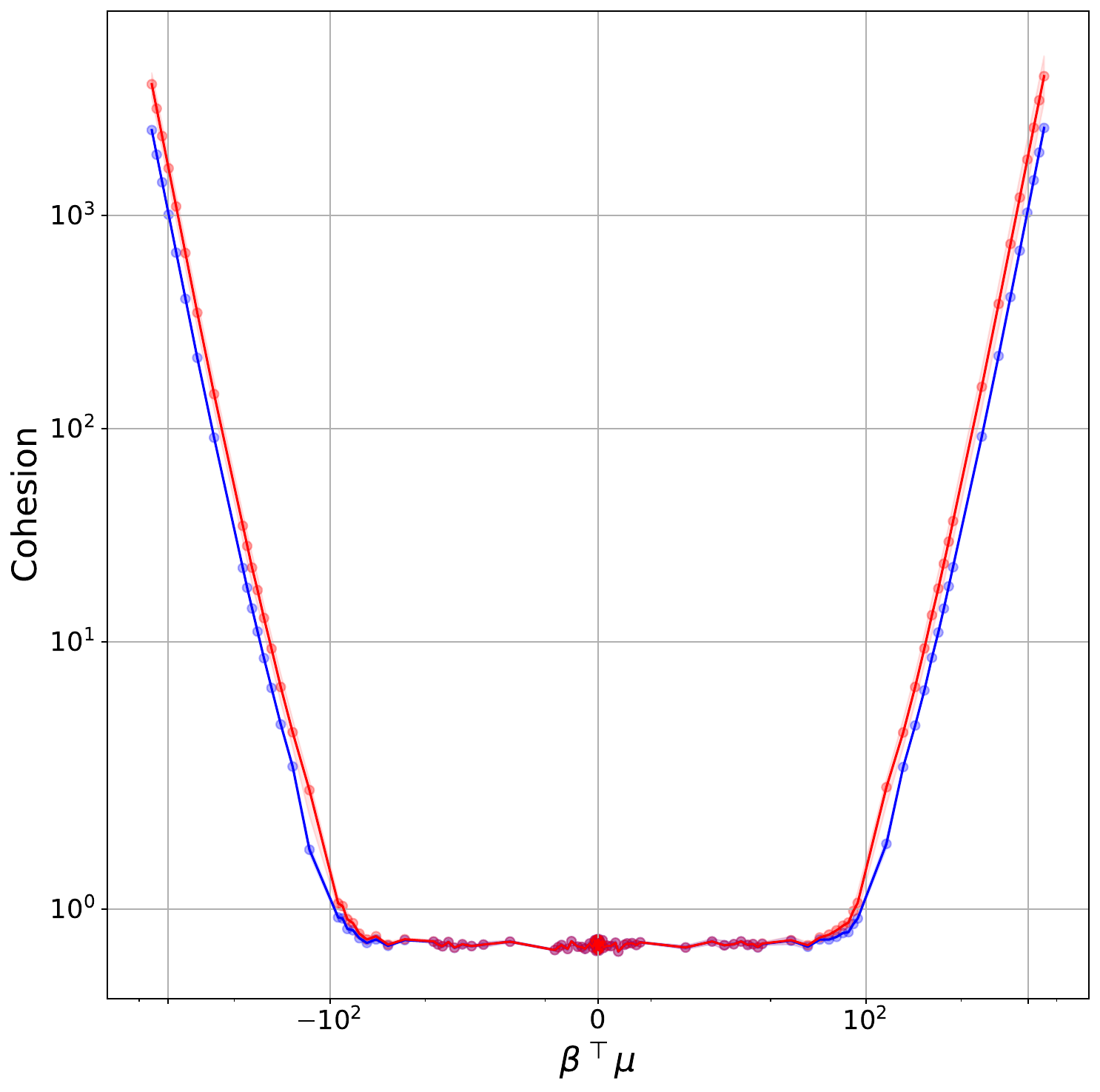}
        \caption*{Data 1, Step 2}
    \end{minipage}
    \begin{minipage}{0.32\textwidth}
        \centering
        \includegraphics[width=\textwidth]{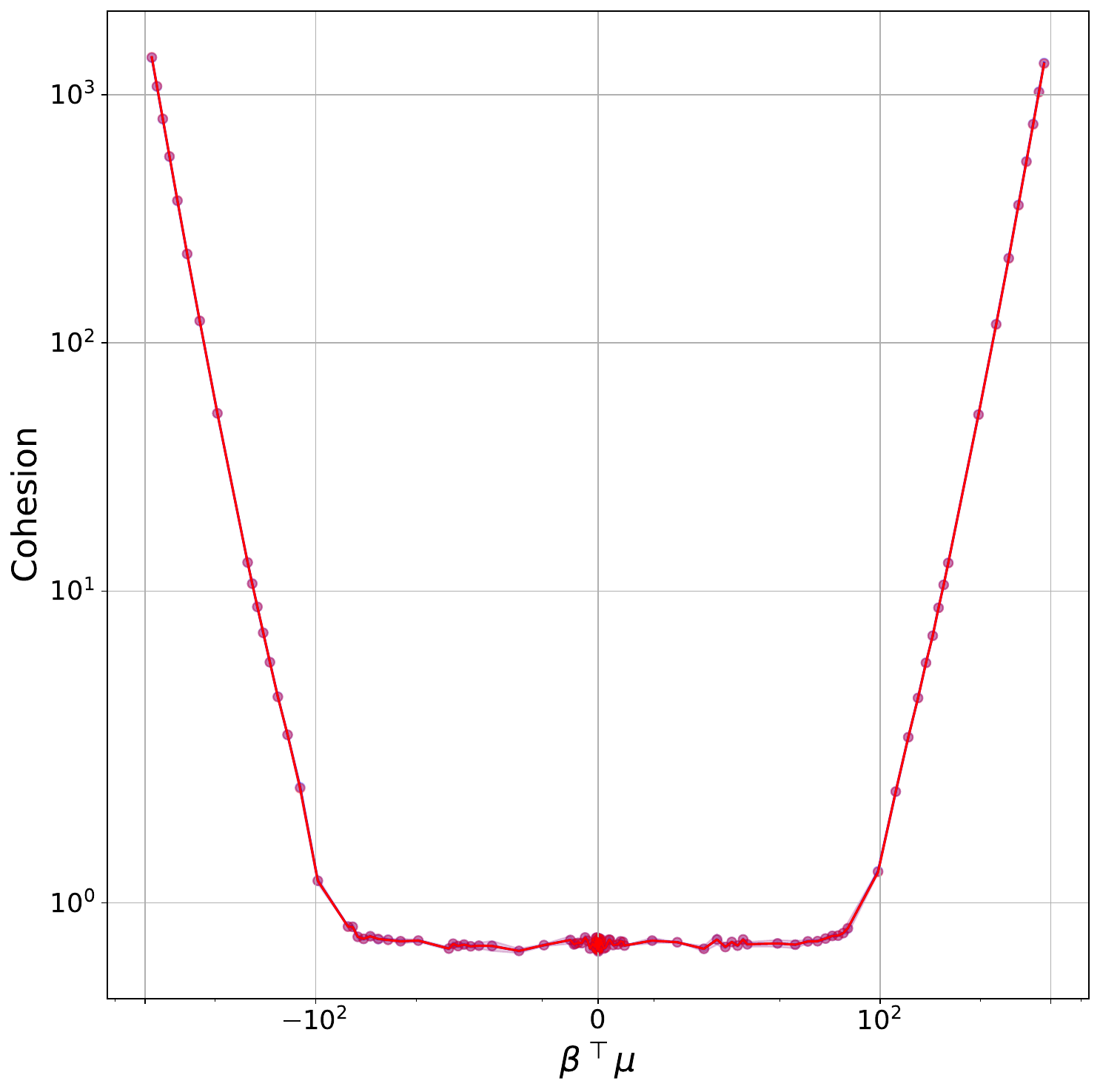}
        \caption*{Data 2, Step 2}
    \end{minipage}
    \begin{minipage}{0.32\textwidth}
        \centering
        \includegraphics[width=\textwidth]{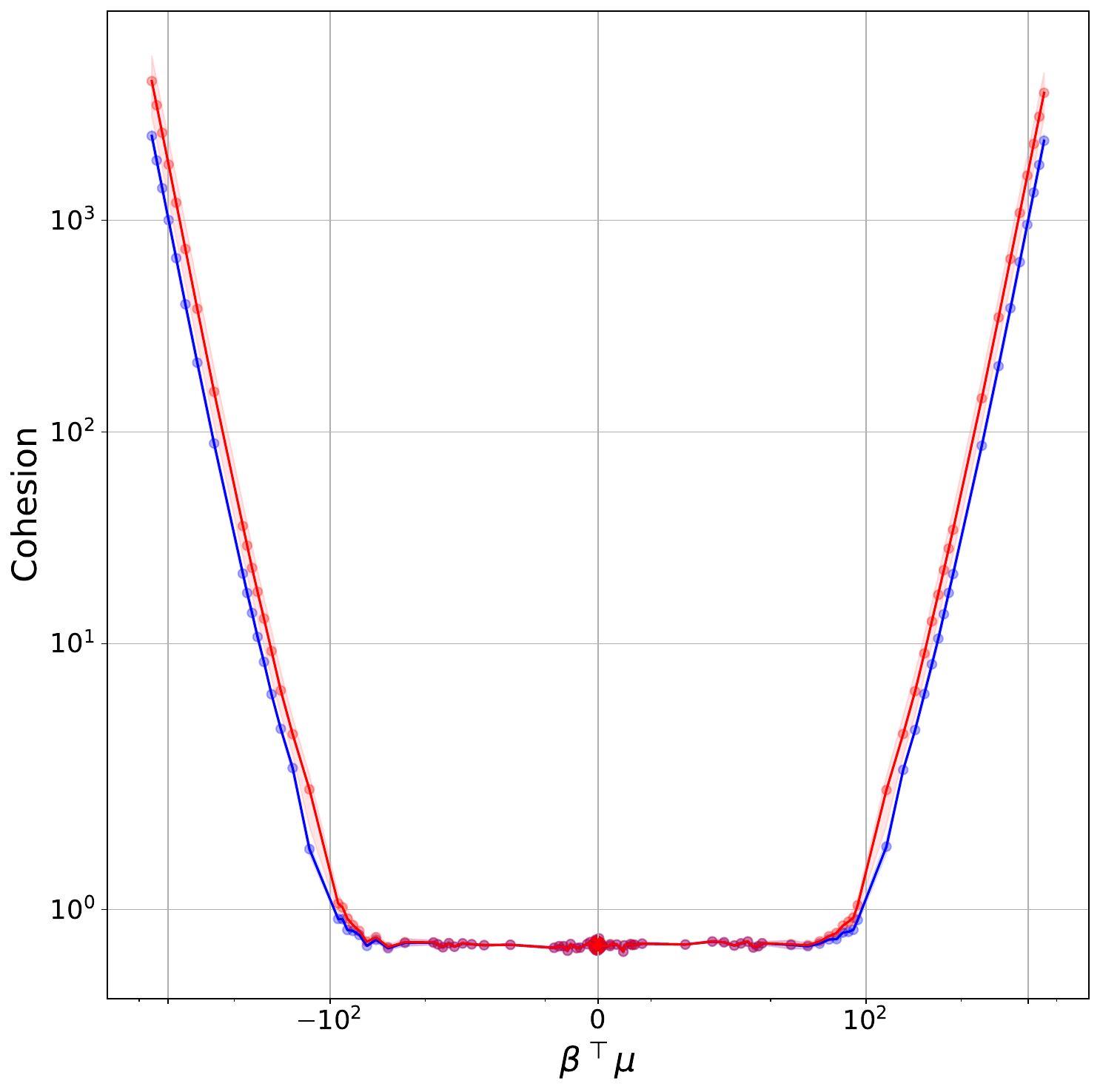}
        \caption*{Data 3, Step 2}
    \end{minipage}
    \vspace{0.2cm}
    \begin{minipage}{0.32\textwidth}
        \centering
        \includegraphics[width=\textwidth]{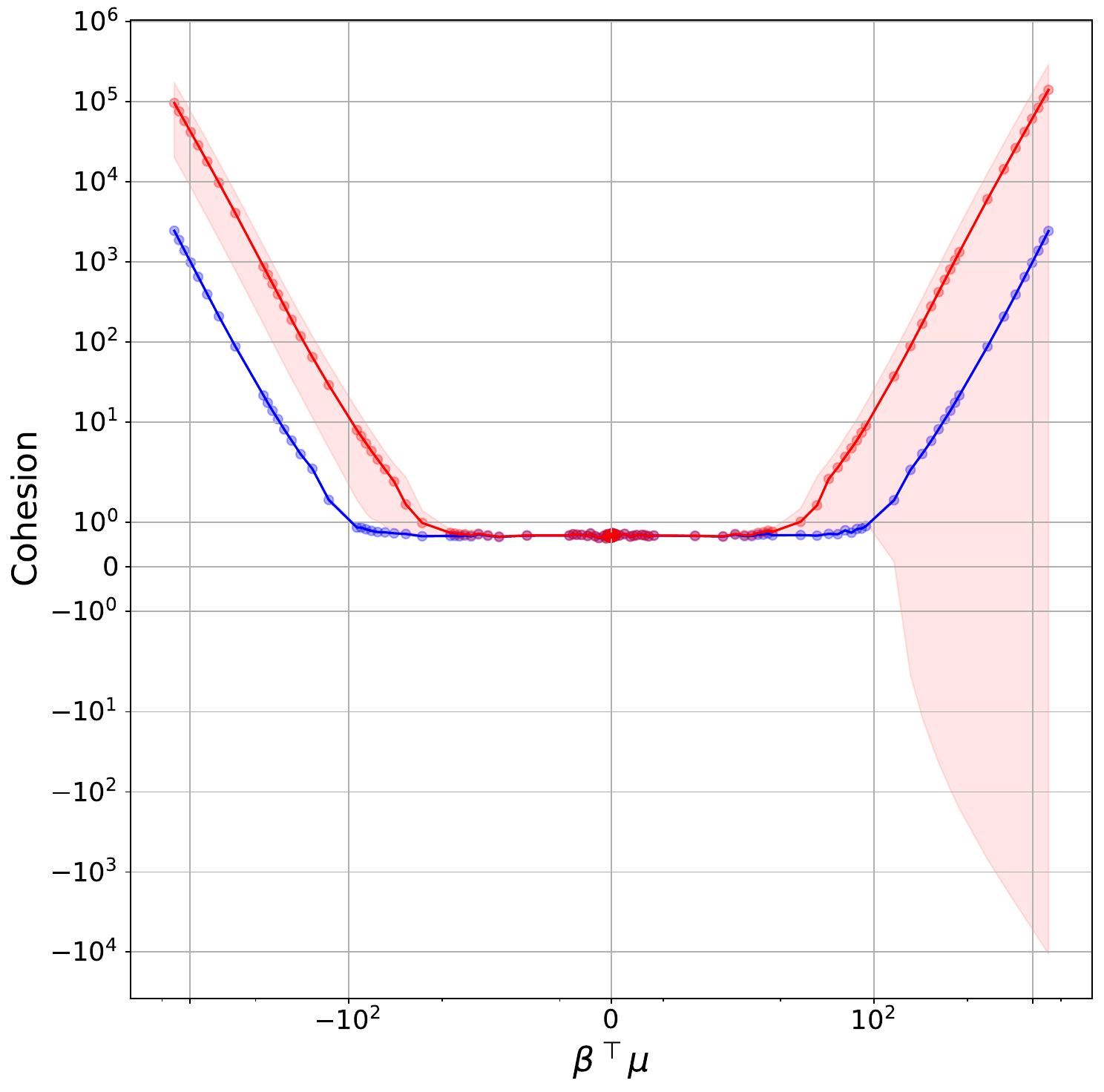}
        \caption*{Data 1, Step 3}
    \end{minipage}
    \begin{minipage}{0.32\textwidth}
        \centering
        \includegraphics[width=\textwidth]{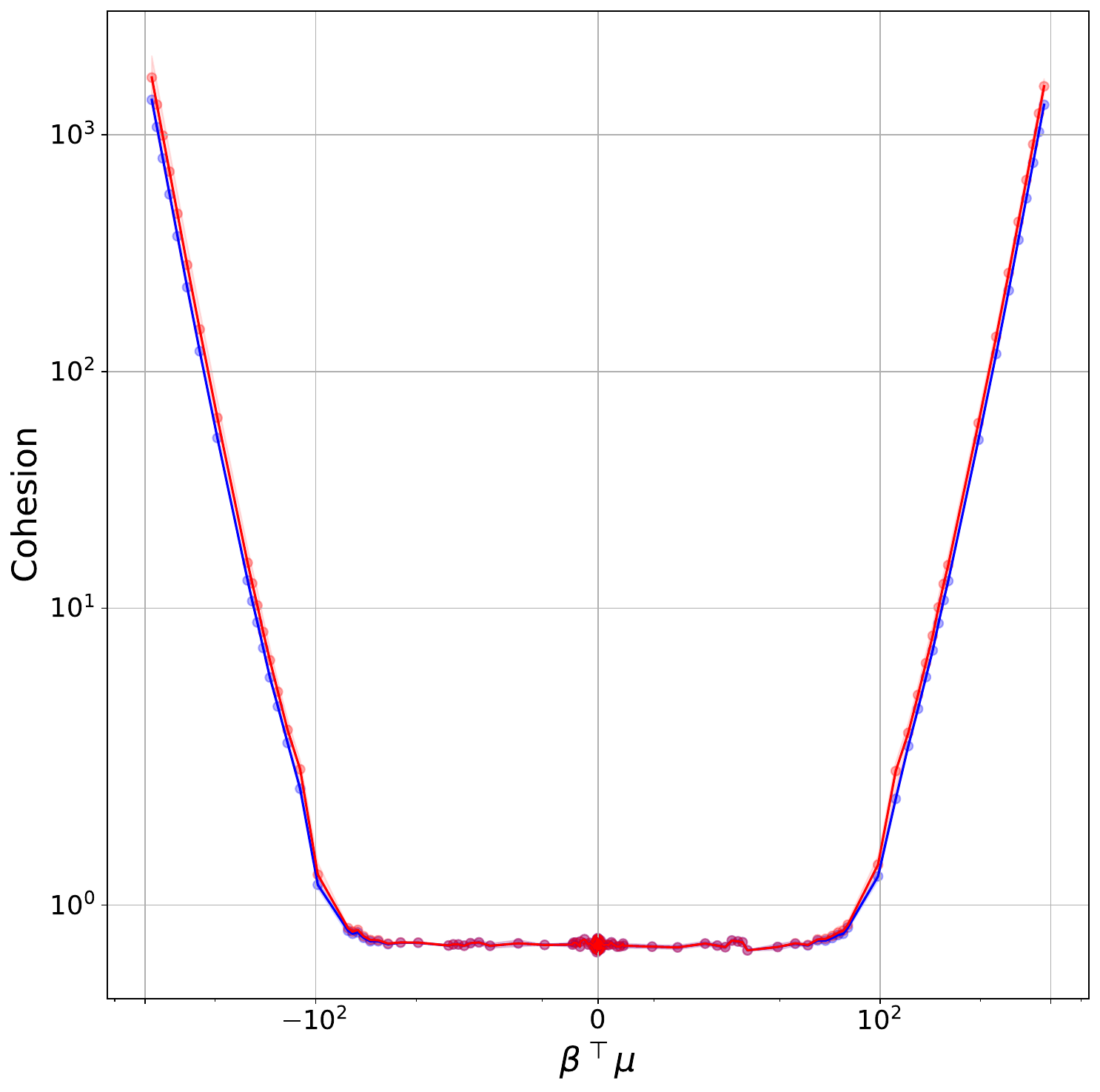}
        \caption*{Data 2, Step 3}
    \end{minipage}
    \begin{minipage}{0.32\textwidth}
        \centering
        \includegraphics[width=\textwidth]{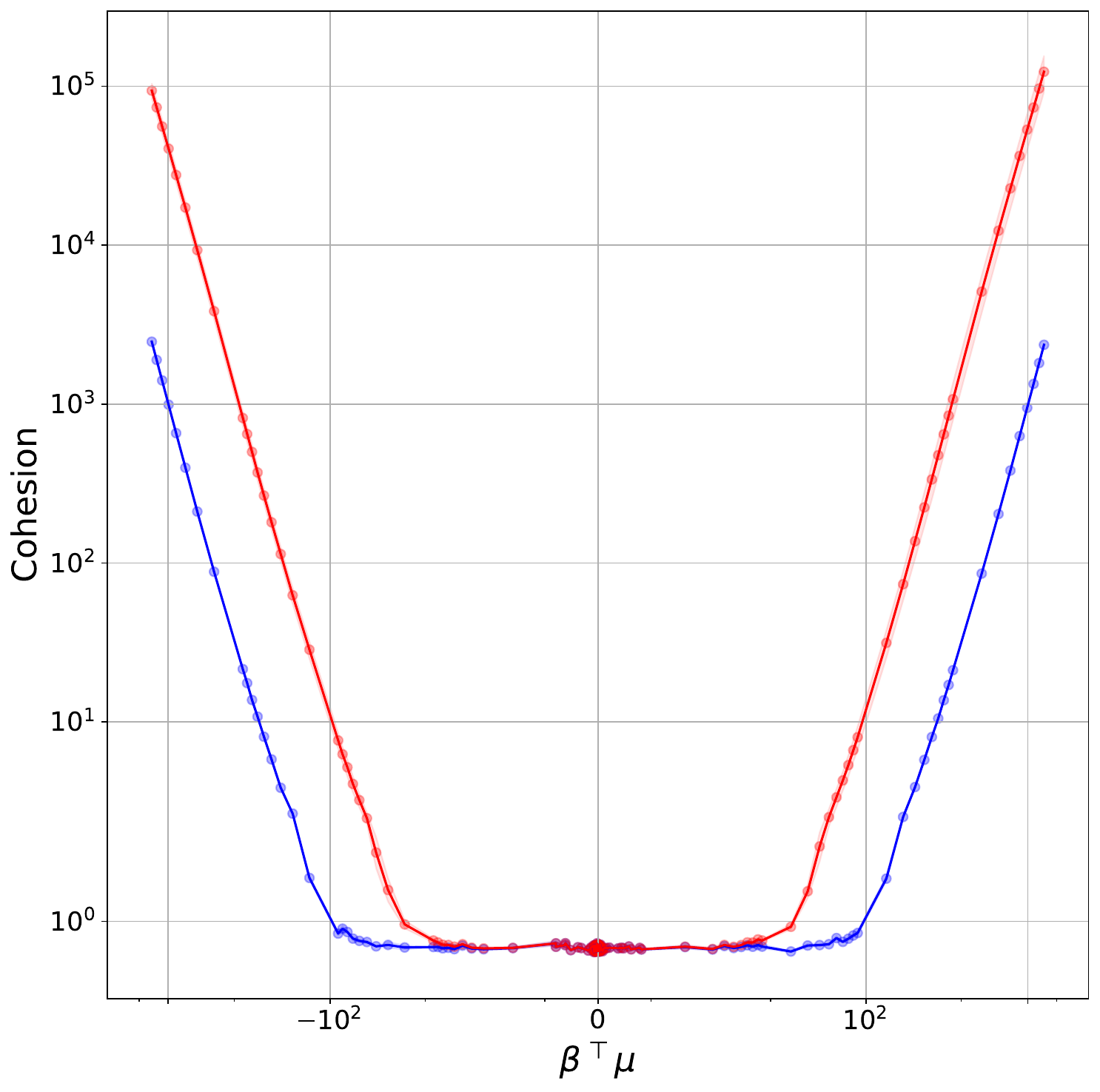}
        \caption*{Data 3, Step 3}
    \end{minipage}
        \caption{Evolution of \textit{Cohesion} in a two-layer network over multiple steps 2, 3: as training progresses, \textit{Cohesion} gradually strengthens.}
    \label{fig:multistep_coh23}
\end{figure}
\begin{figure}[p!]
    \centering
    \begin{minipage}{0.32\textwidth}
        \centering
        \includegraphics[width=\textwidth]{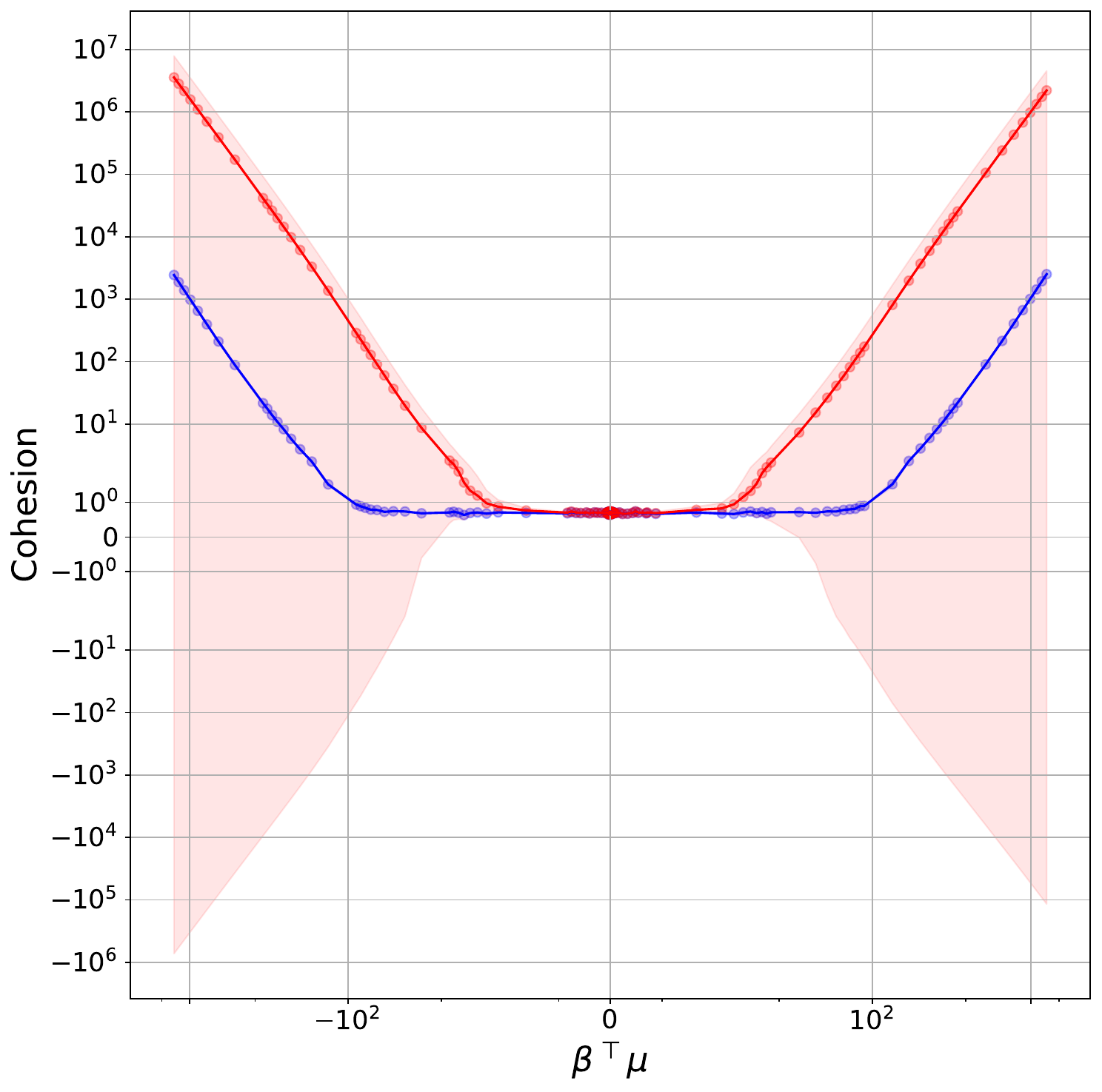}
        \caption*{Data 1, Step 4}
    \end{minipage}
    \begin{minipage}{0.32\textwidth}
        \centering
        \includegraphics[width=\textwidth]{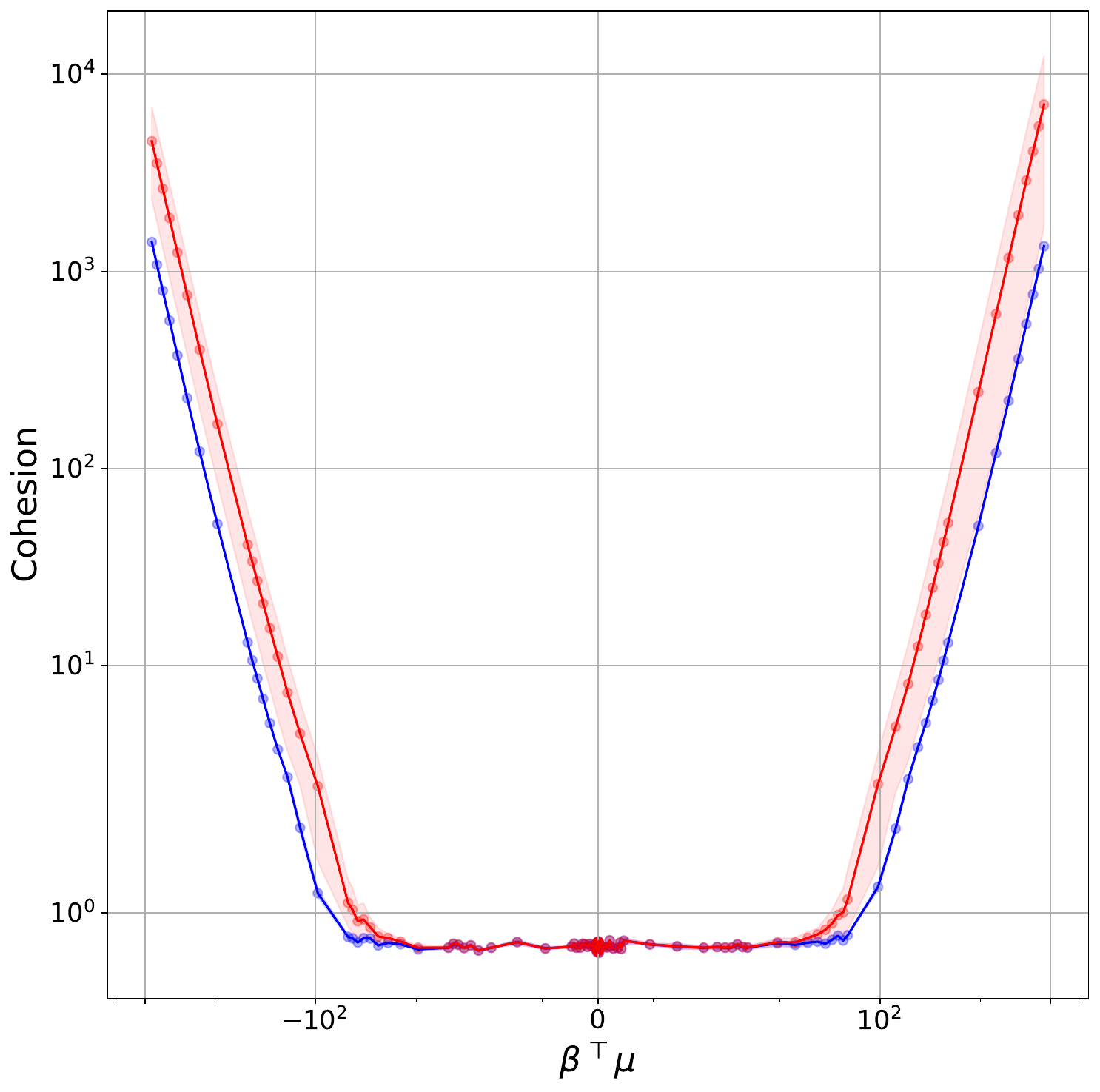}
        \caption*{Data 2, Step 4}
    \end{minipage}
    \begin{minipage}{0.32\textwidth}
        \centering
        \includegraphics[width=\textwidth]{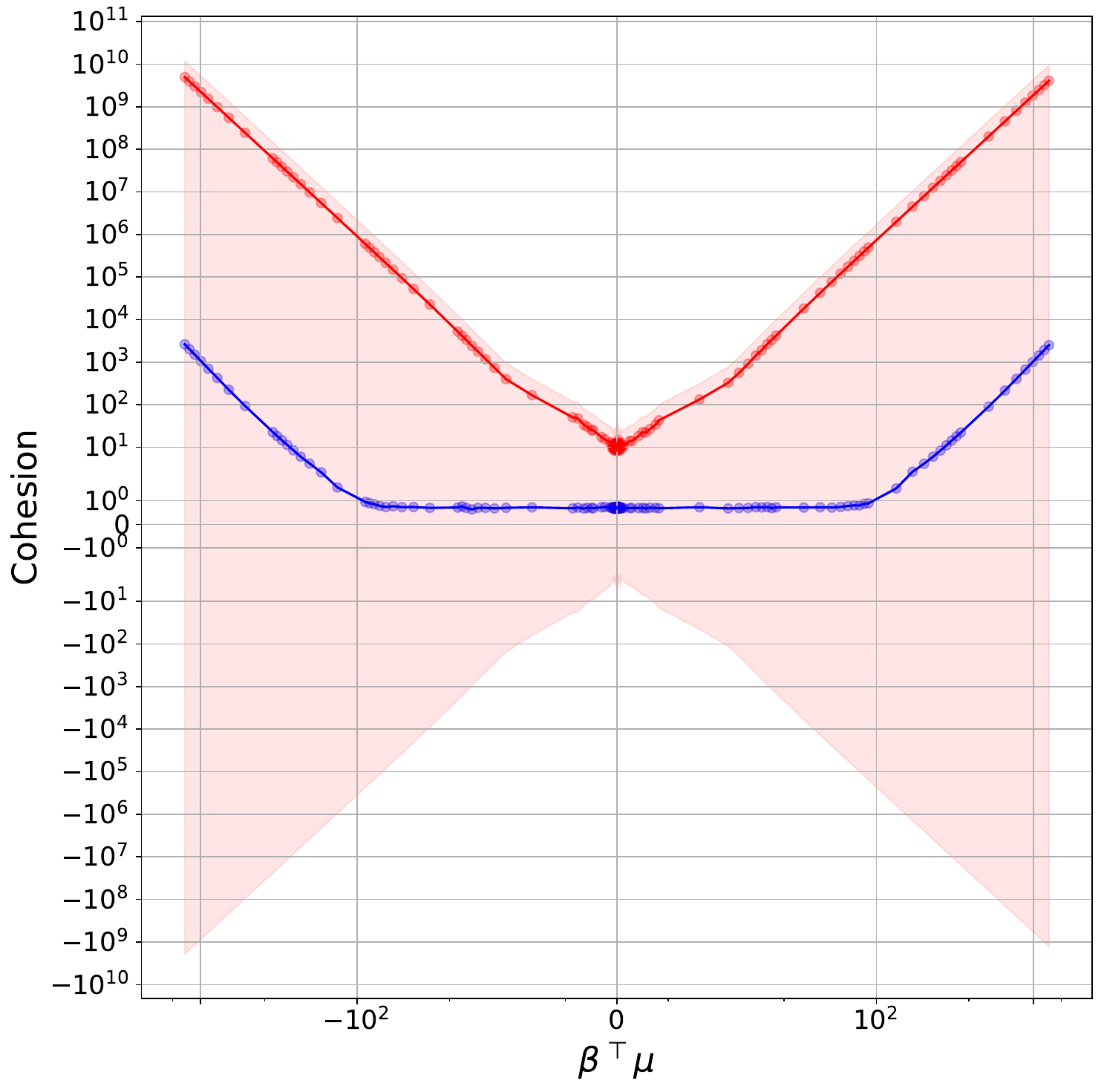}
        \caption*{Data 3, Step 4}
    \end{minipage}
    \vspace{0.2cm}
    \begin{minipage}{0.32\textwidth}
        \centering
        \includegraphics[width=\textwidth]{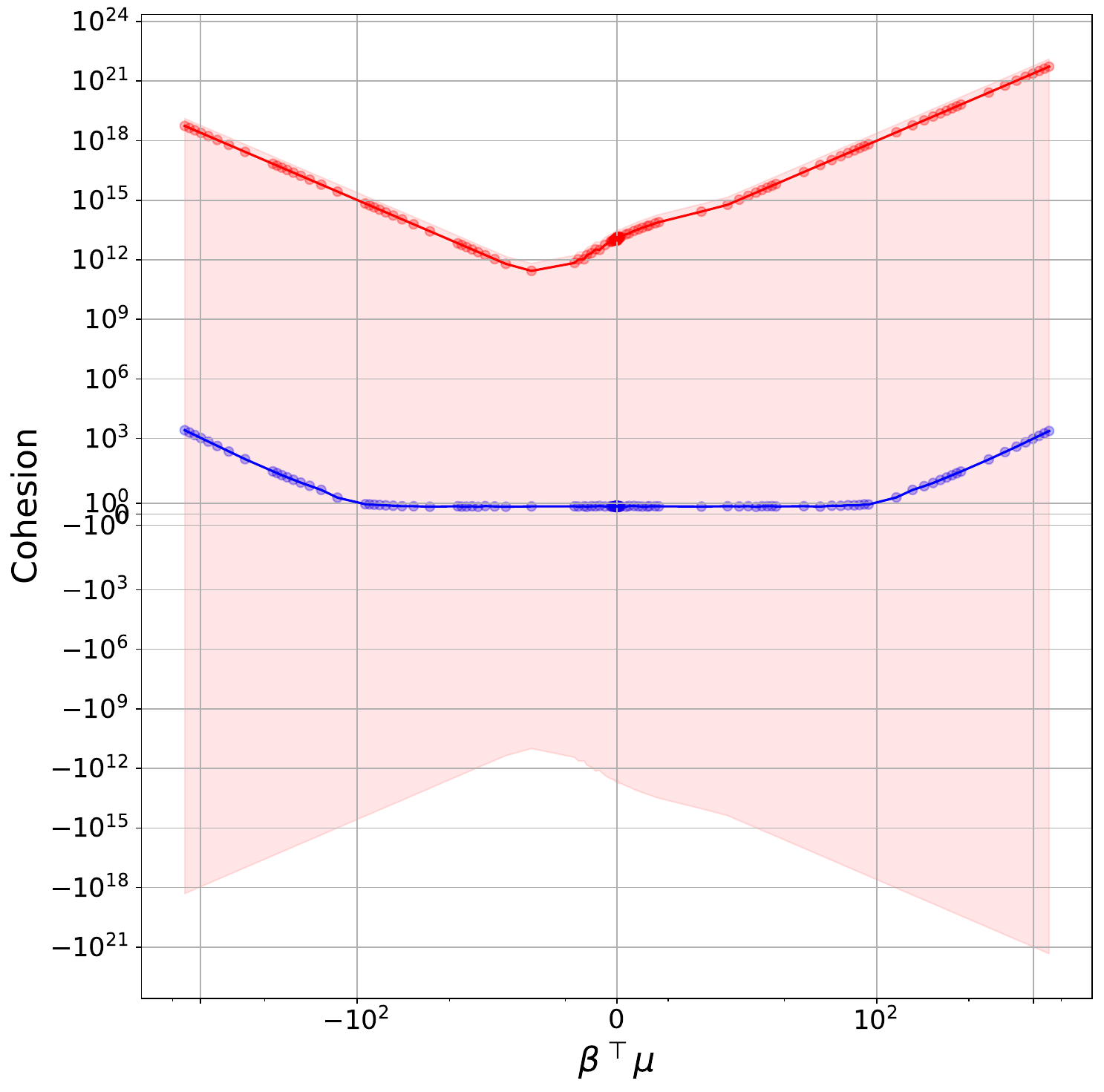}
        \caption*{Data 1, Step 5}
    \end{minipage}
    \begin{minipage}{0.32\textwidth}
        \centering
        \includegraphics[width=\textwidth]{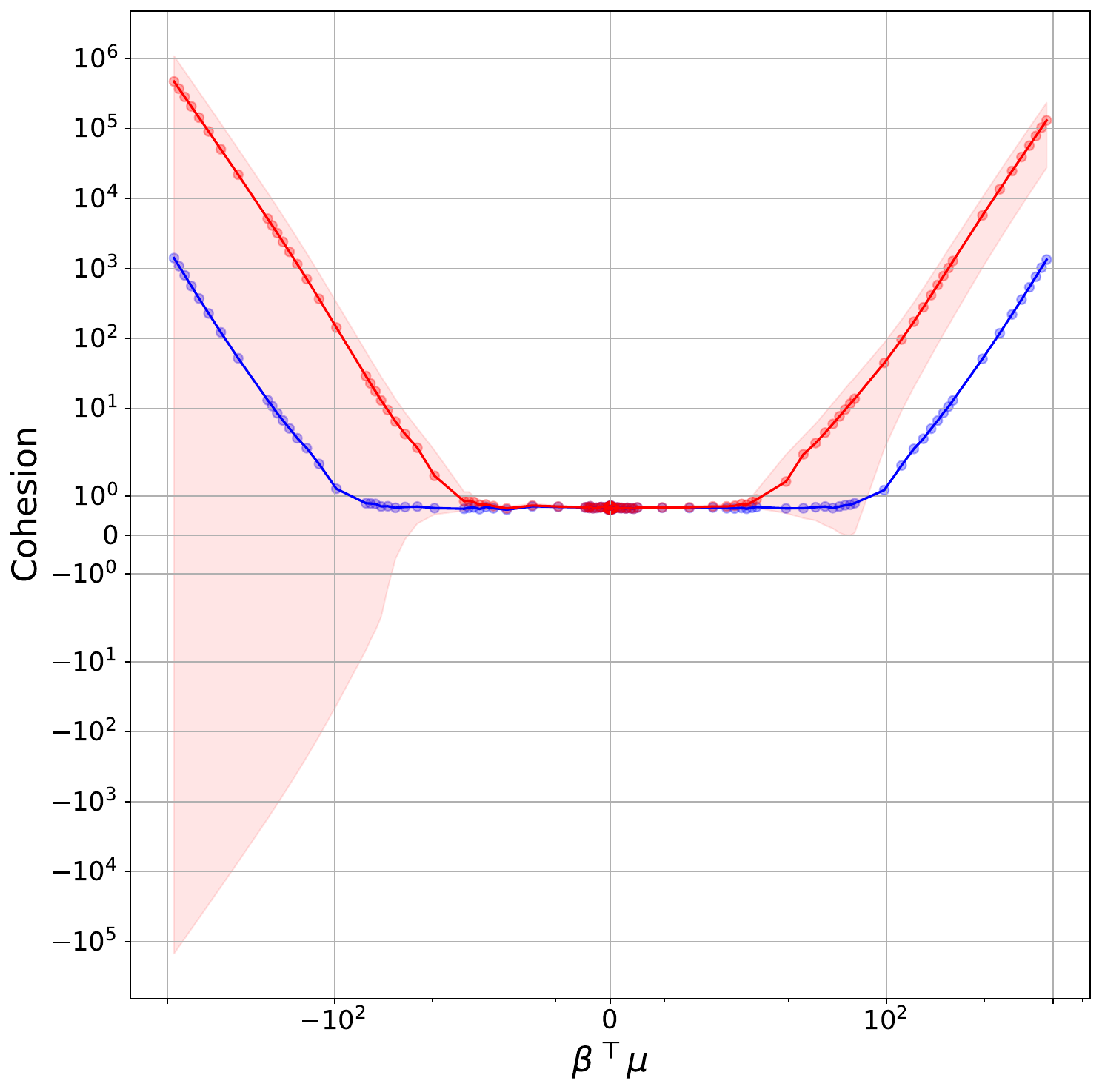}
        \caption*{Data 2, Step 5}
    \end{minipage}
    \begin{minipage}{0.32\textwidth}
        \centering
        \includegraphics[width=\textwidth]{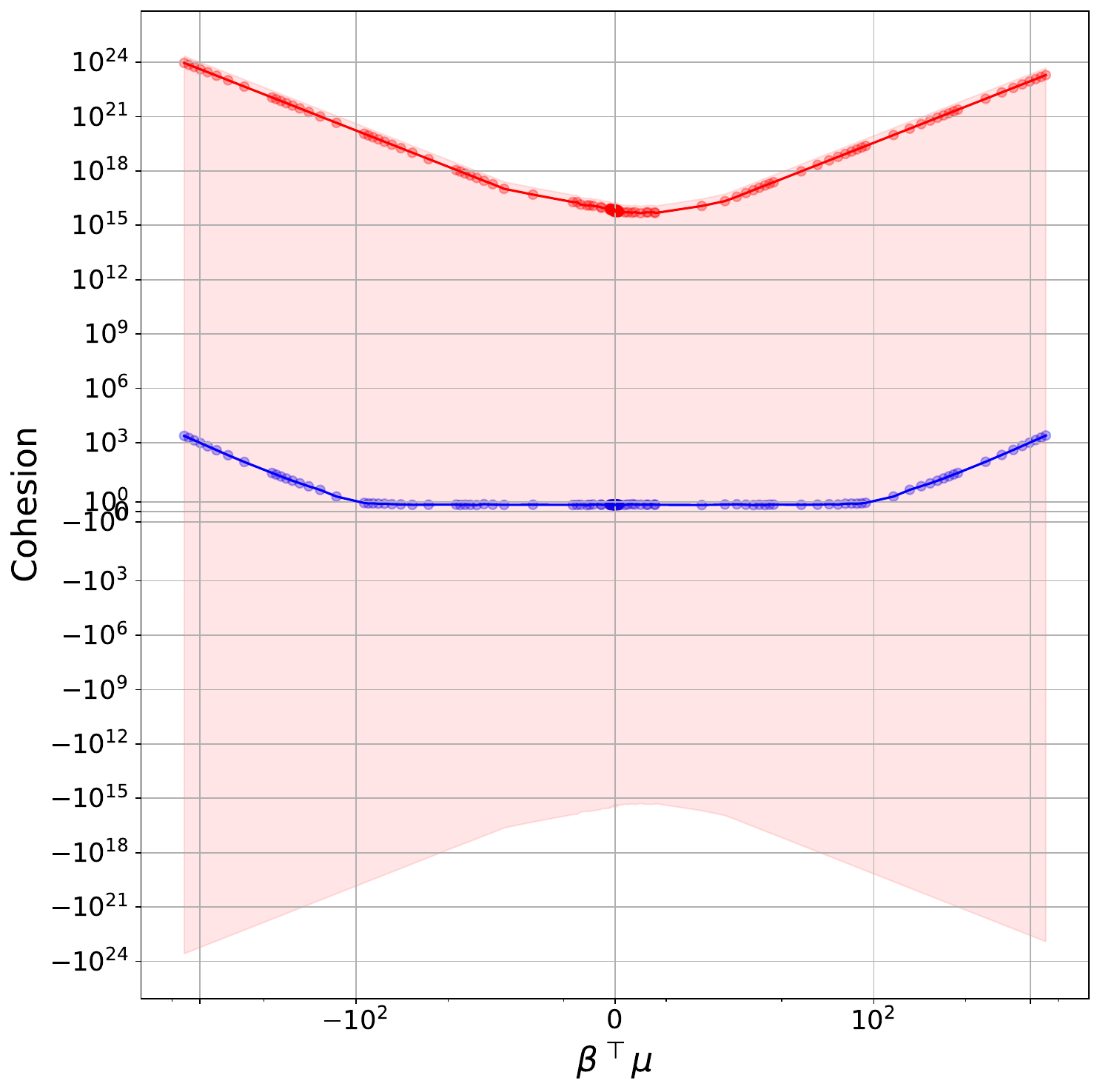}
        \caption*{Data 3, Step 5}
    \end{minipage}
    \caption{Evolution of \textit{Cohesion} in a two-layer network over multiple steps 4, 5: as training progresses, \textit{Cohesion} gradually strengthens.}
    \label{fig:multistep_coh45}
\end{figure}

\begin{figure}[p!]
    \centering
    \begin{minipage}{0.32\textwidth}
        \centering
        \includegraphics[width=\textwidth]{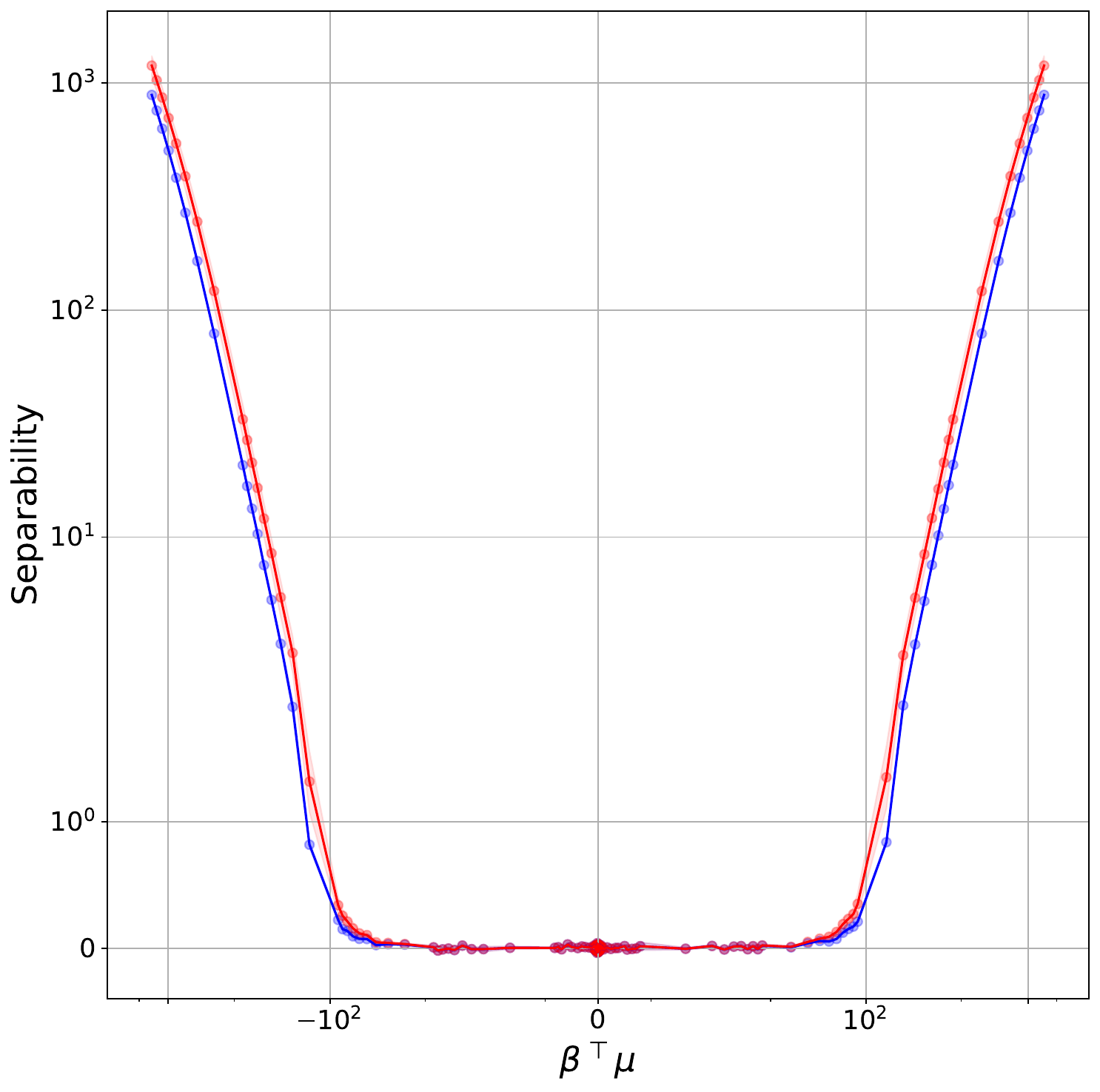}
        \caption*{Data 1, Step 2}
    \end{minipage}
    \begin{minipage}{0.32\textwidth}
        \centering
        \includegraphics[width=\textwidth]{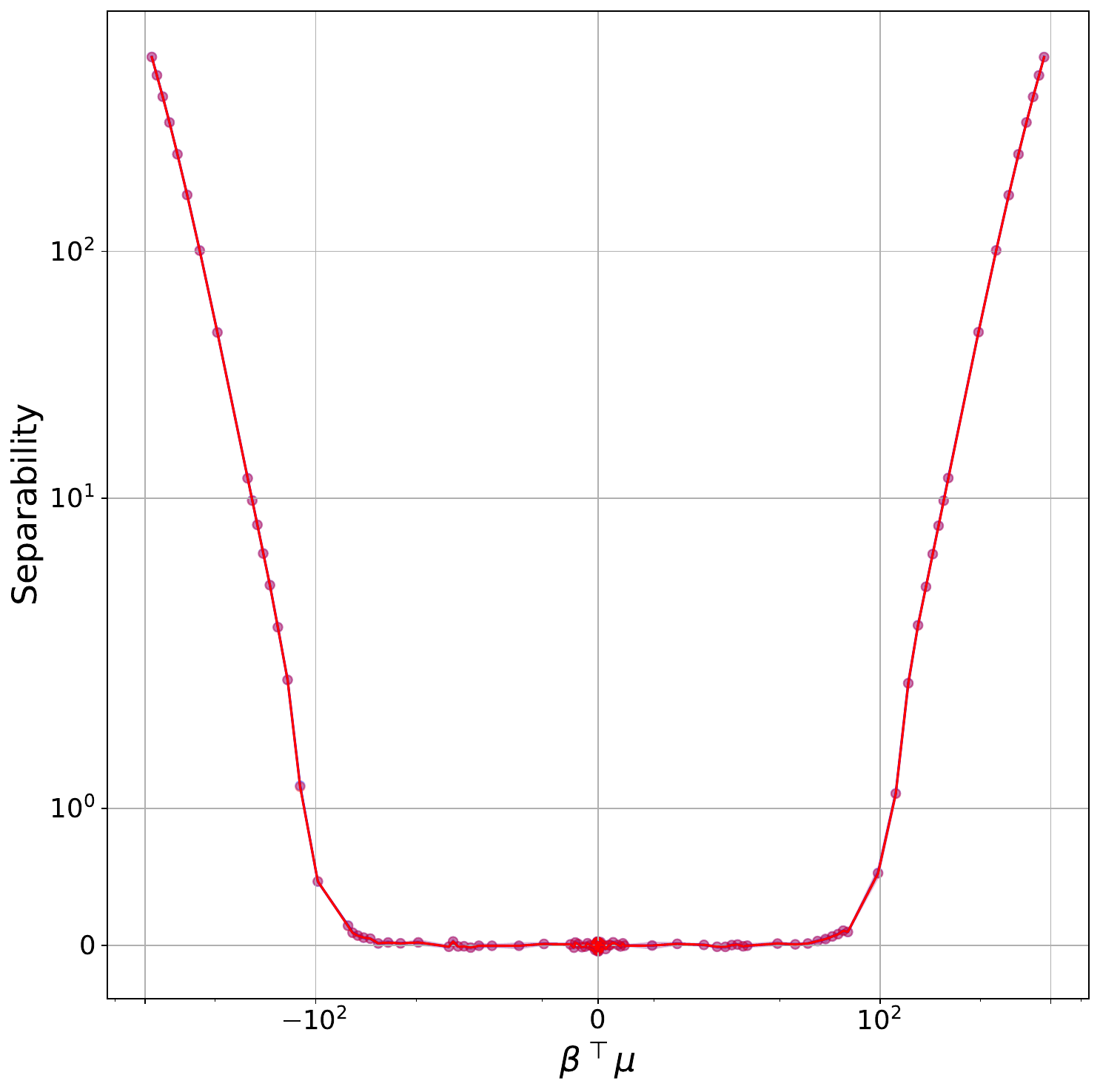}
        \caption*{Data 2, Step 2}
    \end{minipage}
    \begin{minipage}{0.32\textwidth}
        \centering
        \includegraphics[width=\textwidth]{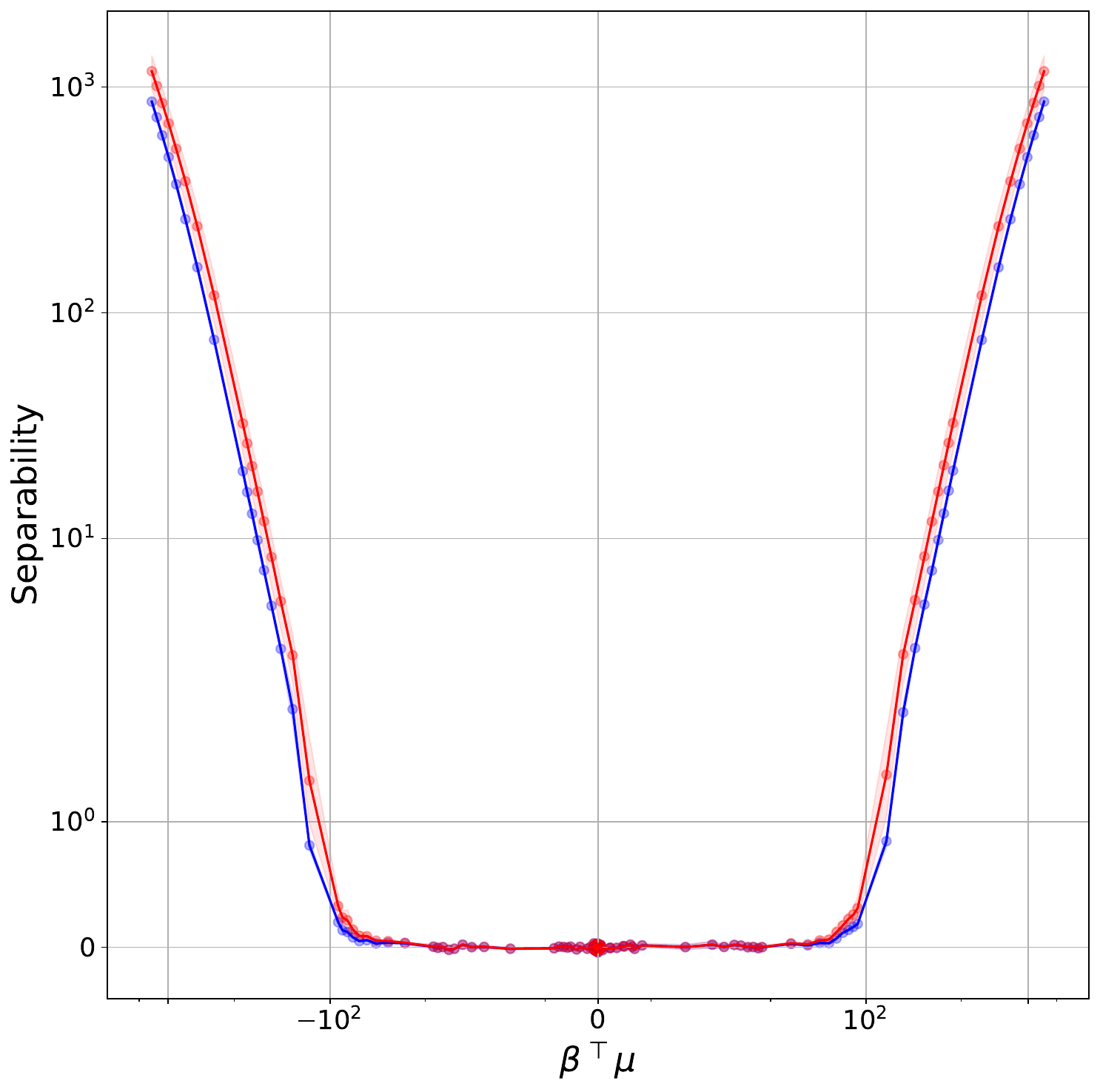}
        \caption*{Data 3, Step 2}
    \end{minipage}
    \vspace{0.2cm}
    \begin{minipage}{0.32\textwidth}
        \centering
        \includegraphics[width=\textwidth]{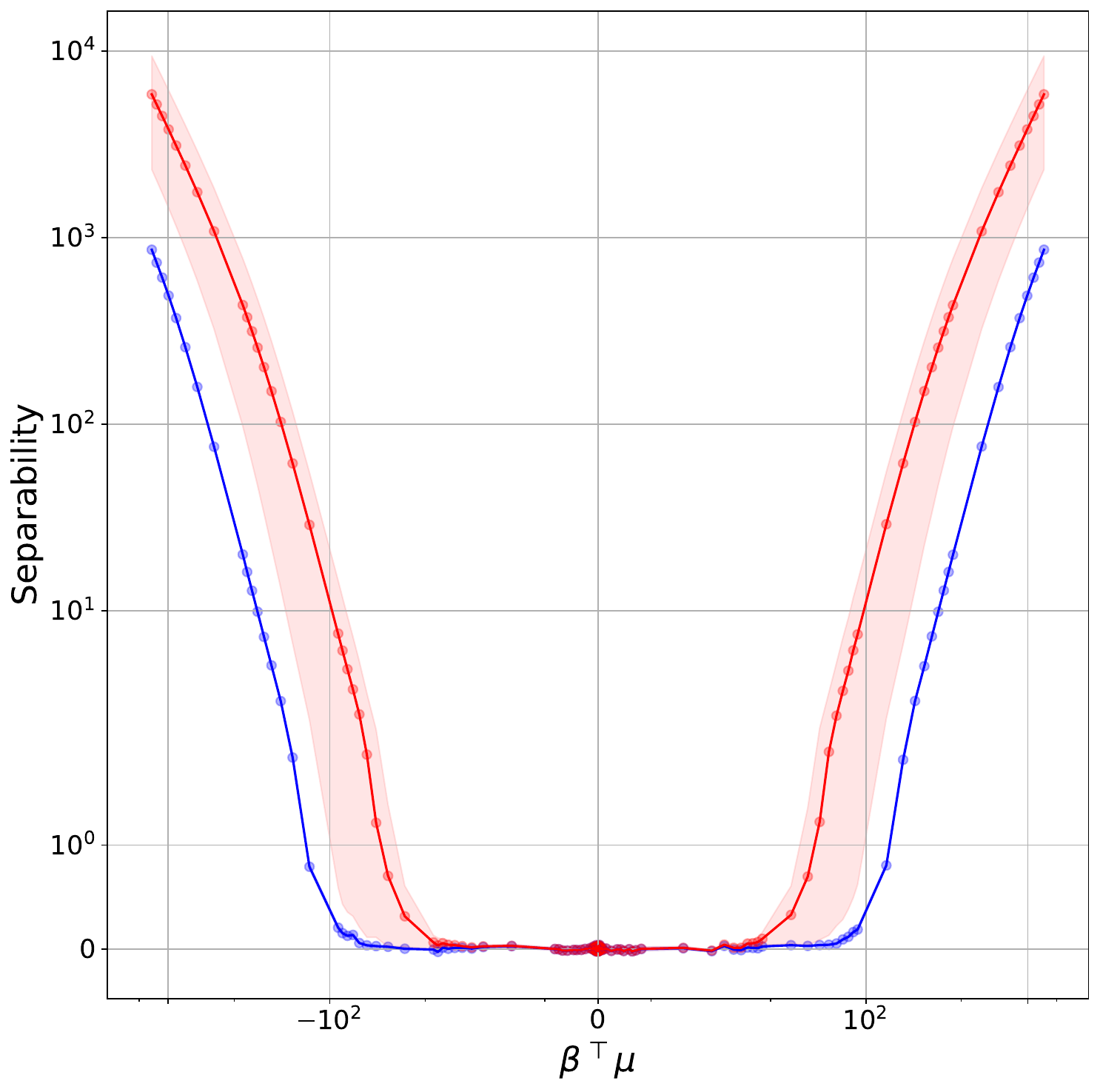}
        \caption*{Data 1, Step 3}
    \end{minipage}
    \begin{minipage}{0.32\textwidth}
        \centering
        \includegraphics[width=\textwidth]{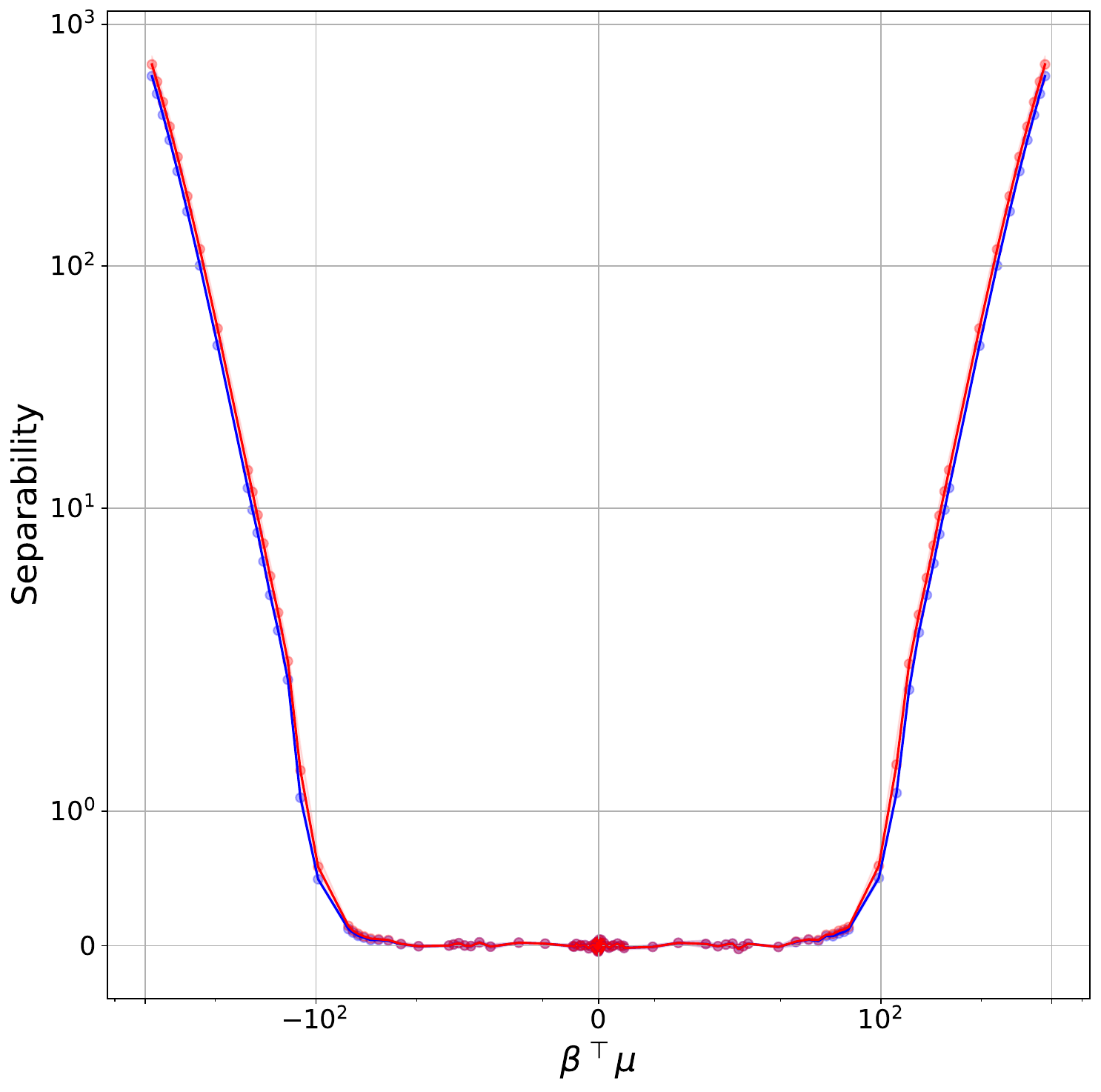}
        \caption*{Data 2, Step 3}
    \end{minipage}
    \begin{minipage}{0.32\textwidth}
        \centering
        \includegraphics[width=\textwidth]{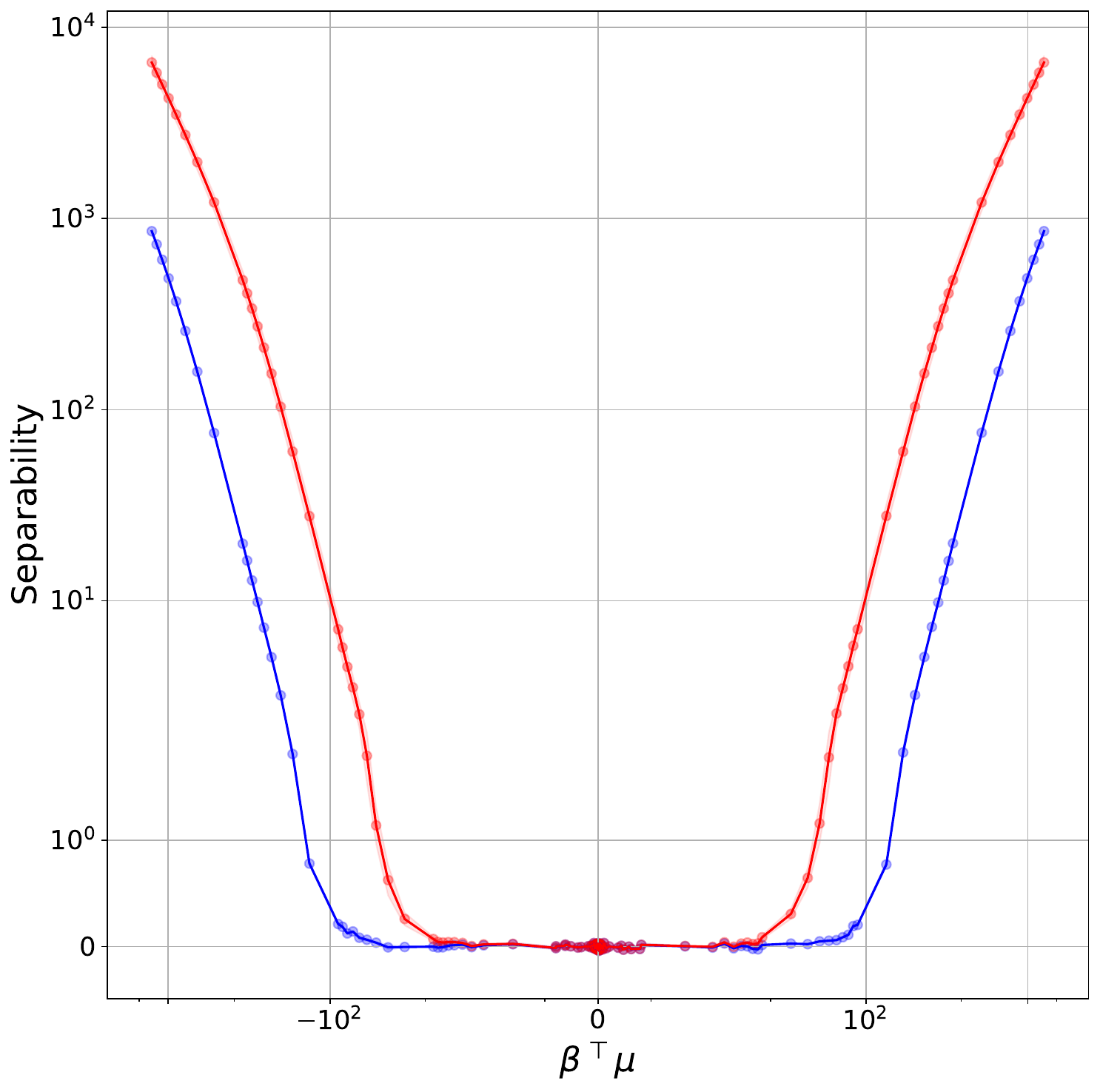}
        \caption*{Data 3, Step 3}
    \end{minipage}
    \caption{Evolution of \textit{Separability} in a two-layer network over multiple steps 2, 3: as training progresses, \textit{Separability} gradually strengthens.}
    \label{fig:multistep_sep23}
\end{figure}

\begin{figure}[p!]
    \centering
    \begin{minipage}{0.32\textwidth}
        \centering
        \includegraphics[width=\textwidth]{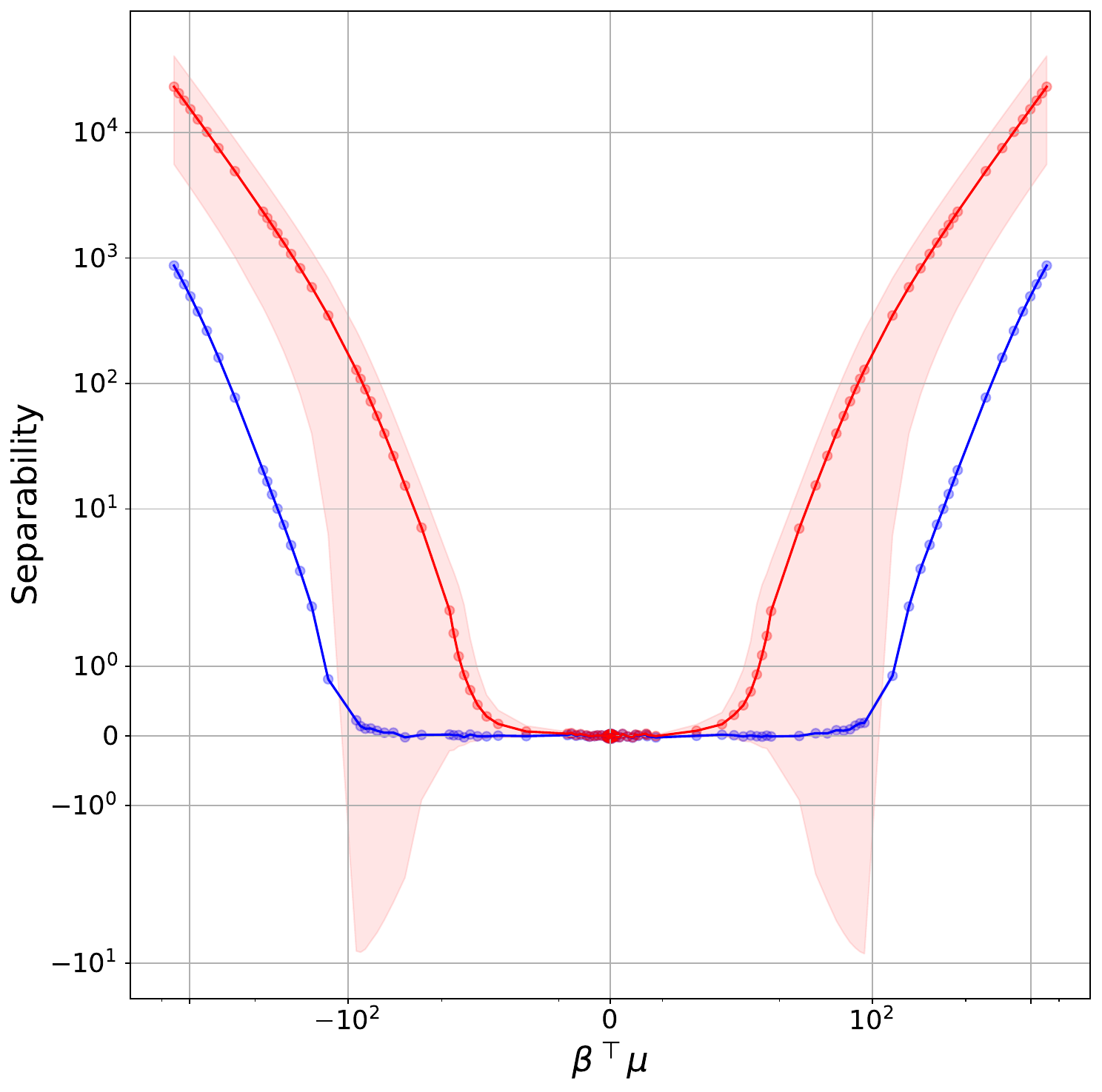}
        \caption*{Data 1, Step 4}
    \end{minipage}
    \begin{minipage}{0.32\textwidth}
        \centering
        \includegraphics[width=\textwidth]{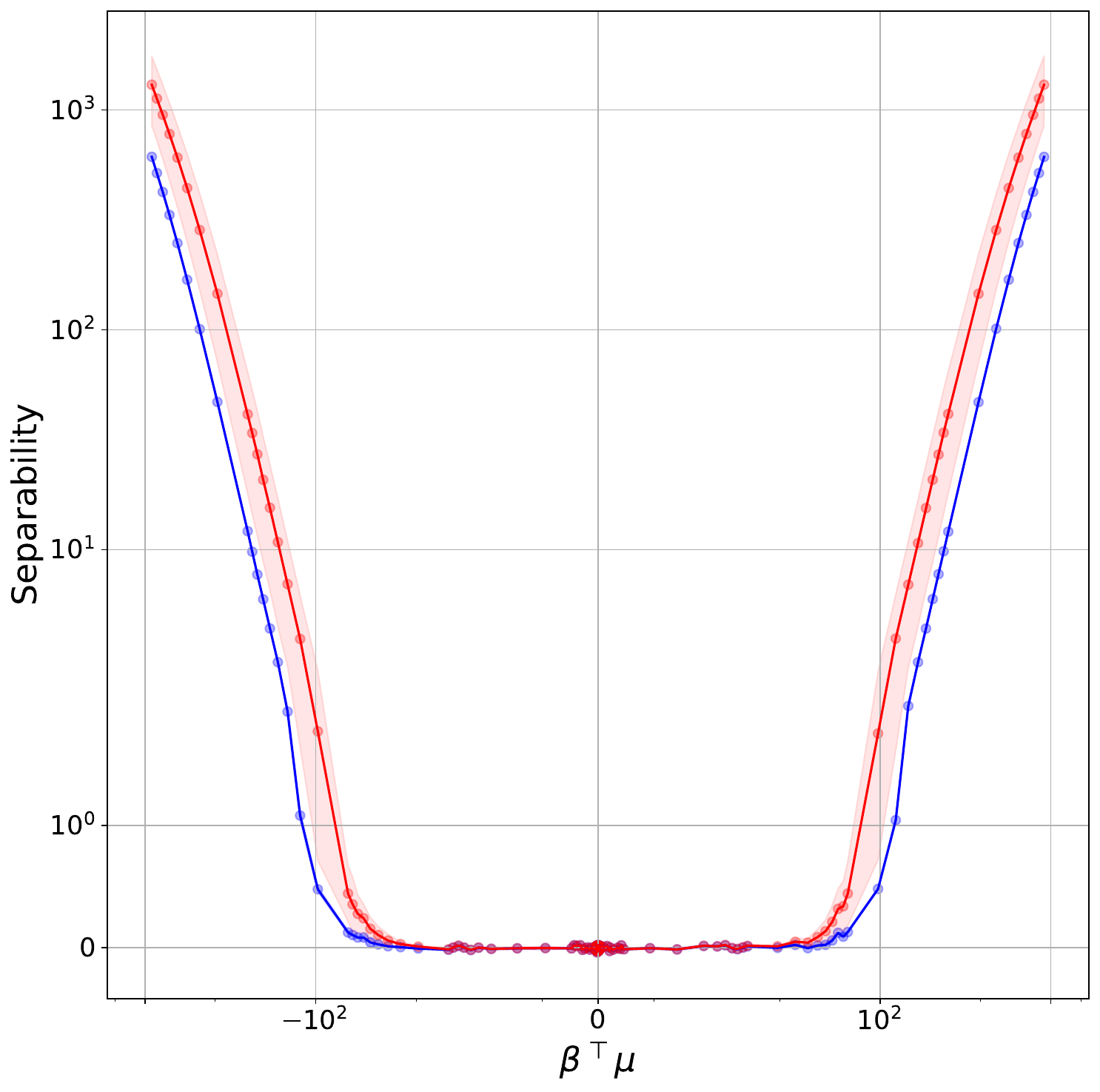}
        \caption*{Data 2, Step 4}
    \end{minipage}
    \begin{minipage}{0.32\textwidth}
        \centering
        \includegraphics[width=\textwidth]{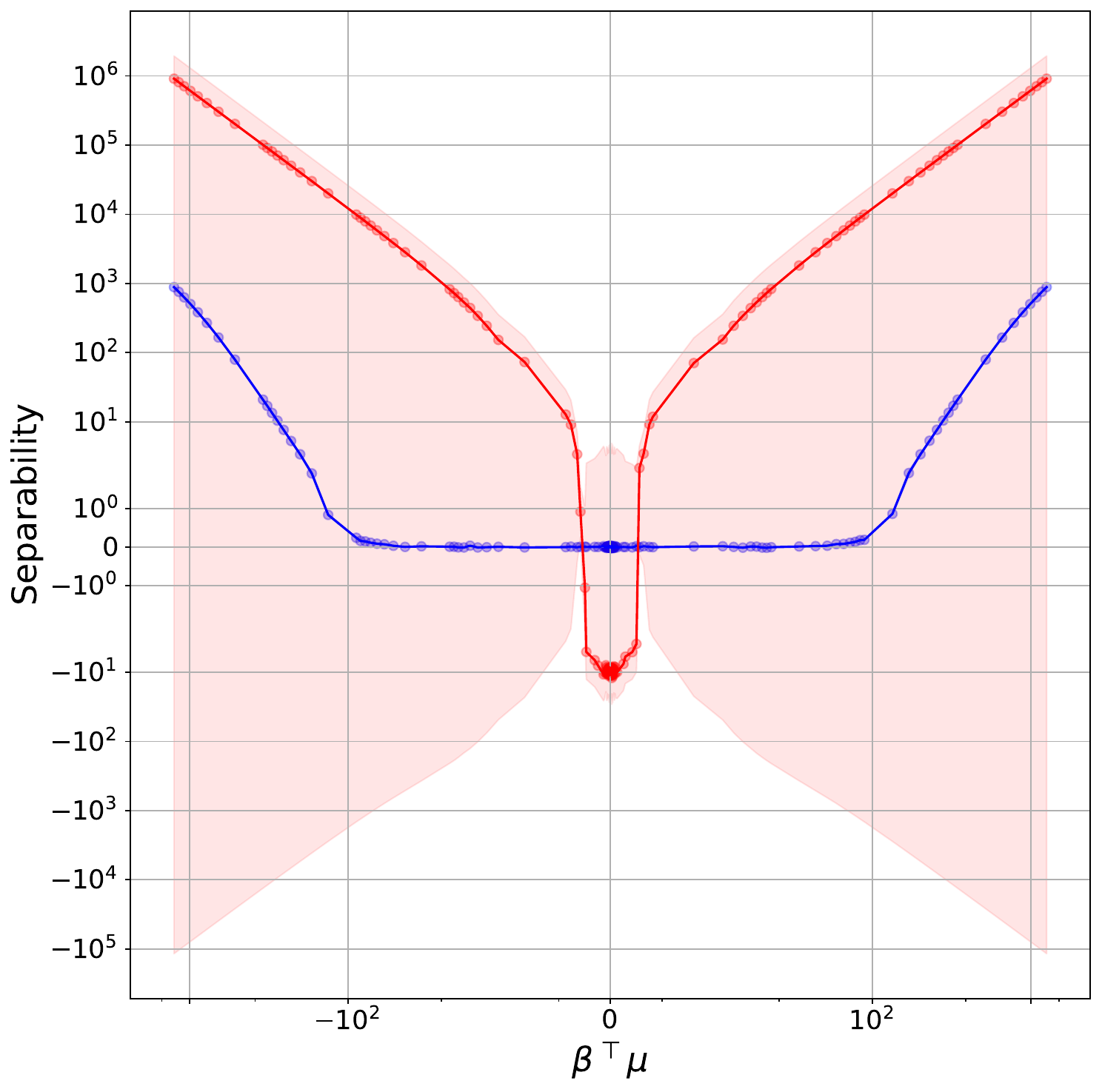}
        \caption*{Data 3, Step 4}
    \end{minipage}
    \vspace{0.2cm}
    \begin{minipage}{0.32\textwidth}
        \centering
        \includegraphics[width=\textwidth]{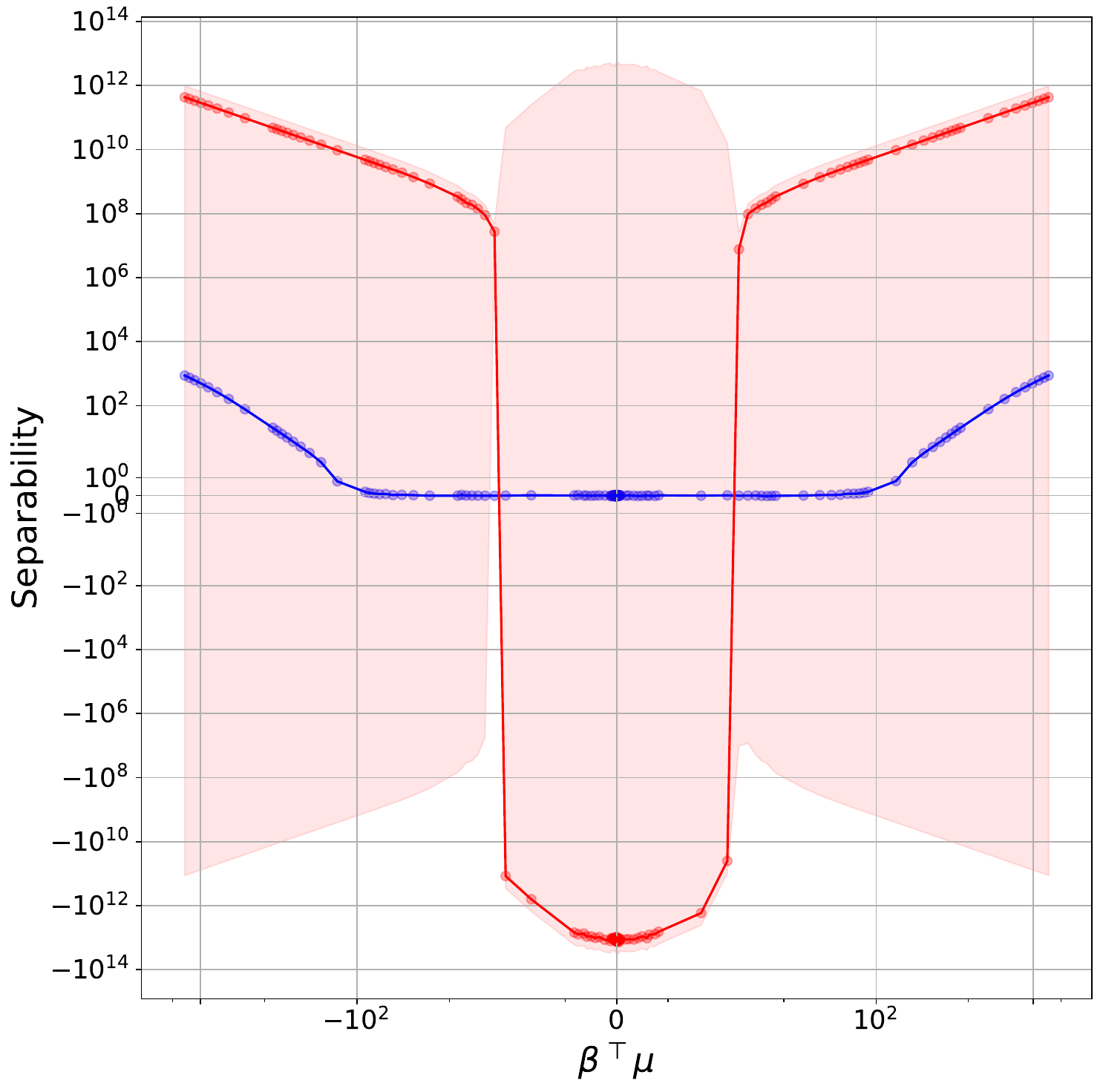}
        \caption*{Data 1, Step 5}
    \end{minipage}
    \begin{minipage}{0.32\textwidth}
        \centering
        \includegraphics[width=\textwidth]{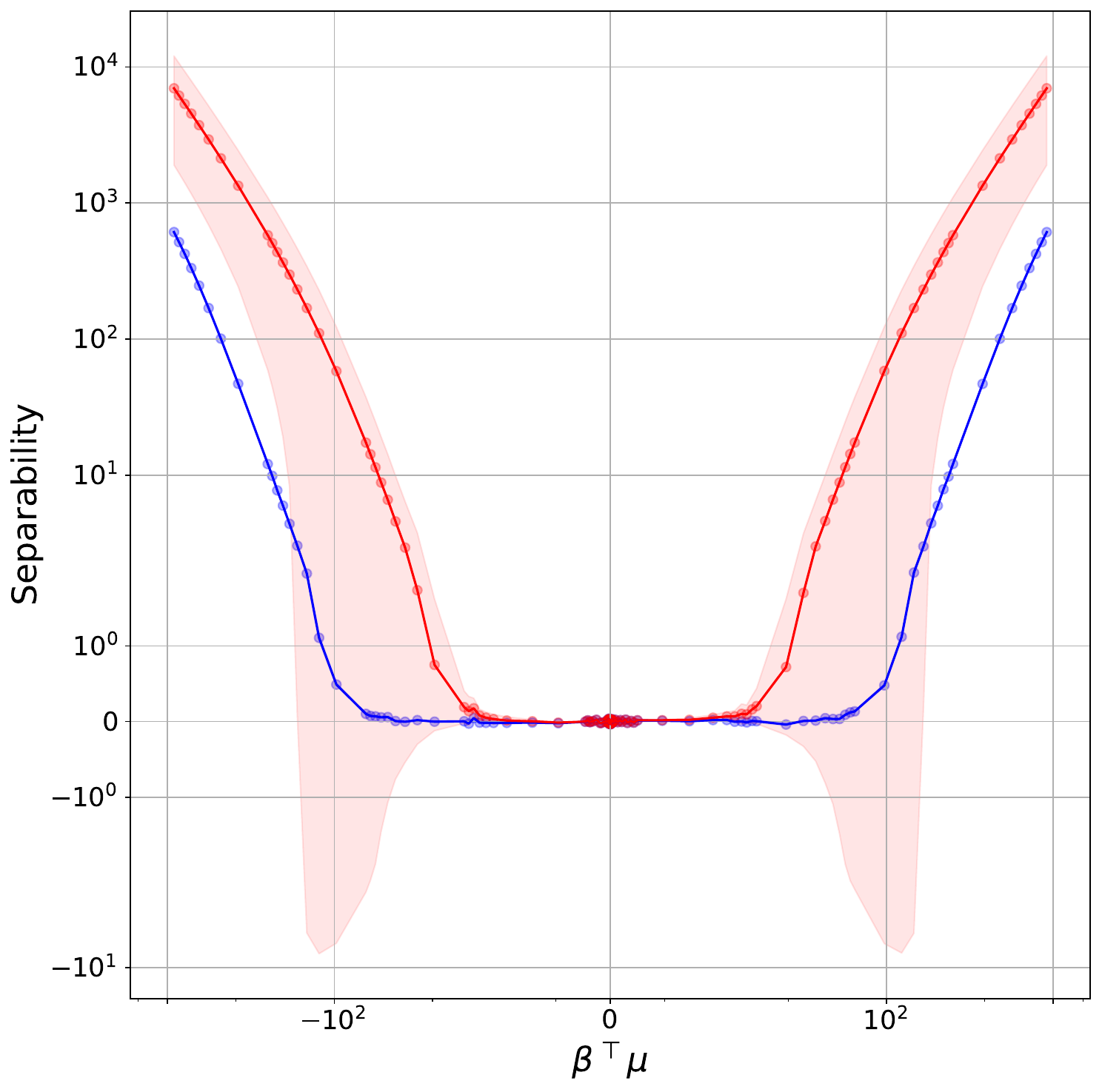}
        \caption*{Data 2, Step 5}
    \end{minipage}
    \begin{minipage}{0.32\textwidth}
        \centering
        \includegraphics[width=\textwidth]{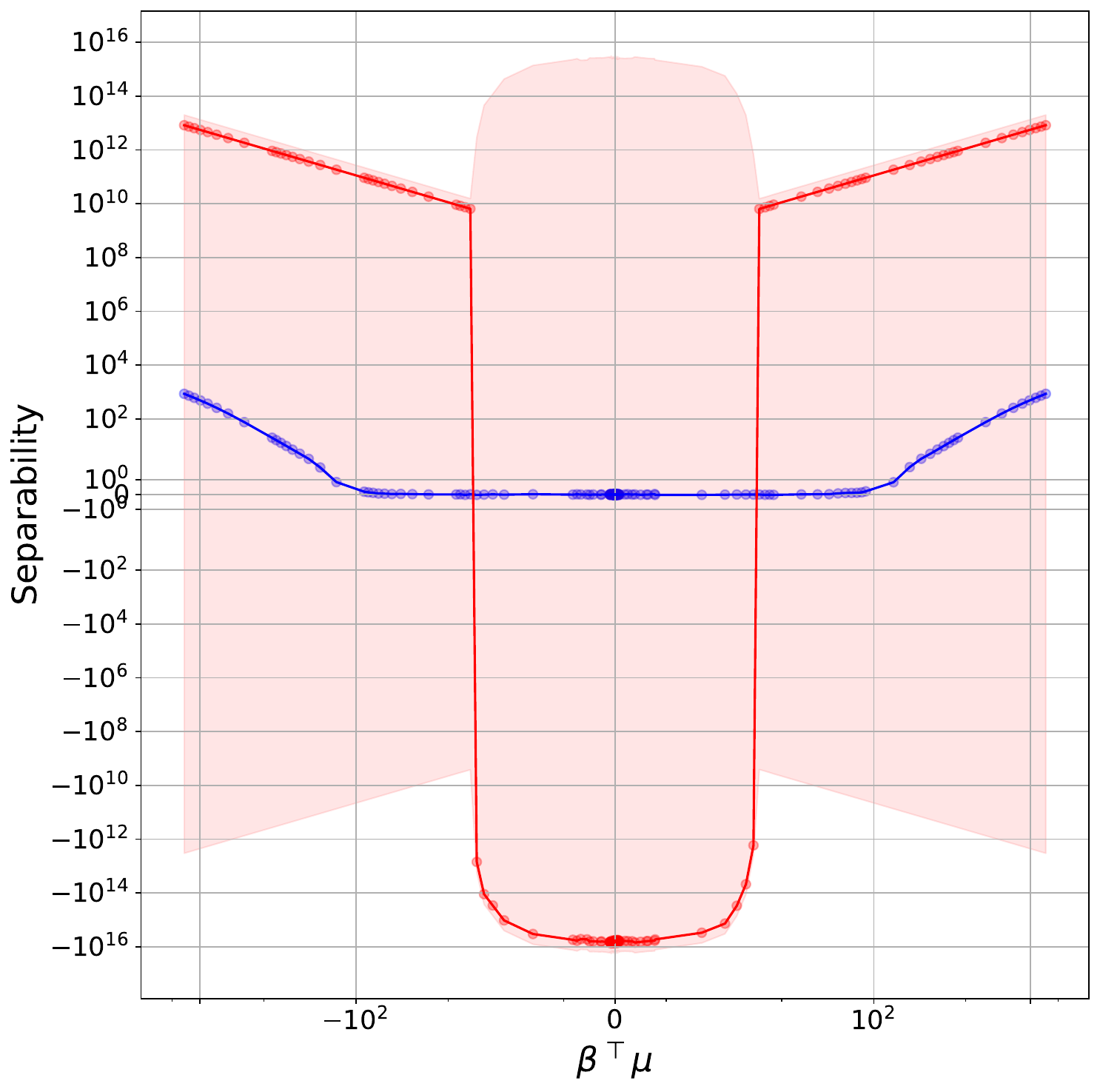}
        \caption*{Data 3, Step 5}
    \end{minipage}
    \caption{Evolution of \textit{Separability} in a two-layer network over multiple steps 4, 5: as training progresses, \textit{Separability} gradually strengthens. Exceptionally, when a network is trained for five steps, there are cases where \textit{Separability} decreases if the \textit{train-unseen similarity} is very low.}
    \label{fig:multistep_sep45}
\end{figure}

\begin{figure}[p!]
    \centering
    \begin{minipage}{0.32\textwidth}
        \centering
        \includegraphics[width=\textwidth]{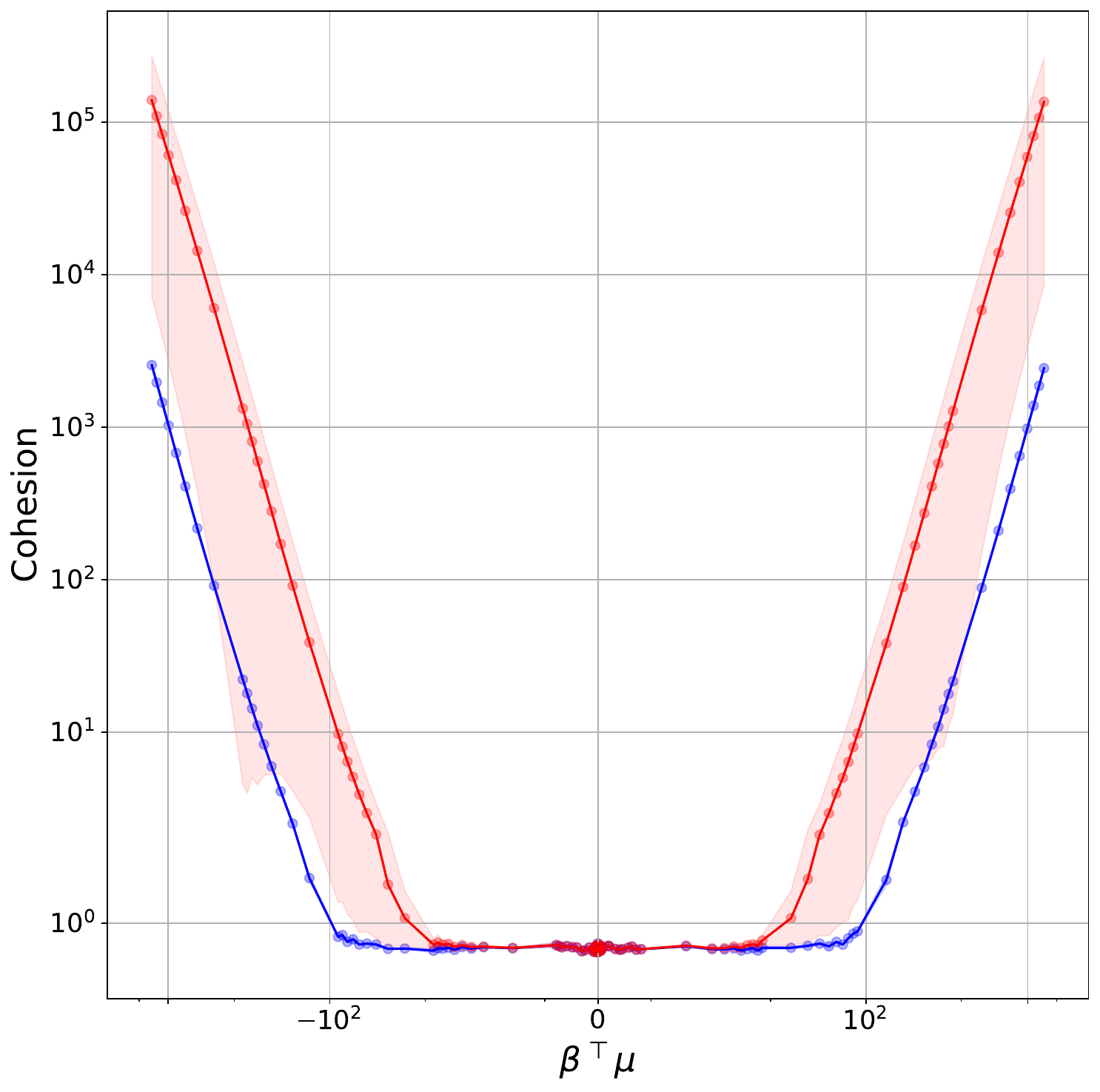}
        \caption*{Data 1, 2 Layer}
    \end{minipage}
    \begin{minipage}{0.32\textwidth}
        \centering
        \includegraphics[width=\textwidth]{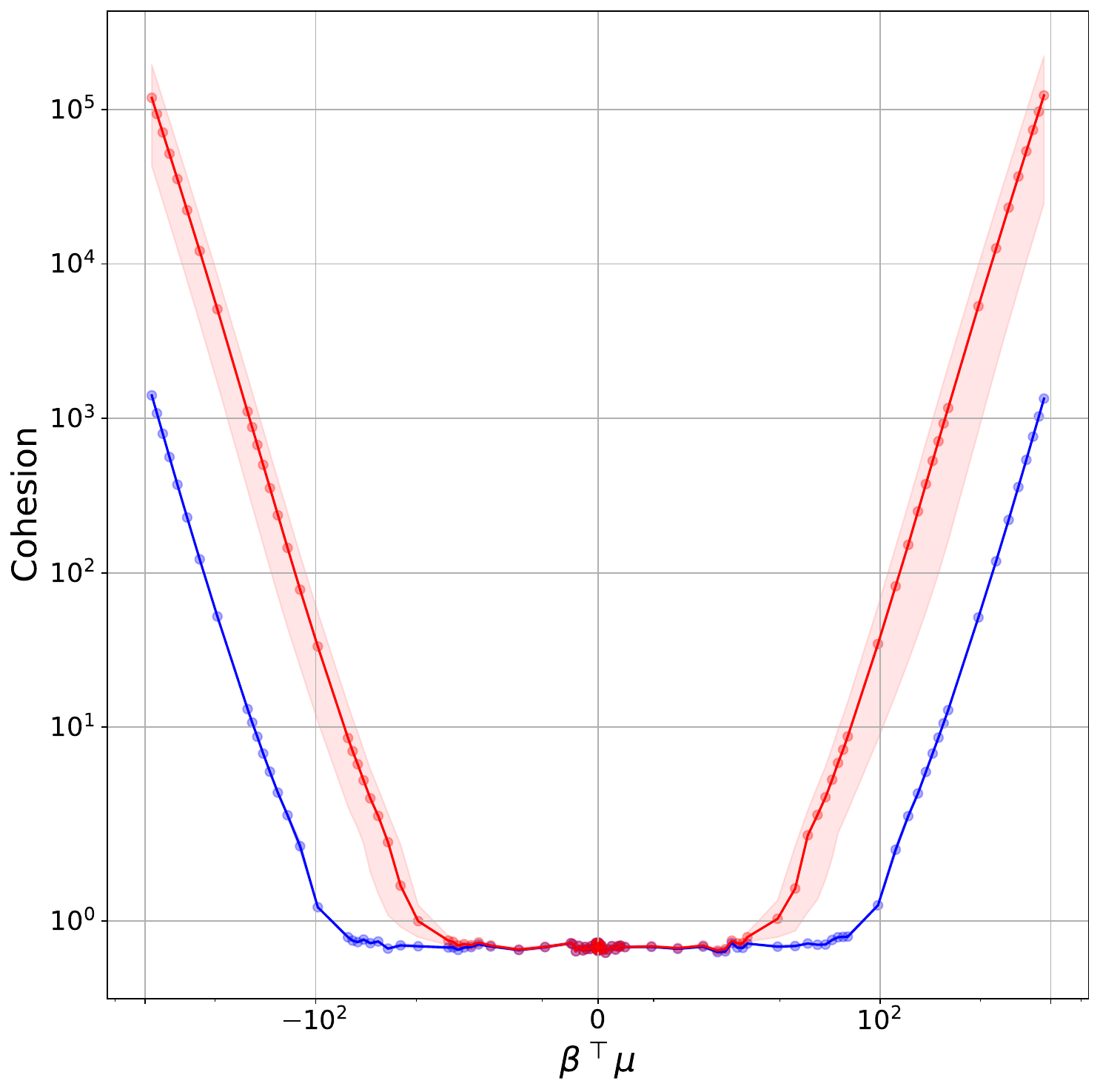}
        \caption*{Data 2, 2 Layer}
    \end{minipage}
    \begin{minipage}{0.32\textwidth}
        \centering
        \includegraphics[width=\textwidth]{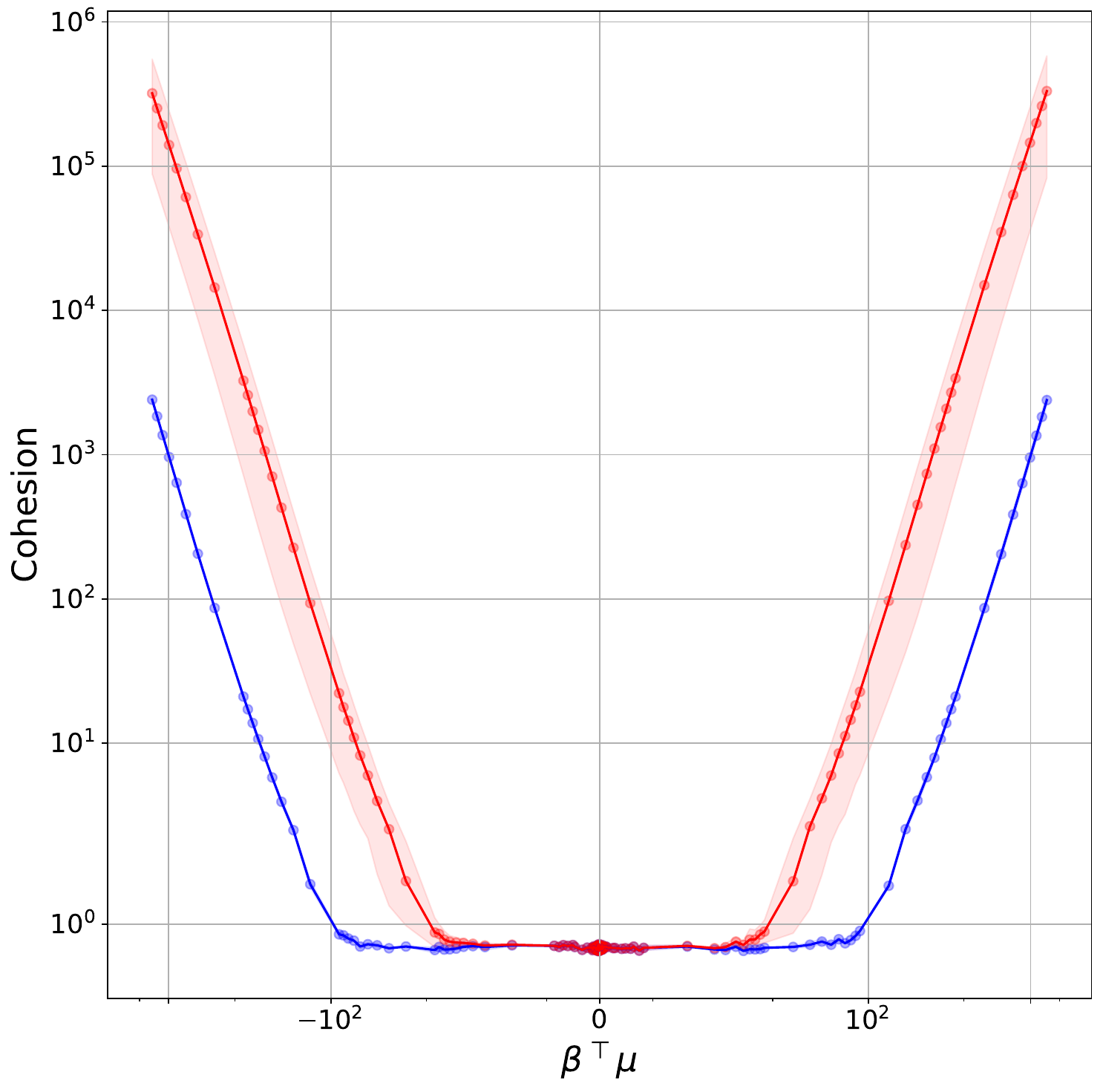}
        \caption*{Data 3, 2 Layer}
    \end{minipage}
    \vspace{0.2cm}
    \begin{minipage}{0.32\textwidth}
        \centering
        \includegraphics[width=\textwidth]{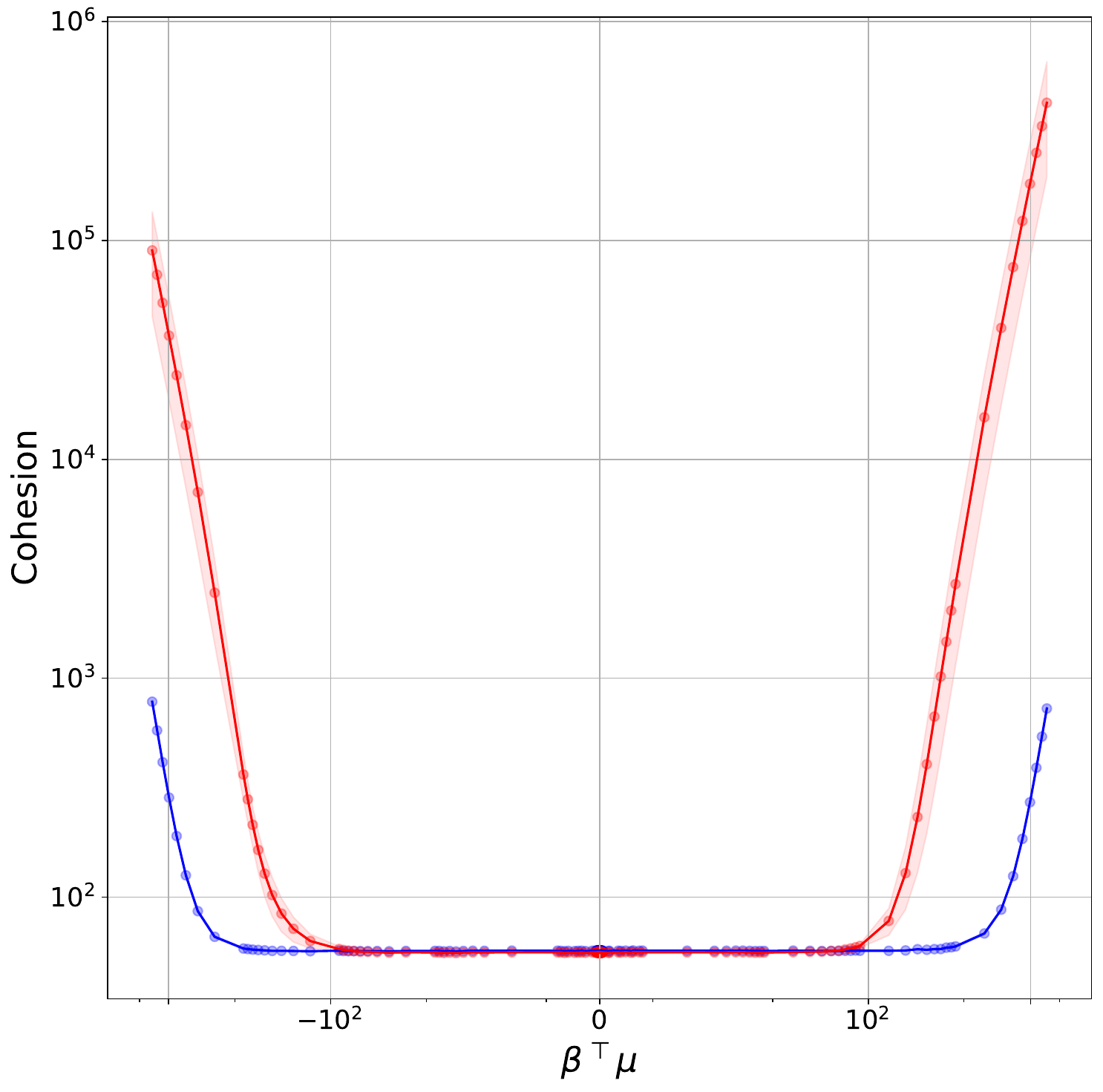}
        \caption*{Data 1, 3 Layer}
    \end{minipage}
    \begin{minipage}{0.32\textwidth}
        \centering
        \includegraphics[width=\textwidth]{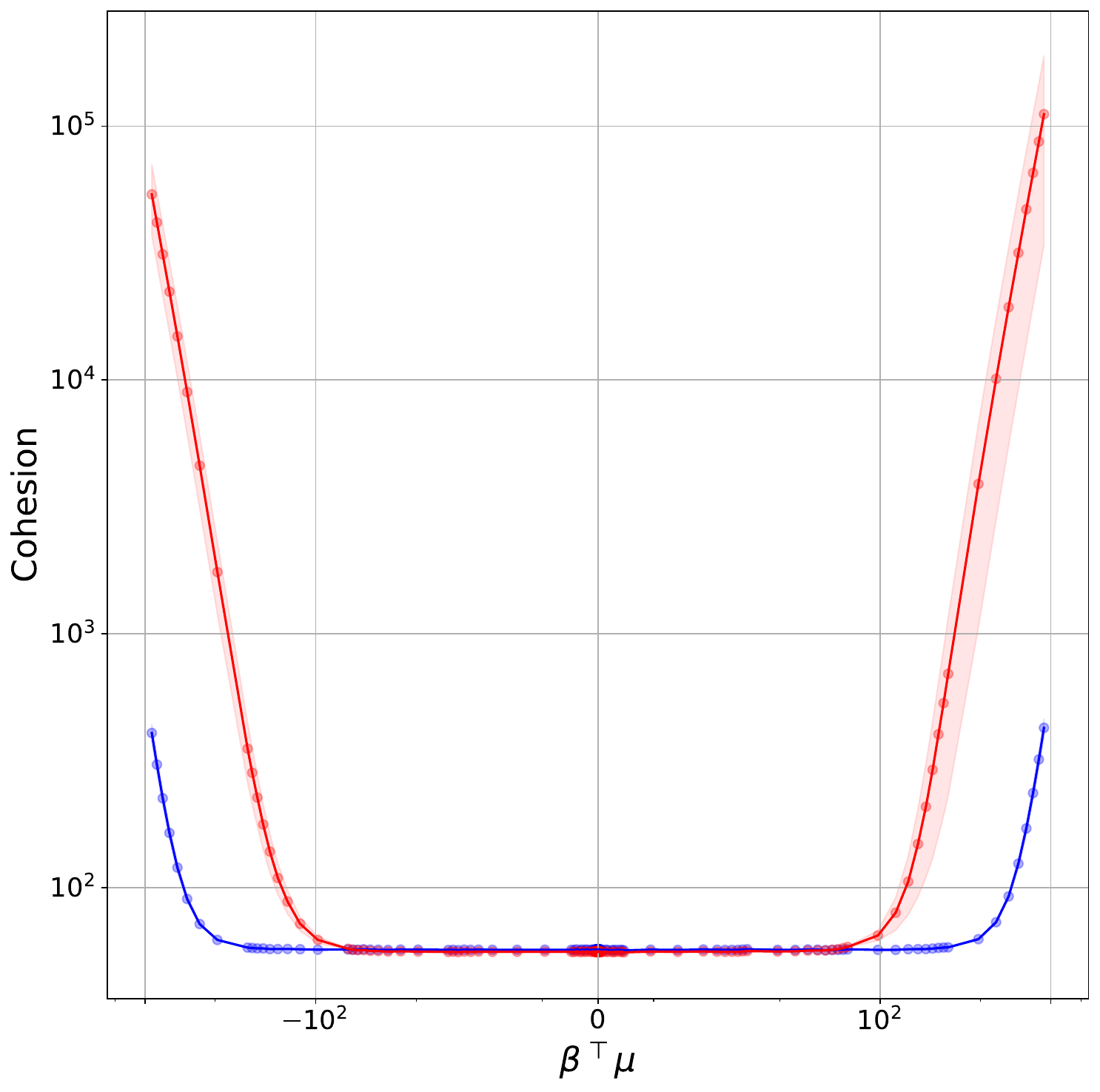}
        \caption*{Data 2, 3 Layer}
    \end{minipage}
    \begin{minipage}{0.32\textwidth}
        \centering
        \includegraphics[width=\textwidth]{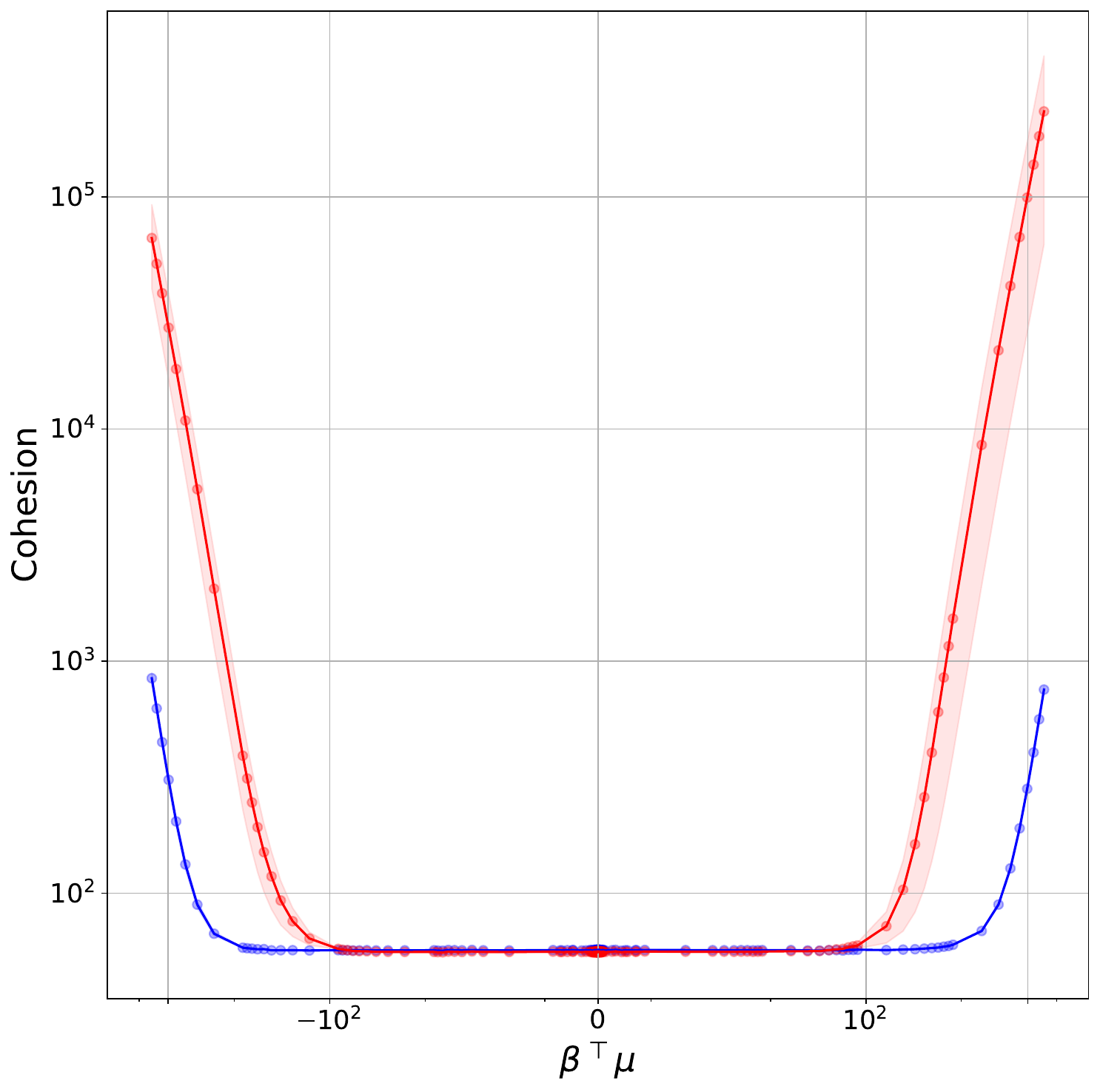}
        \caption*{Data 3, 3 Layer}
    \end{minipage}
        \caption{Evolution of \textit{Cohesion} in a multi-layer network (2, 3) over single steps: as training progresses, \textit{Cohesion} gradually strengthens.}
    \label{fig:multilayer_coh23}
\end{figure}
\begin{figure}[p!]
    \centering
    \begin{minipage}{0.32\textwidth}
        \centering
        \includegraphics[width=\textwidth]{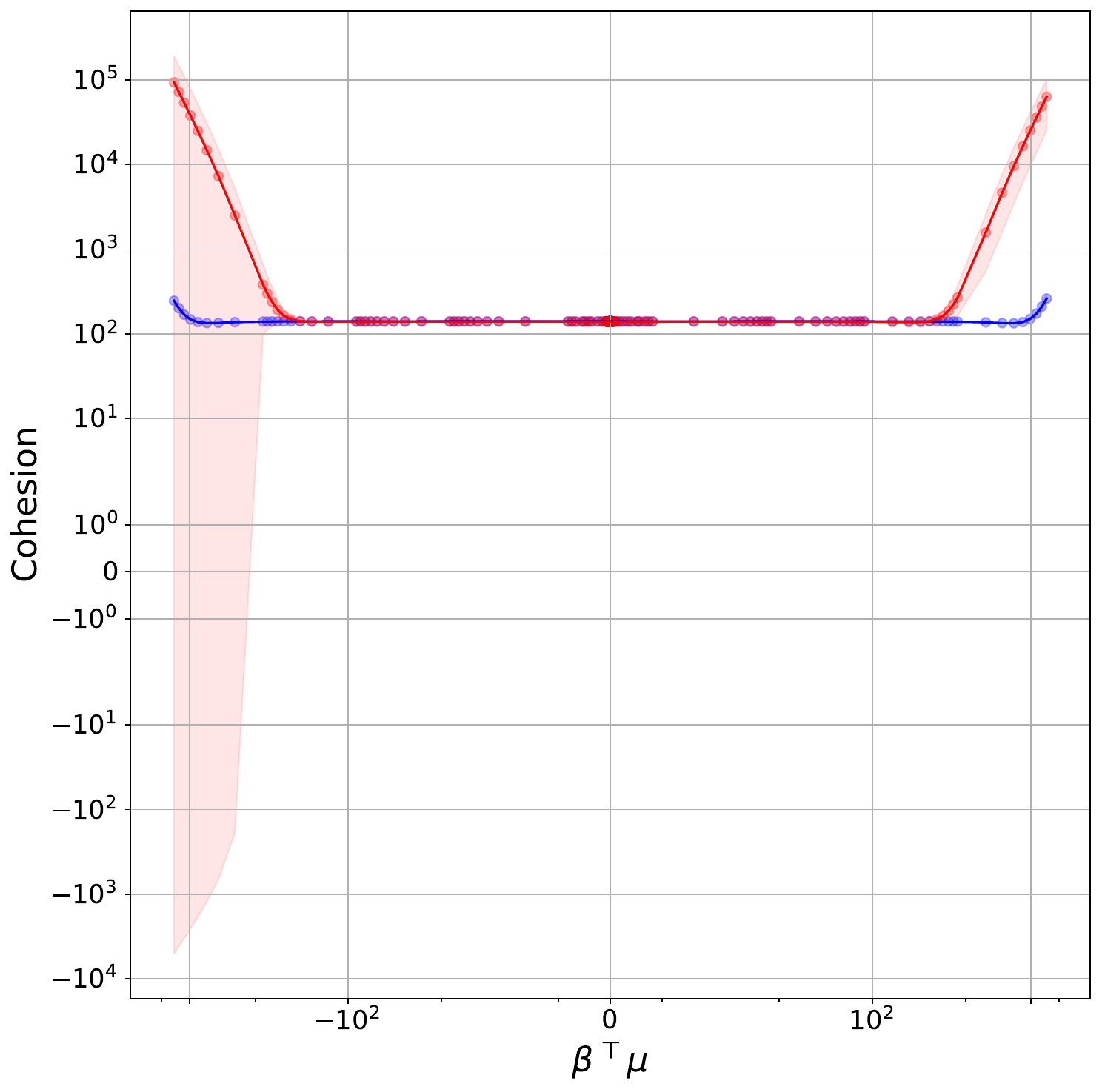}
        \caption*{Data 1, 4 Layer}
    \end{minipage}
    \begin{minipage}{0.32\textwidth}
        \centering
        \includegraphics[width=\textwidth]{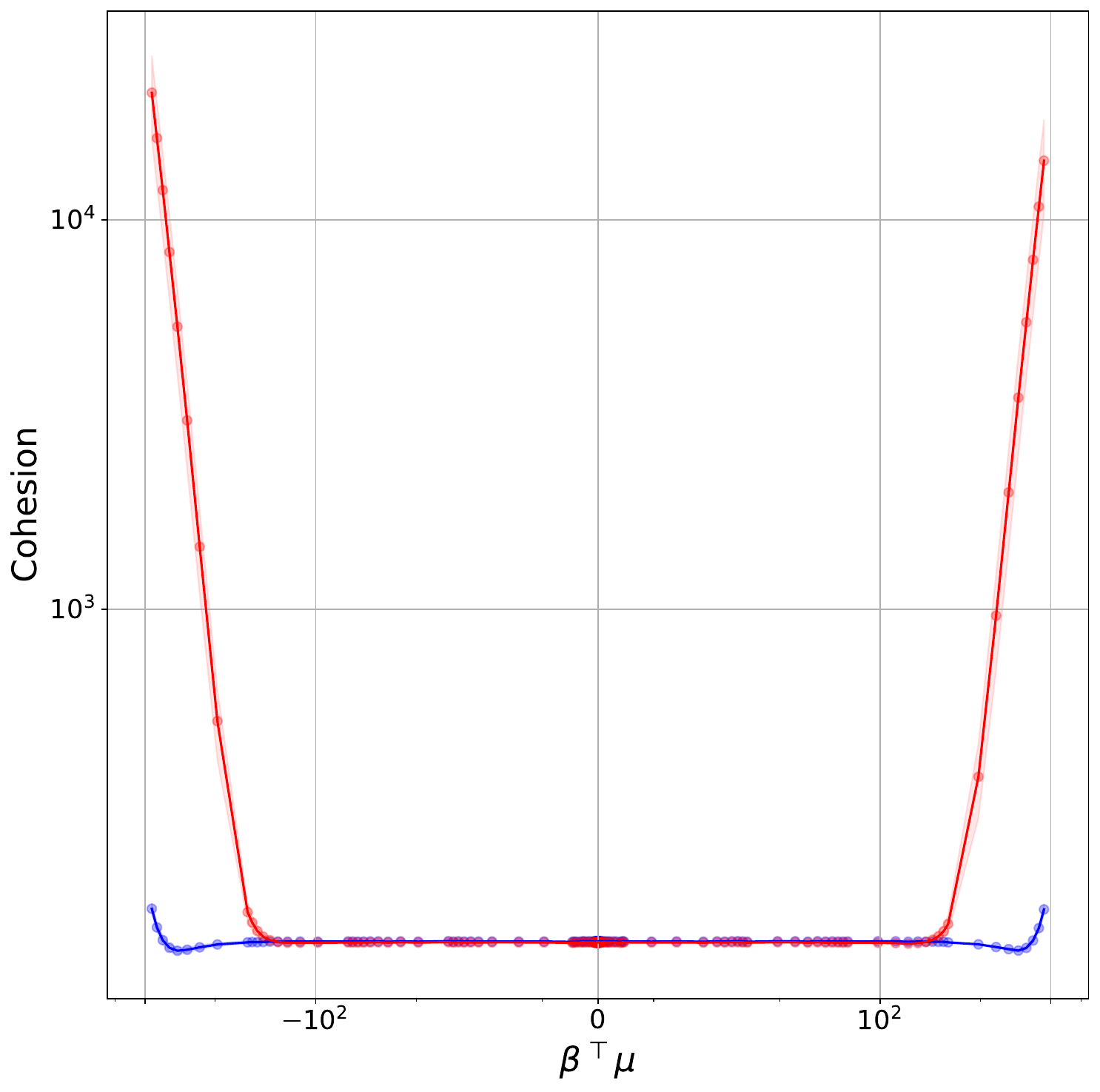}
        \caption*{Data 2, 4 Layer}
    \end{minipage}
    \begin{minipage}{0.32\textwidth}
        \centering
        \includegraphics[width=\textwidth]{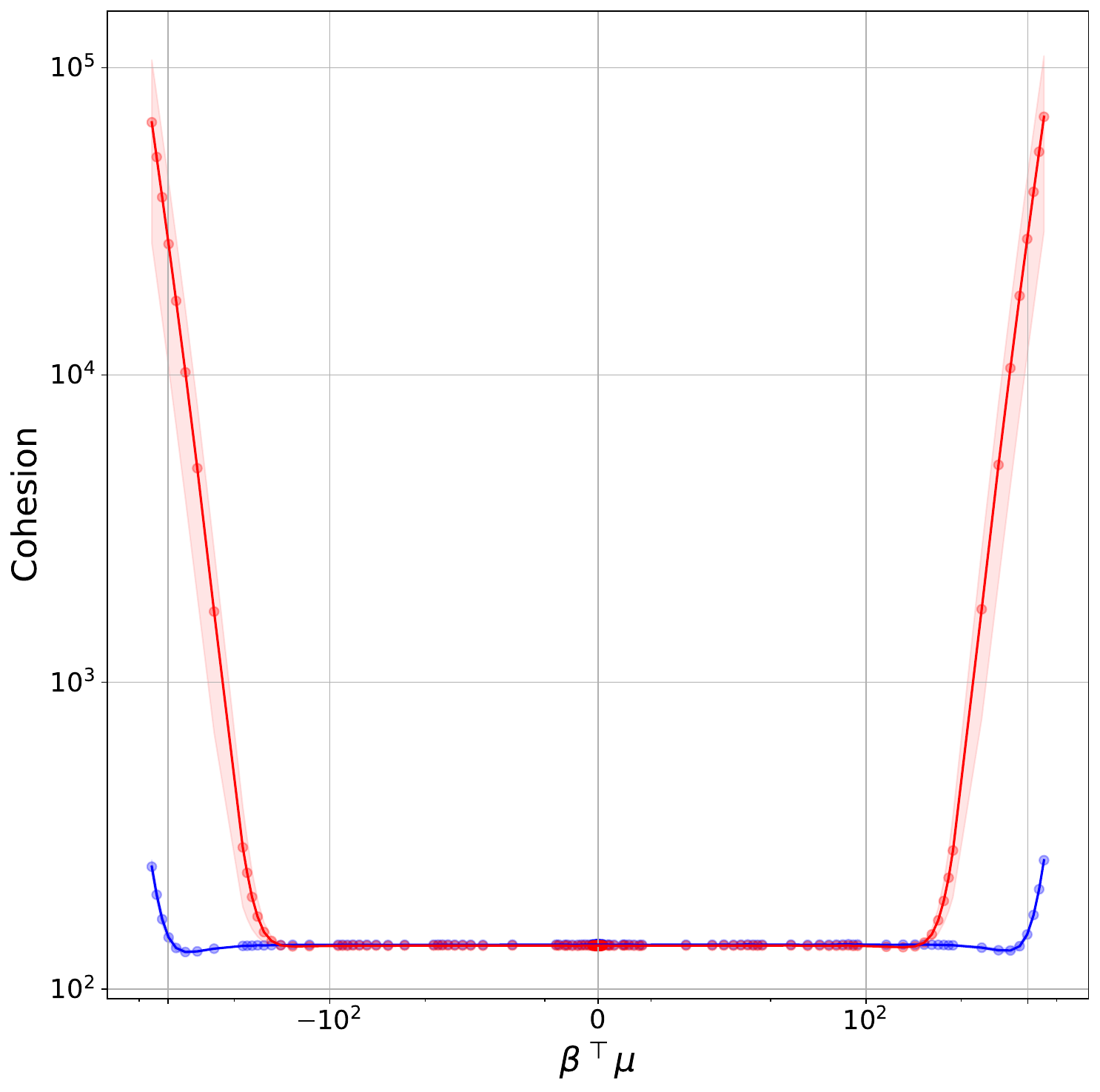}
        \caption*{Data 3, 4 Layer}
    \end{minipage}
    \vspace{0.2cm}
    \begin{minipage}{0.32\textwidth}
        \centering
        \includegraphics[width=\textwidth]{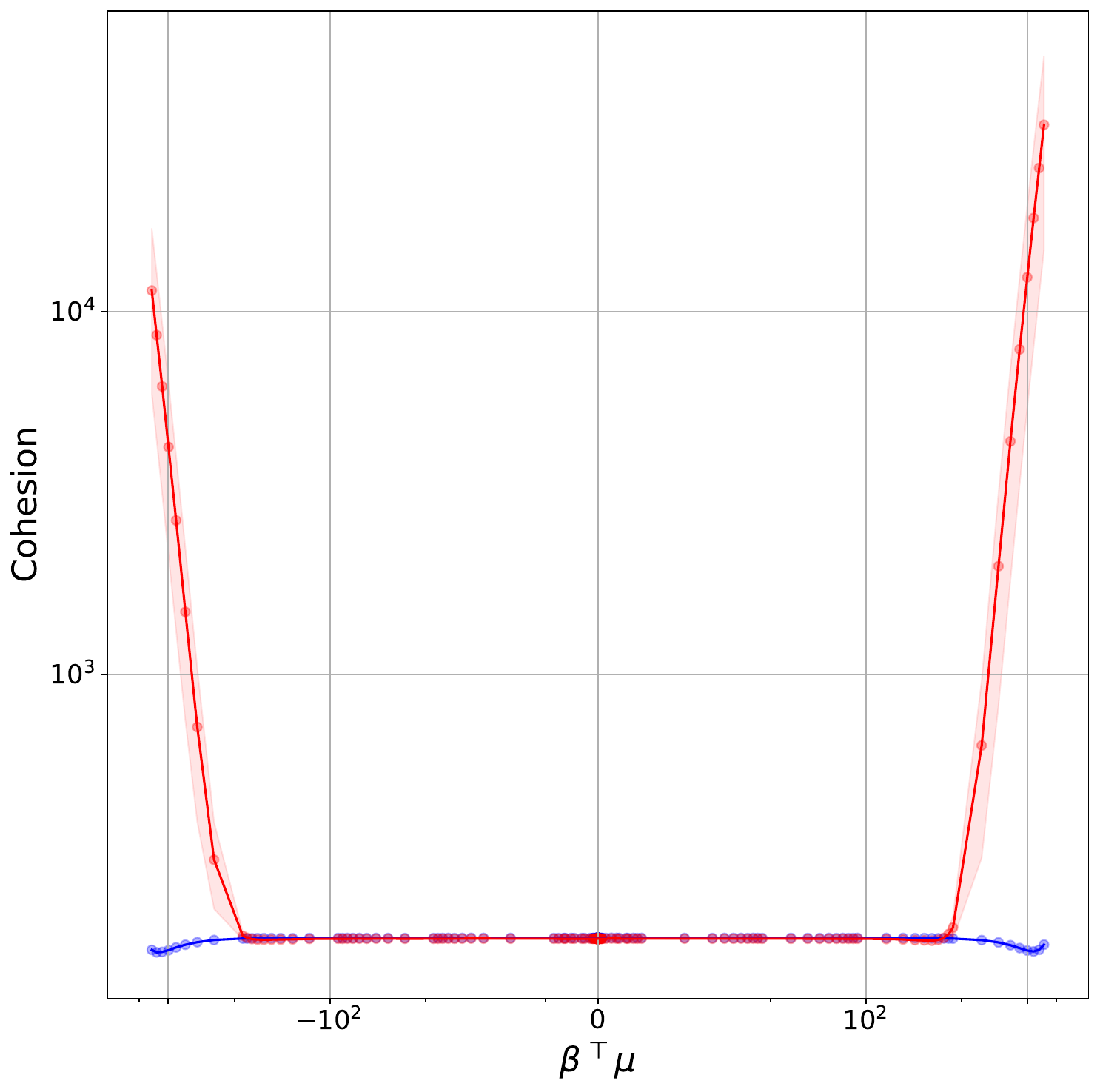}
        \caption*{Data 1, 5 Layer}
    \end{minipage}
    \begin{minipage}{0.32\textwidth}
        \centering
        \includegraphics[width=\textwidth]{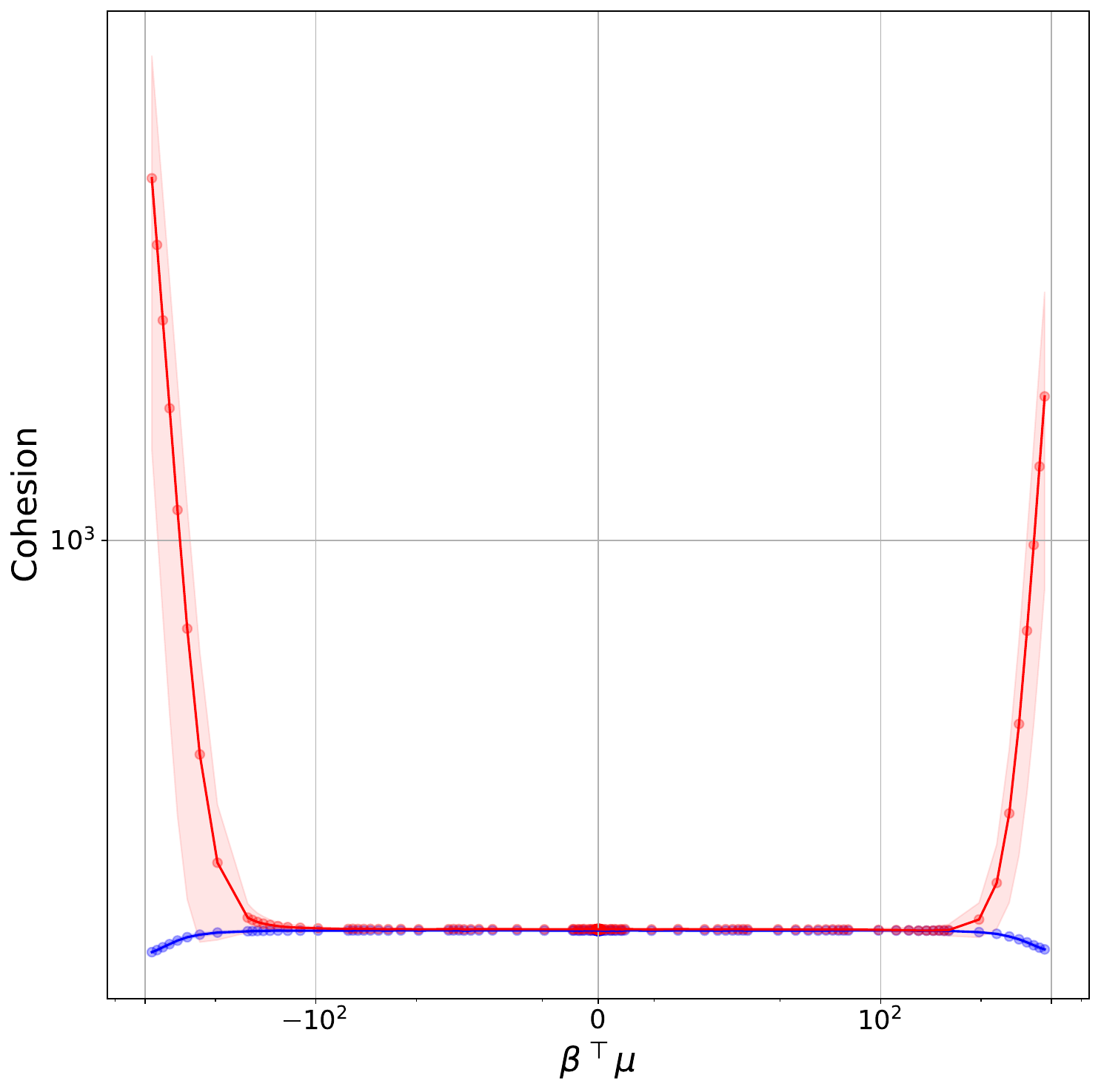}
        \caption*{Data 2, 5 Layer}
    \end{minipage}
    \begin{minipage}{0.32\textwidth}
        \centering
        \includegraphics[width=\textwidth]{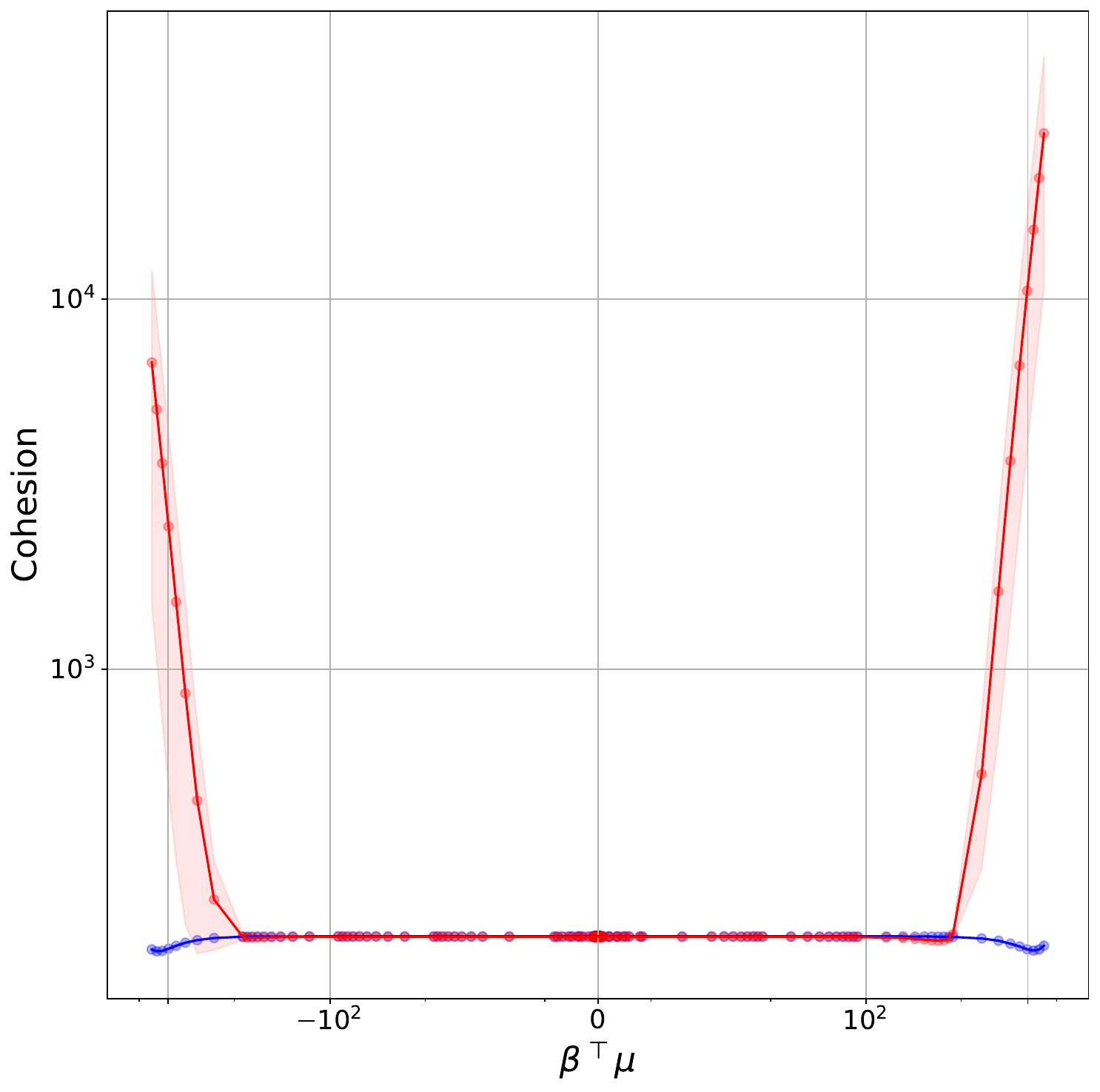}
        \caption*{Data 3, 5 Layer}
    \end{minipage}
    \caption{Evolution of \textit{Cohesion} in a multi-layer network (4, 5) over single steps: as training progresses, \textit{Cohesion} gradually strengthens.}
    \label{fig:multilayer_coh45}
\end{figure}

\begin{figure}[p!]
    \centering
    \begin{minipage}{0.32\textwidth}
        \centering
        \includegraphics[width=\textwidth]{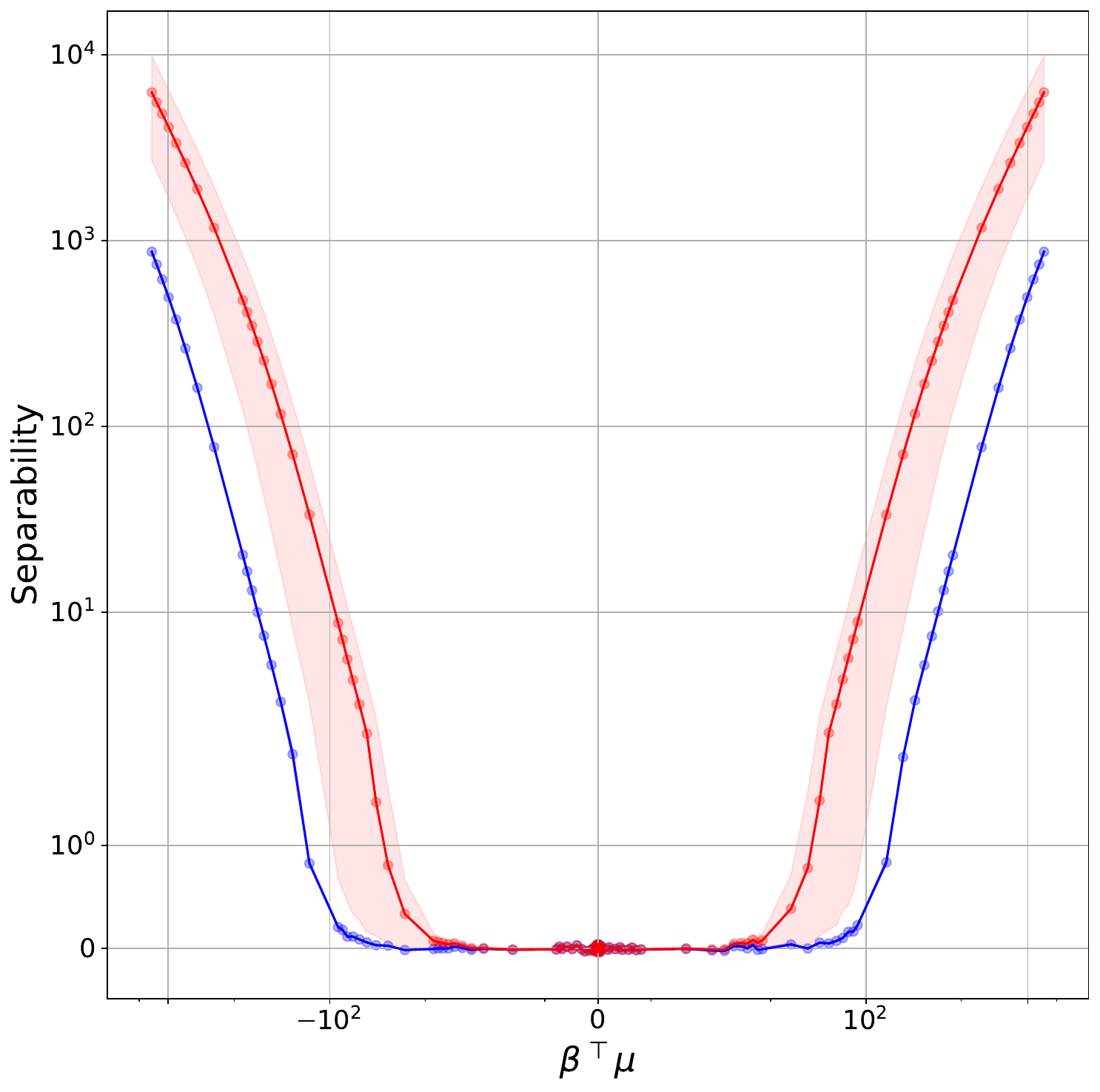}
        \caption*{Data 1, 2 Layer}
    \end{minipage}
    \begin{minipage}{0.32\textwidth}
        \centering
        \includegraphics[width=\textwidth]{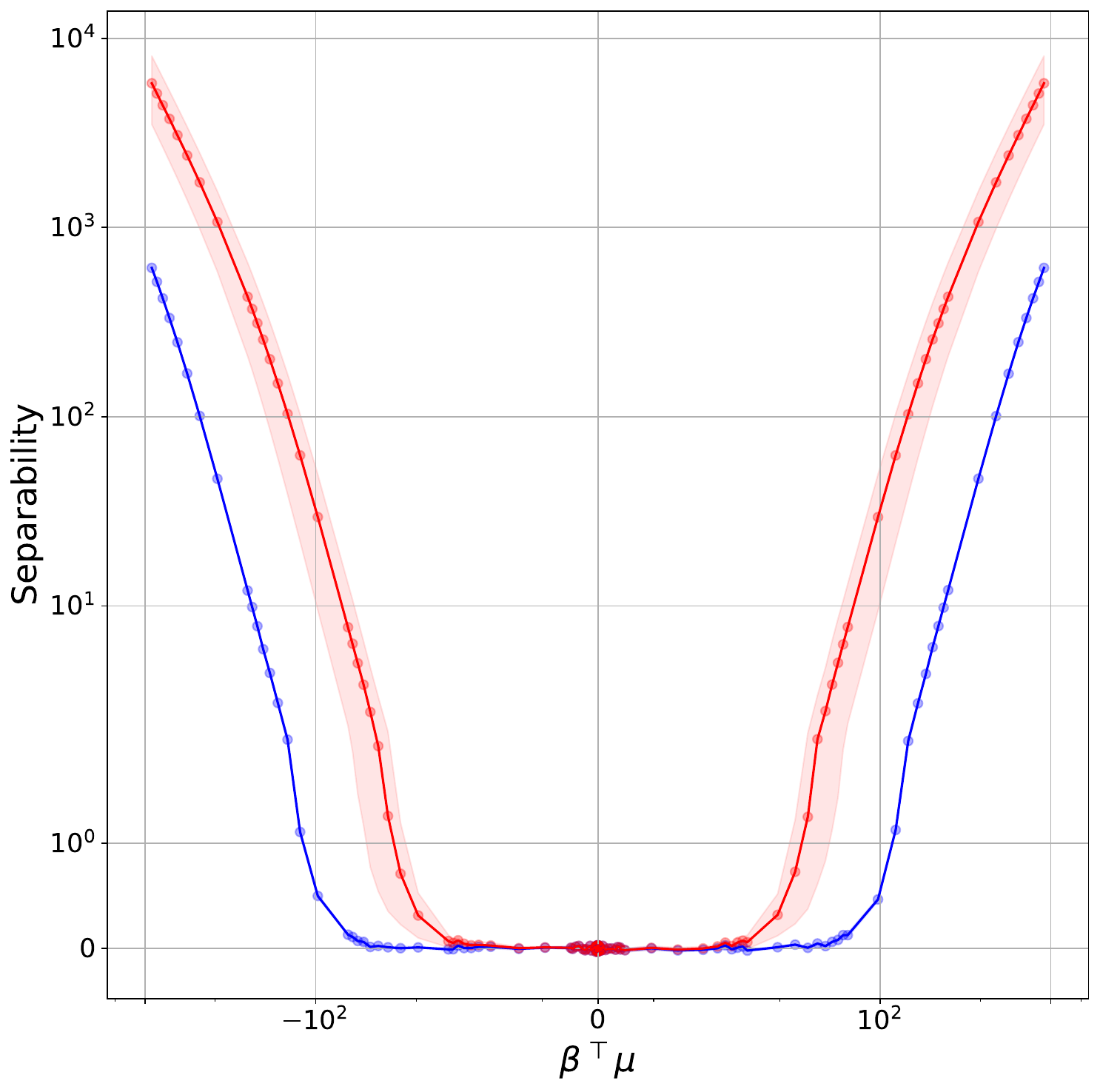}
        \caption*{Data 2, 2 Layer}
    \end{minipage}
    \begin{minipage}{0.32\textwidth}
        \centering
        \includegraphics[width=\textwidth]{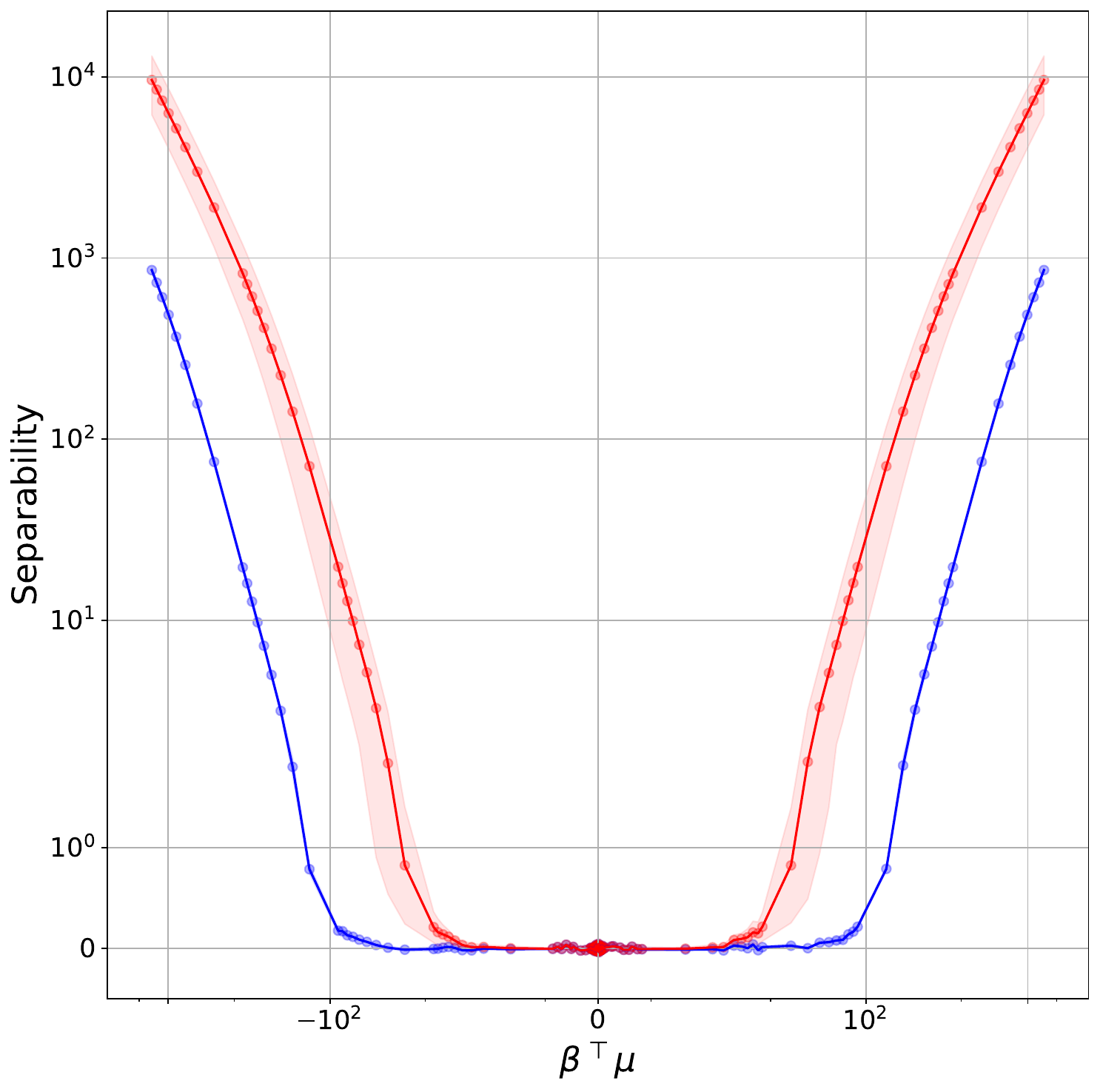}
        \caption*{Data 3, 2 Layer}
    \end{minipage}
    \vspace{0.2cm}
    \begin{minipage}{0.32\textwidth}
        \centering
        \includegraphics[width=\textwidth]{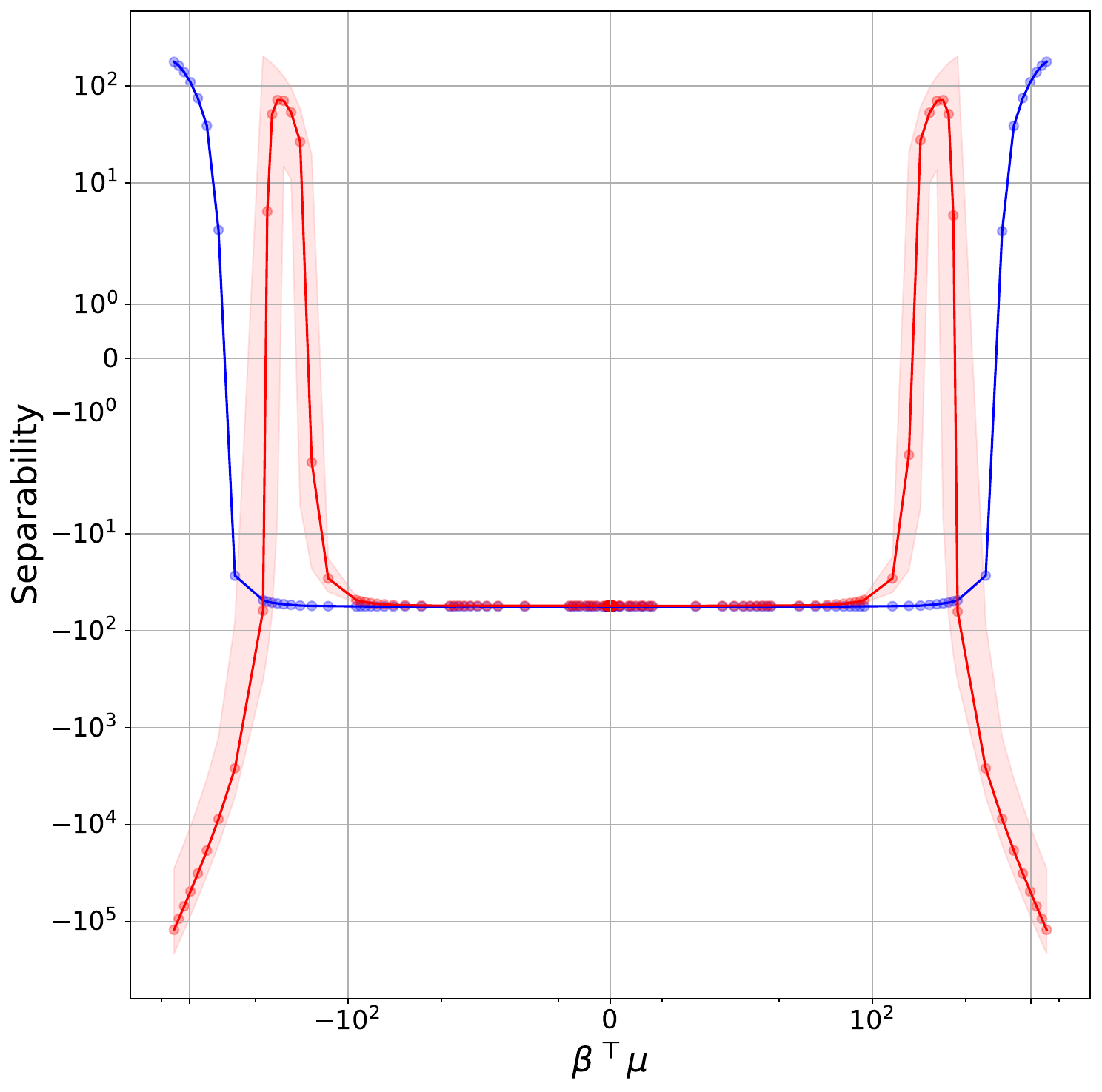}
        \caption*{Data 1, 3 Layer}
    \end{minipage}
    \begin{minipage}{0.32\textwidth}
        \centering
        \includegraphics[width=\textwidth]{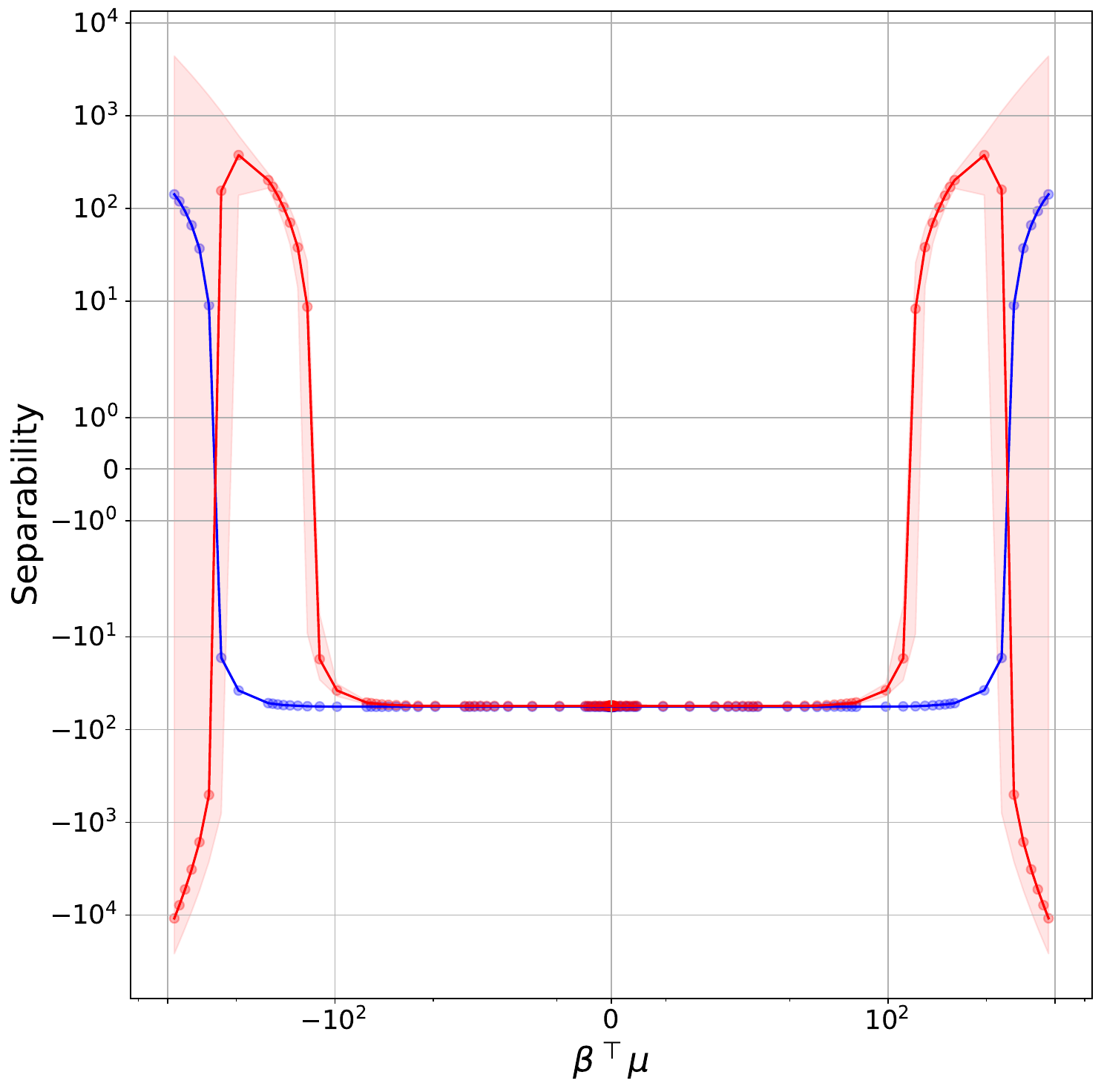}
        \caption*{Data 2, 3 Layer}
    \end{minipage}
    \begin{minipage}{0.32\textwidth}
        \centering
        \includegraphics[width=\textwidth]{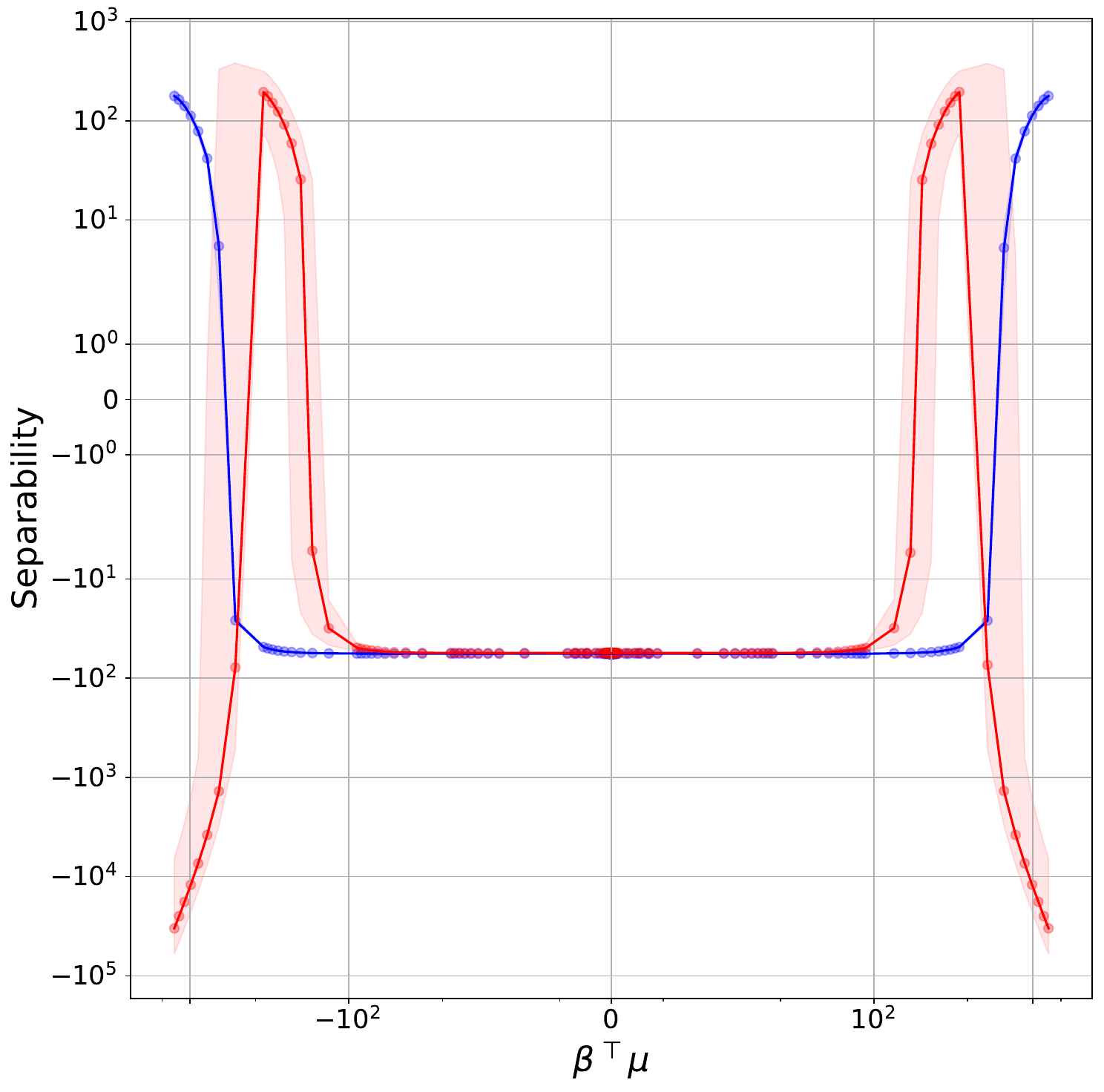}
        \caption*{Data 3, 3 Layer}
    \end{minipage}
        \caption{Evolution of \textit{Separability} in a multi-layer network (2, 3) over single steps: as training progresses, \textit{Separability} gradually strengthens. Exceptionally, for a deeper network, there are cases where \textit{Separability} decreases if the \textit{train-unseen similarity} is very high.}
    \label{fig:multilayer_sep23}
\end{figure}
\begin{figure}[p!]
    \centering
    \begin{minipage}{0.32\textwidth}
        \centering
        \includegraphics[width=\textwidth]{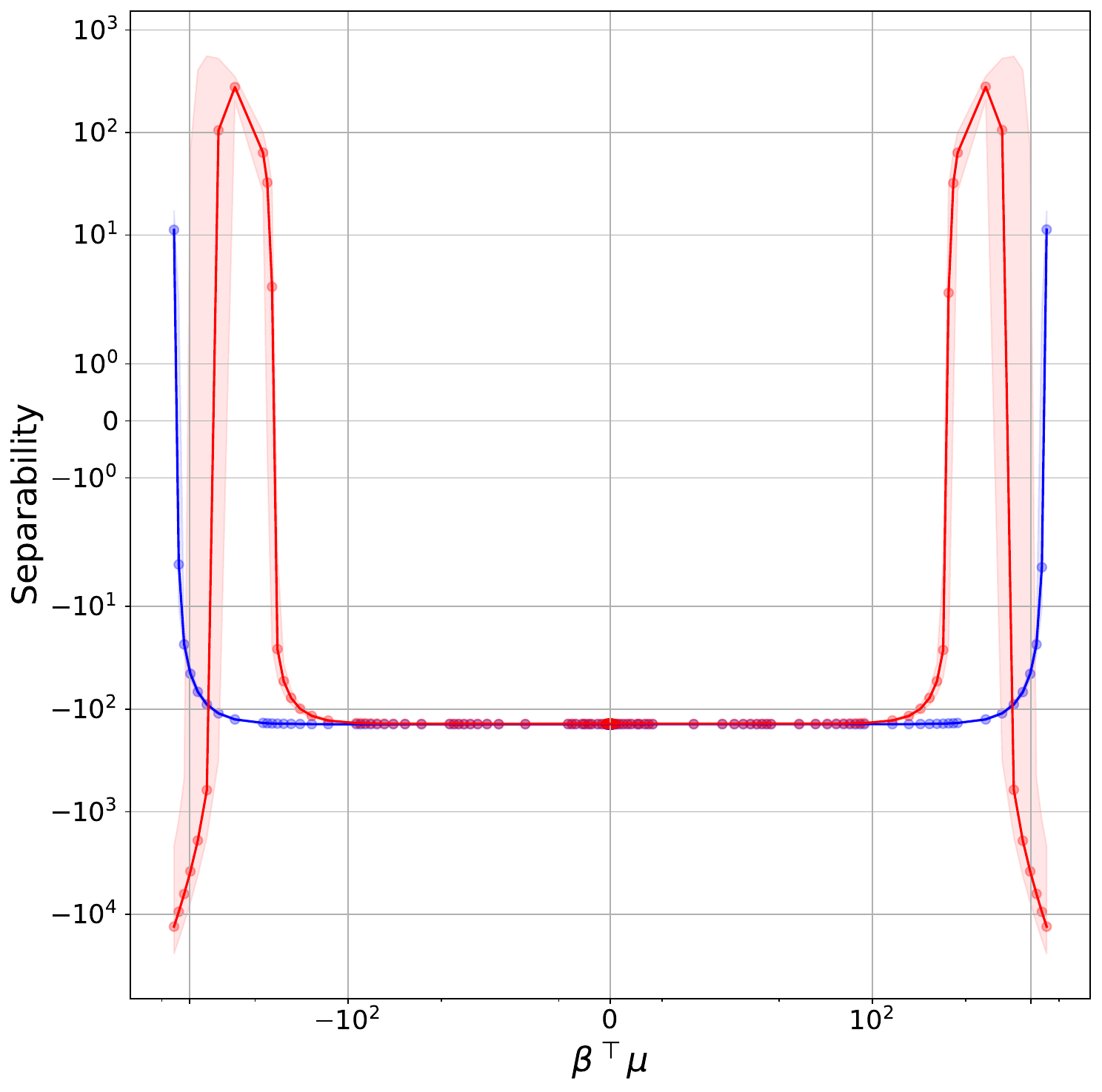}
        \caption*{Data 1, 4 Layer}
    \end{minipage}
    \begin{minipage}{0.32\textwidth}
        \centering
        \includegraphics[width=\textwidth]{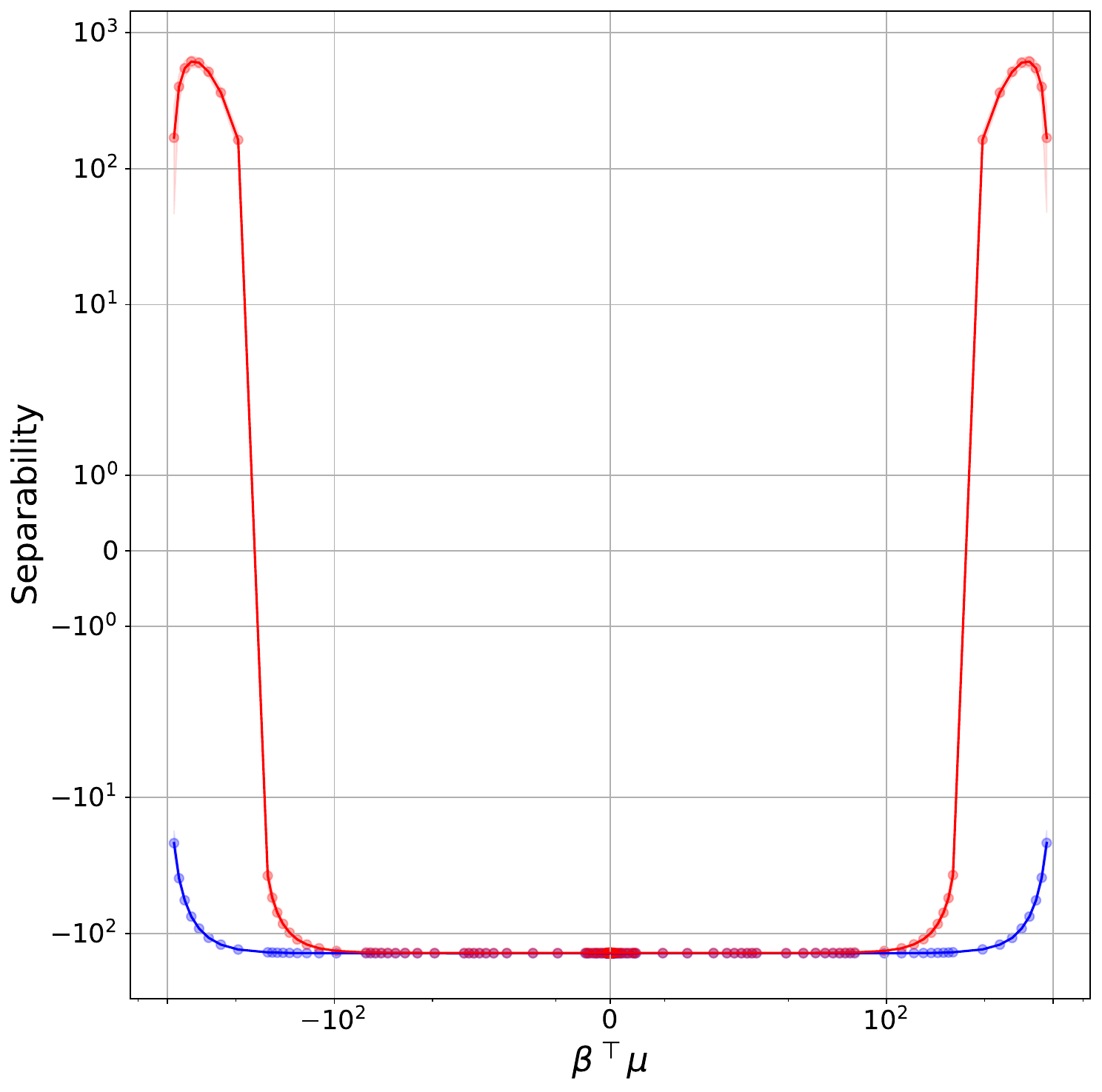}
        \caption*{Data 2, 4 Layer}
    \end{minipage}
    \begin{minipage}{0.32\textwidth}
        \centering
        \includegraphics[width=\textwidth]{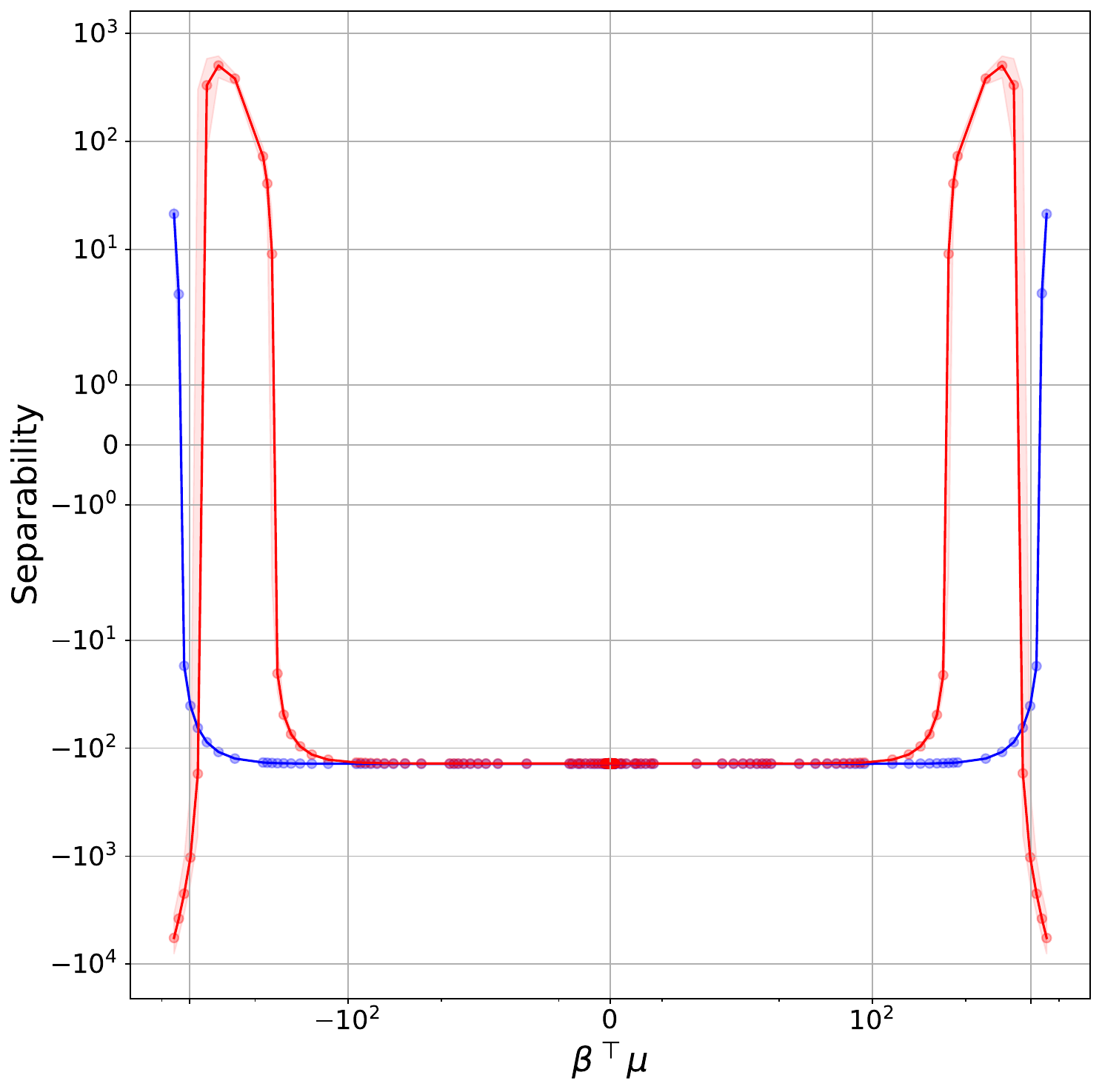}
        \caption*{Data 3, 4 Layer}
    \end{minipage}
    \vspace{0.2cm}
    \begin{minipage}{0.32\textwidth}
        \centering
        \includegraphics[width=\textwidth]{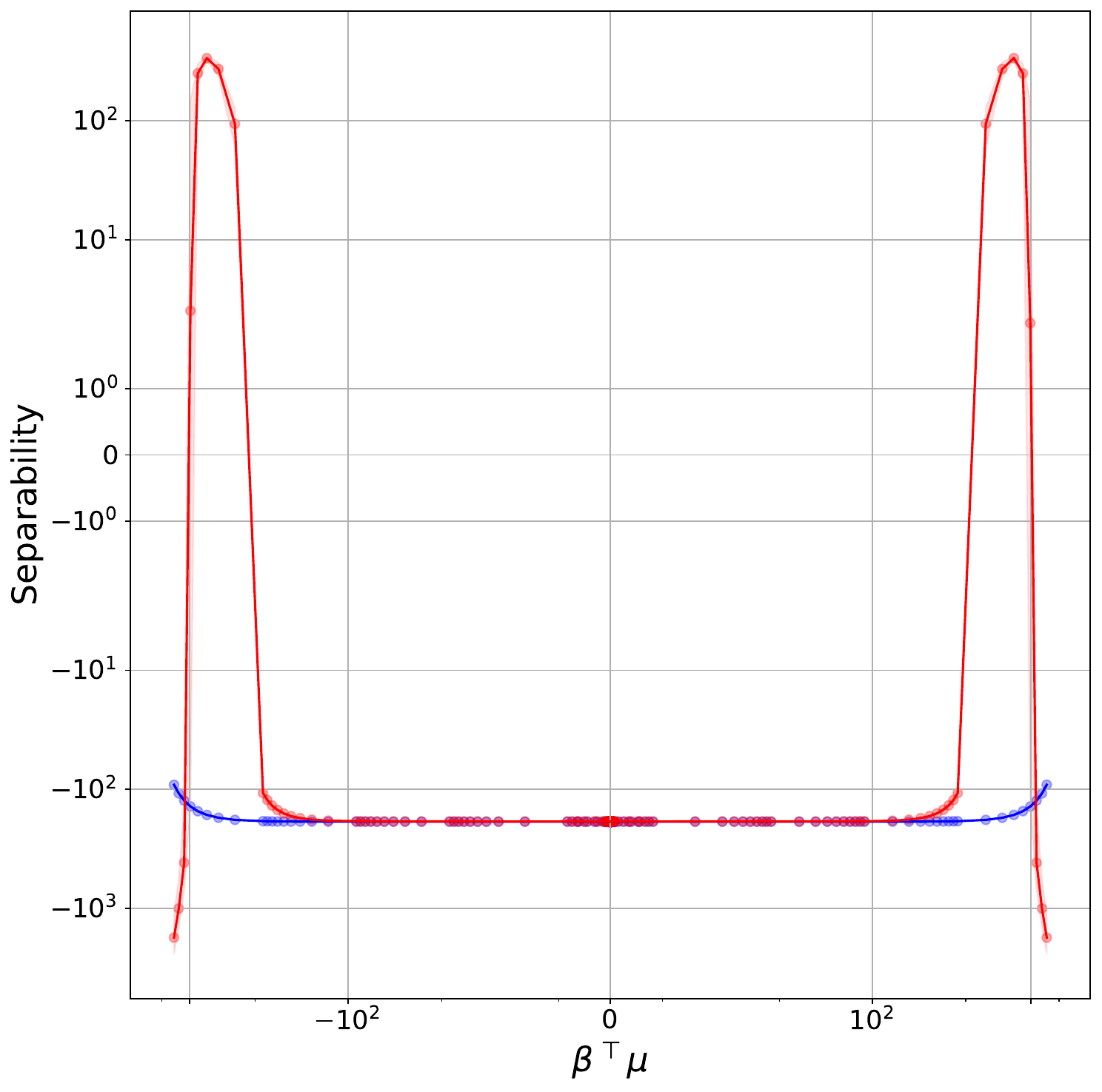}
        \caption*{Data 1, 5 Layer}
    \end{minipage}
    \begin{minipage}{0.32\textwidth}
        \centering
        \includegraphics[width=\textwidth]{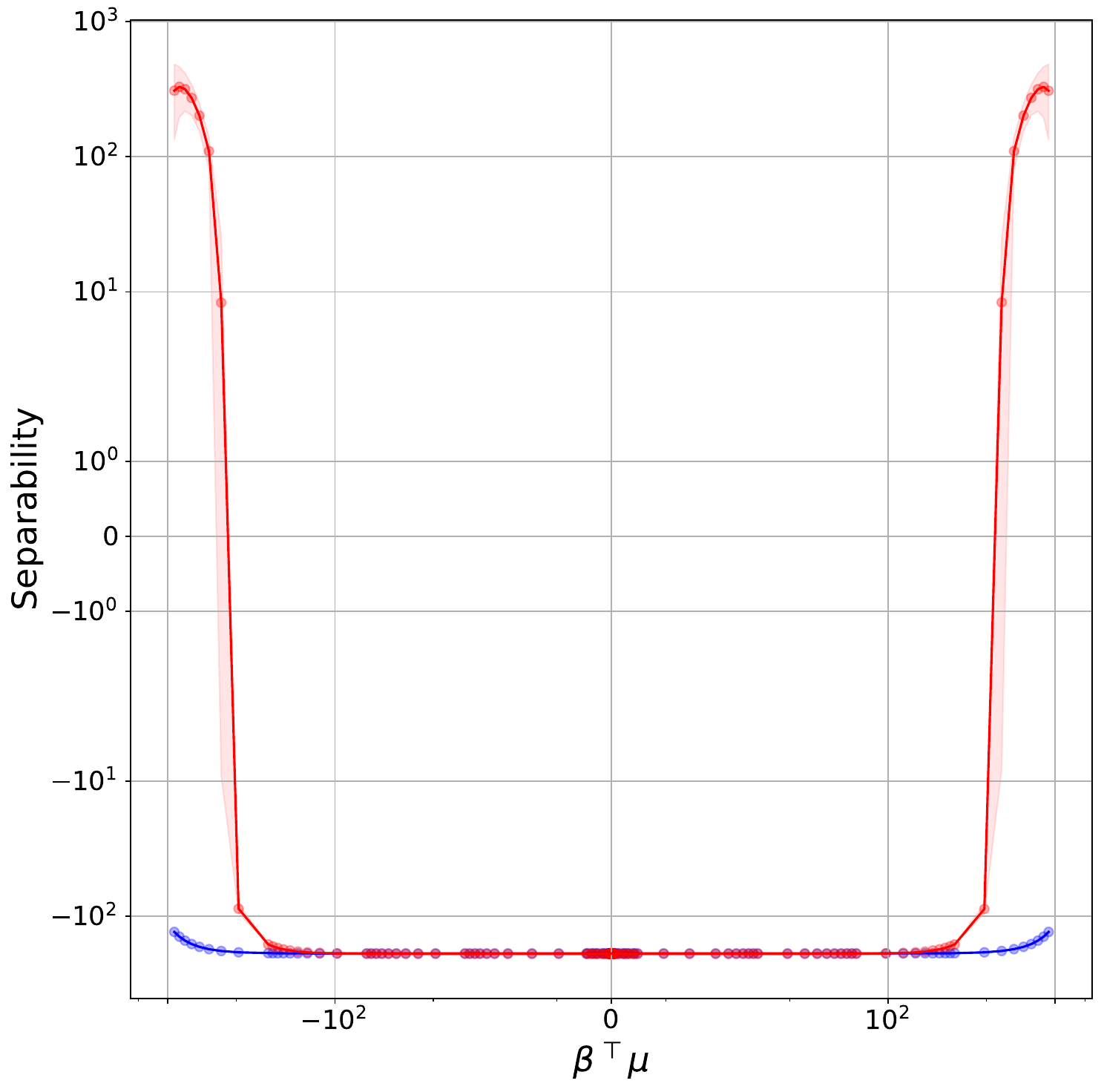}
        \caption*{Data 2, 5 Layer}
    \end{minipage}
    \begin{minipage}{0.32\textwidth}
        \centering
        \includegraphics[width=\textwidth]{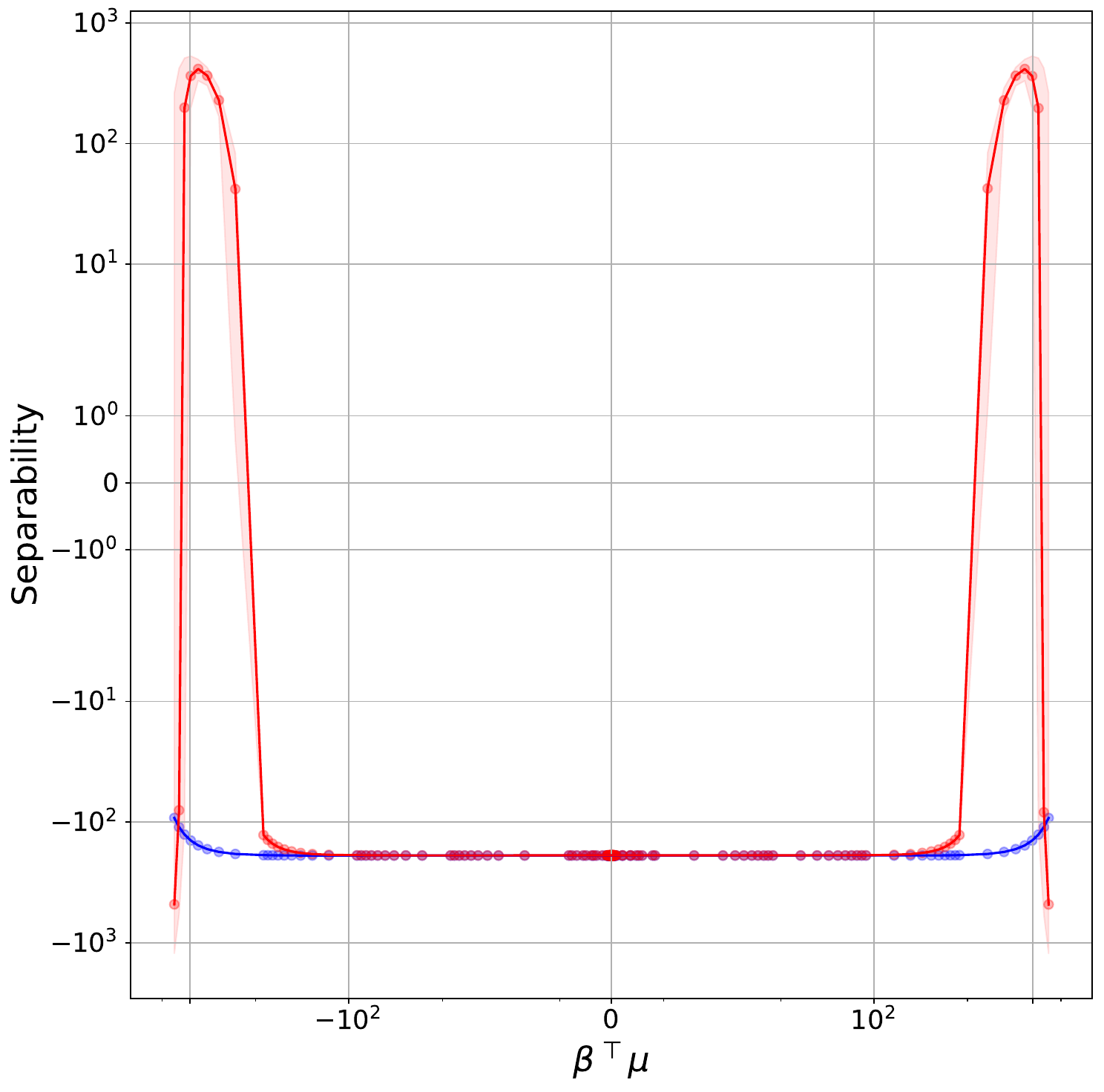}
        \caption*{Data 3, 5 Layer}
    \end{minipage}
    \caption{Evolution of \textit{Separability} in a multi-layer network (4, 5) over single steps: as training progresses, \textit{Separability} gradually strengthens. Exceptionally, for a deeper network, there are cases where \textit{Separability} decreases if the \textit{train-unseen similarity} is very high.}
    \label{fig:multilayer_sep45}
\end{figure}

\clearpage

\section{Original data and Alternative Visualization of Multi-class analysis}
\label{origi_multi_analysis}

\begin{figure}[h!]
	\centering
	\begin{minipage}{0.4\textwidth}
		\centering
		\includegraphics[width=\textwidth]{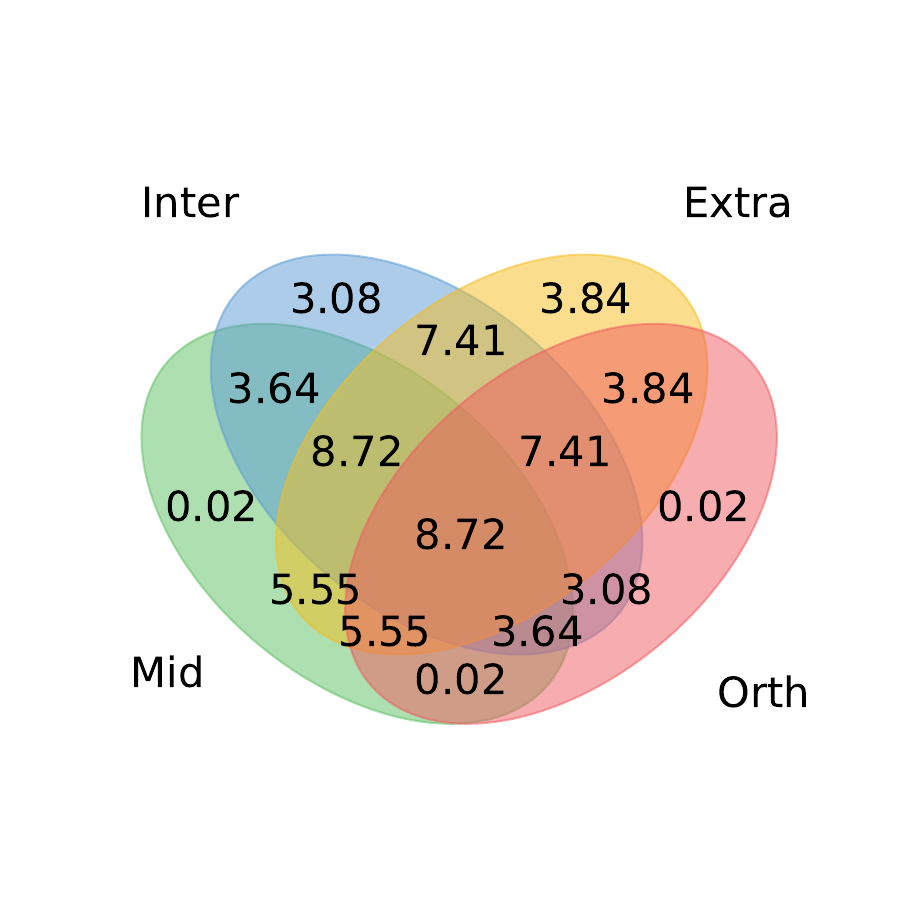}
		\caption*{(a) $F_L$}
	\end{minipage}
	\begin{minipage}{0.4\textwidth}
		\centering
		\includegraphics[width=\textwidth]{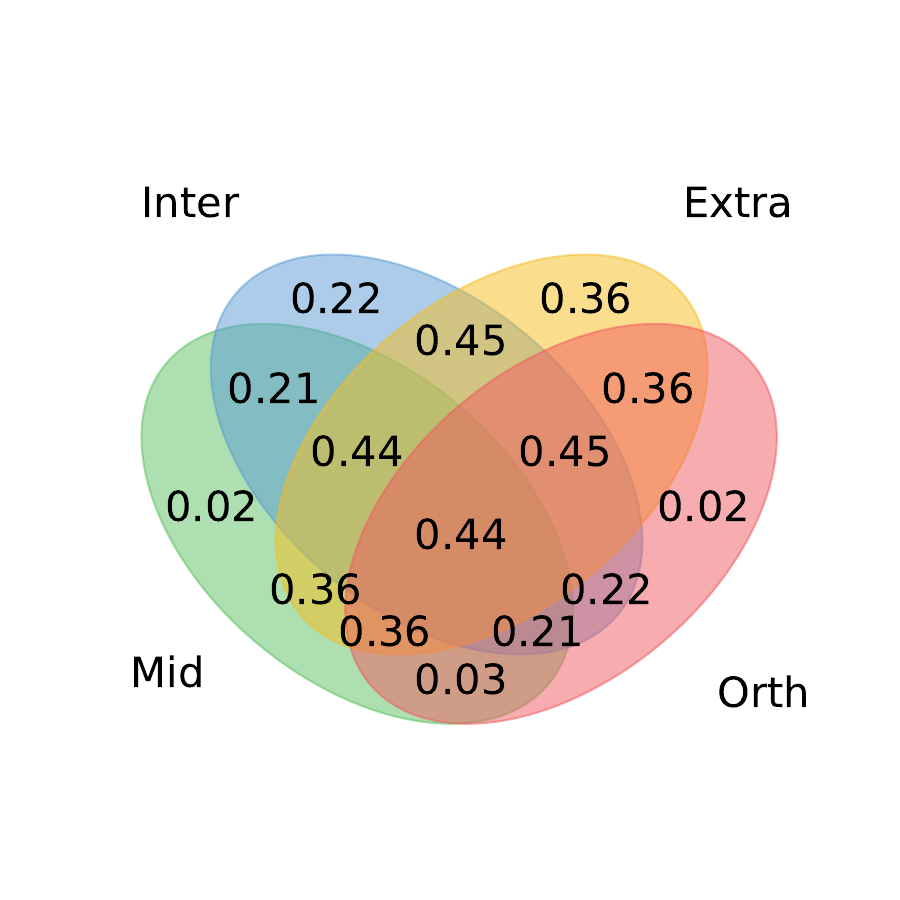}
		\caption*{(b) $F$}
	\end{minipage}
	\vspace{-0.5em}
	\begin{minipage}{0.4\textwidth}
		\centering
		\includegraphics[width=\textwidth]{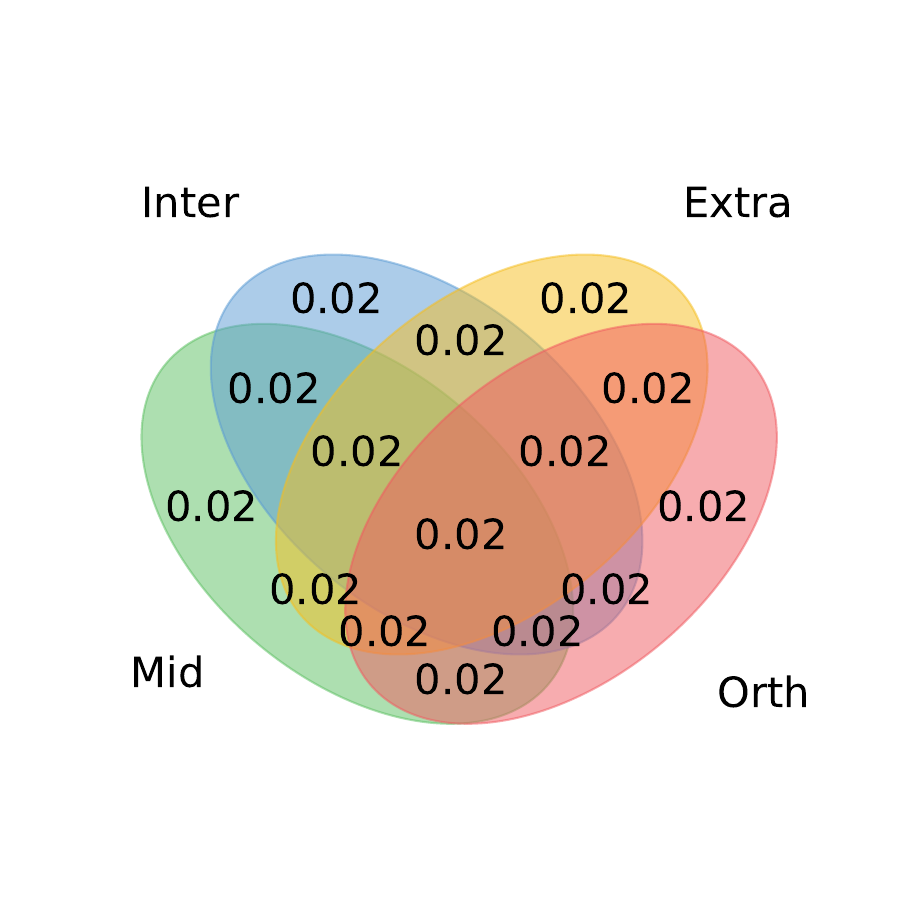}
		\caption*{(c) $F_{0,L}$}
	\end{minipage}
	\begin{minipage}{0.4\textwidth}
		\centering
		\includegraphics[width=\textwidth]{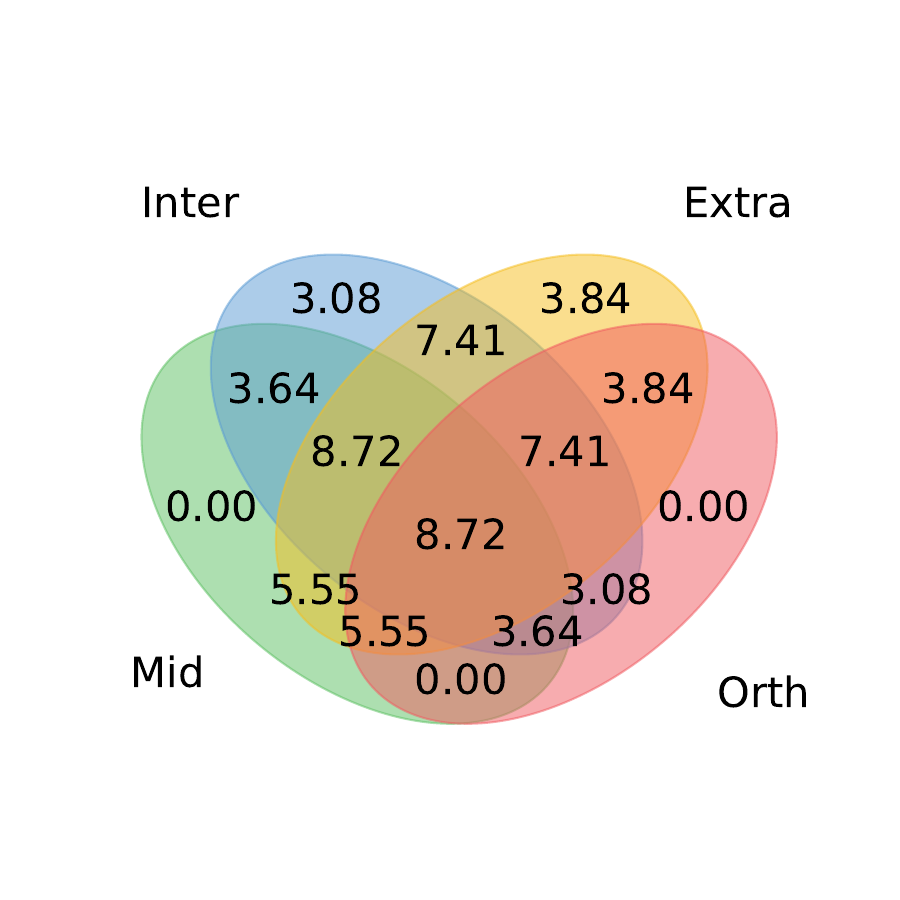}
		\caption*{(d) $s_L$}
	\end{minipage}
	\caption{
            Slope measurements summarized in the Venn diagram. Each intersection represents training with the corresponding combination of $\beta_i$ directions.
	}
	\label{fig_mcls_venn}
\end{figure}

\begin{figure}[p!]
    \centering
    \begin{minipage}{0.6\textwidth}
        \centering
        \includegraphics[width=\textwidth]{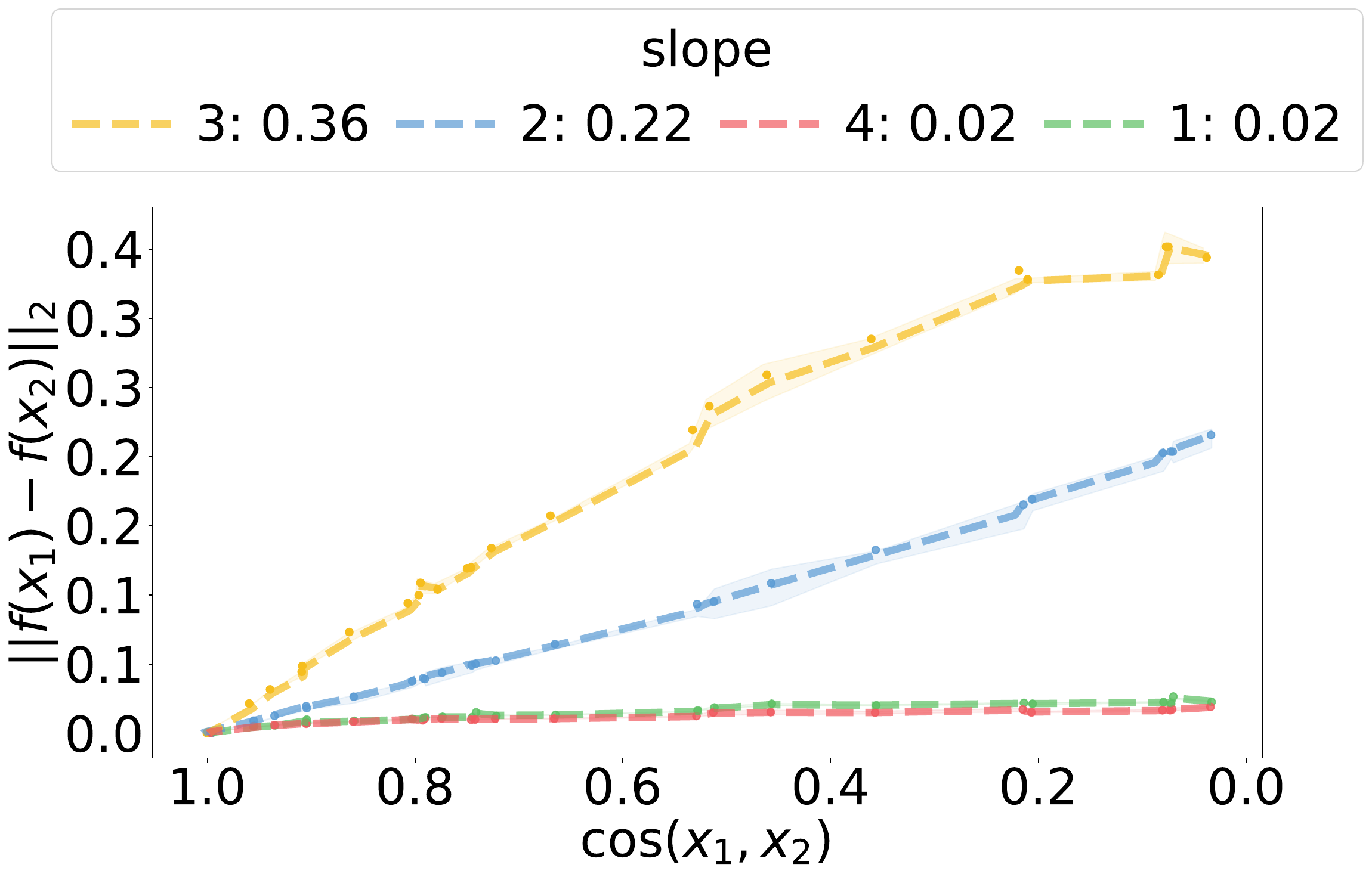}
        \caption*{Two-Layer Network with one $\beta$ direction}
    \end{minipage}
    \begin{minipage}{0.6\textwidth}
        \centering
        \includegraphics[width=\textwidth]{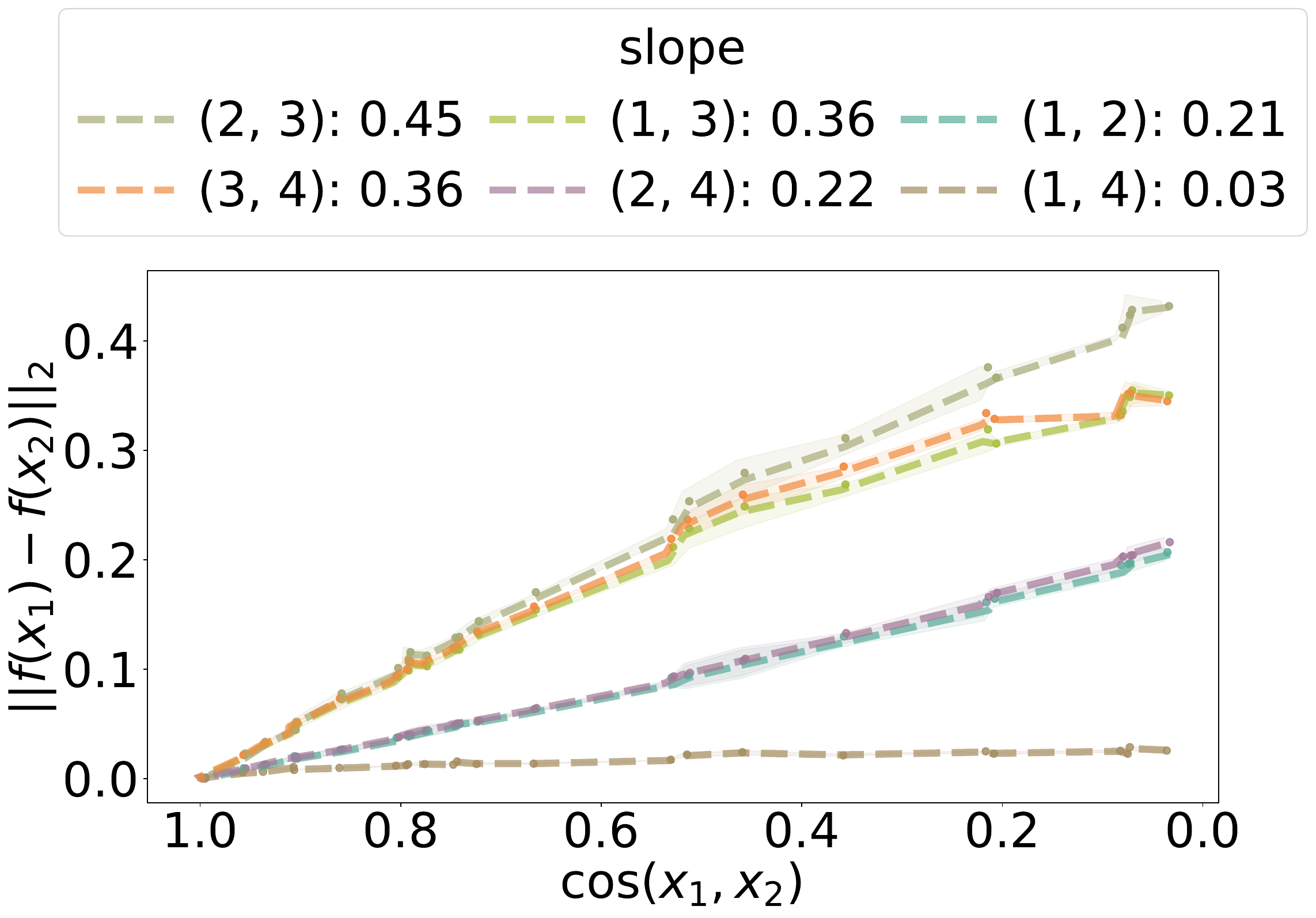}
        \caption*{Two-Layer Network with two $\beta$ directions}
    \end{minipage}
    \hfill
    \begin{minipage}{0.7\textwidth}
        \centering
        \includegraphics[width=\textwidth]{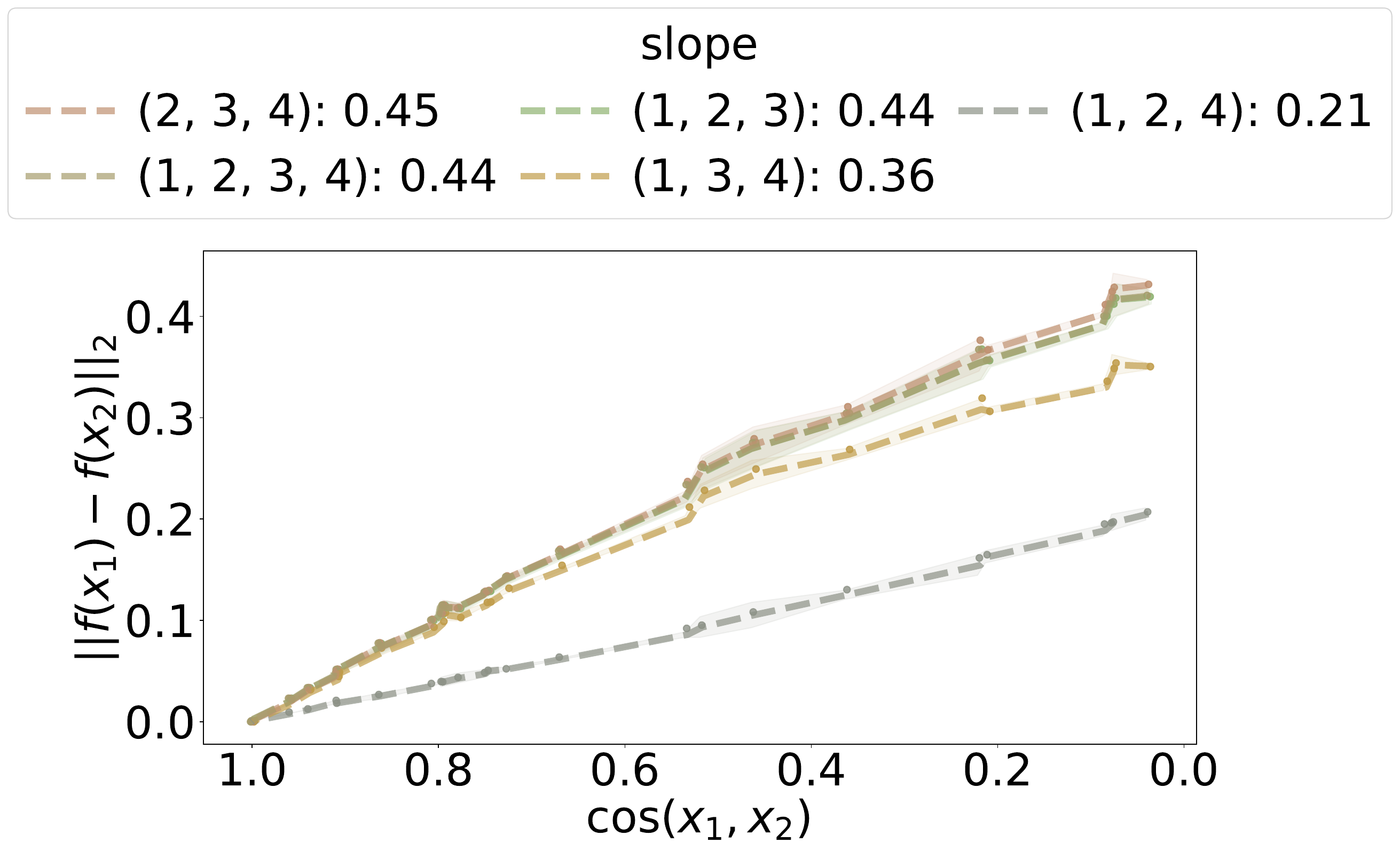}
        \caption*{Two-Layer Network with multi $\beta$ directions}
    \end{minipage}
     \caption{Experiments for $\beta_i$ combinations. We vary angle between $x_1, x_2$ and measure $L_2$ distance of two-layer network feature $F$. Scaled y-axis by dividing by $10^{-2}\sqrt \ppN$.}
    \label{fig_app_extra_mcls_theory_real}
\end{figure}

\begin{figure}[p!]
    \centering
\begin{minipage}{0.6\textwidth}
        \centering
        \includegraphics[width=\textwidth]{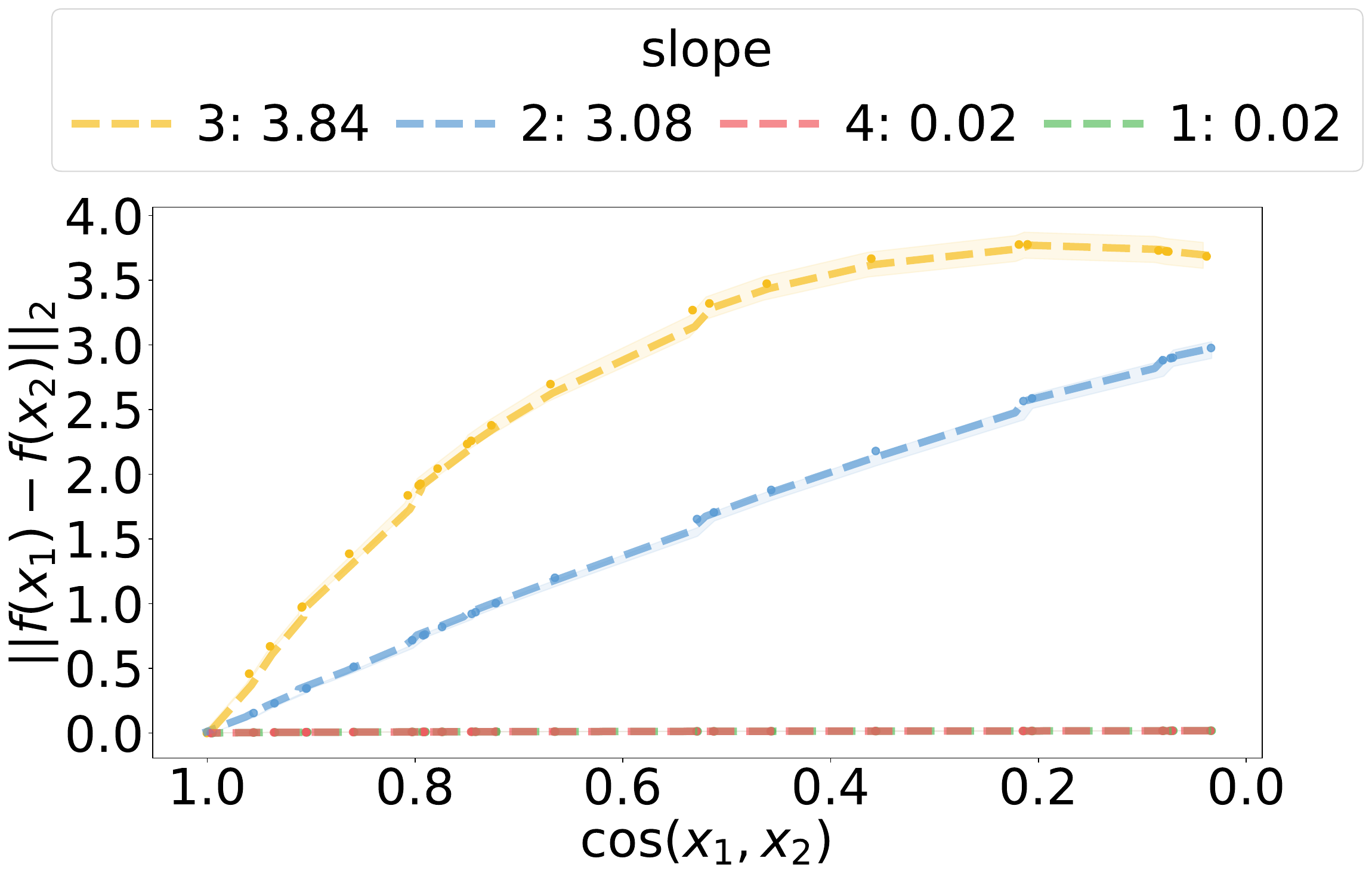}
        \caption*{Theory estimation with one $\beta$ direction}
    \end{minipage}
    \begin{minipage}{0.6\textwidth}
        \centering
        \includegraphics[width=\textwidth]{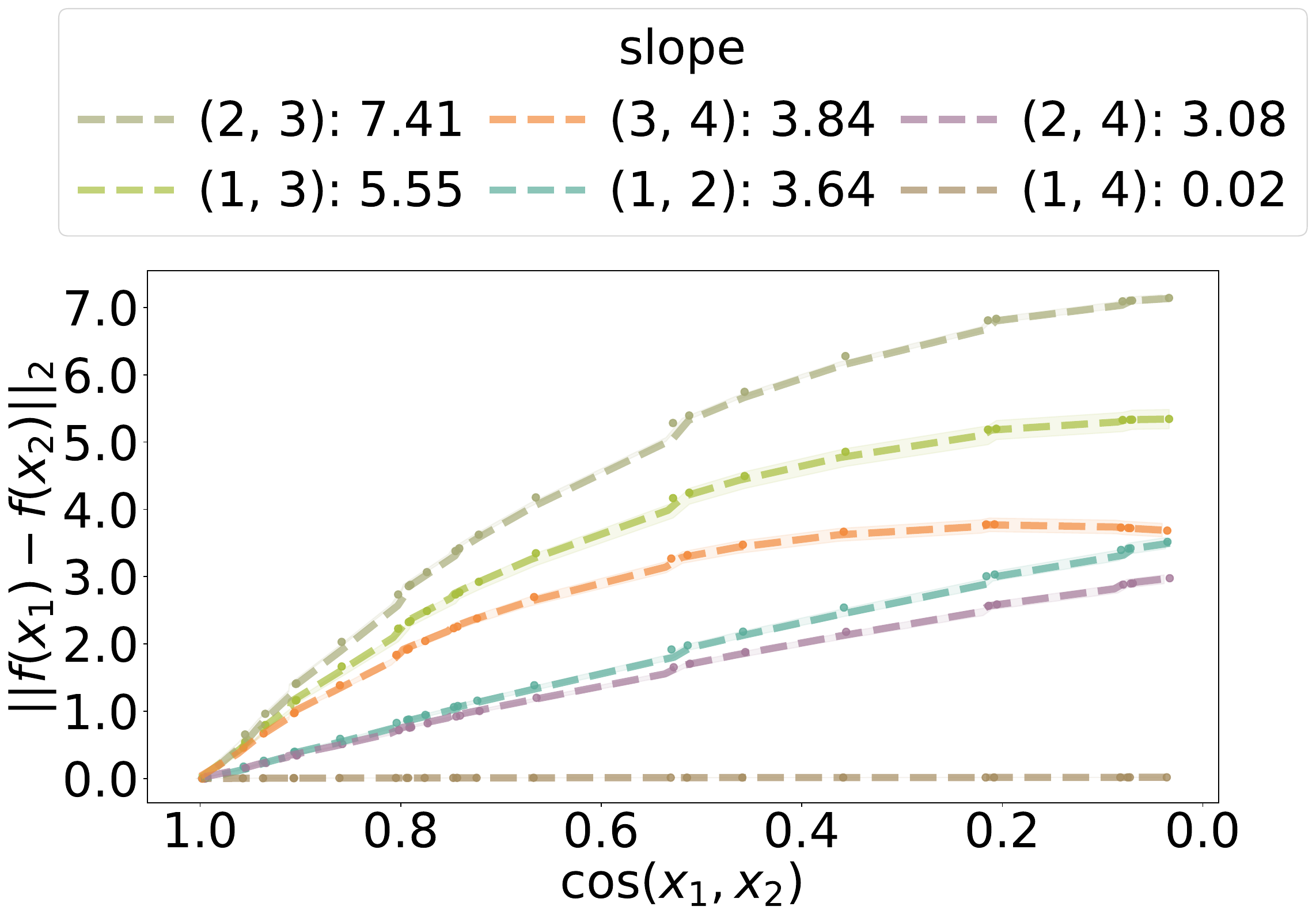}
        \caption*{Theory estimation with two $\beta$ directions}
    \end{minipage}
    \hfill
    \begin{minipage}{0.7\textwidth}
        \centering
        \includegraphics[width=\textwidth]{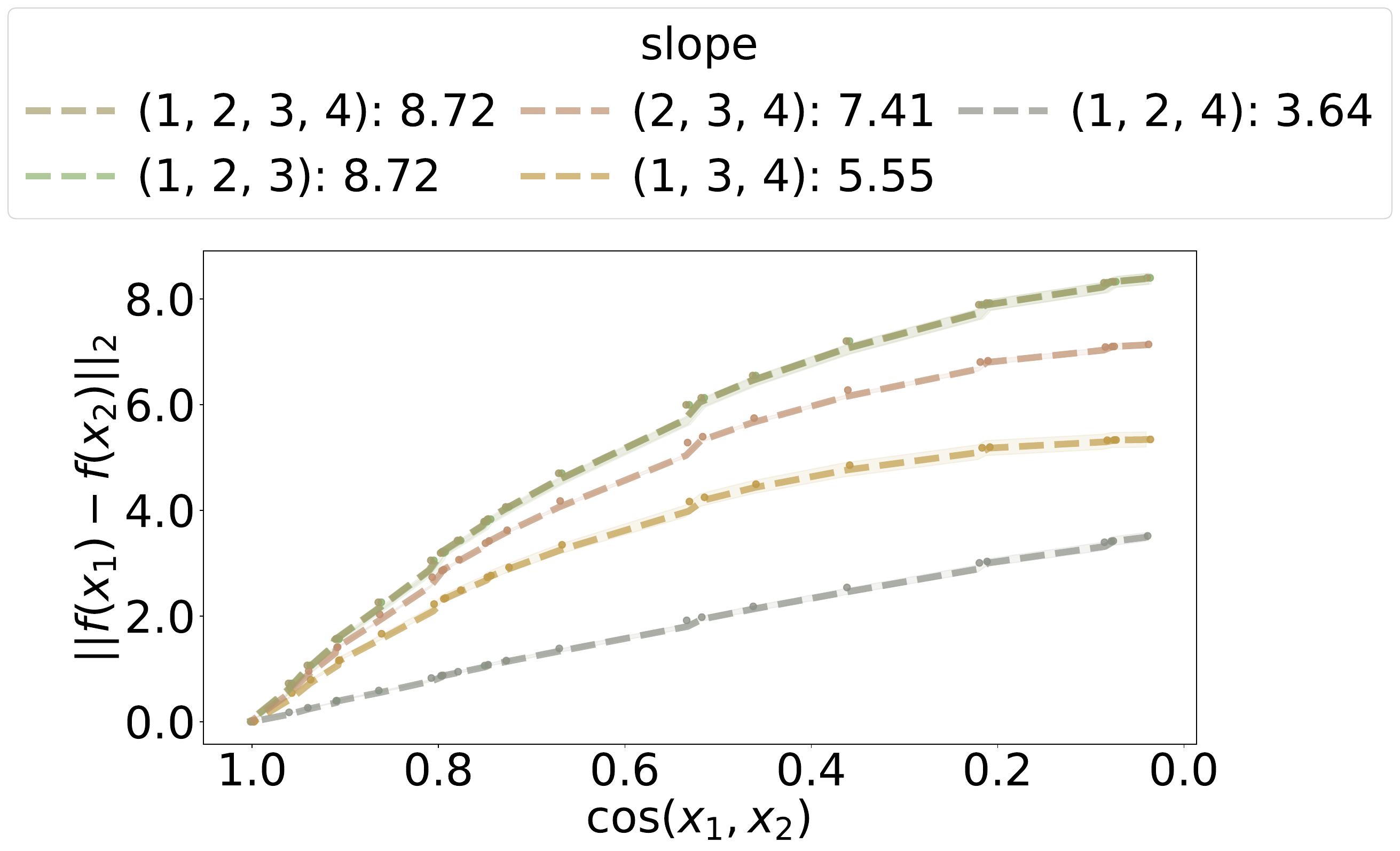}
        \caption*{Theory estimation with multi $\beta$ directions}
    \end{minipage}

     \caption{Experiments for $\beta_i$ combinations. We vary angle between $x_1, x_2$ and measure $L_2$ distance of approximated feature $F_L$. Scaled y-axis by dividing by $10^{-2}\sqrt \ppN$.}
    \label{fig_app_extra_mcls_theory_theory}
\end{figure}

\begin{figure}[p!]
    \centering
\begin{minipage}{0.6\textwidth}
        \centering
        \includegraphics[width=\textwidth]{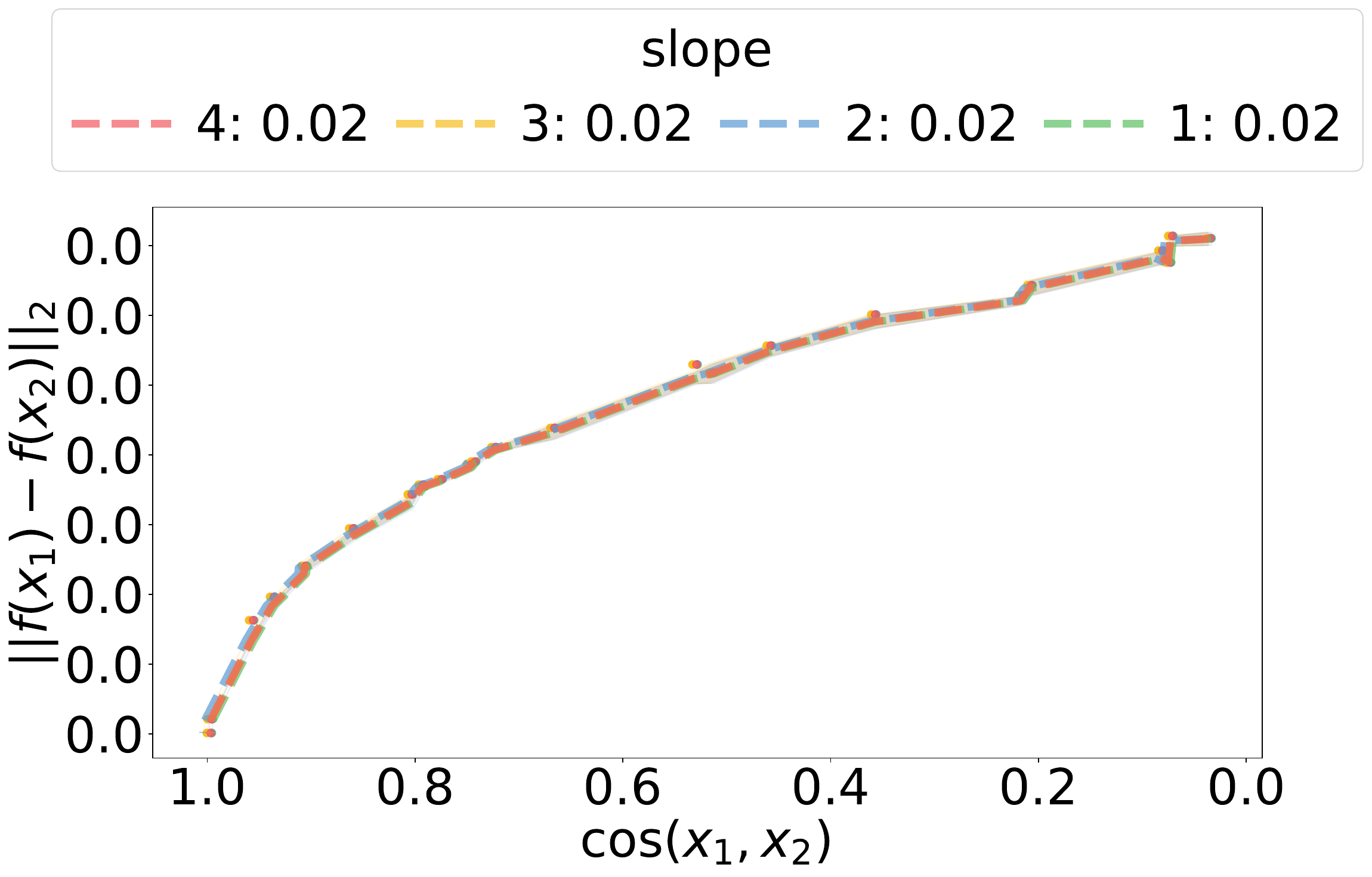}
        \caption*{$F_{0, L}$ with one $\beta$ direction}
    \end{minipage}
    \begin{minipage}{0.6\textwidth}
        \centering
        \includegraphics[width=\textwidth]{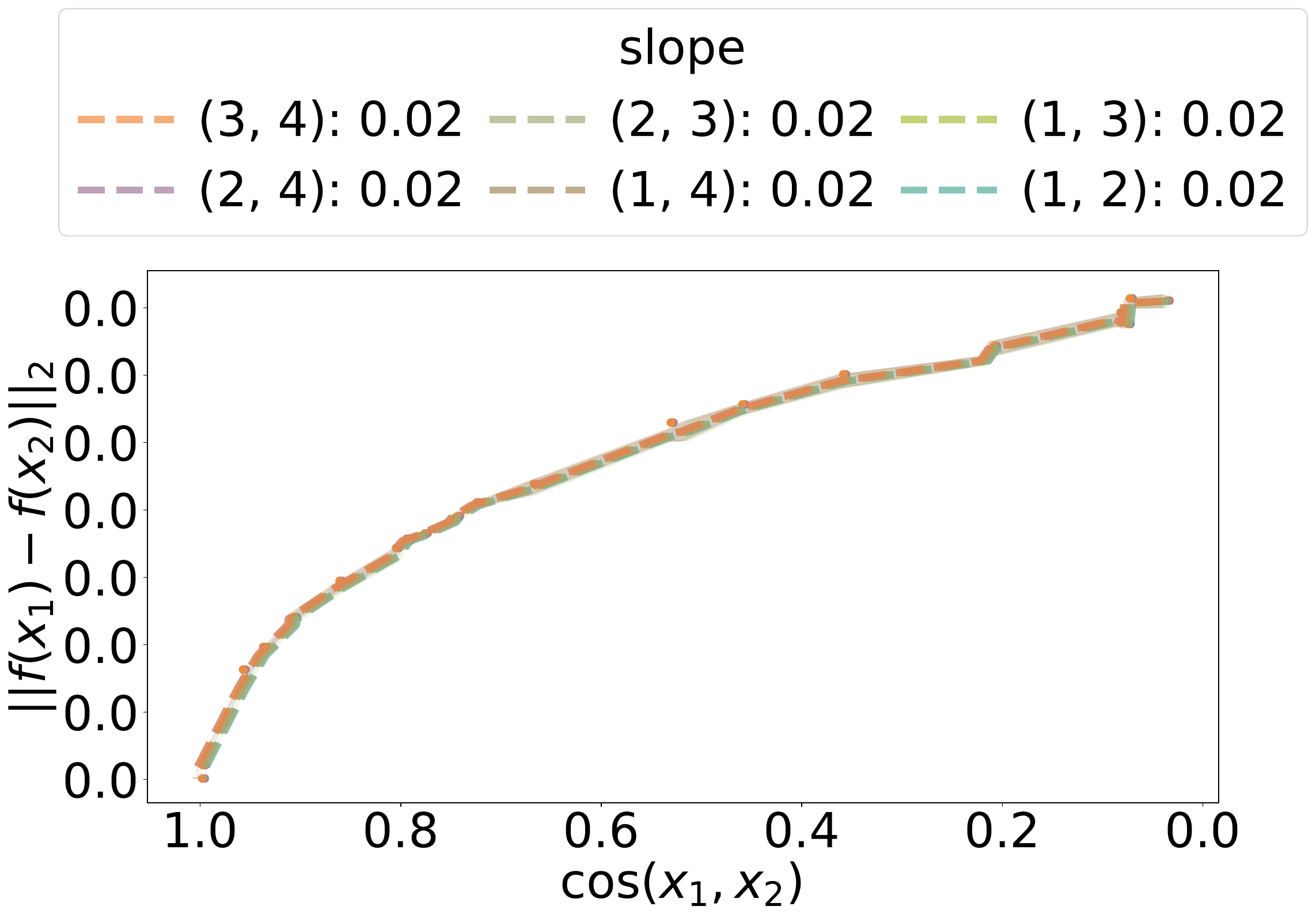}
        \caption*{$F_{0, L}$ with two $\beta$ directions}
    \end{minipage}
    \hfill
    \begin{minipage}{0.7\textwidth}
        \centering
        \includegraphics[width=\textwidth]{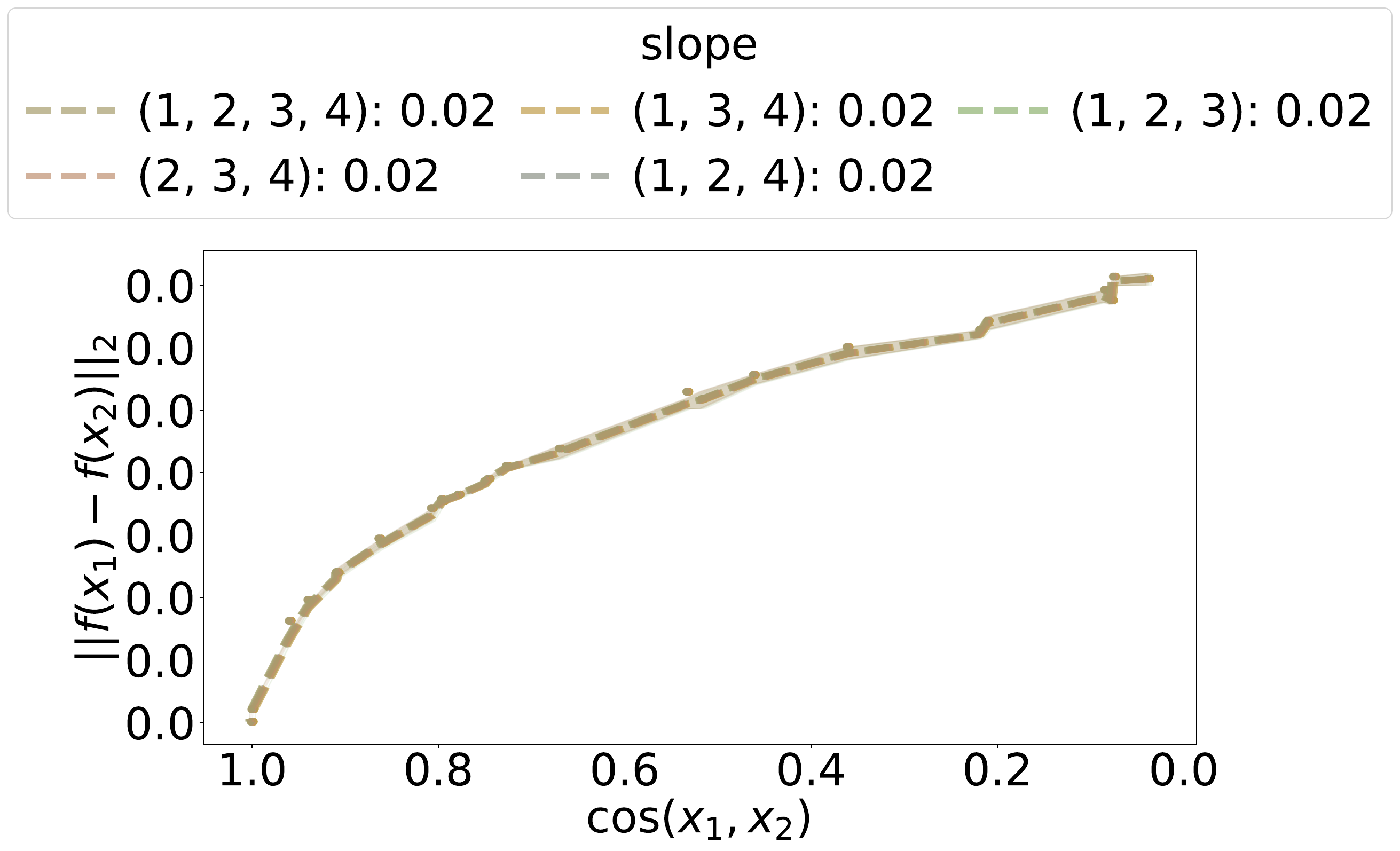}
        \caption*{$F_{0, L}$ with multi $\beta$ directions}
    \end{minipage}
     \caption{Experiments for $\beta_i$ combinations. We vary angle between $x_1, x_2$ and measure $L_2$ distance of approximated initialized feature $F_{0, L}$. Scaled y-axis by dividing by $10^{-2}\sqrt \ppN$.}
    \label{fig_app_extra_mcls_theory_f0}
\end{figure}

\begin{figure}[p!]
    \centering
\begin{minipage}{0.6\textwidth}
        \centering
        \includegraphics[width=\textwidth]{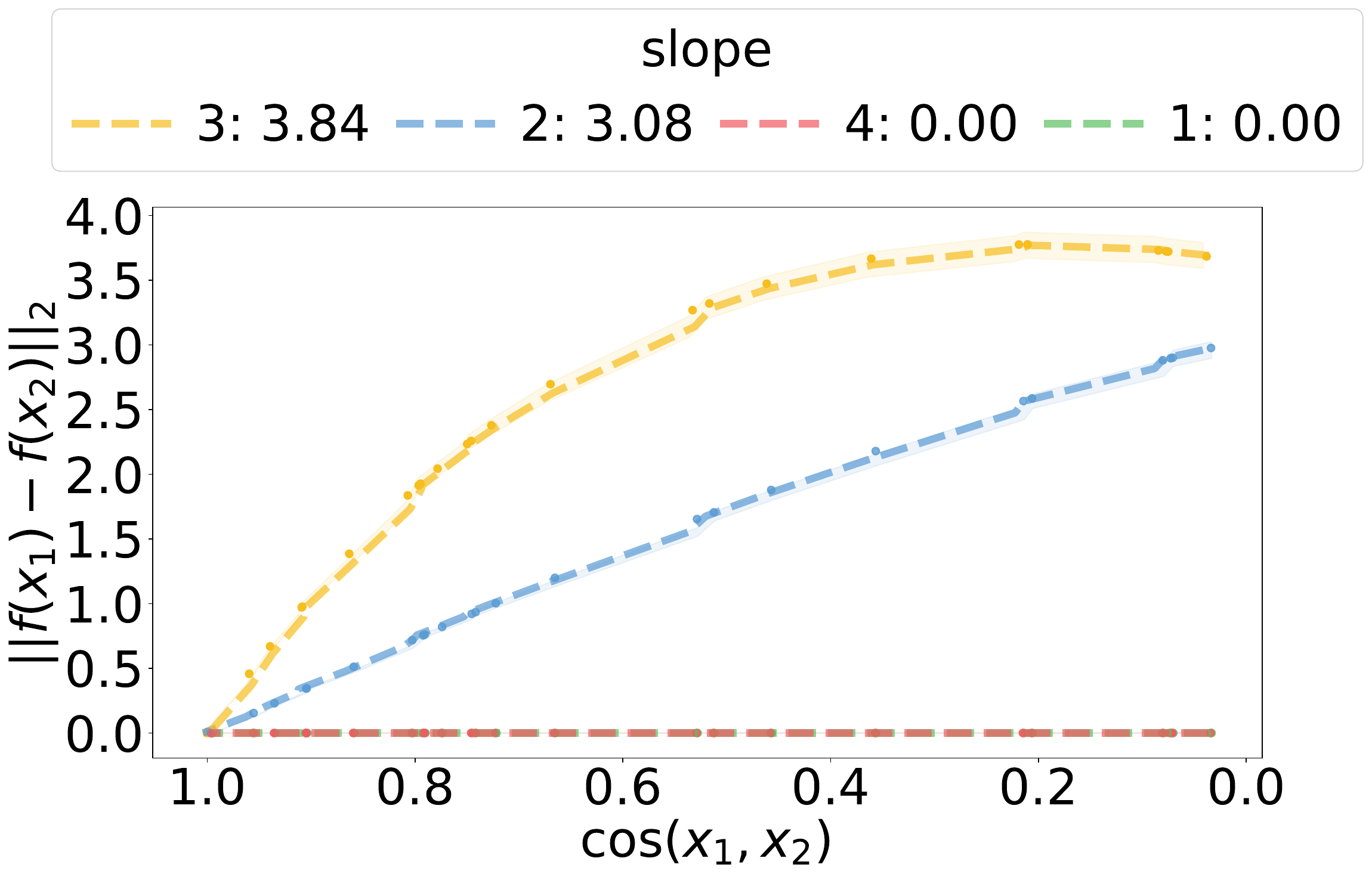}
        \caption*{$s_L$ with one $\beta$ direction}
    \end{minipage}
    \begin{minipage}{0.6\textwidth}
        \centering
        \includegraphics[width=\textwidth]{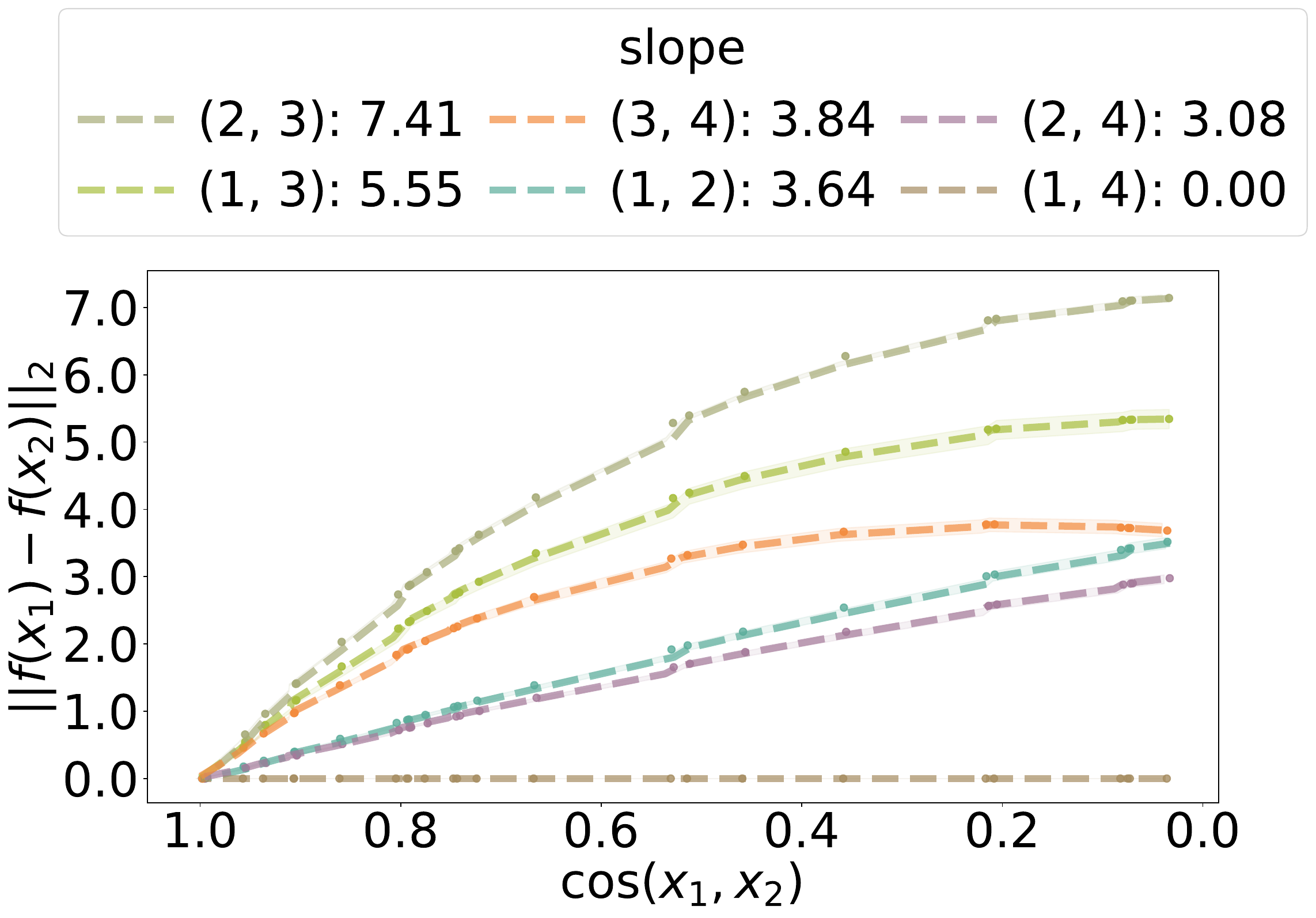}
        \caption*{$s_L$ with two $\beta$ directions}
    \end{minipage}
    \hfill
    \begin{minipage}{0.7\textwidth}
        \centering
        \includegraphics[width=\textwidth]{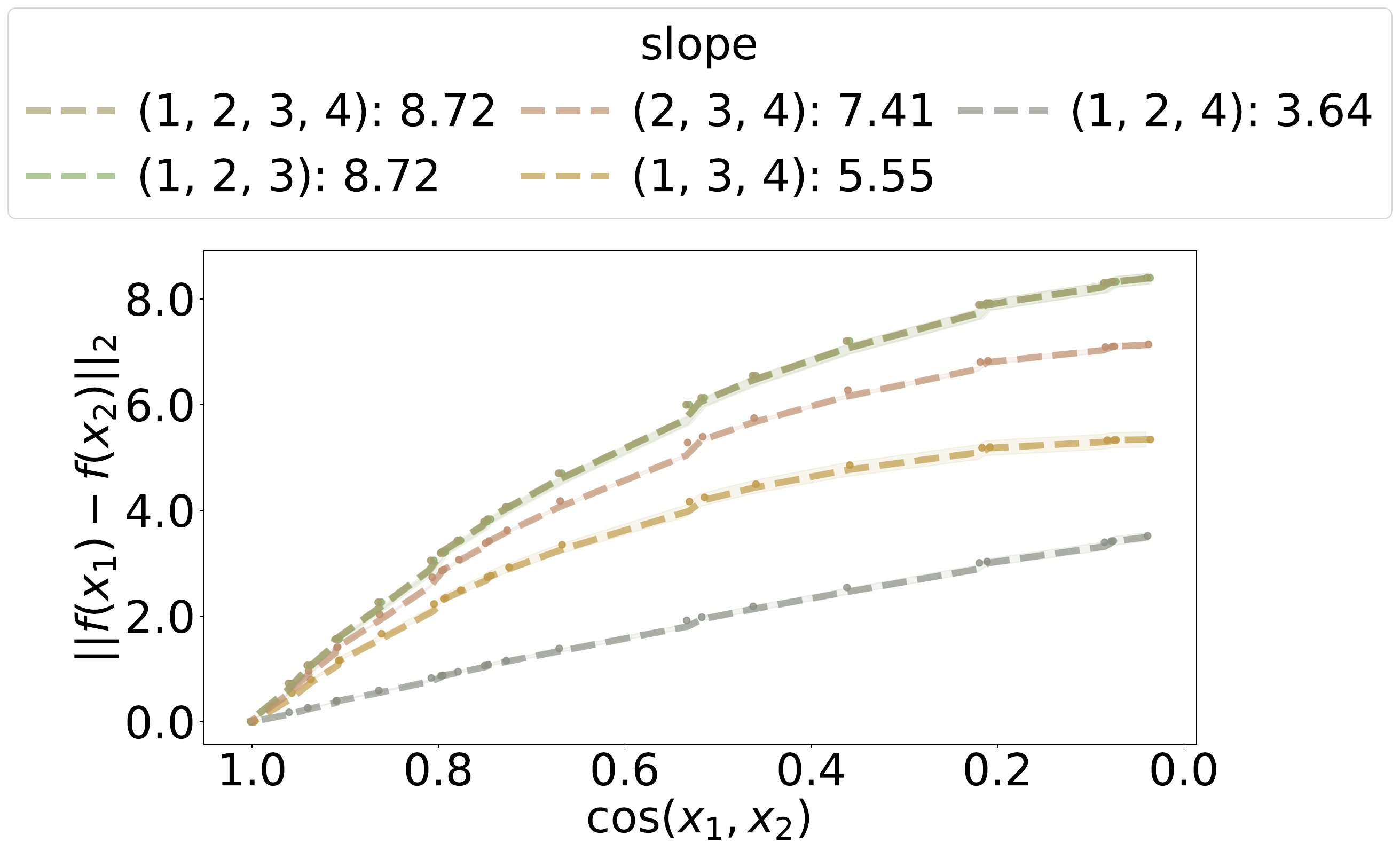}
        \caption*{$s_L$ with multi $\beta$ directions}
    \end{minipage}
     \caption{Experiments for $\beta_i$ combinations. We vary angle between $x_1, x_2$ and measure $L_2$ distance of approximated initialized feature $s_L$. Scaled y-axis by dividing by $10^{-2}\sqrt \ppN$.}
    \label{fig_app_extra_mcls_theory_sl}
\end{figure}

We summarize these slope values in \cref{fig_mcls_venn} to offer an alternative perspective. The results demonstrate that including either midpoint or orthogonal directions during training leads to negligible changes in slope.
We also provide the original (unprocessed) data used before \textit{expressibility} computation. See \cref{fig_app_extra_mcls_theory_real}, \cref{fig_app_extra_mcls_theory_theory}, \cref{fig_app_extra_mcls_theory_f0}, and \cref{fig_app_extra_mcls_theory_sl}. 
The slope represents \textit{expressibility}.


\clearpage

\section{Rotation Matrix Generation Process of \textit{Setup 2}}
\label{sec_rot_gen}

To generate a set of rotation matrices with diverse magnitudes of rotation, we constructed an algorithm that samples \( k = 300 \) random matrices, each formed by adding i.i.d. Gaussian noise matrix of varying variance to the identity matrix \( I \). The process ensures the generation of rotation matrices with varying extents of rotation, from slight to more substantial deviations from the identity matrix. 

The rotation matrices are generated as follows:
\begin{enumerate}
    \item A matrix is initialized as \( I + \epsilon \cdot M \), where \( M \) is a i.i.d. standard random Gaussian matrix.
    \item Using the QR decomposition, we orthogonalize this matrix to ensure it forms a valid rotation matrix.
    \item Finally, if the determinant of the resulting matrix is negative, we flip the sign of the first column to maintain a determinant of \( +1 \), ensuring it is a valid rotation.
\end{enumerate}

In summary, this method provides a collection of matrices that progressively deviate from \( I \), allowing us to observe and sample rotations of increasing magnitude. Please refer to Algorithm \cref{alg:rotation_matrix}.

\begin{algorithm}[tb]
   \caption{Gaussian-Sampled Random Rotation Matrix Generation}
   \label{alg:rotation_matrix}
\begin{algorithmic}
   \State {\bfseries Input:} Number of dimensions $n$, number of matrices $k$
   \State {\bfseries Output:} Stack of random rotation matrices
   \State Initialize empty list $\mathcal{Q}$
   \State Set $\epsilon \gets 0.5$
   \For{$i \gets 0$ {\bfseries to} $k - 1$}
   \If{$i \mod \left(\frac{k}{16}\right) = 0$ and $i \neq 0$}
   \State $\epsilon \gets \epsilon \times 0.22360679775$
   \EndIf
   \State Generate random matrix $M$: $M \sim \mathcal{N}(0, 1)^{n \times n}$  
   \State Compute perturbed matrix: $A \gets I_n + \epsilon \times M$
   \State Compute QR decomposition: $Q, R \gets \text{QR}(A)$
   \If{$\det(Q) < 0$}
   \State Flip first column of $Q$: $Q[:, 0] \gets -Q[:, 0]$
   \EndIf
   \State Add $Q$ to $\mathcal{Q}$
   \EndFor
   \State \textbf{return} $\mathcal{Q}$
\end{algorithmic}
\end{algorithm}

\chapter{Appendix of Empirical Study of Unseen Data Representation}

\begin{figure}[ht]
    \centering
    \begin{minipage}{0.49\textwidth}
        \centering
        \includegraphics[scale=0.35]{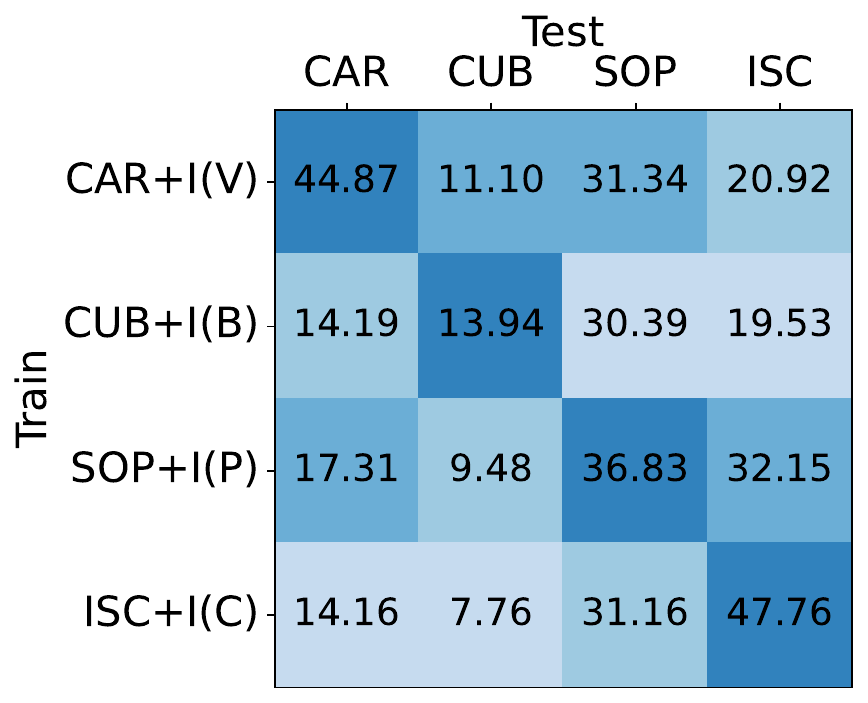}
        \caption*{\hspace{0.7cm}ResNet18 (init)}
    \end{minipage}
    \hfill
    \begin{minipage}{0.49\textwidth}
        \centering
        \includegraphics[scale=0.35]{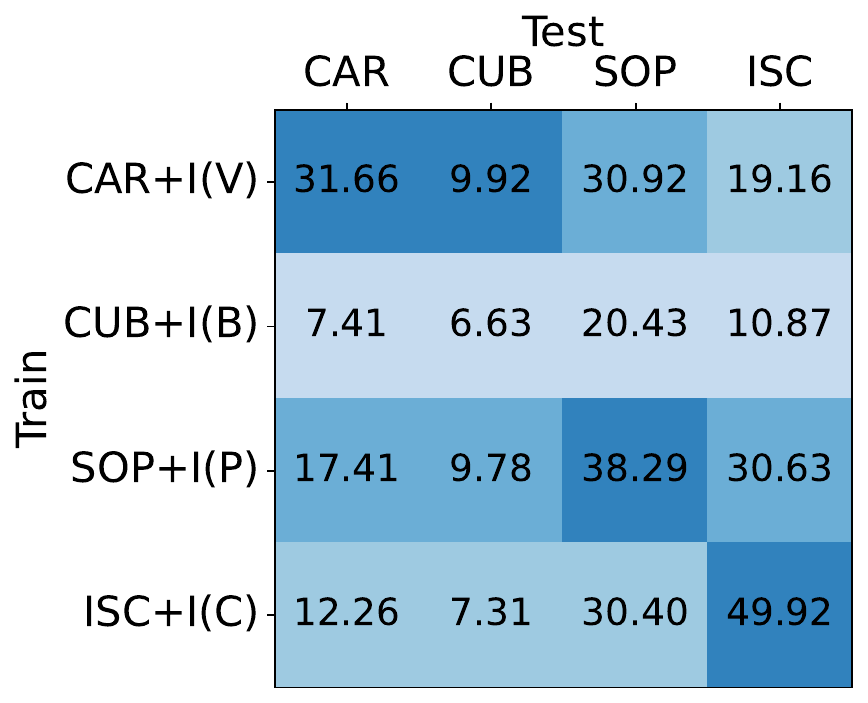}
        \caption*{\hspace{1cm}ResNet50 (init)}
    \end{minipage}
    \begin{minipage}{0.49\textwidth}
        \centering
        \includegraphics[scale=0.35]{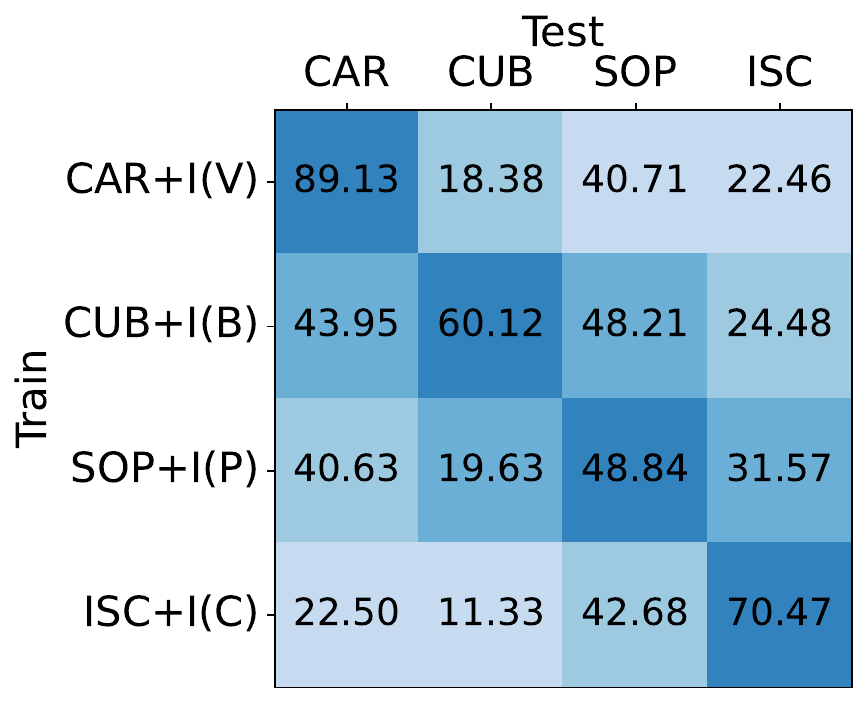}
        \caption*{\hspace{0.7cm}ResNet18 (pre)}
    \end{minipage}
    \hfill
    \begin{minipage}{0.49\textwidth}
        \centering
        \includegraphics[scale=0.35]{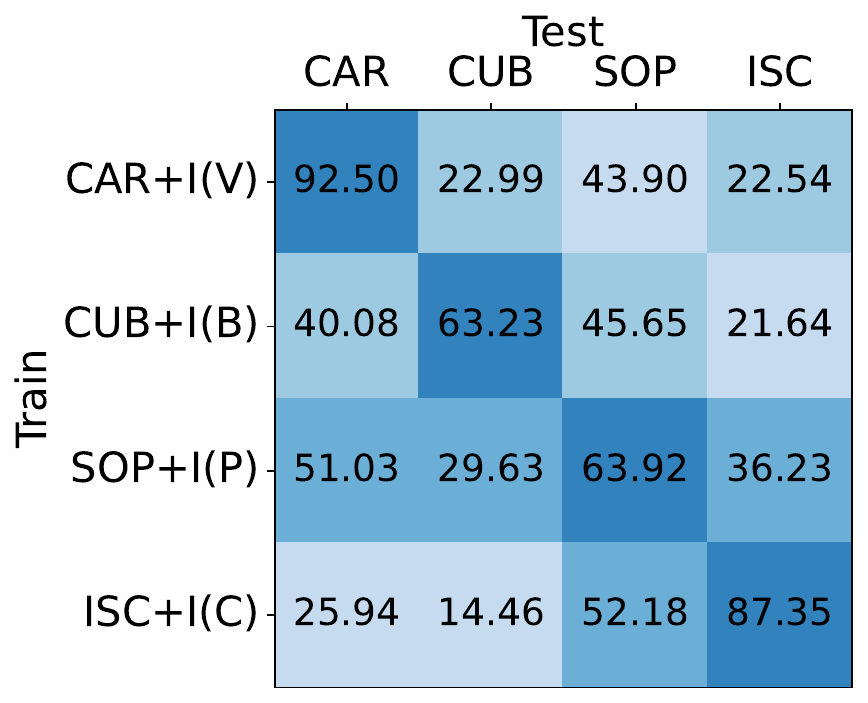}
        \caption*{\hspace{1cm}ResNet50 (pre)}
    \end{minipage}
    \caption{Expr. \RNum{4} on ResNet18, ResNet50 with Domain + In(S) \eg CAR+I(V), CUB+I(B), SOP+I(P), ISC+I(C)}
    \label{fig_heatmap_dom_ins}
\end{figure}

\begin{figure}[p]
  \centering
  \begin{minipage}{0.32\textwidth}
    \centering
    \includegraphics[width=\linewidth]{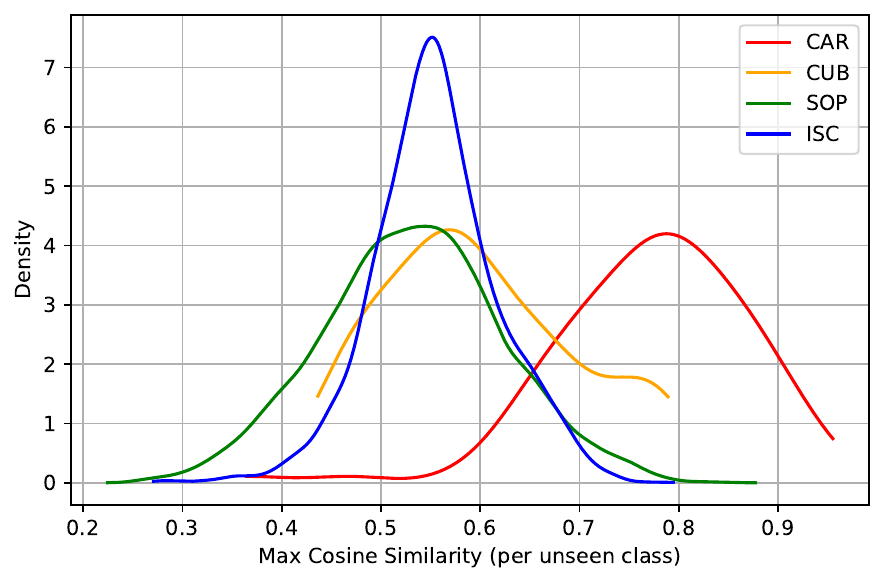}
    \caption*{CAR Trained, Seed 0}
  \end{minipage}
  \hfill
  \begin{minipage}{0.32\textwidth}
    \centering
    \includegraphics[width=\linewidth]{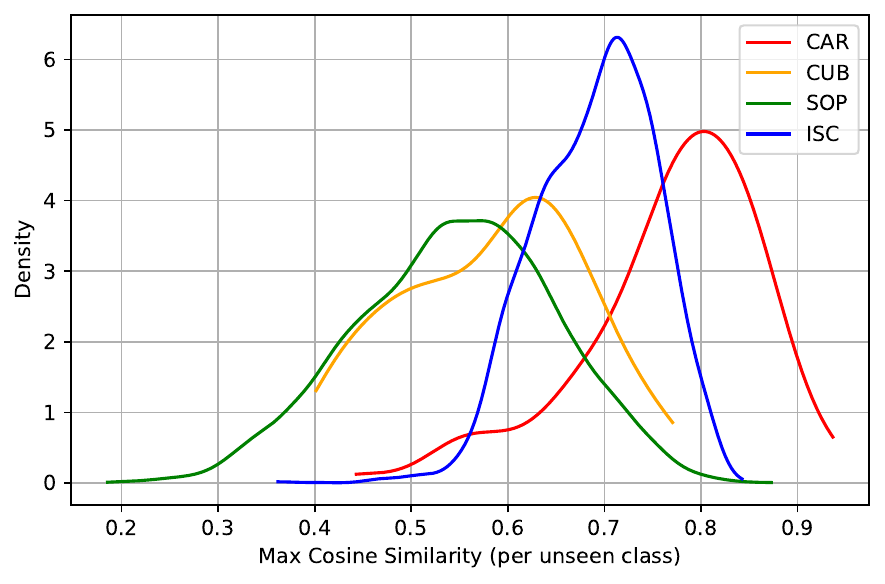}
    \caption*{CAR Trained, Seed 1}
  \end{minipage}
  \hfill
  \begin{minipage}{0.32\textwidth}
    \centering
    \includegraphics[width=\linewidth]{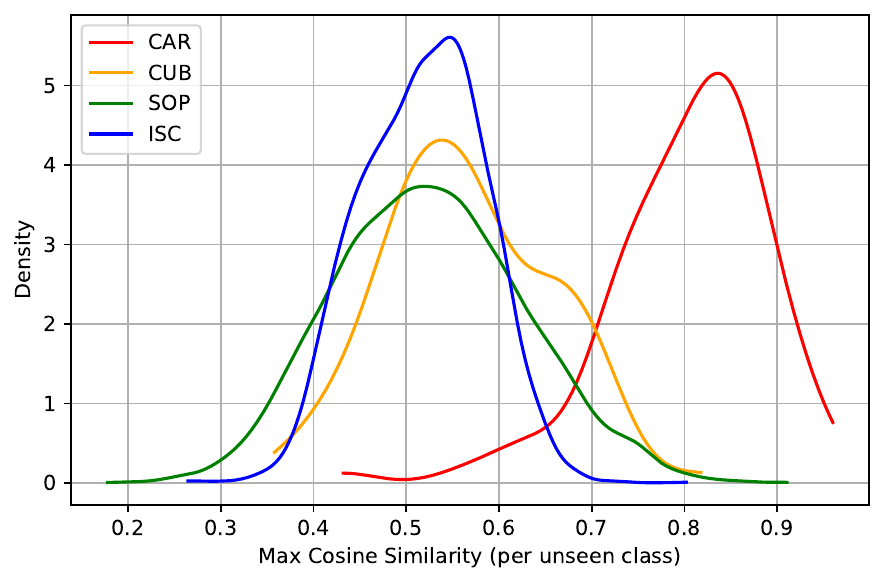}
    \caption*{CAR Trained, Seed 2}
  \end{minipage}
  \vspace{0.2cm}
  \begin{minipage}{0.32\textwidth}
    \centering
    \includegraphics[width=\linewidth]{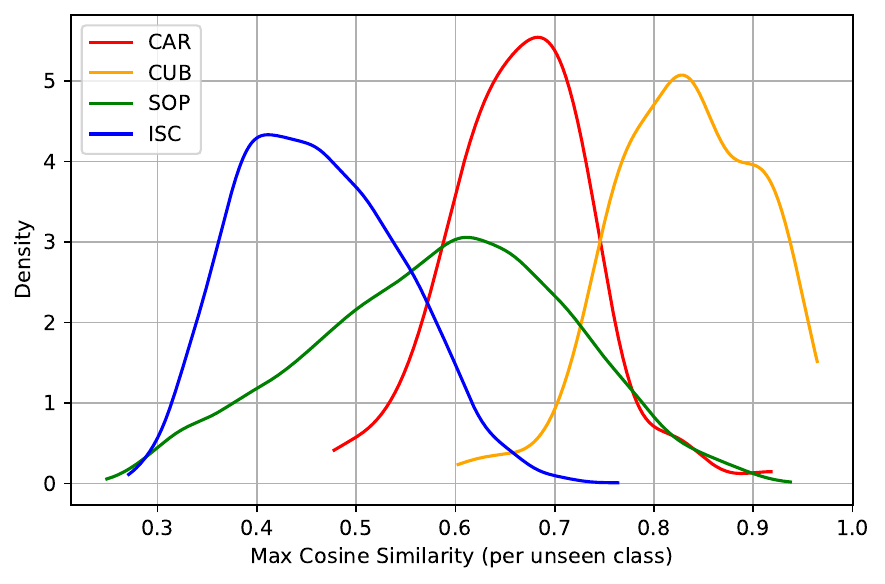}
    \caption*{CUB Trained, Seed 0}
  \end{minipage}
  \hfill
  \begin{minipage}{0.32\textwidth}
    \centering
    \includegraphics[width=\linewidth]{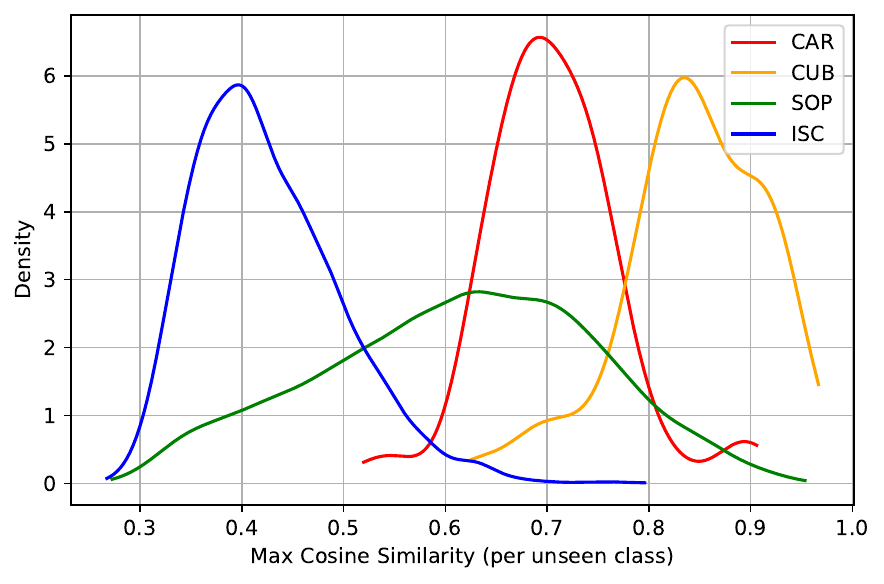}
    \caption*{CUB Trained, Seed 1}
  \end{minipage}
  \hfill
  \begin{minipage}{0.32\textwidth}
    \centering
    \includegraphics[width=\linewidth]{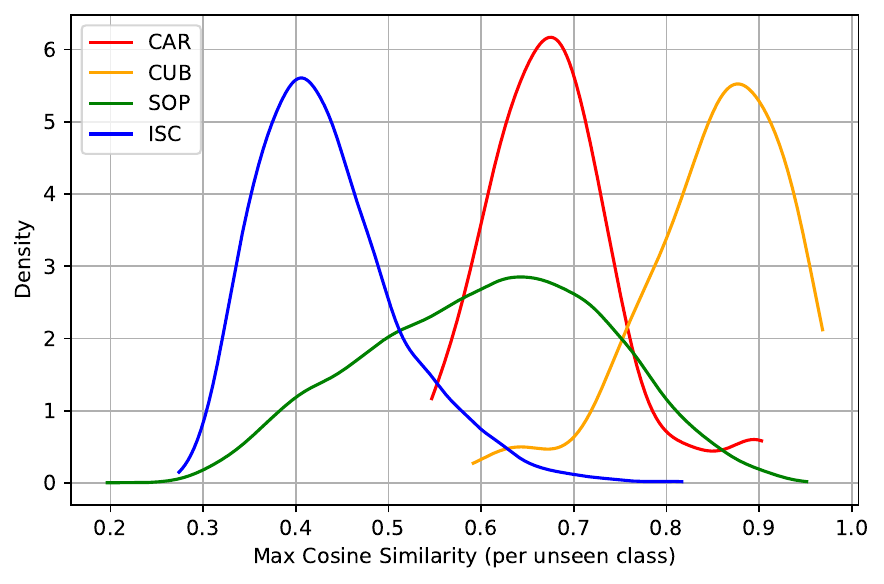}
    \caption*{CUB Trained, Seed 2}
  \end{minipage}
  \vspace{0.2cm}
  \begin{minipage}{0.32\textwidth}
    \centering
    \includegraphics[width=\linewidth]{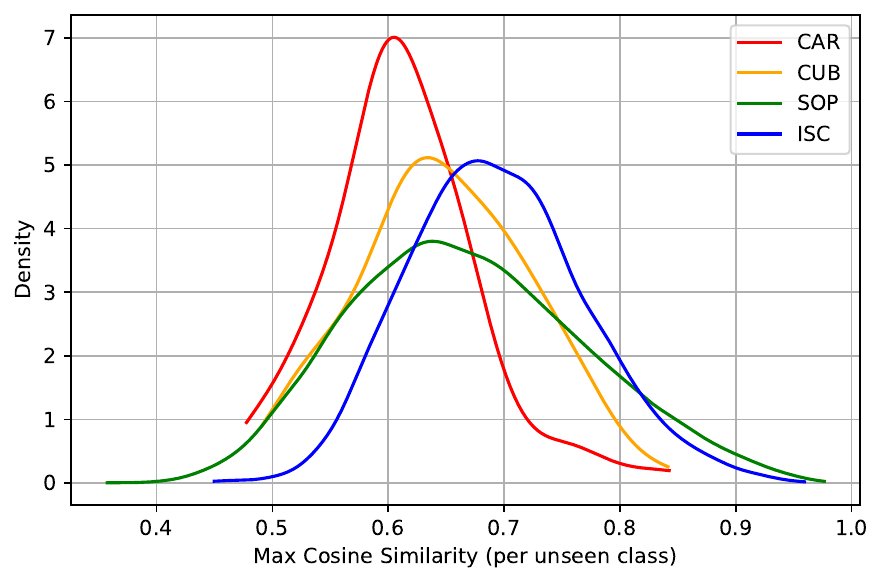}
    \caption*{SOP Trained, Seed 0}
  \end{minipage}
  \hfill
  \begin{minipage}{0.32\textwidth}
    \centering
    \includegraphics[width=\linewidth]{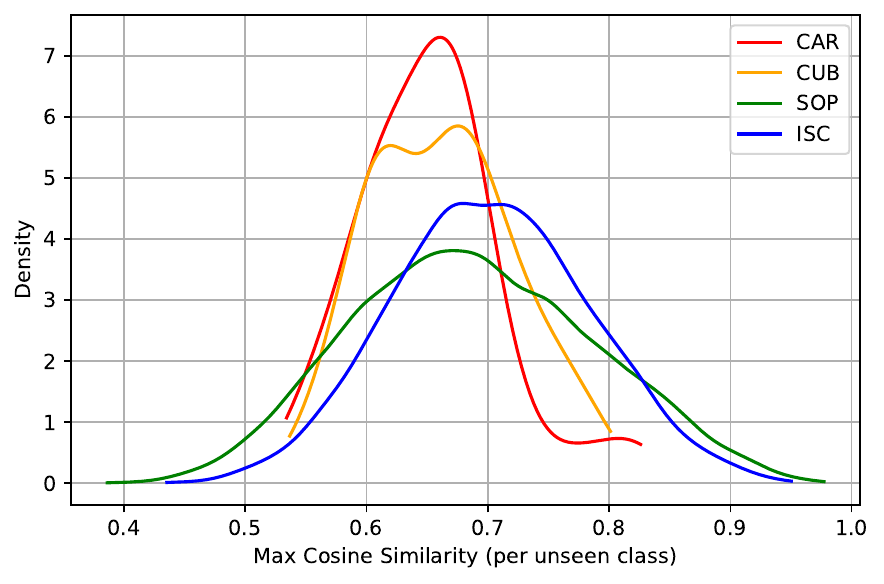}
    \caption*{SOP Trained, Seed 1}
  \end{minipage}
  \hfill
  \begin{minipage}{0.32\textwidth}
    \centering
    \includegraphics[width=\linewidth]{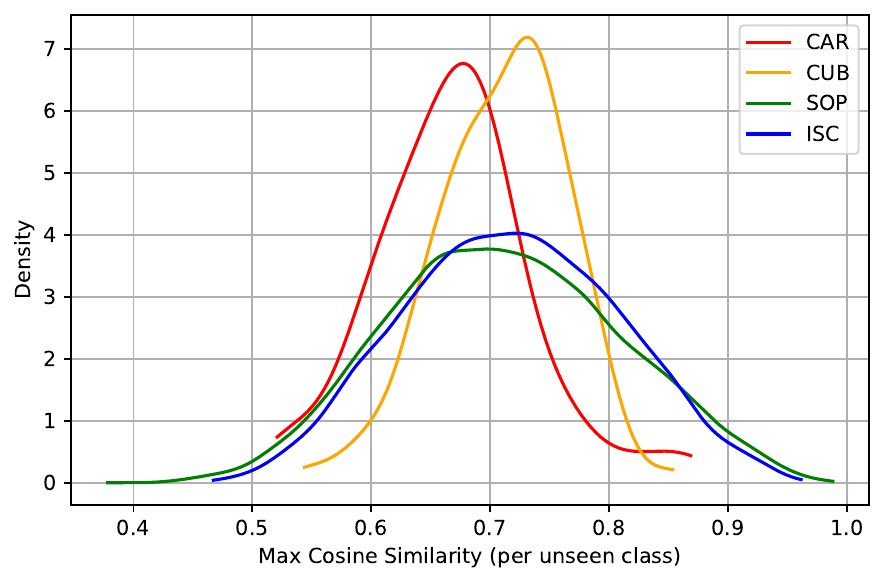}
    \caption*{SOP Trained, Seed 2}
  \end{minipage}
  \vspace{0.2cm}
  \begin{minipage}{0.32\textwidth}
    \centering
    \includegraphics[width=\linewidth]{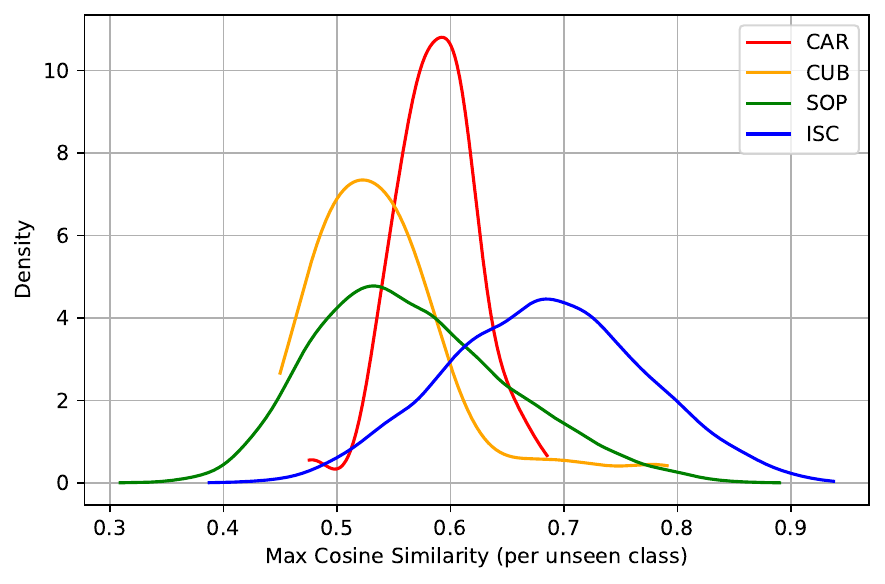}
    \caption*{ISC Trained, Seed 0}
  \end{minipage}
  \hfill
  \begin{minipage}{0.32\textwidth}
    \centering
    \includegraphics[width=\linewidth]{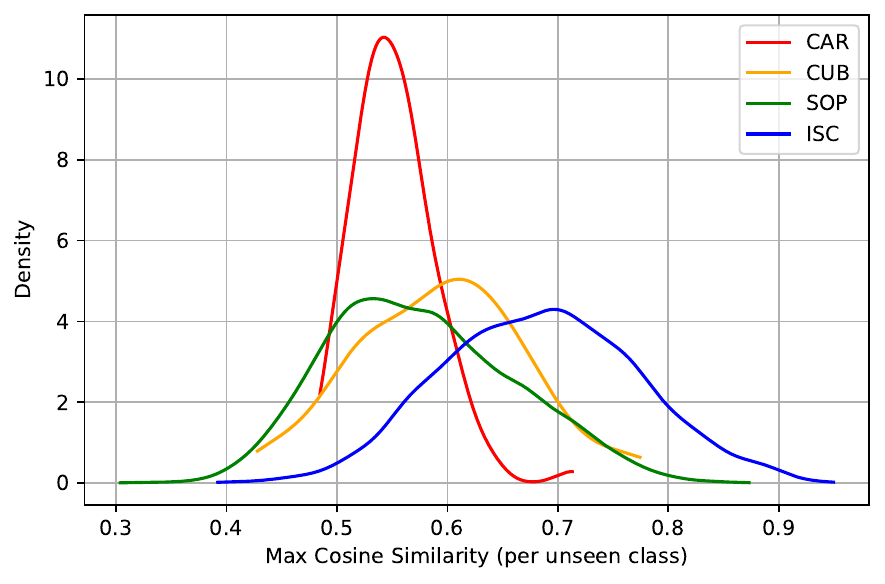}
    \caption*{ISC Trained, Seed 1}
  \end{minipage}
  \hfill
  \begin{minipage}{0.32\textwidth}
    \centering
    \includegraphics[width=\linewidth]{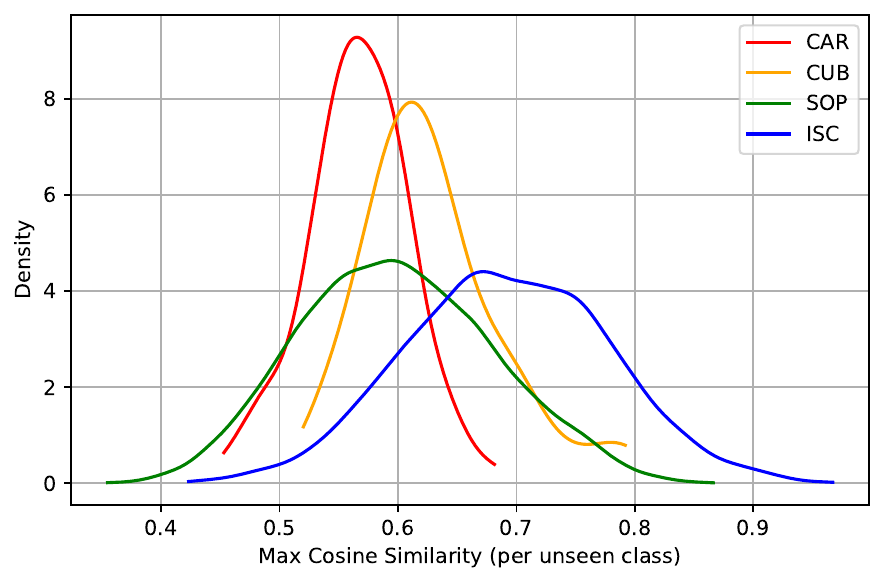}
    \caption*{ISC Trained, Seed 2}
  \end{minipage}
  \vspace{0.2cm}
  \caption{ResNet18 (Initialized): In most cases, the maximum cosine similarity is higher when the test dataset belongs to the same domain as the training dataset.}
\label{fig_tus_surrogate_test_resnet18_False}
\end{figure}

\begin{figure}[p]
  \centering
  \begin{minipage}{0.32\textwidth}
    \centering
    \includegraphics[width=\linewidth]{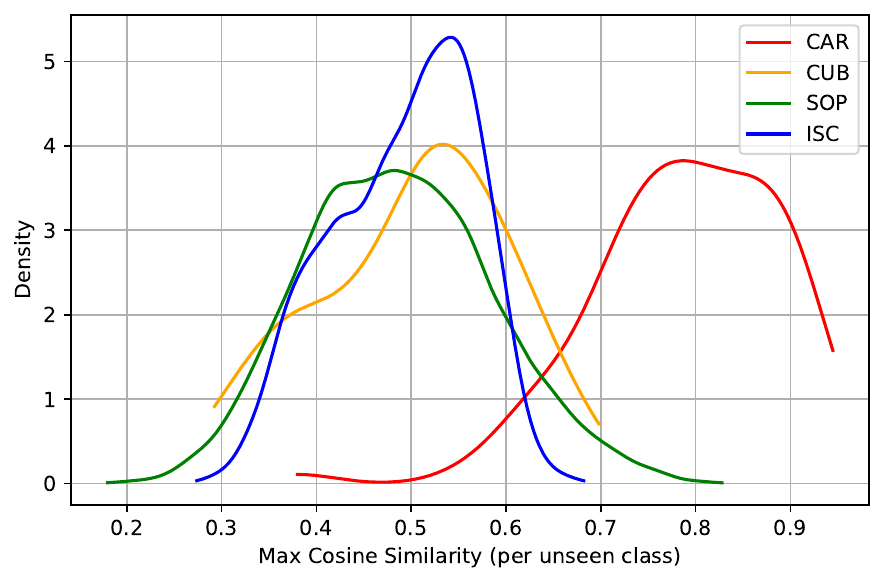}
    \caption*{CAR Trained, Seed 0}
  \end{minipage}
  \hfill
  \begin{minipage}{0.32\textwidth}
    \centering
    \includegraphics[width=\linewidth]{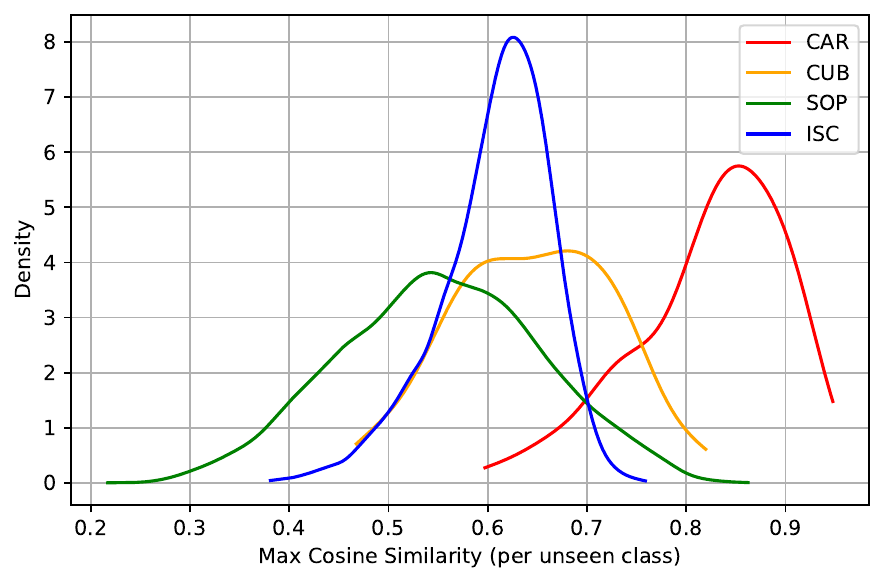}
    \caption*{CAR Trained, Seed 1}
  \end{minipage}
  \hfill
  \begin{minipage}{0.32\textwidth}
    \centering
    \includegraphics[width=\linewidth]{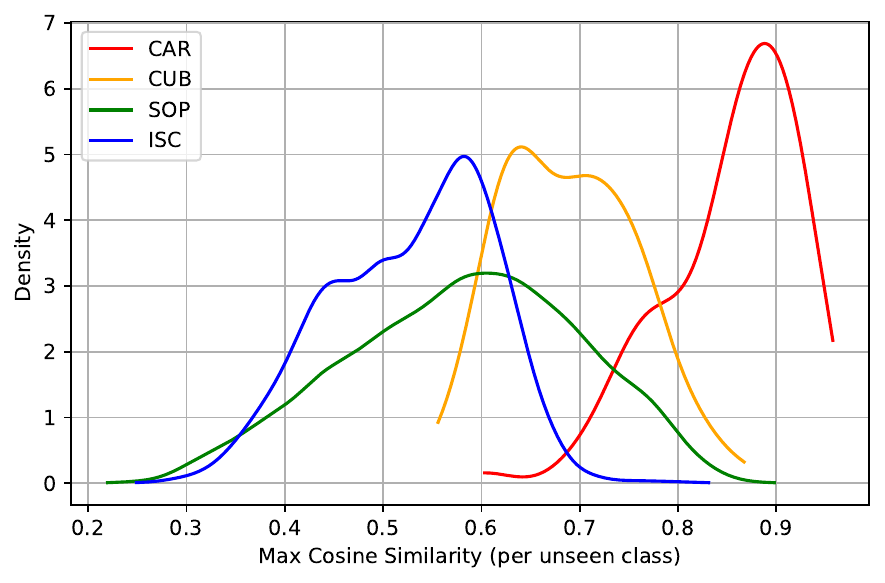}
    \caption*{CAR Trained, Seed 2}
  \end{minipage}
  \vspace{0.2cm}
  \begin{minipage}{0.32\textwidth}
    \centering
    \includegraphics[width=\linewidth]{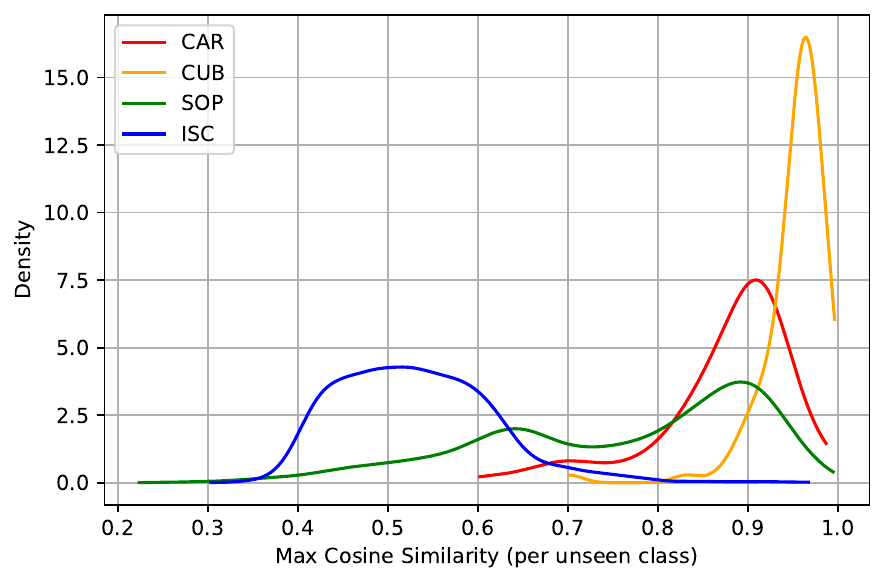}
    \caption*{CUB Trained, Seed 0}
  \end{minipage}
  \hfill
  \begin{minipage}{0.32\textwidth}
    \centering
    \includegraphics[width=\linewidth]{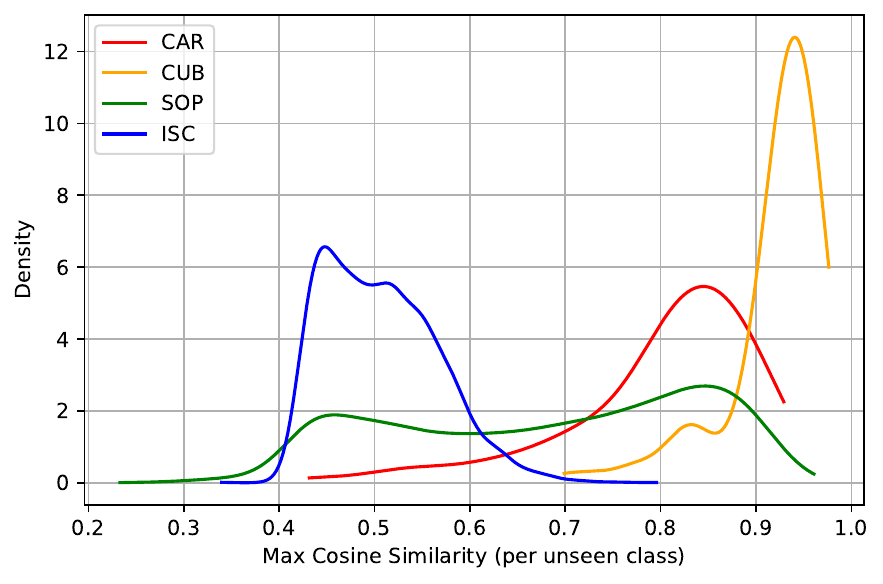}
    \caption*{CUB Trained, Seed 1}
  \end{minipage}
  \hfill
  \begin{minipage}{0.32\textwidth}
    \centering
    \includegraphics[width=\linewidth]{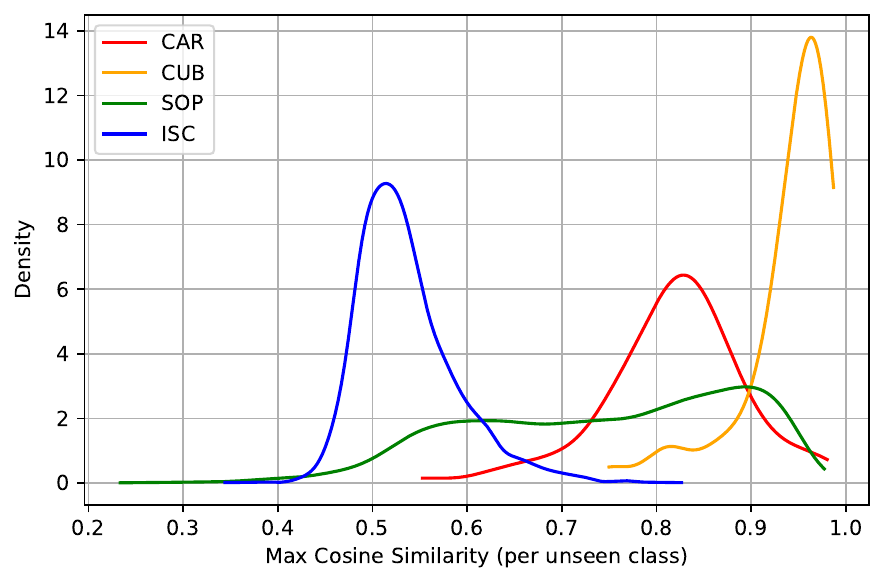}
    \caption*{CUB Trained, Seed 2}
  \end{minipage}
  \vspace{0.2cm}
  \begin{minipage}{0.32\textwidth}
    \centering
    \includegraphics[width=\linewidth]{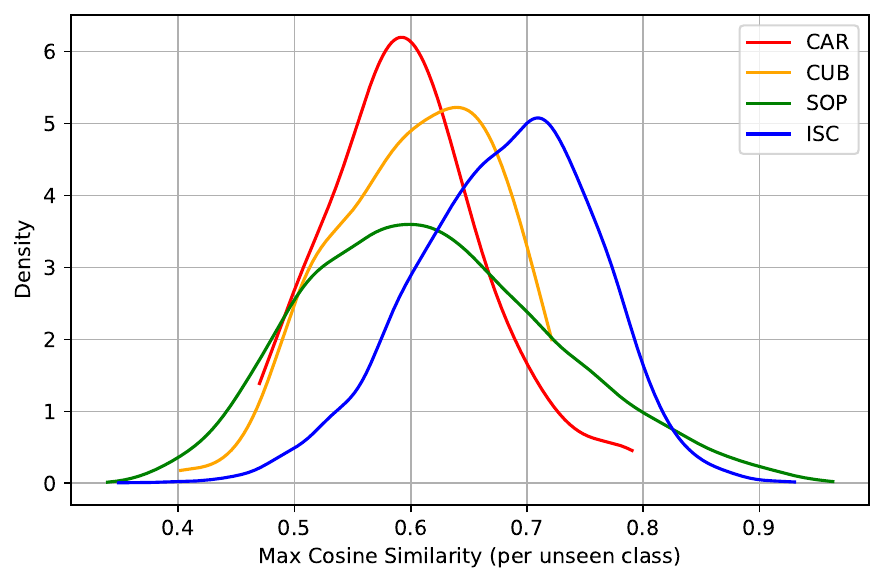}
    \caption*{SOP Trained, Seed 0}
  \end{minipage}
  \hfill
  \begin{minipage}{0.32\textwidth}
    \centering
    \includegraphics[width=\linewidth]{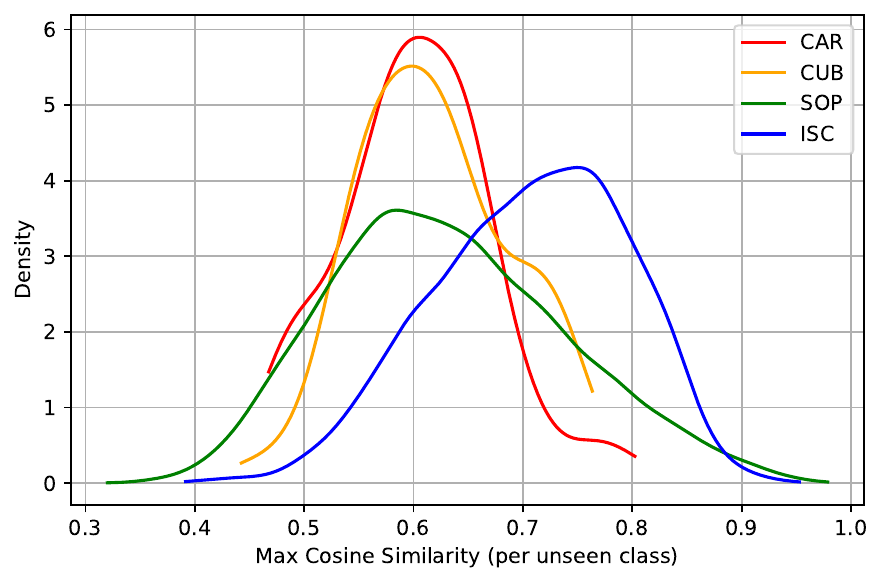}
    \caption*{SOP Trained, Seed 1}
  \end{minipage}
  \hfill
  \begin{minipage}{0.32\textwidth}
    \centering
    \includegraphics[width=\linewidth]{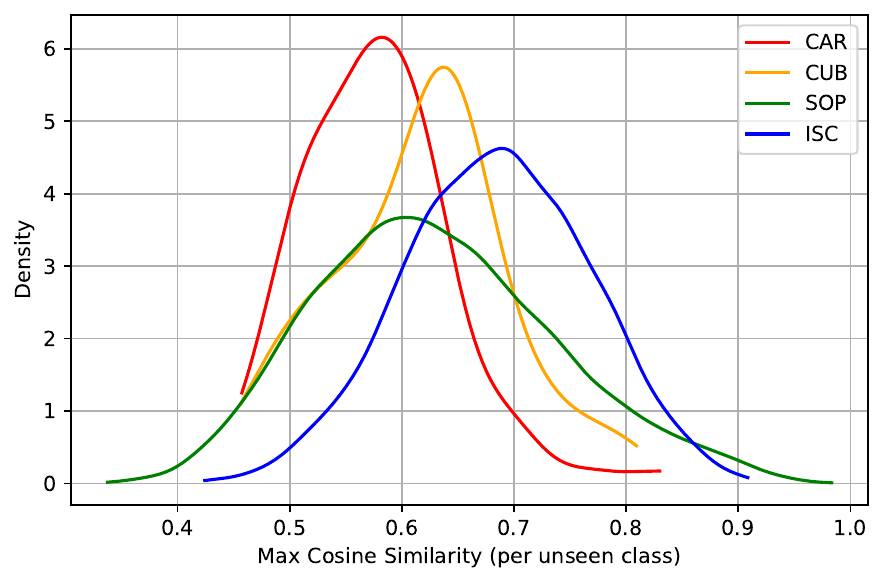}
    \caption*{SOP Trained, Seed 2}
  \end{minipage}
  \vspace{0.2cm}
  \begin{minipage}{0.32\textwidth}
    \centering
    \includegraphics[width=\linewidth]{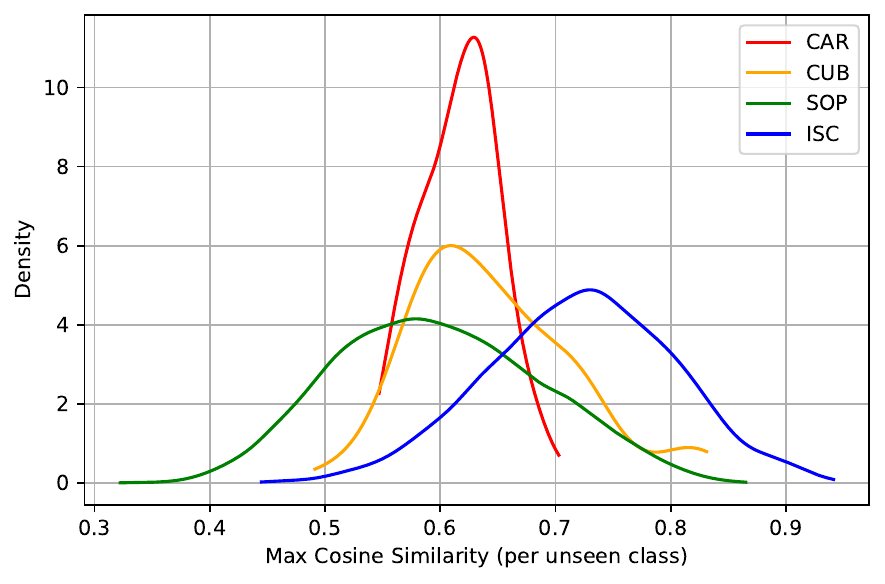}
    \caption*{ISC Trained, Seed 0}
  \end{minipage}
  \hfill
  \begin{minipage}{0.32\textwidth}
    \centering
    \includegraphics[width=\linewidth]{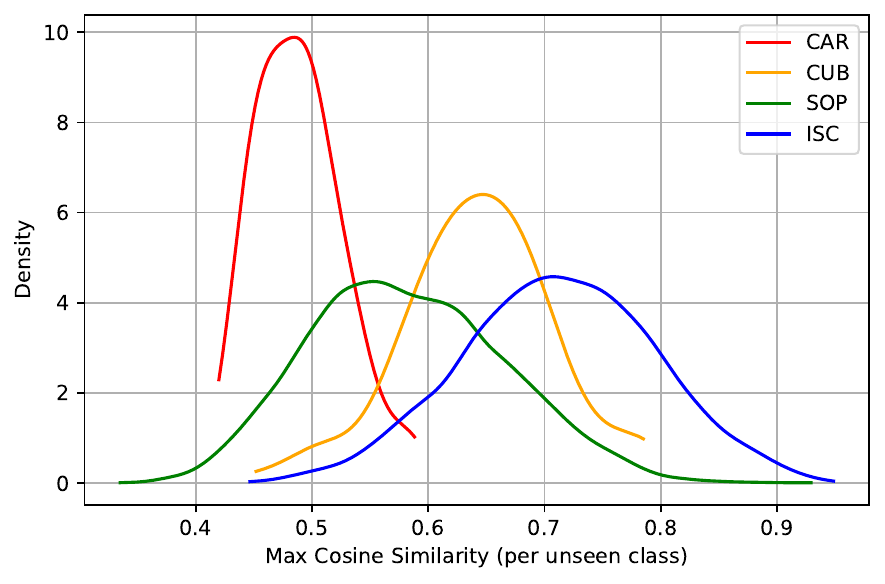}
    \caption*{ISC Trained, Seed 1}
  \end{minipage}
  \hfill
  \begin{minipage}{0.32\textwidth}
    \centering
    \includegraphics[width=\linewidth]{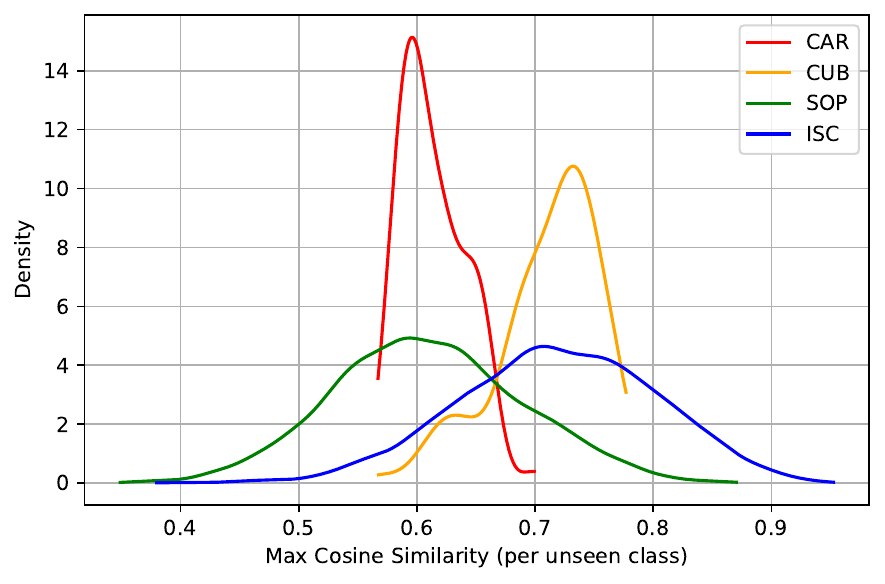}
    \caption*{ISC Trained, Seed 2}
  \end{minipage}
  \vspace{0.2cm}
  \caption{ResNet50 (Initialized): In most cases, the maximum cosine similarity is higher when the test dataset belongs to the same domain as the training dataset.}
\label{fig_tus_surrogate_test_resnet50_False}
\end{figure}

\begin{figure}[p]
  \centering
  \begin{minipage}{0.32\textwidth}
    \centering
    \includegraphics[width=\linewidth]{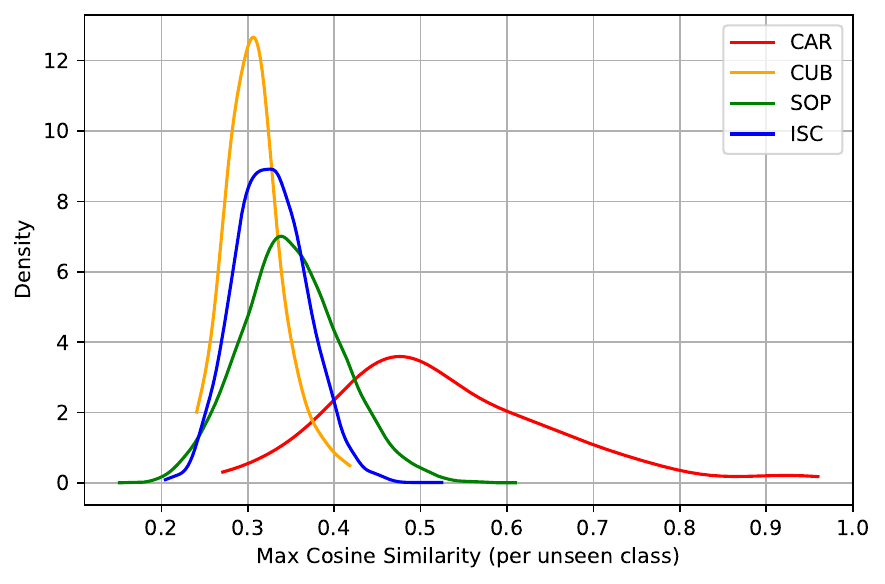}
    \caption*{CAR Trained, Seed 0}
  \end{minipage}
  \hfill
  \begin{minipage}{0.32\textwidth}
    \centering
    \includegraphics[width=\linewidth]{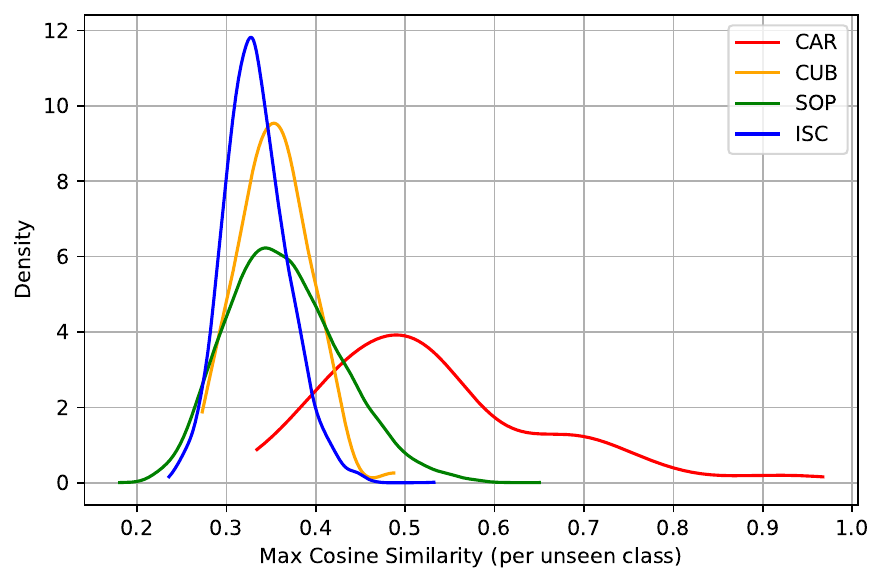}
    \caption*{CAR Trained, Seed 1}
  \end{minipage}
  \hfill
  \begin{minipage}{0.32\textwidth}
    \centering
    \includegraphics[width=\linewidth]{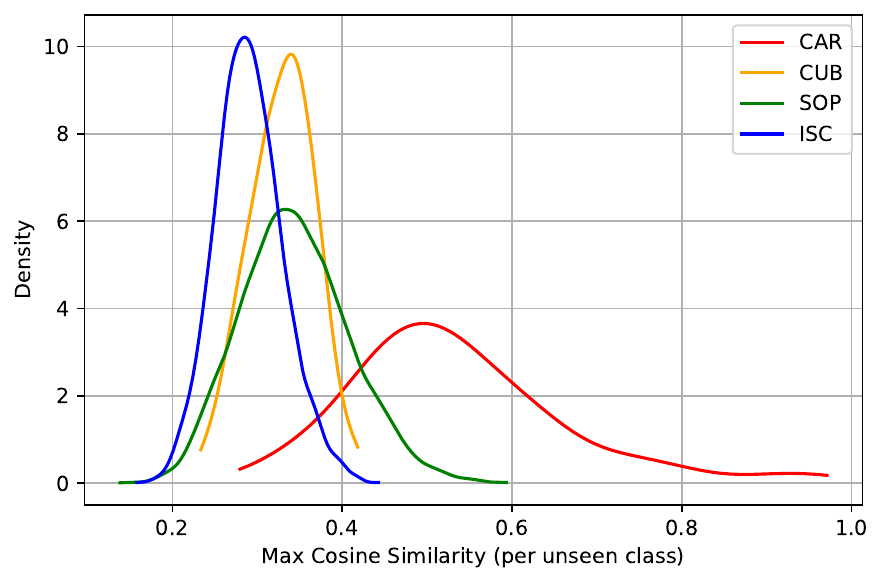}
    \caption*{CAR Trained, Seed 2}
  \end{minipage}
  \vspace{0.2cm}
  \begin{minipage}{0.32\textwidth}
    \centering
    \includegraphics[width=\linewidth]{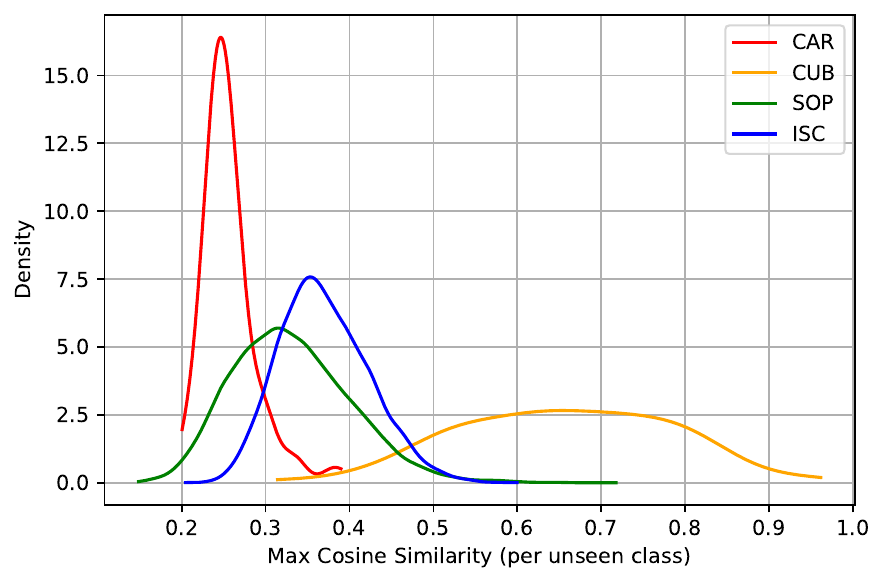}
    \caption*{CUB Trained, Seed 0}
  \end{minipage}
  \hfill
  \begin{minipage}{0.32\textwidth}
    \centering
    \includegraphics[width=\linewidth]{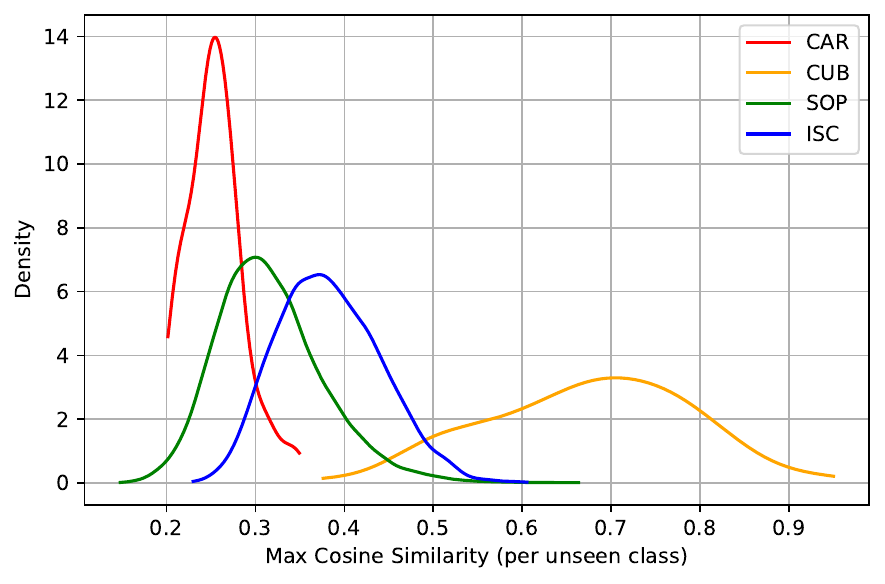}
    \caption*{CUB Trained, Seed 1}
  \end{minipage}
  \hfill
  \begin{minipage}{0.32\textwidth}
    \centering
    \includegraphics[width=\linewidth]{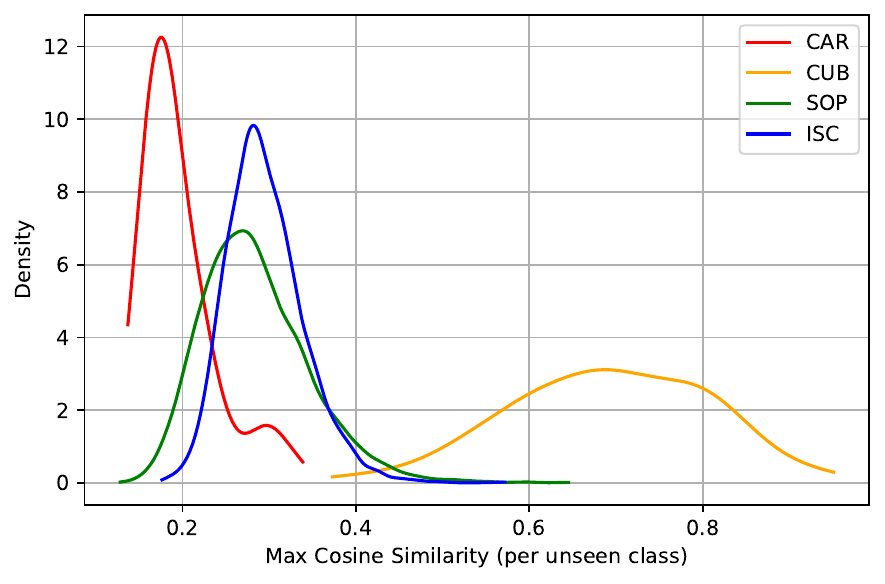}
    \caption*{CUB Trained, Seed 2}
  \end{minipage}
  \vspace{0.2cm}
  \begin{minipage}{0.32\textwidth}
    \centering
    \includegraphics[width=\linewidth]{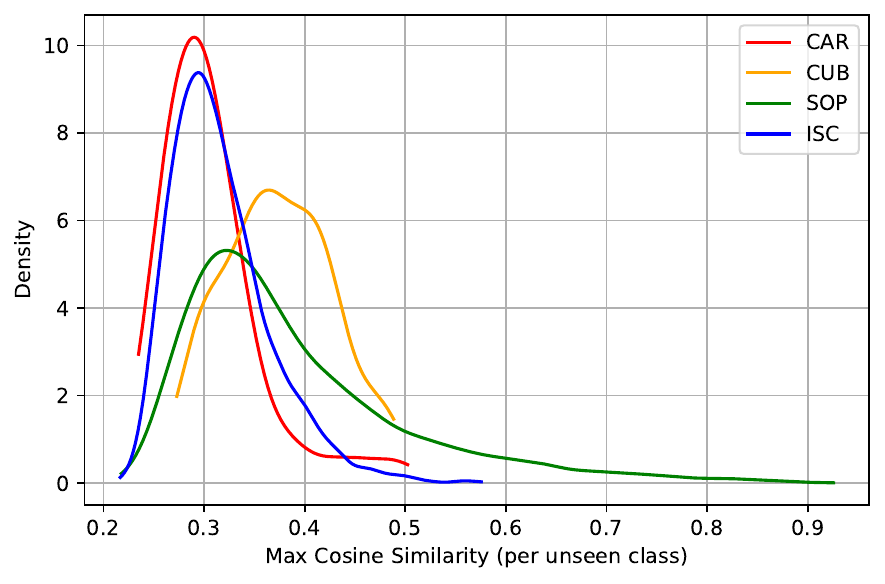}
    \caption*{SOP Trained, Seed 0}
  \end{minipage}
  \hfill
  \begin{minipage}{0.32\textwidth}
    \centering
    \includegraphics[width=\linewidth]{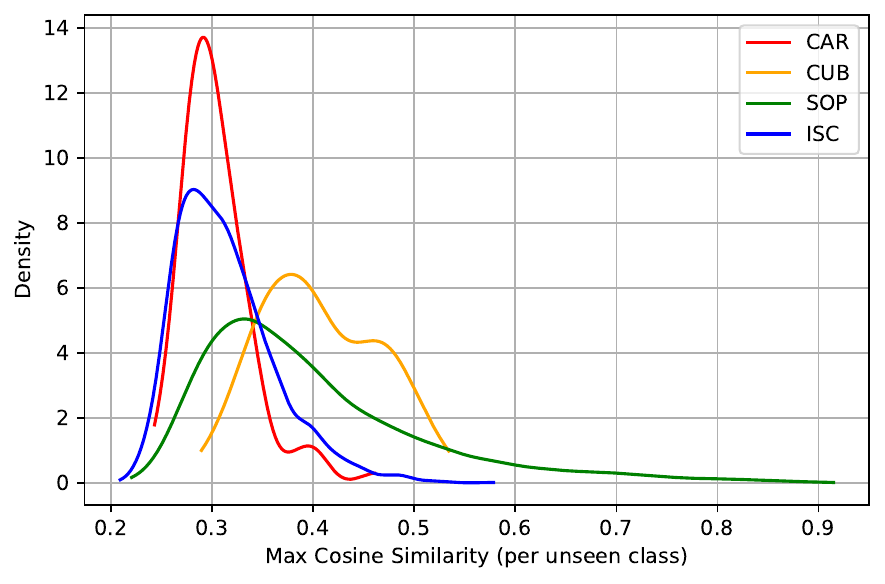}
    \caption*{SOP Trained, Seed 1}
  \end{minipage}
  \hfill
  \begin{minipage}{0.32\textwidth}
    \centering
    \includegraphics[width=\linewidth]{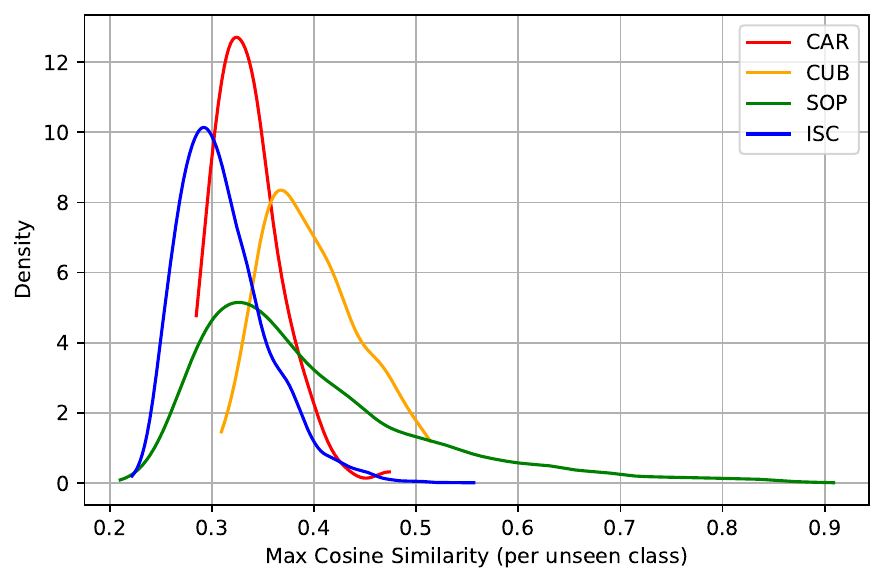}
    \caption*{SOP Trained, Seed 2}
  \end{minipage}
  \vspace{0.2cm}
  \begin{minipage}{0.32\textwidth}
    \centering
    \includegraphics[width=\linewidth]{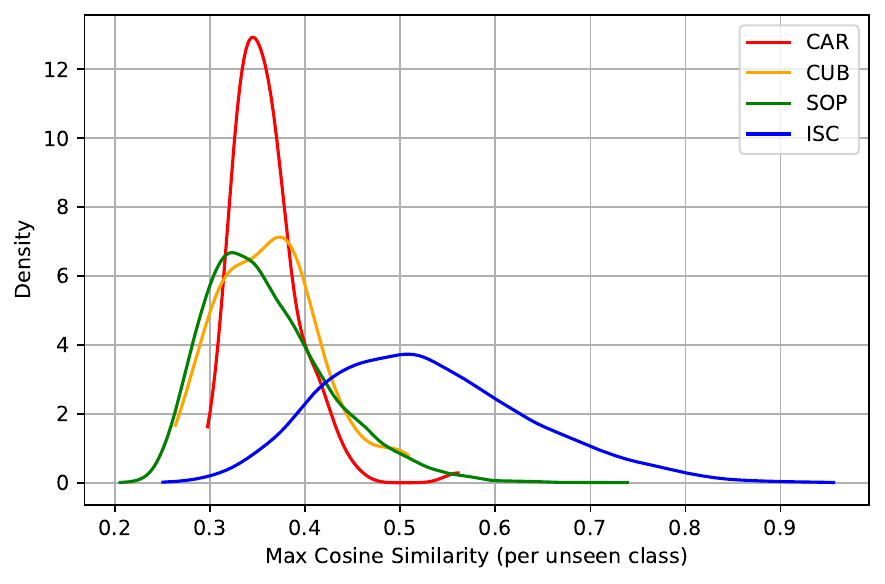}
    \caption*{ISC Trained, Seed 0}
  \end{minipage}
  \hfill
  \begin{minipage}{0.32\textwidth}
    \centering
    \includegraphics[width=\linewidth]{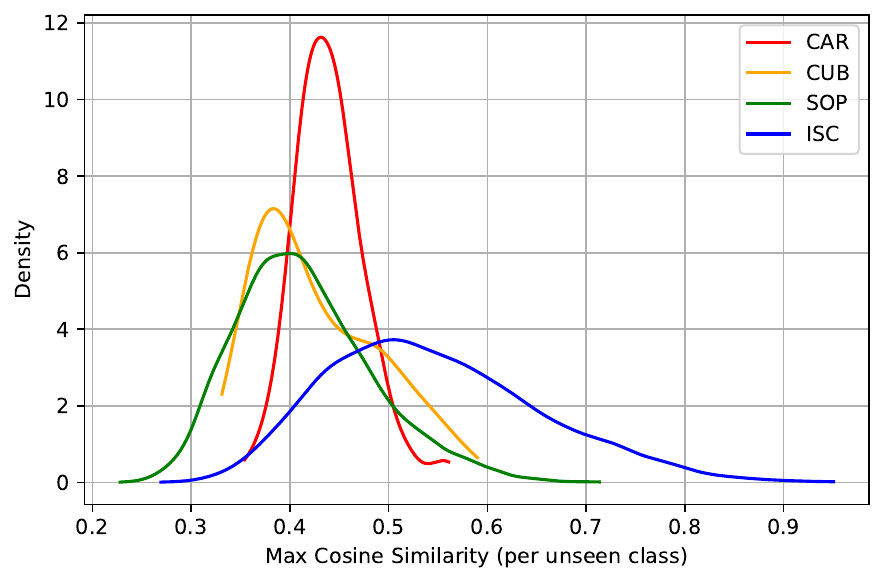}
    \caption*{ISC Trained, Seed 1}
  \end{minipage}
  \hfill
  \begin{minipage}{0.32\textwidth}
    \centering
    \includegraphics[width=\linewidth]{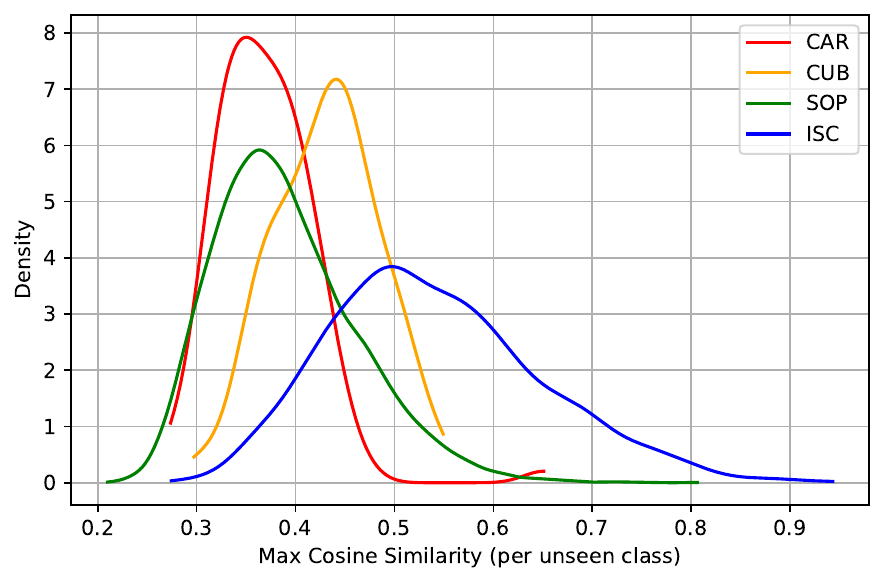}
    \caption*{ISC Trained, Seed 2}
  \end{minipage}
  \vspace{0.2cm}
  \caption{ResNet18 (Pretrained): In most cases, the maximum cosine similarity is higher when the test dataset belongs to the same domain as the training dataset.}
\label{fig_tus_surrogate_test_resnet18_True}
\end{figure}

\begin{figure}[p]
  \centering
  \begin{minipage}{0.32\textwidth}
    \centering
    \includegraphics[width=\linewidth]{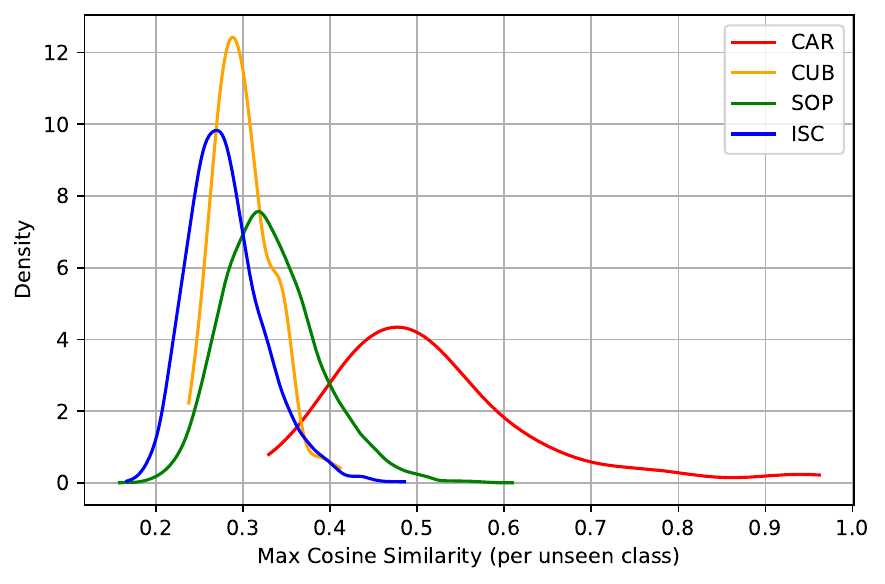}
    \caption*{CAR Trained, Seed 0}
  \end{minipage}
  \hfill
  \begin{minipage}{0.32\textwidth}
    \centering
    \includegraphics[width=\linewidth]{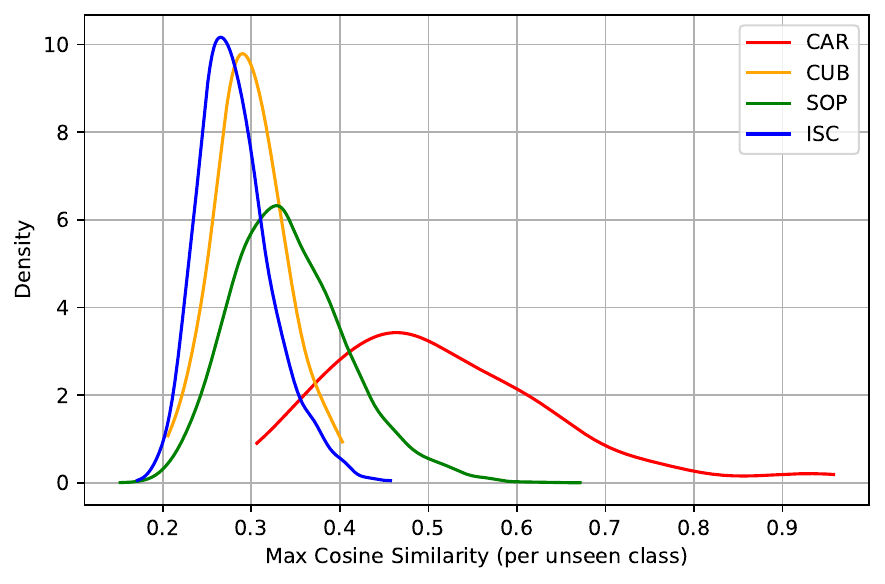}
    \caption*{CAR Trained, Seed 1}
  \end{minipage}
  \hfill
  \begin{minipage}{0.32\textwidth}
    \centering
    \includegraphics[width=\linewidth]{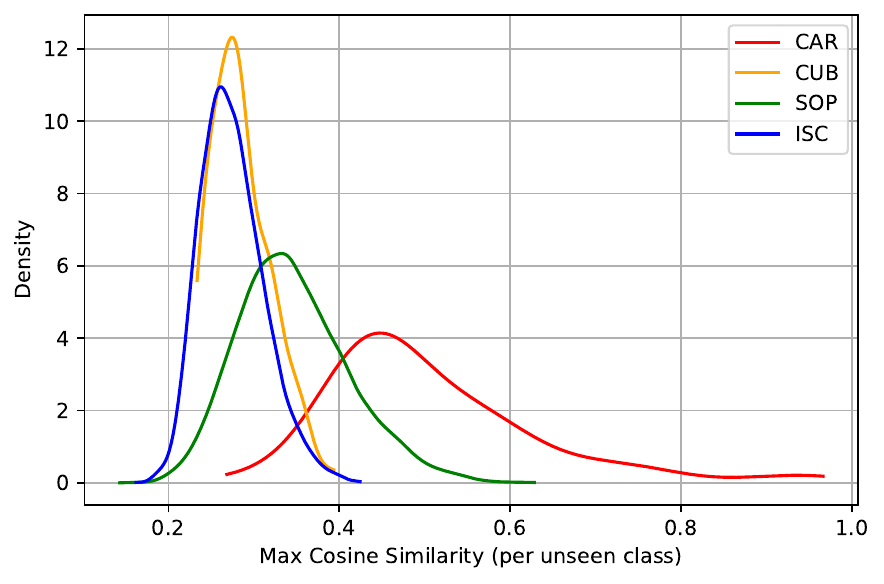}
    \caption*{CAR Trained, Seed 2}
  \end{minipage}
  \vspace{0.2cm}
  \begin{minipage}{0.32\textwidth}
    \centering
    \includegraphics[width=\linewidth]{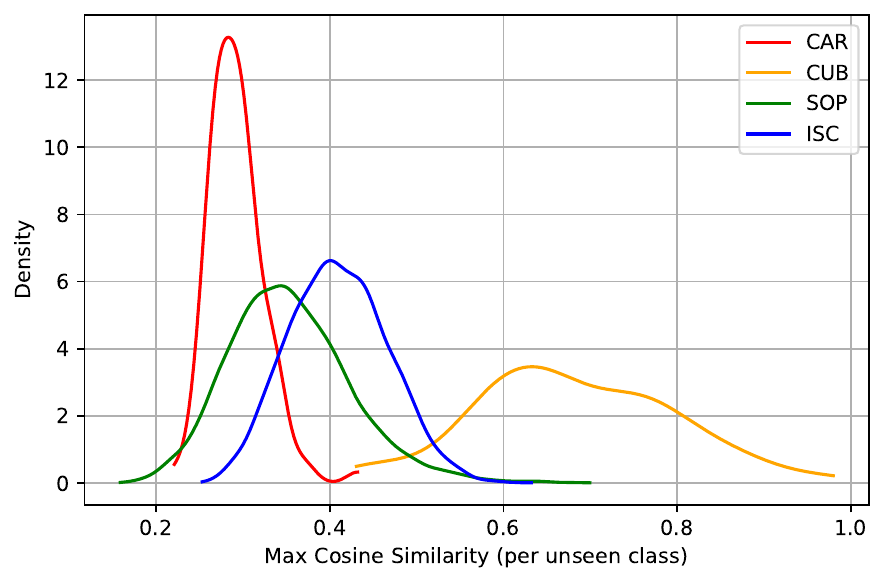}
    \caption*{CUB Trained, Seed 0}
  \end{minipage}
  \hfill
  \begin{minipage}{0.32\textwidth}
    \centering
    \includegraphics[width=\linewidth]{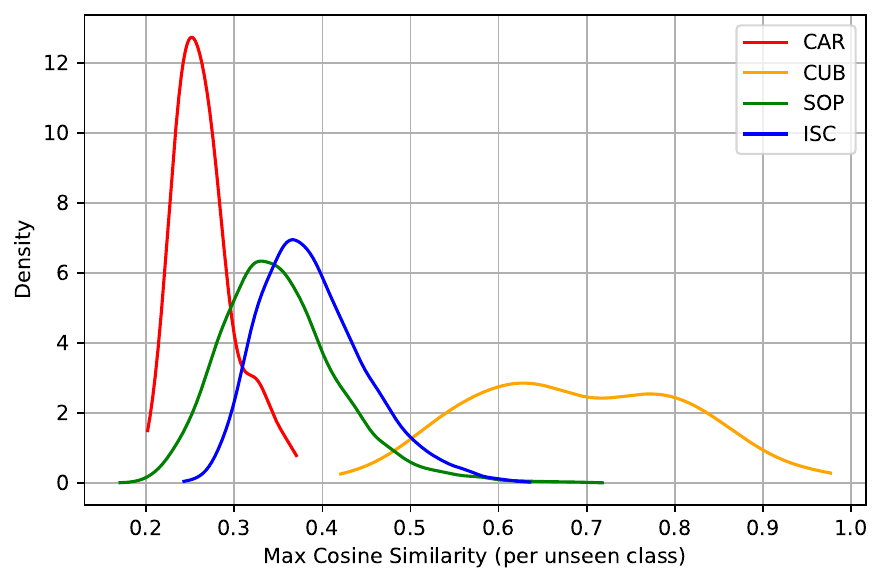}
    \caption*{CUB Trained, Seed 1}
  \end{minipage}
  \hfill
  \begin{minipage}{0.32\textwidth}
    \centering
    \includegraphics[width=\linewidth]{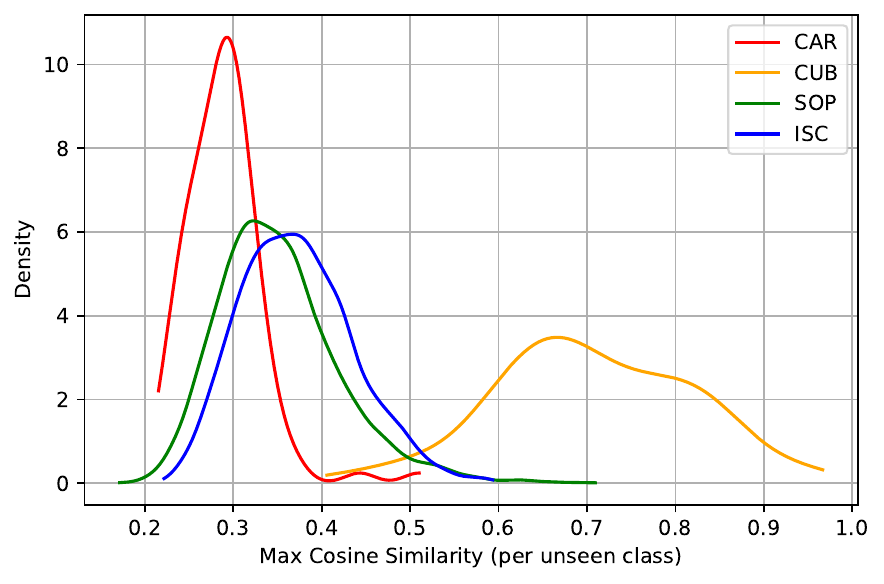}
    \caption*{CUB Trained, Seed 2}
  \end{minipage}
  \vspace{0.2cm}
  \begin{minipage}{0.32\textwidth}
    \centering
    \includegraphics[width=\linewidth]{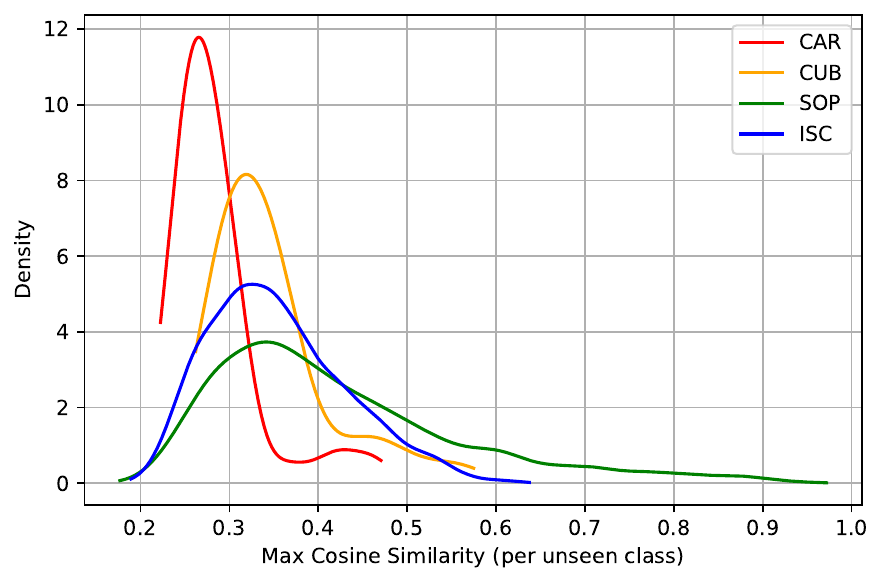}
    \caption*{SOP Trained, Seed 0}
  \end{minipage}
  \hfill
  \begin{minipage}{0.32\textwidth}
    \centering
    \includegraphics[width=\linewidth]{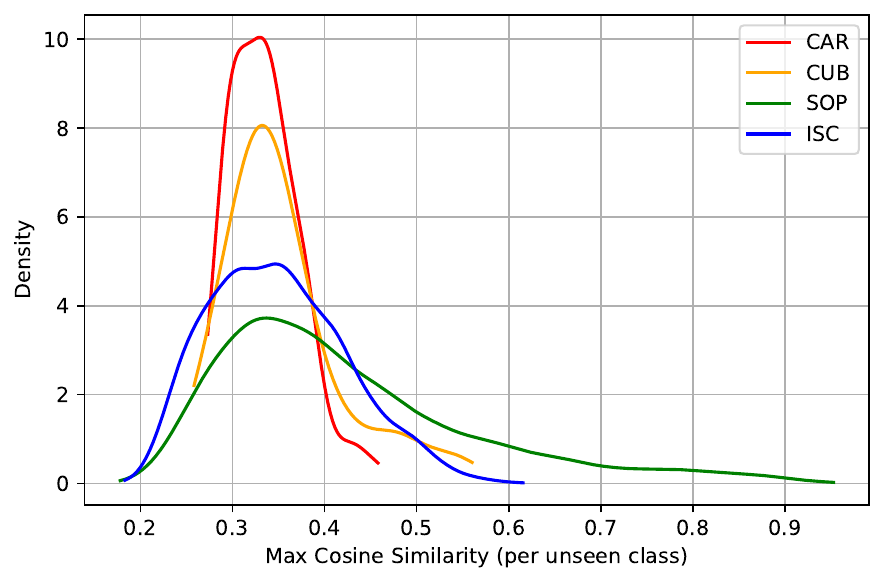}
    \caption*{SOP Trained, Seed 1}
  \end{minipage}
  \hfill
  \begin{minipage}{0.32\textwidth}
    \centering
    \includegraphics[width=\linewidth]{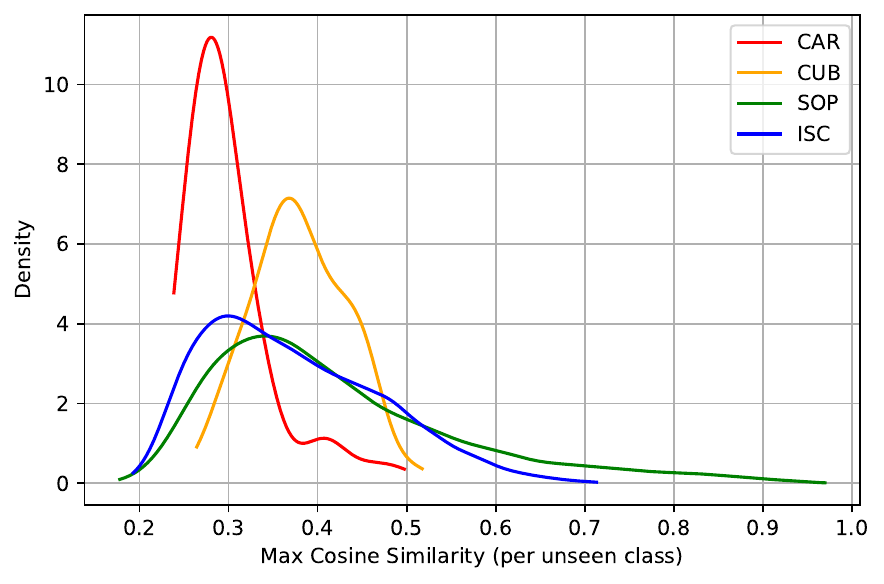}
    \caption*{SOP Trained, Seed 2}
  \end{minipage}
  \vspace{0.2cm}
  \begin{minipage}{0.32\textwidth}
    \centering
    \includegraphics[width=\linewidth]{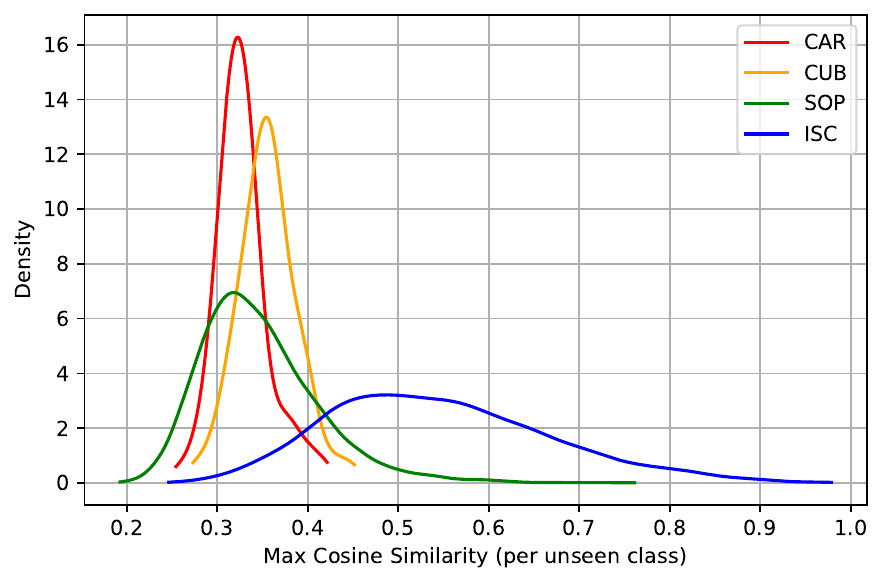}
    \caption*{ISC Trained, Seed 0}
  \end{minipage}
  \hfill
  \begin{minipage}{0.32\textwidth}
    \centering
    \includegraphics[width=\linewidth]{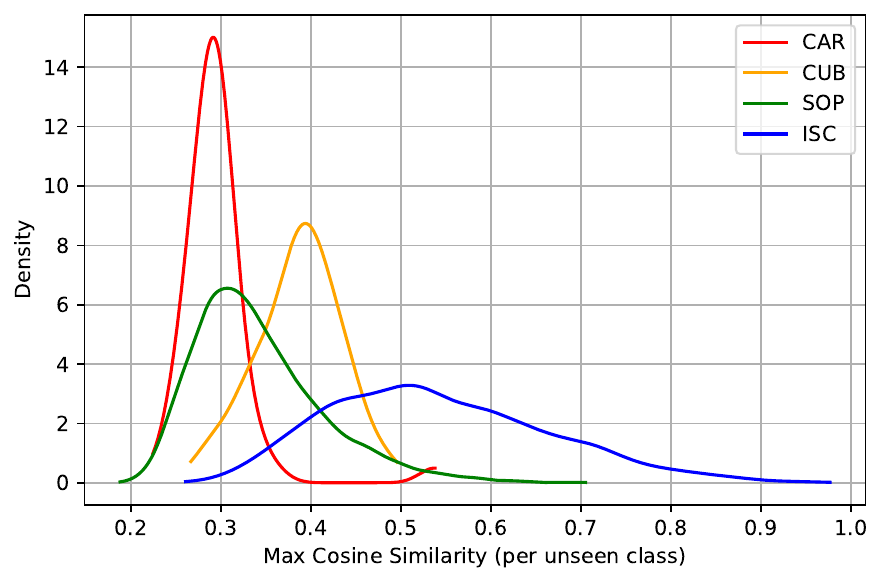}
    \caption*{ISC Trained, Seed 1}
  \end{minipage}
  \hfill
  \begin{minipage}{0.32\textwidth}
    \centering
    \includegraphics[width=\linewidth]{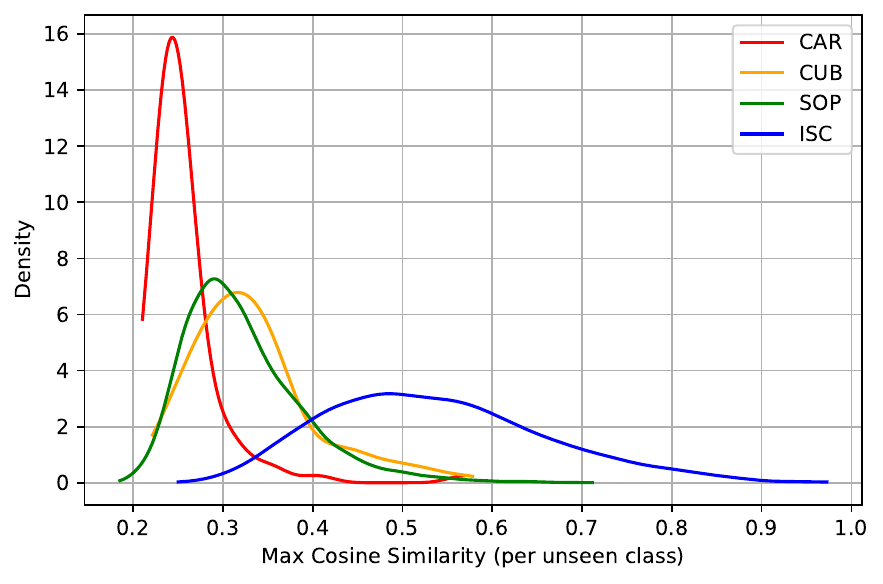}
    \caption*{ISC Trained, Seed 2}
  \end{minipage}
  \vspace{0.2cm}
  \caption{ResNet50 (Pretrained): In most cases, the maximum cosine similarity is higher when the test dataset belongs to the same domain as the training dataset.}
\label{fig_tus_surrogate_test_resnet50_True}
\end{figure}

\begin{sidewaystable}[p]
\renewcommand{\arraystretch}{0.9}
\centering
\caption{Relationship between \textit{train–unseen similarity} and semantic similarity, with the maximum value highlighted in each row. In a model trained on a single domain, the \textit{train–unseen similarity} is mostly highest for the test data that is most semantically similar.}
\label{tab_tussem_val}
\begin{minipage}{\textwidth}
	\centering
 \hspace{-1.9cm}
\begin{minipage}{\textwidth}
    \centering
    \caption*{ResNet18 (Randomly Initialized)}
\begin{tabular}{ccccccccc}
\hline
\textbf{Train$\downarrow$\textbackslash Test $\rightarrow$} & \multicolumn{2}{c}{CAR}                & \multicolumn{2}{c}{CUB}                & \multicolumn{2}{c}{SOP}                & \multicolumn{2}{c}{ISC}                \\
                                                                  & median        & mean$\pm$std           & median        & mean$\pm$std           & median        & mean$\pm$std           & median        & mean$\pm$std           \\ \hline
CAR                                                               & \textbf{0.80} & \textbf{0.78$\pm$0.09} & 0.58          & 0.58$\pm$0.09          & 0.53          & 0.53$\pm$0.10          & 0.59          & 0.59$\pm$0.06          \\
CUB                                                               & 0.68          & 0.68$\pm$0.07          & \textbf{0.85} & \textbf{0.84$\pm$0.07} & 0.61          & 0.60$\pm$0.13          & 0.43          & 0.44$\pm$0.08          \\
SOP                                                               & 0.64          & 0.64$\pm$0.06          & 0.67          & 0.67$\pm$0.06          & \textit{0.68} & \textit{0.69$\pm$0.10} & \textbf{0.70} & \textbf{0.70$\pm$0.08} \\
ISC                                                               & 0.57          & 0.57$\pm$0.04          & 0.58          & 0.59$\pm$0.07          & 0.57          & 0.58$\pm$0.08          & \textbf{0.69} & \textbf{0.69$\pm$0.09}  \\\hline
\end{tabular}
\end{minipage}
\vfill
 \hspace{-1.9cm}
\begin{minipage}{\textwidth}
\caption*{ResNet50 (Randomly Initialized)}
\centering
\begin{tabular}{ccccccccc}
\hline
\textbf{Train$\downarrow$\textbackslash Test $\rightarrow$} & \multicolumn{2}{c}{CAR}                & \multicolumn{2}{c}{CUB}                & \multicolumn{2}{c}{SOP}                & \multicolumn{2}{c}{ISC}                \\
                                                                  & median        & mean$\pm$std           & median        & mean$\pm$std           & median                 & mean$\pm$std                    & median        & mean$\pm$std           \\ \hline
CAR                                                               & \textbf{0.83} & \textbf{0.82$\pm$0.08} & 0.62          & 0.61$\pm$0.08          & 0.54                   & 0.54$\pm$0.11                   & 0.55          & 0.54$\pm$0.07          \\
CUB                                                               & 0.85 & 0.83$\pm$0.08 & \textbf{0.95} & \textbf{0.94$\pm$0.05} & 0.76          & 0.73$\pm$0.15          & 0.52          & 0.52$\pm$0.07          \\
SOP                                                               & 0.59          & 0.59$\pm$0.07          & \textit{0.62}          & 0.61$\pm$0.07          & \textit{0.62} & \textit{0.63$\pm$0.11} & \textbf{0.70} & \textbf{0.69$\pm$0.08} \\
ISC                                                               & 0.57          & 0.57$\pm$0.03          & 0.67          & 0.67$\pm$0.06          & 0.59                   & 0.60$\pm$0.08                   & \textbf{0.72} & \textbf{0.72$\pm$0.08}  \\\hline
\end{tabular}
\end{minipage}
\vfill
\hspace{-1.9cm}
\begin{minipage}{\textwidth}
    \centering
    \caption*{ResNet18 (ImageNet 1K Pretrained)}
\begin{tabular}{ccccccccc}
\hline
\textbf{Train$\downarrow$\textbackslash Test $\rightarrow$} & \multicolumn{2}{c}{CAR}                & \multicolumn{2}{c}{CUB}                & \multicolumn{2}{c}{SOP}                & \multicolumn{2}{c}{ISC}                \\ 
                                                                  & median        & mean$\pm$std           & median        & mean$\pm$std           & median                 & mean$\pm$std                    & median        & mean$\pm$std           \\ \hline
CAR                                                               & \textbf{0.51} & \textbf{0.53$\pm$0.13} & 0.33          & 0.33$\pm$0.04          & 0.35                   & 0.35$\pm$0.06                   & 0.32          & 0.32$\pm$0.04          \\
CUB                                                               & 0.23 & 0.23$\pm$0.04 & \textbf{0.67} & \textbf{0.67$\pm$0.12} & 0.30          & 0.31$\pm$0.06          & 0.34          & 0.35$\pm$0.05          \\
SOP                                                               & 0.31          & 0.32$\pm$0.04          & \textbf{0.39}          & \textbf{0.39$\pm$0.05}          & \textit{0.36} & \textbf{0.39$\pm$0.11} & 0.31 & 0.31$\pm$0.05 \\
ISC                                                               & 0.38          & 0.39$\pm$0.04          & 0.40          & 0.41$\pm$0.06          & 0.38          & 0.39$\pm$0.07          & \textbf{0.53} & \textbf{0.54$\pm$0.11}  \\\hline
\end{tabular}
\end{minipage}
\vfill
\hspace{-1.9cm}
    \begin{minipage}{\textwidth}
    \centering
    \caption*{ResNet50 (ImageNet 1K Pretrained)}
\begin{tabular}{ccccccccc}
\hline
\textbf{Train$\downarrow$\textbackslash Test $\rightarrow$} & \multicolumn{2}{c}{CAR}                & \multicolumn{2}{c}{CUB}                & \multicolumn{2}{c}{SOP}                & \multicolumn{2}{c}{ISC}                \\ 
                                                                  & median        & mean$\pm$std           & median        & mean$\pm$std           & median                 & mean$\pm$std                    & median        & mean$\pm$std           \\ \hline
CAR                                                               & \textbf{0.48} & \textbf{0.51$\pm$0.12} & 0.29          & 0.29$\pm$0.04          & 0.33                   & 0.34$\pm$0.06                   & 0.27          & 0.28$\pm$0.04          \\
CUB                                                               & 0.28 & 0.28$\pm$0.04 & \textbf{0.68} & \textbf{0.69$\pm$0.12} & 0.35          & 0.35$\pm$0.07          & 0.39          & 0.39$\pm$0.06          \\
SOP                                                               & 0.30          & 0.31$\pm$0.05          & 0.35          & 0.36$\pm$0.06          & \textbf{0.39} & \textbf{0.42$\pm$0.14} & 0.35 & 0.36$\pm$0.08 \\
ISC                                                               & 0.29          & 0.29$\pm$0.04          & 0.35          & 0.36$\pm$0.05          & 0.32          & 0.34$\pm$0.07          & \textbf{0.53} & \textbf{0.54$\pm$0.12} \\\hline
\end{tabular}
\end{minipage}
\end{minipage}
\end{sidewaystable}

\clearpage

\begin{sidewaystable}[ht]
    \begin{minipage}{\textwidth}
        \centering
        \caption{Table results for Expr. \RNum{4}. In all cases, training with the corresponding domain data resulted in the best test performance.}
        \begin{minipage}{\textwidth}
            \centering
        \caption*{ResNet18 (Randomly Initialized)}
            \begin{tabular}{l|cccc} \hline
\textbf{Train$\downarrow$\textbackslash Test $\rightarrow$}          & CAR                       & CUB                       & SOP                       & ISC                       \\ \hline
CAR      & \underline{ 26.9709$\pm$2.89}    & 8.9242$\pm$1.85           & 27.6459$\pm$0.18          & 19.7552$\pm$0.17          \\
CAR+I(V) & \cellcolor[HTML]{D5F5D5}\textbf{44.8653$\pm$5.00} & 11.1017$\pm$2.28          & 31.3428$\pm$0.09          & 20.9156$\pm$0.67          \\
CUB      & 14.1270$\pm$0.17          & \underline{ 12.5366$\pm$1.45}    & 29.9312$\pm$1.62          & 18.6831$\pm$1.18          \\
CUB+I(B) & 14.1885$\pm$0.62          & \cellcolor[HTML]{D5F5D5}\textbf{13.9433$\pm$1.76} & 30.3902$\pm$0.68          & 19.5329$\pm$1.00          \\
SOP      & 17.5050$\pm$1.49          & 9.8132$\pm$0.93           & \cellcolor[HTML]{D5F5D5}\textbf{36.6247$\pm$1.22} & 30.8448$\pm$2.27          \\
SOP+I(P) & 17.3082$\pm$1.02          & 9.4812$\pm$1.73           & \underline{ 36.8302$\pm$1.28}    & 32.1444$\pm$1.79          \\
ISC      & 14.1680$\pm$1.43          & 8.3446$\pm$1.89           & 31.3990$\pm$2.66          & \cellcolor[HTML]{D5F5D5}\textbf{47.8817$\pm$3.09} \\
ISC+I(C) & 14.1557$\pm$1.20          & 7.7538$\pm$1.43           & 31.1632$\pm$1.60          & \underline{ 47.7550$\pm$3.13}   \\
         \hline                               
            \end{tabular}
        \end{minipage}
    \hfill
        \begin{minipage}{\textwidth}
            \caption*{ResNet50 (Randomly Initialized)}
            \centering
            \begin{tabular}{l|cccc} \hline
\textbf{Train$\downarrow$\textbackslash Test $\rightarrow$}          & CAR                       & CUB                      & SOP                       & ISC                       \\ \hline
CAR      & \underline{ 20.9609$\pm$4.26}    & 6.7466$\pm$1.63          & 25.9485$\pm$1.99          & 14.8615$\pm$3.33          \\
CAR+I(V) & \cellcolor[HTML]{D5F5D5}\textbf{31.6566$\pm$1.05} & 9.9201$\pm$1.11          & 30.9257$\pm$1.21          & 19.1651$\pm$1.04          \\
CUB      & 7.3341$\pm$1.14           & 6.5946$\pm$2.31          & 19.2065$\pm$0.64          & 10.0050$\pm$0.93          \\
CUB+I(B) & 7.4120$\pm$0.12           & 6.6340$\pm$1.21          & 20.4285$\pm$2.26          & 10.8672$\pm$2.83          \\
SOP      & 18.1732$\pm$1.03          & \cellcolor[HTML]{D5F5D5}\textbf{9.8019$\pm$2.07} & \underline{ 37.5448$\pm$0.33}    & 29.7677$\pm$1.96          \\
SOP+I(P) & 17.4107$\pm$0.69          & \underline{ 9.7738$\pm$1.38}    & \cellcolor[HTML]{D5F5D5}\textbf{38.2880$\pm$0.59} & 30.6237$\pm$1.23          \\
ISC      & 11.7739$\pm$1.36          & 6.7578$\pm$1.50          & 28.6343$\pm$1.50          & \underline{ 47.3624$\pm$1.34}    \\
ISC+I(C) & 12.2576$\pm$1.20          & 7.3093$\pm$1.61          & 30.3984$\pm$0.97          & \cellcolor[HTML]{D5F5D5}\textbf{49.9217$\pm$3.57} \\
            \hline                              
            \end{tabular}
        \end{minipage}
        \label{tab_heatmap_backdata1}
    \end{minipage}
\end{sidewaystable}

\begin{sidewaystable}[ht]
        \begin{minipage}{\textwidth}
            \centering 
            \caption{Table results for Expr. \RNum{4}. In the most cases, training with the corresponding domain data resulted in the best test performance.}
    \begin{minipage}{\textwidth}
    \caption*{ResNet18 (ImageNet 1K Pretrained)}
    \centering
    \begin{tabular}{l|cccc} \hline
\textbf{Train$\downarrow$\textbackslash Test $\rightarrow$}          & CAR                       & CUB                             & SOP                             & ISC                       \\ \hline
CAR      & \cellcolor[HTML]{D5F5D5}\textbf{89.5421$\pm$2.37} & 15.0180$\pm$4.31                & 38.6362$\pm$0.96                & 21.0411$\pm$1.55          \\
CAR+I(V) & \underline{89.1280$\pm$2.62}    & 18.3772$\pm$6.12                & 40.7116$\pm$0.70                & 22.4612$\pm$1.42          \\
CUB      & 44.4636$\pm$8.42          & \cellcolor[HTML]{D5F5D5} \textbf{60.4096$\pm$5.84}       & \cellcolor[HTML]{D5F5D5}\textbf{49.2369$\pm$0.46}       & 26.3188$\pm$1.09          \\
CUB+I(B) & 43.9511$\pm$8.04          & \underline{60.1227$\pm$6.29} & 48.2089$\pm$0.66                & 24.4776$\pm$2.55          \\
SOP      & 40.3640$\pm$2.06          & 19.6433$\pm$4.03                & \underline{49.0204$\pm$0.65} & 31.7294$\pm$0.78          \\
SOP+I(P) & 40.6346$\pm$0.82          & 19.6264$\pm$3.60                & 48.8414$\pm$1.09                & 31.5741$\pm$2.91          \\
ISC      & 22.3589$\pm$0.96          & 11.1467$\pm$2.37                & 43.6862$\pm$1.69                & \cellcolor[HTML]{D5F5D5}\textbf{71.6921$\pm$0.49} \\
ISC+I(C) & 22.5065$\pm$2.90          & 11.3324$\pm$1.42                & 42.6812$\pm$3.22                & \underline{ 70.4721$\pm$0.75}    \\
    \hline                               
    \end{tabular}
    \end{minipage}
    \hfill
    \begin{minipage}{\textwidth}
    \caption*{ResNet50 (ImageNet 1K Pretrained)}
    \centering
    \begin{tabular}{l|cccc} \hline
\textbf{Train$\downarrow$\textbackslash Test $\rightarrow$}          & CAR                       & CUB                       & SOP                       & ISC                       \\ \hline
CAR      & \cellcolor[HTML]{D5F5D5}\textbf{92.7069$\pm$1.68} & 19.8458$\pm$8.36          & 41.9793$\pm$2.20          & 22.4363$\pm$4.95          \\
CAR+I(V) & \underline{ 92.5019$\pm$1.46}    & 22.9856$\pm$8.93          & 43.8988$\pm$1.74          & 22.5407$\pm$4.13          \\
CUB      & 43.8814$\pm$11.40         & \cellcolor[HTML]{D5F5D5}\textbf{64.0558$\pm$5.57} & 48.4447$\pm$0.66          & 25.2143$\pm$2.87          \\
CUB+I(B) & 40.0853$\pm$10.21         & \underline{ 63.2287$\pm$5.81}    & 45.6481$\pm$0.15          & 21.6412$\pm$2.57          \\
SOP      & 49.8955$\pm$2.81          & 28.6743$\pm$5.80          & \underline{ 63.8398$\pm$0.97}    & 36.6294$\pm$0.78          \\
SOP+I(P) & 51.0269$\pm$3.89          & 29.6309$\pm$6.06          & \cellcolor[HTML]{D5F5D5}\textbf{63.9213$\pm$0.23} & 36.2244$\pm$0.76          \\
ISC      & 24.5480$\pm$2.59          & 14.8042$\pm$1.82          & 54.5414$\pm$0.71          & \underline{ 86.7164$\pm$0.63}    \\
ISC+I(C) & 25.9419$\pm$2.90          & 14.4609$\pm$2.10          & 52.1762$\pm$1.38          & \cellcolor[HTML]{D5F5D5}\textbf{87.3562$\pm$0.35}    \\
    \hline                            
    \end{tabular}
    \end{minipage}
\label{tab_heatmap_backdata2}
\end{minipage}
\end{sidewaystable}

\begin{table}[ht]
\begin{minipage}{\textwidth}
	\centering
	\caption{Table of Expr. \RNum{4} Results with \textit{Separability} Measurements. In all cases, training with the corresponding domain data resulted in the best \textit{Separability}.}
\begin{minipage}{\textwidth}
    \centering
    \caption*{ResNet18 (Randomly Initialized)}
\begin{tabular}{c|cccc}
\hline
\textbf{Train$\downarrow$\textbackslash Test $\rightarrow$}  & CAR                     & CUB                     & SOP                     & ISC                     \\ \hline  
CAR                                                               & \cellcolor[HTML]{D5F5D5} \textbf{-0.25$\pm$0.12} & -0.63$\pm$0.12          & -0.29$\pm$0.10          & -0.82$\pm$0.07          \\
CUB                                                               & -0.75$\pm$0.12          & \cellcolor[HTML]{D5F5D5} \textbf{-0.28$\pm$0.19} & -0.14$\pm$0.11          & -0.81$\pm$0.06          \\
SOP                                                               & -0.69$\pm$0.13          & -0.42$\pm$0.13          & \cellcolor[HTML]{D5F5D5} \textbf{-0.01$\pm$0.01} & -0.47$\pm$0.09          \\
ISC                                                               & -0.86$\pm$0.08          & -0.79$\pm$0.08          & -0.28$\pm$0.10          & \cellcolor[HTML]{D5F5D5} \textbf{-0.01$\pm$0.01} \\ \hline  
\end{tabular}
\end{minipage}

\hfill
\begin{minipage}{\textwidth}
\caption*{ResNet50 (Randomly Initialized)}
\centering
\begin{tabular}{c|cccc}
\hline
\textbf{Train$\downarrow$\textbackslash Test $\rightarrow$}  & CAR                     & CUB                     & SOP                     & ISC                     \\ \hline  
CAR                                                               & \cellcolor[HTML]{D5F5D5} \textbf{-0.28$\pm$0.12} & -0.72$\pm$0.13          & -0.29$\pm$0.10          & -0.81$\pm$0.06          \\
CUB                                                               & -0.71$\pm$0.15          & \cellcolor[HTML]{D5F5D5} \textbf{-0.36$\pm$0.27} & -0.10$\pm$0.11          & -0.88$\pm$0.06          \\
SOP                                                               & -0.67$\pm$0.12          & -0.37$\pm$0.12          & \cellcolor[HTML]{D5F5D5} \textbf{-0.01$\pm$0.01} & -0.46$\pm$0.09          \\
ISC                                                               & -0.90$\pm$0.05          & -0.83$\pm$0.07          & -0.30$\pm$0.10          & \cellcolor[HTML]{D5F5D5} \textbf{-0.01$\pm$0.01} \\ \hline  
\end{tabular}
\end{minipage}

        \vfill
    \begin{minipage}{\textwidth}
    \centering
    \caption*{ResNet18 (ImageNet 1K Pretrained)}
    
\begin{tabular}{c|cccc}
\hline
\textbf{Train$\downarrow$\textbackslash Test $\rightarrow$}  & CAR                     & CUB                     & SOP                     & ISC                     \\ \hline  
CAR                                                               & \cellcolor[HTML]{D5F5D5} \textbf{-0.09$\pm$0.05} & -0.85$\pm$0.04          & -0.36$\pm$0.06          & -0.76$\pm$0.05          \\
CUB                                                               & -0.84$\pm$0.04          & \cellcolor[HTML]{D5F5D5} \textbf{-0.21$\pm$0.13} & -0.37$\pm$0.05          & -0.67$\pm$0.06          \\
SOP                                                               & -0.64$\pm$0.08          & -0.47$\pm$0.08          & \cellcolor[HTML]{D5F5D5} \textbf{-0.01$\pm$0.01} & -0.28$\pm$0.06          \\
ISC                                                               & -0.82$\pm$0.09          & -0.75$\pm$0.07          & -0.22$\pm$0.08          &  \cellcolor[HTML]{D5F5D5} \textbf{-0.01$\pm$0.01} \\ \hline  
\end{tabular}
\end{minipage}

    \hfill
    \begin{minipage}{\textwidth}
    \centering
    \caption*{ResNet50 (ImageNet 1K Pretrained)}
\begin{tabular}{c|cccc}
\hline
\textbf{Train$\downarrow$\textbackslash Test $\rightarrow$}  & CAR                     & CUB                     & SOP                     & ISC                     \\ \hline  
CAR                                                               & \cellcolor[HTML]{D5F5D5} \textbf{-0.10$\pm$0.05} & -0.83$\pm$0.04          & -0.34$\pm$0.06          & -0.68$\pm$0.05          \\
CUB                                                               & -0.85$\pm$0.04          & \cellcolor[HTML]{D5F5D5} \textbf{-0.28$\pm$0.12} & -0.39$\pm$0.06          & -0.73$\pm$0.05          \\
SOP                                                               & -0.71$\pm$0.09          & -0.54$\pm$0.08          & \cellcolor[HTML]{D5F5D5} \textbf{-0.01$\pm$0.00} & -0.40$\pm$0.08          \\
ISC                                                               & -0.86$\pm$0.08          & -0.77$\pm$0.05          & -0.25$\pm$0.07          & \cellcolor[HTML]{D5F5D5} \textbf{-0.01$\pm$0.00} \\ \hline  
\end{tabular}
\end{minipage}

\label{tab_sep_rebuttal_expr4}
\end{minipage}
\end{table}

\begin{table}[ht]
\begin{minipage}{\textwidth}
	\centering
	\caption{Table results of performance for Expr. \RNum{5}. The performance of D and D+I(Sub) is comparable to that of D+I, despite D+I having a larger number of classes.}
    \begin{minipage}{\textwidth}
    \centering
    \caption*{ResNet18 (Randomly Initialized)}
        \begin{tabular}{c|cccc}
        \hline
\textbf{Train$\downarrow$\textbackslash Test $\rightarrow$}         & CAR                     & CUB                     & SOP                     & ISC                     \\ \hline 
D        & 26.97$\pm$2.89          & 12.54$\pm$1.45          & 36.62$\pm$1.22          & \cellcolor[HTML]{D5F5D5}\textbf{47.88$\pm$3.09} \\
D+I(Sub) & \cellcolor[HTML]{D5F5D5}\textbf{44.87$\pm$5.00} & 13.94$\pm$1.76          & \cellcolor[HTML]{D5F5D5}\textbf{36.83$\pm$1.28} & 47.76$\pm$3.13          \\\hline \hline
D+I      & 31.61$\pm$1.62          & \cellcolor[HTML]{D5F5D5}\textbf{14.11$\pm$0.10} & 36.62$\pm$0.88          & 44.82$\pm$0.55         \\ \hline 

    \end{tabular}
    \end{minipage}
    \hfill
    \begin{minipage}{\textwidth}
    \caption*{ResNet50 (Randomly Initialized)}
    \centering
        \begin{tabular}{c|cccc}
        \hline
\textbf{Train$\downarrow$\textbackslash Test $\rightarrow$}        & CAR                     & CUB                    & SOP                     & ISC                      \\\hline 
D        & 20.96$\pm$4.26          & 6.59$\pm$2.31          & 37.54$\pm$0.33          & 47.36$\pm$1.34           \\
D+I(Sub) & \cellcolor[HTML]{D5F5D5}\textbf{31.66$\pm$1.05} & 6.63$\pm$1.21          & \cellcolor[HTML]{D5F5D5}\textbf{38.29$\pm$0.59} & 49.92$\pm$3.57           \\ \hline \hline 
D+I      & 32.85$\pm$0.53          & \cellcolor[HTML]{D5F5D5}\textbf{9.70$\pm$0.26} & 37.32$\pm$0.69          & \cellcolor[HTML]{D5F5D5}\textbf{55.92$\pm$11.32}  \\ \hline 
        \end{tabular}
    \end{minipage}
    \vfill
    \begin{minipage}{\textwidth}
    \centering
    \caption*{ResNet18 (ImageNet 1K Pretrained)}
        \begin{tabular}{c|cccc}
                \hline
\textbf{Train$\downarrow$\textbackslash Test $\rightarrow$}         & CAR                     & CUB                     & SOP                     & ISC                     \\ \hline
D        & \cellcolor[HTML]{D5F5D5}\textbf{89.54$\pm$2.37} & \cellcolor[HTML]{D5F5D5}\textbf{60.41$\pm$5.84} & \cellcolor[HTML]{D5F5D5}\textbf{49.02$\pm$0.65} & \cellcolor[HTML]{D5F5D5}\textbf{71.69$\pm$0.48} \\
D+I(Sub) & 89.13$\pm$2.62          & 60.12$\pm$6.29          & 48.84$\pm$1.09          & 70.47$\pm$0.75          \\ \hline \hline
D+I      & 76.02$\pm$0.42          & 53.69$\pm$0.52          & 47.35$\pm$0.93          & 68.30$\pm$1.17          \\ \hline
        \end{tabular}
    \end{minipage}
    \hfill
        \begin{minipage}{\textwidth}
        \centering
        \caption*{ResNet50 (ImageNet 1K Pretrained)}
        \begin{tabular}{c|cccc}
        \hline
\textbf{Train$\downarrow$\textbackslash Test $\rightarrow$}        & CAR                     & CUB                     & SOP                     & ISC                     \\ \hline
D        & \cellcolor[HTML]{D5F5D5} \textbf{92.71$\pm$1.68} & \cellcolor[HTML]{D5F5D5} \textbf{64.06$\pm$5.57} & 63.84$\pm$0.97          & 86.72$\pm$0.63          \\
D+I(Sub) & 92.50$\pm$1.46          & 63.23$\pm$5.81          & \cellcolor[HTML]{D5F5D5}\textbf{63.92$\pm$0.23} & \cellcolor[HTML]{D5F5D5}\textbf{87.36$\pm$0.35} \\ \hline \hline
D+I      & 75.19$\pm$0.79          & 46.48$\pm$0.51          & 63.68$\pm$0.23          & 79.47$\pm$9.09             \\ \hline  
        \end{tabular}
    \end{minipage}
\label{tab_bar_backdata}
\end{minipage}
\end{table}

\begin{table}[p!]
\centering
\caption{Expr. \RNum{7} from ResNet18 (Randomly Initialized). Column Original indicates the Recall@1 performance of the original trained model when neither treatment nor random removal is applied. Column $\Delta$ indicates the difference between Treatement and Random Recall@1 score.}
\label{octa_1}
\begin{tabular}{cl||cccc}
\hline
Test & Train  & Treatment  & Random  & $\Delta$                     & Original \\ \hline \hline
    \multirow{4}{*}{CAR Test} & CAR      & 42.57 $\pm$ 1.59 & 40.42 $\pm$ 2.23 & \cellcolor[HTML]{D5F5D5} 2.14 $\pm$ 2.74  & 23.83 \\
                              & I(V)     & 32.96 $\pm$ 1.23 & 27.93 $\pm$ 3.98 & \cellcolor[HTML]{D5F5D5} 5.02 $\pm$ 4.17  & 11.17 \\
                              & CAR+I(V) & 56.16 $\pm$ 1.60 & 56.67 $\pm$ 1.21 & -0.51 $\pm$ 2.00 & 39.22 \\
                              & In       & 41.43 $\pm$ 0.88 & 38.65 $\pm$ 2.42 & \cellcolor[HTML]{D5F5D5} 2.77 $\pm$ 2.57  & 25.70 \\
    \multirow{4}{*}{CUB Test} & CUB      & 24.56 $\pm$ 1.22 & 21.46 $\pm$ 2.57 & \cellcolor[HTML]{D5F5D5} 3.10 $\pm$ 2.85  & 10.89 \\
                              & I(B)     & 21.56 $\pm$ 2.07 & 18.68 $\pm$ 1.33 & \cellcolor[HTML]{D5F5D5} 2.88 $\pm$ 2.46  & 6.40  \\
                              & CUB+I(B) & 19.97 $\pm$ 1.33 & 18.93 $\pm$ 2.09 & \cellcolor[HTML]{D5F5D5} 1.04 $\pm$ 2.48  & 12.05 \\
                              & In       & 37.66 $\pm$ 0.87 & 32.92 $\pm$ 1.53 & \cellcolor[HTML]{D5F5D5} 4.74 $\pm$ 1.76  & 21.49 \\
    \multirow{4}{*}{SOP Test} & SOP      & 41.63 $\pm$ 0.22 & 41.49 $\pm$ 0.21 & \cellcolor[HTML]{D5F5D5} 0.15 $\pm$ 0.30  & 48.87 \\
                              & I(P)     & 50.70 $\pm$ 2.50 & 49.30 $\pm$ 2.25 & \cellcolor[HTML]{D5F5D5} 1.40 $\pm$ 3.37  & 18.23 \\
                              & SOP+I(P) & 44.59 $\pm$ 0.19 & 44.57 $\pm$ 0.46 & \cellcolor[HTML]{D5F5D5} 0.02 $\pm$ 0.50  & 48.70 \\
                              & In       & 52.24 $\pm$ 0.24 & 52.71 $\pm$ 0.76 & -0.48 $\pm$ 0.80 & 24.75 \\
    \multirow{4}{*}{ISC Test} & ISC      & 63.51 $\pm$ 0.47 & 62.37 $\pm$ 0.47 & \cellcolor[HTML]{D5F5D5} 1.14 $\pm$ 0.67  & 37.90 \\
                              & I(C)     & 61.43 $\pm$ 3.65 & 52.54 $\pm$ 1.84 & \cellcolor[HTML]{D5F5D5} 8.89 $\pm$ 4.09  & 31.29 \\
                              & ISC+I(C) & 56.81 $\pm$ 0.59 & 56.10 $\pm$ 0.38 & \cellcolor[HTML]{D5F5D5} 0.71 $\pm$ 0.70  & 37.20 \\
                              & In       & 45.25 $\pm$ 1.59 & 45.43 $\pm$ 1.56 & -0.17 $\pm$ 2.23 & 38.82 \\ \hline
\multicolumn{4}{l}{Average Improvement} & 2.05 & \\ 
\multicolumn{4}{l}{Success Rate} &  0.8125  & \\ \hline
\end{tabular}
\end{table}

\begin{table}[p!]
\centering
\caption{Expr. \RNum{7} from ResNet50 (Randomly Initialized). Column Original indicates the Recall@1 performance of the original trained model when neither treatment nor random removal is applied. Column $\Delta$ indicates the difference between Treatement and Random Recall@1 score.}
\label{octa_2}
\begin{tabular}{cl||cccc}
        \hline
        Test & Train  & Treatment  & Random  & $\Delta$                     & Original \\ \hline \hline
    \multirow{4}{*}{CAR Test} & CAR      & 33.62 $\pm$ 1.89 & 32.66 $\pm$ 1.01 & \cellcolor[HTML]{D5F5D5} 0.97 $\pm$ 2.15  & 20.67 \\
                              & I(V)     & 24.07 $\pm$ 1.29 & 1.30 $\pm$ 0.97  & \cellcolor[HTML]{D5F5D5} 2.77 $\pm$ 1.61  & 10.48 \\
                              & CAR+I(V) & 48.11 $\pm$ 1.36 & 46.02 $\pm$ 1.96 & \cellcolor[HTML]{D5F5D5} 2.09 $\pm$ 2.39  & 32.80 \\
                              & In       & 53.52 $\pm$ 0.98 & 46.75 $\pm$ 2.41 & \cellcolor[HTML]{D5F5D5} 6.77 $\pm$ 2.60  & 30.06 \\
    \multirow{4}{*}{CUB Test} & CUB      & 25.10 $\pm$ 1.90 & 20.28 $\pm$ 2.52 & \cellcolor[HTML]{D5F5D5} 4.82 $\pm$ 3.16  & 3.93  \\
                              & I(B)     & 26.96 $\pm$ 1.40 & 22.31 $\pm$ 2.20 & \cellcolor[HTML]{D5F5D5} 4.64 $\pm$ 2.61  & 3.58  \\
                              & CUB+I(B) & 17.43 $\pm$ 1.22 & 14.76 $\pm$ 1.60 & \cellcolor[HTML]{D5F5D5} 2.67 $\pm$ 2.02  & 5.27  \\
                              & In       & 47.89 $\pm$ 1.15 & 39.48 $\pm$ 1.28 & \cellcolor[HTML]{D5F5D5} 8.42 $\pm$ 1.72  & 28.06 \\
    \multirow{4}{*}{SOP Test} & SOP      & 45.53 $\pm$ 0.42 & 45.70 $\pm$ 0.51 & -0.17 $\pm$ 0.66 & 45.81 \\
                              & I(P)     & 45.02 $\pm$ 2.24 & 45.55 $\pm$ 2.15 & -0.53 $\pm$ 3.10 & 14.46 \\
                              & SOP+I(P) & 44.33 $\pm$ 0.36 & 43.96 $\pm$ 0.50 & \cellcolor[HTML]{D5F5D5} 0.37 $\pm$ 0.61  & 53.18 \\
                              & In       & 59.42 $\pm$ 0.85 & 58.11 $\pm$ 0.76 & \cellcolor[HTML]{D5F5D5} 1.31 $\pm$ 1.14  & 22.85 \\
    \multirow{4}{*}{ISC Test} & ISC      & 64.90 $\pm$ 0.46 & 62.92 $\pm$ 0.57 & \cellcolor[HTML]{D5F5D5} 1.98 $\pm$ 0.73  & 37.50 \\
                              & I(C)     & 55.21 $\pm$ 1.52 & 50.42 $\pm$ 4.59 & \cellcolor[HTML]{D5F5D5} 4.78 $\pm$ 4.84  & 27.16 \\
                              & ISC+I(C) & 65.22 $\pm$ 0.19 & 64.72 $\pm$ 0.66 & \cellcolor[HTML]{D5F5D5} 0.50 $\pm$ 0.69  & 38.12 \\
                              & In       & 44.00 $\pm$ 0.91 & 43.56 $\pm$ 1.12 & -0.44 $\pm$ 1.44 & 42.93 \\ \hline
        \multicolumn{4}{l}{Average Improvement} &                    2.56                     &       \\
        \multicolumn{4}{l}{Success Rate}    &                      0.8125                   &   \\ \hline   
        \end{tabular}
    
\end{table}

\begin{table}[p!]
\centering
\caption{Expr. \RNum{7} from ResNet18 (ImageNet 1K Pretrained). Column Original indicates the Recall@1 performance of the original trained model when neither treatment nor random removal is applied. Column $\Delta$ indicates the difference between Treatement and Random Recall@1 score.}
\label{octa_3}
\begin{tabular}{cl||cccc}
\hline
Test & Train  & Treatment  & Random  & $\Delta$                     & Original \\ \hline \hline
\multirow{4}{*}{CAR Test} & CAR      & 90.30 $\pm$ 0.72 & 90.10 $\pm$ 0.55 & \cellcolor[HTML]{D5F5D5} 0.20 $\pm$ 0.90  & 86.80 \\
                          & I(V)     & 64.40 $\pm$ 3.23 & 65.51 $\pm$ 2.93 & -1.12 $\pm$ 4.37 & 42.10 \\
                          & CAR+I(V) & 91.37 $\pm$ 0.52 & 90.38 $\pm$ 0.63 & \cellcolor[HTML]{D5F5D5} 1.00 $\pm$ 0.82  & 86.10 \\
                          & In       & 74.96 $\pm$ 5.14 & 66.56 $\pm$ 4.02 & \cellcolor[HTML]{D5F5D5} 8.40 $\pm$ 6.52  & 26.00 \\
\multirow{4}{*}{CUB Test} & CUB      & 62.86 $\pm$ 1.53 & 63.36 $\pm$ 2.56 & -0.50 $\pm$ 2.98 & 53.66 \\
                          & I(B)     & 61.21 $\pm$ 2.40 & 54.89 $\pm$ 1.32 & \cellcolor[HTML]{D5F5D5} 6.32 $\pm$ 2.74  & 34.00 \\
                          & CUB+I(B) & 71.03 $\pm$ 0.86 & 67.02 $\pm$ 1.08 & \cellcolor[HTML]{D5F5D5} 4.01 $\pm$ 1.38  & 52.89 \\
                          & In       & 46.29 $\pm$ 1.05 & 40.73 $\pm$ 3.47 & \cellcolor[HTML]{D5F5D5} 5.57 $\pm$ 3.63  & 30.32 \\
\multirow{4}{*}{SOP Test} & SOP      & 51.65 $\pm$ 0.17 & 50.88 $\pm$ 0.43 & \cellcolor[HTML]{D5F5D5} 0.77 $\pm$ 0.46  & 71.15 \\
                          & I(P)     & 69.91 $\pm$ 0.79 & 68.17 $\pm$ 0.93 & \cellcolor[HTML]{D5F5D5} 1.74 $\pm$ 1.22  & 24.57 \\
                          & SOP+I(P) & 52.58 $\pm$ 0.18 & 51.69 $\pm$ 0.29 & \cellcolor[HTML]{D5F5D5} 0.89 $\pm$ 0.34  & 70.98 \\
                          & In       & 46.92 $\pm$ 0.63 & 45.41 $\pm$ 0.92 & \cellcolor[HTML]{D5F5D5} 1.51 $\pm$ 1.12  & 13.85 \\
\multirow{4}{*}{ISC Test} & ISC      & 76.63 $\pm$ 0.60 & 74.59 $\pm$ 0.62 & \cellcolor[HTML]{D5F5D5} 2.04 $\pm$ 0.86  & 48.27 \\
                          & I(C)     & 71.72 $\pm$ 5.58 & 71.28 $\pm$ 4.24 & \cellcolor[HTML]{D5F5D5} 0.45 $\pm$ 7.01  & 48.38 \\
                          & ISC+I(C) & 78.21 $\pm$ 0.27 & 77.53 $\pm$ 0.49 & \cellcolor[HTML]{D5F5D5} 0.69 $\pm$ 0.56  & 47.75 \\
                          & In       & 30.21 $\pm$ 1.13 & 36.25 $\pm$ 4.05 & -6.04 $\pm$ 4.20 & 30.66 \\ \hline
\multicolumn{4}{l}{Average Improvement} &                   1.62                      &       \\
\multicolumn{4}{l}{Success Rate}    &                         0.8125                 &  \\ \hline    
\end{tabular}
\end{table}

\begin{table}[p!]
\centering
\caption{Expr. \RNum{7} from ResNet50 (ImageNet 1K Pretrained). Column Original indicates the Recall@1 performance of the original trained model when neither treatment nor random removal is applied. Column $\Delta$ indicates the difference between Treatement and Random Recall@1 score.}
\label{octa_4}
\begin{tabular}{cl||cccc}
\hline
Test & Train  & Treatment  & Random  & $\Delta$                     & Original \\ \hline \hline
    \multirow{4}{*}{CAR Test} & CAR      & 95.32 $\pm$ 0.28 & 95.58 $\pm$ 0.70 & -0.26 $\pm$ 0.76 & 90.77 \\
                              & I(V)     & 75.37 $\pm$ 3.98 & 72.97 $\pm$ 3.39 & \cellcolor[HTML]{D5F5D5} 2.39 $\pm$ 5.23  & 40.13 \\
                              & CAR+I(V) & 94.85 $\pm$ 0.93 & 94.82 $\pm$ 0.59 & \cellcolor[HTML]{D5F5D5} 0.03 $\pm$ 1.10  & 90.81 \\
                              & In       & 80.45 $\pm$ 2.26 & 68.57 $\pm$ 5.35 & \cellcolor[HTML]{D5F5D5} 11.88 $\pm$ 5.80 & 32.51 \\
    \multirow{4}{*}{CUB Test} & CUB      & 80.00 $\pm$ 1.45 & 76.05 $\pm$ 1.96 & \cellcolor[HTML]{D5F5D5} 3.96 $\pm$ 2.44  & 57.78 \\
                              & I(B)     & 60.53 $\pm$ 2.72 & 58.16 $\pm$ 1.85 & \cellcolor[HTML]{D5F5D5} 2.37 $\pm$ 3.30  & 33.37 \\
                              & CUB+I(B) & 77.54 $\pm$ 0.54 & 72.83 $\pm$ 1.03 & \cellcolor[HTML]{D5F5D5} 4.70 $\pm$ 1.16  & 56.56 \\
                              & In       & 69.53 $\pm$ 2.10 & 56.82 $\pm$ 3.50 & \cellcolor[HTML]{D5F5D5} 12.71 $\pm$ 4.08 & 35.53 \\
    \multirow{4}{*}{SOP Test} & SOP      & 70.10 $\pm$ 0.20 & 69.59 $\pm$ 0.23 & \cellcolor[HTML]{D5F5D5} 0.51 $\pm$ 0.31  & 87.10 \\
                              & I(P)     & 68.04 $\pm$ 0.92 & 65.75 $\pm$ 1.32 & \cellcolor[HTML]{D5F5D5} 2.29 $\pm$ 1.61  & 24.13 \\
                              & SOP+I(P) & 68.61 $\pm$ 0.09 & 68.06 $\pm$ 0.37 & \cellcolor[HTML]{D5F5D5} 0.55 $\pm$ 0.38  & 87.18 \\
                              & In       & 55.81 $\pm$ 0.61 & 51.94 $\pm$ 1.44 & \cellcolor[HTML]{D5F5D5} 3.87 $\pm$ 1.56  & 8.68  \\
    \multirow{4}{*}{ISC Test} & ISC      & 90.70 $\pm$ 0.13 & 89.85 $\pm$ 0.41 & \cellcolor[HTML]{D5F5D5} 0.85 $\pm$ 0.43  & 62.75 \\
                              & I(C)     & 66.42 $\pm$ 4.51 & 67.06 $\pm$ 3.79 & -0.64 $\pm$ 5.89 & 64.02 \\
                              & ISC+I(C) & 90.85 $\pm$ 0.35 & 89.98 $\pm$ 0.47 & \cellcolor[HTML]{D5F5D5} 0.87 $\pm$ 0.59  & 63.66 \\
                              & In       & 43.15 $\pm$ 3.53 & 40.84 $\pm$ 6.19 & \cellcolor[HTML]{D5F5D5} 2.31 $\pm$ 7.12  & 28.87 \\ \hline
\multicolumn{4}{l}{Average Improvement} &                           3.02                  &       \\
\multicolumn{4}{l}{Success Rate}    &                      0.875                  &   \\ \hline   
\end{tabular}
\end{table}

\begin{sidewaysfigure}[p]
    \centering

    \begin{subfigure}{0.32\textwidth}
        \centering
        \includegraphics[width=\linewidth]{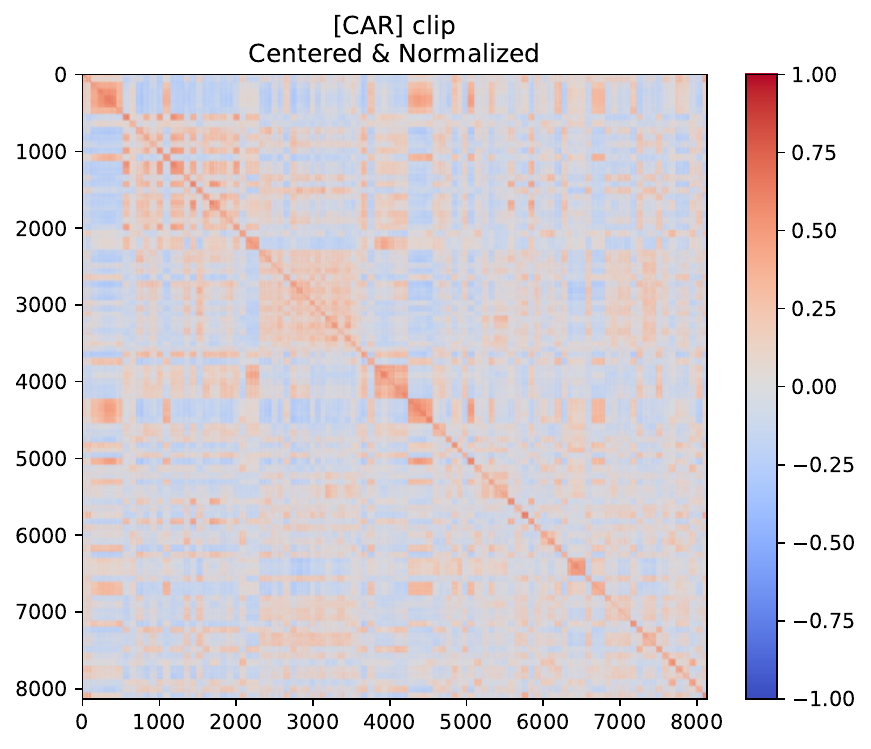}
        \caption{CLIP}
    \end{subfigure}
    \hfill
    \begin{subfigure}{0.32\textwidth}
        \centering
        \includegraphics[width=\linewidth]{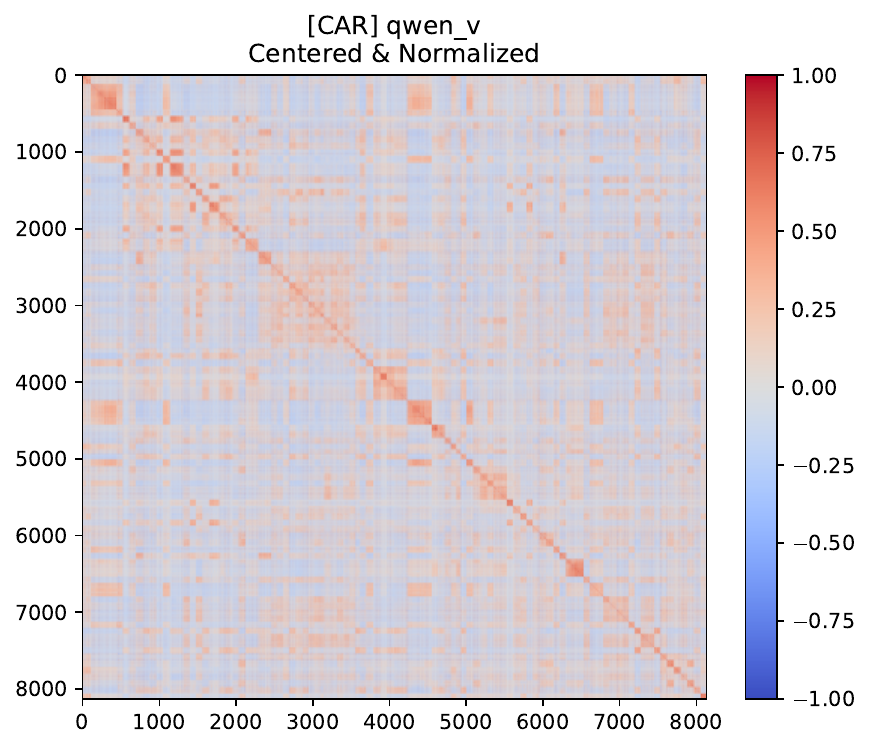}
        \caption{Qwen-V}
    \end{subfigure}
    \hfill
    \begin{subfigure}{0.32\textwidth}
        \centering
        \includegraphics[width=\linewidth]{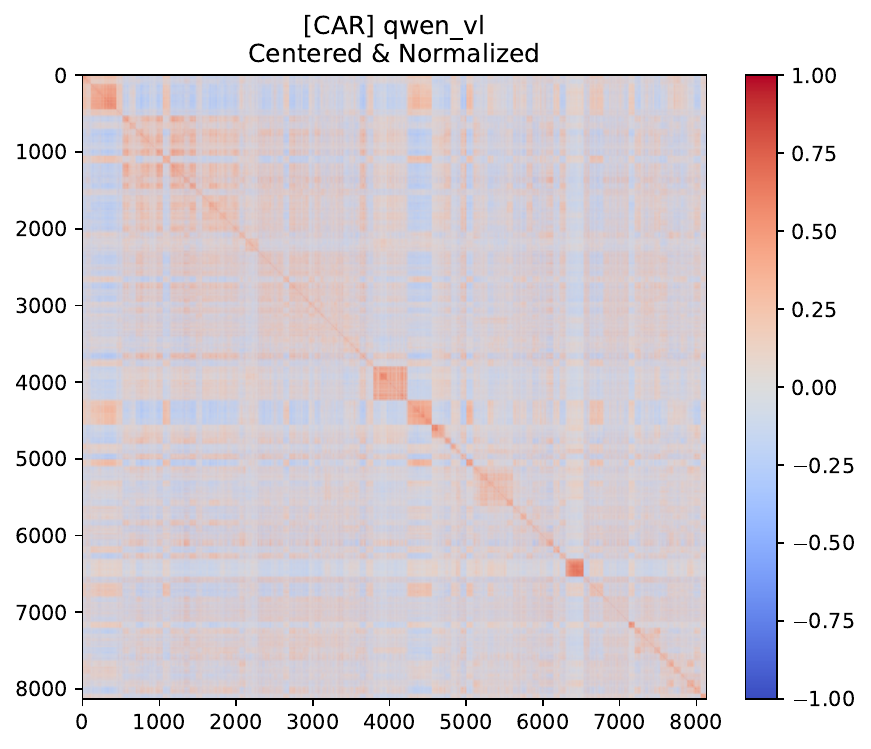}
        \caption{Qwen-VL}
    \end{subfigure}

    \caption{Inter-Class Collapse Analysis on the CAR Dataset.}
    \label{fig:intercollapse_CAR}
\end{sidewaysfigure}

\begin{sidewaysfigure}[p]
    \centering

    \begin{subfigure}{0.32\textwidth}
        \centering
        \includegraphics[width=\linewidth]{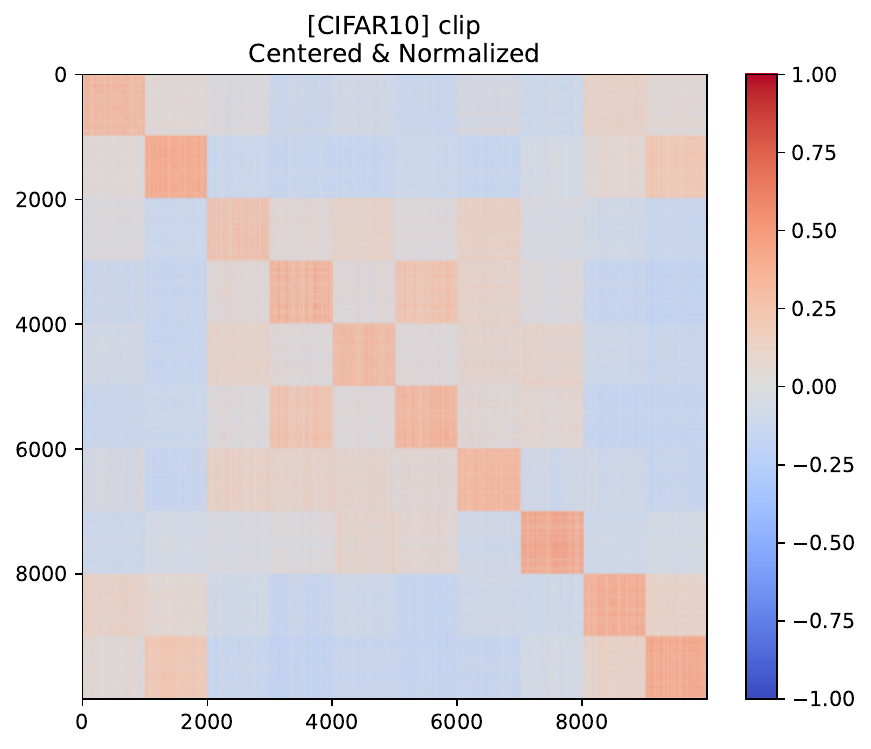}
        \caption{CLIP}
    \end{subfigure}
    \hfill
    \begin{subfigure}{0.32\textwidth}
        \centering
        \includegraphics[width=\linewidth]{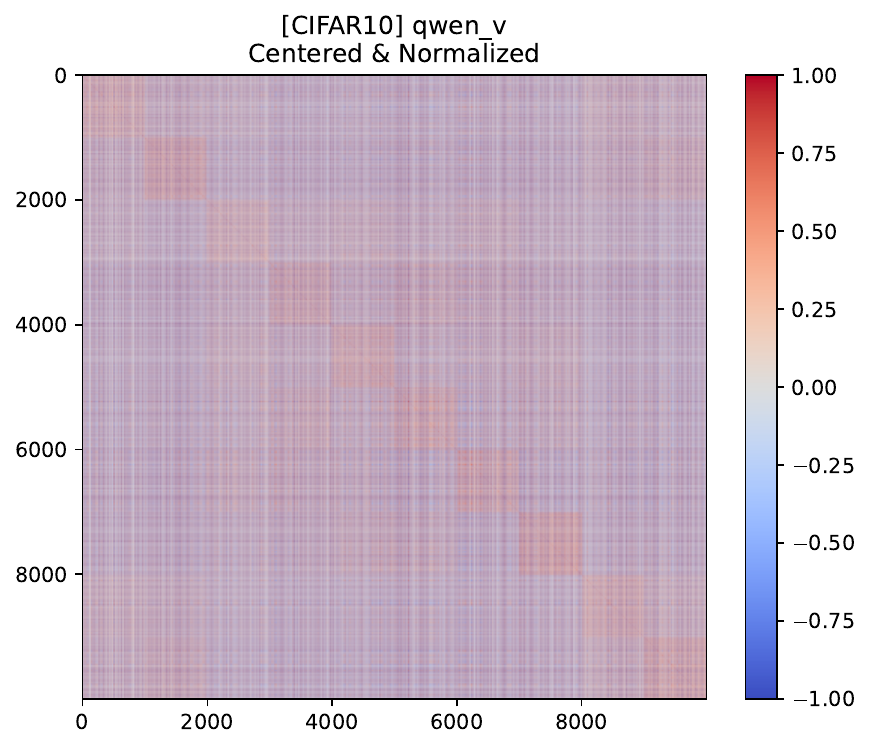}
        \caption{Qwen-V}
    \end{subfigure}
    \hfill
    \begin{subfigure}{0.32\textwidth}
        \centering
        \includegraphics[width=\linewidth]{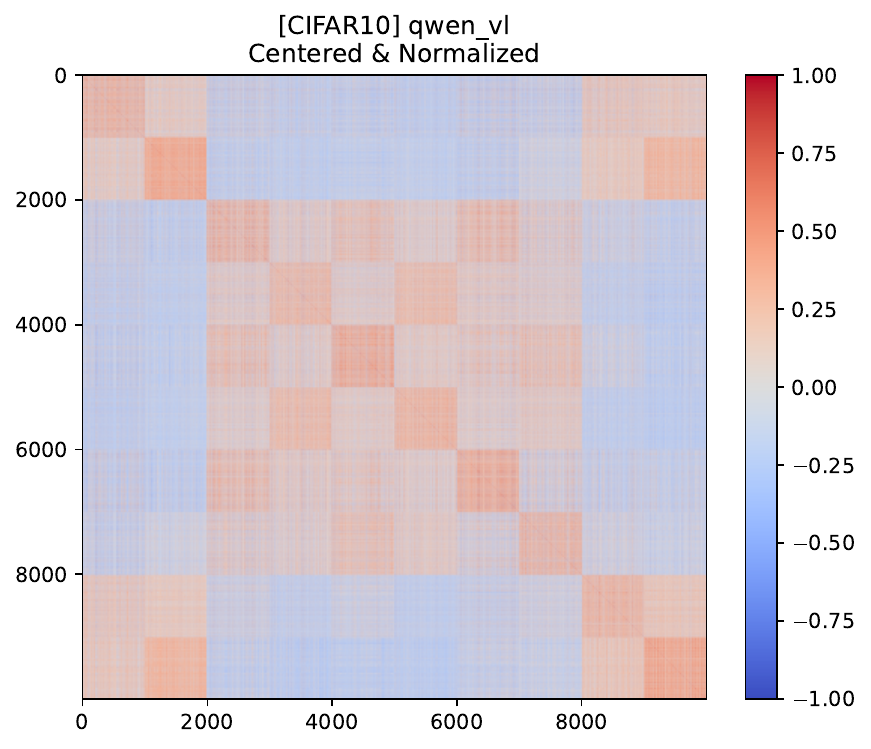}
        \caption{Qwen-VL}
    \end{subfigure}

    \caption{Inter-Class Collapse Analysis on the CIFAR10 Dataset.}
    \label{fig:intercollapse_CIFAR10}
\end{sidewaysfigure}

\begin{sidewaysfigure}[p]
    \centering

    \begin{subfigure}{0.32\textwidth}
        \centering
        \includegraphics[width=\linewidth]{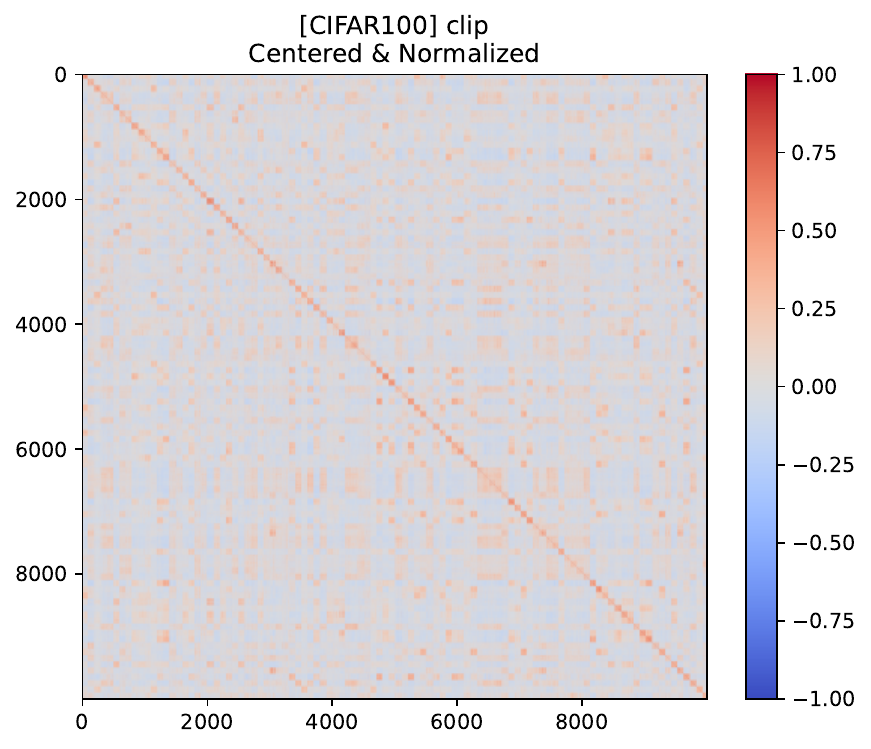}
        \caption{CLIP}
    \end{subfigure}
    \hfill
    \begin{subfigure}{0.32\textwidth}
        \centering
        \includegraphics[width=\linewidth]{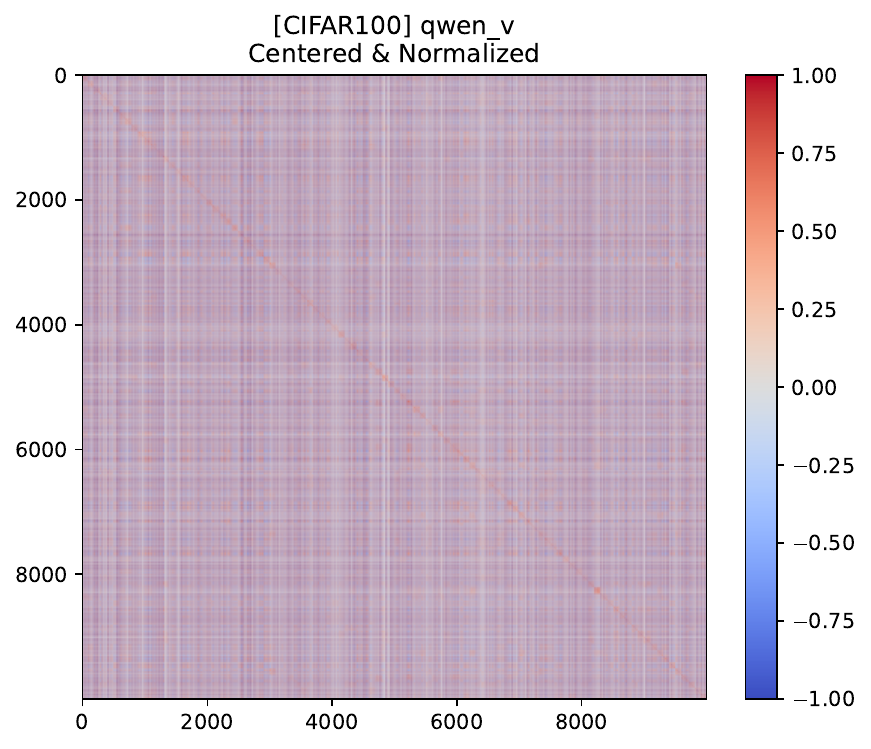}
        \caption{Qwen-V}
    \end{subfigure}
    \hfill
    \begin{subfigure}{0.32\textwidth}
        \centering
        \includegraphics[width=\linewidth]{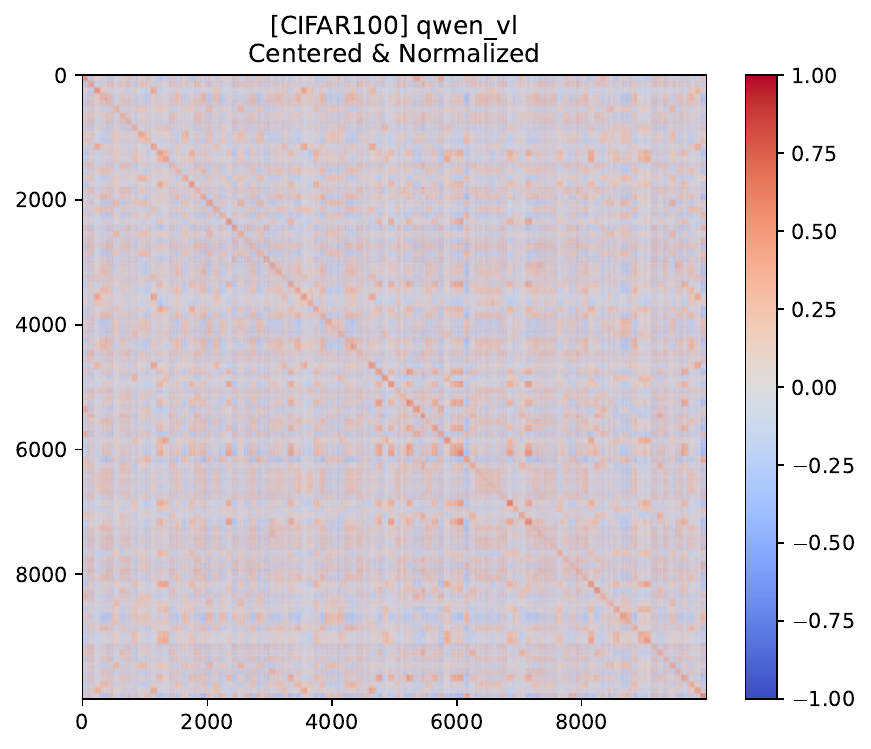}
        \caption{Qwen-VL}
    \end{subfigure}

    \caption{Inter-Class Collapse Analysis on the CIFAR100 Dataset.}
    \label{fig:intercollapse_CIFAR100}
\end{sidewaysfigure}

\begin{sidewaysfigure}[p]
    \centering

    \begin{subfigure}{0.32\textwidth}
        \centering
        \includegraphics[width=\linewidth]{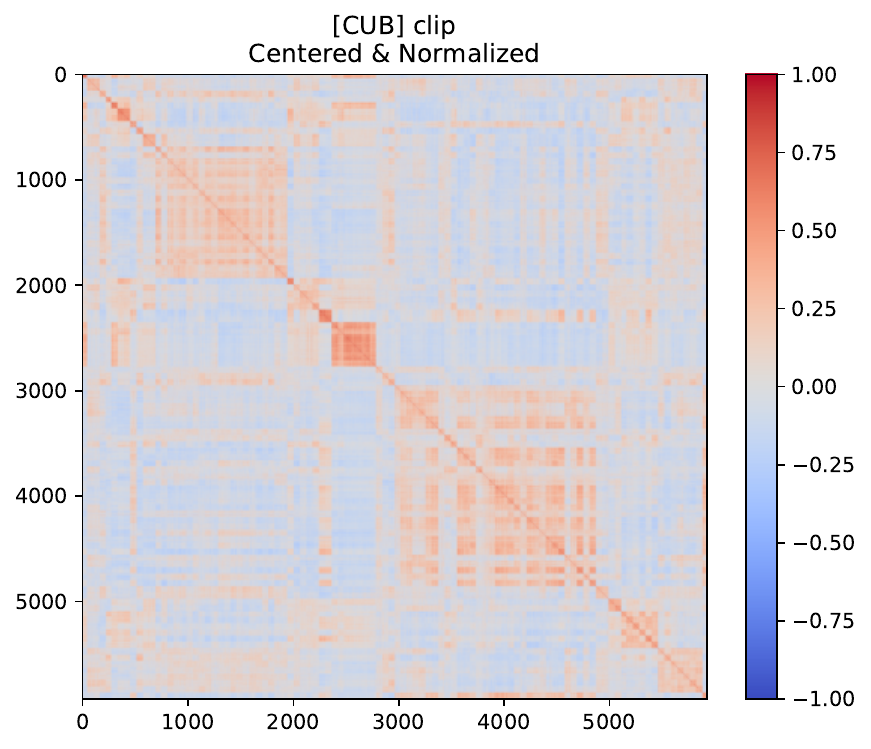}
        \caption{CLIP}
    \end{subfigure}
    \hfill
    \begin{subfigure}{0.32\textwidth}
        \centering
        \includegraphics[width=\linewidth]{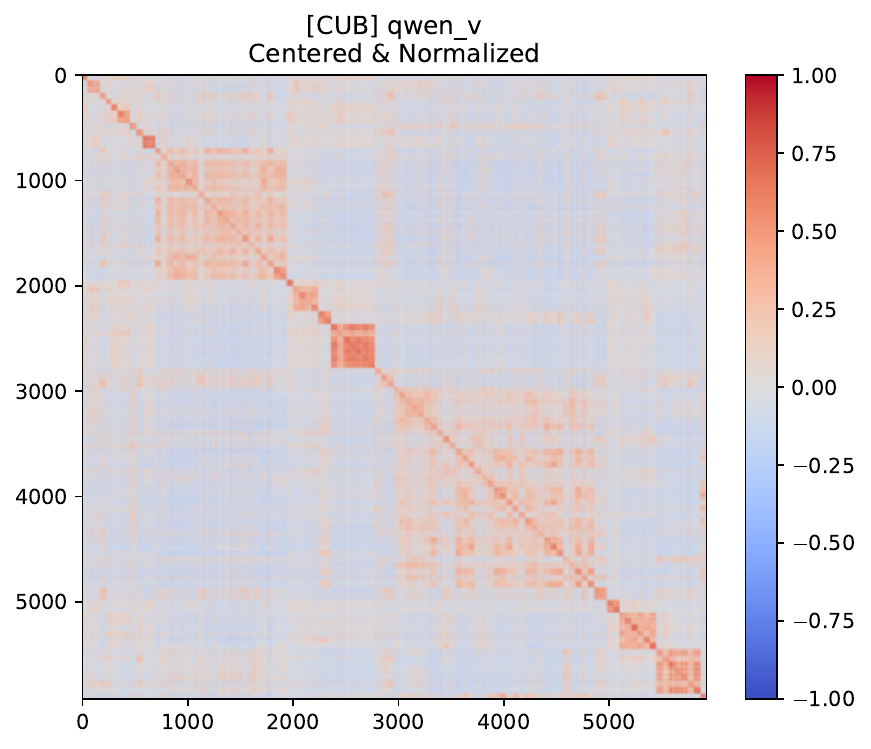}
        \caption{Qwen-V}
    \end{subfigure}
    \hfill
    \begin{subfigure}{0.32\textwidth}
        \centering
        \includegraphics[width=\linewidth]{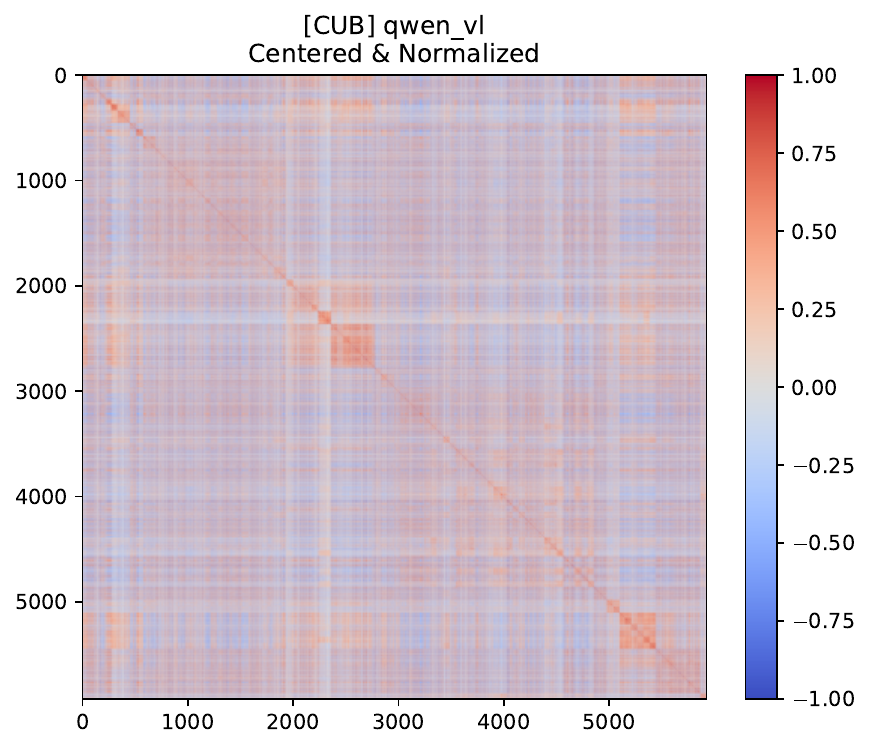}
        \caption{Qwen-VL}
    \end{subfigure}

    \caption{Inter-Class Collapse Analysis on the CUB Dataset.}
    \label{fig:intercollapse_CUB}
\end{sidewaysfigure}

\begin{sidewaysfigure}[p]
    \centering

    \begin{subfigure}{0.32\textwidth}
        \centering
        \includegraphics[width=\linewidth]{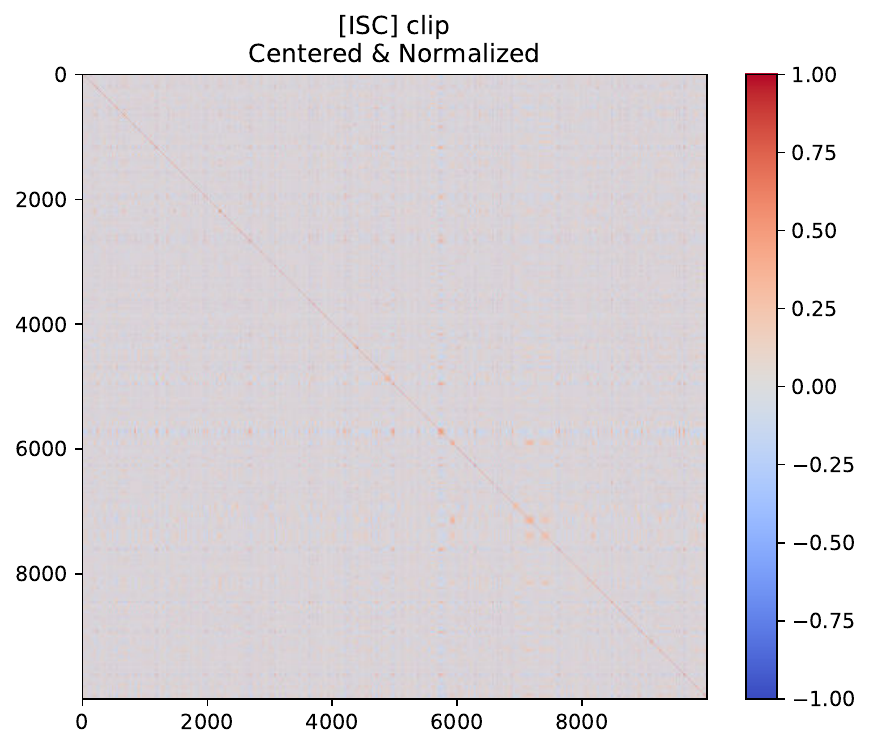}
        \caption{CLIP}
    \end{subfigure}
    \hfill
    \begin{subfigure}{0.32\textwidth}
        \centering
        \includegraphics[width=\linewidth]{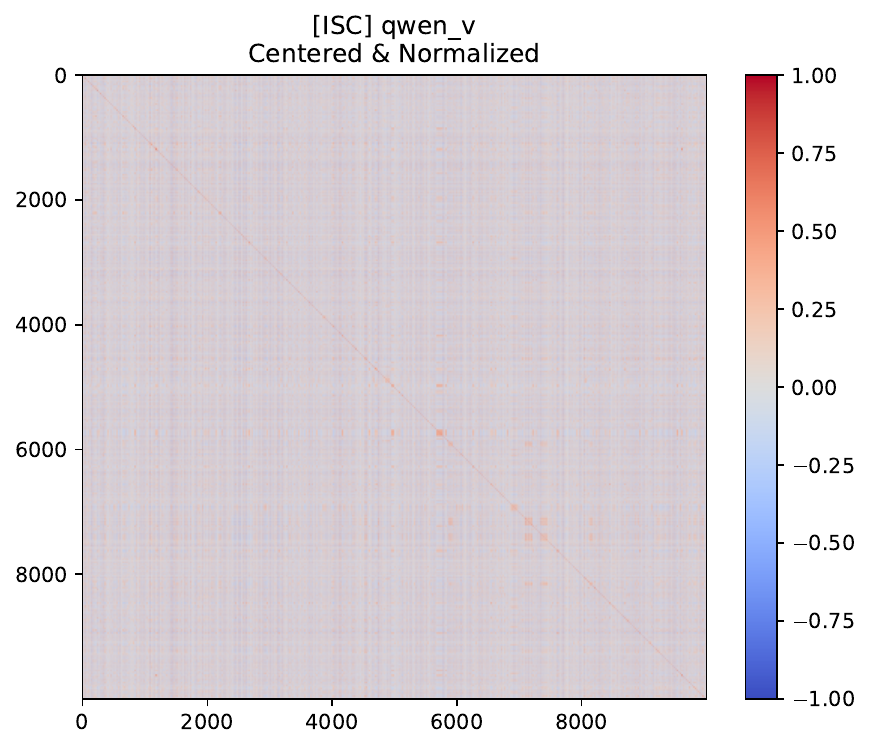}
        \caption{Qwen-V}
    \end{subfigure}
    \hfill
    \begin{subfigure}{0.32\textwidth}
        \centering
        \includegraphics[width=\linewidth]{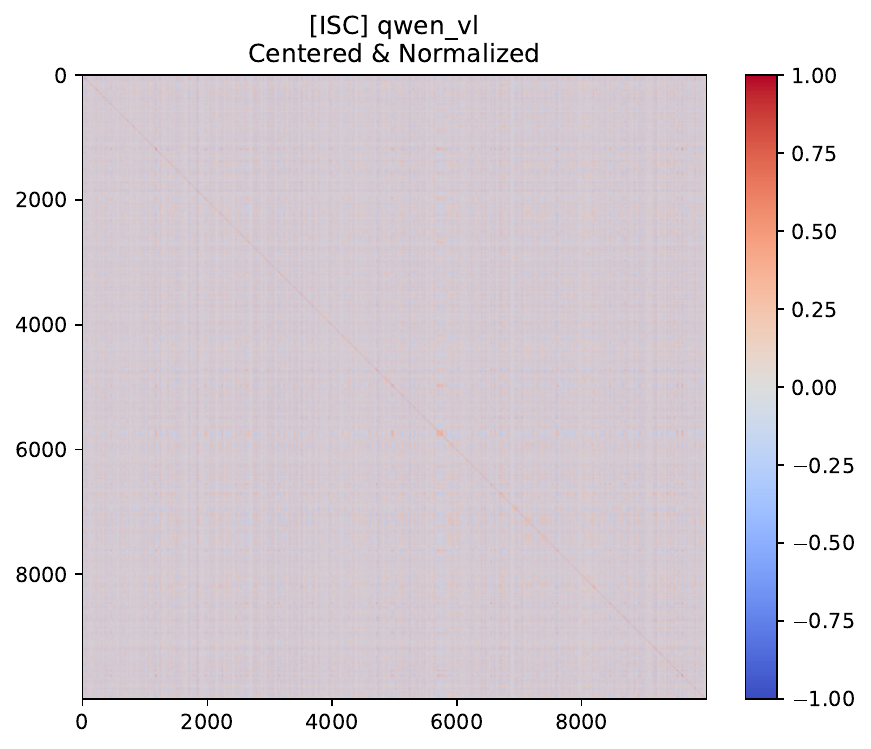}
        \caption{Qwen-VL}
    \end{subfigure}

    \caption{Inter-Class Collapse Analysis on the ISC Dataset.}
    \label{fig:intercollapse_ISC}
\end{sidewaysfigure}

\begin{sidewaysfigure}[p]
    \centering

    \begin{subfigure}{0.32\textwidth}
        \centering
        \includegraphics[width=\linewidth]{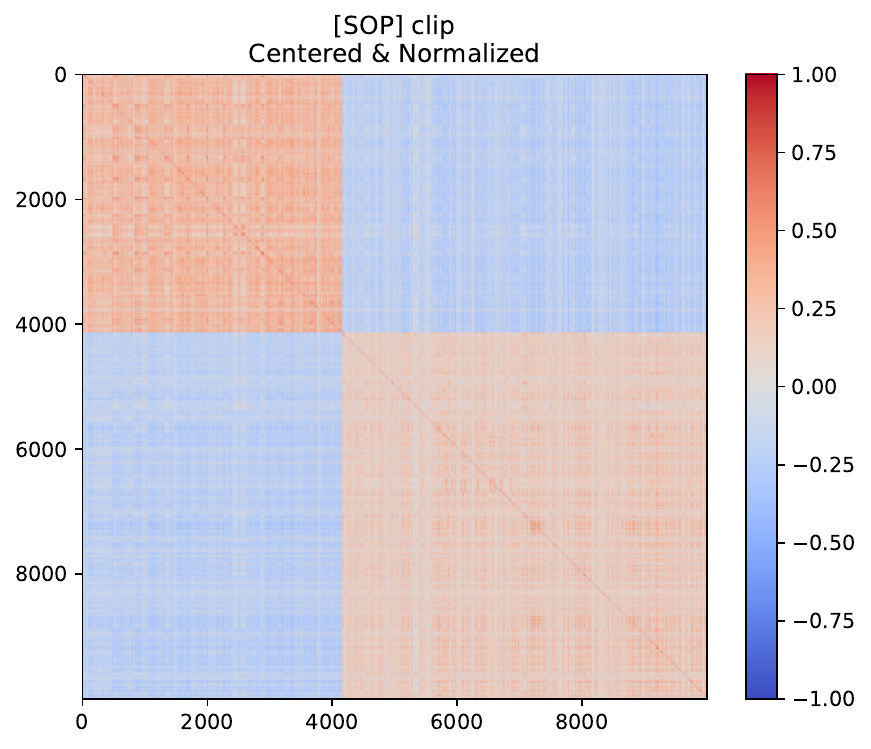}
        \caption{CLIP}
    \end{subfigure}
    \hfill
    \begin{subfigure}{0.32\textwidth}
        \centering
        \includegraphics[width=\linewidth]{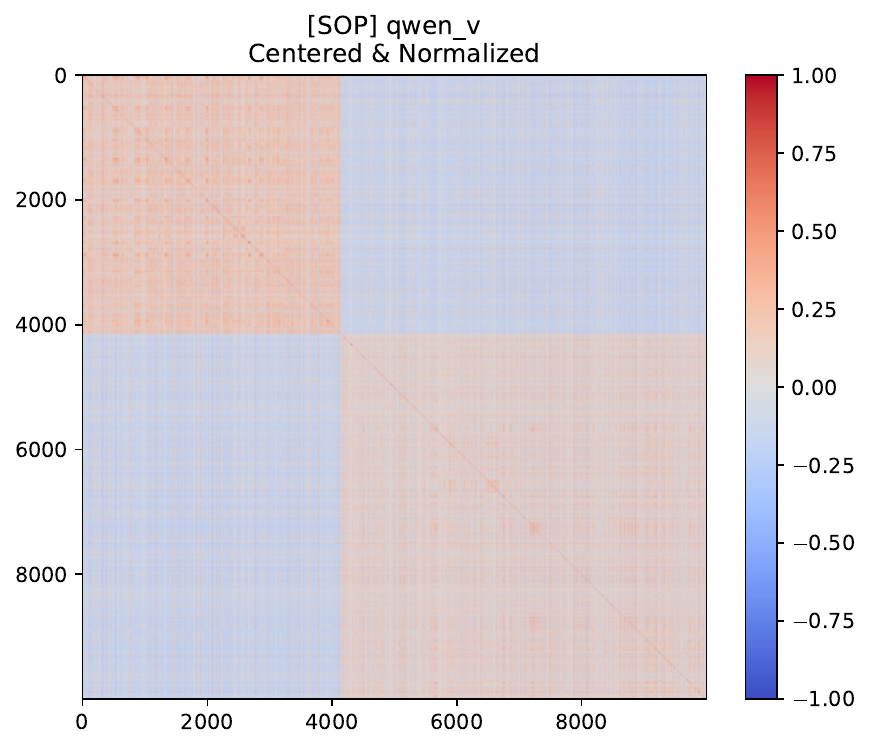}
        \caption{Qwen-V}
    \end{subfigure}
    \hfill
    \begin{subfigure}{0.32\textwidth}
        \centering
        \includegraphics[width=\linewidth]{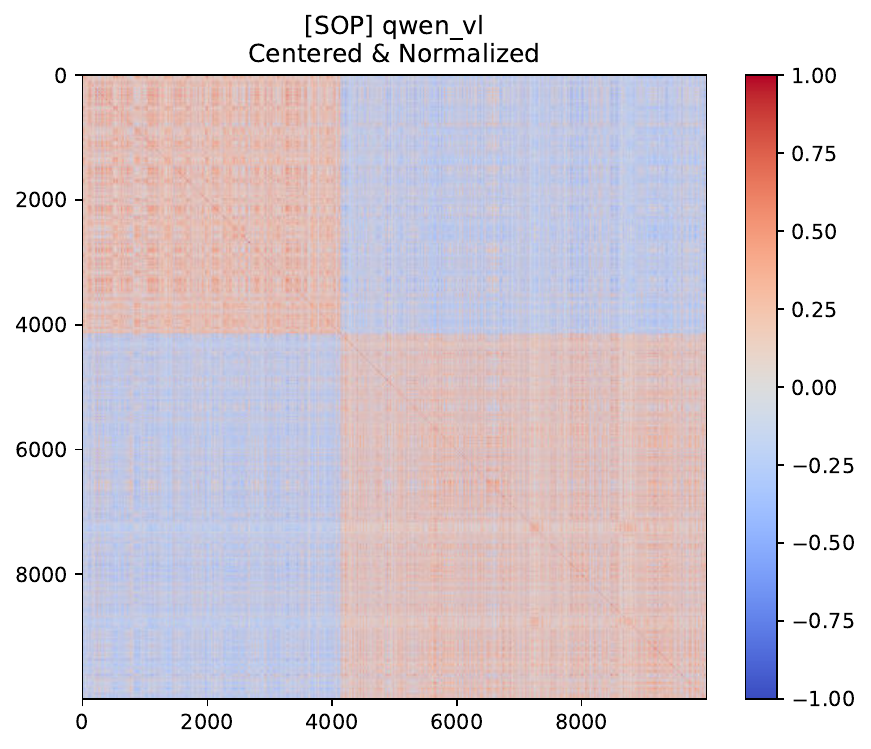}
        \caption{Qwen-VL}
    \end{subfigure}

    \caption{Inter-Class Collapse Analysis on the SOP Dataset.}
    \label{fig:intercollapse_SOP}
\end{sidewaysfigure}

\begin{sidewaysfigure}[p]
    \centering

    \begin{subfigure}{0.32\textwidth}
        \centering
        \includegraphics[width=\linewidth]{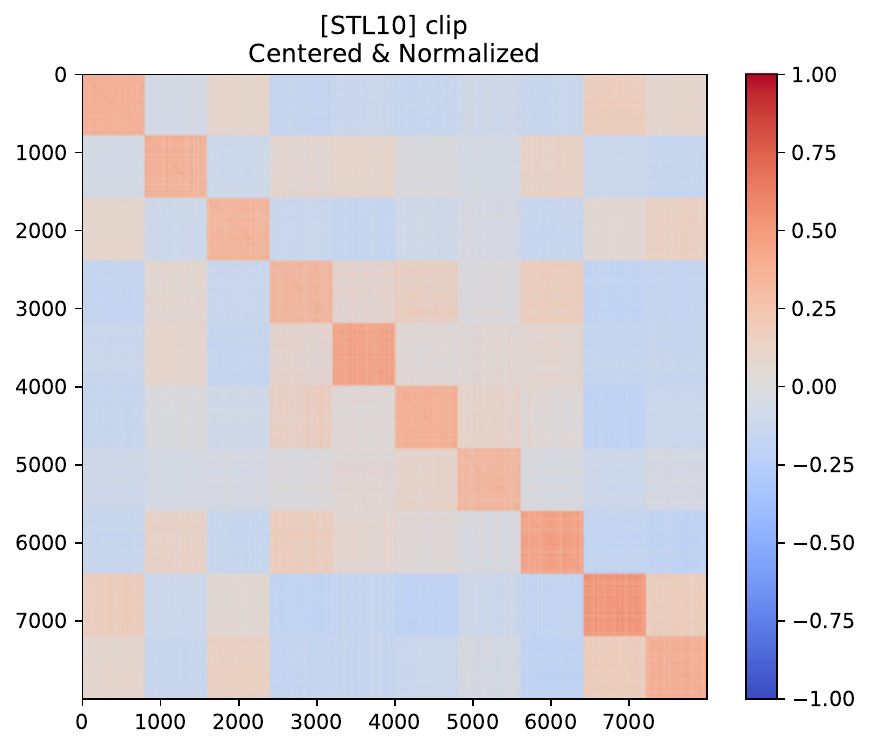}
        \caption{CLIP}
    \end{subfigure}
    \hfill
    \begin{subfigure}{0.32\textwidth}
        \centering
        \includegraphics[width=\linewidth]{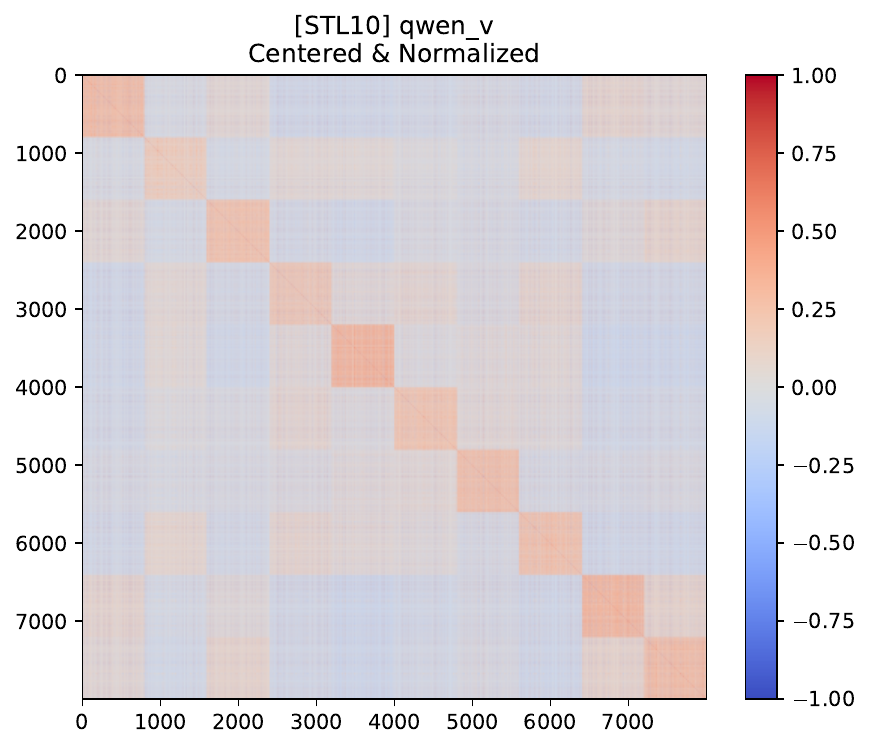}
        \caption{Qwen-V}
    \end{subfigure}
    \hfill
    \begin{subfigure}{0.32\textwidth}
        \centering
        \includegraphics[width=\linewidth]{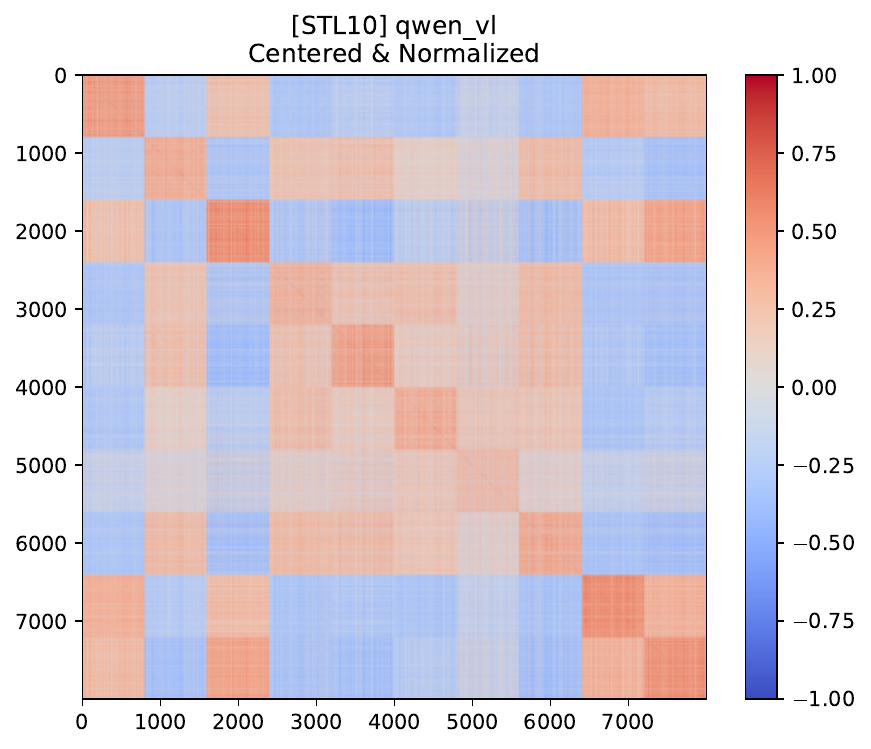}
        \caption{Qwen-VL}
    \end{subfigure}

    \caption{Inter-Class Collapse Analysis on the STL10 Dataset.}
    \label{fig:intercollapse_STL10}
\end{sidewaysfigure}

\begin{sidewaysfigure}[p]
    \centering

    \begin{subfigure}{0.32\textwidth}
        \centering
        \includegraphics[width=\linewidth]{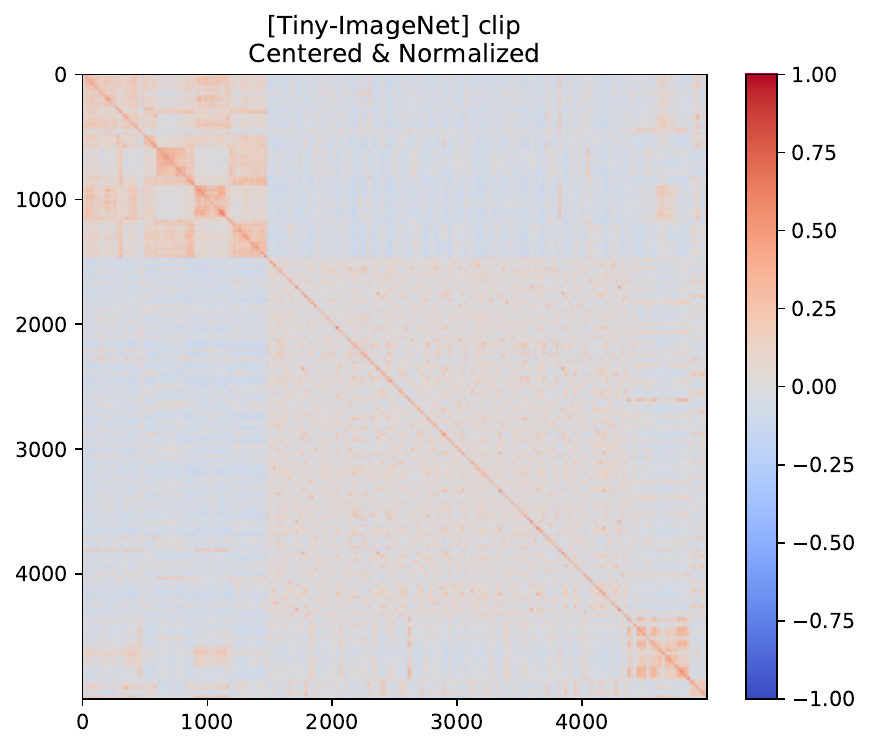}
        \caption{CLIP}
    \end{subfigure}
    \hfill
    \begin{subfigure}{0.32\textwidth}
        \centering
        \includegraphics[width=\linewidth]{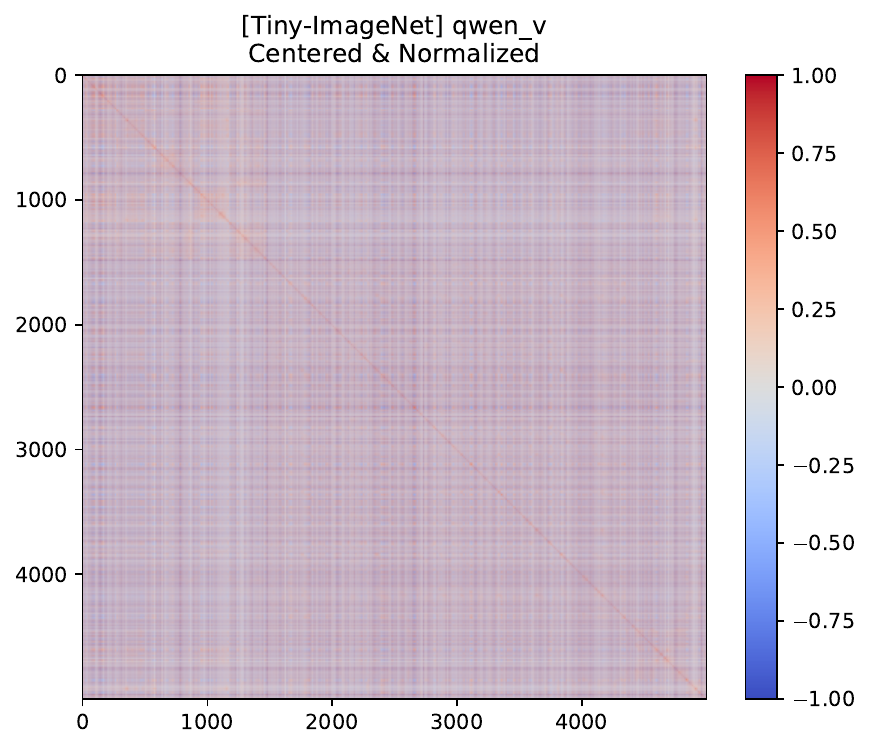}
        \caption{Qwen-V}
    \end{subfigure}
    \hfill
    \begin{subfigure}{0.32\textwidth}
        \centering
        \includegraphics[width=\linewidth]{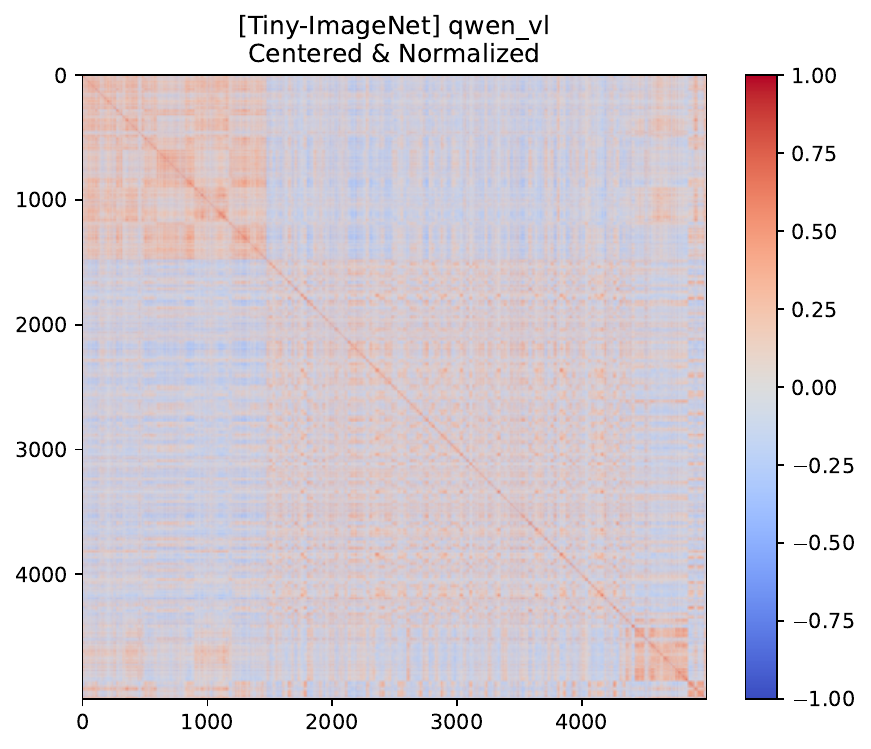}
        \caption{Qwen-VL}
    \end{subfigure}

    \caption{Inter-Class Collapse Analysis on the Tiny-ImageNet Dataset.}
    \label{fig:intercollapse_TinyImageNet}
\end{sidewaysfigure}

\begin{sidewaysfigure}[p]
    \centering

    \begin{subfigure}{0.24\textwidth}
        \centering
        \includegraphics[width=\linewidth]{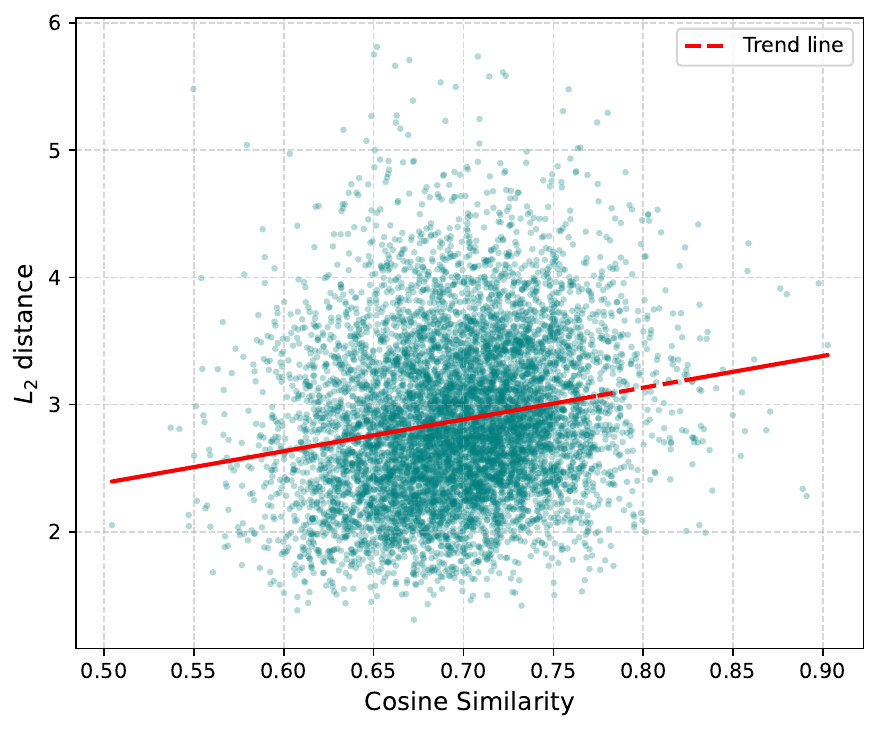}
        \caption{CAR}
    \end{subfigure}
    \hfill
    \begin{subfigure}{0.24\textwidth}
        \centering
        \includegraphics[width=\linewidth]{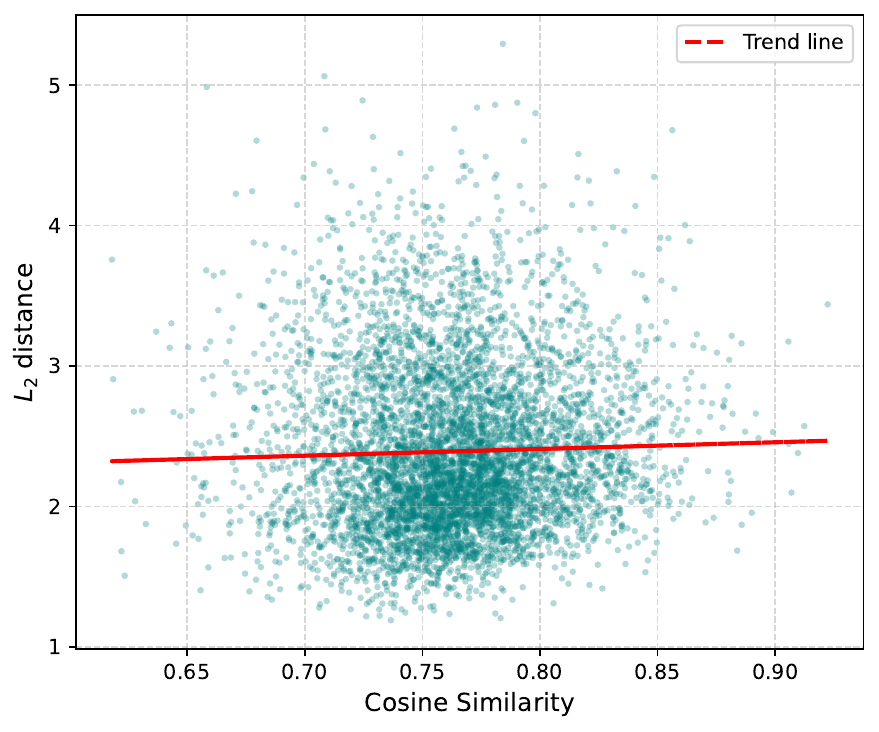}
        \caption{CUB}
    \end{subfigure}
    \hfill
    \begin{subfigure}{0.24\textwidth}
        \centering
        \includegraphics[width=\linewidth]{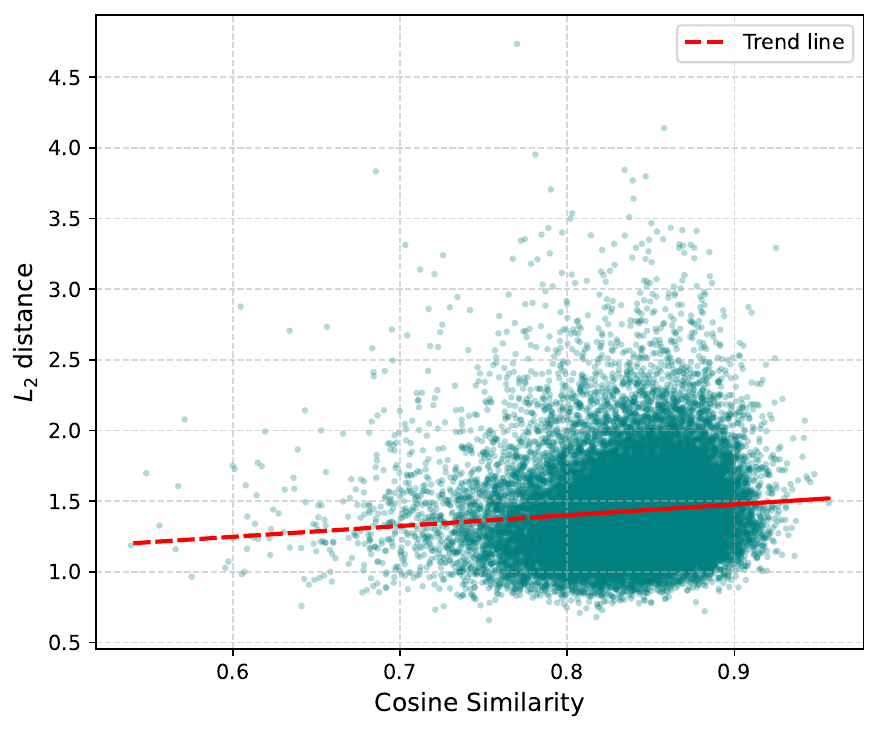}
        \caption{ISC}
    \end{subfigure}
    \hfill
    \begin{subfigure}{0.24\textwidth}
        \centering
        \includegraphics[width=\linewidth]{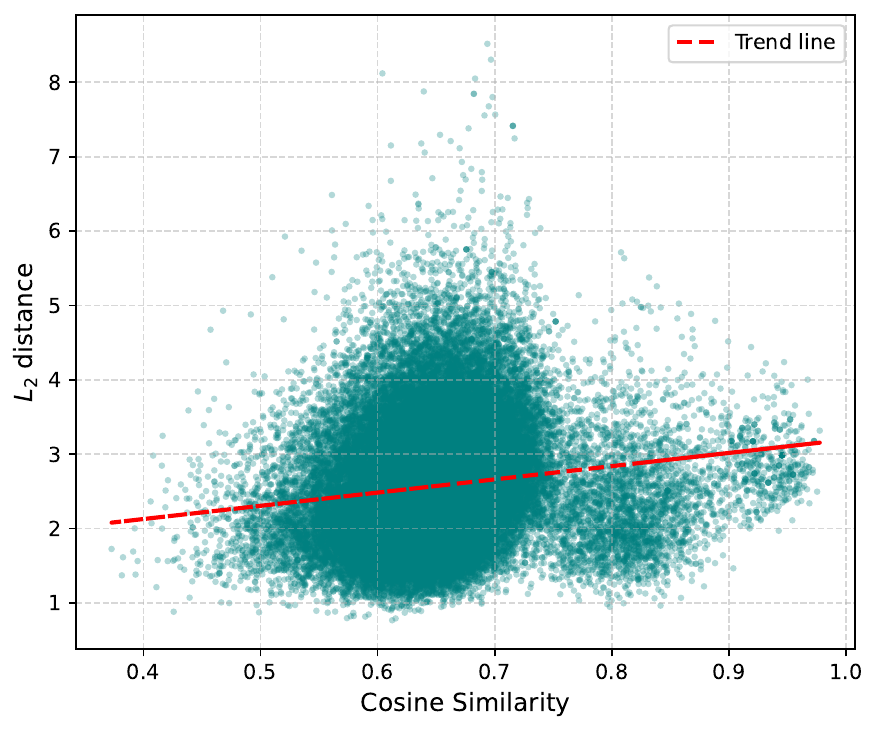}
        \caption{SOP}
    \end{subfigure}

    \vspace{0.5cm}

    \begin{subfigure}{0.24\textwidth}
        \centering
        \includegraphics[width=\linewidth]{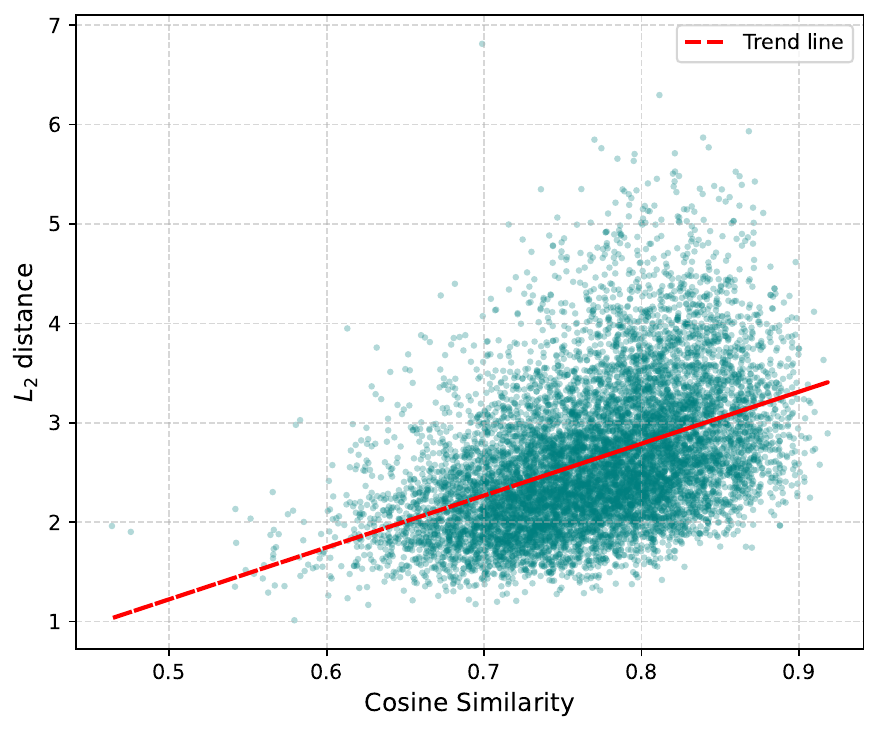}
        \caption{CIFAR10}
    \end{subfigure}
    \hfill
    \begin{subfigure}{0.24\textwidth}
        \centering
        \includegraphics[width=\linewidth]{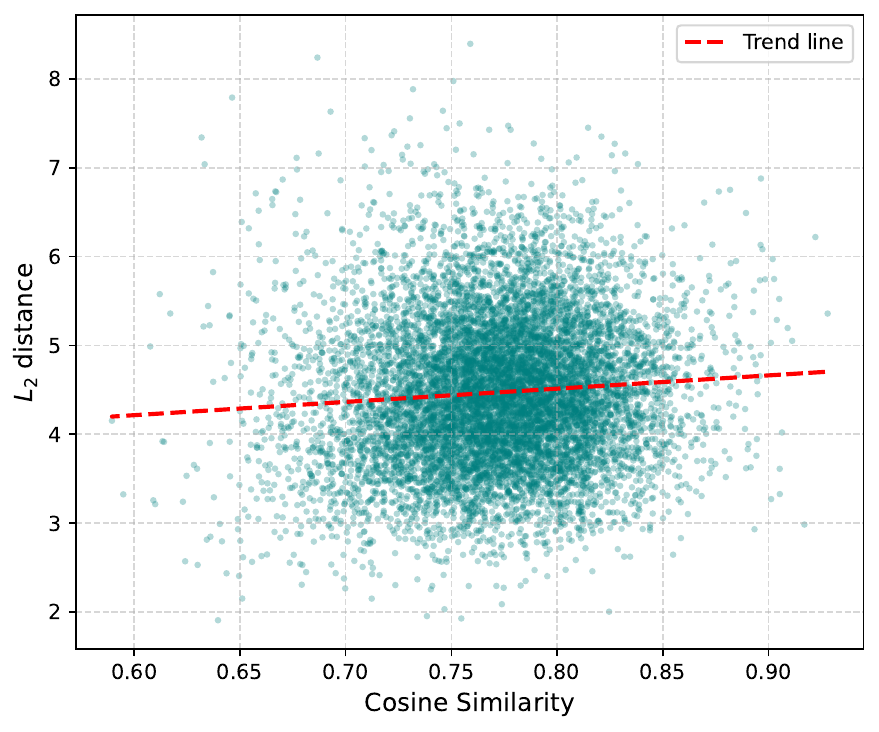}
        \caption{CIFAR100}
    \end{subfigure}
    \hfill
    \begin{subfigure}{0.24\textwidth}
        \centering
        \includegraphics[width=\linewidth]{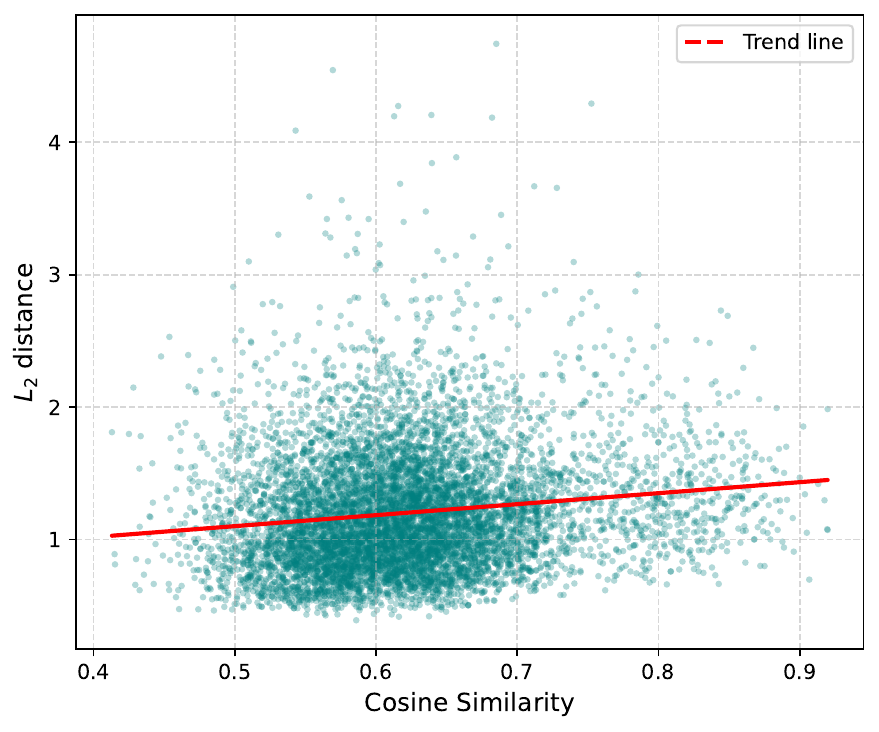}
        \caption{STL10}
    \end{subfigure}
    \hfill
    \begin{subfigure}{0.24\textwidth}
        \centering
        \includegraphics[width=\linewidth]{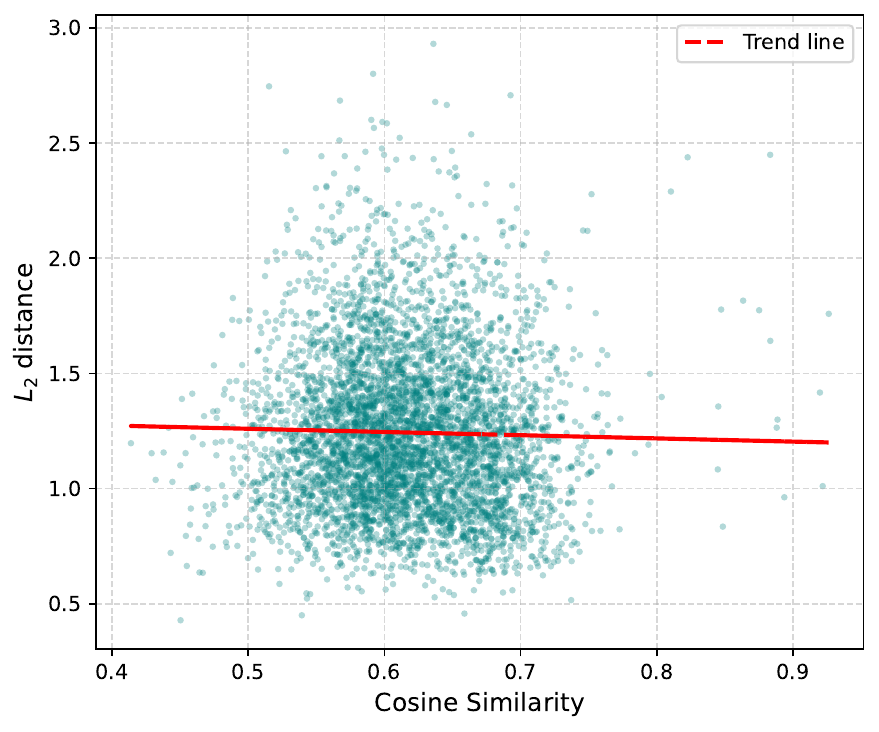}
        \caption{Tiny-ImageNet}
    \end{subfigure}
    \caption{Local Elasticity Analysis on CLIP.}
    \label{fig:le_clip}
\end{sidewaysfigure}

\begin{sidewaysfigure}[p]
    \centering

    \begin{subfigure}{0.24\textwidth}
        \centering
        \includegraphics[width=\linewidth]{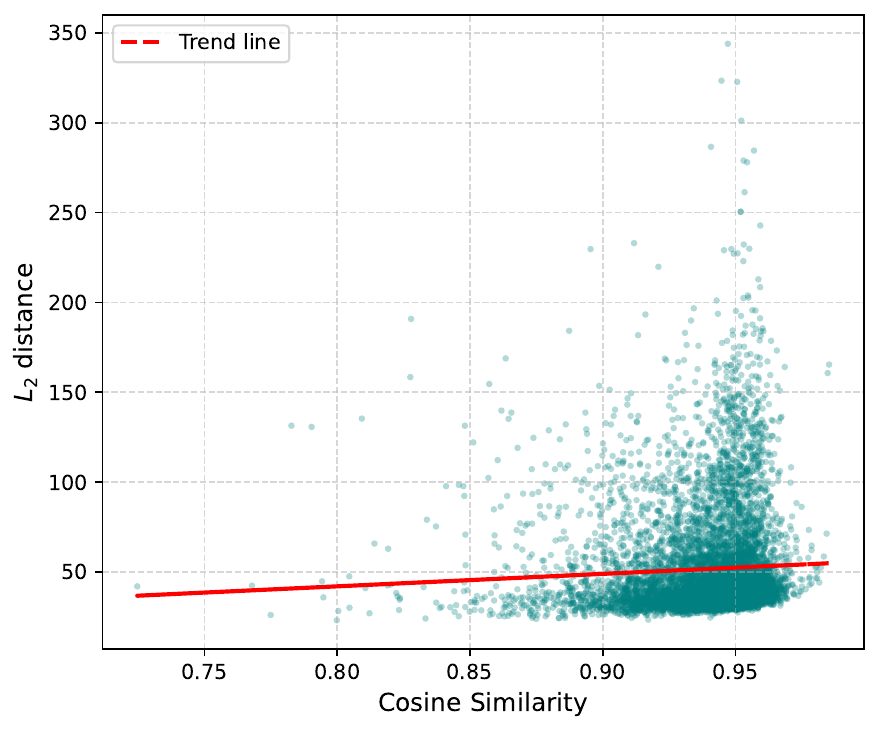}
        \caption{CAR}
    \end{subfigure}
    \hfill
    \begin{subfigure}{0.24\textwidth}
        \centering
        \includegraphics[width=\linewidth]{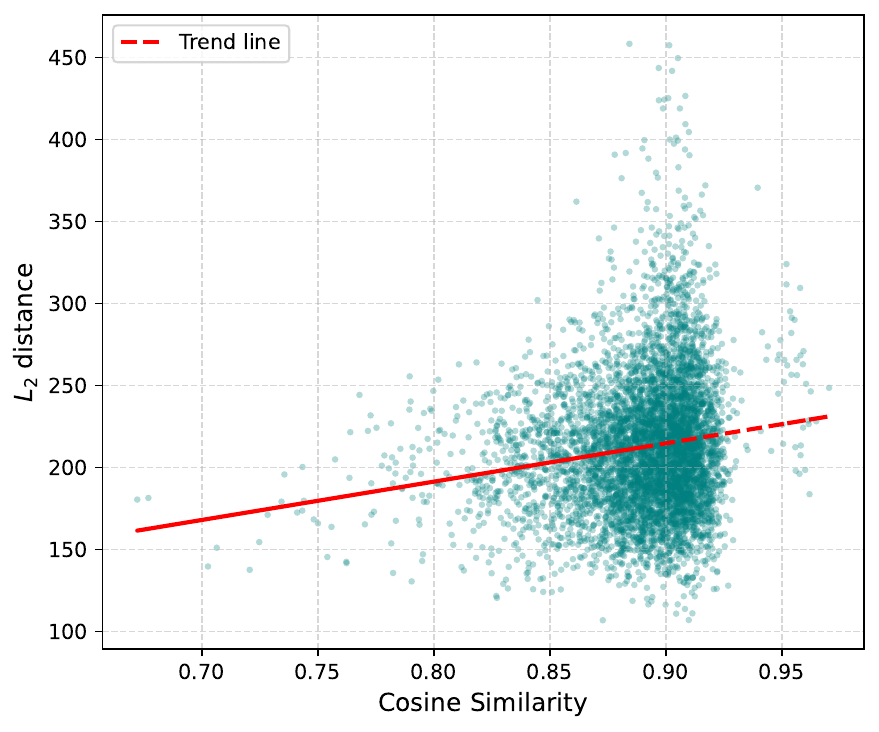}
        \caption{CUB}
    \end{subfigure}
    \hfill
    \begin{subfigure}{0.24\textwidth}
        \centering
        \includegraphics[width=\linewidth]{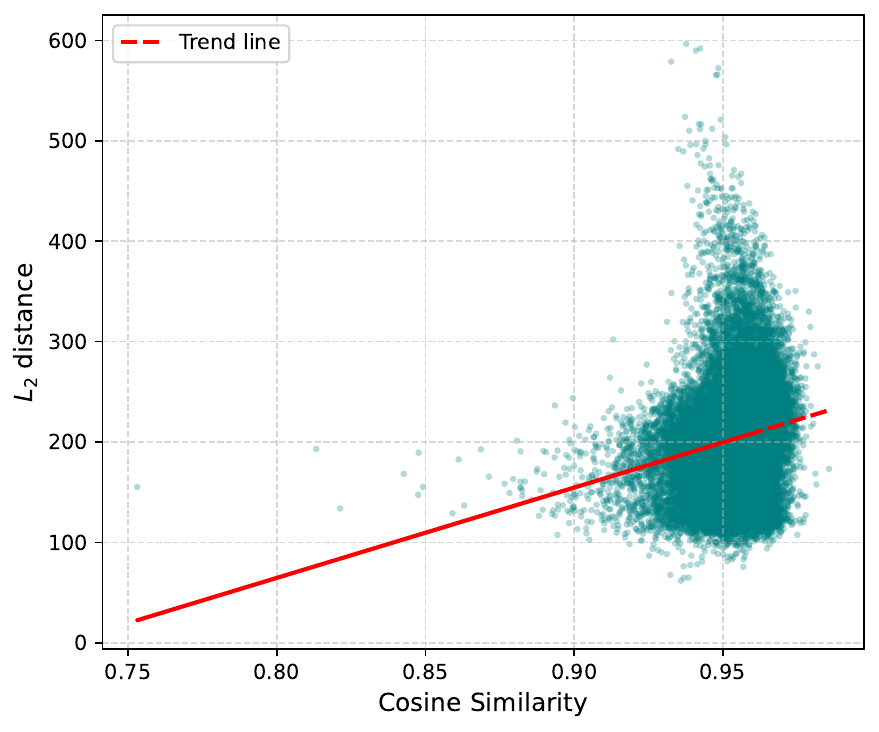}
        \caption{ISC}
    \end{subfigure}
    \hfill
    \begin{subfigure}{0.24\textwidth}
        \centering
        \includegraphics[width=\linewidth]{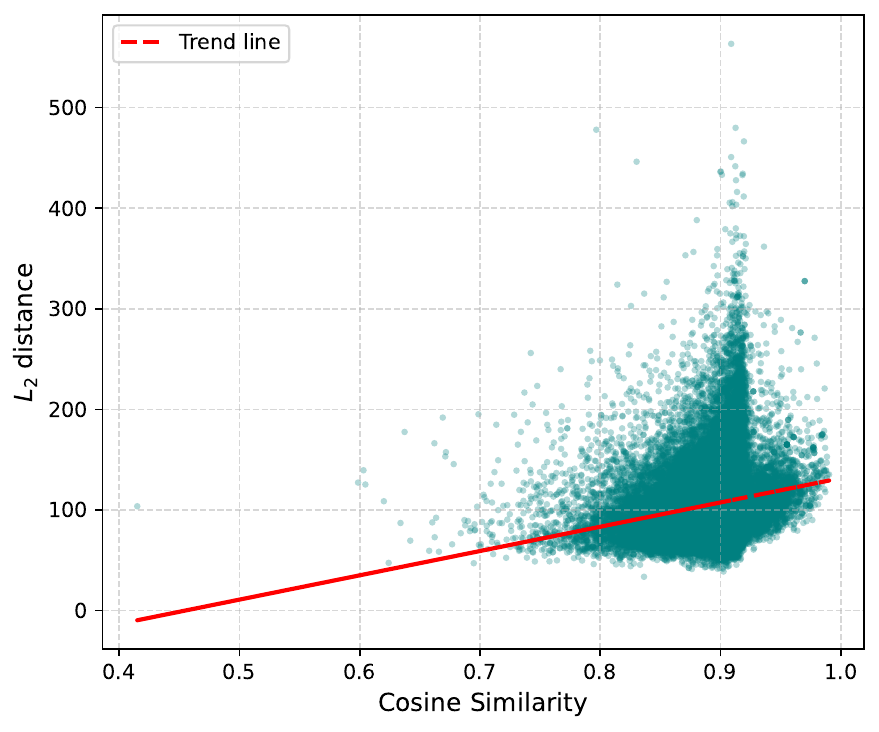}
        \caption{SOP}
    \end{subfigure}

    \vspace{0.5cm}

    \begin{subfigure}{0.24\textwidth}
        \centering
        \includegraphics[width=\linewidth]{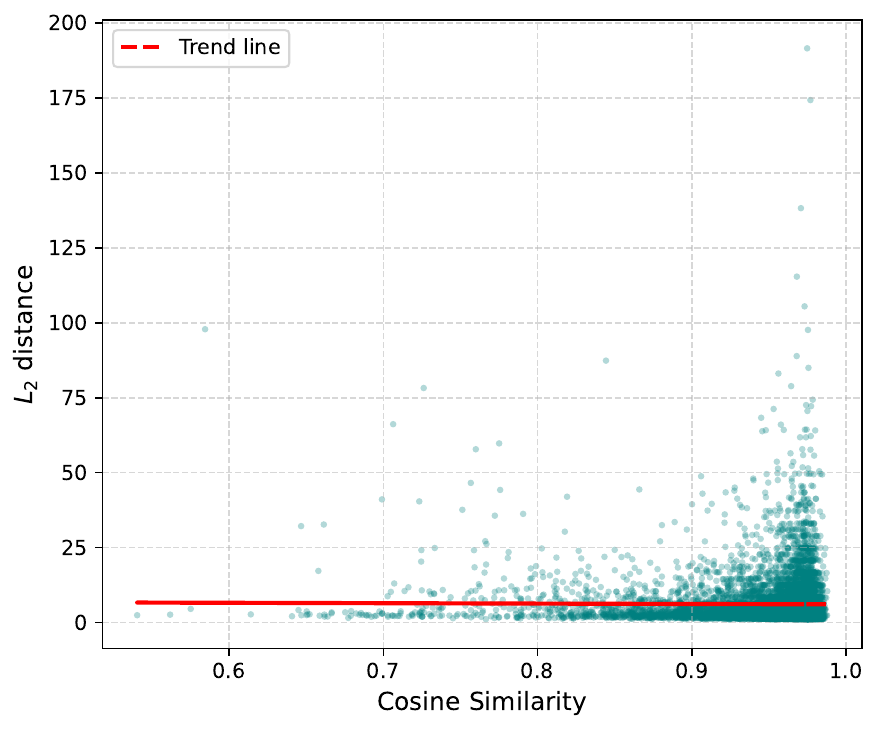}
        \caption{CIFAR10}
    \end{subfigure}
    \hfill
    \begin{subfigure}{0.24\textwidth}
        \centering
        \includegraphics[width=\linewidth]{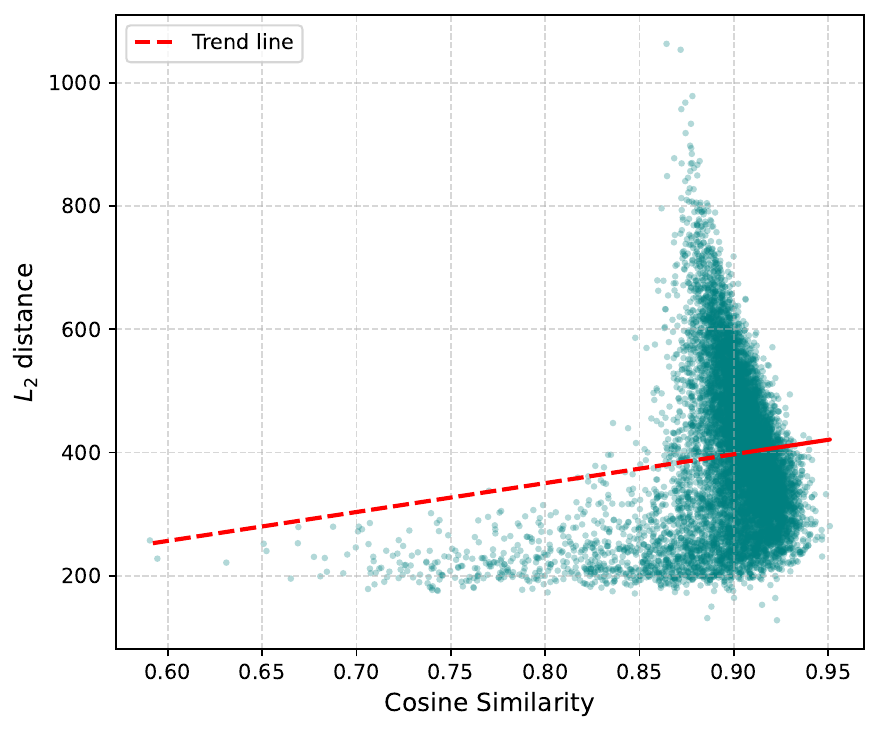}
        \caption{CIFAR100}
    \end{subfigure}
    \hfill
    \begin{subfigure}{0.24\textwidth}
        \centering
        \includegraphics[width=\linewidth]{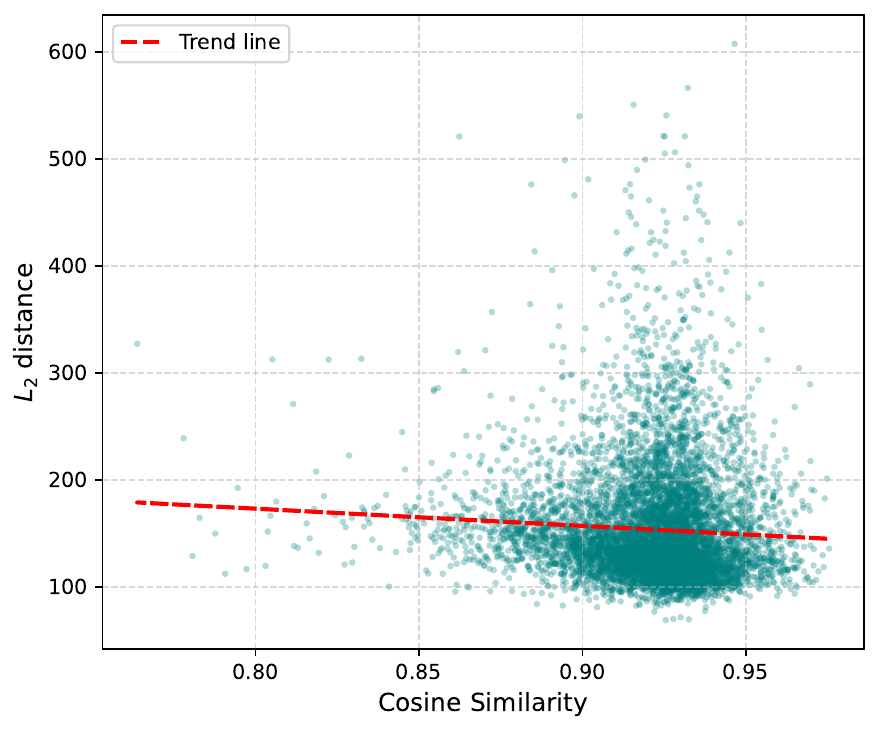}
        \caption{STL10}
    \end{subfigure}
    \hfill
    \begin{subfigure}{0.24\textwidth}
        \centering
        \includegraphics[width=\linewidth]{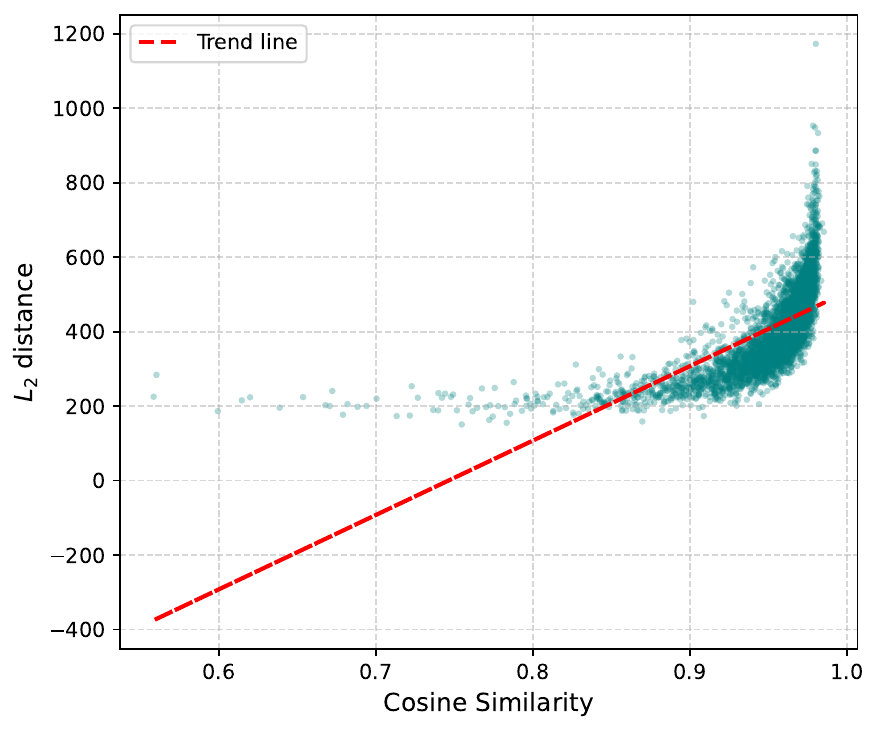}
        \caption{Tiny-ImageNet}
    \end{subfigure}
    \caption{Local Elasticity Analysis on Qwen-Vis.}
    \label{fig:le_qwen}
\end{sidewaysfigure}

\chapter{ImageNet Subset Informations}
\label{app_sec_in1ksubset}

\begin{table}[h]
    \centering
    \begin{minipage}{\textwidth}
        \centering
        \caption{Configuration of Expr. \RNum{5}}
        \begin{tabular}{c|cccc}
        \hline
                 & Vehicle & Bird & Product & Clothing \\ \hline
        D        & 98      & 100  & 11316   & 3985     \\
        D+I(Sub) & 138     & 159  & 11568   & 4031     \\ \hline \hline
        D+I      & 1098    & 1100 & 12316   & 4985    \\ \hline
        \end{tabular}
        \label{fig_barplot_data_num}
    \end{minipage}\hfill
    \begin{minipage}{\textwidth}
        \centering
        \caption{Configuration of Expr. \RNum{6}}
        \begin{tabular}{l|cccccccc}
                \hline
                    & Step 0      & Step 1      & Step 2      & Step 3          \\
                \hline
        Vehicle     & 25          & 50          & 75          & 98            \\
        Bird        & 25          & 50          & 75          & 100           \\
        Product     & 2829        & 5658        & 8487        & 11316       \\
        Clothing    & 996         & 1992        & 2989        & 3985         \\
        \hline
        \end{tabular}
        \label{tab_cls_inc_setup}
    \end{minipage}
\end{table}

This section provides detailed information on the number of classes in the training datasets used in Expr. \RNum{5} and \RNum{6} (\ref{fig_barplot_data_num}, \ref{tab_cls_inc_setup}), along with a list of manually selected classes that constitute the ImageNet subsets related to Vehicle, Bird, Product, and Clothing.

\section{I(V): The Vehicle classes chosen in ImageNet}
Total 40 classes.

ambulance, cab, convertible, fire engine, forklift, freight car, garbage truck, go-kart, golfcart, half track, harvester, horse cart, jeep, jinrikisha, limousine, minibus, minivan, Model T, moped, motor scooter, mountain bike, moving van, oxcart, passenger car, pickup, police van, racer, recreational vehicle, school bus, snowmobile, snowplow, sports car, streetcar, tank, tow truck, tractor, trailer truck, tricycle, trolleybus, unicycle

\section{I(B): The Bird classes chosen in ImageNet}
Total 59 classes.

cock, hen, ostrich, brambling, goldfinch, house finch, junco, indigo bunting, robin, bulbul, jay, magpie, chickadee, water ouzel, bald eagle, vulture, great grey owl, black grouse, ptarmigan, ruffed grouse, prairie chicken, peacock, quail, partridge, African grey, macaw, sulphur-crested cockatoo, lorikeet, coucal, bee eater, hornbill, hummingbird, jacamar, toucan, drake, red-breasted merganser, goose, black swan, tusker, white stork, black stork, spoonbill, flamingo, little blue heron, American egret, bittern, crane, limpkin, European gallinule, American coot, bustard, ruddy turnstone, red-backed sandpiper, redshank, dowitcher, oystercatcher, pelican, king penguin, albatross

\section{I(P): The Product classes chosen in ImageNet}
Total 353 classes.

abacus, accordion, acoustic guitar, altar, analog clock, apiary, ashcan, assault rifle, backpack, balance beam, balloon, ballpoint, Band Aid, banjo, barbell, barber chair, barometer, barrel, barrow, baseball, basketball, bassinet, bassoon, bathing cap, bath towel, bathtub, beach wagon, beacon, beaker, bearskin, beer bottle, beer glass, bell cote, bib, bicycle-built-for-two, binder, binoculars, bobsled, bolo tie, bonnet, bookcase, bottlecap, bow tie, brass, breakwater, broom, bucket, buckle, bulletproof vest, caldron, candle, cannon, canoe, can opener, car mirror, carousel, carpenter's kit, carton, car wheel, cash machine, cassette, cassette player, CD player, cello, cellular telephone, chain, chain saw, chest, chiffonier, chime, china cabinet, cleaver, clog, cocktail shaker, coffee mug, coffeepot, coil, combination lock, computer keyboard, confectionery, corkscrew, cornet, cradle, crash helmet, crate, crib, Crock Pot, croquet ball, crutch, dam, desk, desktop computer, dial telephone, digital clock, digital watch, dining table, dishrag, dishwasher, disk brake, dogsled, doormat, drum, drumstick, dumbbell, Dutch oven, electric fan, electric guitar, electric locomotive, envelope, espresso maker, face powder, feather boa, file, fire screen, flagpole, flute, folding chair, football helmet, fountain pen, four-poster, French horn, frying pan, gasmask, gas pump, goblet, golf ball, gondola, gong, grand piano, grille, guillotine, hair slide, hair spray, hammer, hamper, hand blower, hand-held computer, handkerchief, hard disc, harmonica, harp, hatchet, holster, honeycomb, hook, horizontal bar, hourglass, iPod, iron, jack-o'-lantern, jigsaw puzzle, joystick, knot, ladle, lampshade, laptop, lawn mower, lens cap, letter opener, lighter, lipstick, lotion, loudspeaker, loupe, magnetic compass, mailbox, maraca, marimba, matchstick, maypole, measuring cup, medicine chest, microphone, microwave, milk can, mixing bowl, modem, monitor, mountain tent, mousetrap, muzzle, nail, neck brace, necklace, nipple, notebook, oboe, ocarina, odometer, oil filter, organ, oscilloscope, oxygen mask, packet, paddle, paddlewheel, padlock, paintbrush, paper towel, parachute, parallel bars, park bench, parking meter, pay-phone, pedestal, pencil box, pencil sharpener, perfume, Petri dish, photocopier, pick, picket fence, piggy bank, pill bottle, pillow, ping-pong ball, plastic bag, plate rack, plow, plunger, Polaroid camera, pole, pool table, pop bottle, pot, potter's wheel, power drill, prayer rug, printer, prison, projectile, projector, puck, punching bag, purse, quill, quilt, racket, radiator, radio, radio telescope, rain barrel, reel, reflex camera, refrigerator, remote control, revolver, rifle, rocking chair, rotisserie, rubber eraser, rugby ball, rule, safe, safety pin, saltshaker, sax, scabbard, scale, scoreboard, screen, screw, screwdriver, seat belt, sewing machine, shield, shopping basket, shopping cart, shovel, shower cap, shower curtain, ski, sleeping bag, sliding door, slot, snorkel, soap dispenser, soccer ball, sock, solar dish, soup bowl, space bar, space heater, spatula, spider web, spindle, spotlight, steel drum, stethoscope, stole, stopwatch, stove, strainer, stretcher, studio couch, sunscreen, swab, switch, syringe, table lamp, tape player, teapot, teddy, television, tennis ball, theater curtain, thimble, thresher, throne, tile roof, toaster, tobacco shop, toilet seat, torch, totem pole, tray, tripod, trombone, tub, turnstile, typewriter keyboard, umbrella, vacuum, vase, vault, velvet, vending machine, violin, volleyball, waffle iron, wall clock, wallet, wardrobe, washbasin, washer, water bottle, water jug, water tower, whiskey jug, whistle, window screen, window shade, wine bottle, wing, wok, wooden spoon, comic book, crossword puzzle, street sign, traffic light, book jacket, menu, plate
\section{I(C): The Clothing classes chosen in ImageNet}
Total 46 classes.

abaya, academic gown, apron, bikini, brassiere, breastplate, cardigan, chain mail, Christmas stocking, cloak, cowboy boot, cowboy hat, cuirass, diaper, fur coat, gown, hoopskirt, jean, jersey, kimono, knee pad, lab coat, Loafer, mailbag, mask, military uniform, miniskirt, mitten, overskirt, pajama, poncho, running shoe, sandal, sarong, ski mask, sombrero, suit, sunglass, sunglasses, sweatshirt, swimming trunks, trench coat, vestment, wig, Windsor tie, wool

\chapter{Appendix of Neural Collapse-Informed Initialization with Perturbation Injection in Classification-based Metric Learning}

\section{Proof of Theorem 1}\label{sec:th1}

We define the notations as follows:
\begin{itemize}
  \item $C$: number of classes  
  \item $x\in\mathbb R^d$: embedding vector of an input  
  \item $w_c\in\mathbb R^d$: pre‐softmax weight for class $c$  
  \item $\tilde x = x/\|x\|,\;\tilde w_c = w_c/\|w_c\|$: unit‐normalized embedding and proxy  
  \item $T>0$: temperature (scaling) hyperparameter  
  \item $v_c\in\mathbb R^d$: NC-Init direction for class $c$ (first un-centered PC)  
  \item $w_c^0 = v_c$: NC-Init initialization  
  \item $w_c^* = \arg\min_w L_{\rm NS}(w)$: convergence of pure‐gradient training  
  \item $w_c^T$: after $T$ steps of NC-Init + PI, with $\varepsilon_t\sim\mathcal N(0,\sigma^2 I)$  
  \item $\eta$: learning rate  
  \item $\sigma^2$: noise variance for PI  
  \item $\mu>0$: PL constant  
  \item $G^2 = \sup_t\|\nabla L_{\rm NS}(w_t)\|^2$: gradient‐norm bound  
\end{itemize}

\begin{definition}
The drifts are defined as: 
\[
D_{\rm init} = \|w^0_c - v_c\|^2,\quad
D_{\rm grad} = \|w^*_c - v_c\|^2,\quad
D_{\rm PI}(T) = \mathbb{E}  \left[ \|w^T_c-v_c\|^2 \right]. 
\]
\end{definition}

Norm-Softmax Loss is defined as:
\begin{equation}
\label{eq_ns}
L_{\rm NS}(w; x,y)
\;=\;
-\log
\frac{\exp\!\bigl((\tilde x^\top\tilde w_y)/T\bigr)}
{\sum_{c=1}^C\exp\!\bigl((\tilde x^\top\tilde w_c)/T\bigr)},
\quad \text{s.t.} \tilde x := \frac{x}{\lVert x \rVert }, \tilde w_c := \frac{w_c}{\lVert w_c \rVert}.
\end{equation}

\begin{proposition} [Gradient Bound]
\label{prop_gb}
\[
\|\nabla_w L_{\rm NS}(w;x,y)\|\;\le\;\frac{\sqrt C}{T}.
\]
\end{proposition}

\begin{proof}%
\[
\frac{\partial L}{\partial w_c}
=-\frac1T(\mathbb I[c=y]-p_c)\,\tilde x,
\quad
\|\partial L/\partial w_c\|\le1/T.
\]
Thus, 
\(
\|\nabla_wL\|
=\sqrt{\sum_{c=1}^C(1/T)^2}
=\sqrt C/T.
\)
\end{proof}

\begin{lemma}[One-step Drift Bound]

Let us fix a class $c$, so that we can define $w := w_c, v:=v_c$.

Let
\[
w_{t+1}
= w_t - \eta\,g_t,
\quad
g_t = \nabla L_{\rm NS}(w_t+\varepsilon_t),
\quad
\varepsilon_t\sim\mathcal N(0,\sigma^2I).
\]
We can define the \emph{gradient error}, as follows:
\[
\delta_t = g_t - \nabla L_{\rm NS}(w_t),
\quad
\|\delta_t\|\le L\,\|\varepsilon_t\|,
\quad
\mathbb E[\|\delta_t\|^2]\le L^2\,\mathbb E[\|\varepsilon_t\|^2]
= L^2\,d\,\sigma^2.
\]
Then,
\[
\mathbb E\bigl[\|w_{t+1}-v\|^2\mid w_t\bigr]
\;\le\;
(1-\eta\mu)\,\|w_t-v\|^2
\;+\;
\eta^2G^2
\;+(\eta^2+\frac{4}{\mu}){L^2\,d\,\sigma^2}.
\]
\end{lemma}

\begin{proof}

We begin by expanding the squared norm:
$$
\mathbb{E}[\|w_{t+1}-v\|^2\mid w_t\bigr]=\mathbb{E}[\|\,w_t - v - \eta\nabla L(w_t) - \eta\delta_t\|^2]
$$
Expanding the square gives:
$$=\|w_t - v -\eta\nabla L(w_t)\|^2
  + \eta^2\,\mathbb{E}[\|\delta_t\|^2]
  +2\,\mathbb{E}\bigl[(w_t-v-\eta\nabla L(w_t))^\top(-\eta\delta_t)\bigr].$$

We now consider each term separately.
First term:
$$\|w_t - v - \eta\nabla L(w_t)\|^2 = \|w_t - v\|^2 - 2\eta\,\langle w_t - v,\nabla L(w_t)\rangle + \eta^2\,\|\nabla L(w_t)\|^2.$$

From Assumption 3.3 in~\citet{karimi2016linear} (specifically (A2)), we have:
$(w_t-v)^\top\nabla L(w_t)\ge\mu\|w_t-v\|^2$ for some $\mu>0$.
Thus,
$$
-2\eta(w_t-v)^\top\nabla L(w_t)\le-2\eta\mu\|w_t-v\|^2.
$$
Substituting this back:
$$
\begin{aligned} \|w_t - v - \eta\nabla L(w_t)\|^2 &\le \|w_t-v\|^2 -2\eta\mu\,\|w_t-v\|^2 +\eta^2\|\nabla L(w_t)\|^2\\ &= (1 - 2\eta\mu)\,\|w_t-v\|^2 \;+\; \eta^2\,\|\nabla L(w_t)\|^2. \end{aligned}
$$

Second term (cross term):
$$
{2\,\mathbb{E}\left[(w_t - v - \eta \nabla L(w_t))^\top (-\eta \delta_t)\right]} = -2\eta\,\mathbb{E}\langle A, \delta_t \rangle,
$$
where
$$A := w_t - v - \eta\,\nabla L(w_t).$$
Taking absolute value:
$$\left|{2\,\mathbb{E}\left[(w_t - v_c - \eta \nabla L(w_t))^\top (-\eta \delta_t)\right]}\right| \;\le\; 2\eta\,\mathbb{E}[|\langle A,\delta_t\rangle|].$$

By the Cauchy–Schwarz inequality:
$$2\eta\,|\langle A,\delta_t\rangle| \;\le\; 2\eta\,\|A\|\,\|\delta_t\|.$$

Applying Young’s inequality:
$$\|A\|\,\|\delta_t\| \;\le\; \frac{\eta\mu}{2}\,\|A\|^2 \;+\; \frac{\|\delta_t\|^2}{(\eta\mu/2)} = \frac{\eta\mu}{2}\,\|A\|^2 \;+\; \frac{2}{\eta\mu}\,\|\delta_t\|^2.$$

which leads to:
$$2\eta\,\mathbb{E}[|\langle A,\delta_t\rangle| \le\; \eta^2\mu\,\|A\|^2 \;+\; \frac{4}{\mu}\,\mathbb{E}[|\delta_t\|^2].$$

Now, for the term $\|A\|^2$, we have:
$$
\|A\|^2 = \|(w_t-v)-\eta\nabla L(w_t)\|^2 \;\le\; 2\,\|w_t-v\|^2 + 2\eta^2\,\|\nabla L(w_t)\|^2,$$
so,
$$
\eta^2\mu\,\|A\|^2 \le\; 2\eta^2\mu\|w_t-v\|^2 + 2\eta^4\mu\,\|\nabla L(w_t)\|^2.
$$

Putting everything together:
\begin{equation*}
    \begin{aligned}
        &\mathbb{E}[\|w_{t+1}-v\|^2\mid w_t\bigr]\\
        & = \|w_t - v -\eta\nabla L(w_t)\|^2 + \eta^2\,\mathbb{E}[\|\delta_t\|^2] +2\,\mathbb{E}\bigl[(w_t-v-\eta\nabla L(w_t))^\top(-\eta\delta_t)\bigr] \\
        &\le (1 - 2\eta\mu)\,\|w_t-v\|^2 \;+\; \eta^2\,\|\nabla L(w_t)\|^2  + 2\eta^2\mu\|w_t-v\|^2  \\
        & \quad \quad+ 2\eta^4\mu\,\|\nabla L(w_t)\|^2 + \frac{4}{\mu}\,\mathbb{E}[||\delta_t\|^2] + \eta^2 \mathbb{E}[||\delta_t\|^2] \\
        & = (1-2\eta\mu+2\eta^2\mu)||w_t-v||^2+(\eta^2+2\eta^4\mu)||\nabla L(w_t)||^2+\left(\eta^2+\frac{4}{\mu}\right)\mathbb{E}[||\delta_t||^2]
    \end{aligned}
\end{equation*}

Assuming the learning rate satisfies $0 \le \eta \le 0.1$, we can simplify:

$$\mathbb{E}[\|w_{t+1}-v\|^2\mid w_t\bigr] \le (1-\eta\mu)||w_t-v||^2+(\eta^2+2\eta^4\mu)||\nabla L(w_t)||^2+\left(\eta^2+\frac{4}{\mu}\right)\mathbb{E}[||\delta_t||^2]$$
$$ \approx (1-\eta\mu)||w_t-v||^2+\eta^2||\nabla L(w_t)||^2+\left(\eta^2+\frac{4}{\mu}\right)\mathbb{E}[||\delta_t||^2] $$
$$
\le (1-\eta\mu)||w_t-v||^2+\eta^2G^2+\left(\eta^2+\frac{4}{\mu}\right)L^2d\sigma^2.
$$
\end{proof}

\begin{theorem}[Upper Bound of Drift after T-step]
Under assumption 3.3, for any $T\ge1$,
\[
D_{\rm PI}(T)
\;\le\;
(1-\eta\mu)^T\,D_{\rm init}
\;+\;
\underbrace{\frac{\eta^2G^2 + (\eta^2 + \frac{4}{\mu}) L^2d\,\sigma^2}{\eta\mu}}_{=:R^2}
\;\bigl(1 - (1-\eta\mu)^T\bigr).
\]
In particular,
\(\displaystyle\limsup_{T\to\infty}D_{\rm PI}(T)\le R^2.\)
\end{theorem}

\begin{proof}
Let $a_t=\mathbb{E}[\|w_t-v\|^2]$.  From Lemma 1:
\[
a_{t+1}\le(1-\eta\mu)a_t + C,
\quad
C=\eta^2G^2 + (\eta^2+\frac{4}{\mu}){L^2d\,\sigma^2}.
\]
By unrolling for $t=0,\dots,T-1$ and summing the geometric series:
\[
a_T\le(1-\eta\mu)^T a_0
+ C\sum_{i=0}^{T-1}(1-\eta\mu)^i
=(1-\eta\mu)^T D_{\rm init}
+\frac{C}{\eta\mu}\Bigl(1-(1-\eta\mu)^T\Bigr).
\]
Taking $T\to\infty$ yields the stated $\limsup$ bound.
\end{proof}

\begin{lemma}[Lower Bound on $D_{\rm grad}$ via Smoothness]
By $L$-smoothness,
\[
F(v)-F(w^*) \;\le\;\tfrac L2\|v-w^*\|^2
=\tfrac L2\,D_{\rm grad},
\]
and hence
\[
\frac{2}{L}\bigl(F(v)-F(w^*)\bigr)\;\le\;D_{\rm grad}.
\]
\end{lemma}
\begin{proof}
From the definition of $L$-smoothness we have for all $u,v$:
\[
F(u)\le F(v)+\langle\nabla F(v),u-v\rangle+\tfrac L2\|u-v\|^2.
\]
Taking $u=v$ and $v=w^*$ (so $\nabla F(w^*)=0$) yields
\[
F(v)-F(w^*)\le\tfrac L2\|v-w^*\|^2=\tfrac L2\,D_{\rm grad},
\]
which immediately gives the claimed bound.
\end{proof}

\bigskip
\begin{lemma}[Existence of $(\eta,\sigma)$]
Set
\[
\epsilon=\frac{2}{L}\bigl(F(v)-F(w^*)\bigr)>0.
\]
Then there exists a pair $(\eta,\sigma)$ such that
\[
R^2(\eta,\sigma)
=\frac{\eta^2G^2 + (\eta^2 + \frac{4}{\mu})L^2d\,\sigma^2}{\eta\mu}
<\epsilon.
\]
In particular, one may first choose $\eta_0>0$ with 
\(\tfrac{\eta_0 G^2}{\mu}<\tfrac\epsilon2\), and then pick 
\[
0\le\sigma<\sqrt{\frac{\mu^2\epsilon}{2\,(\eta_0^2+\tfrac4\mu)\,L^2d}}
\]
so that the noise term also stays below $\epsilon/2$.  Hence
$R^2(\eta_0,\sigma)<\epsilon\le D_{\rm grad}$.
\end{lemma}
\begin{proof}
First observe 
\(
R^2(\eta,0)=\tfrac{\eta G^2}{\mu}\to0
\) 
as $\eta\to0^+$, so we can pick $\eta_0$ small enough that 
\(\tfrac{\eta_0G^2}{\mu}<\tfrac\epsilon2\).  
Then with $\eta=\eta_0$, the remaining term in 
\(R^2=\tfrac{\eta_0^2G^2}{\mu}+\tfrac{(\eta_0^2+4/\mu)L^2d\,\sigma^2}{\mu}\)
can be made $<\tfrac\epsilon2$ by choosing 
\(\sigma^2<\tfrac{\mu^2\epsilon}{2\,(\eta_0^2+4/\mu)\,L^2d}\).  
Thus $R^2(\eta_0,\sigma)<\epsilon$, as required.
\end{proof}

\begin{corollary}[Corollary of, Drift Reduction vs.\ Pure Gradient]
If
\[
R^2
< 
D_{\rm grad},
\]
then
\(\displaystyle \limsup_{T\to\infty}D_{\rm PI}(T)\le R^2 < D_{\rm grad}.\)
Hence NC-Init+PI maintains a strictly smaller drift from $v$ than pure‐gradient training.
\end{corollary}

\noindent\emph{This completes the proof that NC-Init+PI can always be configured to yield}
\(\displaystyle D_{\rm PI}(T)<D_{\rm grad}\). 

Finally, we highlight an important practical implication of our analysis. NC-Init tightly aligns proxies with their pretrained directions—thereby fully leveraging rich, pretrained feature structure—but at the cost of narrowing inter-class decision boundaries, which can hinder fine-grained metric learning. Perturbation Injection counteracts this by stochastically widening those regions. Crucially, our drift‐bound results guarantee that one can calibrate the noise magnitude $\sigma$ and learning rate $\eta$ to expand decision boundaries sufficiently for improved class separation, yet prevent perturbations from erasing the underlying pretrained geometry. Thus, NC-Init delivers backbone knowledge, PI provides controlled exploration, and the pair $(\sigma, \eta)$ serves as tunable knobs to strike the optimal balance.

\section{Additional Analysis of the Neural Collapse Phenomenon in the Pre-trained Model}
\label{sec:pretrained-nc-analysis}
\subsection{Observation 1}\label{sec:obs1}

\begin{figure}[b]
    \centering
    \includegraphics[width=\linewidth]{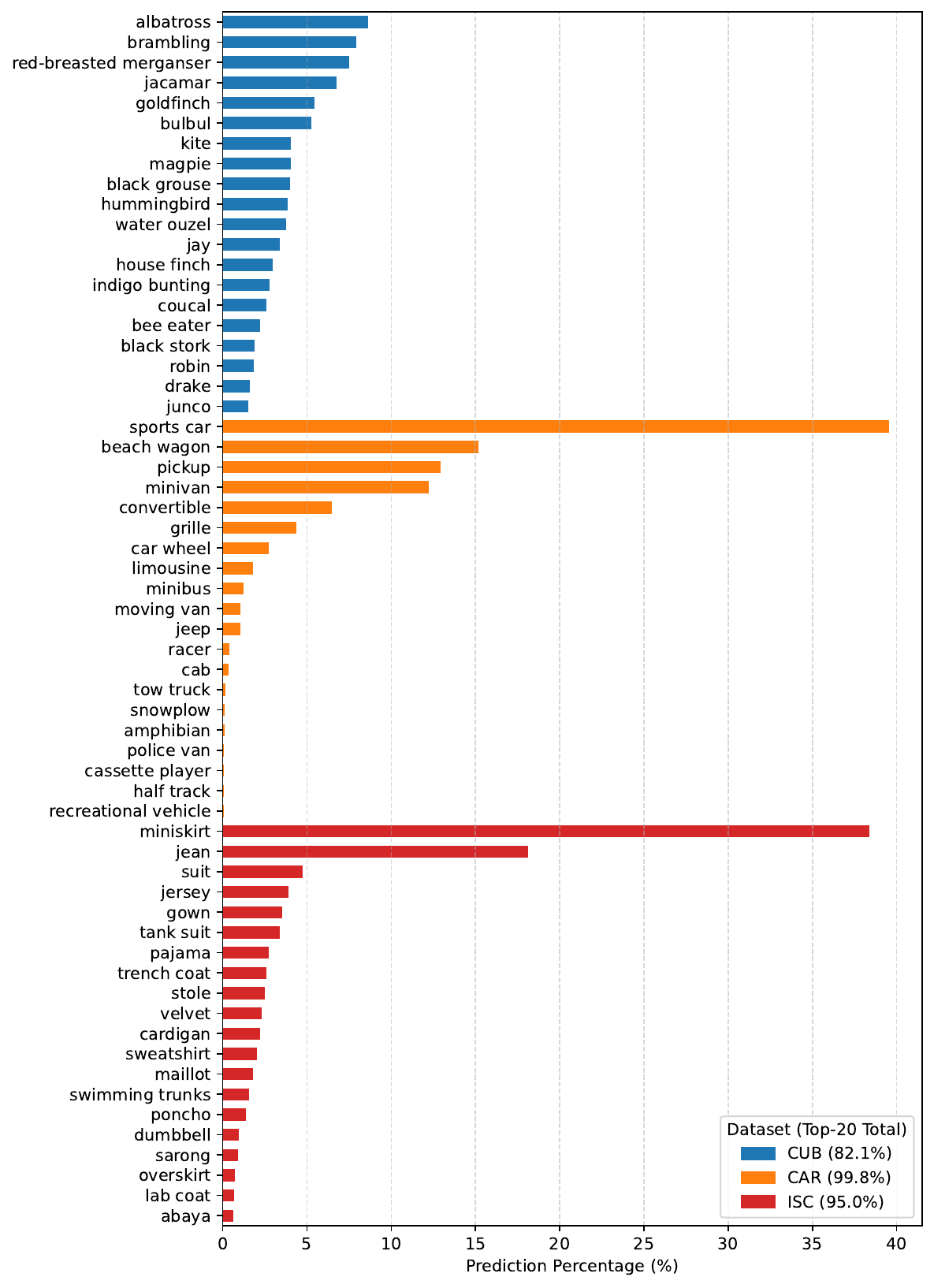}
    \caption{Top 20 classes for CUB, CAR, ISC. Predicted ImageNet class distributions for fine-grained benchmarks.}
    \label{fig:imagenet-distribution_cci}
\end{figure}

\begin{figure}[b]
    \centering
    \includegraphics[width=\linewidth]{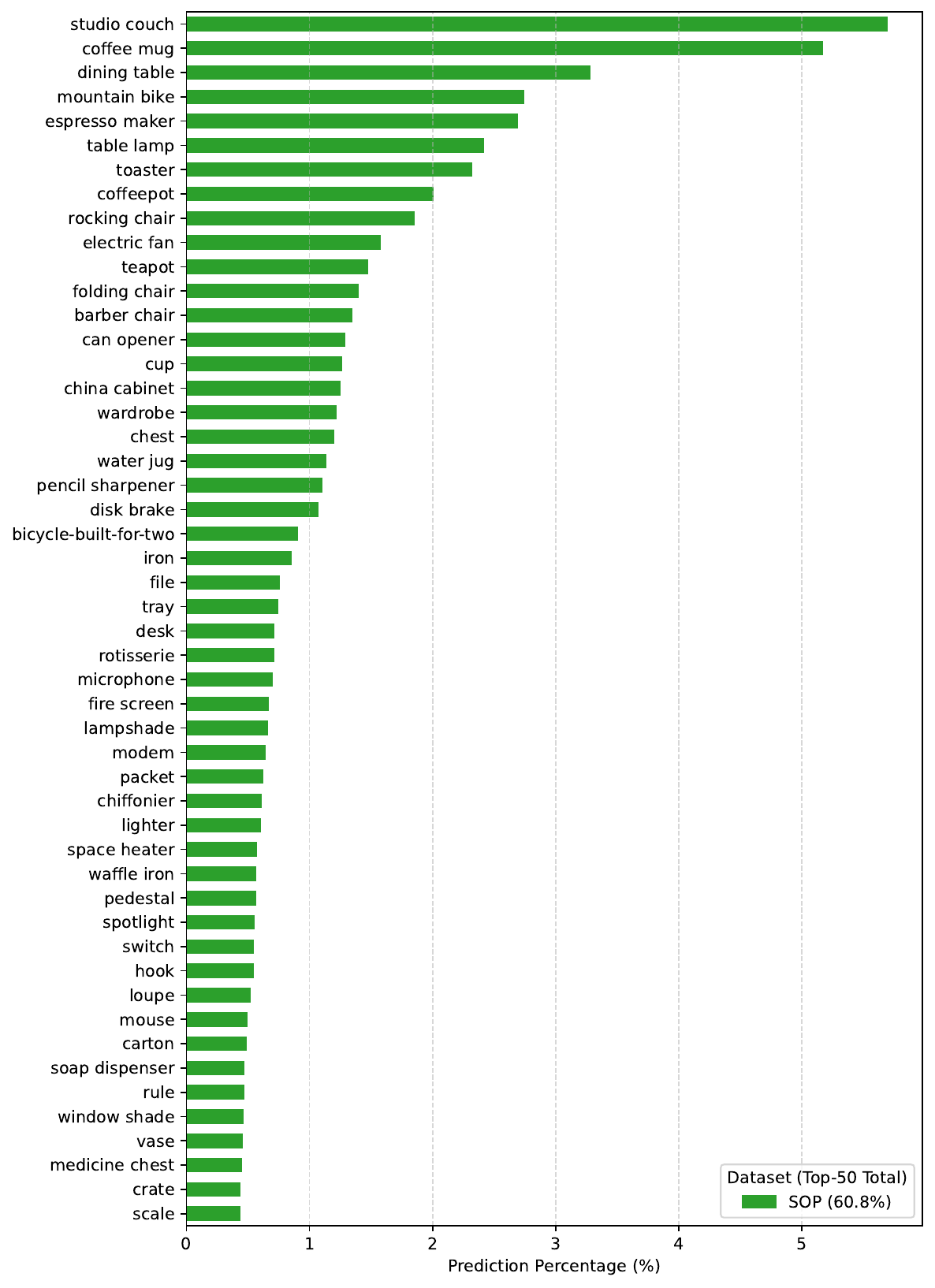}
    \caption{Top 50 classes for SOP. Predicted ImageNet class distributions for fine-grained benchmarks.}
  \label{fig:imagenet-distribution_sop}
\end{figure}

\Cref{fig:imagenet-distribution_sop} and \Cref{fig:imagenet-distribution_cci} provides a detailed view of how fine-grained benchmark images are classified by the pretrained ImageNet backbone. For each dataset, we aggregate the predicted ImageNet class counts over all images, sort classes by descending frequency, and truncate to the top 20 classes for CUB, CAR, and ISC, and to the top 50 classes for SOP. The y-axis lists the selected ImageNet class indices, and the x-axis shows the corresponding fraction of images predicted as that class. The numbers in the legend—for example, CUB: 82.1\% or CAR: 99.8\%—denote the fraction of predictions that fall within those top 20 (or 50) ImageNet classes. From these plots, one can clearly see that the CAR and ISC dataset’s predictions are highly concentrated in a very small subset of classes, confirming a stronger collapse and alignment in the pretrained feature space for that dataset.

\subsection{PCA Analysis Across Datasets}\label{sec:pca_add}

We extend our PCA‐based analysis to the CUB, SOP, and ISC datasets using the same experimental setup in Fig.\ref{fig:PC1}. For each dataset, we select another target class (No.23) in the main text to show that the observed phenomena are not specific to a single class. We identify near and far classes via the cosine similarity of their uncentered first principal components and project features into the principal component space of the far classes. As shown in Appendix  Fig.~\ref{fig:PC_all}, the randomly initialized models ($f_0$) yield diffuse, scattered distributions, whereas the pretrained models ($f_1$) exhibit pronounced collapse of both intra‐ and inter‐class variance. These consistent trends confirm that the NC-induced alignment and collapse phenomena are consistently observed across diverse fine-grained datasets.

\section{Additional Experimental Results}\label{sec:add_exps}

\subsection{Analysis of Proxy Drift and Recall on Remaining Datasets}\label{sec:drift_remain}

Table \ref{table:eta_sigma_sop_isc} presents the proxy drift and Recall@1 for each warmup LR \(\eta\), evaluated under three configurations: the random‐initialization baseline (no PI), NC-Init only (\(\sigma=0\)), and NC-Init + PI with \(\sigma=10^{-4}\) on SOP and \(\sigma=10^{-3}\) on ISC. Unlike Fig.3 in the main text, applying NC-Init does not cause a dramatic drop in proxy drift from 2.0, but instead keeps it below 2 in all settings—which is still lower than the baseline. Adding PI on top of NC-Init yields drift values almost identical to those of NC-Init alone, while overall Recall@1 improves across all $\eta$ settings. These results are consistent with the claim in the main text that PI provides a modest yet consistent boost in retrieval performance without significantly disrupting the NC alignment preserved by NC-Init.

\begin{table}[h]
\centering
\caption{\textbf{Comparison of three configurations of our method}—baseline, NC-Init only, and NC-Init with PI—across different warm-up LR \(\eta\) on the SOP and ISC datasets.}
\label{table:eta_sigma_sop_isc}
\footnotesize
\resizebox{\columnwidth}{!}{
\begin{tabular}{c
                |cc|cc|cc  %
                ||cc|cc|cc} %
\toprule
\multirow{2}{*}{$\eta$}
  & \multicolumn{6}{c||}{\bfseries SOP}
  & \multicolumn{6}{c}{\bfseries ISC} \\
  & \multicolumn{2}{c|}{Baseline}
  & \multicolumn{2}{c|}{NC-Init only}
  & \multicolumn{2}{c||}{NC-Init+PI}
  & \multicolumn{2}{c|}{Baseline}
  & \multicolumn{2}{c|}{NC-Init only}
  & \multicolumn{2}{c}{NC-Init+PI} \\
  & Drift & R@1 & Drift & R@1 & Drift & R@1
  & Drift & R@1 & Drift & R@1 & Drift & R@1 \\
\midrule
\(5\times10^{-4}\) 
  & 2.0215 & 81.47 & 1.8283 & 81.56 & 1.8408 & 81.60
  & 2.0200 & 91.29 & 1.7670 & 91.52 & 1.7674 & 91.66 \\
\(1\times10^{-3}\)
  & 2.0276 & 81.53 & 1.8498 & 81.62 & 1.8995 & 81.73
  & 2.0255 & 91.68 & 1.7862 & 91.90 & 1.7870 & 91.91 \\
\(5\times10^{-3}\)
  & 2.0298 & 81.79 & 1.9136 & 81.87 & 1.9128 & 82.48
  & 2.0245 & 91.96 & 1.8587 & 92.14 & 1.8588 & 92.46 \\
\bottomrule
\end{tabular}
}
\end{table}

\begin{figure}[H]
  \centering
  \begin{subfigure}[t]{0.24\linewidth}
    \centering
    \includegraphics[width=\linewidth]{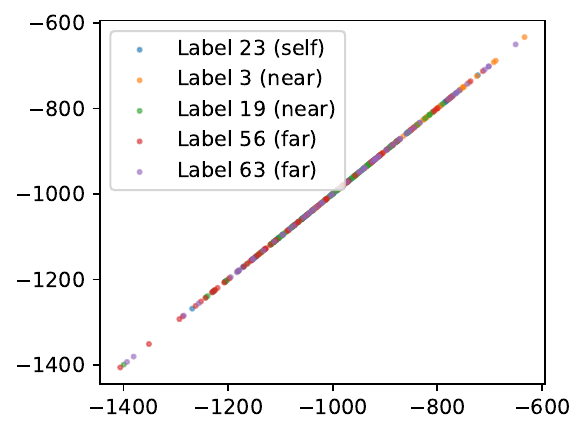}
    \caption{$f_0$ (CAR)}
    \label{fig:PC_all_f0_car}
  \end{subfigure}
  \begin{subfigure}[t]{0.24\linewidth}
    \centering
    \includegraphics[width=\linewidth]{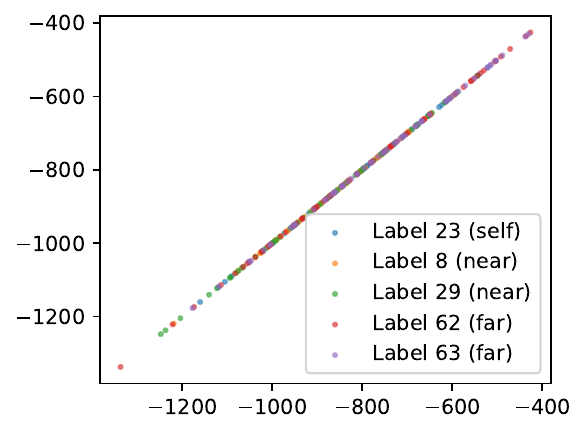}
    \caption{$f_0$ (CUB)}
    \label{fig:PC_all_f0_cub}
  \end{subfigure}
  \begin{subfigure}[t]{0.24\linewidth}
    \centering
    \includegraphics[width=\linewidth]{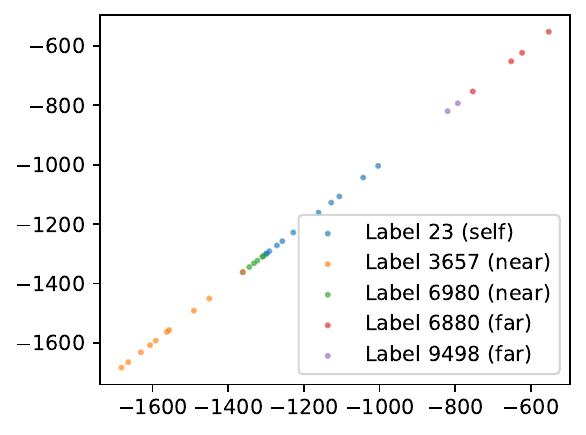}
    \caption{$f_0$ (SOP)}
    \label{fig:PC_all_f0_sop}
  \end{subfigure}
  \begin{subfigure}[t]{0.24\linewidth}
    \centering
    \includegraphics[width=\linewidth]{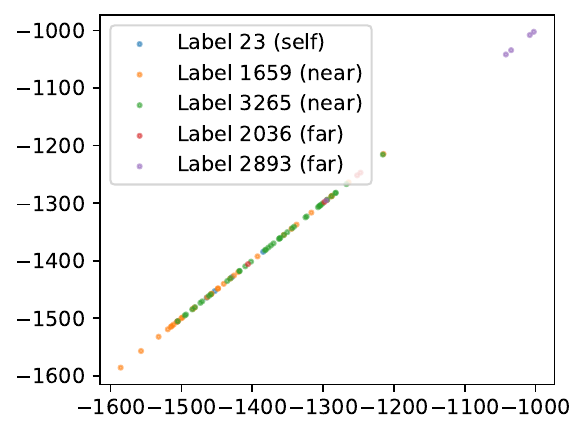}
    \caption{$f_0$ (ISC)}
    \label{fig:PC_all_f0_isc}
  \end{subfigure}

  \vspace{2mm}

  \begin{subfigure}[t]{0.24\linewidth}
    \centering
    \includegraphics[width=\linewidth]{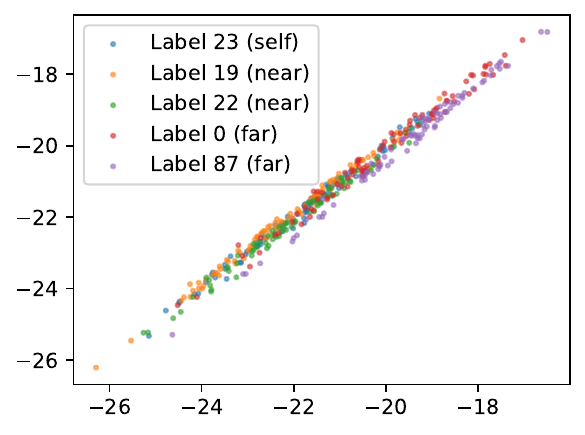}
    \caption{$f_1$ (CAR)}
    \label{fig:PC_all_f1_car}
  \end{subfigure}
  \begin{subfigure}[t]{0.24\linewidth}
    \centering
    \includegraphics[width=\linewidth]{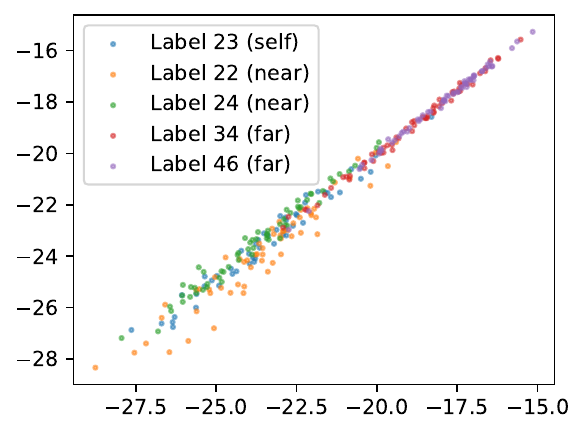}
    \caption{$f_1$ (CUB)}
    \label{fig:PC_all_f1_cub}
  \end{subfigure}
  \begin{subfigure}[t]{0.24\linewidth}
    \centering
    \includegraphics[width=\linewidth]{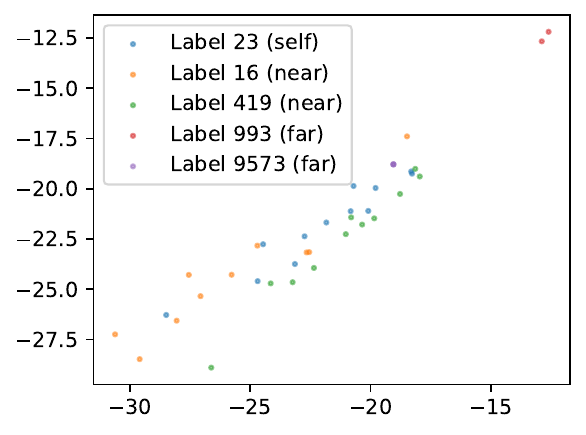}
    \caption{$f_1$ (SOP)}
    \label{fig:PC_all_f1_sop}
  \end{subfigure}
  \begin{subfigure}[t]{0.24\linewidth}
    \centering
    \includegraphics[width=\linewidth]{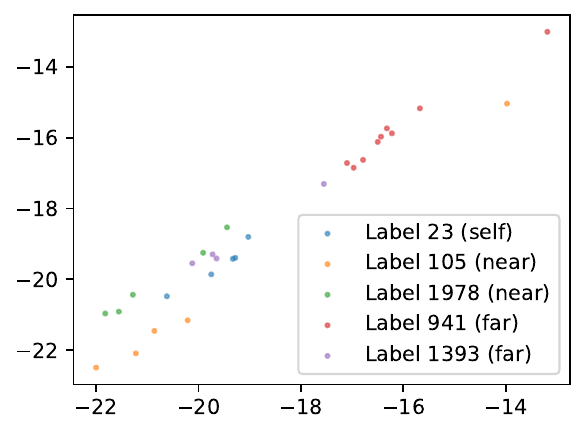}
    \caption{$f_1$ (ISC)}
    \label{fig:PC_all_f1_isc}
  \end{subfigure}

  \vspace{-2mm}
  \caption{PCA projections into the far‐class principal component space for four datasets. Top row: random initialization ($f_0$). Bottom row: ImageNet‐pretrained model ($f_1$). All datasets exhibit the same NC‐induced alignment and collapse phenomena observed in Fig.~\ref{fig:PC1} in the main text.}
  \label{fig:PC_all}
  \vspace{-4mm}
\end{figure}
\subsection{Experiments on Imagenet-1k}\label{sec:1k}

In addition to the ImageNet-21k results presented in the main text, we also evaluated our approach on a ResNet-50 backbone pretrained on ImageNet-1k to demonstrate its broad applicability. In our experiments, we selected NS as the baseline because it directly use the original class labels without additional operations. As shown in Tables \ref{tab:cub_results} and \ref{table:LS_comparison}, our method yields consistent gains over the baseline on ImageNet-1k. Using ImageNet-1k, we first performed a detailed ablation study to quantify the contribution of each individual module. Next, we conducted an entropy-based analysis of our training dynamics. Finally, we compared our approach against several popular regularization techniques—such as label smoothing and advanced mixup variants, highlight its superiority in preserving pretrained feature geometry while still achieving strong task-specific adaptation.

\subsubsection{Ablation: Initialization vs.\ Perturbation}\label{sec:ablate_init_pi}
We compared five variants on CUB—(i) the pretrained backbone alone, (ii) NormSoftmax (NS), (iii) NS with NC-Init, (iv) NS with PI, and (v) NS + NC + PI—reporting  Recalls. All runs share the same learning rate \(\eta\) and train for \(T\) steps; This allows us directly compare the effects of initialization and perturbation on both alignment with pretrained directions and downstream retrieval performance.

\begin{table*}[h]
    \centering
    \caption{Recall@k performance for \textbf{five variants of our proposed method}. Note that in the NS+PI cases, standard Kaiming initialization is used. These results represent the mean $\pm$ standard deviation computed over three independent runs for each configuration.}
    \label{tab:cub_results}
    \begin{tabular}{lcccc}
        \toprule
        CUB dataset & R@1 & R@2 & R@4 & R@8\\
        \midrule
        pretrained model & 54.0 $\pm$ 0.05 & 67.0 $\pm$ 0.12 & 78.4 $\pm$ 0.05 & 87.0 $\pm$ 0.00 \\
         +  NS & 66.7 $\pm$0.17 &	77.1 $\pm$0.12 &	85.4 $\pm$0.26 &	91.2 $\pm$0.05 \\
         \midrule
         +  NS + NC\_init & 67.2$\pm$0.05 & 77.4$\pm$0.08 & 86.2$\pm$0.09 & 91.5$\pm$0.08 \\
         \midrule
        + NS + PI & 66.9$\pm$0.08 & 77.7$\pm$0.12 & 86.0$\pm$0.05 & 91.2$\pm$ 0.05 \\

        \midrule
         + NS + NC\_init + PI &67.5$\pm$0.08 & 78.0$\pm$0.12 & 86.3$\pm$0.08 & 91.8$\pm$0.05  \\
        \bottomrule
    \end{tabular}
\end{table*}

Table \ref{tab:cub_results} reports the recall performance on the CUB dataset using a ResNet50 pretrained on ImageNet-1k as the backbone with Norm Softmax (NS) finetuning. For the baseline NS, adding only NC-init results in a 0.5\% improvement in Recall@1. In contrast, when only Perturbation Injection (PI) is applied (with standard Kaiming initialization), we observe a 0.2\% improvement which are not as significant. However, when both NC-init and PI are combined, it yields a 0.8\% improvement in Recall@1. These results indicate that the two modules need to work in tandem to produce meaningful performance gains.

\subsubsection{Comparison with Other Regularization Methods}\label{sec:other_reg}

We compared our method with both classical and recent regularization techniques in DML. Specifically, we evaluated its effectiveness against Label Smoothing when applied to NormSoftmax, as well as against more advanced regularization strategies such as Proxy Synthesis~\citet{gu2021proxy} and Metrix~\citet{venkataramanan2021takes}.

\begin{figure}[h]
    \centering
    \includegraphics[width=\linewidth]{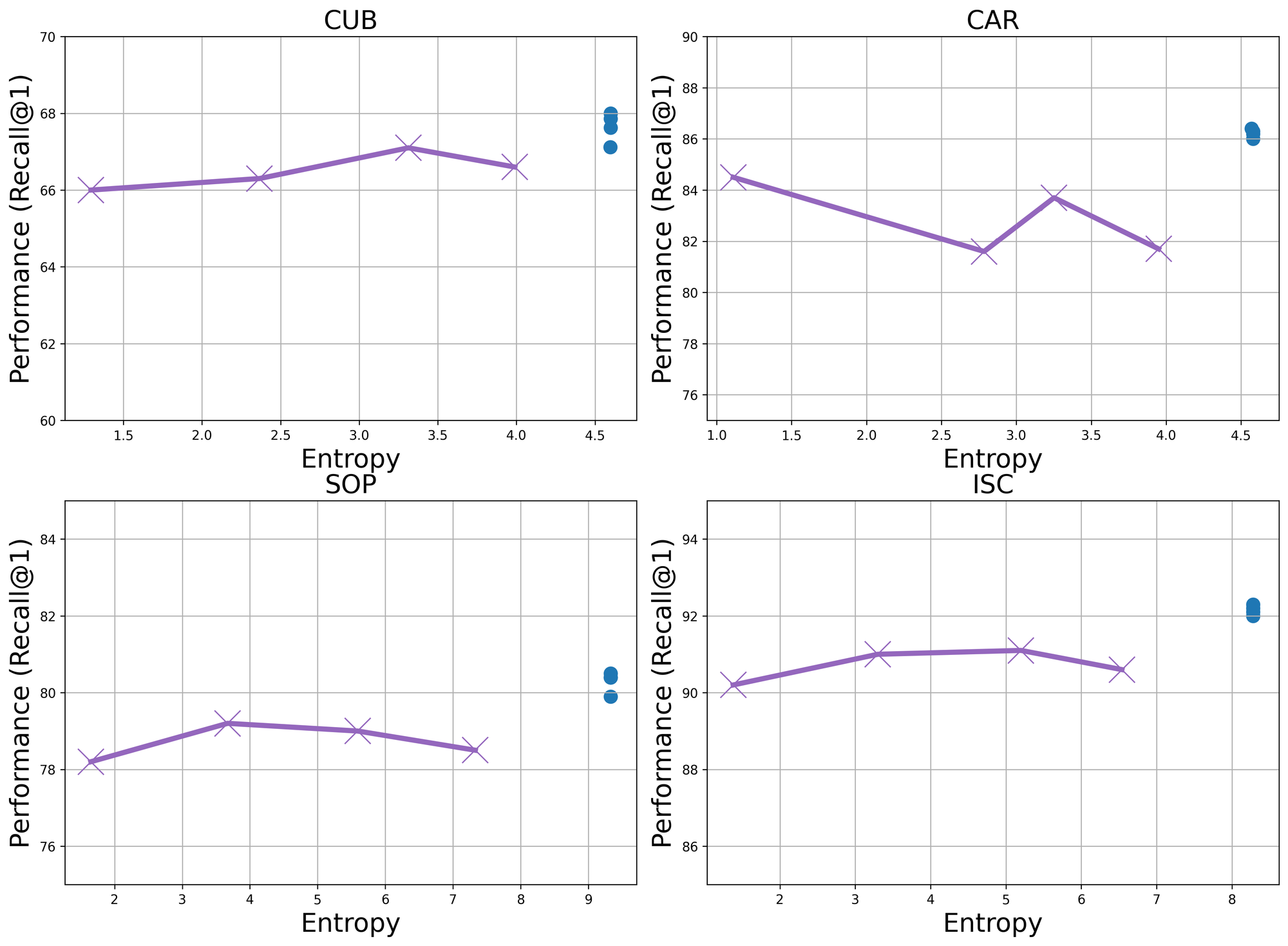}
    \caption{
      Comparison of Recall@1 and entropy curves for NS+Ours vs.\ NS+LS across four datasets: CUB, CAR, SOP, and ISC. The Label Smoothing baseline (NS+LS) is indicated by a purple line, while our method (NS+Ours) is shown as blue markers. As $\alpha$ increases, (NS+LS) reaches a maximum entropy beyond which its Recall@1 begins to decline. In contrast, (NS+Ours) maintains even higher entropy levels and simultaneously achieves superior Recall@1 across all four datasets, demonstrating that our perturbation‐injection strategy can harness increased output uncertainty without sacrificing—and indeed while improving—retrieval performance. }
    \label{fig:entropy}
\end{figure}

  \begin{sidewaysfigure}[h]
    \centering
    \begin{tabular}{cc}
      \includegraphics[width=0.48\linewidth]{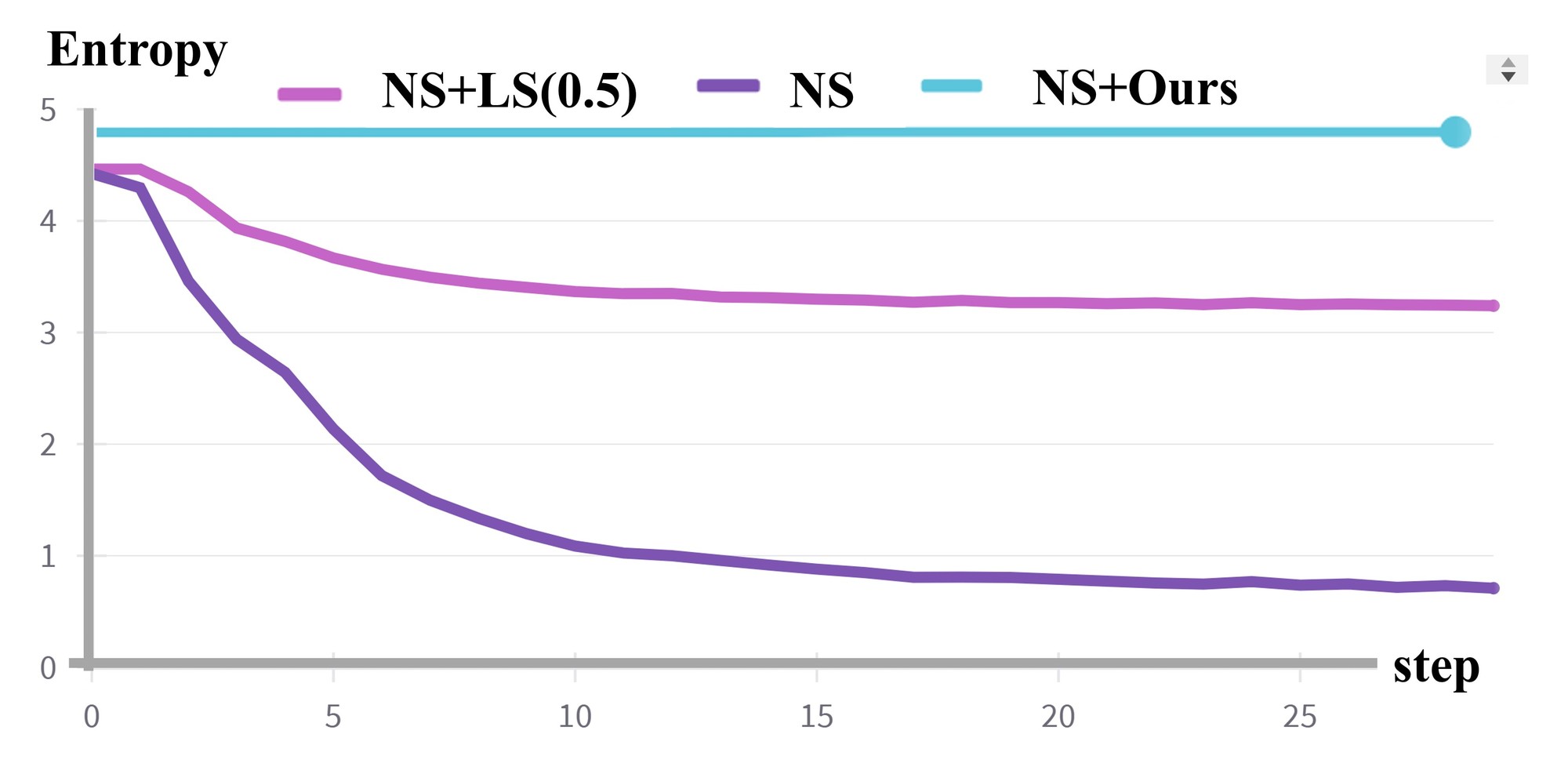}&
      \includegraphics[width=0.48\linewidth]{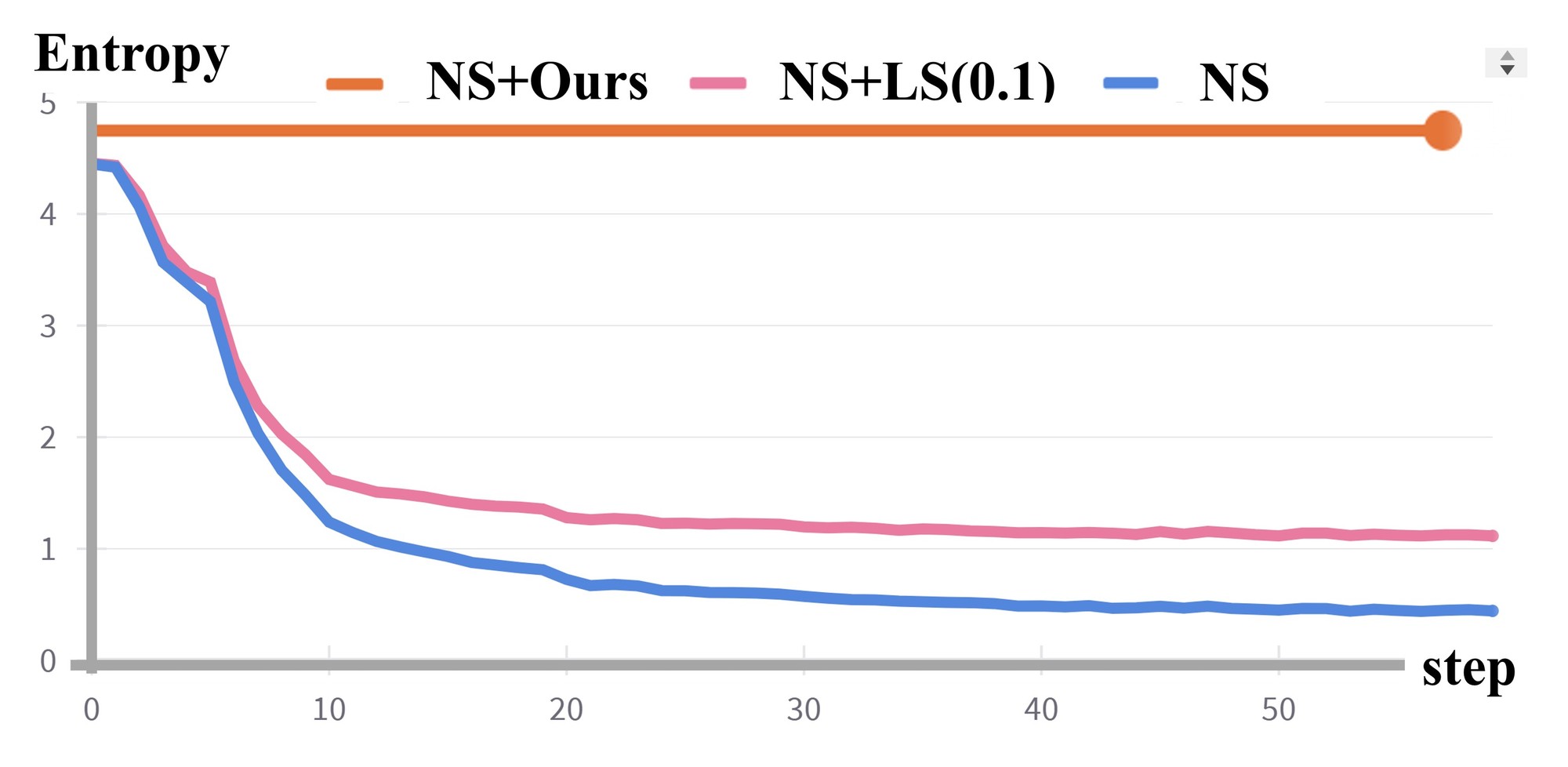}\\
      \includegraphics[width=0.48\linewidth]{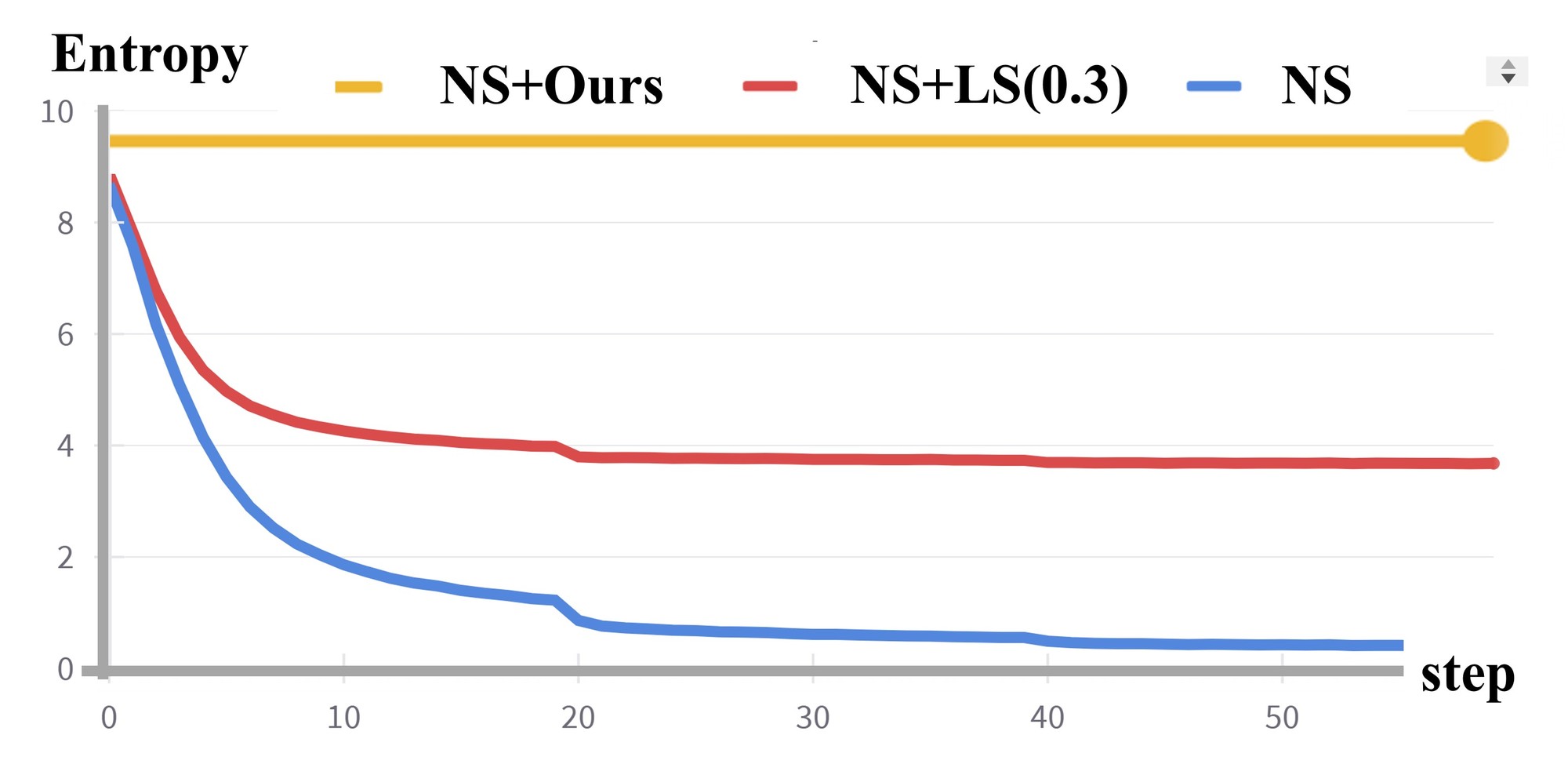}&
      \includegraphics[width=0.48\linewidth]{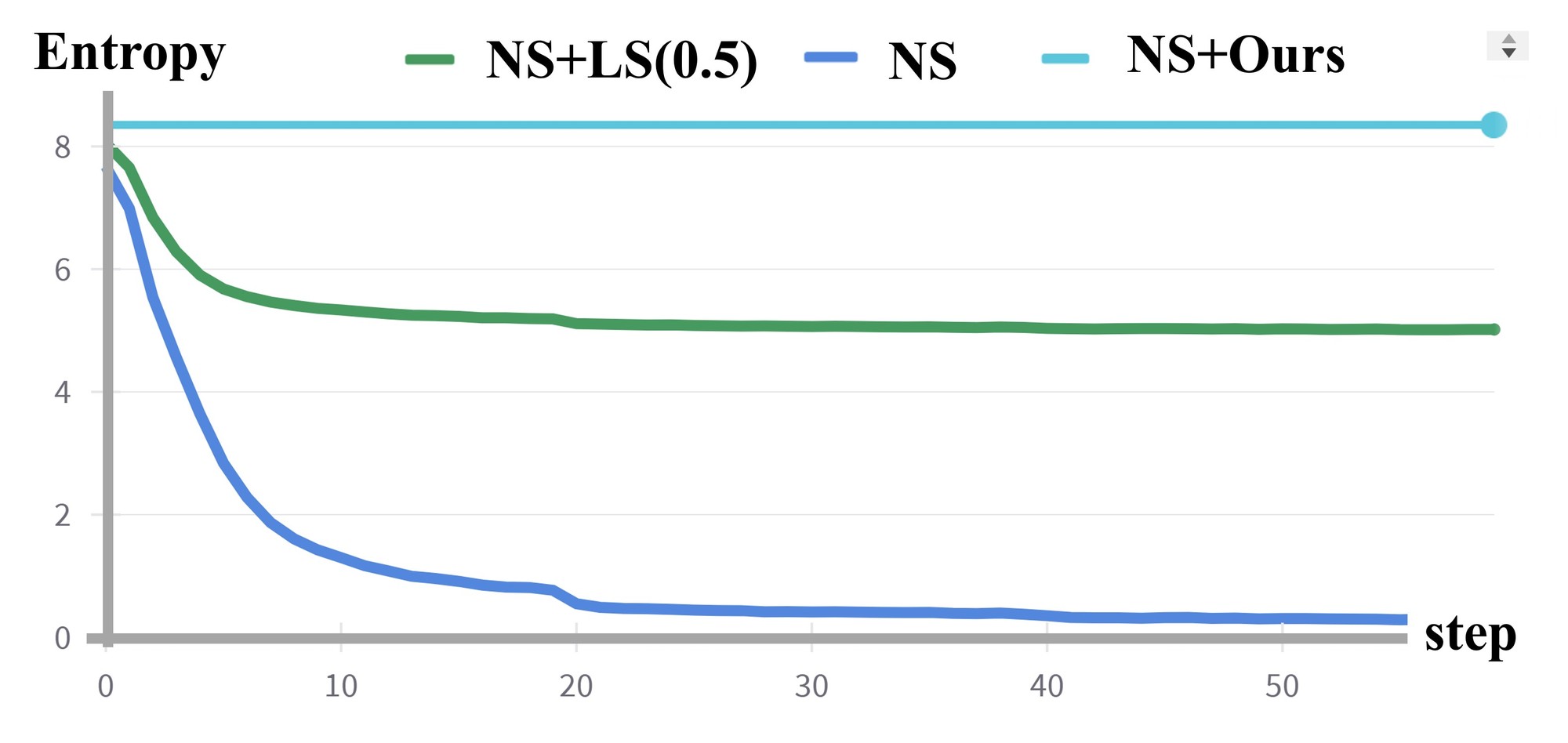}
    \end{tabular}
    \caption{Entropy trajectories during training for NormSoftmax (NS), NormSoftmax+Label Smoothing (NS+LS), and our method across four benchmarks CUB, CAR, SOP, and ISC. The proposed method consistently maintains higher entropy throughout training compared to both baselines.}
    \label{fig:entropy_step}
\end{sidewaysfigure}

\begin{table}[h]
\centering
\caption{Recall@k performance for \textbf{NormSoftmax (NS), NormSoftmax with Label Smoothing (NS + LS), and NormSoftmax with our method (NS + Ours)}. Results were reported separately for ImageNet-1K and ImageNet-21K pre-trained Resnet50 models.}
\vspace{1mm}
\renewcommand{\arraystretch}{1.2}
\begin{tabular}{l|l|cc|cc|cc|cc}
\toprule
\multirow{2}{*}{} &  & \multicolumn{2}{c|}{CUB} & \multicolumn{2}{c|}{CAR} & \multicolumn{2}{c|}{SOP} & \multicolumn{2}{c}{ISC} \\
& & R@1 & R@2 & R@1 & R@2 & R@1 & R@10 & R@1 & R@10 \\
\midrule
\multirow{3}{*}{\rotatebox{90}{\makecell{ImageNet \\ 1K}}} 
& NS & 66.2 & 76.7 & 84.2 & 90.7 & 79.9 & 91.1 & 91.5 & 97.8 \\
&  + LS & 67.1 & 77.7 & 84.8 & 90.7 & 79.2 & 90.3 & 91.1 & 97.7 \\
&  + \textbf{Ours} & \textbf{68.0} & \textbf{78.5} & \textbf{86.5} & \textbf{91.7} & \textbf{80.5} & \textbf{91.6} & \textbf{92.4} & \textbf{98.2} \\

\bottomrule
\end{tabular}
\label{table:LS_comparison}
\end{table}

\begin{table}[h]
\centering
\caption{Comparison with \textbf{regularization techniques} in terms of Recall@1. BB refers to the backbone,  baseline algorithm is Proxy Anchor, and \textit{Reg.} represents the regularization method.}
\label{table:regularization}
\begin{tabular}
{l||ccc|ccc}
\toprule
Baseline &\multicolumn{6}{c}{PA} \\
\midrule
BB & \multicolumn{3}{c|}{BN-Inception} & \multicolumn{3}{c}{ResNet50} \\
\textit{Reg.} & \textit{-} & \textit{PS} & \textbf{\textit{Ours}} & - & \textit{Metrix} & \textbf{\textit{Ours}} \\\midrule
CUB & 68.4 & 69.2 & \textbf{69.3} & 69.7 & \textbf{71.0}  & 69.9 \\
CAR & 86.1 & \textbf{86.9} & \textbf{86.9} & 87.7 & \textbf{89.1}  & 88.9 \\
SOP & 79.1 & 79.8 & \textbf{80.2} & - & 81.3  & \textbf{81.5} \\
ISC & 91.5 & 91.9 & \textbf{92.1} & - & 91.9 & \textbf{92.0} \\
\bottomrule
\end{tabular}

\end{table}

\textbf{Comparison with Label Smoothing.}
Label Smoothing~\citet{szegedy2016rethinking} is a regularization technique that softens target labels by redistributing a portion of the probability mass uniformly across all classes. Formally, for a given true class $y$, the smoothed label is defined as:
\begin{equation}\label{eq:LS}
    q_c = 
    \begin{cases}
        1 - \alpha + \frac{\alpha}{C}, & \text{if } c = y \\
        \frac{\alpha}{C}, & \text{otherwise},
    \end{cases}
\end{equation}
where $\alpha$ is the smoothing parameter, and $C$ is the number of classes.
Unlike Label Smoothing, which uniformly raises entropy across all classes, our perturbation injection exploits the clustering of similar classes induced by the NC phenomenon. By applying Gaussian noise uniformly to the weights, semantically similar classes—closely positioned in the embedding space—experience greater changes in their relative ranking by cosine similarity. This preserves high entropy from NC-Init and promotes smoother decision boundaries, particularly between similar classes. Thus, our method maintains high entropy throughout training, leading to better generalization to unseen classes compared to uniform label smoothing.
 To evaluate their relative performance, we conducted experiments comparing these two approaches. Table~\ref{table:LS_comparison} confirms that NormSoftmax (NS) with our proposed method consistently outperforms two baselines (NS, and LS) across all datasets. Moreover, Fig.\ref{fig:entropy_step} shows that the entropy of the proposed method remains consistently high throughout training across all datasets. In contrast, the entropy of NS steadily decreases toward zero as training progresses, while NS+LS maintains higher entropy than NS but remains lower than that of the proposed method.

The Recall@1 performance on the CUB, CAR, SOP, and ISC datasets reveals that the proposed method consistently surpasses both NS and LS, highlighting its effectiveness in improving generalization while preserving robust feature structures.

Notably, for datasets with fewer classes, such as CUB and CAR, LS improves performance over NS. However, for datasets with a larger number of classes (SOP and ISC), adding LS results in a performance drop compared to the baseline. This is likely due to the influence of the LS hyperparameter $\alpha$, which diminishes as the number of classes increases, since $\alpha$ is divided by the class count $C$ in Eq. \eqref{eq:LS}.
The optimal $\alpha$ values (0.1, 0.3, 0.5, 0.7) were experimentally determined for LS. Additionally, the NS used in these experiments followed the same loss function as standard NS, but the experimental setup—including pooling type and embedding dimensions—was aligned with the PA framework, explaining the differences from the results in Table 1. For our method, all settings  remained identical to the baseline, except for the hyperparameters specific to our approach.

\textbf{Relationship Between Entropy and Performance.}

Fig.\ref{fig:entropy} compares Recall@1 performance and entropy for the proposed \colorbox{gray!20}{NS + Ours} and Label Smoothing (NS+LS) across the CUB, CAR, SOP, and ISC datasets. In this analysis, we varied the hyperparameters for each method—$\alpha$ hyperparameter for LS, and $\sigma$ for our method—to explore the relationship between entropy and performance.
It is evident that \colorbox{gray!20}{NS + Ours} consistently achieves higher performance while maintaining higher entropy compared to NS+LS.
The key distinction between our method and LS lies in the relationship between performance and entropy. While LS initially improves performance as entropy increases, this effect diminishes and eventually reverses beyond a certain point, as shown in Fig.\ref{fig:entropy}. This suggests that LS has a diminishing impact on performance once entropy becomes too high, likely due to its uniform smoothing applied indiscriminately across all classes.

In contrast, our method benefits from a maintenance of high entropy, leveraging the similarity relationships in the pre-trained model. This targeted approach improves generalization, as demonstrated by the consistent performance gains across all datasets in Fig.\ref{fig:entropy}. \textit{The high entropy in} \colorbox{gray!20}{NS + Ours} \textit{is not a uniform adjustment across all classes but  is instead guided by the model's internal similarity structure, allowing for a more targeted and effective preservation of entropy.} This mechanism enables \colorbox{gray!20}{NS + Ours} to maintain high performance even with sustained high entropy, unlike LS, which may suffer from over-smoothing and a subsequent drop in performance.
Fig.\ref{fig:entropy_step} tracks the evolution of softmax entropy over the course of training for each method. Across all datasets, our proposed NC-Init+PI maintains the highest entropy throughout training, with Label Smoothing (NS+LS) consistently ranking second.

These results emphasize the critical relationship between entropy and performance, showing that a carefully regulated maintenance of high entropy—rather than a uniform adjustment—enhances generalization and improves performance.

\begin{figure}[t]
  \centering
      \includegraphics[width=\linewidth]{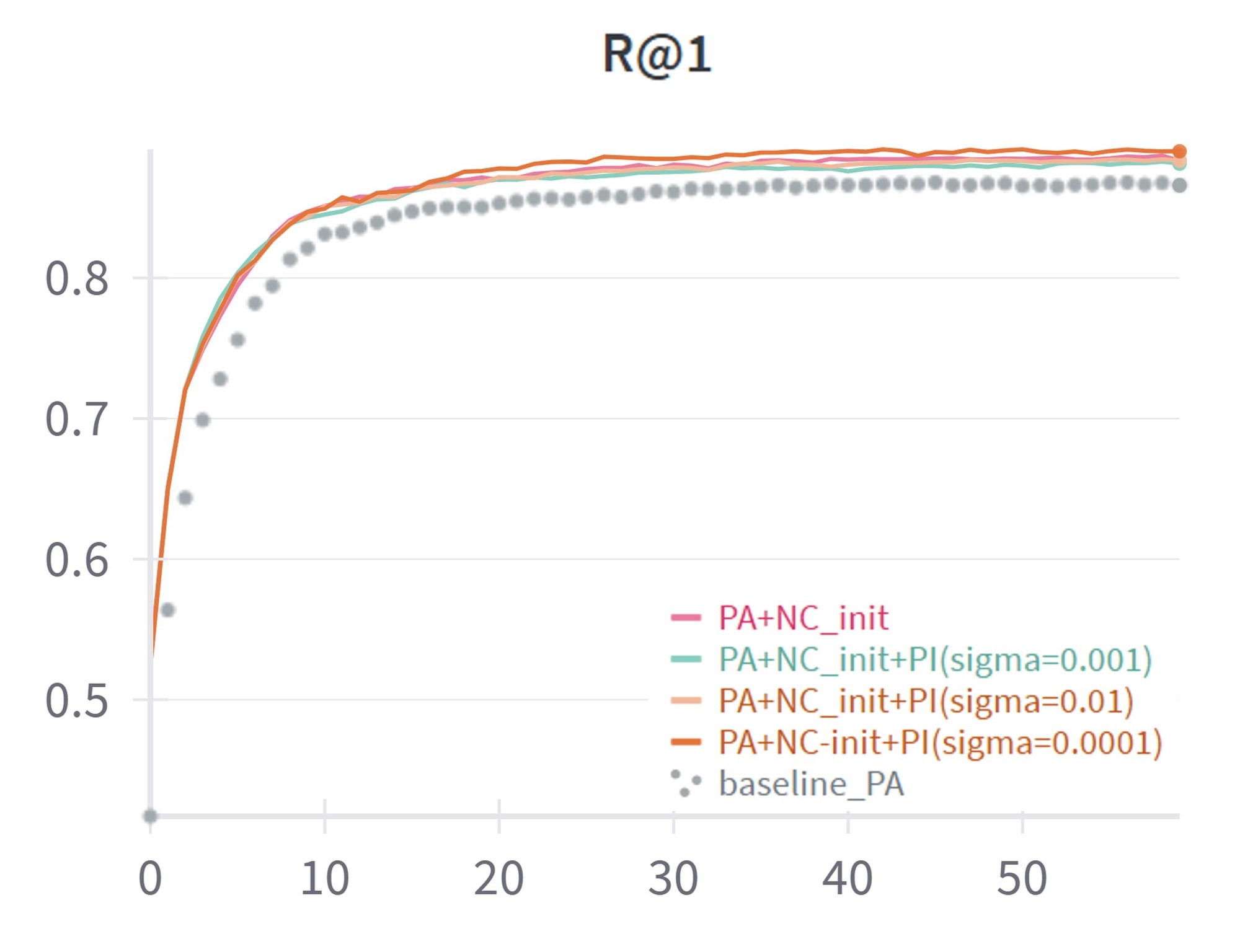}
    \captionsetup{type=figure}
    \caption{%
      \textbf{Warm‐up convergence} of Recall@1 on CAR. Gray dots: Proxy‐Anchor reaches 80\% by epoch 7; NC‐Init+PI by epoch 5.
    }
    \label{fig:car_convergence}
\end{figure}

\begin{table}[t]
\centering
\begin{tabular}{lccc}
  \toprule
   & R@1  & R@2  & R@4  \\
  \midrule
  CE               & 48.9 & 68.2 & 84.8 \\
  PA               & 50.3 & 69.7 & 85.4 \\
  \midrule
  PA+Ours (σ=1.0)  & 47.9 & 67.5 & 83.8 \\
  PA+Ours (σ=0.1)  & 52.2 & 71.2 & 85.9 \\
  PA+Ours (σ=0.01) & 53.9 & 72.6 & 86.4 \\
  PA+Ours (σ=0.001)& 53.7 & 71.9 & 86.6 \\
  PA+Ours (σ=0.0001)&50.5 & 70.0 & 85.6 \\
  \bottomrule
\end{tabular}
\caption{Recall performance under a simulated long‐tailed CIFAR‐10 split.}
\label{tab:longtail_full}
\end{table}

\textbf{Comparison with Proxy Synthesis and Metrix.} 
Table~\ref{table:regularization} provides a detailed comparison with recent regularization techniques designed to improve generalization in DML. Proxy Synthesis (PS) uses mixup in the embedding space to generate synthetic samples, while Metrix extends mixup to the input, embedding, and feature levels for enhanced augmentation. Both methods were evaluated on a single backbone—PS with BN-Inception and Metrix with ResNet50. In contrast, our method was tested on both backbones, offering a more comprehensive evaluation.

Our method consistently outperforms PS across all datasets and backbones. While Metrix showed slightly better results on the CUB and CAR datasets, our method achieved superior performance on larger datasets like SOP and ISC, demonstrating its scalability. A potential explanation for this trend is that as the number of classes increases (\eg CUB: 100, CAR: 98, SOP: 11,318, ISC: 3,997), proxies in the embedding space become less orthogonal compared to smaller datasets. This increases the importance of geometric relationships between proxies for performance, and our method effectively captures and leverages these relationships.

Compared to these augmentation-based methods, our approach also offers favorable computational complexity.
Empirically, under identical settings (batch size 128 on an NVIDIA RTX 3090), our method requires only 2.93 s per training iteration—this measurement holds regardless of Gaussian noise injection, since noise adds neither memory nor time overhead at forward-pass. By contrast, PS requires 4.45 s per iteration (+52 \%) and Metrix 4.21 s (+44 \%). The sole extra computation in our pipeline is the one-time NC initialization of the classification head, which takes 8.1 s on CUB-200. Amortizing this cost over 2,820 total iterations (5,994 samples, 60 epochs, batch size 128) yields approximately 2.9 ms of overhead per iteration (≈0.6 \% of the 2.93 s base time), an order of magnitude smaller than the per-iteration increases of PS and Metrix. Moreover, since class PCs can be computed once per pretrained model and dataset and stored, all subsequent runs incur zero initialization cost.

Despite its simplicity—relying on NC-Init and Gaussian noise injection—our approach achieves performance that matches or surpasses more advanced methods. Additionally, it demonstrates exceptional scalability to larger datasets and benefits significantly from leveraging pretrained models trained on larger datasets like ImageNet-21K. While methods such as PS and Metrix may also benefit from larger pretrained datasets, the performance difference between the reproduced PA results and our method (Table 1 in the main text) indicates that our improvements are not solely attributable to using a larger pretrained model but also stem from the inherent advantages of our approach.

\subsection{Analysis on Fast Convergence}\label{sec:fastconv}

Fig.\ref{fig:car_convergence} shows the Recall@1 on the CAR dataset over warm-up epochs for three configurations: Proxy-Anchor (gray dots), NC-Init + Proxy-Anchor, and NC-Init + PI + Proxy-Anchor with varying $\sigma$. While Proxy-Anchor is known for its rapid performance saturation—reaching 80\% Recall@1 by the 7th warm-up epoch—our NC-Init + PI configuration achieved the same threshold in just 5 epochs, effectively reducing warm-up time by over 25\%. This demonstrates that combining high-quality initialization through NC-Init with targeted perturbation not only preserves the fast convergence characteristics of Proxy-Anchor but also accelerates early performance gains—all without incurring any additional inference cost.

\subsection{Performance Evaluation Under Severe Class Imbalance}\label{sec:longtail}

Table~\ref{tab:longtail_full} contains the long-tailed CIFAR-10 results, demonstrating that our method remains effective even under severe class imbalance. Following prior work \citet{rangwani2022escaping}, we constructed a long-tailed split of CIFAR-10 by subsampling the dataset to include 5000, 2997, 1796, 1077, 645, 387, 232, 139, 83, and 50 examples per class. Odd-indexed classes (1, 3, 5, 7, 9) were used for training, while even-indexed classes (2, 4, 6, 8, 10) were reserved for testing. All models were based on a ResNet-18 architecture pretrained on ImageNet-1K.

Compared to standard Cross-Entropy (CE) and Proxy Anchor (PA), our PA + Ours variant achieved significantly higher Recall@1, Recall@2, and Recall@4 when the perturbation strength $\sigma$ was appropriately set.  In particular, $\sigma=0.01$ yields the best performance, with Recall@1 of 53.9\% (vs. 50.3\% for PA), Recall@2 of 72.6\% (vs. 69.7\%), and Recall@4 of 86.4\% (vs. 85.4\%). Performance degraded with both excessively large ($\sigma=1.0$) and very small ($\sigma=10^{-4}$) noise, highlighting that maintaining a moderate, bounded level of drift is essential for correcting class imbalance while preserving the underlying pretrained structure.

These findings confirm that our NC-Init + Perturbation scheme not only preserves the rich structural priors of the pretrained model but also introduces an appropriate degree of intra-class variability, thereby enhancing retrieval performance under skewed, real-world-like class distributions.

\chapter{Appendix of PeriUn: Enhancing Unlearning by Selectively Forgetting Peripheral Samples}

\section{Hyperparameter Information}

\subsubsection{Hyperparamter Searching Method}
As shown in \Cref{tab:hyperparam_searchrange}, we performed hyperparameter search using the same range provided in \citet{zhao2024makesunlearninghard}. The search was conducted using an unlearning of the first seed and an initialization of the first seed.
The selected hyperparameters were then used for all experiments.

\subsubsection{Hyperparameters of Baseline Method}
The optimal values were selected as summarized in \Cref{tab:opt_hyperparam}.
All quantitative and qualitative experiments were conducted using these optimized hyperparameters, ensuring fairness and enabling us to investigate each model architecture under its optimal configuration.

\subsubsection{Hyperparameters of PeriUn$+$[GA, GAGD, RL, SU]}
\Cref{tab:optsu_hyperparam} reports the hyperparameters of PeriUn+SU used for the experiments presented in \textit{Comparison with the State-of-the-art Baselines} and \textit{Effect of Selection Ratio}.
\Cref{tab:gapours}, \Cref{tab:gagdpours}, and \Cref{tab:rlpours} provides the hyperparameters used to reproduce \textit{
Applying PeriUn to Other Baselines}.
In particular, the results for RL in \Cref{tab:rlpours} exhibit an inverted U-shape relationship between $\alpha$ and ToW performance, consistent with the interpretation provided in the main results \textit{Effect of Selection Ratio}, thereby supporting our analysis.

\section{Comparison with Baseline}
\subsection{Quantitative Analysis}
This section presents additional comparisons in the Softmax space between our method (RL$+$PeriUn, SU$+$PeriUn) and the baseline (RL, SU).
We observe that PeriUn produces output probabilities more similar to those of the retrained model.
Refer for RL methods \Cref{fig:softmax-randomlabel-cifar10-resnet18-seed0},
\Cref{fig:softmax-randomlabel-cifar100-resnet50-seed0},
\Cref{fig:softmax-randomlabel-TinyImagenet-resnet18-seed0}, and 
\Cref{fig:softmax-randomlabel-TinyImagenet-vgg16_bn-seed0}.
Refer for SU methods \Cref{fig:softmax-randomlabel_salun-cifar10-resnet18-seed0},
\Cref{fig:softmax-randomlabel_salun-cifar100-resnet50-seed0},
\Cref{fig:softmax-randomlabel_salun-TinyImagenet-resnet18-seed0}, and 
\Cref{fig:softmax-randomlabel_salun-TinyImagenet-vgg16_bn-seed0}.

\subsection{Qualitative Comparison}
\Cref{fig:random_saliency_4x2} presents a comparison between the basic Random Label method and the Random Label method combined with PeriUn.
In addition, we quantitatively evaluated, in the SU setting, the disagreement in correct/incorrect predictions between $(\mathcal{M}_r, \mathcal{M}_{\text{base}})$ and $(\mathcal{M}_r, \mathcal{M}_{\text{ours}})$ for the samples that were not removed during the training of $\mathcal{M}_{\text{ours}}$. The results are summarized in \cref{tab:addi_quan_diff}. Our method aligns more closely with the excluded samples than the baseline.

\section{Additional Confidence Distribution Results}
\begin{figure*}[htbp]
    \centering
    \begin{subfigure}[b]{\linewidth}
        \centering
        \includegraphics[width=0.9\linewidth]{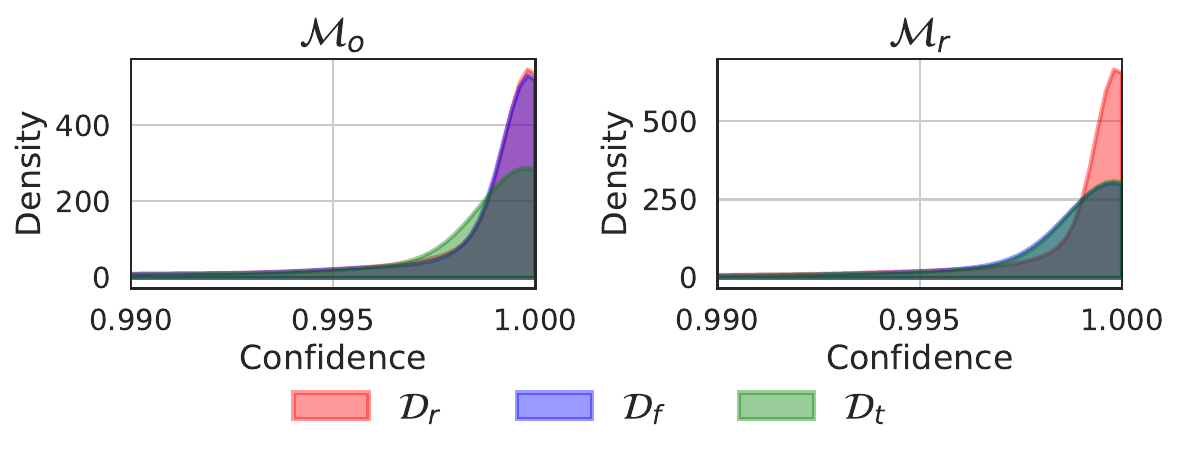}
        \caption{Unlearn seed 0}
    \end{subfigure}
    \begin{subfigure}[b]{\linewidth}
        \centering
        \includegraphics[width=0.9\linewidth]{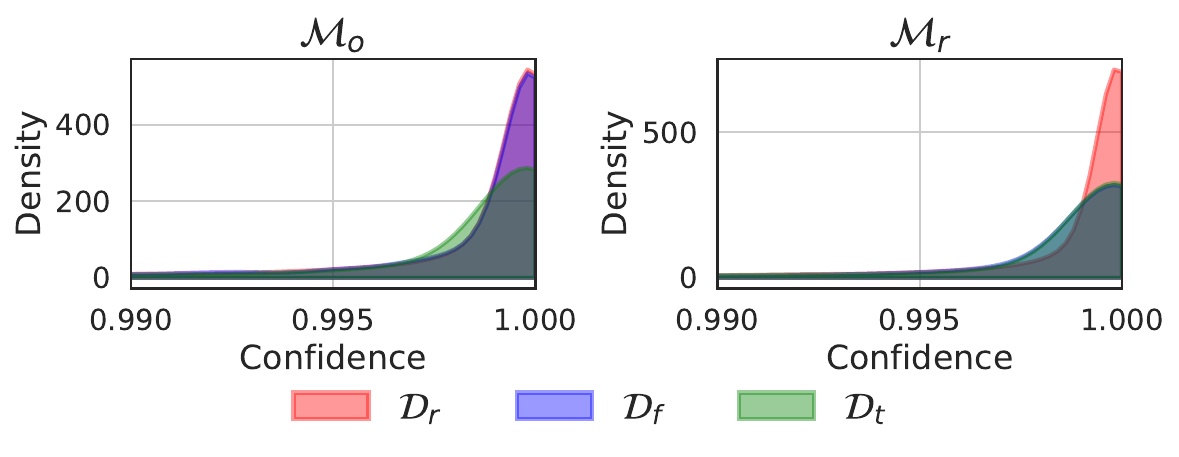}
        \caption{Unlearn seed 1}
    \end{subfigure}
    \begin{subfigure}[b]{\linewidth}
        \centering
        \includegraphics[width=0.9\linewidth]{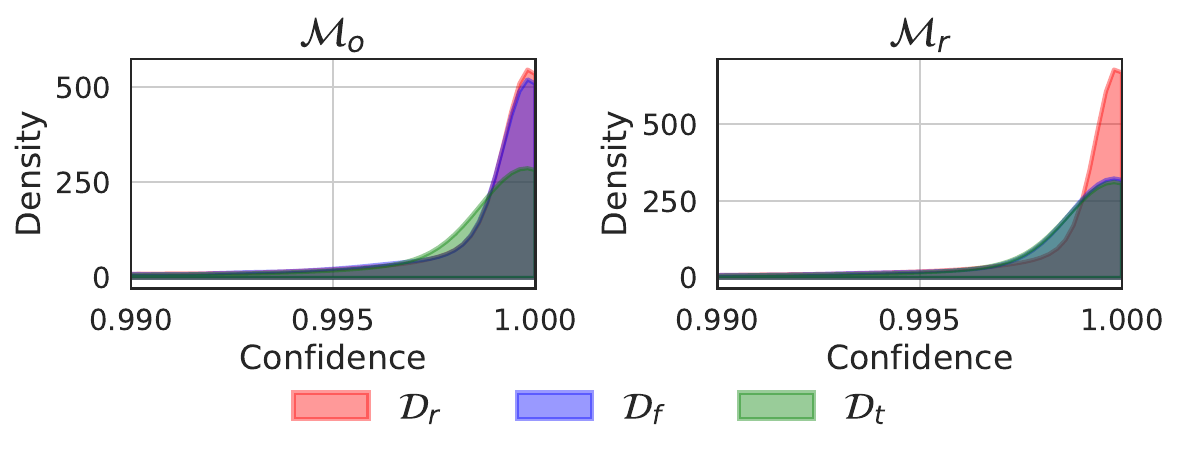}
        \caption{Unlearn seed 2}
    \end{subfigure}
    \caption{CIFAR10-ResNet18 Confidence Distribution}
    \label{fig:conf_dist_appendix_cifar10-resnet18}
\end{figure*}

\begin{figure*}[htbp]
    \centering
    \begin{subfigure}[b]{\textwidth}
        \centering
        \includegraphics[width=0.9\linewidth]{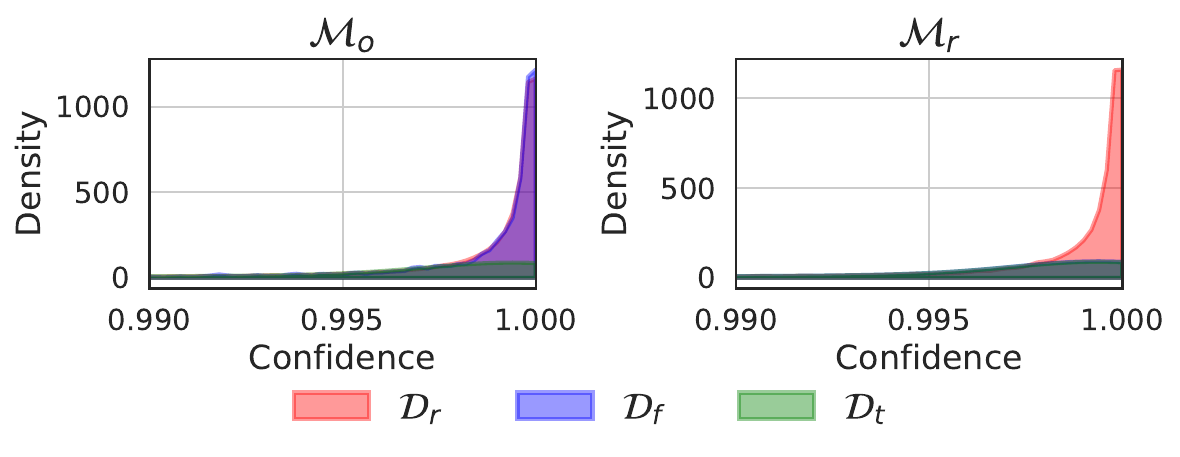}
        \caption{Unlearn seed 0}
    \end{subfigure}
    \begin{subfigure}[b]{\textwidth}
        \centering
        \includegraphics[width=0.9\linewidth]{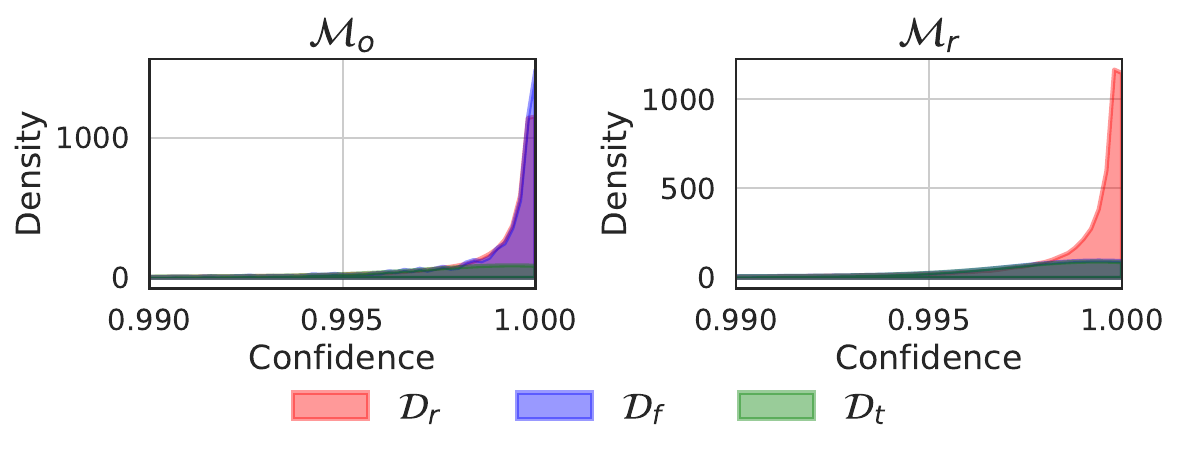}
        \caption{Unlearn seed 1}
    \end{subfigure}
    \begin{subfigure}[b]{\textwidth}
        \centering
        \includegraphics[width=0.9\linewidth]{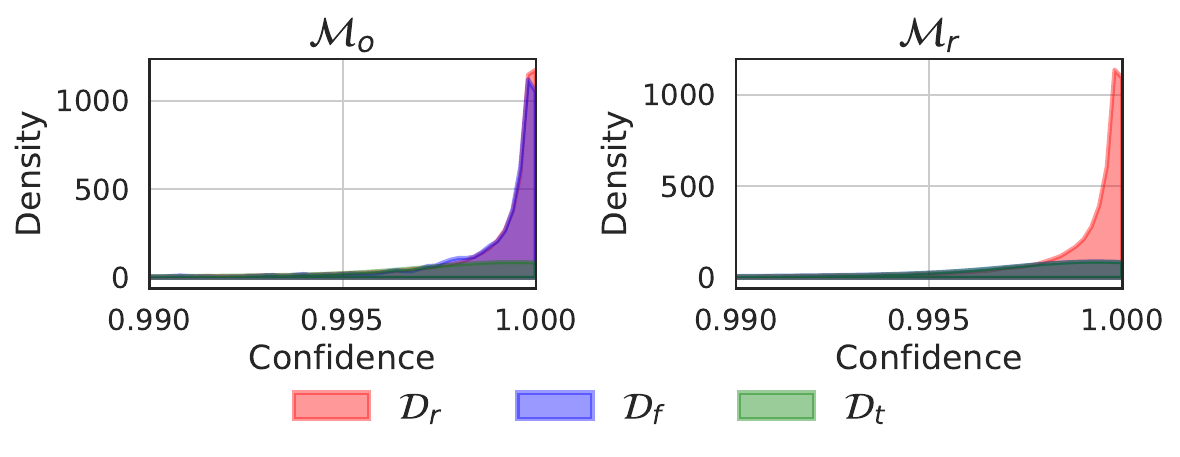}
        \caption{Unlearn seed 2}
    \end{subfigure}
    \caption{CIFAR100-ResNet50 Confidence Distribution}
    \label{fig:conf_dist_appendix_cifar100-resnet50}
\end{figure*}

\begin{figure*}[htbp]
    \centering
    \begin{subfigure}[b]{\textwidth}
        \centering
        \includegraphics[width=0.9\linewidth]{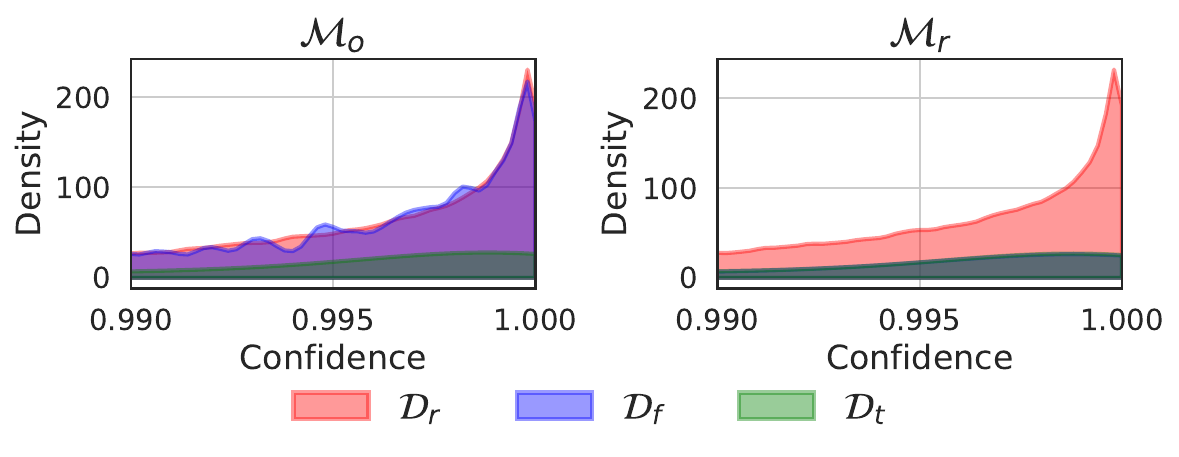}
        \caption{Unlearn seed 0}
    \end{subfigure}
    \begin{subfigure}[b]{\textwidth}
        \centering
        \includegraphics[width=0.9\linewidth]{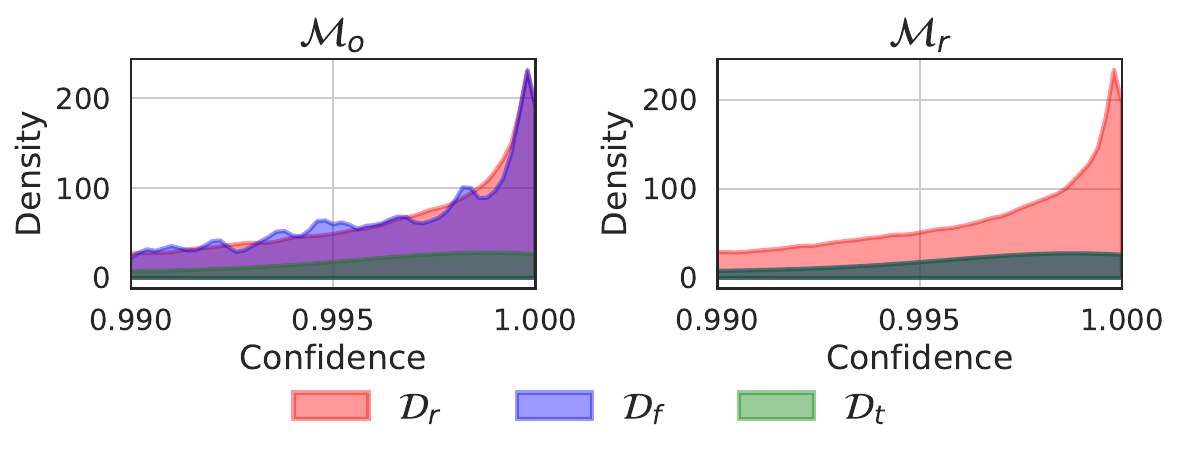}
        \caption{Unlearn seed 1}
    \end{subfigure}
    \begin{subfigure}[b]{\textwidth}
        \centering
        \includegraphics[width=0.9\linewidth]{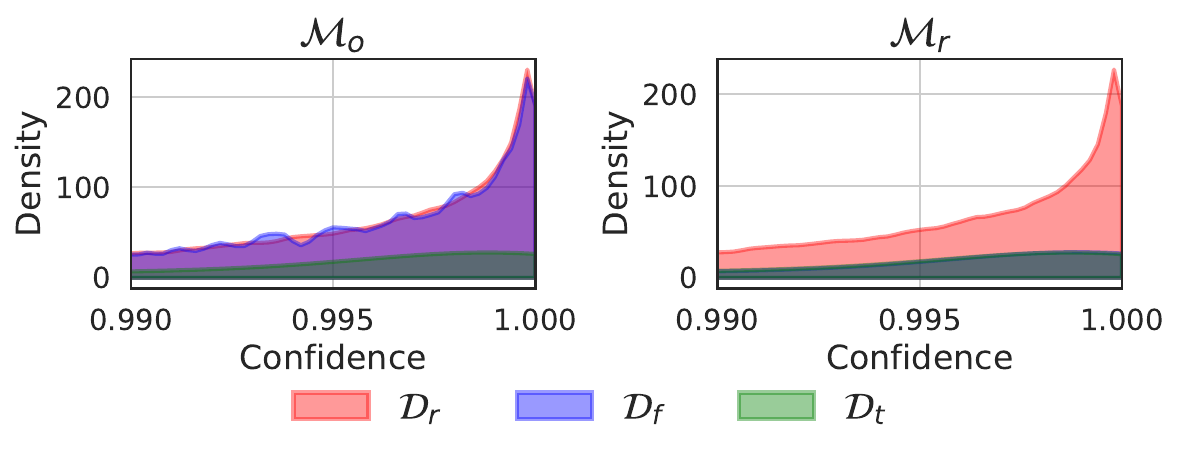}
        \caption{Unlearn seed 2}
    \end{subfigure}
    \caption{TinyImageNet-ResNet18 Confidence Distribution}
    \label{fig:conf_dist_appendix_TinyImagenet-resnet18}
\end{figure*}

\begin{figure*}[htbp]
    \centering
    \begin{subfigure}[b]{\textwidth}
        \centering
        \includegraphics[width=0.9\linewidth]{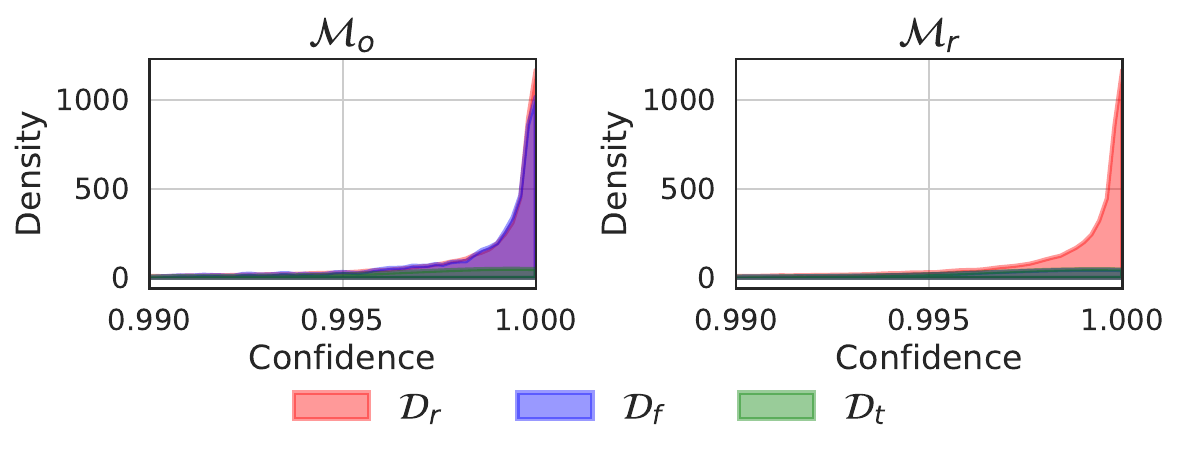}
        \caption{Unlearn seed 0}
    \end{subfigure}
    \begin{subfigure}[b]{\textwidth}
        \centering
        \includegraphics[width=0.9\linewidth]{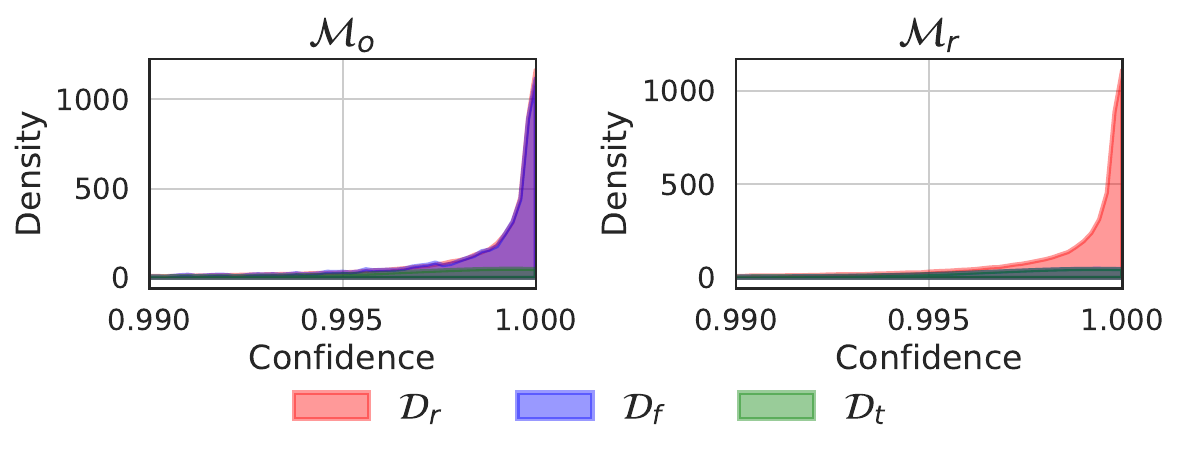}
        \caption{Unlearn seed 1}
    \end{subfigure}
    \begin{subfigure}[b]{\textwidth}
        \centering
        \includegraphics[width=0.9\linewidth]{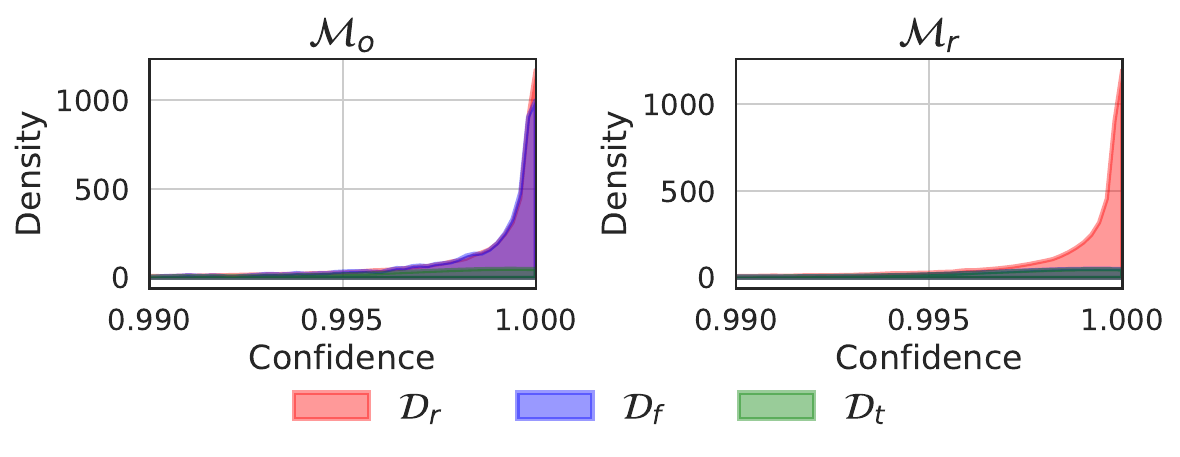}
        \caption{Unlearn seed 2}
    \end{subfigure}
    \caption{TinyImageNet-VGG16-bn Confidence Distribution}
    \label{fig:conf_dist_appendix_TinyImagenet-vgg16_bn}
\end{figure*}

We provide confidence distribution plots, extending \textit{Observation 1: Seen vs. Unseen} in the main text. Specifically, we present KDE estimates of the confidence scores output by $\mathcal{M}_{o}$ and $\mathcal{M}_{r}$ when evaluated on $\mathcal{D}_{f}$, $\mathcal{D}_{r}$, and $\mathcal{D}_{t}$, using larger figure size and multiple unlearning seeds.
As discussed in the main text, seen data exhibit overconfident distributions, while unseen data show relatively underconfident behavior compared to the seen data.
Refer to \Cref{fig:conf_dist_appendix_cifar10-resnet18}, \Cref{fig:conf_dist_appendix_cifar100-resnet50}, \Cref{fig:conf_dist_appendix_TinyImagenet-resnet18}, and \Cref{fig:conf_dist_appendix_TinyImagenet-vgg16_bn}.

\section{Additional Discrepancy analysis}
\begin{figure*}[htbp]
    \centering

    \begin{subfigure}[b]{0.48\textwidth}
        \centering
        \includegraphics[width=\linewidth]{Figures/periun/conf_change/cifar10_resnet18_unlearn_seed_0_confidence_diff.pdf}
        \caption{Confidence difference (Seed 0)}
    \end{subfigure}
    \hfill
    \begin{subfigure}[b]{0.48\textwidth}
        \centering
        \includegraphics[width=\linewidth]{Figures/periun/conf_change/cifar10_resnet18_unlearn_seed_0_correctness_kde.pdf}
        \caption{Correctness distribution (Seed 0)}
    \end{subfigure}

    \vspace{1em}

    \begin{subfigure}[b]{0.48\textwidth}
        \centering
        \includegraphics[width=\linewidth]{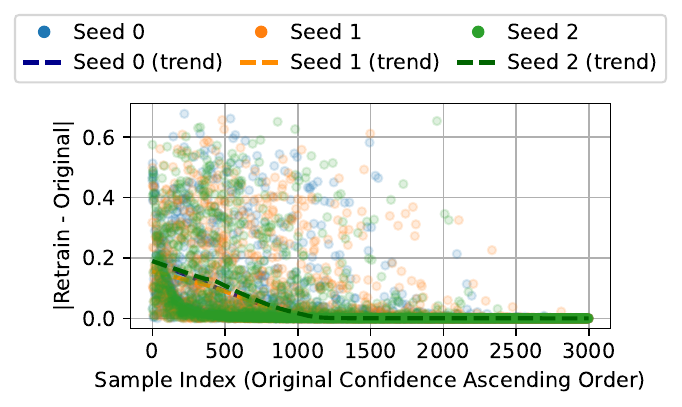}
        \caption{Confidence difference (Seed 1)}
    \end{subfigure}
    \hfill
    \begin{subfigure}[b]{0.48\textwidth}
        \centering
        \includegraphics[width=\linewidth]{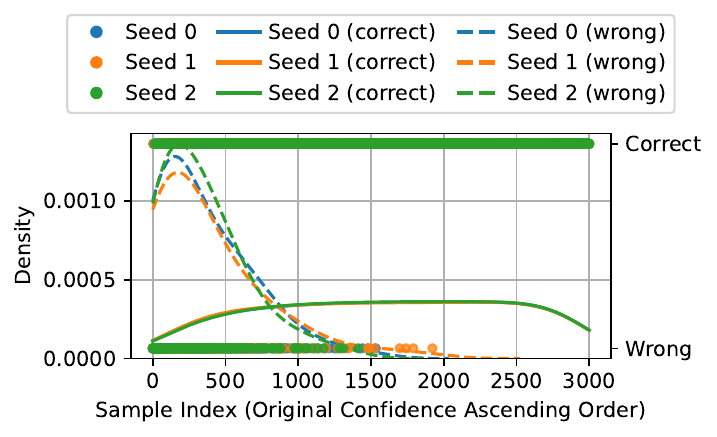}
        \caption{Correctness distribution (Seed 1)}
    \end{subfigure}

    \vspace{1em}

    \begin{subfigure}[b]{0.48\textwidth}
        \centering
        \includegraphics[width=\linewidth]{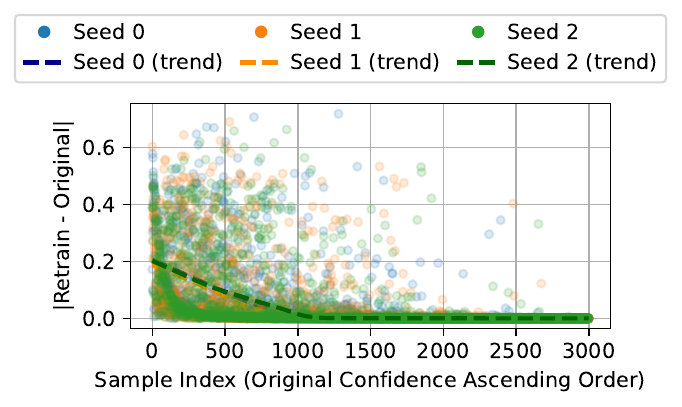}
        \caption{Confidence difference (Seed 2)}
    \end{subfigure}
    \hfill
    \begin{subfigure}[b]{0.48\textwidth}
        \centering
        \includegraphics[width=\linewidth]{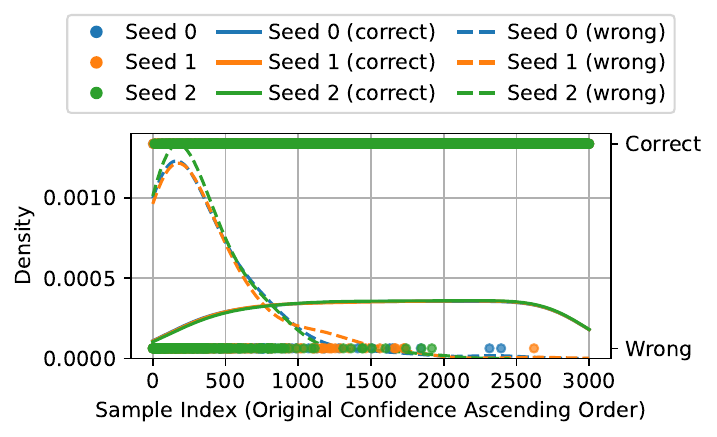}
        \caption{Correctness distribution (Seed 2)}
    \end{subfigure}

    \caption{CIFAR10–ResNet18: Confidence Difference (left) and Correctness Distribution (right) per seed}
    \label{fig:cifar10_resnet18_combined}
\end{figure*}

\begin{figure*}[htbp]
    \centering

    \begin{subfigure}[b]{0.48\textwidth}
        \centering
        \includegraphics[width=\linewidth]{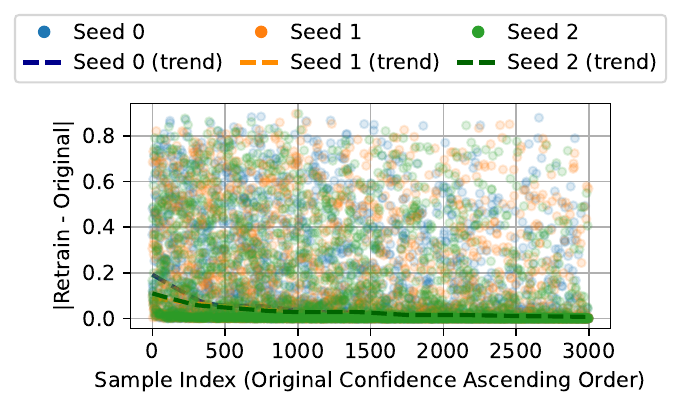}
        \caption{Confidence difference (Seed 0)}
    \end{subfigure}
    \hfill
    \begin{subfigure}[b]{0.48\textwidth}
        \centering
        \includegraphics[width=\linewidth]{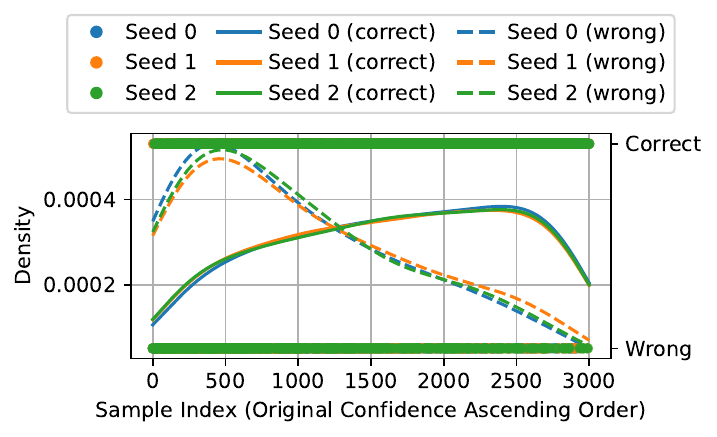}
        \caption{Correctness distribution (Seed 0)}
    \end{subfigure}

    \vspace{1em}

    \begin{subfigure}[b]{0.48\textwidth}
        \centering
        \includegraphics[width=\linewidth]{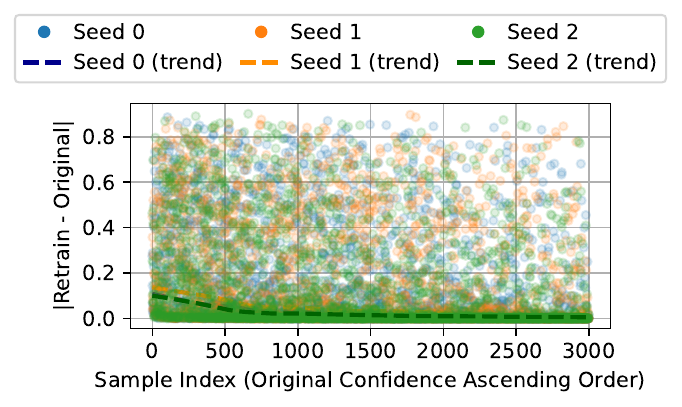}
        \caption{Confidence difference (Seed 1)}
    \end{subfigure}
    \hfill
    \begin{subfigure}[b]{0.48\textwidth}
        \centering
        \includegraphics[width=\linewidth]{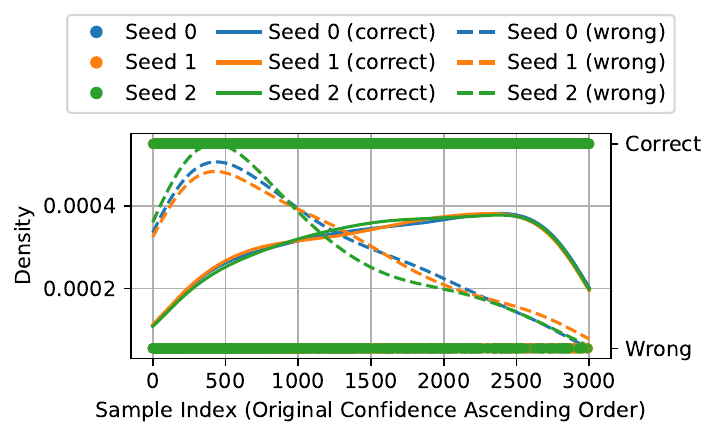}
        \caption{Correctness distribution (Seed 1)}
    \end{subfigure}

    \vspace{1em}

    \begin{subfigure}[b]{0.48\textwidth}
        \centering
        \includegraphics[width=\linewidth]{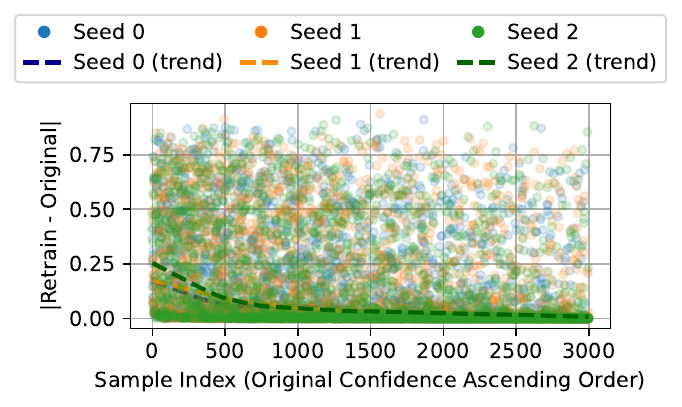}
        \caption{Confidence difference (Seed 2)}
    \end{subfigure}
    \hfill
    \begin{subfigure}[b]{0.48\textwidth}
        \centering
        \includegraphics[width=\linewidth]{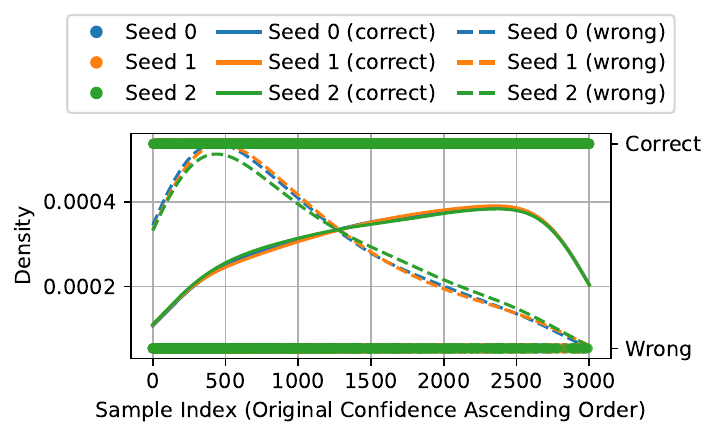}
        \caption{Correctness distribution (Seed 2)}
    \end{subfigure}

    \caption{CIFAR100–ResNet50: Confidence Difference (left) and Correctness Distribution (right) per seed}
    \label{fig:cifar100_resnet50_combined}
\end{figure*}

\begin{figure*}[htbp]
    \centering

    \begin{subfigure}[b]{0.48\textwidth}
        \centering
        \includegraphics[width=\linewidth]{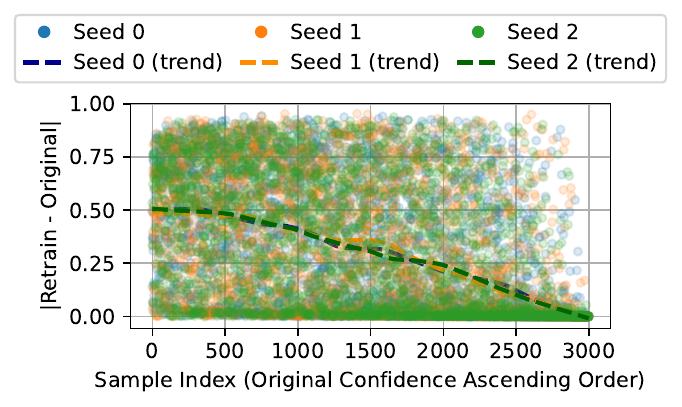}
        \caption{Confidence difference (Seed 0)}
    \end{subfigure}
    \hfill
    \begin{subfigure}[b]{0.48\textwidth}
        \centering
        \includegraphics[width=\linewidth]{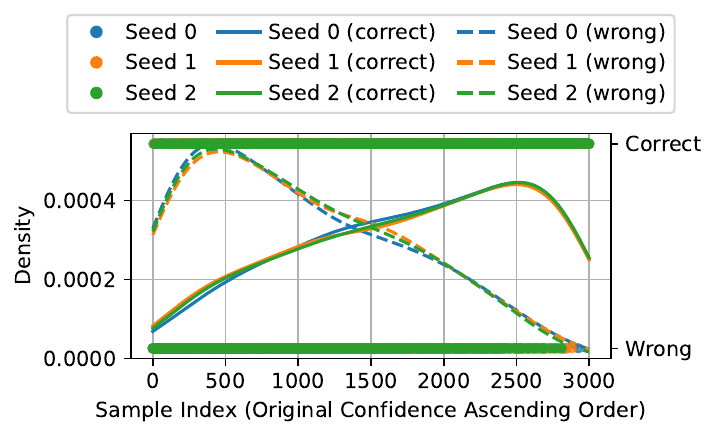}
        \caption{Correctness distribution (Seed 0)}
    \end{subfigure}

    \vspace{1em}

    \begin{subfigure}[b]{0.48\textwidth}
        \centering
        \includegraphics[width=\linewidth]{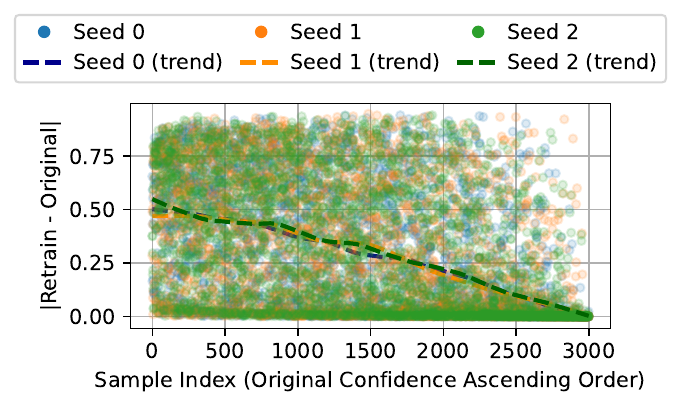}
        \caption{Confidence difference (Seed 1)}
    \end{subfigure}
    \hfill
    \begin{subfigure}[b]{0.48\textwidth}
        \centering
        \includegraphics[width=\linewidth]{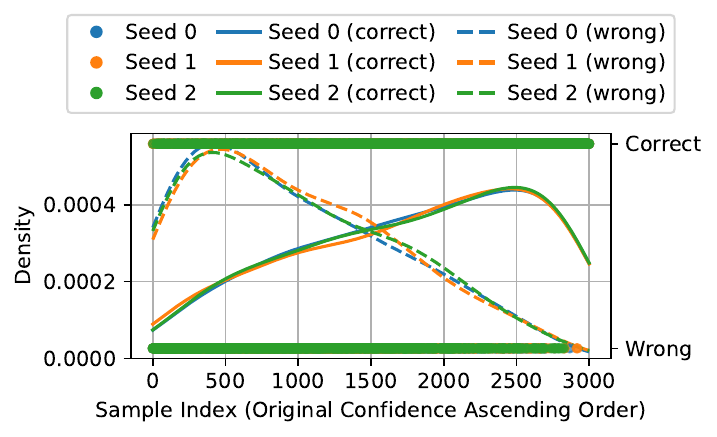}
        \caption{Correctness distribution (Seed 1)}
    \end{subfigure}

    \vspace{1em}

    \begin{subfigure}[b]{0.48\textwidth}
        \centering
        \includegraphics[width=\linewidth]{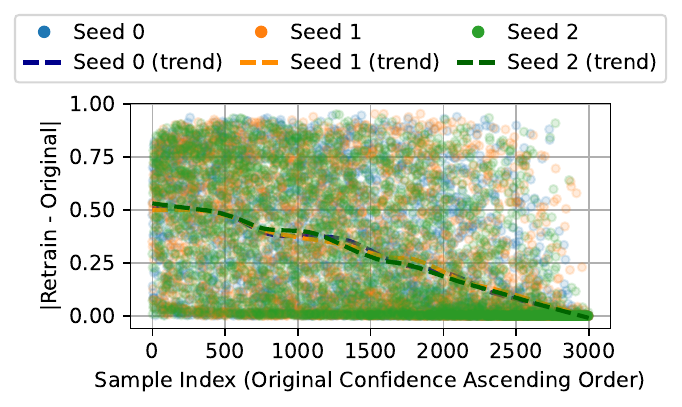}
        \caption{Confidence difference (Seed 2)}
    \end{subfigure}
    \hfill
    \begin{subfigure}[b]{0.48\textwidth}
        \centering
        \includegraphics[width=\linewidth]{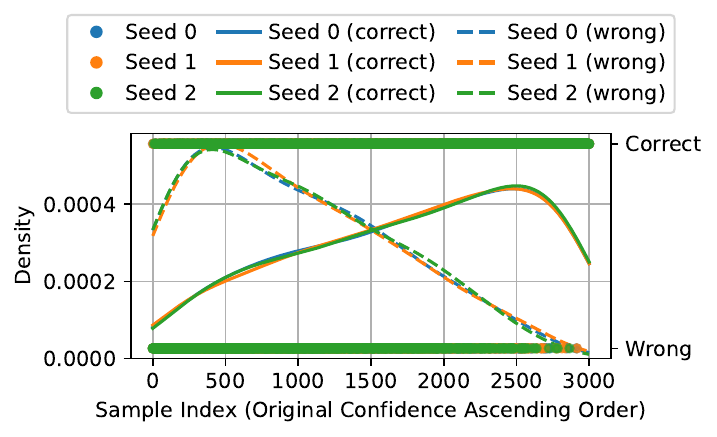}
        \caption{Correctness distribution (Seed 2)}
    \end{subfigure}

    \caption{TinyImageNet–ResNet18: Confidence Difference (left) and Correctness Distribution (right) per seed}
    \label{fig:TinyImagenet_resnet18_combined}
\end{figure*}

\begin{figure*}[htbp]
    \centering
    \begin{subfigure}[b]{0.48\textwidth}
        \centering
        \includegraphics[width=\linewidth]{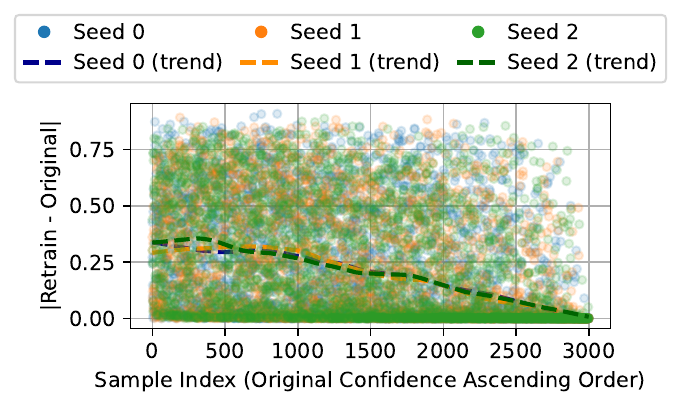}
        \caption{Confidence difference (Seed 0)}
    \end{subfigure}
    \hfill
    \begin{subfigure}[b]{0.48\textwidth}
        \centering
        \includegraphics[width=\linewidth]{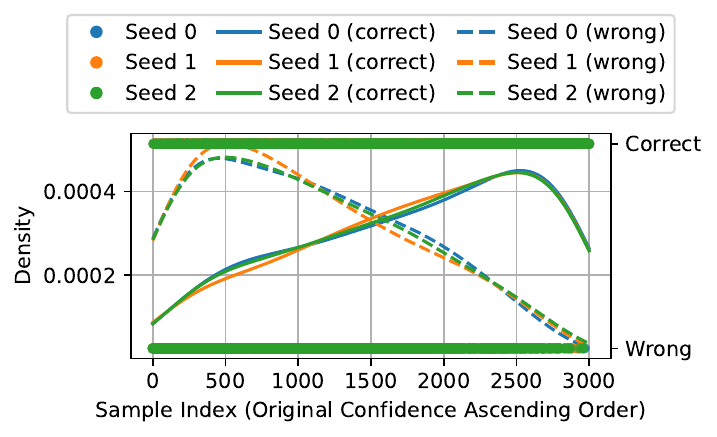}
        \caption{Correctness distribution (Seed 0)}
    \end{subfigure}

    \vspace{1em}

    \begin{subfigure}[b]{0.48\textwidth}
        \centering
        \includegraphics[width=\linewidth]{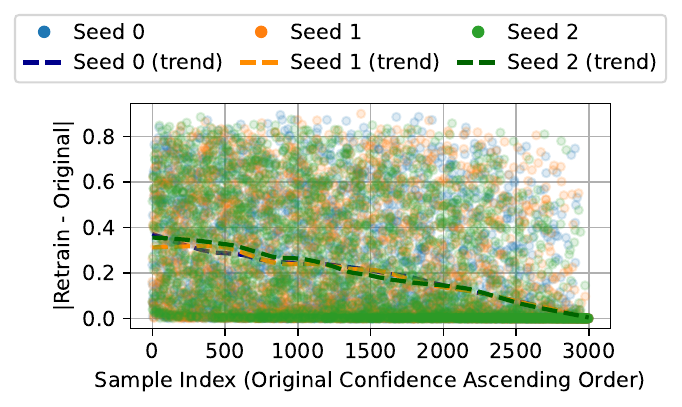}
        \caption{Confidence difference (Seed 1)}
    \end{subfigure}
    \hfill
    \begin{subfigure}[b]{0.48\textwidth}
        \centering
        \includegraphics[width=\linewidth]{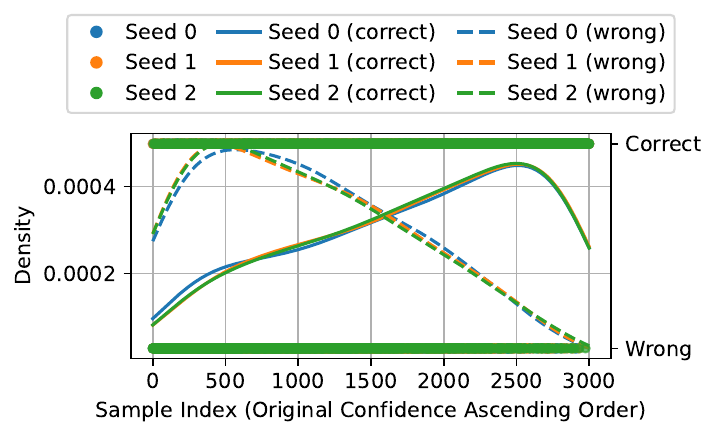}
        \caption{Correctness distribution (Seed 1)}
    \end{subfigure}

    \vspace{1em}

    \begin{subfigure}[b]{0.48\textwidth}
        \centering
        \includegraphics[width=\linewidth]{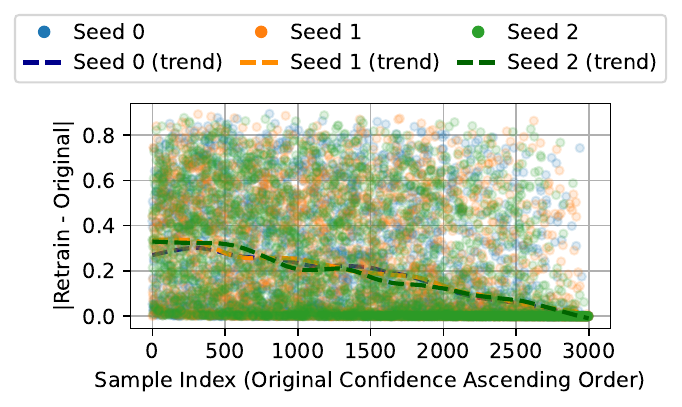}
        \caption{Confidence difference (Seed 2)}
    \end{subfigure}
    \hfill
    \begin{subfigure}[b]{0.48\textwidth}
        \centering
        \includegraphics[width=\linewidth]{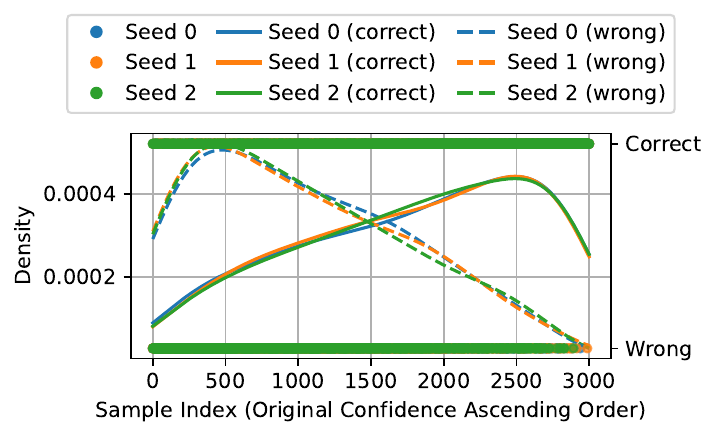}
        \caption{Correctness distribution (Seed 2)}
    \end{subfigure}

    \caption{TinyImageNet-VGG16-bn: Confidence Difference (left) and Correctness Distribution (right) per seed}
    \label{fig:TinyImagenetvgg16_bn_combined}
\end{figure*}

\begin{figure*}[htbp]
    \centering
    \begin{subfigure}[b]{0.485\textwidth}
        \centering
        \includegraphics[height=0.25\textheight]{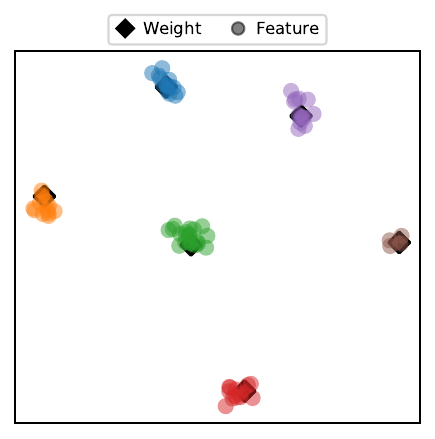}
        \caption{Original model feature with high confidence samples}
        \label{fig:conf-orig-high-cifar100-resnet50}
    \end{subfigure}
    \begin{subfigure}[b]{0.485\textwidth}
        \centering
        \includegraphics[height=0.25\textheight]{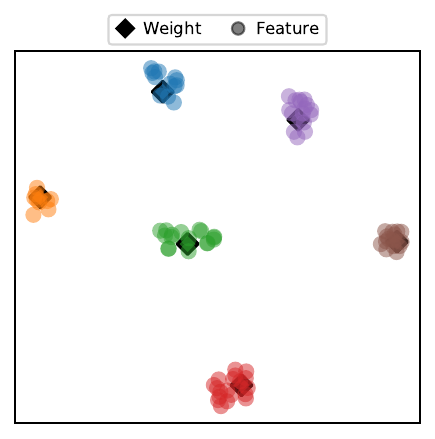}
        \caption{Original model feature with low confidence samples}
        \label{fig:conf-orig-low-cifar100-resnet50}
    \end{subfigure}
    \begin{subfigure}[b]{0.485\textwidth}
        \centering
        \includegraphics[height=0.25\textheight]{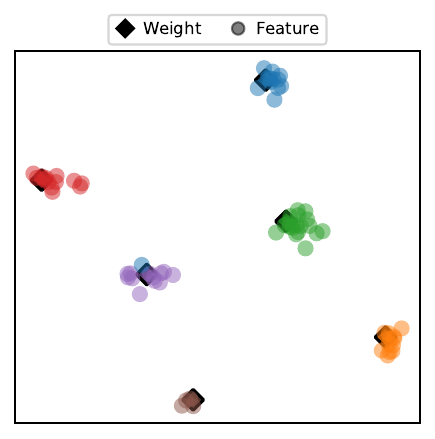}
        \caption{Retrained model feature with high confidence samples}
        \label{fig:conf-retr-high-cifar100-resnet50}
    \end{subfigure}
    \begin{subfigure}[b]{0.485\textwidth}
        \centering
        \includegraphics[height=0.25\textheight]{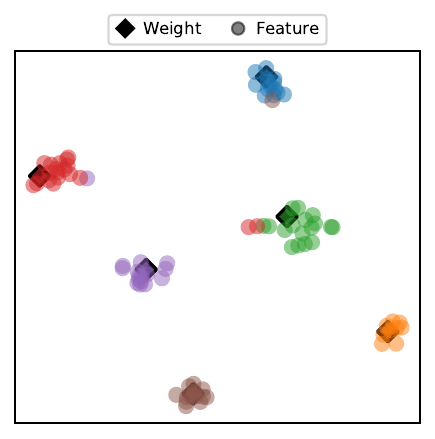}
        \caption{Retrained model feature with low confidence samples}
        \label{fig:conf-retr-low-cifar100-resnet50}
    \end{subfigure}
    \caption{T-SNE analysis of feature space for CIFAR100 and ResNet50}
    \label{fig:confidence-analysis-cifar100-resnet50}
\end{figure*}

\begin{figure*}[htbp]
    \centering
    \begin{subfigure}[b]{0.485\textwidth}
        \centering
        \includegraphics[height=0.25\textheight]{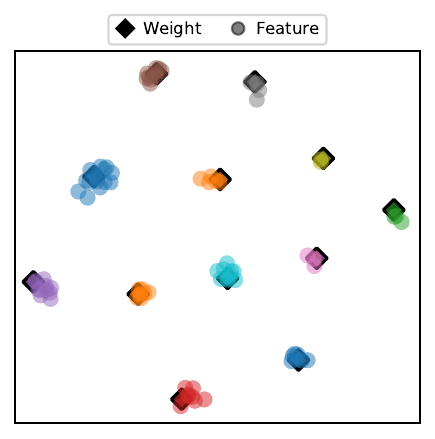}
        \caption{Original model feature with high confidence samples}
        \label{fig:conf-orig-high-TinyImagenet-resnet18}
    \end{subfigure}
    \begin{subfigure}[b]{0.485\textwidth}
        \centering
        \includegraphics[height=0.25\textheight]{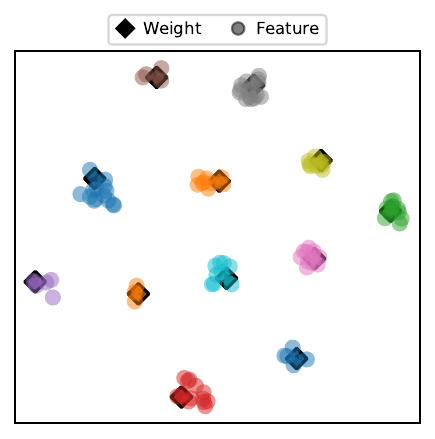}
        \caption{Original model feature with low confidence samples}
        \label{fig:conf-orig-low-TinyImagenet-resnet18}
    \end{subfigure}
    \begin{subfigure}[b]{0.485\textwidth}
        \centering
        \includegraphics[height=0.25\textheight]{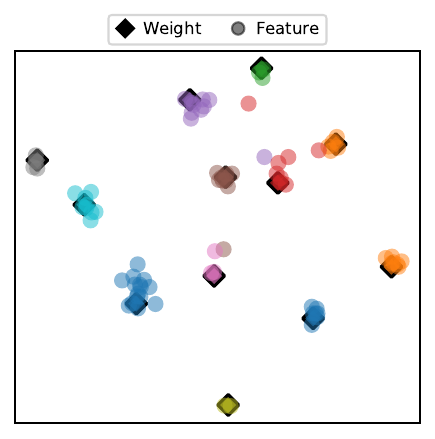}
        \caption{Retrained model feature with high confidence samples}
        \label{fig:conf-retr-high-TinyImagenet-resnet18}
    \end{subfigure}
    \begin{subfigure}[b]{0.485\textwidth}
        \centering
        \includegraphics[height=0.25\textheight]{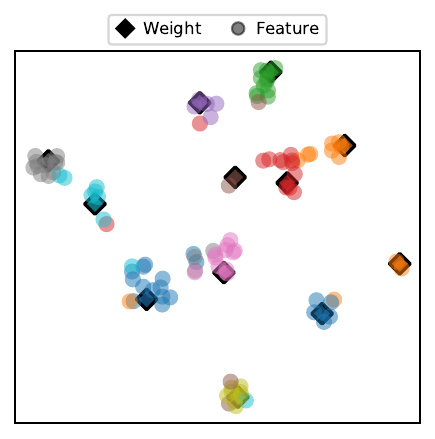}
        \caption{Retrained model feature with low confidence samples}
        \label{fig:conf-retr-low-TinyImagenet-resnet18}
    \end{subfigure}
    \caption{T-SNE analysis of feature space for TinyImageNet and ResNet18}
    \label{fig:confidence-analysis-TinyImagenet-resnet18}
\end{figure*}

\begin{figure*}[htbp]
    \centering
    \begin{subfigure}[b]{0.485\textwidth}
        \centering
        \includegraphics[height=0.25\textheight]{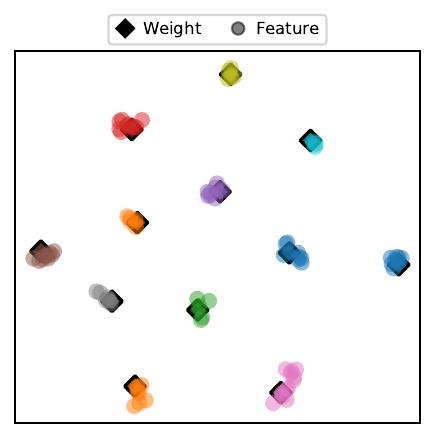}
        \caption{Original model feature with high confidence samples}
        \label{fig:conf-orig-high-TinyImagenet-vgg16_bn}
    \end{subfigure}
    \begin{subfigure}[b]{0.485\textwidth}
        \centering
        \includegraphics[height=0.25\textheight]{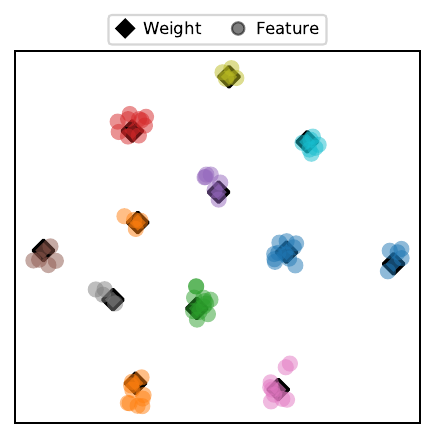}
        \caption{Original model feature with low confidence samples}
        \label{fig:conf-orig-low-TinyImagenet-vgg16_bn}
    \end{subfigure}
    \begin{subfigure}[b]{0.485\textwidth}
        \centering
        \includegraphics[height=0.25\textheight]{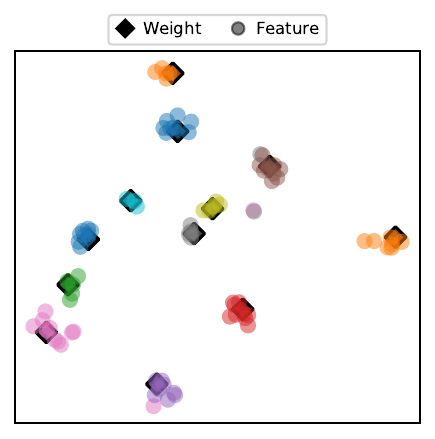}
        \caption{Retrained model feature with high confidence samples}
        \label{fig:conf-retr-high-TinyImagenet-vgg16_bn}
    \end{subfigure}
    \begin{subfigure}[b]{0.485\textwidth}
        \centering
        \includegraphics[height=0.25\textheight]{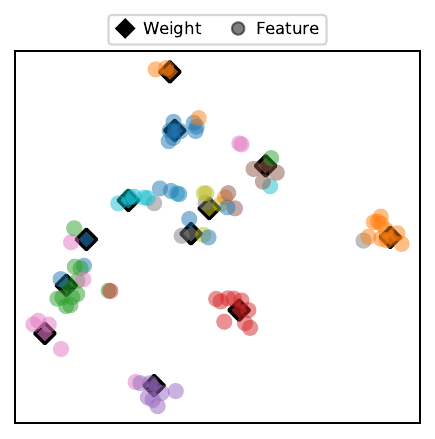}
        \caption{Retrained model feature with low confidence samples}
        \label{fig:conf-retr-low-TinyImagenet-vgg16_bn}
    \end{subfigure}
    \caption{T-SNE analysis of feature space for TinyImageNet and VGG16-bn}
    \label{fig:confidence-analysis-TinyImagenet-vgg16_bn}
\end{figure*}

\begin{figure*}[htbp]
    \centering

    \begin{minipage}{\textwidth}
        \centering
        \begin{subfigure}[b]{0.32\textwidth}
            \centering
            \includegraphics[width=\linewidth]{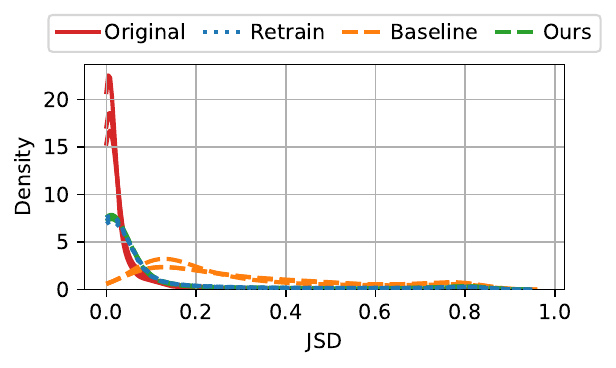}
            \caption{Forget Set}
        \end{subfigure}\hfill
        \begin{subfigure}[b]{0.32\textwidth}
            \centering
            \includegraphics[width=\linewidth]{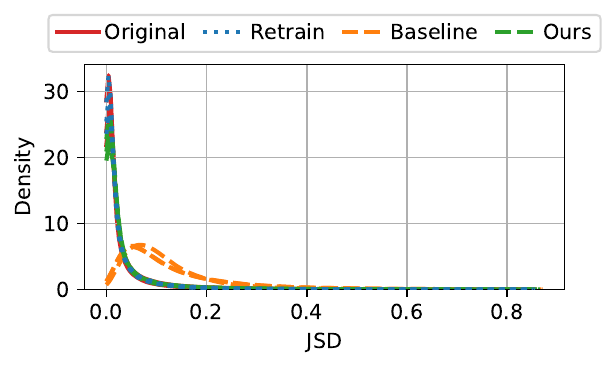}
            \caption{Retain Set}
        \end{subfigure}\hfill
        \begin{subfigure}[b]{0.32\textwidth}
            \centering
            \includegraphics[width=\linewidth]{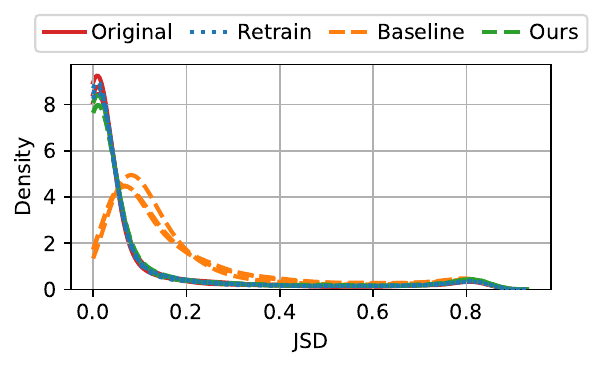}
            \caption{Test Set}
        \end{subfigure}

        \vspace{0.6em}

        \captionof{figure}{Jenson-Shannon distance distribution between one-hot label vectors and softmax outputs for ResNet18 on CIFAR10 (RL)}
        \label{fig:softmax-randomlabel-cifar10-resnet18-seed0}
        \vspace{1.2em}
    \end{minipage}

    \begin{minipage}{\textwidth}
        \centering
        \begin{subfigure}[b]{0.32\textwidth}
            \centering
            \includegraphics[width=\linewidth]{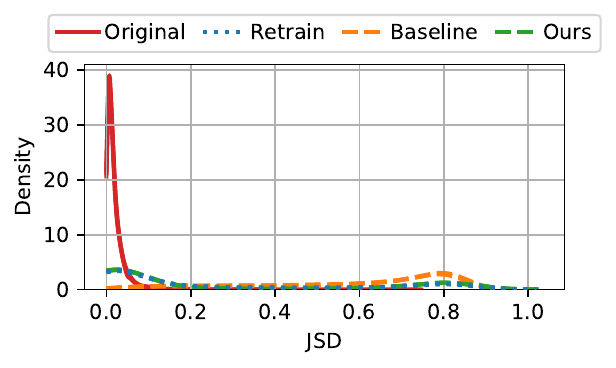}
            \caption{Forget Set}
        \end{subfigure}\hfill
        \begin{subfigure}[b]{0.32\textwidth}
            \centering
            \includegraphics[width=\linewidth]{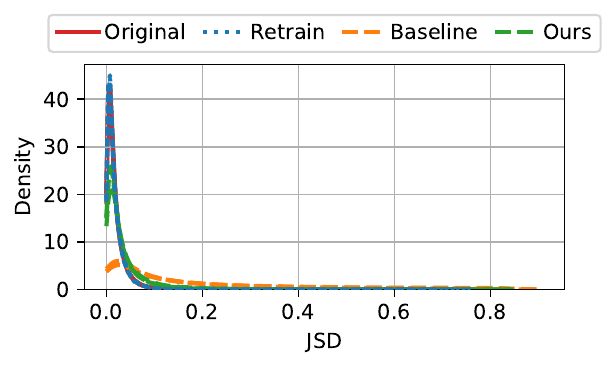}
            \caption{Retain Set}
        \end{subfigure}\hfill
        \begin{subfigure}[b]{0.32\textwidth}
            \centering
            \includegraphics[width=\linewidth]{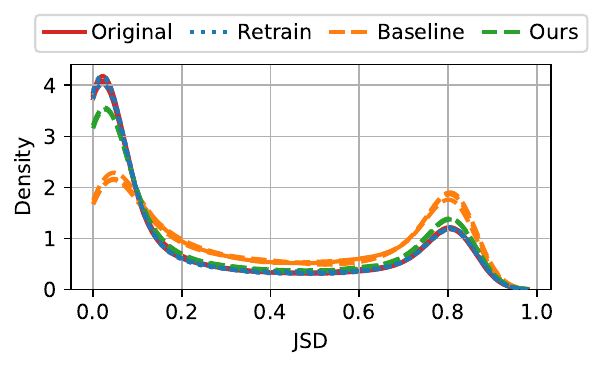}
            \caption{Test Set}
        \end{subfigure}

        \vspace{0.6em}

        \captionof{figure}{Jenson-Shannon distance distribution between one-hot label vectors and softmax outputs for ResNet50 on CIFAR100 (RL)}
        \label{fig:softmax-randomlabel-cifar100-resnet50-seed0}
        \vspace{1.2em}
    \end{minipage}

    \begin{minipage}{\textwidth}
        \centering
        \begin{subfigure}[b]{0.32\textwidth}
            \centering
            \includegraphics[width=\linewidth]{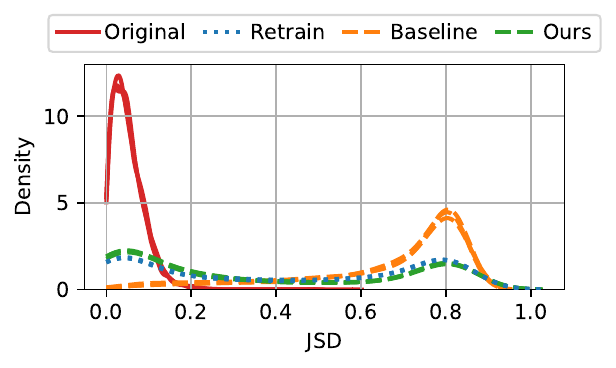}
            \caption{Forget Set}
        \end{subfigure}\hfill
        \begin{subfigure}[b]{0.32\textwidth}
            \centering
            \includegraphics[width=\linewidth]{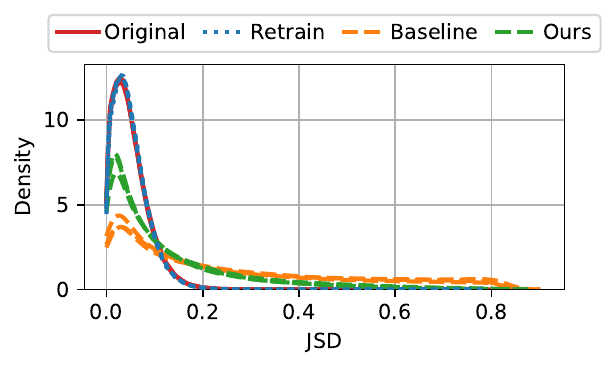}
            \caption{Retain Set}
        \end{subfigure}\hfill
        \begin{subfigure}[b]{0.32\textwidth}
            \centering
            \includegraphics[width=\linewidth]{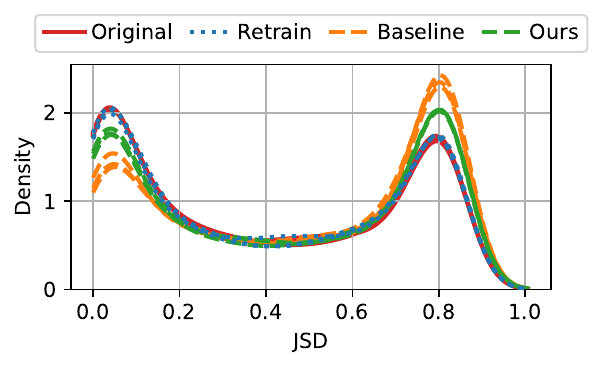}
            \caption{Test Set}
        \end{subfigure}

        \vspace{0.6em}

        \captionof{figure}{Jenson-Shannon distance distribution between one-hot label vectors and softmax outputs for ResNet18 on TinyImageNet (RL)}
        \label{fig:softmax-randomlabel-TinyImagenet-resnet18-seed0}
        \vspace{1.2em}
    \end{minipage}

    \begin{minipage}{\textwidth}
        \centering
        \begin{subfigure}[b]{0.32\textwidth}
            \centering
            \includegraphics[width=\linewidth]{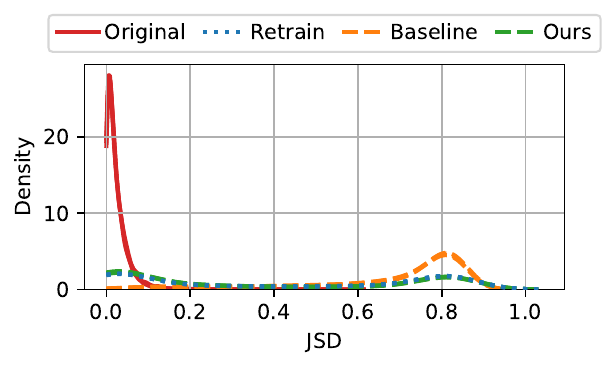}
            \caption{Forget Set}
        \end{subfigure}\hfill
        \begin{subfigure}[b]{0.32\textwidth}
            \centering
            \includegraphics[width=\linewidth]{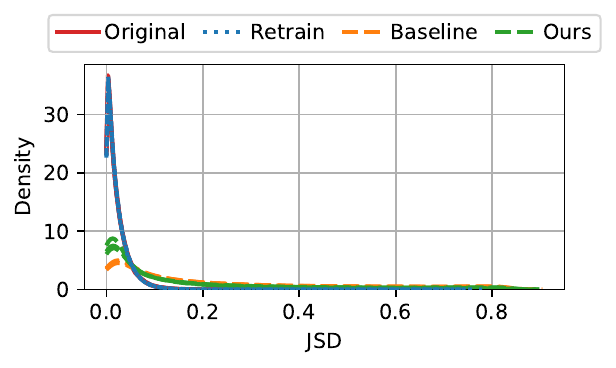}
            \caption{Retain Set}
        \end{subfigure}\hfill
        \begin{subfigure}[b]{0.32\textwidth}
            \centering
            \includegraphics[width=\linewidth]{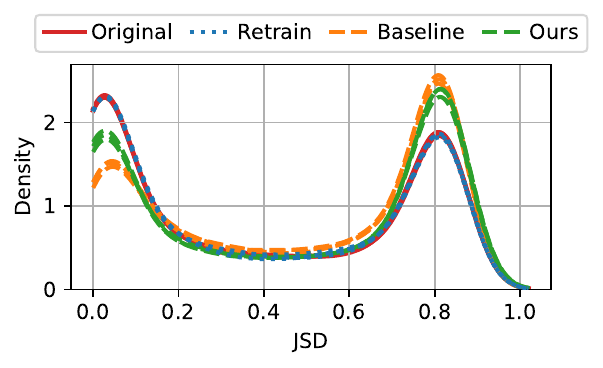}
            \caption{Test Set}
        \end{subfigure}

        \vspace{0.6em}

        \captionof{figure}{Jenson-Shannon distance distribution between one-hot label vectors and softmax outputs for VGG16-bn on TinyImageNet (RL)}
        \label{fig:softmax-randomlabel-TinyImagenet-vgg16_bn-seed0}
    \end{minipage}

\end{figure*}

\begin{figure*}[htbp]
    \centering

    \begin{minipage}{\textwidth}
        \centering
        \begin{subfigure}[b]{0.32\textwidth}
            \centering
            \includegraphics[width=\linewidth]{Figures/periun/softmaxanalysis/randomlabel_salun_cifar10_resnet18_unlearn_seed_0_softmaxspace_forget.pdf}
            \caption{Forget Set}
        \end{subfigure}\hfill
        \begin{subfigure}[b]{0.32\textwidth}
            \centering
            \includegraphics[width=\linewidth]{Figures/periun/softmaxanalysis/randomlabel_salun_cifar10_resnet18_unlearn_seed_0_softmaxspace_retain.pdf}
            \caption{Retain Set}
        \end{subfigure}\hfill
        \begin{subfigure}[b]{0.32\textwidth}
            \centering
            \includegraphics[width=\linewidth]{Figures/periun/softmaxanalysis/randomlabel_salun_cifar10_resnet18_unlearn_seed_0_softmaxspace_test.pdf}
            \caption{Test Set}
        \end{subfigure}

        \vspace{0.6em}
        \captionof{figure}{Jenson-Shannon distance distribution between one-hot label vectors and softmax outputs for ResNet18 on CIFAR10 (SU)}
        \label{fig:softmax-randomlabel_salun-cifar10-resnet18-seed0}
        \vspace{1em}
    \end{minipage}

    \begin{minipage}{\textwidth}
        \centering
        \begin{subfigure}[b]{0.32\textwidth}
            \centering
            \includegraphics[width=\linewidth]{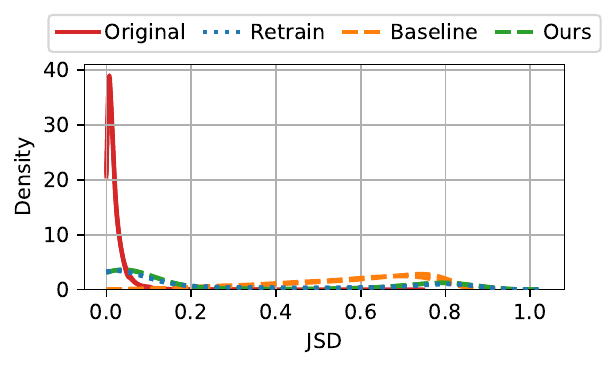}
            \caption{Forget Set}
        \end{subfigure}\hfill
        \begin{subfigure}[b]{0.32\textwidth}
            \centering
            \includegraphics[width=\linewidth]{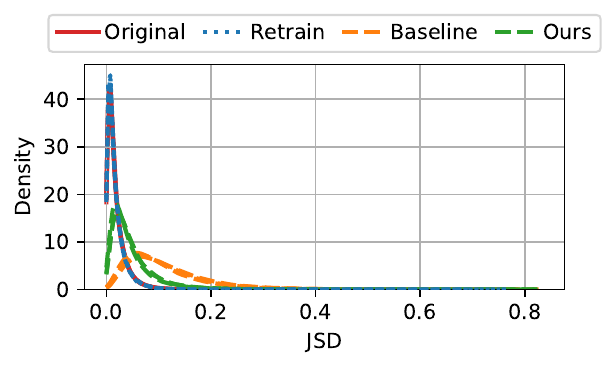}
            \caption{Retain Set}
        \end{subfigure}\hfill
        \begin{subfigure}[b]{0.32\textwidth}
            \centering
            \includegraphics[width=\linewidth]{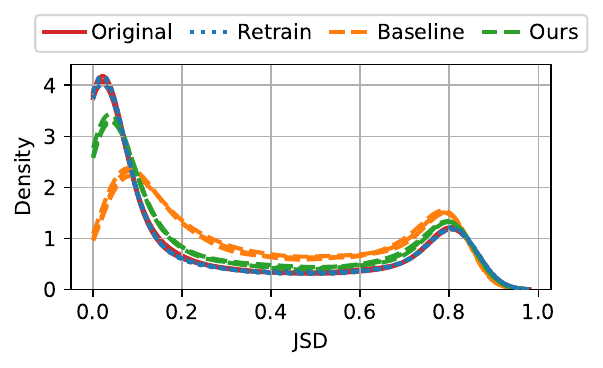}
            \caption{Test Set}
        \end{subfigure}

        \vspace{0.6em}
        \captionof{figure}{Jenson-Shannon distance distribution between one-hot label vectors and softmax outputs for ResNet50 on CIFAR100 (SU)}
        \label{fig:softmax-randomlabel_salun-cifar100-resnet50-seed0}
        \vspace{1em}
    \end{minipage}

    \begin{minipage}{\textwidth}
        \centering
        \begin{subfigure}[b]{0.32\textwidth}
            \centering
            \includegraphics[width=\linewidth]{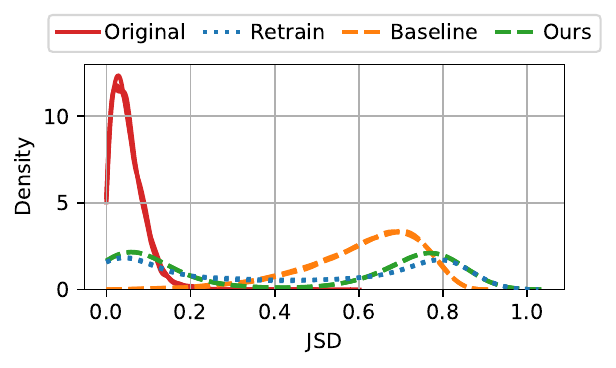}
            \caption{Forget Set}
        \end{subfigure}\hfill
        \begin{subfigure}[b]{0.32\textwidth}
            \centering
            \includegraphics[width=\linewidth]{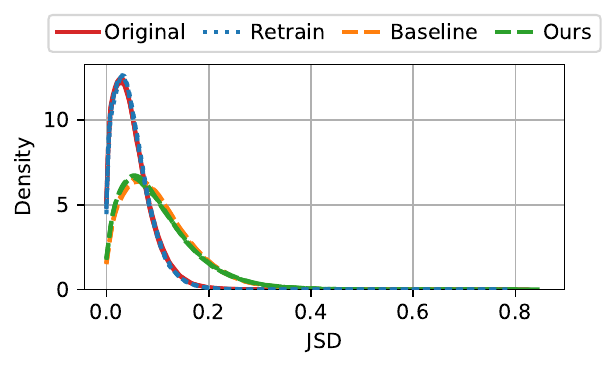}
            \caption{Retain Set}
        \end{subfigure}\hfill
        \begin{subfigure}[b]{0.32\textwidth}
            \centering
            \includegraphics[width=\linewidth]{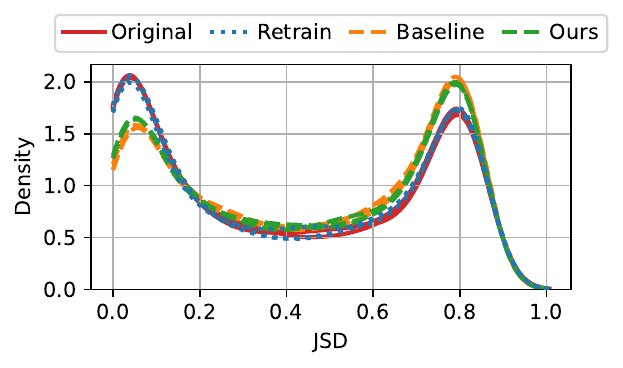}
            \caption{Test Set}
        \end{subfigure}

        \vspace{0.6em}
        \captionof{figure}{Jenson-Shannon distance distribution between one-hot label vectors and softmax outputs for ResNet18 on TinyImageNet (SU)}
        \label{fig:softmax-randomlabel_salun-TinyImagenet-resnet18-seed0}
        \vspace{1em}
    \end{minipage}

    \begin{minipage}{\textwidth}
        \centering
        \begin{subfigure}[b]{0.32\textwidth}
            \centering
            \includegraphics[width=\linewidth]{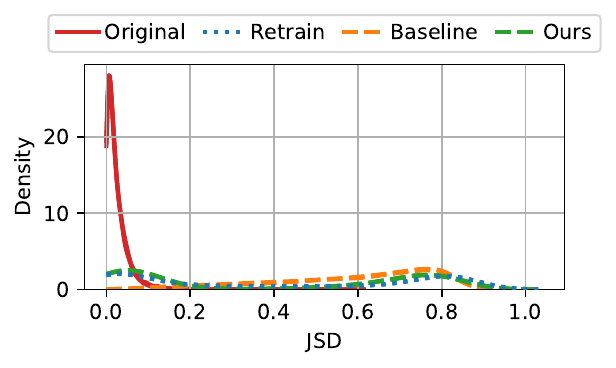}
            \caption{Forget Set}
        \end{subfigure}\hfill
        \begin{subfigure}[b]{0.32\textwidth}
            \centering
            \includegraphics[width=\linewidth]{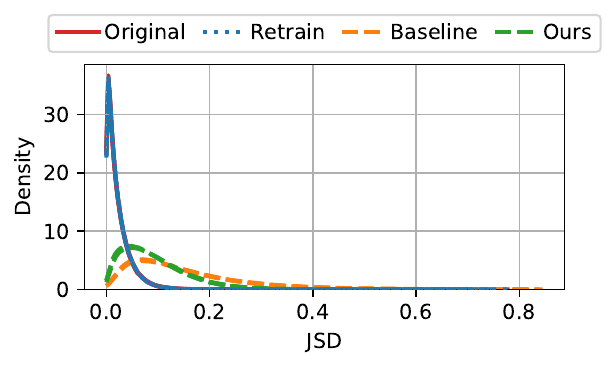}
            \caption{Retain Set}
        \end{subfigure}\hfill
        \begin{subfigure}[b]{0.32\textwidth}
            \centering
            \includegraphics[width=\linewidth]{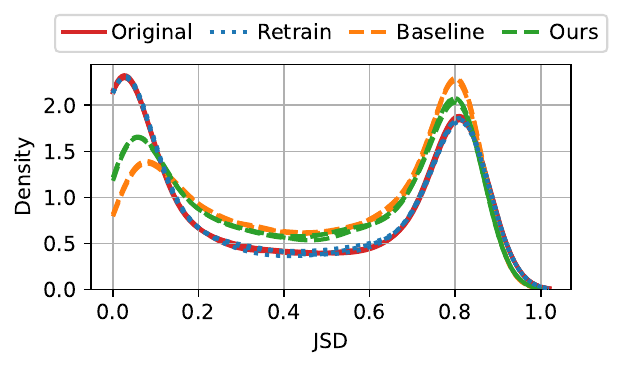}
            \caption{Test Set}
        \end{subfigure}

        \vspace{0.6em}
        \captionof{figure}{Jenson-Shannon distance distribution between one-hot label vectors and softmax outputs for VGG16-bn on TinyImageNet (SU)}
        \label{fig:softmax-randomlabel_salun-TinyImagenet-vgg16_bn-seed0}
    \end{minipage}

\end{figure*}

In this section, we present additional results of confidence and correctness change across all experimental setups and seeds, focusing on samples in $\mathcal{D}_{f}$ that were considered seen data in $\mathcal{M}_{o}$ but became unseen in $\mathcal{M}_{r}$.
Following the approach in \textit{Observation 2: Discrepancy Analysis on $\mathcal{D}_f$} from the main text, we sort the samples in ascending order of their confidence scores from $\mathcal{M}{orig}$.
The results show that samples with low confidence in $\mathcal{M}_{o}$ are more likely to undergo significant changes in confidence and are more frequently misclassified after unlearning.
For the changes in confidence and prediction correctness, refer to \Cref{fig:cifar10_resnet18_combined}, \Cref{fig:cifar100_resnet50_combined}, \Cref{fig:TinyImagenet_resnet18_combined}, and \Cref{fig:TinyImagenetvgg16_bn_combined}.
For T-SNE visualizations for all experimental setups, refer to \Cref{fig:confidence-analysis-cifar100-resnet50}, \Cref{fig:confidence-analysis-TinyImagenet-resnet18}, and \Cref{fig:confidence-analysis-TinyImagenet-vgg16_bn}.

\begin{sidewaystable}[h]
    \centering
    \begin{minipage}{\textwidth}
        \centering
        {\fontsize{9}{11}\selectfont
        \begin{tabular}{lllllll}
        \hline
        Setup & total epochs & Optimizer & learning rate (lr) & lr scheduler & momentum & weight decay \\ \hline
        1 & 30  & SGD & 0.1 & Cosine Annealing               & 0.9 & 5E-04 \\
        2 & 150 & SGD & 0.1 & Multi Step({[}60, 120{]}, 0.2) & 0.9 & 5E-04 \\
        3 & 80  & SGD & 0.1 & Cosine Annealing               & 0.9 & 5E-04 \\
        4 & 100 & SGD & 0.1 & Cosine Annealing               & 0.9 & 5E-04 \\ \hline
        \end{tabular}}
        \caption{Optimization hyperparameter for $\mathcal{M}_o$ and $\mathcal{M}_r$}
        \label{tab:hyper1}
    \end{minipage}
    \begin{minipage}{\textwidth}
        \centering
        \vspace{2cm}
        {\fontsize{9}{11}\selectfont
        \begin{tabular}{llllll}
        \hline
        Setup & batch size & normalization mean & normalization std & Train transform 1 & Train transform 2 \\ \hline
        1 & 256 & {[}0.4914, 0.4822, 0.4465{]} & {[}0.2470, 0.2435, 0.2616{]} & RandomCrop(32, padding=4)  & RandomHorizontalFlip \\
        2 & 256 & {[}0.5071, 0.4866, 0.4409{]} & {[}0.2673, 0.2564, 0.2762{]} & RandomCrop(32, padding=4)  & RandomHorizontalFlip \\
        3 & 256 & {[}0.485, 0.456, 0.406{]}    & {[}0.229, 0.224, 0.225{]}    & RandomCrop(64, padding=4)  & RandomHorizontalFlip \\
        4 & 256 & {[}0.485, 0.456, 0.406{]}    & {[}0.229, 0.224, 0.225{]}    & RandomCrop(64, padding=4)  & RandomHorizontalFlip \\ \hline
        \end{tabular}}
        \caption{Data preprocessing hyperparameter for $\mathcal{M}_o$ and $\mathcal{M}_r$}
        \label{tab:hyper2}
    \end{minipage}
\end{sidewaystable}

\begin{listing}[htbp]%
    \caption{PeriUn: Low-confidence based forget set selection}%
    \label{lst:lowconf-forget}%
    \begin{lstlisting}[style=pythonstyle]
    # Calculate sample confidence from the forget set
    original_forget_set = subset(training_data, forget_set_idx)
    logits = model(original_forget_set)
    confidences = softmax(logits, dim=1).max(dim=1).values
    
    # Identify samples with the lowest confidence
    num_to_forget = int(alpha * len(confidences))
    low_confidence_indices = argsort(confidences)[:num_to_forget]
    
    # Construct the final forget set
    selected_forget_set = subset(original_forget_set, low_confidence_indices)
    \end{lstlisting}
\end{listing}

\begin{sidewaystable}[ht]
        \centering
        \begin{tabular}{llll}
        \hline
        Method &  \multicolumn{1}{c}{$\alpha$}   &  \multicolumn{1}{c}{lr}                                & Addi. Param.                    \\ \hline
        FT     &  \{0.1, 0.3, 0.5 0.7\} & logspace(-5, -1, num=10, base=10) &                                   \\
        FT+L1  &  \{0.1, 0.3, 0.5 0.7\} & logspace(-6, -4, num=10, base=10) & logspace(-5, -1, num=10, base=10) \\
        GAGD   &  \{0.1, 0.3, 0.5 0.7\} & linspace(0.85, 0.99, num=10)      & logspace(-5, -1, num=10, base=10) \\
        GA     &  \{0.1, 0.3, 0.5 0.7\} & logspace(-5, -1, num=10, base=10) &                                   \\
        RL     &  \{0.1, 0.3, 0.5 0.7\} & linspace(0.01, 0.1, num=10)       &                                   \\
        SalUn  &  \{0.1, 0.3, 0.5 0.7\} & linspace(0.01, 0.05, num=10)      & \{0.3, 0.4, 0.5, 0.6, 0.7\}       \\ \hline
        \end{tabular}
        \caption{Hyperparameter search range}
        \label{tab:hyperparam_searchrange}
\end{sidewaystable}

    \begin{table*}
        \centering
        \begin{tabular}{l|cc|cc} \hline
                   & \multicolumn{2}{c}{Setup1}      & \multicolumn{2}{c}{Setup2}     \\
                   & \multicolumn{1}{c}{MIA}      & \multicolumn{1}{c}{Gap}    & \multicolumn{1}{c}{MIA}     & \multicolumn{1}{c}{Gap}     \\
        Retrain    & 13.22$\pm$4.17               & \multicolumn{1}{l}{}           & 60.32$\pm$3.87              & \multicolumn{1}{l}{}            \\
        FT         & 14.94$\pm$7.74               & \textbf{1.72}                  & 41.90$\pm$5.52              & 18.42                           \\
        FT+L1      & 21.07$\pm$10.79              & 7.86                           & 50.50$\pm$4.85              & 9.82                            \\
        GAGD       & 8.46$\pm$4.36                & 4.76                           & 54.82$\pm$4.67              & \textbf{5.50}                   \\
        GA         & 5.84$\pm$4.44                & 7.37                           & 48.10$\pm$6.01              & 12.23                           \\
        RL         & 44.60$\pm$4.18               & 31.39                          & 70.06$\pm$8.03              & 9.74                            \\
        SU      & 31.69$\pm$5.45               & 18.47                          & 91.55$\pm$1.17              & 31.23                           \\
        SU+ours & 10.53$\pm$2.21               & \underline{ 2.69}                     & 54.64$\pm$3.79              & \underline{ 5.68}                      \\ \hline
                   & \multicolumn{2}{c}{Setup3} & \multicolumn{2}{c}{Setup4} \\
                   & \multicolumn{1}{c}{MIA}      & \multicolumn{1}{c}{Gap}    & \multicolumn{1}{c}{MIA}     & \multicolumn{1}{c}{Gap}     \\
        Retrain    & 85.96$\pm$2.06               & \multicolumn{1}{l}{}           & 74.73$\pm$8.77              & \multicolumn{1}{l}{}            \\
        FT         & 25.97$\pm$17.71              & 59.99                          & 33.33$\pm$21.22             & 41.41                           \\
        FT+L1      & 43.45$\pm$13.83              & 42.51                          & 31.16$\pm$19.20             & 43.58                           \\
        GAGD       & 80.03$\pm$7.76               & \underline{ 5.93}                     & 29.59$\pm$17.55             & 45.14                           \\
        GA         & 67.11$\pm$6.66               & 18.85                          & 16.39$\pm$17.04             & 58.35                           \\
        RL         & 35.60$\pm$24.05              & 50.36                          & 53.73$\pm$25.17             & 21.00                           \\
        SU      & 98.02$\pm$0.82               & 12.06                          & 90.48$\pm$5.18              & \underline{ 15.74}                     \\
        SU+ours & 83.47$\pm$3.95               & \textbf{2.49}                  & 83.96$\pm$3.52              & \textbf{9.23}                 \\ \hline         
        \end{tabular}
        \caption{MIA and MIA gap in output probability}
        \label{tab:mia_prob}
        \end{table*}

        \begin{table*}[htbp]
        \centering
        \begin{tabular}{l|cc|cc} \hline
                   & \multicolumn{2}{c}{Setup1}      & \multicolumn{2}{c}{Setup2}     \\
                   & \multicolumn{1}{c}{MIA}      & \multicolumn{1}{c}{Gap}    & \multicolumn{1}{c}{MIA}     & \multicolumn{1}{c}{Gap}     \\
        Retrain & 18.91$\pm$0.65               & \multicolumn{1}{l}{}           & 48.36$\pm$1.13              & \multicolumn{1}{l}{}            \\
        FT      & 15.81$\pm$1.49               & 3.09                           & 41.74$\pm$1.14              & \textbf{6.62}                   \\
        FT+L1   & 17.77$\pm$1.30               & \textbf{1.14}                  & 3.90$\pm$0.49               & 44.46                           \\
        GAGD    & 12.25$\pm$1.29               & 6.66                           & 32.00$\pm$3.61              & 16.36                           \\
        GA      & 9.31$\pm$1.14                & 9.60                           & 4.47$\pm$0.51               & 43.89                           \\
        RL      & 61.40$\pm$3.35               & 42.50                          & 82.31$\pm$1.36              & 33.95                           \\
        SU      & 43.93$\pm$6.37               & 25.02                          & 93.93$\pm$0.30              & 45.57                           \\
        SU+ours & 15.89$\pm$1.22               & \underline{ 3.01}                     & 32.01$\pm$0.61              & \underline{ 16.34}                     \\
                          & \multicolumn{2}{c}{Setup3} & \multicolumn{2}{c}{Setup4} \\
                   & \multicolumn{1}{c}{MIA}      & \multicolumn{1}{c}{Gap}    & \multicolumn{1}{c}{MIA}     & \multicolumn{1}{c}{Gap}     \\
        Retrain & 62.26$\pm$0.81               & \multicolumn{1}{l}{}           & 59.29$\pm$1.05              & \multicolumn{1}{l}{}            \\
        FT      & 41.61$\pm$1.52               & 20.64                          & 42.71$\pm$3.12              & 16.58                           \\
        FT+L1   & 46.12$\pm$1.78               & \underline{ 16.14}                    & 45.63$\pm$2.52              & \underline{ 13.65}                     \\
        GAGD    & 41.90$\pm$1.47               & 20.36                          & 38.69$\pm$8.79              & 20.60                           \\
        GA      & 8.51$\pm$0.53                & 53.75                          & 8.16$\pm$3.43               & 51.12                           \\
        RL      & 81.63$\pm$1.40               & 19.37                          & 84.20$\pm$1.19              & 24.91                           \\
        SU      & 95.80$\pm$0.34               & 33.54                          & 88.26$\pm$0.91              & 28.97                           \\
        SU+ours & 47.07$\pm$1.02               & \textbf{15.19}                 & 49.04$\pm$0.21              & \textbf{10.24}                  \\ \hline         
        \end{tabular}
        \caption{MIA and MIA gap in entropy}
        \label{tab:mia_entr}
        \end{table*}

    \begin{table*}[htbp]
        \centering
        \begin{tabular}{lccll}
        \hline
        Method & Setup & $\alpha$ & lr                      & Addi. Param.          \\ \hline
        FT     & 1     & 1.0             & 0.012915496650148800    &                         \\
        FT     & 2     & 1.0             & 0.03593813663804630     &                         \\
        FT     & 3     & 1.0             & 0.012915496650148800    &                         \\
        FT     & 4     & 1.0             & 0.012915496650148800    &                         \\ \hline
        FT+L1  & 1     & 1.0             & 0.012915496650148800    & 0.000012915496650148800 \\
        FT+L1  & 2     & 1.0             & 0.000002782559402207130 & 0.0359381366380463      \\
        FT+L1  & 3     & 1.0             & 0.012915496650148800    & 0.000021544346900318800 \\
        FT+L1  & 4     & 1.0             & 0.012915496650148800    & 0.000012915496650148800 \\ \hline
        GA     & 1     & 1.0             & 0.00007742636826811280  &                         \\
        GA     & 2     & 1.0             & 0.0016681005372000600   &                         \\
        GA     & 3     & 1.0             & 0.0016681005372000600   &                         \\
        GA     & 4     & 1.0             & 0.004641588833612780    &                         \\ \hline
        GAGD   & 1     & 1.0             & 0.004641588833612780    & 0.9277777777777780      \\
        GAGD   & 2     & 1.0             & 0.004641588833612780    & 0.8811111111111110      \\
        GAGD   & 3     & 1.0             & 0.004641588833612780    & 0.9588888888888890      \\
        GAGD   & 4     & 1.0             & 0.001668100537200060    & 0.8811111111111110      \\ \hline
        RL     & 1     & 1.0             & 0.01                    &                         \\
        RL     & 2     & 1.0             & 0.02                    &                         \\
        RL     & 3     & 1.0             & 0.02333333333333330     &                         \\
        RL     & 4     & 1.0             & 0.02                    &                         \\ \hline
        SalUn  & 1     & 1.0             & 0.0188888888888888      & 0.4                     \\
        SalUn  & 2     & 1.0             & 0.0233333333333333      & 0.3                     \\
        SalUn  & 3     & 1.0             & 0.01                    & 0.5                     \\
        SalUn  & 4     & 1.0             & 0.01                    & 0.3                    \\ \hline
        \end{tabular}
        \caption{Reproduction hyperparam}
        \label{tab:opt_hyperparam}
        \end{table*}

    \begin{table*}[htbp]
        \centering
        \begin{tabular}{lccll}
        \hline
        method & setup & $\alpha$ & lr                          & Addi. Param. \\ \hline
        SalUn  & 1     & \textbf{0.1}    & \textbf{0.0188888888888888} & \textbf{0.7}   \\
        SalUn  & 1     & 0.3             & 0.01                        & 0.6            \\
        SalUn  & 1     & 0.5             & 0.0233333333333333          & 0.3            \\
        SalUn  & 1     & 0.7             & 0.01                        & 0.6            \\ \hline
        SalUn  & 2     & 0.1             & 0.0277777777777777          & 0.7            \\
        SalUn  & 2     & \textbf{0.3}    & \textbf{0.0188888888888888} & \textbf{0.7}   \\
        SalUn  & 2     & 0.5             & 0.0233333333333333          & 0.4            \\
        SalUn  & 2     & 0.7             & 0.0366666666666666          & 0.3            \\ \hline
        SalUn  & 3     & 0.1             & 0.0277777777777777          & 0.7            \\
        SalUn  & 3     & 0.3             & 0.01                        & 0.7            \\
        SalUn  & 3     & \textbf{0.5}    & \textbf{0.01}               & \textbf{0.6}   \\
        SalUn  & 3     & 0.7             & 0.0144444444444444          & 0.5            \\ \hline
        SalUn  & 4     & 0.1             & 0.0277777777777777          & 0.7            \\
        SalUn  & 4     & 0.3             & 0.01                        & 0.7            \\
        SalUn  & 4     & \textbf{0.5}    & \textbf{0.01}               & \textbf{0.3}   \\
        SalUn  & 4     & 0.7             & 0.01                        & 0.3           \\ \hline
        \end{tabular}
        \caption{SalUn hyperparam abilation}
        \label{tab:optsu_hyperparam}
        \end{table*}

        \begin{table*}[htbp]
        \centering
        \begin{tabular}{lccllc}
        \hline
        Method & Setup & $\alpha$ & lr                                            & ToW                      \\ \hline
        GA     & 1     & 0.1             & 0.00007742636826811280                 & 92.46$\pm$0.67           \\
        GA     & 1     & 0.3             & 0.00007742636826811280                 & 92.34$\pm$0.72           \\
        GA     & 1     & 0.5             & 0.0005994842503189410                  & 92.49$\pm$0.79           \\
        GA     & 1     & 0.7             & 0.0005994842503189410                  & \textbf{92.77$\pm$0.65}  \\ \hline
        GA     & 2     & 0.1             & 0.00001                                & 75.37$\pm$0.54           \\
        GA     & 2     & 0.3             & 0.00002782559402207130                 & 75.57$\pm$0.72  \\
        GA     & 2     & 0.5             & 0.004641588833612780                   & 75.22$\pm$0.97           \\
        GA     & 2     & 0.7             & 0.001668100537200060                   & \textbf{75.73$\pm$0.89}  \\ \hline
        GA     & 3     & 0.1             & 0.00021544346900318800                 & 64.09$\pm$1.13           \\
        GA     & 3     & 0.3             & 0.001668100537200060                   & 64.06$\pm$1.16           \\
        GA     & 3     & 0.5             & 0.001668100537200060                   & \textbf{64.11$\pm$1.10}  \\
        GA     & 3     & 0.7             & 0.001668100537200060                   & 64.10$\pm$1.19           \\ \hline
        GA     & 4     & 0.1             & 0.0016681005372                        & 59.79$\pm$1.35           \\
        GA     & 4     & 0.3             & 0.0046415888336127                     & \textbf{59.91$\pm$1.35}  \\
        GA     & 4     & 0.5             & 0.0046415888336127                     & 59.84$\pm$1.28           \\
        GA     & 4     & 0.7             & 0.0046415888336127                     & 53.03$\pm$19.89 \\ \hline
        \end{tabular}
        \caption{GA+ours}
        \label{tab:gapours}
        \end{table*}

        \begin{table*}[htbp]
        \centering
        \begin{tabular}{lccllc}
        \hline
        method & setup & $\alpha$ & lr                    & Addi. Param.     & ToW                     \\ \hline
        GAGD   & 1     & 0.1             & 0.004641588833612780  & 0.99               & 95.98$\pm$0.53          \\
        GAGD   & 1     & 0.3             & 0.012915496650148800  & 0.99               & 95.89$\pm$0.96          \\
        GAGD   & 1     & 0.5             & 0.001668100537200060  & 0.9277777777777780 & 96.55$\pm$0.59          \\
        GAGD   & 1     & 0.7             & 0.004641588833612780  & 0.9588888888888890 & \textbf{96.64$\pm$0.75} \\ \hline
        GAGD   & 2     & 0.1             & 0.004641588833612780  & 0.9588888888888890 & 81.75$\pm$0.66          \\
        GAGD   & 2     & 0.3             & 0.004641588833612780  & 0.9433333333333330 & \textbf{93.00$\pm$1.55} \\
        GAGD   & 2     & 0.5             & 0.004641588833612780  & 0.9277777777777780 & 91.06$\pm$2.14          \\
        GAGD   & 2     & 0.7             & 0.004641588833612780  & 0.9122222222222220 & 89.07$\pm$1.88          \\ \hline
        GAGD   & 3     & 0.1             & 0.012915496650148800  & 0.99               & 72.20$\pm$2.07          \\
        GAGD   & 3     & 0.3             & 0.004641588833612780  & 0.9744444444444440 & 89.80$\pm$1.56          \\
        GAGD   & 3     & 0.5             & 0.001668100537200060  & 0.9433333333333330 & \textbf{93.07$\pm$1.71} \\
        GAGD   & 3     & 0.7             & 0.0005994842503189410 & 0.8655555555555560 & 90.70$\pm$1.34          \\ \hline
        GAGD   & 4     & 0.1             & 0.0005994842503189    & 0.958888888888889  & 64.72$\pm$1.46          \\
        GAGD   & 4     & 0.3             & 0.0129154966501488    & 0.99               & 75.68$\pm$1.40          \\
        GAGD   & 4     & 0.5             & 0.0016681005372       & 0.927777777777778  & 67.36$\pm$36.65         \\
        GAGD   & 4     & 0.7             & 0.0016681005372       & 0.927777777777778  & \textbf{76.78$\pm$8.83} \\ \hline
        \end{tabular}
        \caption{GAGD+ours}
        \label{tab:gagdpours}
        \end{table*}

        \begin{table*}[htbp]
        \centering
        \begin{tabular}{lcccc}
        \hline
        Method & setup & $\alpha$ & lr                    & ToW                      \\ \hline
        RL     & 1     & 0.1             & 0.01                 & \textbf{97.76$\pm$0.43} \\
        RL     & 1     & 0.3             & 0.01                 & 89.75$\pm$0.95          \\
        RL     & 1     & 0.5             & 0.01                 & 84.49$\pm$2.05          \\
        RL     & 1     & 0.7             & 0.01                 & 82.46$\pm$1.65 \\ \hline
        RL     & 2     & 0.1             & 0.01                 & 83.96$\pm$0.61          \\
        RL     & 2     & 0.3             & 0.01                 & \textbf{95.65$\pm$1.46} \\
        RL     & 2     & 0.5             & 0.01                 & 78.87$\pm$1.45          \\
        RL     & 2     & 0.7             & 0.02                 & 65.29$\pm$1.61 \\ \hline
        RL     & 3     & 0.1             & 0.02                 & 81.52$\pm$0.97          \\
        RL     & 3     & 0.3             & 0.01                 & \textbf{86.90$\pm$1.88} \\
        RL     & 3     & 0.5             & 0.01                 & 80.43$\pm$1.61 \\
        RL     & 3     & 0.7             & 0.01                 & 68.16$\pm$1.15          \\ \hline
        RL     & 4     & 0.1             & 0.02                 & 74.73$\pm$1.94          \\
        RL     & 4     & 0.3             & 0.01                 & \textbf{79.99$\pm$1.91} \\
        RL     & 4     & 0.5             & 0.01                 & 75.14$\pm$1.96          \\
        RL     & 4     & 0.7             & 0.01                 & 63.83$\pm$1.35 \\ \hline
        \end{tabular}
        \caption{RL+ours}
        \label{tab:rlpours}
        \end{table*}

        \begin{table}[h]
            \centering
            {\fontsize{9}{11}\selectfont
            \begin{tabular}{c|ccc}
            \hline
             Setup & ours  & SU  & GAGD  \\ \hline
            1 & 2.99$\pm$0.01 & 9.98$\pm$0.02 & 18.05$\pm$0.02 \\
            2 & 3.44$\pm$0.08 & 29.94$\pm$0.09 & 54.87$\pm$0.12 \\
            3 & 4.45$\pm$0.42 & 71.26$\pm$0.26 & 132.47$\pm$0.38 \\
            4 & 4.36$\pm$0.04 & 37.74$\pm$0.02 & 69.47$\pm$0.13 \\ \hline
            \end{tabular}
            }
            \caption{The execution time of the strategy proposed by PeriUn and one epoch of SU and GAGD. The execution time of PeriUn is computationally negligible compared to the time required for a single epoch of unlearning methods such as SU and GAGD.}
            \label{tab:time}
    \end{table}

\begin{table}[h]
\centering
 {\fontsize{9}{11}\selectfont
\begin{tabular}{cccc}
\hline
Setup & $\mathcal{M}_r$ vs. $\mathcal{M}_{\text{base}}$ & $\mathcal{M}_r$ vs. $\mathcal{M}_{\text{ours}}$ & $\Delta$ \\ \hline
1     & 5.17$\pm$0.79                                   & 5.03$\pm$0.56                                   & 0.14     \\
2     & 27.46$\pm$1.56                                  & 22.26$\pm$0.56                                  & 5.19     \\
3     & 30.30$\pm$0.90                                  & 21.71$\pm$1.19                                  & 8.59     \\
4     & 34.21$\pm$1.86                                  & 24.69$\pm$0.89                                  & 9.53     \\ \hline
\end{tabular}
}
\caption{Percentage of disagreement in correct/incorrect predictions between $(\mathcal{M}_r, \mathcal{M}_{\text{base}})$ and $(\mathcal{M}_r, \mathcal{M}_{\text{ours}})$. 
A value of 100\% indicates complete disagreement (i.e., all predictions differ), while lower values indicate higher consistency between models. 
$\Delta$ denotes the mean difference between the two settings, showing that our method aligns more closely with the excluded samples than the baseline.}
    \label{tab:addi_quan_diff}
\end{table}

\bibliographystyle{plainnat}
\bibliography{thesis}

\acknowledgement

이 모든 것을 시작하게 한 분과 이 모든 것을 끝내게 한 분께 바칩니다.

\keywordalt{심층 학습, 특징 학습, 개방형 집합 클러스터링, 역학습, 신경 붕괴, 국소 탄성}
\begin{abstractalt}
심층 신경망은 놀라운 성과를 달성해 왔지만, 그 내부 메커니즘은 여전히 충분히 밝혀지지 않았다. 특히 표현이 어떻게 형성되는지, 어떻게 일반화되는지, 그리고 정보가 어떻게 수정될 수 있는지는 대부분의 연구가 이러한 모델을 블랙박스 시스템으로 다루기 때문에 여전히 잘 알려져 있지 않다. 본 학위논문은 이러한 공백을 해소하고자, 에르미트 전개와 고차원 통계를 이용해 경사하강법 하에서 학습된 특징이 형성되는 과정을 모델링하는 이론적 프레임워크를 제시한다.
이 프레임워크를 통해, 특징 클러스터가 응집적이고 분리 가능한지 여부를 평가함으로써 보지 못한 데이터에 대한 일반화가 이루어지는 조건을 규명한다. 또한 학습된 특징이 학습 데이터의 통계에 의해 결정되는 부분공간에 존재함을 보인다. 나아가, 특징 발생을 지배하는 Local Elasticity 현상에 대한 신경망 가정 기반의 최초의 이론적 분석을 제시한다.
이러한 통찰을 바탕으로, 특징 구조를 고려한 초기화를 통해 전이학습을 개선하고, Local Elasticity를 활용하여 치명적 망각을 완화하는 실용적인 방법을 제안한다. 종합적으로, 본 연구는 신경망이 분석 가능한 시스템으로 이해될 수 있으며, 학습된 특징의 기하학적 구조가 일반화, 전이, 그리고 역학습을 근본적으로 결정함을 보여준다. 이러한 결과는 보다 제어 가능하고 효율적이며 신뢰할 수 있는 머신러닝 시스템을 위한 원리적 기반을 제공한다.
\end{abstractalt}

\end{document}